%% file: main_arxiv.tex
\documentclass[11pt]{article}

\usepackage[margin=1in]{geometry}
\usepackage[T1]{fontenc}
\usepackage[utf8]{inputenc}
\usepackage{amsmath,amssymb,amsfonts,amsthm,mathtools}
\usepackage{bm}
\usepackage{microtype}
\usepackage{enumitem}
\usepackage{graphicx}
\usepackage{float}
\usepackage{wrapfig}
\usepackage[normalem]{ulem}
\usepackage{xcolor}
\usepackage{subfigure}
\usepackage{tikz}
\usetikzlibrary{fit}
\usepackage{url}
\usepackage{booktabs}
\usepackage[numbers,square,comma]{natbib}
\usepackage{authblk}
\usepackage{hyperref}

\hypersetup{
  colorlinks,
  linkcolor={red!60!black},
  citecolor={blue!60!black},
  urlcolor={blue!80!black}
}

\graphicspath{{figures/}}
\mathtoolsset{showonlyrefs}
\allowdisplaybreaks

\mathtoolsset{showonlyrefs}
\allowdisplaybreaks

\newtheorem{theorem}{Theorem}
\newtheorem{lemma}{Lemma}
\newtheorem{proposition}{Proposition}
\newtheorem{corollary}{Corollary}
\newtheorem{assumption}{Assumption}
\newtheorem{definition}{Definition}
\newtheorem{remark}{Remark}
\newtheorem{example}{Example}

\newcommand{\E}{\mathbb E}

\newcommand{\R}{\mathbb R}
\newcommand{\N}{\mathbb N}
\def\cH{\mathcal{H}}

\newcommand{\norm}[1]{\left\lVert #1\right\rVert}
\newcommand{\op}{\mathrm{op}}
\newcommand{\tr}{\operatorname{tr}}

\newcommand{\1}{\mathbf 1}

\providecommand{\gtrsim}{\gtrsim}

\DeclareMathOperator*{\argmin}{arg\,min}
\newcommand{\Cov}{\operatorname{Cov}}
\newcommand{\cF}{\mathcal F}
\newcommand{\cL}{\mathcal L}
\newcommand{\cN}{\mathcal N}
\newcommand{\T}{\mathsf T}

\newcommand{\Scal}{\operatorname{Scal}}
\newcommand{\NETSOR}{\mathrm{NETSOR}}

\newcommand{\panel}[4]{\begin{minipage}[t]{#1\linewidth}\includegraphics[width=\linewidth]{#2}\\[0.5mm]%
  {\footnotesize\makebox[\linewidth][l]{\hspace*{#3\linewidth}\makebox[0pt][c]{#4}}}\end{minipage}}

\title{On fast hyperparameter transfer across width and training horizon}

\author[1]{Garrett G. Wen}
\author[2]{Alberto Bietti}
\author[2]{Nikhil Ghosh}
\author[1]{Theodor Misiakiewicz}
\author[2,3]{Denny Wu}

\affil[1]{\small Department of Statistics and Data Science, Yale University}
\affil[2]{\small Center for Computational Mathematics, Flatiron Institute}
\affil[3]{\small Center for Data Science, New York University}

\affil[ ]{\small
\texttt{\{gang.wen,theodor.misiakiewicz\}@yale.edu,
\{abietti,nghosh,dwu\}@flatironinstitute.org}}

\date{December 1, 2026}
\begin{document}

\maketitle

\vspace{-4.mm}

\begin{abstract}
Hyperparameter (HP) transfer, which avoids expensive tuning on large neural networks by reusing values tuned on small models, can substantially reduce large-scale pretraining costs. Yet existing evidence is largely qualitative and does not precisely characterize the computational gain.
We study HP transfer more rigorously through the framework of \emph{fast transfer} \cite{ghosh2025understanding}, which relates computational benefits to the convergence rates of the optimal loss and HPs with model scale $n$.
We first prove a second-order Tensor Program master theorem for general neural computations at a fixed training horizon $T$. For fully connected polynomial networks trained by gradient descent in the Maximal Update Parameterization ($\mu$P), this yields a sharp $n^{-1/2}$ fluctuation of the loss and optimal HPs.
While this quantifies loss and HP convergence, we argue that fixed-$T$ asymptotics do not explain the computational benefit of $\mu$-transfer, as the leading centered loss fluctuations conflict with empirically observed scaling laws and loss monotonicity.
This motivates us to investigate jointly diverging model width $n$ and training horizon $T$ in a minimal tractable setting: tuning the (stochastic) gradient descent learning rate $\eta$ in a power-law random features model. For population gradient descent, we use a resolvent expansion to derive sharp loss asymptotics and HP convergence, and establish necessary and sufficient spectral conditions for fast transfer at width-dependent time horizons. For the stochastic gradient setting, we rigorously study the Volterra description of the SGD dynamics and the optimal learning rate schedule, and show that while the optimal peak learning rate is not constant, in certain regimes fast transfer is possible after $T$-dependent normalization of the loss curves.

\end{abstract}

\input{intro}

\input{background}

\input{second_order_tensor_program_clt}

\input{sketched_lr_main}

\section{Conclusion}

In this work we aim to build a mathematical foundation of fast hyperparameter transfer, where compute is saved by applying the hyperparameters tuned on small proxy models to a larger model. Building upon the fast transfer framework of~\cite{ghosh2025understanding}, we argue that the convergence of the optimal HP to a well-defined limit does not by itself imply that $\mu$-transfer saves compute; this depends on how the scaling variables, such as width and training horizon, grow together. In the fixed-horizon regime assumed in most $\mu$P theory~\cite{yang2020tensor,yang2021tensor}, we prove that the loss and the optimal learning rate of $\mu$P MLPs (with polynomial activations) fluctuate at scale $n^{-1/2}$; this centered fluctuation negates the benefit of scale, and hence of transfer, as a wider network is better only with probability tending to $1/2$. We therefore consider the setting in which the width and the training horizon diverge jointly in a power-law random features model. For population GD, this joint scaling can restore a monotone gain from scale, and we establish necessary and sufficient spectral conditions for fast transfer. For online SGD, the learning rate schedule becomes essential: with label noise, a constant learning rate either leaves the single-run loss random or reduces SGD to population GD, whereas the optimal polynomially decaying schedule restores concentration and fast transfer, mirroring empirical observations in LLM pretraining. Along the way, we develop a second-order Tensor Program master theorem covering the forward and backward passes of deep neural networks, and a rigorous Volterra description of single SGD runs in the power-law setting; both may be of independent interest. 

Several directions remain open. Our diverging-horizon analysis is restricted to linear models; extending it to more general neural computations, in particular to networks that learn features, would require a description of the joint width--horizon limit that goes beyond current finite-$T$ tools, such as Gaussian conditioning for Tensor Programs and dynamical mean-field theory. Moreover, our theoretical results on SGD make concrete predictions about learning rate schedules, for example that the exponent of the optimal peak learning rate in the training horizon is tied to the data exponent of the loss; we leave the testing of such predictions through interventional studies of LLM pretraining as future work.

\bigskip

\subsection*{Acknowledgments}

The authors thank Lénaïc Chizat, Alex Damian, Jason D. Lee, Mufan Li, Courtney Paquette, Shikai Qiu, Zixuan Wang and Kaiyue Wen for discussion and feedback. Part
of this work was completed while GW was an intern at the Flatiron Institute. 
Generative AI tools were used to revise the writing, assist with routine coding, clarify and help fill in technical details after the proof strategies had been established. They were not used to formulate the paper’s central ideas, design the problem setting, or derive its principal theoretical results. The authors take full responsibility for the manuscript and accompanying materials, including all AI-assisted text, mathematical claims, and code. 

\bigskip

\bibliographystyle{amsalpha}
\bibliography{bibliography}

\newpage
\appendix

\tableofcontents

\clearpage

\input{appendix_additional_details}

\clearpage

\input{TPproof}

\clearpage
\input{sketched_lr_proof_roadmap}

\input{sketched_lr_full_proofs}

\clearpage

\input{02_appendixG_online_sgd_proofs_v2.tex}

\end{document}

%% file: intro.tex
\section{Introduction}\label{sec:intro}

Neural scaling laws suggest that the performance of large neural networks improves predictably as model size, data, and compute increase
\cite{hestness2017deep,kaplan2020scaling,hoffmann2022training}. 
Due to the prohibitive computational cost of training models at increasing scales, small-scale experiments have become an essential tool for forecasting and designing much larger training runs. 
One prominent example is the \textit{Tensor Program} framework \cite{yang2020tensor,yang2021tensor,yang2023tensor}, which argues that, under an appropriate width-dependent parameterization, neural-network training admits a nontrivial feature-learning limit, while hyperparameters (HPs) -- most notably the learning rate -- remain of constant order as width grows.
This motivates the $\mu$-transfer strategy \cite{yang2022tensor}: tune HPs on a smaller model and reuse the selected values at a much larger scale. Empirically, this strategy can substantially reduce tuning costs while retaining near-optimal large-scale performance
\cite{yang2022tensor,lingle2024empirical,noci2024super,everett2024scaling}.

Evidence for HP transfer is nevertheless largely qualitative. A typical analysis (e.g., \cite{yang2022tensor,bordelon2024depthwise,yang2024tensor,dey2026don,mlodozeniec2025completed}) overlays loss-versus-HP curves at several widths and visually inspects whether the valleys align. Such alignment indicates that the optimal HP $\eta_n^\star$ stabilizes as the model scale (width) $n$ grows, and in some toy models $\eta_n^\star$ provably converges~\citep{hayou2025proof}. But convergence without a rate says neither how fast $\eta_n^\star$ stabilizes nor whether tuning a smaller model and reusing its HP is cheaper than tuning a larger model directly. \cite{ghosh2025understanding} introduced a quantitative framework to understand the computational gain of $\mu$-transfer. Let $\phi_n(\eta)$ be the (training or validation) loss at scale $n$, and consider the \emph{loss gap} $a_n:=|\phi_n(\eta_n^\star)-\phi_\infty(\eta_\infty^\star)|$, the \emph{HP gap} $b_n:=|\eta_n^\star-\eta_\infty^\star|$, and the local sensitivity $\mu_n$ defined by $\phi_n(\eta)-\phi_n(\eta_n^\star)\asymp\mu_n|\eta-\eta_n^\star|^2$. Their \emph{fast} transfer criterion is  when $\mu_nb_n^2=o(a_n)$: the loss incurred by the HP gap is negligible compared with the gain from scale --- see also \cite{kalra2026quantifying}. Under a grid-search cost model, this condition makes $\mu$-transfer asymptotically more compute-efficient than direct tuning at a larger scale\footnote{In this work, we do not separate the definitions of fast vs.~useful transfer in \cite{ghosh2025understanding}, and use ``fast transfer'' to describe scenarios where $\mu$-transfer offers a computational gain over direct grid search (Definition \ref{def:fast-transfer}). \vspace{-3.5mm}}. Provided that larger models yield better performance (a premise we revisit), the benefit of transfer thus reduces to comparing convergence rates of the optimal loss and HP. \cite{ghosh2025understanding} gave the first provable example of fast transfer for $\ell_2$ regularization in random-features regression, but two important questions remain open. 
\begin{enumerate}[leftmargin=*,itemsep=0.8mm]
    \item Does fast transfer hold for the \emph{learning rate}, the HP most commonly transferred in practice? 
    \item What is the relevant asymptotic regime for studying the benefit of $\mu$-transfer?
\end{enumerate}

We address both questions in two complementary scaling regimes (see Figure~\ref{fig:teaser}).

\subsection{Fixed horizon: second-order Tensor Programs}

Tensor Programs (TPs) \cite{yang2020tensor,yang2021tensor} provide a mathematical description of the infinite-width limit of bounded neural computations. A TP is a fixed, finite sequence of matrix multiplications and coordinate-wise nonlinearities; it can express the forward and backward passes of standard architectures, and hence training of a finite-depth neural network by a fixed number $T$ of gradient descent (GD) steps. The TP master theorem is a first-order law of large numbers: as the width $n\to\infty$, every scalar computed by the program, such as the training or validation loss, converges to a deterministic limit, which under $\mu$P describes the feature learning dynamics of infinite-width networks. Crucially,   the program, and hence the number of training steps $T$, stays fixed as $n\to\infty$. The master theorem identifies this limit, but not the rate at which finite-width quantities approach it, which is what the fast-transfer criterion requires. 
\begin{itemize}[leftmargin=*,itemsep=1pt,topsep=0pt]
\item \textbf{A central limit theorem for TPs.} We prove the next-order correction to the master theorem: the scalars computed from any finite $\mathrm{NETSOR}^{\top}$ program with smooth nonlinearities fluctuate jointly as $n^{-1/2}$ times a Gaussian vector, whose covariance is given by a recursion over the program (Theorem~\ref{thm:scalar-clt}). This central limit theorem is established via a Gaussian conditioning argument and the introduction of a \textit{split} tensor program (Definition \ref{def:split-program}), which we elaborate on in Section~\ref{sec:tp}. Importantly, this fluctuation result holds for deep neural networks in the feature learning regime, unlike prior works establishing similar loss CLTs for shallow neural networks \cite{sirignano2020clt,chen2020dynamical}.

\item \textbf{Explicit rates for learning-rate transfer.} For $\mu$P MLPs with polynomial activations, unrolling $T$ GD steps shows that the loss is a polynomial in the learning rate, whose coefficients are computed by a single TP that does not depend on $\eta$ (Theorem~\ref{thm:polynomial-mlp-clt-main}). Applying the CLT jointly to these finitely many coefficients, we conclude that the loss vs.~learning rate curve fluctuates at scale $n^{-1/2}$, with a variance that is positive at all but finitely many learning rates under mild nondegeneracy conditions at initialization. Consequently, $a_n\asymp n^{-1/2}$ and $b_n=O(n^{-1/2})$, and the fast-transfer criterion in \cite{ghosh2025understanding} $\mu_nb_n^2=o(a_n)$ holds (Corollary~\ref{cor:mlp-rates}). The same argument extends to other HPs that enter the program polynomially, such as momentum or weight decay.

\end{itemize}

 \vspace{-2mm}

\begin{figure}[t]
\vspace{-1mm}
\centering
\panel{0.325}{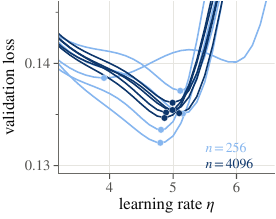}{0.55}{\textbf{(a)} Fixed $T=4$: wider is not better}\hfill
\panel{0.325}{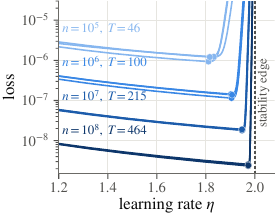}{0.55}{\textbf{(b)} $T=n^{1/3}$: monotone gain}\hfill
\panel{0.325}{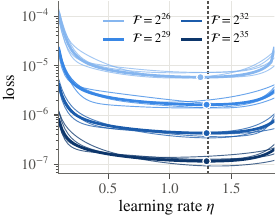}{0.55}{\textbf{(c)} Online SGD: stable optimum}
\vspace{-1mm}
\caption{\small Learning-rate transfer in three settings. \textbf{(a)} $\mu$P MLPs of widths $256$ and $4096$ trained for $T=4$ GD steps, five initializations each. Wider networks are less noisy but not better: their tuned losses fall on both sides of those of narrower networks (Section~\ref{sec:tp}). \textbf{(b)} Sketched linear regression trained by population GD for $T=n^{1/3}$ steps ($\alpha=2$, $\rho=2.5$). Loss decreases monotonically as width and horizon grow together, and the optimal learning rate moves slowly toward the stability edge $\eta=2$ (Section~\ref{sec:slr}). \textbf{(c)} The same model trained by online SGD ($\alpha=2$, $\beta=8$) with noiseless labels, compute budget $\mathcal F$, width $n=\sqrt{\mathcal F}$, batch size $B\approx1.4\,\mathcal F^{1/4}$, and $T=\mathcal F/(nB)$ steps. At compute optimality, the rescaled loss approaches a deterministic limiting curve, and the optimal learning rate converges to the minimizer of this curve (Section~\ref{sec:sgd}). 
}
\label{fig:teaser}
\end{figure}

\paragraph{Fixed horizons cannot explain the benefit of $\mu$-transfer.} It is tempting to conclude that learning-rate transfer is fast, but we argue that the fixed-$T$ asymptotic regime is the wrong one for this question. First, the rates above are generic: they hold whenever a nondegenerate infinite-width limit exists, and therefore cannot distinguish HPs that transfer well from those that do not. Second, and more importantly, the $n^{-1/2}$ correction to the tuned loss is \emph{centered}, so of two independently initialized networks, the smaller one has lower tuned loss with probability tending to $1/2$ (Figure~\ref{fig:teaser}(a)). This contradicts the monotone improvement with scale that makes transfer worthwhile (assumed in \cite{ghosh2025understanding}) and exhibited by neural scaling laws \cite{kaplan2020scaling,hoffmann2022training}. Averaging over many seeds does reveal a monotone gain, but it stems from an uncentered term of order $n^{-1}$ (cf.~the perturbative expansions in \cite{dyer2020asymptotics,roberts2022principles}), much faster than empirical scaling exponents, and the number of seeds must be chosen in an $n$-dependent way which complicates the compute budget. Moreover, in practice the number of training tokens is at least comparable to the width of the largest models. This fluctuation-dominated regime is therefore rarely observed, as it is far from compute-optimal recipes which grow the amount of training data with model size~\cite{hoffmann2022training,bjorck2024scaling}.

\subsection{Diverging horizon: sketched linear regression}

This negative result motivates us to treat  the training horizon $T$ as a scaling variable that grows with the width, as larger models are also trained on more tokens. Since no general TP-like theory describes the limit of neural networks at a diverging horizon, we study a simplified model in which the joint width--horizon   limit is tractable: width-$n$ sketched linear regression on Gaussian inputs with covariance eigenvalues $\lambda_j=j^{-\alpha}$ and target coefficients $b_j^2=j^{-\beta}$, a model extensively studied in the theory of scaling laws \cite{bordelon2024dynamical,paquette2024phases,lin2024scaling}. The difficulty of the problem is governed by $\rho=(\beta-1)/\alpha$, with larger $\rho$ corresponding to an easier target, and we define $s=1-1/\alpha$.

\paragraph{Population gradient descent.} We first train the parameters by $T$ steps of population GD, with the learning rate $\eta$ tuned to minimize the population squared loss, and derive sharp loss asymptotics through a resolvent expansion (Sections~\ref{subsec:slr-population}).
\begin{itemize}[leftmargin=*,itemsep=1pt,topsep=0pt]
\item \textbf{Growing horizons yield monotone gain from scale.} We show that at infinite width, the optimal learning rate drifts to the stability edge as $2-\Theta(\log T/T)$; at finite width, the correction to the tuned loss splits into a centered CLT fluctuation and, for targets of finite norm ($\rho>1$), a positive \emph{finite-width bias} of order $n^{-1}T^{-s}$ (Theorem~\ref{thm:growing-fast-transfer-main}). 
We prove that the one-sided bias dominates the centered fluctuations once $T^{\rho+1-2s}\gg n$ (Figure~\ref{fig:regimes}), 
and the wider of two models trained for the same number of steps achieves lower loss with probability tending to one. The joint scaling of width and horizon thus produces the monotone gain from scale on which transfer relies.
\item \textbf{Conditions for fast transfer.} 
We prove that the learning rate tuned at width $n$ costs only $o(a_n)$ at infinite width only when $T\asymp n^{\gamma}$ with $\gamma<1/2$ (Theorem~\ref{thm:growing-fast-transfer-main}).
As the curvature at the optimum scales as $T^{1-\rho}$, which may grow or vanish with scale depending on the task difficulty $\rho$, the constant-curvature condition of \cite{ghosh2025understanding} breaks down. We therefore reason about fast transfer by comparing $\mu$-transfer 
with every direct grid search under the same compute budget. We also introduce a stronger notion of fast transfer, which requires the transferred loss to converge to the infinite-width optimum at a faster rate than direct tuning (Definition~\ref{def:fast-transfer}) and enables us to establish if and only if conditions. We consider two horizon scalings with $\gamma<1/2$: 
\begin{itemize}[leftmargin=*,itemsep=1pt,topsep=0.5pt]
\item \emph{Joint width-horizon scaling:} each width-$k$ model is trained for $T_k\asymp k^\gamma$ steps so that larger models are trained longer. We show that transfer is fast (with rate separation) if and only if $\rho_-(\gamma)<\rho<1/\gamma+s$ for some $\rho_-(\gamma)$. Above this range (easy problems), even the coarsest direct grid attains the optimal rate, so tuning and transfer brings negligible benefit. Below it (hard problems), the components of the target learned by the small and large models differ enough that the learning rate does not transfer, in line with empirical observations \cite{ghosh2025understanding} that transfer can fail on ``hard samples''.
\item \emph{Common horizon scaling:} all runs use the same horizon $T=\lfloor m^\gamma\rfloor$. We show that transfer is again fast with rate separation on an explicit, nonempty range of $\rho$, where the width-$m$ model also achieves lower tuned loss than the width-$n$ model with probability tending to one.
\end{itemize}
\item \textbf{Compute-optimal scaling.} A practically relevant regime is \emph{compute-optimal scaling} \cite{hoffmann2022training,paquette2024phases}, which balances optimization error against model capacity under a fixed compute budget. 
In this regime, we have fast transfer if and only if $\beta\ge3\alpha$, which is exactly when the compute-optimal horizon stays inside the window   $T\lesssim\sqrt n$ (Theorem~\ref{thm:compute-main}). Transfer then attains the compute-optimal loss to leading order and beats every direct grid search by a constant factor.
\end{itemize}

\paragraph{Online stochastic gradient descent.} The population GD setting does not account for how the stochastic gradient noise impacts the learning rate selection. This leads to behaviors that differs from empirical observations. For instance, the optimal learning rate in the population setting approaches the stability edge $2/\lambda_{\max}(\Sigma)$ beyond which the loss blows up, whereas in practice the loss vs.~learning rate curves are typically smooth with an interior optimum. We therefore consider online stochastic gradient descent (SGD) training with batch size $B$, and track its learning dynamics through the Volterra equations (Section~\ref{subsec:sgd}). Since existing analyses \cite{paquette2024phases,bordelon2024dynamical} describe only the expected loss, whereas $\mu$-transfer selects the learning rate from individual runs, we develop a Volterra equation with random weights for the single-run residual. Expanding the residual through this equation controls the fluctuation of the loss (Appendix~\ref{app:sgd-chaos}). 
We identify the relevant batch-size scaling under which the trajectories do not collapse to the population limit, yet achieve sufficient concentration so that the optimal learning rate is stable enough to be inferred from a single run.

\begin{itemize}[leftmargin=*,itemsep=1pt,topsep=0pt]
\item \textbf{Noiseless labels: curve collapse.} In the noiseless setting, we study a joint scaling of \(n,T,B\to\infty\) in which minibatch noise remains nondegenerate, so that SGD does not reduce to population GD. We show that the loss vs.~learning rate curves, rescaled by $BT^{1+s}$, collapse onto a deterministic curve with a unique interior minimizer (Theorem~\ref{cor:sgd-interior}). The minimizer depends on the scaling only through the samples per parameter $BT/n$ and the relative size of the infinite-width loss, and hence the learning rate is predictable from small proxies. Interestingly, at compute-optimal scaling, the optimal constant learning rate is independent of the budget and the batch size (Corollary~\ref{cor:sgd-compute-optimal}), which is related to the collapse at compute optimality in \cite{qiu2025scaling,bergsma2026scaling}.
\item \textbf{Label noise: a dilemma for constant $\eta$.}
Label noise produces a loss of order $\sigma^2\eta\tr\Sigma/B$ near the end of training, which needs to be balanced against the optimization error $(\eta T)^{-\rho}$. The batch size then decides between two regimes. For $B=o(T^\rho)$, the optimal constant learning rate vanishes as $B^{1/(\rho+1)}T^{-\rho/(\rho+1)}$, and at this learning rate the loss of a single run fails to concentrate: its relative fluctuations stay of order one for every such $B$ (Theorem~\ref{thm:sgd-constant-curve}), and transfer is not fast since the optimal learning rate cannot be inferred from one run. For larger batch size $B\gg T^\rho$, label noise is negligible at $\Theta(1)$ constant learning rates, but SGD trajectories reduce to the population GD limit above (Proposition~\ref{prop:sgd-large-batch}). This motivates us to study learning rate schedules. 

\item \textbf{Decaying schedules restore fast transfer.} Decaying the learning rate suppresses the label noise injected late in training.  Equalizing the noise contribution of each step yields the optimal polynomially decaying schedule $\eta_t\propto(1-t/T)^{2\alpha-1}$ \cite{bordelon2025optimal,li2026optimal}.  In the ``easy'' phase $\beta>\alpha$, which appears to describe LLM pretraining \cite{bordelon2025optimal}, we prove that this schedule is optimal for SGD, including the leading constant (Theorem~\ref{thm:sgd-easy}). The optimal peak learning rate vanishes as $\eta_{\rm peak}\asymp B^{\alpha/\beta}T^{\alpha/\beta-1}$, and the loss of a single run, rescaled by $(BT)^{(\beta-1)/\beta}$, concentrates on a deterministic function of the normalized peak even at a fixed batch size.    
In this regime, we show that transferring the normalized $\eta_{\rm peak}$ is fast under joint width-horizon scaling (Proposition~\ref{thm:sgd-proportional-main}). Finally, at the empirically fitted spectral exponent for pretraining $\alpha\approx1$ \cite{wang2026spectra}, the $T$-exponent of the optimal peak learning rate nearly coincides with the data exponent in the loss scaling law. A Chinchilla-type data exponent of about $1/3$ \cite{hoffmann2022training} then predicts $\eta_{\rm peak}\propto T^{-1/3}$ at a fixed batch size, consistent with the scaling reported for LLM pretraining \cite{bjorck2024scaling,held2026_delphi}.

\end{itemize}

\subsection{Additional related work} 

Our general CLT result adds the next order to the laws of large numbers of TPs \cite{yang2020tensor,yang2021tensor,yang2023tensor}. Related finite-width fluctuations have been characterized for neural networks in the mean-field regime \cite{sirignano2020clt,rotskoff2022trainability,chen2020dynamical,pham2021limiting}, heuristically via dynamical mean-field theory \cite{bordelon2023dynamics}, and through perturbative $1/n$ expansions near initialization \cite{dyer2020asymptotics,hanin2020finite,roberts2022principles}. From the perspective of scaling laws, \cite{bahri2024explaining} distinguished \emph{variance-limited} scaling, an $O(n^{-1})$ correction to the averaged loss around a well-defined infinite-width limit, from \emph{resolution-limited} scaling with spectrum-dependent exponents; see also \cite{atanasov2023onset,vyas2023feature}. Our fixed-horizon regime is variance-limited, with the horizon playing the role of the sample size, and the single-run loss fluctuation is dominated by a centered $n^{-1/2}$ CLT term.
For our diverging time setting, linear models with power-law spectra are the standard solvable models of scaling laws \cite{maloney2022solvable,bahri2024explaining,bordelon2024dynamical,paquette2024phases,lin2024scaling,defilippis2024dimension}, and~\cite{bordelon2025optimal,li2026optimal} studied optimal SGD learning rate schedules, heuristically and up to constant factors, respectively. Exact single-run dynamics of SGD are known in proportional high-dimensional limits~\cite{paquette2025homogenization}, which do not capture power-law scaling.

Recent works proposed various mechanisms of fast transfer, including the width-consistency of sharpness \cite{noci2024super}, and low-dimensional decomposition of the optimization trajectory \cite{ghosh2025understanding}. Our quantitative framework builds on \cite{ghosh2025understanding,kalra2026quantifying}, which relate the benefit of $\mu$-transfer to the convergence rates of the optimal loss and HPs. For linear networks, \cite{hayou2025proof} proved that the optimal gradient descent learning rate (at finite time horizon) converges with width, and \cite{bordelon2025deep,lauditi2026spectral} studied the depth dependence and spectral properties of the weight matrices. 
Finally, the concurrent work of \cite{sakai2026fast}, building upon an earlier version of this manuscript, studied fast transfer for shallow linear networks (population gradient) under diverging time horizon in the finite-dimensional setting.

%% file: background.tex
\section{Background: fast transfer and grid search}\label{sec:background}

Let $\phi_n(\eta)$ be the loss after training a model of width $n$ with HP $\eta$; lower is better. For the learning rate in $\mu$P, $\eta$ is the width-independent base learning rate, and each layer uses $\eta$ times a fixed power of $n$. Let $\eta_n^\star\in\argmin_{\eta\in\mathcal E}\phi_n(\eta)$ over a compact interval $\mathcal E=[\eta_-,\eta_+]$, and $\phi_n^\star:=\phi_n(\eta_n^\star)$. HP transfer presumes a limit $\phi_n\to\phi_\infty$ whose minimizer $\eta_\infty^\star$ is unique, so that $\eta_n^\star\to\eta_\infty^\star$; this alone does not say whether estimating $\eta_\infty^\star$ on a smaller model saves compute.
\vspace{-8pt}
\paragraph{Fast transfer.} Following \cite{ghosh2025understanding}, define the loss gap and the HP gap
\begin{equation}\label{eq:ab}
a_n:=|\phi_n^\star-\phi_\infty^\star|,\qquad b_n:=|\eta_n^\star-\eta_\infty^\star| .
\end{equation}
The loss gap measures the benefit of scale, and the HP gap measures how accurately the width-$n$ optimum locates the optimal infinite-width HP. If $\phi_\infty$ has curvature $\mu:=\phi_\infty''(\eta_\infty^\star)>0$, training a large model with $\eta_n^\star$ instead of $\eta_\infty^\star$ costs about $\frac12\mu b_n^2$ in loss. \cite{ghosh2025understanding} call transfer \emph{fast} if $\mu b_n^2=o(a_n)$: the error incurred by the HP gap is negligible compared with the gain from scale; similar condition also appeared in the transfer robustness exponent in \cite{kalra2026quantifying}. To relate this condition to computational cost, they compare direct grid search at a larger width with grid search at a smaller width followed by a single run at the larger width. 
Under their regularity assumptions, fast transfer is equivalent to \emph{useful} transfer: achieving the same loss with asymptotically less compute than direct tuning. Their analysis assumes a constant curvature, which does not hold in the setting of Section~\ref{sec:slr}. We therefore define \emph{fast transfer} directly in terms of computational savings, as formalized below.

\vspace{-8pt}
\paragraph{Grid search and its cost.} Let $\mathcal C_k$ be the cost of one training run at width $k$; in Section~\ref{sec:slr}, $\mathcal C_k=kT$ for $T$ steps. We select HPs by searching over uniform grids,
\begin{equation}\label{eq:grid}
\textstyle \mathcal G_k:=\bigl\{\eta_-+j(\eta_+-\eta_-)/G_k:0\le j\le G_k\bigr\},\qquad\bar\eta_k\in\argmin_{\eta\in\mathcal G_k}\phi_k(\eta),
\end{equation}
so a grid search at width $k$ costs $(G_k+1)\mathcal C_k$.\footnote{Remarks~\ref{rem:gd-single-run} and~\ref{rem:sgd-single-run} discuss using a prescribed HP without grid search.} Given a budget $\mathcal F$, we compare two protocols. \emph{Direct tuning} runs a grid search at a single width $k$, with $(G_k+1)\mathcal C_k\le\mathcal F$, and has loss $\phi_k(\bar\eta_k)$. \emph{Transfer} runs a grid search at width $n$, then trains one independent model of width $m$ with the selected HP, with $(G_n+1)\mathcal C_n+\mathcal C_m\le\mathcal F$, and has loss $\phi_m(\bar\eta_n)$.

\begin{definition}[Fast transfer]\label{def:fast-transfer}
Let all widths and grid sizes be asymptotically fixed powers of $\mathcal F$, i.e., of the form $\mathcal{F}^{c+o(1)}$ for a fixed $c \ge 0$.
For a loss metric $\phi$, transfer is \emph{fast} if 
 there exists
  a transfer allocation $(n,G_n,m)$ such that for every direct allocation $(k,G_k)$:
 $
\mathbb P\!\left\{
\phi_m(\bar\eta_n)<  \,\phi_k(\bar\eta_k)
\right\}\to1
,\text{as }\mathcal F\to\infty.
$
In addition, if 
there exists $\epsilon>0$  such that
\begin{equation}\label{eq:fast-def}
\frac{|\phi_m(\bar\eta_n)-\phi_\infty^\star|}{|\phi_k(\bar\eta_k)-\phi_\infty^\star|}=o_{\mathbb P}(\mathcal F^{-\epsilon}),
\end{equation}
we call it \emph{fast transfer with rate separation}.
When the horizon varies between runs, each excess loss is measured against the infinite-width optimum at the horizon of that run. 

\end{definition}

Roughly speaking, fast transfer is defined by comparing the achieved loss (direct tuning vs.~transfer) at the same compute $\mathcal{F}$, whereas \textit{fast transfer with rate separation} is a stronger condition that requires $\phi_m(\bar\eta_n)$ to converge at a faster rate to the infinite-scale optimum $\phi_\infty^\star$. This stronger rate condition informs how well a finite-scale model with $\mu$-transferred HP approximates the optimal infinite-scale model (compared with direct HP tuning), and enables us to establish sharp necessary and sufficient conditions in Section~\ref{subsec:slr-population}.

In the following sections we will consider training time horizons that are fixed (Section \ref{sec:tp}, where the model width $n$ is the only scaling variable) or growing with the width (Section \ref{sec:slr}, where both $n$ and $T$ are scaling variables).  When the training horizon scales with the width, we will consider two settings for transfer, both of which appeared in the empirical HP-transfer literature: 
\begin{itemize}[leftmargin=*,itemsep=0pt,topsep=0pt]
    \item \emph{Common horizon scaling}: every run, including every grid evaluation of both protocols, uses the same horizon $T=\lfloor m^\gamma\rfloor$ of the final width-$m$ run.  The smaller model then differs from the larger one only in width. This is how transfer across width is usually demonstrated, with all widths trained for the same number of steps or tokens~\cite{yang2022tensor,lingle2024empirical}.

    \item \emph{Joint width-horizon scaling}: every run at width $k$ uses its own horizon $T_k\asymp k^\gamma$. The smaller model is then both narrower and trained for fewer steps. This matches compute-optimal scaling, where the number of training tokens grows with the number of parameters~\cite{hoffmann2022training}. HP sweeps at a fixed number of tokens per parameter follow this protocol~\cite{porian2024resolving,dey2026don}.
\end{itemize}

\begin{remark}[Fitted HP scaling laws]\label{rem:hp-scaling-laws}
We study the simplest form of transfer, in which the HP selected at one smaller width is reused unchanged. In practice, the optimal HP is often tuned at several small scales, fitted by a power law and extrapolated to the target scale. For instance, \cite{deepseek2024llm} fit the optimal learning rate and batch size as power laws in the compute budget; \cite{porian2024resolving} fit them as power laws in the number of parameters; at a fixed model size, \cite{bjorck2024scaling,ren2026rethinking} fit the optimal learning rate as a power law in the number of training tokens and extrapolate it from short to long horizons. For online SGD (Section~\ref{subsec:sgd-schedules}), the optimal peak learning rate decays as a power of the horizon, and transferring a $T$-normalized learning rate plays the role of fitting this law: the horizon dependence is factored out, and the remaining dimensionless factor is stable across scale.
\end{remark}

%% file: second_order_tensor_program_clt.tex
\section{Second-order Tensor Programs at a fixed horizon}\label{sec:tp}

Tensor Programs, introduced by Yang~\citep{yang2020tensor}, describe a general neural computation at a fixed optimization horizon as a finite sequence of operations on vectors and scalars. In particular, these operations can represent multi-layer perceptron (MLP) forward and backward passes and any fixed number of gradient steps on a fixed dataset. The master theorem of~\cite{yang2020tensor} establishes a law of large numbers for these computations. As the width $n\to\infty$, the empirical distribution of vector coordinates converges to an explicitly characterized limiting law, and every scalar converges to a deterministic limit. Under $\mu$P, this limit describes the infinite-width network and its feature-learning dynamics~\citep{yang2021tensor}. The master theorem does not, however, determine the rate at which finite-width quantities approach their limits, as required by the fast-transfer criterion in Section~\ref{sec:background}.

In this section, we prove a central limit theorem for Tensor Programs that characterizes fluctuations around this first-order limit. Section~\ref{subsec:tp-definitions} recalls the definitions of $\NETSOR^{\top+}$ programs, following the notation of Tensor Programs~III~\citep{yang2020tensor}, together with their first-order limit. Section~\ref{subsec:tp-clt} states a central limit theorem for a subclass of these programs, which we call \emph{split} programs. Section~\ref{subsec:mlp} specializes the result to MLPs trained by GD and Section~\ref{subsec:fixed-limits} discusses the consequences for fast transfer. We defer some technical details to Appendices \ref{sec:assumptions} and \ref{app:mlp}.

\subsection{Tensor Programs: definition and first-order limit}\label{subsec:tp-definitions}
 
We follow the notation of \citep{yang2020tensor}. For a vector $x\in\R^n$, we write $x_\alpha$ for its $\alpha$th coordinate, $\alpha\in[n]$. The program is fixed as $n\to\infty$: its numbers of commands, vectors, matrices, scalars, and nonlinearities do not depend on $n$. For clarity we write all hidden widths as $n$; the variable-width extension replaces $n$ by the width of the relevant side of each matrix~\citep[Appendix~F]{yang2020tensor}.

\paragraph{$\NETSOR^{\top+}$ programs.} A $\NETSOR^{\top+}$ program begins with three collections of initial variables: matrices $\mathcal W$, vectors $\mathcal V$, and scalars $\mathcal C$. These collections are mutually independent. Each matrix $W\in\mathcal W$ has i.i.d.\ $\cN(0,\sigma_W^2/n)$ entries, and distinct matrices are independent. The coordinate slices of the initial vectors are i.i.d.\ draws from a fixed joint Gaussian law, allowing dependence among initial vectors at the same coordinate. The initial scalars converge almost surely to deterministic limits. Starting from these variables, the program constructs new vectors and scalars through a finite sequence of commands.

\begin{definition}[{$\NETSOR^{\top+}$ program; \citealp[Definition~E.1]{yang2020tensor}}]\label{def:netsor-t-plus}
A $\NETSOR^{\top+}$ program generates vectors and scalars from initial scalars $\mathcal C$, vectors $\mathcal V$, and matrices $\mathcal W$ using three commands:
\begin{itemize}[leftmargin=*,itemsep=0pt,topsep=0pt]
    \item \textbf{MatMul:} For $W\in\mathcal W$ and a previously computed vector $x$, form $Wx$ or $W^\top x$.

    \item \textbf{Nonlin$^+$:} Given previous vectors $x^1,\ldots,x^k$ and scalars $\theta_1,\ldots,\theta_l$, form $\phi(x^1,\ldots,x^k;\theta_1,\ldots,\theta_l)$ coordinatewise for a fixed $\phi:\R^k\times\R^l\to\R$. 

    \item \textbf{Moment:} From the same inputs, form the scalar $\frac1n\sum_{\alpha=1}^n\phi(x^1_\alpha,\ldots,x^k_\alpha;\theta_1,\ldots,\theta_l)$.
\end{itemize}
\end{definition}

Programs without scalars form the sublanguage $\NETSOR^\top$~\citep[Definition~2.1]{yang2020tensor}. They use only \emph{MatMul} and \emph{Nonlin}, the special case of \emph{Nonlin$^+$} without scalar arguments. In both languages, initial vectors and outputs of \emph{MatMul} commands are called \emph{G-vars}. Every other vector is a coordinatewise function of G-vars and scalars, so all high-dimensional randomness enters through the G-vars.

\begin{example}[Training an MLP]\label{ex:mlp-program}
The commands of Definition~\ref{def:netsor-t-plus} express GD training of MLPs~\citep{yang2021tensor}. Preactivations $Wh$ and backpropagated signals $W^\top g$ are \emph{MatMul} outputs; activations, their derivatives, and other coordinatewise operations are \emph{Nonlin$^+$} outputs; and coordinate averages, such as the readout $\frac1n\sum_\alpha v_\alpha h_\alpha$, are \emph{Moment} outputs. Weight updates require no new matrices: each update is a sum of outer products of computed vectors, so a trained matrix applied to a vector equals the initial matrix applied to it plus a linear combination of earlier vectors, with coefficients computed from \emph{Moments}. These coefficients and loss derivatives thus enter the vectors that are multiplied by the weights at the next step, so training is a $\NETSOR^{\top+}$ program in which scalars feed into later \emph{MatMul} commands. 
Because the program has fixed length, the depth, the dataset, and the number $T$ of training steps stay fixed as $n\to\infty$. Appendix~\ref{sec:model} gives the programs for the MLPs studied here.
\end{example}

\paragraph{The first-order master theorem.} The first-order limit associates a random variable $Z^x\in\R$ with each vector $x$ and a deterministic value $\mathring\theta$ with each scalar $\theta$. The joint law of the variables $Z^x$ describes the limiting empirical distribution of the program's vector coordinates.
 
\begin{theorem}[First-order master theorem~\citep{yang2020tensor}; informal]\label{thm:master-informal}
Consider a $\NETSOR^{\top+}$ program with pseudo-Lipschitz nonlinearities. As $n\to\infty$, for every finite list of vectors $x^1,\ldots,x^k$ of the program and every pseudo-Lipschitz function $\psi$,
\begin{equation}
\textstyle\frac1n\sum_{\alpha=1}^n\psi\bigl(x^1_\alpha,\ldots,x^k_\alpha\bigr)\to\E\,\psi\bigl(Z^{x^1},\ldots,Z^{x^k}\bigr)\qquad\text{almost surely},
\end{equation}
and every scalar $\theta$ of the program converges almost surely to $\mathring\theta$.
\end{theorem}
 
Thus, empirical averages of coordinatewise observables converge to expectations under the joint limiting law. Appendix~\ref{subsec:firstorder} states the precise theorem and the recursion that defines $Z^x$ and $\mathring\theta$. 

\subsection{A central limit theorem for Tensor Programs}\label{subsec:tp-clt}
 
Theorem~\ref{thm:master-informal} identifies the first-order limit of a Tensor Program. We now characterize the fluctuations of its scalars around their limits at scale $n^{-1/2}$.

\paragraph*{Split programs.} We work with a subclass of $\NETSOR^{\top+}$ programs, called \emph{split} programs, in which all matrix-vector products precede the computation of scalars.
 
\begin{definition}[Split program]\label{def:split-program}
A finite $\NETSOR^{\top+}$ program $\Pi_n$ is \emph{split} if its commands can be organized into two consecutive blocks, $\Pi_n=\pi_1\mid\pi_2$, with the following properties:
\begin{enumerate}[leftmargin=*,itemsep=0pt,topsep=0pt]
 \item The \emph{Gaussian phase} $\pi_1$ contains all initial vectors and all \emph{MatMul} commands. It   is therefore a $\NETSOR^\top$ program. This phase generates every G-var of $\Pi_n$.
 \item The \emph{scalar phase} $\pi_2$ contains only \emph{Nonlin$^+$} and \emph{Moment} commands. This phase generates every noninitial scalar.
\end{enumerate}
\end{definition}

Thus, scalars are computed only after the last matrix-vector product and never enter one. Equivalently, a split program is a $\NETSOR^\top$ program followed by \emph{Nonlin$^+$} and \emph{Moment} commands. Remark~\ref{rem:scope} below describes the computations and training algorithms this class covers.
 
\paragraph{The second-order master theorem.} We impose the following regularity conditions on the nonlinearities and initial scalars.
 
\begin{assumption}[Regularity]\label{ass:tp-main}
Let $K$ denote the number of G-vars of the program $\Pi_n$.
\begin{enumerate}[label=(\roman*),leftmargin=*,itemsep=0pt,topsep=0pt]
\item Every nonlinearity of $\Pi_n$, in \emph{Nonlin}, \emph{Nonlin$^+$}, or \emph{Moment} commands, is $C^{3K}$ in all of its arguments, and all its derivatives of order at most $3K$ have polynomial growth.
\item The vector $c_n$ of initial scalars is independent of the initial matrices and vectors and satisfies a joint central limit theorem, $\sqrt n\,(c_n-\mathring c)\Rightarrow\cN(0,\Sigma_c)$.
\end{enumerate}
\end{assumption}

Smooth functions whose derivatives have at most polynomial growth, including $\tanh$ and polynomials, satisfy condition~(i). Deterministic initial scalars satisfying $c_n-\mathring c=o(n^{-1/2})$ satisfy condition~(ii) with $\Sigma_c=0$; in particular, this holds for scalars that are fixed independently of $n$. Definition~\ref{def:gaussian-setup} in the appendix gives the precise formulation of condition~(ii).

\begin{theorem}[Second-order master theorem]\label{thm:scalar-clt}
Let $\Pi_n$ be a split $\NETSOR^{\top+}$ program that satisfies Assumption~\ref{ass:tp-main}, and let $Y_n$ be a fixed finite list of its scalars, with first-order limits $\mathring y$. Then
\begin{equation}\label{eq:scalar-clt}
\sqrt n\,(Y_n-\mathring y)\Rightarrow\cN(0,\Sigma_Y),
\end{equation}
where $\Sigma_Y$ is computed by an explicit finite recursion~\eqref{eq:SigmaRec2} over the G-vars of $\Pi_n$, initialized by $\Sigma_c$.
\end{theorem}

Since $Y_n$ is an arbitrary finite list, the theorem applies jointly to losses and predictions on a fixed dataset, and by the delta method, to smooth functions of these quantities (Corollary~\ref{cor:smooth-functional}). The theorem itself does not assert $\Sigma_Y$ is always nondegenerate; however, for the case of polynomial MLP, Theorem~\ref{thm:polynomial-mlp-clt-main}  below shows that the limiting variance is positive at all but finitely many learning rates.  

\begin{remark}[Scope of Theorem~\ref{thm:scalar-clt}]\label{rem:scope}
At initialization, no scalar enters the matrix-vector products of a forward and backward pass of an MLP, or of any architecture expressible in $\NETSOR^\top$~\citep{yang2020tensor}. The empirical NNGP and neural tangent kernels on a fixed dataset are computed from averages at the end, so the whole computation is a split program (Definition~\ref{def:split-program}). Theorem~\ref{thm:scalar-clt} then gives a joint CLT for these kernels, for activations such as $\tanh$. Gradient-based training can be written as a split program when the scalars that enter later \emph{MatMul} commands (Example~\ref{ex:mlp-program}) factor out of them. This holds for polynomial activations and a polynomial loss, as $W(\theta x)=\theta\,Wx$ and $\sigma(h+\theta u)=\sum_k\theta^k\sigma^{(k)}(h)\,u^k/k!$ is a finite sum (Proposition~\ref{prop:eta-poly}). This covers any fixed number of full-batch GD steps (Section~\ref{subsec:mlp}) and minibatch SGD with momentum on fixed minibatches.
\end{remark}

\paragraph{Proof sketch.} We reveal the G-vars one at a time in command order (Appendix~\ref{app:second-order-TP}).
\begin{enumerate}[label=\emph{Step~\arabic*.},leftmargin=*,itemsep=1pt,topsep=1pt]
\item \emph{Gaussian conditioning.} Let the next G-var be $Wx$. Conditionally on the previous variables,
\[
W\overset{d}{=}\E[W\mid\text{past}]+(I-P_L)\,\widetilde W\,(I-P_R),
\]
where $\widetilde W$ is an independent copy of $W$, and $P_R$ and $P_L$ are the orthogonal projections onto the spans of the vectors already multiplied by $W$ and by $W^\top$, respectively~\citep{bolthausen2014iterative,bayati2011dynamics}. So $Wx$ is its conditional mean plus the Gaussian vector $\widetilde W(I-P_R)x$ with i.i.d.\ coordinates, minus the projection of this vector by $P_L$. As $P_L$ has finite rank and $\widetilde W$ is independent of the past, this projection has coordinates of order $n^{-1/2}$ and vanishes in the first-order limit~\citep[Lemma~L.22]{yang2020tensor}.
\item \emph{One-step CLT.} Write $g:=\widetilde W(I-P_R)x$ and $\bar g:=\E[Wx\mid\text{past}]+g$, so that $Wx=\bar g-P_Lg$. Let the columns of $U$ be the vectors already multiplied by $W^\top$, and let $u_\alpha^\top$ be the $\alpha$th row of $U$. Then $P_Lg=U(U^\top U)^{-1}U^\top g$, and a Taylor expansion of a smooth $\varphi$ in $P_Lg$ gives
\begin{equation}\label{eq:sketch-taylor}
\frac1n\sum_\alpha\varphi\bigl((Wx)_\alpha\bigr)
=\frac1n\sum_\alpha\varphi(\bar g_\alpha)
-\Bigl[\frac1n\sum_\alpha\varphi'(\bar g_\alpha)\,u_\alpha^\top\Bigr]
\Bigl(\frac{U^\top U}{n}\Bigr)^{-1}
\frac1n\sum_\alpha u_\alpha g_\alpha
+O_{\mathbb P}(n^{-1}).
\end{equation}
 Given the past, the $g_\alpha$ are i.i.d.\ Gaussian, so the first average and $\frac1n\sum_\alpha u_\alpha g_\alpha$ are sums of conditionally independent terms. The latter is of order $n^{-1/2}$, while the bracket and $U^\top U/n$ converge to deterministic limits. So the $P_L$ term contributes to the CLT. By a conditional CLT, $\sqrt n$ times the deviation of the average from its conditional mean converges to a Gaussian vector independent of the past (Lemma~\ref{lem:projected-clt}).
\item \emph{Induction.} The conditional means are again averages over earlier G-vars, so we track them as well. Each new average involves only earlier G-vars, so only finitely many averages are added (Lemma~\ref{lem:finite}). Keeping the linear terms of a Taylor expansion at each G-var gives a linear recursion for their fluctuations, driven by the independent Gaussian vectors of Step~2. The covariance recursion~\eqref{eq:SigmaRec2} follows (Theorem~\ref{thm:secondorder}).
\end{enumerate}
 
\begin{remark}[Why split programs?]\label{rem:why-split}
The inverse in~\eqref{eq:sketch-taylor} requires the Gram matrix of the earlier queries to have a positive-definite limit (Proposition~\ref{ass:rank}). This holds under \emph{rank stability} (Assumption~\ref{ass:rank-stability}), which is automatic for $\NETSOR^\top$ programs~\citep[Theorem~6.3 and Remark~E.14]{yang2020tensor} and hence for split programs, but can fail once scalars enter the queries. 
For the first-order limit in Theorem~\ref{thm:master-informal}, the scalars in the queries can be replaced by their limits. The replacement changes every average over coordinates only by $o(1)$, as the nonlinearities are pseudo-Lipschitz and the matrices have bounded operator norm. For the CLT, this replacement is not allowed, as the scalars differ from their limits by order $n^{-1/2}$. Restricting to split programs therefore avoids assuming rank stability. We expect that Theorem~\ref{thm:scalar-clt} can be generalized to rank-stable $\NETSOR^{\top+}$ programs, hence to MLPs with general smooth activations: Remark~\ref{rem:smooth-activations} sketches how the reduction of GD training to a split program extends to smooth non-polynomial activations such as tanh and GeLU.
\end{remark}

\subsection{Learning-rate transfer for $\mu$P MLPs}\label{subsec:mlp}
 
Now we consider the special case of an MLP with $L-1$ hidden layers of width $n$ and polynomial activation $\sigma$,
trained on fixed data $X=(x_1,\dots,x_m)\in\R^{d\times m}$ with labels $y\in\R^{1\times m}$ (we take a single output for simplicity; Appendix~\ref{sec:model} allows multiple outputs). At step $t$, its weights are $W_1^t\in\R^{n\times d}$, $W_i^t\in\R^{n\times n}$ for $2\le i\le L-1$, and $V^t\in\R^{1\times n}$, and its hidden-layer activations and predictions are
\[
H_1^t=\sigma(d^{-1/2}W_1^tX),\qquad
H_i^t=\sigma(n^{-1/2}W_i^tH_{i-1}^t),\qquad
F_n^t=n^{-1}V^t H_{L-1}^t,
\]
where $2\le i\le L-1$ and $\sigma$ acts entrywise. Thus $H_i^t\in\R^{n\times m}$ contains the outputs of layer $i$ on the $m$ training inputs, and $F_n^t\in\R^{1\times m}$ contains their predictions. The weights are initialized independently with centered Gaussian entries of fixed variances $\sigma_{W_i}^2$ and $\sigma_V^2$.
 
For a polynomial loss $\ell(F,y)$, we train for $T$ full-batch GD steps using the $\mu$P updates
$\theta^{t+1}=\theta^t-\eta n\nabla_\theta\ell(F_n^t,y)$
for each weight matrix $\theta$ (Appendix~\ref{app:mlp}). We define $\cL_n(\eta):=\ell(F_n^T(\eta),y)$ as the training loss after $T$ steps with learning rate $\eta$, and write $\cL_\infty(\eta)$ for its infinite-width limit. Thus $\phi_n=\cL_n$ in Section~\ref{sec:background}. Below, $d,m,L,T$ remain fixed as $n\to\infty$. 

\begin{theorem}[Fluctuations of the loss curve]\label{thm:polynomial-mlp-clt-main}
Under the setup above, there exists a degree $D$ such that $\cL_n(\eta)$ is a degree-$D$ polynomial in the learning rate whose coefficients $\cL_n^{(k)}$ are scalar observables of a split $\NETSOR^{\top+}$ program independent of $\eta$. Consequently,
\[
 \cL_n(\eta)=\sum_{k=0}^D\eta^k\cL_n^{(k)}, \qquad \sqrt n(\cL_n-\cL_\infty) \Rightarrow \mathbb G(\eta)=\sum_{k\le D}\eta^k\mathbb G_k,
\]
where $\{ \mathbb G_k \}$ is the joint Gaussian limit of the rescaled coefficients $\{ \cL_n^{(k)} \}$ (Theorem~\ref{thm:scalar-clt}). The convergence holds jointly with its derivatives and uniformly on compact sets. 

Furthermore, if (i) $\lim_n \tfrac{1}{n} (H_{L-1}^0)^\top H^0_{L-1} \succ 0$, (ii) $\sigma_V^2 >0$, and (iii) $\nabla_F\ell(0,y)\ne0$, then $s^2(\eta):=\operatorname{Var}\mathbb G(\eta)>0$ for all but at most $2D$ values of $\eta$.
\end{theorem}

Conditions~(i)--(iii) concern only the initialization. At $\eta=0$, the weights do not move, and the loss fluctuates only through the initial predictions $F_n^0=n^{-1}V^0H_{L-1}^0$, which tend to $0$. As the output layer $V^0$ has independent $\cN(0,\sigma_V^2)$ entries, this gives
\[
s^2(0)=\sigma_V^2\,\nabla_F\ell(0,y)\Bigl(\lim_n \tfrac{1}{n} (H_{L-1}^0)^\top H^0_{L-1}\Bigr)\nabla_F\ell(0,y)^\top,
\]
which (i)--(iii) make positive. As $s^2$ is a polynomial of degree at most $2D$, it then vanishes at no more than $2D$ points. Condition~(iii) excludes degenerate labels such as $y=0$ for the square loss. Condition~(i) means that the outputs of the last hidden layer on the $m$ training inputs are linearly independent in the limit. If $\sigma$ is non-constant and all $\sigma_{W_i}^2>0$, it suffices that $H_1^0$ has linearly independent columns for some $W_1^0$, which is preserved by later layers. The same results hold for the loss on a fixed finite set of validation inputs, with (i) and (iii) imposed on these inputs. Since Theorem~\ref{thm:polynomial-mlp-clt-main} controls the whole curve uniformly at rate $n^{-1/2}$, it yields the loss and HP gaps~\eqref{eq:ab} specified by the following corollary.
 
\begin{figure}[t]
\vspace{-2mm}
\centering
\panel{0.324}{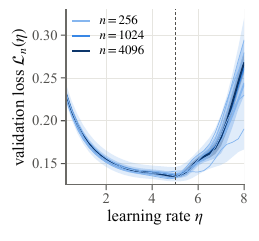}{0.558}{\textbf{(a)} Loss curves concentrate}%
\panel{0.306}{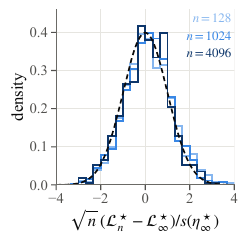}{0.593}{\textbf{(b)} Optimal loss: centered Gaussian}%
\panel{0.397}{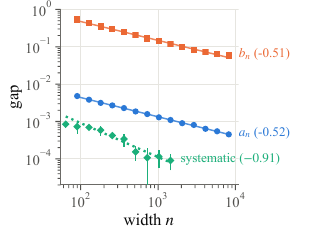}{0.506}{\textbf{(c)} Gaps decay as $n^{-1/2}$}
\vspace{-1mm}
\caption{\small Fixed-horizon fluctuations of a 3-layer $\mu$P MLP (tanh, $T=4$ GD steps, validation loss; widths $64$ to $8192$). \textbf{(a)} Mean $\pm2$ s.d.\ over $128$ initializations, and five single runs at $n=256$; the dotted line marks $\eta_\infty^\star$. \textbf{(b)} The rescaled optimal loss matches the standard normal density (dashed) at every width. A width-$8192$ network has lower optimal loss than an independent width-$128$ network with probability $0.55$. \textbf{(c)} The loss gap $a_n$ and the HP gap $b_n$ decay as $n^{-1/2}$ (fitted exponents in parentheses). The systematic (one-sided) part $\E\cL_n^\star-\cL_\infty^\star$ ($\pm2$ s.e.)\ is consistent with $n^{-1}$ and lies well below $a_n$.}
\label{fig:tp}
\vspace{-1mm}
\end{figure}

\begin{corollary}[Rates at a fixed horizon]\label{cor:mlp-rates}
Suppose $\cL_\infty$ has a unique minimizer $\eta_\infty^\star\in\operatorname{int}\mathcal E$ with $\mu=\cL_\infty''(\eta_\infty^\star)>0$ and $s(\eta_\infty^\star)>0$. Then
\begin{equation}\label{eq:mlp-rates}
\sqrt n\,(\cL_n^\star-\cL_\infty^\star)\Rightarrow\cN\bigl(0,s^2(\eta_\infty^\star)\bigr),
\qquad
\sqrt n\,(\eta_n^\star-\eta_\infty^\star)\Rightarrow-\frac{\mathbb G'(\eta_\infty^\star)}{\mu}.
\end{equation}
In particular $a_n\asymp_{\mathbb P}n^{-1/2}$ and $b_n=O_{\mathbb P}(n^{-1/2})$, so $\mu b_n^2=O_{\mathbb P}(n^{-1})=o_{\mathbb P}(a_n)$. Moreover, if $\cL_n^\star$ and $\cL_{n'}^\star$ come from independent initializations at widths $n\le n'$, then $\mathbb P\{\cL_{n'}^\star<\cL_n^\star\}\to\frac12$ as $n\to\infty$.
\end{corollary}
The proof of Corollary~\ref{cor:mlp-rates} uses only that the loss is a polynomial in the HP with coefficients that satisfy a joint CLT. Under the same assumptions on the limiting loss curve, the rates therefore extend to other HPs that enter the training dynamics polynomially, such as momentum or weight decay. Under a local tightness condition, Appendix~\ref{app:mlp} extends Corollary~\ref{cor:mlp-rates} to degenerate minima of any finite order (Theorem~\ref{thm:polynomial-mlp-rates-main}). While the corollary requires polynomial nonlinearities, Figure~\ref{fig:tp} illustrates that the rate predictions remain accurate on a three-layer µP network with tanh activation.

\subsection{What a fixed horizon cannot capture}\label{subsec:fixed-limits}
 
The mechanism behind Corollary~\ref{cor:mlp-rates} is generic. A random perturbation of size $\epsilon$ of a function with a nondegenerate minimum moves the minimizer and the minimum value by $O(\epsilon)$. The unperturbed function, evaluated at the new minimizer, changes only by $O(\epsilon^2)$, since it is stationary at its own minimum. Taking $\epsilon=n^{-1/2}$ therefore yields $a_n\asymp n^{-1/2}$ and $\mu b_n^2\asymp n^{-1}$. At a fixed horizon, the criterion $\mu b_n^2=o(a_n)$ in \cite{ghosh2025understanding} thus follows automatically whenever a nondegenerate infinite-width limit exists, and therefore cannot distinguish HPs that transfer well from those that do not.
 
More importantly, the premise stated in the introduction that larger models perform better breaks down in the fixed-$T$ asymptotics. In this regime, the leading finite-width correction is a centered Gaussian fluctuation of order $n^{-1/2}$: increasing width reduces variance, but does not systematically improve performance. In Figure~\ref{fig:tp}, for instance, a network of width $8192$ outperforms an independent one of width $128$ with probability only $0.55$, close to the limit $1/2$ given by Corollary~\ref{cor:mlp-rates}. This violates the loss monotonicity in scale assumed by \cite{ghosh2025understanding} and observed in the scaling-law literature \cite{kaplan2020scaling,hoffmann2022training}. A systematic (one-sided) improvement appears only at the next order, approximately $n^{-1}$ in Figure~\ref{fig:tp}(c), consistent with the variance-limited $1/n$ correction to the initialization-averaged loss in \cite{bahri2024explaining}; this decay is much faster than the power laws in model size observed empirically. Averaging over initializations suppresses the leading fluctuation and exposes systematic finite-width corrections, but resolving the $n^{-1}$ effect requires a number of seeds that grows at least linearly with $n$, which multiplies the cost of every run in the compute accounting of Section~\ref{sec:background}. Furthermore, the resulting gain is of the same order as the ``transfer cost'' $\mu b_n^2\asymp n^{-1}$. Hence the condition $\mu b_n^2=o(a_n)$ is satisfied only because $a_n$ is dominated by the zero-mean fluctuation, rather than by a genuine systematic benefit from scale.

We therefore argue that the relevant regime for HP transfer is one in which training time is not fixed as the model size grows. This aligns with compute-optimal scaling, in which the number of training tokens increases with the number of parameters~\citep{hoffmann2022training,dey2026don}, so a theory of $\mu$-transfer should allow $T\to\infty$ jointly with $n\to\infty$. No general  Tensor Program theory currently covers such diverging horizons; in the next section we therefore turn to a simple model in which this joint limit can be analyzed explicitly.

\begin{remark}[Fixed vs.~common horizon]\label{rem:common-horizon}
In practice, the loss vs.~learning-rate curves are often computed by training all widths for the same number of gradient steps \cite{yang2022tensor,bordelon2024depthwise,yang2024tensor}. However, this does not imply the fixed-$T$ asymptotics of Tensor Program theory \cite{yang2020tensor,yang2021tensor} that we analyze in Section~\ref{sec:tp}, which describe only the regime $T\ll n$ (since $n\to\infty$ with $T$ fixed; e.g., $T=4$ and widths $64$ to $8192$ in Figure~\ref{fig:tp}). In such a small-$T$ setting, the leading finite-$n$ correction is a centered CLT fluctuation, and thus wider is not reliably better (Corollary~\ref{cor:mlp-rates}). In contrast, \cite{yang2022tensor} reports a monotone gain from scale, which indicates that their (fixed) training time is not small compared with the width. Indeed, their experiments compare widths at a common but long horizon (e.g., widths $256$ to $32{,}768$ trained for over $10^9$ tokens in their Figure~8), and this regime mismatch is acknowledged in \cite[footnote~27]{yang2022tensor}. As we will see in Section~\ref{sec:slr}, this setting falls more naturally under the common-horizon regime (i.e., models of different widths are trained for the same number of steps $T$, but $T$ is not small compared with $n$ --- see Section~\ref{sec:background}), which TP theory does not cover. In particular, for $\rho>1$, the one-sided capacity bias dominates the centered fluctuation, and the wider model has lower loss with probability tending to one (see Theorem~\ref{thm:growing-fast-transfer-main} and Proposition~\ref{prop:prescribed-informal}(ii)).
\end{remark}

%% file: sketched_lr_main.tex
\section{Sketched linear regression under growing horizons}\label{sec:slr}

Since no general theory describes the limit of neural computations at a diverging training horizon, in this section we study the simplest model in which width and training horizon can grow jointly while the trajectory remains tractable: sketched linear regression trained by (stochastic) gradient descent. We consider power-law covariates and targets, one of the canonical settings in the theory of scaling laws~\cite{maloney2022solvable,bahri2024explaining,bordelon2024dynamical,paquette2024phases,lin2024scaling,defilippis2024dimension}. Under joint width--horizon scaling, this model captures two features of large-scale pretraining that the fixed-$T$ regime misses:
\begin{enumerate}[label=(\roman*),leftmargin=*,itemsep=0pt,topsep=0pt]
\item the single-run loss decreases monotonically with scale, 
and the fluctuation across independent runs typically enters the scaling law only at lower order;
\item the optimal learning rate increases with the batch size~\cite{goyal2017accurate,malladi2022sdes}, up to a critical batch size~\cite{mccandlish2018empirical}, and decreases with the training horizon~\cite{shen2024power,bjorck2024scaling}.
\end{enumerate}
We show how these features arise from different mechanisms in the optimization dynamics, and discuss their implications for fast transfer. 
Section~\ref{subsec:slr-model} introduces the model and the two algorithms we analyze, population GD and online SGD. Section~\ref{subsec:slr-population} studies population GD, the large-batch limit of online SGD. We show that in the diverging-$T$ setting, a positive finite-width bias creates a monotone gain from scale, and we characterize when transfer saves compute. However, the optimal learning rate drifts to the maximal stable value, unlike the interior optima observed in practice. Section~\ref{subsec:sgd} turns to online SGD, where gradient noise keeps the optimal learning rate away from this edge. 
We discuss the roles of label noise, batch size, and learning rate schedule, and identify suitable scaling conditions under which the optimal learning rate is predictable from small-scale runs.

\subsection{Setting: (S)GD on sketched linear regression}\label{subsec:slr-model}
 
\paragraph{Data and model.} We consider linear regression with Gaussian inputs $x\sim\cN(0,\Sigma)$, where the covariance is normalized so that $\|\Sigma\|_{\op}=1$, and labels $y=\langle x,w^\star\rangle+\varepsilon$ with independent noise $\varepsilon\sim\cN(0,\sigma^2)$. The dimension $d$ may be infinite, provided $\tr\Sigma<\infty$ (Appendix~\ref{app:slr-details}). A width-$n$ sketched linear model predicts through a Gaussian sketch $W_n\in\R^{n\times d}$,
\begin{equation*}
f_n(x;\theta)=\langle W_nx,\theta\rangle,\qquad\theta\in\R^n,\qquad(W_n)_{ij}\stackrel{\mathrm{i.i.d.}}{\sim}\cN(0,1/n),
\end{equation*}
so that $n$ is both the number of random features and the number of trainable parameters. We measure performance by the excess population loss
\begin{equation*}
L_n(\theta):=\tfrac12\E\bigl[(f_n(x;\theta)-\langle x,w^\star\rangle)^2\mid W_n\bigr]=\tfrac12\bigl\|\Sigma^{1/2}(W_n^\top\theta-w^\star)\bigr\|^2,
\end{equation*}
which is the population squared loss minus its irreducible part $\sigma^2/2$. Let $b:=\Sigma^{1/2}w^\star$ and $A_n:=\Sigma^{1/2}W_n^\top W_n\Sigma^{1/2}$; 
as $n\to\infty$, $A_n\to\Sigma$ and the sketched model recovers the unsketched model $\langle x,w\rangle$.
 
\paragraph{Source and capacity.} We state our results under the following power-law assumption~\citep{caponnetto2007optimal}.
 
\begin{assumption}[Source-capacity condition]\label{assump:source-capacity}
In an eigenbasis of $\Sigma$, the eigenvalues and the coordinates $b_j=\sqrt{\lambda_j}\,w_j^\star$ satisfy $\lambda_j=j^{-\alpha}$ and $b_j^2=j^{-\beta}$, with $\alpha,\beta>1$. We set $\rho:=\frac{\beta-1}{\alpha}$ and $s:=1-\frac1\alpha\in(0,1)$.
\end{assumption}
 
The capacity exponent $\alpha$ sets how fast the spectrum decays, and the source exponent $\beta$ sets how fast the energy $b_j^2$ of the target decays across eigendirections; the condition $\alpha,\beta>1$ ensures that $\tr\Sigma<\infty$ and that the target $\langle x,w^\star\rangle$ has finite variance $\|b\|^2$. The difficulty of the problem is governed by $\rho$: after a cumulative learning rate $u$, the infinite-width loss decays as $u^{-\rho}$ (see~\eqref{eq:sgd-memory} below), so larger $\rho$ means an easier problem. Moreover, $\rho>1$ exactly when $w^\star$ has finite norm, $\|w^\star\|^2=\sum_jj^{\alpha-\beta}<\infty$; for $\rho\le1$, the label $y$ is defined as an $L^2$ limit (Appendix~\ref{app:slr-details}). 
 
\paragraph{Population gradient descent.} We analyze two algorithms, both started from $\theta_0=0$. For an iterate $\theta_t$, the residual $r_t:=\Sigma^{1/2}(W_n^\top\theta_t-w^\star)$ starts from $r_0=-b$, and we may write $L_n(\theta_t)=\frac12\|r_t\|^2$. The first algorithm is population GD with a constant learning rate $\eta$,
\begin{equation}\label{eq:gd-update}
\theta_{t+1}=\theta_t-\eta\nabla L_n(\theta_t),\qquad\theta_0=0,
\end{equation}
which idealizes training with very large batches. We write $L_{n,T}(\eta):=L_n(\theta_T)$ for its loss after $T$ steps. The infinite-width limit $L_{\infty,T}(\eta)$ is the loss of the same GD on the unsketched model $\langle x,w\rangle$ from $w_0=0$. Each GD step multiplies the residual by $I-\eta A_n$, so (Appendix~\ref{app:slr-details})
\begin{equation}\label{eq:gd-loss}
L_{n,T}(\eta)=L_T(A_n,\eta),\qquad L_{\infty,T}(\eta)=L_T(\Sigma,\eta),\qquad L_T(A,\eta):=\tfrac12\bigl\langle b,(I-\eta A)^{2T}b\bigr\rangle.
\end{equation}
The population gradient does not involve the label noise, so these losses do not depend on $\sigma$, and their only randomness comes from the sketch $W_n$. At infinite width, GD converges only for $\eta<2/\lambda_{\max}(\Sigma)=2$, which we refer to as the \textit{stability edge}.
 
\paragraph{Online SGD.} The second algorithm uses stochastic gradients. At each step $t$, online SGD draws $B$ fresh independent observations $(x_{t,i},y_{t,i})_{i\le B}$ and updates
\begin{equation}\label{eq:sgd-update}
\theta_{t+1}=\theta_t-\frac{\eta_t}{B}\sum_{i=1}^B\bigl(f_n(x_{t,i};\theta_t)-y_{t,i}\bigr)\,W_nx_{t,i},\qquad\theta_0=0,
\end{equation}
where $(\eta_t)_{t\ge0}$ is a deterministic learning rate schedule. We denote by $L^{\rm SGD}_{n,T}(\eta):=L_n(\theta_T)$ the loss after $T$ steps with learning rates $\eta=(\eta_t)_{t<T}$, and by $\bar L^{\rm SGD}_{n,T}(\eta):=\E[L^{\rm SGD}_{n,T}(\eta)\mid W_n]$ its expectation over the samples. With a slight abuse of notation, we also write $\eta\in\R_{>0}$ for the constant learning rate $\eta_t=\eta$, $t<T$. All schedules are evaluated with the same sketch and samples, so $L^{\rm SGD}_{n,T}$ is a random function of the schedule, which we call the loss of a \emph{single run}. For a schedule $\eta=(\eta_t)_{t<T}$ and $t\le r$, we write $\eta_{t:r}:=\sum_{t\le u<r}\eta_u$ for the cumulative learning rate from step $t$ to step $r$, and $\eta_{t:r}(x)$ for a family of schedules $\eta(x)$; in particular, $\eta_{0:T}$ is the total cumulative learning rate. 
 
\paragraph{The expected SGD loss.} Since each batch is independent of the past, the mean residual follows population GD: 
$
\E[r_{t+1}\mid W_n]=(I-\eta_tA_n)\,\E[r_t\mid W_n].
$
The expected loss also depends on the covariance of the residual, whose evolution is tractable for Gaussian inputs~\cite{bordelon2022learning,paquette2024phases}. Define
$
q_t(\lambda):=(1-\eta_t\lambda)^2+\frac{\eta_t^2\lambda^2}B,  Q_{t:r}:=\prod_{t\le u<r}q_u(A_n), \kappa(r,t):=\frac{\eta_t^2}B\tr\bigl(A_n^2Q_{t+1:r}\bigr),
$
with $Q_{r:r}=I$. Then the expected loss solves the discrete Volterra equation (Proposition~\ref{prop:sgd-volterra})
\begin{equation}\label{eq:sgd-volterra-main}
2\bar L^{\rm SGD}_{n,r}(\eta)=\langle b,Q_{0:r}b\rangle+\sum_{t<r}\kappa(r,t)\bigl(2\bar L^{\rm SGD}_{n,t}(\eta)+\sigma^2\bigr),\qquad0\le r\le T.
\end{equation}
The first term propagates the initial residual. In the sum, $2\bar L^{\rm SGD}_{n,t}(\eta)$ and $\sigma^2$ are the noise injected at step $t$ by minibatch sampling and by label noise, respectively, and $\kappa(r,t)$ measures how much of this noise remains at step $r$. 
Importantly, the expected loss alone is insufficient to reason about transfer --- we also need to characterize the single-run loss curves from which the learning rate is selected. We therefore develop a novel Volterra description (with a random kernel) of the loss fluctuation --- see Appendix~\ref{app:sgd-chaos}. 
Sections~\ref{subsec:sgd-noiseless}--\ref{subsec:sgd-schedules} identify joint scalings of $n$, $T$, and $B$ in three settings:

\begin{itemize}[leftmargin=*,itemsep=0pt,topsep=0pt]
\item \emph{Noiseless labels} (Section~\ref{subsec:sgd-noiseless}). For $\sigma=0$, all noise comes from minibatch sampling and is proportional to the current loss. We tune a constant learning rate $\eta$.
\item \emph{Label noise at a constant learning rate} (Section~\ref{subsec:sgd-constant}). For $\sigma>0$, a fixed amount of noise enters at every step, and the learning rate must shrink with the horizon to damp it. 
\item \emph{Label noise with decaying schedules} (Section~\ref{subsec:sgd-schedules}). Decaying learning rate suppresses the label noise injected late in training. We tune the normalized peak $x$ of a decaying learning-rate schedule.
\end{itemize}
For both algorithms, the loss $\phi_n$ of Section~\ref{sec:background} is the loss of a single run, $L_{n,T}$ or $L^{\rm SGD}_{n,T}$. 
 
\paragraph{Power-law asymptotics.} All loss formulas below are governed by two power laws. With $c(v):=\Gamma(v)/(\alpha2^v)$ for $v>0$, as $u\to\infty$,
\begin{equation}\label{eq:sgd-memory}
\langle b,e^{-2u\Sigma}b\rangle\sim c(\rho)\,u^{-\rho},\qquad\tr\bigl(\Sigma^2e^{-2u\Sigma}\bigr)\sim c(1+s)\,u^{-(1+s)}.
\end{equation}
The first quantity is twice the infinite-width loss of gradient flow after a cumulative learning rate $u$, which therefore decays as $u^{-\rho}$~\citep{yao2007early,caponnetto2007optimal}: by then, gradient flow has fitted the $\asymp u^{1/\alpha}$ directions with $\lambda_j\gtrsim1/u$. 
The second quantity controls how long SGD remembers its noise. When $\eta_u\lambda$ is small, $q_u(\lambda)\approx e^{-2\eta_u\lambda}$, so $\kappa(r,t)\approx\frac{\eta_t^2}{B}\tr\bigl(A_n^2e^{-2\eta_{t+1:r}A_n}\bigr)$: the noise injected at step $t$ decays as a power of the cumulative learning rate $u=\eta_{t+1:r}$ that remains, and its leading contribution comes from the $\asymp u^{1/\alpha}$ directions with $\lambda_j\asymp1/u$. The same asymptotics hold with $A_n$ in place of $\Sigma$ when the width is sufficiently large relative to $u$ (Lemmas~\ref{lem:sgd-window} and~\ref{lem:sgd-filters}).

\subsection{Population gradient descent}\label{subsec:slr-population}
 
We first study population GD~\eqref{eq:gd-update}, the large-batch limit of online SGD. Throughout this subsection, we optimize the learning rate over $\eta\in[1,2]$ and denote the width-$n$ and infinite-width optimal learning rates by $\eta_{n,T}$ and $\eta_{\infty,T}$. Since $\eta\mapsto L_T(A,\eta)$ in~\eqref{eq:gd-loss} is convex, either learning rate also minimizes the corresponding loss over all $\eta\ge0$ whenever it lies in $(1,2)$ --- we show that this holds for $\eta_{\infty,T}$ when $T$ is large and, with probability tending to one, for $\eta_{n,T}$ (Theorem~\ref{thm:growing-fast-transfer-main}).

\subsubsection{Loss asymptotics}
 
\paragraph{The infinite-width optimum.} We first locate the optimal learning rate at infinite width.
 
\begin{proposition}[Optimal learning rate at infinite width]\label{thm:slr-population-edge}
Let Assumption~\ref{assump:source-capacity} hold. As $T\to\infty$,
\begin{equation}\label{eq:eta-edge-main}
 \eta_{\infty,T}=2-\frac{(\rho+1)\log T+O(1)}{2T},\qquad
L_{\infty,T}(\eta_{\infty,T})\asymp T^{-\rho},\qquad
L_{\infty,T}''(\eta_{\infty,T})\asymp T^{1-\rho}.
\end{equation}
\end{proposition}
The optimal learning rate approaches the maximal stable value from below as $T$ increases, and is determined by two competing parts of the loss. The leading eigendirection of $\Sigma$ contributes $\frac12(1-\eta)^{2T}$, which favors a smaller learning rate since $\eta>1$. The remaining directions contribute a loss of order $(\eta T)^{-\rho}$, which decreases as the learning rate increases. Balancing their derivatives, $T|1-\eta_{\infty,T}|^{2T}\asymp T^{-\rho}$, gives the expansion of $\eta_{\infty,T}$ in~\eqref{eq:eta-edge-main}. The optimal learning rate thus approaches the stability edge at a distance $\asymp\log T/T$. Interestingly, the curvature at the optimum, $T^{1-\rho}$, diverges for hard problems ($\rho<1$) and vanishes for easy ones ($\rho>1$) (Figure~\ref{fig:slr}(b)).

\paragraph{Finite-width corrections.} Next, we characterize the finite-$(n,T)$ correction to the tuned loss. Let $Z_{n,T}:=D_AL_T(\Sigma,\eta_{\infty,T})[A_n-\Sigma]$, where $D_A$ is the Fr\'echet derivative in $A$, be the first-order effect of the finite sketch, and let $\sigma_{n,T}^2$ be its variance. Let $B_T(\eta)\equiv0$ when $\rho\le1$, and for $\rho>1$,
\begin{equation}\label{eq:native-B-function}
B_T(\eta):=\textstyle \frac{\|w^\star\|^2}{2}\sum_{j\ge2}\lambda_j(1-\eta\lambda_j)^{2T}.
\end{equation}
 
\begin{theorem}[Growing-horizon loss]\label{thm:growing-fast-transfer-main}
Let Assumption~\ref{assump:source-capacity} hold, $T=T_n\to\infty$, and $T^2/n\to0$. Then $\mathbb P\{\eta_{n,T}\in(1,2)\}\to1$, $Z_{n,T}/\sigma_{n,T}\Rightarrow\cN(0,1)$, and
\begin{align}
\sigma_{n,T}&\asymp n^{-1/2}\times
\begin{cases}
T^{-\rho},&0<\rho<1,\\
T^{-1}\sqrt{\log T},&\rho=1,\\
T^{-(\rho+1)/2},&\rho>1,
\end{cases}\label{eq:growing-loss-scale-main}\\
 \frac{B_T(\eta_{\infty,T})}{n}&\sim  \frac{\|w^\star\|^2\Gamma(s)}{2\alpha4^s}\cdot\frac{T^{-s}}{n}\qquad(\rho>1).
 \label{eq:quadratic-correction-asymptotic-main}
\end{align}
With $\varepsilon_{n,T}:=\sigma_{n,T}+n^{-1}B_T(\eta_{\infty,T})$, we have
\begin{align}
L_{n,T}(\eta_{n,T})-L_{\infty,T}(\eta_{\infty,T})&=Z_{n,T}+n^{-1}B_T(\eta_{\infty,T})+o_{\mathbb P}(\varepsilon_{n,T}),\label{eq:growing-shifted-main}
\\
|L_{n,T}(\eta_{n,T})-L_{\infty,T}(\eta_{\infty,T})|&=\Theta_{\mathbb P}(\varepsilon_{n,T}),\label{eq:growing-loss-rates-main}\\
L_{\infty,T}(\eta_{n,T})-L_{\infty,T}(\eta_{\infty,T})&=o_{\mathbb P}(\varepsilon_{n,T}).
\label{eq:growing-transfer-penalty-main}
\end{align}
\end{theorem}

\begin{figure}[t]
\vspace{-2mm} 
\centering
\panel{0.48}{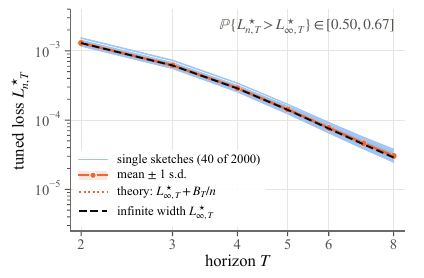}{0.52}{\textbf{(a)} Short horizons ($T\leq8$): centered fluctuation}%
\panel{0.45}{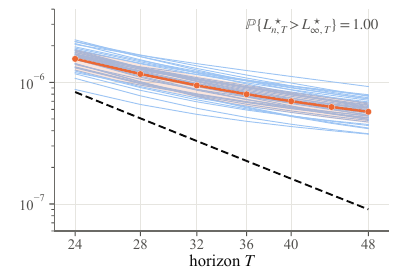}{0.52}{\textbf{(b)} Long horizons ($T\geq24$): one-sided bias}
\vspace{-1mm}
\caption{\small The two finite-width regimes at a single width $n=2^{16}$ ($\rho=3$, $\alpha=2$). The plotted tuned loss is $L_{n,T}^\star=L_{n,T}(\eta_{n,T})$ and decreases monotonically in $T$. \textbf{(a)} At short horizons, single sketches fall on both sides of the infinite-width optimal loss $L_{\infty,T}(\eta_{\infty,T})$: the centered term $Z_{n,T}$ dominates. \textbf{(b)} At long horizons, every sketch is worse than the infinite-width model, and the mean matches $L_{\infty,T}(\eta_{\infty,T})+n^{-1}B_T(\eta_{\infty,T})$.}
\label{fig:regimes}
\vspace{-1mm}
\end{figure}
 
The proof is given in Appendix~\ref{app:sharp-growing}. When $\rho\le1$, $B_T(\eta)\equiv0$, and the leading finite-width correction is a two-sided CLT fluctuation, as in Section~\ref{sec:tp}.\footnote{While the rates agree, the fixed-$T$ setting here falls outside Section~\ref{sec:tp}: the covariance has infinitely many eigenvalues and the objective is a population loss, whereas the TP result assumes a finite input dimension and dataset. \vspace{-2.5mm}}   
On the other hand, when $\rho>1$, the correction also contains a one-sided bias term. To see where these two contributions come from, write the loss difference between the finite- and infinite-width models as
\begin{equation*}
L_T(A_n,\eta)-L_T(\Sigma,\eta)=\underbrace{\bigl\langle(I-\eta\Sigma)^Tb,\,\Delta_Tb\bigr\rangle}_{\text{fluctuation}}+\underbrace{\tfrac12\|\Delta_Tb\|^2}_{\text{non-negative}},\quad\Delta_T:=(I-\eta A_n)^T-(I-\eta\Sigma)^T.
\end{equation*}
The cross term is linear in $A_n-\Sigma$ to leading order and contributes the fluctuation $Z_{n,T}$, and the leading expectation of the quadratic term contributes the bias $n^{-1}B_T(\eta_{\infty,T})$. As training proceeds, GD reduces the infinite-width residual $(I-\eta\Sigma)^Tb$, and hence the cross term. Sketching errors along directions with small eigenvalues decay more slowly, so the quadratic term eventually dominates. For $\rho>1$, by~\eqref{eq:growing-loss-scale-main} and~\eqref{eq:quadratic-correction-asymptotic-main}, this transition occurs when $T^{\rho+1-2s}\gg n$. In this regime, the larger model achieves a lower loss with probability tending to one: unlike at a fixed horizon, \textit{joint growth of width and horizon yields a monotone gain from scale}. The optimally tuned loss then follows $L_{n,T}(\eta_{n,T})\approx c_0T^{-\rho}+c_1n^{-1}T^{-s}$, consistent with the scaling law of~\cite{paquette2024phases}, and the fluctuation across sketches enters only at lower order. 
Figures~\ref{fig:regimes}(a) and~(b) illustrate the fluctuation-dominated and bias-dominated regimes, respectively.

\begin{remark}[Sharpness of the condition $T\ll\sqrt n$]\label{rem:sqrt-window}
The condition $T^2/n\to0$ in Theorem~\ref{thm:growing-fast-transfer-main} ($\gamma<1/2$ for $T\asymp n^\gamma$) is set by the leading eigendirection. The top eigenvalue $\widehat\lambda_{n,1}$ of the sample covariance $A_n$ fluctuates around the isolated eigenvalue $\lambda_1=1$ on the scale $n^{-1/2}$, and so does the stability edge $2/\widehat\lambda_{n,1}$, which $\eta_{n,T}$ follows. The loss along this direction, $\frac12(\eta\widehat\lambda_{n,1}-1)^{2T}$, varies on the finer scale $1/T$, so for $T\ll\sqrt n$ the sketch only slightly perturbs it, and the expansion behind Theorem~\ref{thm:growing-fast-transfer-main} applies. For $\gamma>1/2$, by contrast, the edge fluctuates by more than the gap $\asymp\log T/T$ between the optimum and the edge (Proposition~\ref{thm:slr-population-edge}). A model with $\widehat\lambda_{n,1}<1$ may then select $\eta=2$, at which the infinite-width model never learns the leading direction and an independent model with $\widehat\lambda_{n,1}>1$ is unstable. Indeed, if $T=\lfloor n^\gamma\rfloor$ with $\gamma>1/2$, then $\eta_{n,T}=2$ with probability bounded away from zero, and on this event $L_{\infty,T}(\eta_{n,T})-L_{\infty,T}(\eta_{\infty,T})\to\frac12$ (Proposition~\ref{prop:quadratic-horizon-sharpness} in Appendix~\ref{app:quadratic-horizon-sharpness}; Figure~\ref{fig:slr}(d)).
\end{remark}

\subsubsection{Transfer under a compute budget}
\label{subsec:compute}

Observe that, by~\eqref{eq:growing-transfer-penalty-main}, using the width-$n$ optimal learning rate at infinite width changes the loss by a negligible amount relative to the loss gap~\eqref{eq:growing-loss-rates-main}. This is the analogue of the criterion $\mu b_n^2=o(a_n)$ of Section~\ref{sec:background}. However, the curvature $T^{1-\rho}$ in Proposition~\ref{thm:slr-population-edge} is not of constant order, so we cannot invoke the useful-transfer result of~\cite{ghosh2025understanding}.
We therefore compare transfer with \emph{direct grid search} at a single width under the same budget (Definition~\ref{def:fast-transfer}). We assign a cost $\mathcal C_k=kT$ to training a width-$k$ model for $T$ steps, counting scalar parameter updates, and select learning rates from the uniform grids~\eqref{eq:grid} on $[1,2]$. We use the two horizon scalings of Section~\ref{sec:background} with an exponent $\gamma\in(0,1/2)$: (i) under joint width--horizon scaling, each width-$k$ model is trained for $T_k\asymp k^\gamma$ steps; (ii) under common horizon scaling, all runs use $T=\lfloor m^\gamma\rfloor$ steps, where $m$ is the larger width. To establish necessary and sufficient conditions, we consider the stronger notion of \textit{fast transfer with rate separation} in Definition~\ref{def:fast-transfer}, which requires the transferred finite-width loss $\phi_m(\bar\eta_n)$ to converge to the infinite-width optimum at a faster rate than direct tuning. Appendix~\ref{app:transfer-details} gives the full statements.

\begin{proposition}[Fast transfer with rate separation; informal]\label{prop:prescribed-informal}
Given Assumption~\ref{assump:source-capacity} and $0<\gamma<1/2$.
\begin{enumerate}[label=(\roman*),leftmargin=*,itemsep=0pt,topsep=0pt]
\item Under joint width--horizon scaling, transfer is fast with rate separation (Definition~\ref{def:fast-transfer}) if and only if $\rho$ lies in the nonempty range $\rho_-(\gamma)<\rho<1/\gamma+s$, where $\rho_-(\gamma)$ is defined in Proposition~\ref{prop:native-horizon-transfer-main}.
\item Under common horizon scaling, transfer is fast with rate separation whenever $\rho$ lies in the nonempty range $\max\{1/\gamma-2+3s,\,4+s-1/\gamma\}<\rho<1/\gamma+s$ (Theorem~\ref{thm:fast-transfer-common}).
\end{enumerate}
\end{proposition}

\begin{wrapfigure}{r}{0.48\textwidth}
\vspace{-4.mm}
\centering
\includegraphics[width=\linewidth]{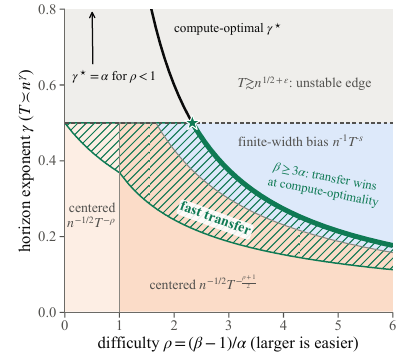}
\vspace{-8.4mm}
\caption{\small Phase diagram under joint width--horizon scaling $T_k\asymp k^\gamma$ ($\alpha=1.5$, cost $nT$). Shading: the leading finite-width correction of Theorem~\ref{thm:growing-fast-transfer-main}.
Hatched: fast transfer with rate separation (Proposition~\ref{prop:prescribed-informal}(i)). Black: the compute-optimal exponent $\gamma^\star$.
}
\label{fig:phase}
\vspace{-8mm}
\end{wrapfigure}

Figure~\ref{fig:phase} shows the joint width-horizon phase diagram (for common horizon see Figure~\ref{fig:phase-common}): transfer outperforms direct tuning (with rate separation) in an intermediate range of $(\rho, \gamma)$. 

\noindent
\vspace{-6mm}

\begin{remark} The upper and lower bounds on $\rho$ suggest that \textit{fast transfer requires the problem to be ``neither too easy nor too hard.''}
\begin{itemize}[topsep=0.5mm, itemsep=0.5mm, leftmargin=*]
    \item When $\rho>1/\gamma+s$ (easier problems), the finite-width bias $n^{-1}T^{-s}$ dominates the infinite-width loss $T^{-\rho}$, and any $\eta\in[1,2-\widetilde O(1/T)]$ already achieves the optimal polynomial rate. Even the coarsest direct grid search is then rate-optimal, so tuning and transfer bring little benefit.
    \item When $\rho<\rho_-(\gamma)$ (harder problems), the smaller model is trained for fewer steps and fits fewer eigendirections of the target. It therefore selects a suboptimal learning rate that is too small for the larger model's longer horizon, which slows the loss convergence of the larger model.
\end{itemize}
The second point aligns with empirical observations in \cite[Section 4.2.3]{ghosh2025understanding} that learning rate transfer can fail on ``hard samples'' in CIFAR-10. 
\end{remark}

\paragraph{Compute-optimal scaling.} Finally, we consider transfer at compute optimality~\cite{hoffmann2022training}, where both the width and the training horizon are determined by the budget $\mathcal F$.
Let $\mathcal L_1(\mathcal F)$ be the leading-order tuned loss of the best single run with $nT\le\mathcal F$, that is, the loss attainable if the learning rate could be tuned at no cost. The optimal allocation has two phases (Proposition~\ref{prop:compute-optimal-allocation} and Corollaries~\ref{cor:compute-optimal-scaling-low}--\ref{cor:compute-optimal-scaling-high}): for $\rho<1$, finite width is negligible until training has fitted $\asymp n$ eigendirections, so $T\asymp n^\alpha$ and $\mathcal L_1(\mathcal F)\asymp\mathcal F^{-\alpha\rho/(1+\alpha)}$; for $\rho>1$, the allocation balances the two terms of the scaling law, $T^{-\rho}\asymp n^{-1}T^{-s}$, so $T\asymp n^{\alpha/(\beta-\alpha)}$ and $\mathcal L_1(\mathcal F)\asymp\mathcal F^{-(\beta-1)/\beta}$. Both exponents can also be recovered from the population GD terms in the loss decomposition of~\citep{paquette2024phases}. The horizon exponent $\gamma^\star=\alpha/(\beta-\alpha)=1/(\rho-s)$ lies exactly on the upper boundary $\rho=1/\gamma+s$ of Proposition~\ref{prop:prescribed-informal}(i) (see also Figure~\ref{fig:phase}), where the finite-width bias and the infinite-width loss are of the same order, so transfer is not fast with rate separation. The following theorem shows when transfer nevertheless attains $\mathcal L_1(\mathcal F)$ and outperforms direct tuning by a constant factor.

\begin{theorem}[Fast transfer under compute optimality]\label{thm:compute-main}
Let Assumption~\ref{assump:source-capacity} hold, and compare transfer with direct tuning under the same budget $\mathcal F$.
\begin{enumerate}[label=(\roman*),leftmargin=*,itemsep=0pt,topsep=0pt]
\item If $\beta\ge3\alpha$, transfer is fast: with the learning rate selected at a width $n=o(m)$, the width-$m$ loss attains $\mathcal L_1(\mathcal F)$ to leading order under joint width--horizon or common horizon scaling.
\item If $\beta<3\alpha$, transfer is not fast: for every compute-optimal transfer allocation $(n,G_n,m)$, some direct allocation can achieve lower loss with probability bounded away from zero (Proposition~\ref{prop:compute-long-transfer-failure}).
\end{enumerate}
\end{theorem}

Note that, since $\alpha/(\beta-\alpha)\le1/2$ exactly when $\beta\ge3\alpha$, and the compute-optimal exponent is $\alpha>1/2$ for $\rho\le1$, transfer saves compute under compute-optimal scaling exactly when the compute-optimal horizon stays in the window $T_m\lesssim\sqrt m$ (green curve in Figure~\ref{fig:phase}). Beyond this window, the stability edge fluctuates by more than its distance to the optimum (Remark~\ref{rem:sqrt-window}), so the learning rate selected at width $n$ can exceed the stability edge of the width-$m$ model, where GD diverges. At the boundary $\beta=3\alpha$, it suffices that $T_m/(\sqrt n\log T_m)\to0$, that is, that the distance $\log T_m/T_m$ to the edge still exceeds the edge fluctuation $n^{-1/2}$ at the smaller width.

\subsubsection{What population GD cannot capture}

Thus far, we have shown that when the training horizon scales jointly with the width, population GD on sketched linear regression captures the monotone performance gain from scale (for $\rho>1$) and admits an explicit characterization of when transfer saves compute. Its optimal learning rate, however, behaves differently from practice in the following ways.
\begin{itemize}[leftmargin=*,itemsep=0pt,topsep=0pt]
\item \emph{Convergence to the stability edge.} The optimal learning rate approaches the maximal stable value, whereas empirical hyperparameter curves are typically smooth with an interior optimum~\cite{yang2022tensor}.
\item \emph{Batch size and horizon.} Population GD has no batch size, and its optimal learning rate \emph{increases} with the horizon. Empirically, the optimal learning rate instead increases with the batch size and decreases with the horizon (see point~(ii) at the start of Section~\ref{sec:slr}).
\item \emph{Learning rate schedules.} Population GD offers no reason to decay the learning rate toward zero at the end of training, in contrast to standard practice~\cite{loshchilov2017sgdr,kaplan2020scaling,hoffmann2022training}.
\end{itemize}
As we will see, all three discrepancies stem from the absence of gradient noise. We therefore move to online SGD~\eqref{eq:sgd-update}, whose expected loss~\eqref{eq:sgd-volterra-main} is the GD loss plus the noise injected at each step. Minibatch noise scales with the current loss, and its accumulated contribution can keep the optimum away from the edge. Label noise enters at a constant level and has little time to decay late in training, which favors smaller learning rates for longer horizons, larger ones for larger batches, and decaying schedules. 
For $\mu$-transfer, however, SGD raises a new difficulty. The learning rate is selected from the loss of a single run, which now depends on the sampled minibatches as well as on the sketch --- this additional randomness in the trajectory can make single-run loss curves fluctuate, so that the optimal learning rate varies substantially from run to run.
We therefore look for joint scalings of $n$, $T$, and $B$ under which (i) SGD does not reduce to population GD, and (ii) the loss of a single run concentrates, so that a small model can locate the optimal learning rate with one run per candidate.

\subsection{Online stochastic gradient descent}\label{subsec:sgd}\label{sec:sgd}

We now study online SGD~\eqref{eq:sgd-update}, where at each step $t$, the gradient update is computed from a batch of $B$ fresh independent observations, 
in the three settings of Section~\ref{subsec:slr-model}. Our results are rigorous statements about discrete SGD, sharp to leading order with exact constants, and they hold for the loss of a single run --- in contrast to existing analyses of SGD in power-law models that describe only the expected loss, and either are heuristic~\cite{bordelon2024dynamical,bordelon2025optimal}, hold up to constant factors~\cite{lin2024scaling,li2025functional,li2026optimal}, or assume deterministic equivalents without proof~\cite{paquette2024phases}.
 
A key ingredient is a sharp description of single runs. Like the Volterra equations of~\cite{bordelon2022learning,paquette2024phases}, \eqref{eq:sgd-volterra-main} describes only the expected loss, and the known results on the concentration of single runs concern proportional high-dimensional limits~\cite{paquette2025homogenization}, which do not yield power-law asymptotics. We therefore expand the residual of a single run according to the steps at which minibatch noise acts. The resulting terms satisfy a Volterra recursion with random weights and are mutually orthogonal, and hypercontractivity controls their fluctuations (Appendix~\ref{app:sgd-chaos}).
 
\subsubsection{Noiseless labels: minibatch noise and curve collapse}\label{subsec:sgd-noiseless}\label{subsec:sgd-curve}
 
We first take $\sigma=0$, so that minibatch sampling is the only source of noise, and assume $\rho>1$. 
For a constant learning rate $\eta\in(0,2)$ that does not depend on $T$ or $B$, if $T=o(n^\alpha)$ and $B\to\infty$, we show in Theorem~\ref{thm:sgd-three-errors} that the loss of a single run splits into three terms, with exact constants:
\begin{equation}\label{eq:sgd-three-terms}
L^{\rm SGD}_{n,T}(\eta)=\frac12\Bigl\{\underbrace{c(\rho)(\eta T)^{-\rho}}_{\text{infinite-width loss}}+\underbrace{\frac{c(s)\|w^\star\|^2}n(\eta T)^{-s}}_{\text{finite-width bias}}+\underbrace{\frac{c(1+s)\mathcal V(\eta)}B(\eta T)^{-(1+s)}}_{\text{minibatch sampling}}\Bigr\}\{1+o_{\mathbb P}(1)\},
\end{equation}
where
\begin{equation}\label{eq:noise-energy}
\mathcal V(\eta):=2\eta^2\sum_{t\ge0}L_{\infty,t}(\eta)=\sum_{j\ge1}\frac{b_j^2}{\lambda_j}\cdot\frac{\eta}{2-\eta\lambda_j}.
\end{equation}
The first two terms are the population GD loss of Section~\ref{subsec:slr-population}, and both decrease as $\eta$ increases. The third term, which we call the minibatch term, collects the noise from minibatch sampling. This noise is proportional to the current loss, so most of it is injected early in training, with total size $\mathcal V(\eta)/B$; the remaining cumulative learning rate $\approx\eta T$ then damps it by the factor $c(1+s)(\eta T)^{-(1+s)}$ of~\eqref{eq:sgd-memory}. Since $\mathcal V(\eta)\ge\eta/(2-\eta)$, the minibatch term diverges as $\eta\uparrow2$, and when it is of the same order as the loss, the optimal learning rate stays away from the stability edge. The following theorem identifies the regime where this happens, and characterizes the limiting loss curve after proper normalization (see Proposition~\ref{prop:sgd-collapse-general} in Appendix~\ref{app:sgd-details} for general $n,T,B\to\infty$). 

 \begin{figure}[t]
\vspace{-2mm} 
\centering
\panel{0.3344}{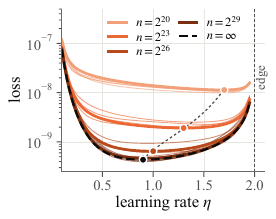}{0.5}{\textbf{(a)} Fixed $T=512$, $B=16384$}%
\panel{0.3373}{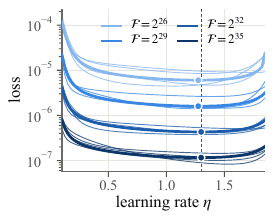}{0.525}{\textbf{(b)} Compute-optimal: stable optimum}%
\panel{0.3282}{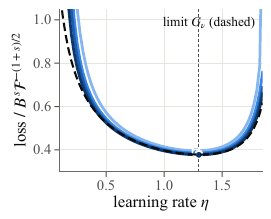}{0.56}{\textbf{(c)} Rescaled: the curves collapse}
\vspace{-1mm}
\caption{\small Online SGD with noiseless labels ($\alpha=2$, $\beta=8$). Thin lines are single runs, each on its own sketch, and thick lines are expected losses averaged over sketches. \textbf{(a)} At a fixed horizon and batch, the optimal learning rate drifts with predictable trend: the optimum depends on the width only through $r=BT/n$, which decreases from $8$ to $1/64$, and follows the minimizer $\eta_{a,r}$ of $G_{a,r}$ in~\eqref{eq:sgd-collapse-limit}, with $a=BT^{1+s-\rho}=1/16$ (dotted). \textbf{(b)} Along $n=\sqrt{\mathcal F}$, $B\approx1.4\,\mathcal F^{1/4}$ and $T=\mathcal F/(nB)$, the ratio $BT/n=1$ is fixed, and the optimal learning rate stays at $\eta_{0,1}$ (dotted). \textbf{(c)} Divided by $B^s\mathcal F^{-(1+s)/2}$, the curves of (b) collapse onto $\frac12G_{0,1}$ (dashed).}
\label{fig:sgd}
\vspace{-1mm}
\end{figure}
 
\begin{theorem}[Curve collapse in the noiseless setting]\label{cor:sgd-interior}
Let Assumption~\ref{assump:source-capacity} hold with $\sigma=0$, and let $n,T,B\to\infty$ with $BT^{1+s-\rho}\to a\in[0,\infty)$ and $BT/n\to r\in[0,\infty)$, under which the minibatch term in~\eqref{eq:sgd-three-terms} remains of leading order. Then SGD does not reduce to population GD, and in probability,
\begin{equation}\label{eq:sgd-collapse-limit}
2BT^{1+s}L^{\rm SGD}_{n,T}(\eta)\to G_{a,r}(\eta):=ac(\rho)\eta^{-\rho}+rc(s)\|w^\star\|^2\eta^{-s}+c(1+s)\mathcal V(\eta)\eta^{-(1+s)}, 
\end{equation}
uniformly over $\eta$ in every compact interval $\mathcal E\subset(0,2)$. $G_{a,r}$ has a unique minimizer $\eta_{a,r}\in(0,2)$, and if $\eta_{a,r}\in\operatorname{int}\mathcal E$, every minimizer of the loss of a single run over $\mathcal E$ converges to it in probability. %
\end{theorem}

Theorem~\ref{cor:sgd-interior} thus identifies a window of batch sizes, $1\ll B\lesssim\min\{T^{\rho-1-s},n/T\}$, in which the loss of a single run concentrates, yet SGD does not reduce to population GD. The lower limit lets one run per candidate locate the optimal learning rate; with a bounded batch, the minibatch noise of the last step, which has no time to decay, changes the loss by a random $\Theta(1)$ factor (Theorem~\ref{thm:sgd-three-errors}). The upper limit keeps the minibatch term of leading order, so the optimal learning rate converges to $\eta_{a,r}$, strictly inside the stable range even as $T\to\infty$ (Proposition~\ref{prop:sgd-collapse-general}); for larger batches, $\eta_\star$ approaches the right endpoint of $\mathcal E$, as for population GD (Corollary~\ref{cor:sgd-phases}). 
The limit depends on $(n,T,B)$ only through $a$ and $r$ with power-law exponents. Along scalings under which $(a,r)$ converge, such as the compute-optimal scaling discussed below, the loss curves collapse after rescaling, and a learning rate selected at a small scale remains asymptotically optimal at a larger one (Figure~\ref{fig:sgd}(b,c)); otherwise, the optimal learning rate drifts predictably but not as a power law (Figure~\ref{fig:sgd}(a)). 

\paragraph{Compute-optimal scaling.} Recall that a run of width $n$ with $T$ steps of batch size $B$ costs $nBT$. Given a budget $\mathcal F$, we call $n$ and $T$ compute-optimal if $nBT\le\mathcal F$ and they minimize the tuned loss $\min_{\eta\in\mathcal E}L^{\rm SGD}_{n,T}(\eta)$ to leading order. Training longer at a fixed budget requires a smaller model, which reduces the infinite-width loss and the minibatch term but increases the finite-width bias. For $\beta>2\alpha$, the minibatch term decays more slowly in $T$ than the infinite-width loss when
\begin{equation}\label{eq:sgd-batch-range}
\mathcal F,B\to\infty,\qquad B=o\bigl(\mathcal F^{(\beta-2\alpha)/\{2(\beta-\alpha)\}}\bigr),
\end{equation}
which gives $n\asymp BT\asymp\mathcal F^{1/2}$; beyond this batch size, SGD behaves like population GD.

\begin{corollary}[Compute-optimal scaling]\label{cor:sgd-compute-optimal}
Let Assumption~\ref{assump:source-capacity} hold with $\sigma=0$ and $\beta>2\alpha$, let $B$ satisfy~\eqref{eq:sgd-batch-range}, and let $\mathcal E$ contain the unique solution $\eta_\star\in(0,2)$ of $\eta\mathcal V'(\eta)=(2\alpha-1)\mathcal V(\eta)$. For compute-optimal $(n,T)$, every minimizer of the single-run loss over $\mathcal E$ converges to $\eta_\star$ in probability.

\end{corollary}

Compute optimality thus fixes the number of samples per parameter, $BT/n\to r_\star$, at which the finite-width bias is $2\alpha-1$ times the minibatch term, and makes the infinite-width loss negligible. The rescaled loss curves then collapse across budgets (Figure~\ref{fig:sgd}(b,c)), and their minimizer $\eta_\star=\eta_{0,r_\star}$ depends neither on the budget nor on the batch size (Appendix~\ref{app:sgd-geometry}). This mirrors the empirical finding that training loss curves collapse across scales when models are trained compute-optimally with appropriately scaled hyperparameters, and fail to collapse otherwise~\cite{qiu2025scaling,bergsma2026scaling}.

\subsubsection{Label noise and constant learning rate}\label{subsec:sgd-constant}

While the noiseless setting captures interesting empirical phenomena such as loss curve collapse, the absence of additive noise removes the need for the decaying learning rate schedules commonly used in practice. We therefore turn to the noisy setting $\sigma>0$. Label noise injected near the end of training has little time to decay, so a learning rate $\eta$ held fixed as $T\to\infty$ leaves a loss of order $\sigma^2\eta\tr\Sigma/B$ (Proposition~\ref{prop:sgd-exact}). Unless the batch is very large, this exceeds the GD loss, so the learning rate must vanish. At such small learning rates, the noise from minibatch sampling enters only at lower order (Proposition~\ref{prop:sgd-weak}), and the fluctuation of the loss comes mainly from label noise. We assume
\begin{equation}\label{eq:sgd-window}
\textstyle\eta_{0:T} = \sum_{t=0}^{T-1}\eta_t\to\infty,\qquad \eta_{0:T}^{\max(1/\alpha,\,\rho-s)}\,(\log \eta_{0:T})^{\mathbf 1\{\rho=1\}}=o(n).
\end{equation}
The first condition ensures that training keeps making progress. The second requires the width to be much larger than the number $\asymp\eta_{0:T}^{1/\alpha}$ of directions fitted by training and, for $\rho>1$, also makes the finite-width bias in~\eqref{eq:sgd-three-terms} negligible. In both cases, the width affects the loss only at lower order. For a constant $\eta$, the cumulative learning rate is $\eta_{0:T}=\eta T$, and the expected loss satisfies (Proposition~\ref{prop:sgd-weak})
\begin{equation}\label{eq:sgd-constant-mean}
\bar L^{\rm SGD}_{n,T}(\eta)=\frac{c(\rho)}{2}(\eta T)^{-\rho}+\frac{\sigma^2\tr\Sigma}{4B}\,\eta+o_{\mathbb P}\Bigl((\eta T)^{-\rho}+\frac\eta B\Bigr).
\end{equation}
The first term is the infinite-width loss, and the second is the label noise accumulated over the final $\Theta(1/\eta)$ steps. Balancing them gives $\eta\asymp B^{1/(\rho+1)}T^{-\rho/(\rho+1)}$: the optimal learning rate decreases with the horizon and increases with the batch size, qualitatively as observed in practice (point~(ii) at the start of Section~\ref{sec:slr}). We therefore tune $x\in X$, a compact interval in $(0,\infty)$, in the family
\begin{equation}\label{eq:sgd-constant-family}
\eta_t(x):=xB^{1/(\rho+1)}T^{-\rho/(\rho+1)},\qquad0\le t<T.
\end{equation}
If $B=o(T^\rho)$, then $\eta_{0:T}(x)=x(BT)^{1/(\rho+1)}=o(T)$, so~\eqref{eq:sgd-window} holds as soon as $n\gg(BT)^c$ for a certain $c<1$; for a fixed batch size, this includes all models compared under either horizon scaling. If $B\gg T^\rho$, the label noise is negligible at learning rates of order one, and SGD behaves like population GD (Proposition~\ref{prop:sgd-large-batch}); the same holds at vanishing $\eta$ (Proposition~\ref{prop:sgd-weak}).

\begin{theorem}[Constant $\eta$ with label noise]\label{thm:sgd-constant-curve}
Let Assumption~\ref{assump:source-capacity} hold with $\sigma^2>0$, and let $n,T\to\infty$ with $B=o(T^\rho)$, such that~\eqref{eq:sgd-window} holds for the schedules~\eqref{eq:sgd-constant-family}. Then the rescaled expected loss converges uniformly over $x\in X$ in probability, but the single-run loss converges only in distribution in $C(X)$:
\begin{align}
(BT)^{\rho/(\rho+1)}\bar L^{\rm SGD}_{n,T}(\eta(x))&\to\tfrac12c(\rho)x^{-\rho}+\tfrac14\sigma^2x\tr\Sigma,\label{eq:sgd-constant-expected-limit}\\
(BT)^{\rho/(\rho+1)}L^{\rm SGD}_{n,T}(\eta(x))&\Rightarrow\tfrac12c(\rho)x^{-\rho}+\tfrac12\sigma^2\|Y_x\|^2,\label{eq:sgd-constant-limit}
\end{align}
where $Y$ is a centered Gaussian process in $\ell^2$ with $\Cov(Y_x,Y_y)=\frac{xy}{x+y}\Sigma$.
\end{theorem}

\begin{figure}[t]
\vspace{-0mm}
\centering
\panel{0.3344}{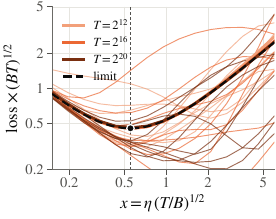}{0.55}{\textbf{(a)} Constant learning rate}%
\panel{0.3344}{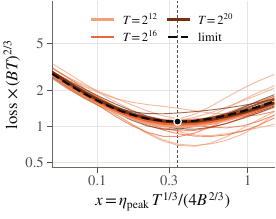}{0.55}{\textbf{(b)} Decaying schedule}%
\panel{0.3311}{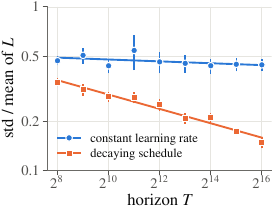}{0.56}{\textbf{(c)} Fluctuation of one run}
\vspace{-1mm}
\caption{\small Online SGD with label noise ($\alpha=2$, $\beta=3$, $\sigma^2=1$, $n=16384$, $B=4$). Thin lines are single runs; thick lines average the expected loss over sketches; dashed lines are the limits. \textbf{(a)} \textbf{Constant learning rate \eqref{eq:sgd-constant-family}} at $T=2^{12},2^{16},2^{20}$; expected curves collapse onto the limit~\eqref{eq:sgd-constant-expected-limit}, but single runs do not. \textbf{(b)} \textbf{Decaying learning rate} with schedule~\eqref{eq:sgd-easy-family}: single runs approach the expectation $\Psi$. \textbf{(c)} Standard deviation over mean of the final loss over 128 runs, at the optimum of each family ($\pm1$ s.e.). }
\label{fig:sgd-noise}
\vspace{-0.5mm}
\end{figure}

With label noise, the rescaled single-run loss has a nondegenerate random limit that does not depend on $B$: unlike minibatch noise (Section~\ref{subsec:sgd-noiseless}), this fluctuation is not removed by a larger batch. Indeed, the label noise in each fitted direction reaches a stationary level proportional to $\lambda_j$, so it is carried by a bounded effective number $(\sum_j\lambda_j)^2/\sum_j\lambda_j^2$ of leading directions and does not average out (Figure~\ref{fig:sgd-noise}(a)). This obstructs fast transfer: the loss at the larger width fluctuates on the scale of its expectation, independently of the run that selected the learning rate, so a direct grid search beats transfer with nonvanishing probability (see Theorem~\ref{thm:sgd-constant-obstruction} for the full statement).

\begin{theorem}[No fast transfer at constant $\eta$; informal]\label{thm:sgd-obstruction-main}
Let Assumption~\ref{assump:source-capacity} hold, fix $\sigma^2>0$ and $\gamma>0$, tune $x$ in the family~\eqref{eq:sgd-constant-family}, and use joint width--horizon scaling or common horizon scaling (Section~\ref{sec:background}). Let the larger model satisfy the assumptions of Theorem~\ref{thm:sgd-constant-curve}, with a batch size $B$ that may grow with the budget. Then, whatever $x\in X$ is selected independently of the compared runs, some direct grid search within the budget beats transfer with probability bounded away from zero.
\end{theorem}
 
\subsubsection{Decaying learning rate schedules}\label{subsec:sgd-schedules}

\begin{wrapfigure}{r}{0.44\textwidth}
\vspace{-3mm}
\centering
\includegraphics[width=\linewidth]{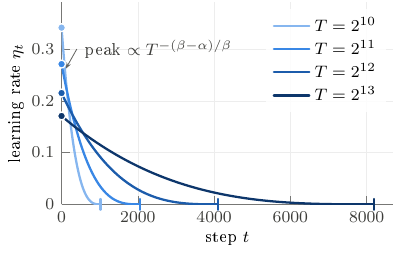}
\vspace{-8.5mm}
\caption{\small Asymptotically optimal schedules~\eqref{eq:sgd-easy-family} in the easy phase ($\alpha=2$, $\beta=3$, $\sigma^2=1$). Dots mark the peaks and ticks mark $t=T$. Longer horizons start from a smaller peak, of order $T^{-(\beta-\alpha)/\beta}$, but decay more slowly, so that the cumulative  $\eta_{0:T}\asymp T^{\alpha/\beta}$ grows with $T$.}
\label{fig:sgd-schedule-shape}
\end{wrapfigure}

Section~\ref{subsec:sgd-constant} shows that, with label noise, the loss curves at a constant learning rate either do not concentrate enough for fast transfer (for $B=o(T^\rho)$) or reduce to those of population GD (for $B\gg T^\rho$). We now let $\eta$ vary over time: large learning rates early in training reduce the optimization error, while small ones near the end suppress late label noise. We first identify a candidate schedule heuristically, by an argument similar to that of~\cite{bordelon2025optimal}. Neglecting the minibatch noise and replacing the discrete updates by gradient flow, we obtain the following approximation to the expected loss:
\begin{equation}\label{eq:sgd-response}
\bar L^{\rm SGD}_{n,T}(\eta)\approx\underbrace{\textstyle\frac12\bigl\langle b,\exp(-2\eta_{0:T}A_n)\,b\bigr\rangle}_{\text{optimization error}}+\underbrace{\textstyle\frac{\sigma^2}{2B}\sum_{t=0}^{T-1}\eta_t^2\,\tr\bigl[A_n^2\exp(-2\eta_{t+1:T}A_n)\bigr]}_{\text{label noise}}.
\end{equation}
Here $\eta_{t+1:T}$ is the cumulative learning rate remaining after step $t$, and, as in Section~\ref{subsec:slr-model}, $b=\Sigma^{1/2}w^\star$ and $A_n=\Sigma^{1/2}W_n^\top W_n\Sigma^{1/2}$. The first term depends only on the total cumulative learning rate $\eta_{0:T}$; in continuous time, for fixed $\eta_{0:T}$, the second term is smallest when every step makes the same contribution to the final loss (Proposition~\ref{prop:sgd-capped}), which by~\eqref{eq:sgd-memory} gives the polynomial decay
\begin{equation}\label{eq:sgd-cooldown}
\textstyle\eta_t\approx2\alpha\,\frac{\eta_{0:T}}T\bigl(1-\frac tT\bigr)^{2\alpha-1}.
\end{equation}
For this schedule, balancing the two terms in~\eqref{eq:sgd-response} gives $\eta_{0:T}\asymp(BT)^{\alpha/\beta}$ and a peak learning rate of order $B^{\alpha/\beta}T^{\alpha/\beta-1}$. At a fixed batch size, this separates two regimes~\cite{bordelon2025optimal,li2026optimal}: in the \emph{easy phase} $\beta>\alpha$, the peak vanishes with horizon (Figure~\ref{fig:sgd-schedule-shape}), whereas in the \emph{hard phase} $\beta<\alpha$, the unconstrained peak diverges. The results below make this derivation rigorous: we focus on the easy phase which mirror LLM pretraining~\cite{bordelon2025optimal,wang2026spectra}; there,  Theorem~\ref{thm:sgd-easy} proves that this candidate is optimal for discrete SGD (including minibatch noise). We discuss the hard phase in Remark~\ref{rem:sgd-hard}.
 
\paragraph{The easy phase $\beta>\alpha$.} We parameterize the schedules by the normalized peak $x\in X$:
\begin{equation}\label{eq:sgd-easy-family}
\eta_t(x):=2\alpha xB^{\alpha/\beta}T^{\alpha/\beta-1}\Bigl(1-\frac tT\Bigr)^{2\alpha-1},\qquad0\le t<T,
\end{equation}
so $\eta_{0:T}(x)=x(BT)^{\alpha/\beta}[1+O(T^{-1})]$. For this schedule, the gradient-flow approximation~\eqref{eq:sgd-response} has the same leading order as the discrete updates, and the minibatch noise enters only at lower order.
 
\begin{theorem}[Easy phase]\label{thm:sgd-easy}
Let Assumption~\ref{assump:source-capacity} hold with $\beta>\alpha$. Fix $\sigma^2>0$, and let $n,T\to\infty$ such that~\eqref{eq:sgd-window} holds for the schedules~\eqref{eq:sgd-easy-family}. Then, the loss of a single run and its expectation both satisfy
\begin{equation}\label{eq:sgd-easy-limit}
(BT)^{(\beta-1)/\beta}L^{\rm SGD}_{n,T}(\eta(x))\to\Psi(x):=\tfrac12c(\rho)x^{-\rho}+\sigma^2\alpha(\alpha-1)c(s)\,x^{1/\alpha}.
\end{equation}
in probability and uniformly over $x\in X$. The function $\Psi$ has the unique minimizer $x_0:=\{\rho c(\rho)/(2\sigma^2(\alpha-1)c(s))\}^{\alpha/\beta}$ on $(0,\infty)$, and if $x_0\in\operatorname{int}X$, every minimizer of the loss of a single run over $X$ converges to $x_0$ in probability. Furthermore, the schedule \eqref{eq:sgd-easy-family} is optimal among all bounded learning rate schedules $\eta$, in the sense that $(BT)^{(\beta-1)/\beta}\bar L^{\rm SGD}_{n,T}(\eta)\ge\Psi(x_0)-o_{\mathbb P}(1).$
\end{theorem}

\noindent
\vspace{-7mm}

\begin{remark}
The lower bound shows that the polynomial decay attains both the optimal exponent and the optimal leading constant among bounded deterministic schedules. This schedule shape was heuristically derived for the averaged dynamics in a continuum limit~\cite{bordelon2025optimal} and shown to be optimal up to constant factors~\cite{li2026optimal}. To our knowledge, Theorem~\ref{thm:sgd-easy} is the first rigorous result that determines the optimal leading constant over all bounded deterministic schedules, and it does so for a single run. Proposition~\ref{prop:sgd-easy-general} in Appendix~\ref{app:sgd-details} extends Theorem~\ref{thm:sgd-easy} to growing batches $B=o(T^{\rho-s})$, for which the peak still vanishes, and, for $\rho>1$, to widths $n$ of order $\eta_{0:T}(1)^{\rho-s}$, at which the finite-width bias is of the same order as the loss; the polynomial decay~\eqref{eq:sgd-easy-family} remains optimal there, with a shifted optimal normalized peak.
\end{remark}

Unlike a constant learning rate, the decaying schedule makes the rescaled loss of a single run concentrate even at finite batch size (Figure~\ref{fig:sgd-noise}(b,c)). Heuristically, since every step contributes equally, the surviving label noise is spread over directions with $\lambda_j\gtrsim1/\eta_{0:T}$ rather than concentrated on leading modes; as the number $\asymp\eta_{0:T}^{1/\alpha}$ of these directions grows, the fluctuations average out. The schedule also improves the loss exponent from $\rho/(\rho+1)$ (Theorem~\ref{thm:sgd-constant-curve}) to $(\beta-1)/\beta$, the classical minimax rate for $BT$ noisy samples~\cite{caponnetto2007optimal}. Furthermore, the optimal peak $B^{\alpha/\beta}T^{\alpha/\beta-1}$ is proportional to $B$ at a fixed sample budget $BT$, recovering the \textit{linear scaling rule}~\cite{goyal2017accurate}. 
More generally, multiplying $B$ and the $\eta_t$'s by the same factor while dividing $T$ by it leaves the cumulative learning rates and the ratios $\eta_t/B$, and hence~\eqref{eq:sgd-response}, approximately unchanged~\cite{smith2018dont}.

\paragraph{Connection to Chinchilla exponents.}
In the \emph{easy phase}, at a fixed batch size, Theorem~\ref{thm:sgd-easy} gives the optimal peak learning rate and optimal loss as functions of the horizon $T$ and data size $D=BT$:
\begin{equation}\label{eq:chinchilla}
\eta_{\mathrm{peak}}\asymp T^{-(\beta-\alpha)/\beta},\qquad L^\star(D)\asymp D^{-(\beta-1)/\beta}.
\end{equation}
While the exponents $(\alpha,\beta)$ come from the theory of power-law random feature models (Assumption~\ref{assump:source-capacity}), recent empirical works have fitted them to large language model pretraining~\cite{luo2025multi,wang2026spectra}, and these fits suggest that pretraining is better described by the easy phase $\beta>\alpha$~\cite{bordelon2025optimal}. In particular, \cite{wang2026spectra} reports $\alpha\approx1, \beta>\alpha$, and by~\eqref{eq:chinchilla}, $\alpha\approx1$ implies that \emph{the exponent of the loss in $D$ nearly equals the exponent of the peak learning rate in $T$}. A Chinchilla-type data exponent of about $1/3$~\cite{hoffmann2022training} then predicts $\eta_{\mathrm{peak}}\asymp T^{-1/3}$, in agreement with empirical peak learning rate scaling results~\cite{bjorck2024scaling,ren2026rethinking,held2026_delphi}. This agreement is heuristic however, and other measurements suggest that pretraining may instead be in an effectively finite-dimensional regime~\cite{meterez2026defense}.

\begin{remark}[The hard phase $\beta<\alpha$]\label{rem:sgd-hard}
In the hard phase, the unconstrained peak would diverge, so, as in~\cite{bordelon2025optimal,li2026optimal}, we cap the learning rate at a fixed $\eta_{\max}$ and consider schedules that stay at $\eta_{\max}$ and then decay to zero over the final $xw_1$ steps, where $w_1=o(T)$ is defined in~\eqref{eq:sgd-hard-family} and $x$ ranges over a fixed compact interval. These schedules resemble warmup-stable-decay (WSD)~\cite{hu2024minicpm,wen2024understanding}. If $\eta_{\max}\tr\Sigma\le\frac16$, the expected loss coincides to leading order with that of GD at the constant learning rate $\eta_{\max}$. The decay affects only the lower-order correction, in which a longer decay increases the remaining optimization error but decreases the label noise. We show that at this order, the polynomial decay~\eqref{eq:sgd-cooldown} truncated at $\eta_{\max}$ is optimal among deterministic schedules bounded by $\eta_{\max}$, up to a factor $1+O(\eta_{\max})$ (see Theorem~\ref{thm:sgd-hard} and Proposition~\ref{prop:sgd-hard-lower}). Here the peak learning rate equals $\eta_{\max}$ at every scale, and tuning and transferring the decay length are beyond the scope of this paper.
\end{remark}

\paragraph{Transfer of normalized schedules.}\label{subsec:sgd-transfer}
Finally, as in Section~\ref{subsec:compute}, we compare transfer with direct grid search under a common budget $\mathcal F$ (Definition~\ref{def:fast-transfer}). All runs use the same fixed batch size $B$, so a run of width $k$ and horizon $T$ costs $kBT$. Motivated by the collapse of the loss curves in Theorem~\ref{thm:sgd-easy}, the transferred hyperparameter is the normalized peak $x$ in~\eqref{eq:sgd-easy-family}. Transfer is fast whenever the loss of a single run, rescaled by a power of its cost, converges uniformly over $X$ to a deterministic function of $x$ (Lemma~\ref{prop:sgd-transfer}): a grid search at the smaller width then locates the minimizer of this limit at negligible cost, leaving almost the entire budget for one run at the larger width. The following proposition shows that this is the case under joint width--horizon scaling.

\begin{proposition}[Transfer of normalized schedules; informal]\label{thm:sgd-proportional-main}
Let Assumption~\ref{assump:source-capacity} hold with $\beta>\alpha$, and fix $\sigma^2>0$, $B\ge1$, and $T\asymp n^\gamma$.
\begin{enumerate}[label=(\roman*),leftmargin=*,itemsep=0pt,topsep=0pt]
\item Under joint width--horizon scaling $T_k=\lfloor k^\gamma\rfloor$, with~\eqref{eq:sgd-window} holding for the schedules~\eqref{eq:sgd-easy-family}, transfer is fast: the transferred loss is at most $2^{-\iota}+o_{\mathbb P}(1)$ times the loss of any direct grid search, where $\iota:=\gamma(\beta-1)/\{(1+\gamma)\beta\}$ (Corollary~\ref{thm:sgd-proportional}).
\item Under common horizon scaling with $\gamma\in(0,\frac12)$, transfer need not be fast: for $\alpha=2$, $\beta=3$, some direct grid search outperforms transfer with probability bounded away from zero (Proposition~\ref{prop:sgd-common}).
\end{enumerate}
\end{proposition}

Roughly speaking, under joint width--horizon scaling, the loss at every width, rescaled by a power of its own horizon, converges to the same limit $\Psi$ (Theorem~\ref{thm:sgd-easy}), so the normalized peak $x_0$ selected at the smaller width remains optimal at the larger width. Moreover, the transferred run can be trained for more steps (and hence achieves a lower loss) than any run of a direct grid search, since transfer avoids multiple runs at the large scale; this additional compute yields the constant-factor gain $2^{-\iota}$ at leading order. Remark~\ref{rem:sgd-single-run} shows that transfer also wins if we avoid grid search and directly train the large model once at a fixed $x\ne x_0$. 
The horizon dependence of the optimal peak is absorbed into the normalization $B^{\alpha/\beta}T^{\alpha/\beta-1}$ (Figure~\ref{fig:sgd-schedule-shape}), whose exponent depends on the source and capacity exponents only through $\beta/\alpha$; this aligns with the practice of estimating this $T$-exponent from smaller runs~\cite{bjorck2024scaling}. Under common horizon scaling, by contrast, all runs share the same horizon and hence the same leading-order loss, so a larger width improves only lower-order terms, which fluctuations between SGD runs can mask. We leave open which source and capacity conditions make the gain from a larger width dominate the fluctuations of SGD under common horizon scaling, and when transfer is fast with rate separation (Definition~\ref{def:fast-transfer}).

%% file: appendix_additional_details.tex
\section{Additional details}\label{app:full-statements}

This appendix collects material omitted from the main text: further definitions for Tensor Programs, details on polynomial MLPs, the general formulation and the fixed-horizon analysis of sketched linear regression, transfer under a compute budget for gradient descent with growing horizons, details on online SGD, and experimental details. In the main text, training a width-$k$ model for $T$ steps costs $kT$ scalar parameter updates. For gradient descent, the results on transfer under a compute budget are stated below for the more general cost $k^rT$ with $r>0$, and setting $r=1$ recovers Section~\ref{subsec:compute}. Proofs follow in Appendices~\ref{app:second-order-TP}--\ref{app:sgd-proofs}.

\subsection{Tensor Programs: definitions}\label{app:tp}\label{sec:tp-background}\label{sec:theorem-setup}\label{sec:assumptions}

This subsection collects further definitions and facts on Tensor Programs that Appendix~\ref{app:second-order-TP} uses. We follow the notation of Sections~\ref{subsec:tp-definitions} and~\ref{subsec:tp-clt}.

Each vector $x$ other than a G-var and each Moment scalar $c$ can be written as
\begin{equation}\label{eq:gvar-unwinding}
x=\varphi^x(z^1,\ldots,z^k;\Theta^x),\qquad
c=\frac1n\sum_{\alpha=1}^n\varphi^c(z^1_\alpha,\ldots,z^k_\alpha;\Theta^c)
\end{equation}
for earlier G-vars $z^1,\ldots,z^k$ and earlier scalars $\Theta^x,\Theta^c$~\citep[Definition~E.10]{yang2020tensor}.

\begin{definition}[{Subprogram; \citealp[Definition~I.1]{yang2020tensor}}]\label{def:subprogram}
A \emph{subprogram} is a consecutive block of commands. We write $\pi=\pi_1\mid\cdots\mid\pi_k$ when the command list of $\pi$ is obtained by executing these blocks in order. Every variable belongs to the block in which it is created, with initial vectors assigned to $\pi_1$.
\end{definition}

In a split program, no scalar enters a matrix-vector product (Definition~\ref{def:split-program}), so the queries of Gaussian conditioning do not depend on scalars. The next proposition shows that the rank condition needed for Gaussian conditioning is then automatic.

\begin{proposition}[Selected-Gram nondegeneracy]\label{ass:rank}\label{prop:split-rank}
Let $\Pi_n$ be a split program satisfying condition~(i) of Assumption~\ref{ass:tp-main}. At every MatMul query, one can select deterministic bases for the previously queried column spaces such that the selected empirical Gram matrices (Appendix~\ref{subsec:rank-stability}) converge in probability to positive-definite limits:
\[
Q_{R,W,{<}a,n}\to\mathring Q_R\succ0, \qquad Q_{L,W,{<}a,n}\to\mathring Q_L\succ0.
\]
Empty query lists are interpreted in dimension zero.
\end{proposition}

\begin{proof}
Every MatMul  belongs to the Gaussian phase $\pi_1$ of Definition~\ref{def:split-program}. As $\pi_1$ is a $\NETSOR^\top$ program, rank stability~\citep[Theorem~6.3 and Remark~E.14]{yang2020tensor} supplies fixed bases whose limit variables are linearly independent. Theorem~\ref{thm:greg} in Appendix~\ref{subsec:setup-programs} identifies the limits of the selected Gram matrices as the Gram matrices of these limit variables, so the limits are positive definite.
\end{proof}
\subsection{Polynomial MLPs}\label{app:mlp}\label{sec:polynomial-mlp-main}

With fixed data $X=(x_1,\ldots,x_m)\in\R^{d\times m}$, labels
$y=(y_1,\ldots,y_m)\in\R^{q\times m}$, depth $L$, and horizon $T$, the forward pass at
step $t$ is
\begin{equation}\label{eq:main-mlp-forward}
\begin{gathered}
H_0^t=X,\qquad G_1^t=d^{-1/2}W_1^tX,\qquad G_i^t=n^{-1/2}W_i^tH_{i-1}^t\quad(2\le i\le L-1),\\
H_i^t=\sigma(G_i^t),\qquad F_n^t=n^{-1} V^t H_{L-1}^t .
\end{gathered}
\end{equation}
The weights are initialized independently with centered Gaussian entries of fixed variances $\sigma_{W_i}^2$ and $\sigma_V^2$. GD uses the $\mu$P updates with the same learning rate $\eta$ at every step,
\begin{equation}\label{eq:main-mup-update}
\theta^{t+1}=\theta^t-\eta n\,\nabla_\theta\ell(F_n^t,y),\qquad\theta\in\{V,W_1,\ldots,W_{L-1}\}.
\end{equation}
Appendix~\ref{sec:model} gives the backward pass and the unrolled recursions. 

Write $\cL_n^t(\eta):=\ell(F_n^t(\eta),y)$ and
\[
 \cL_n^t (\eta) = \sum_{k=0}^D \eta^k \cL_n^{t,(k)}, \qquad \cL_\infty^t(\eta)=\sum_{k=0}^D\eta^k\mathring\cL^{t,(k)}, 
\]
where each $\cL_n^{t,(k)}$ is a scalar of a split $\NETSOR^{\top+}$ program independent of $\eta$, with first-order limit $\mathring\cL^{t,(k)}$ (Proposition~\ref{prop:eta-poly}). As the nonlinearities of this program are polynomials, Theorem~\ref{thm:scalar-clt} gives
\begin{equation}\label{eq:loss-clt-poly}
\sqrt{n} \{ \cL_n^t (\eta) - \cL_\infty^t (\eta) \} \Rightarrow \cN ( 0 ,s_t^2 (\eta)),  \qquad
        s_t^2(\eta)=\sum_{k,k'=0}^D
        \eta^{k+k'}\Sigma_{kk'}^{t,\cL},
\end{equation}
where $\Sigma_{kk'}^{t,\cL}$ is the limiting covariance of  $\cL_n^{t,(k)}$ and $\cL_n^{t,(k')}$.
For $q$ outputs, conditions~(i)--(iii) of Theorem~\ref{thm:polynomial-mlp-clt-main} give $s_t^2(0)>0$ for every $t\le T$ (Appendix~\ref{sec:loss-clt}). Since $s_t^2$ is a polynomial of degree at most $2D$, it vanishes at no more than $2D$ points. The theorem below extends the rates of Corollary~\ref{cor:mlp-rates} to degenerate minima of any finite order.

\begin{theorem}[Finite-width minimizer and loss rates]\label{thm:polynomial-mlp-rates-main}
Fix $t\le T$ and a compact interval $\mathcal E$, and suppose $\cL_\infty^t$ has a unique minimizer $\eta_\infty^\star\in\operatorname{int}(\mathcal E)$. Let $p\ge2$ be the smallest integer with $\frac{d^p}{d\eta^p}\cL_\infty^t(\eta_\infty^\star)\ne0$ (so $p$ is even). Let $\eta_n^\star$ minimize $\cL_n^t$ on $\mathcal E$, and let $a_n=|\cL_n^t(\eta_n^\star)-\cL_\infty^t(\eta_\infty^\star)|$ and $b_n=|\eta_n^\star-\eta_\infty^\star|$ be the loss gap and the HP gap~\eqref{eq:ab}. For a fixed closed neighborhood $\mathcal E_\star\subset\operatorname{int}(\mathcal E)$ of $\eta_\infty^\star$, let $r_n:=\sup_{\eta\in\mathcal E_\star}|\cL_n^t(\eta)-\cL_\infty^t(\eta)|$ be the largest fluctuation on $\mathcal E_\star$. Assume $r_n\asymp_{\mathbb P}|\cL_n^t(\eta_\infty^\star)-\cL_\infty^t(\eta_\infty^\star)|$. Then $\eta_n^\star\to\eta_\infty^\star$ in probability and
\begin{equation}\label{eq:main-optimal-loss-rate}
a_n\asymp_{\mathbb P}r_n,\qquad b_n=O_{\mathbb P}\bigl(r_n^{1/(p-1)}\bigr).
\end{equation}
In particular, $b_n=o_{\mathbb P}(a_n^{1/p})$. Moreover,
\begin{equation}\label{eq:main-population-excess-rate}
\cL_\infty^t(\eta_n^\star)-\cL_\infty^t(\eta_\infty^\star)=O_{\mathbb P}\bigl(r_n^{p/(p-1)}\bigr),\qquad
\cL_n^t(\eta_\infty^\star)-\cL_n^t(\eta_n^\star)=O_{\mathbb P}\bigl(r_n^{p/(p-1)}\bigr).
\end{equation}
Since Theorem~\ref{thm:polynomial-mlp-clt-main} gives $r_n=O_{\mathbb P}(n^{-1/2})$, the HP gap $b_n$ is $O_{\mathbb P}(n^{-1/[2(p-1)]})$ and both differences in~\eqref{eq:main-population-excess-rate} are $O_{\mathbb P}(n^{-p/[2(p-1)]})$. For a nondegenerate quadratic minimum ($p=2$), these
rates become $n^{-1/2}$ and $n^{-1}$, respectively. In this case, $b_n=o_{\mathbb P}(a_n^{1/2})$ is the relation $\mu b_n^2=o_{\mathbb P}(a_n)$ of Corollary~\ref{cor:mlp-rates}.
\end{theorem}

The assumption on $r_n$ is a local tightness condition. It rules out the exceptional case where the fluctuation at $\eta_\infty^\star$ is of a smaller order than the largest fluctuation on $\mathcal E_\star$. This is even weaker than the local tightness condition in~\cite[Definition 4, Appendix B.2]{ghosh2025understanding}, which requires the same order uniformly over a neighborhood of $\eta_\infty^\star$. As $r_n=O_{\mathbb P}(n^{-1/2})$, the loss CLT~\eqref{eq:loss-clt-poly} shows that the assumption on $r_n$ holds whenever $s_t(\eta_\infty^\star)>0$.

The proof of Theorem~\ref{thm:polynomial-mlp-rates-main} is in Appendix~\ref{sec:fast-lr-transfer}: near a minimum of order $p$ the limiting loss grows as $|\eta-\eta_\infty^\star|^p$, Markov's inequality for polynomials bounds the derivative of the random perturbation by $O_{\mathbb P}(r_n)$, and the first-order condition gives $b_n^{p-1}=O_{\mathbb P}(r_n)$.

\begin{proof}[Proof of Corollary~\ref{cor:mlp-rates}]
Let $\Delta_n=\cL_n-\cL_\infty$. By Theorem~\ref{thm:polynomial-mlp-clt-main}, $\sqrt n(\Delta_n,\Delta_n',\Delta_n'')\Rightarrow(\mathbb G,\mathbb G',\mathbb G'')$ uniformly on $\mathcal E$, so $\Delta_n$, $\Delta_n'$ and $\Delta_n''$ are $O_{\mathbb P}(n^{-1/2})$ uniformly on $\mathcal E$. As $\eta_\infty^\star$ is the unique minimizer of $\cL_\infty$, it follows that $\eta_n^\star\to\eta_\infty^\star$ in probability. Then $\eta_n^\star$ is an interior minimizer with probability tending to one, and the mean value theorem gives $0=\cL_n'(\eta_n^\star)=\cL_\infty''(\tilde\eta)(\eta_n^\star-\eta_\infty^\star)+\Delta_n'(\eta_n^\star)$ for some $\tilde\eta$ between $\eta_n^\star$ and $\eta_\infty^\star$. As $\cL_\infty''(\tilde\eta)\to\mu>0$, the bound on $\Delta_n'$ gives $|\eta_n^\star-\eta_\infty^\star|=O_{\mathbb P}(n^{-1/2})$. The bound on $\Delta_n''$ then gives $\Delta_n'(\eta_n^\star)=\Delta_n'(\eta_\infty^\star)+O_{\mathbb P}(n^{-1})$, so
\[
\sqrt n(\eta_n^\star-\eta_\infty^\star)=-\frac{\sqrt n\,\Delta_n'(\eta_\infty^\star)}{\mu}+o_{\mathbb P}(1)\Rightarrow-\frac{\mathbb G'(\eta_\infty^\star)}{\mu}.
\]

The optimal losses satisfy $\cL_n^\star-\cL_\infty^\star=\Delta_n(\eta_\infty^\star)-\{\cL_n(\eta_\infty^\star)-\cL_n(\eta_n^\star)\}$. As $\eta_n^\star$ minimizes $\cL_n$ and $\eta_\infty^\star$ minimizes $\cL_\infty$, the term in braces satisfies $0\le\cL_n(\eta_\infty^\star)-\cL_n(\eta_n^\star)\le\Delta_n(\eta_\infty^\star)-\Delta_n(\eta_n^\star)\le\sup_{\mathcal E}|\Delta_n'|\,|\eta_n^\star-\eta_\infty^\star|=O_{\mathbb P}(n^{-1})$. As $\sqrt n\Delta_n(\eta_\infty^\star)\Rightarrow\mathbb G(\eta_\infty^\star)\sim\cN(0,s^2(\eta_\infty^\star))$, this proves the limit of $\sqrt n(\cL_n^\star-\cL_\infty^\star)$ in~\eqref{eq:mlp-rates}. As $s(\eta_\infty^\star)>0$, the two limits give $a_n\asymp_{\mathbb P}n^{-1/2}$ and $b_n=O_{\mathbb P}(n^{-1/2})$, so $\mu b_n^2=O_{\mathbb P}(n^{-1})=o_{\mathbb P}(a_n)$.

Finally, let $\cL_n^\star$ and $\cL_{n'}^\star$ come from independent initializations at widths $n\le n'$. Then $(\sqrt n(\cL_n^\star-\cL_\infty^\star),\sqrt{n'}(\cL_{n'}^\star-\cL_\infty^\star))\Rightarrow(Z_1,Z_2)$ with $Z_1,Z_2$ i.i.d.\ $\cN(0,s^2(\eta_\infty^\star))$. For every $c\in[0,1]$, $Z_1-\sqrt cZ_2$ is a centered Gaussian with positive variance, so $\mathbb P\{\cL_{n'}^\star<\cL_n^\star\}\to\mathbb P\{\sqrt cZ_2<Z_1\}=\frac12$ along every subsequence with $n/n'\to c$. Since every subsequence has such a   subsequence, the limit is $\frac12$.
\end{proof}

\subsection{Sketched linear regression: general formulation and fixed horizon}\label{app:slr-details}

\paragraph{Hilbert-space formulation.} Let $x$ be a centered random element of $\cH=\ell^2(\N)$ with trace-class covariance $\Sigma$, $\|\Sigma\|_{\op}=1$, and eigenpairs $(\lambda_j,e_j)$ with $\lambda_j>0$. For any $b=\sum_jb_je_j\in\cH$, define the response by the $L^2$ limit
\begin{equation}\label{eq:generalized-response-main}
y=\lim_{N\to\infty}\sum_{j=1}^N\frac{b_j}{\sqrt{\lambda_j}}\langle x,e_j\rangle,
\end{equation}
which exists because the tail has variance $\sum_{j>N}b_j^2$. When $b=\Sigma^{1/2}w^\star$ with $w^\star\in\cH$, this reduces to $y=\langle x,w^\star\rangle$; for $\rho\le1$ under Assumption~\ref{assump:source-capacity}, $w^\star\notin\cH$, but \eqref{eq:generalized-response-main} is still well defined. With $z_i\stackrel{\mathrm{i.i.d.}}{\sim}\cN(0,\Sigma)$, the loss of the width-$n$ model can also be written as
\begin{equation}\label{eq:slr-population-loss}
L_n(\theta)=\frac12\Bigl\|\frac1{\sqrt n}\sum_{i=1}^n\theta_iz_i-b\Bigr\|^2,\qquad\theta_0=0,\qquad\theta_{t+1}=\theta_t-\eta\nabla L_n(\theta_t),
\end{equation}
which coincides with the regression loss of the main text when the $i$th row of $W_n\Sigma^{1/2}$ is $z_i^\top/\sqrt n$ (Appendix~\ref{app:slr-exact-gd}). With $A_n=\frac1n\sum_iz_i\otimes z_i$, the exact identities in \eqref{eq:gd-loss} hold. The first-order condition for the optimal learning rate is $F_T(A,\eta):=\langle b,A(I-\eta A)^{2T-1}b\rangle=-\frac1T\partial_\eta L_T(A,\eta)=0$.

\paragraph{Fixed horizon.} For fixed $T$, we optimize over all $\eta\ge0$. The perturbations of the loss and of the optimal learning rate arise from the same mechanism as in Section~\ref{sec:tp}. Appendix~\ref{app:fixed-horizon} proves the corresponding joint limit for the Hilbert-space population loss.

\begin{theorem}[{Fixed-horizon joint CLT; \citealp{wen2026fast}}]\label{thm:fixed-horizon-transfer}
Fix $T\in\N$, and let $\eta_{n,T}$ and $\eta_{\infty,T}$ minimize
$L_{n,T}$ and $L_{\infty,T}$, respectively, over $\eta\ge0$. Suppose $b$
has nonzero projections onto at least two distinct eigenspaces of $\Sigma$.
Then $\eta_{n,T}\to\eta_{\infty,T}$ in probability and
\begin{equation}\label{eq:fixed-joint-clt-main}
\sqrt n\begin{pmatrix}\eta_{n,T}-\eta_{\infty,T}\\ L_{n,T}(\eta_{n,T})-L_{\infty,T}(\eta_{\infty,T})\end{pmatrix}\overset{d}{\Rightarrow}\begin{pmatrix}G_{\eta,T}\\G_{L,T}\end{pmatrix},
\end{equation}
a centered Gaussian vector with explicit covariance (Appendix~\ref{app:fixed-horizon}) and strictly positive marginal variances. Therefore
\begin{equation}
|L_{n,T}(\eta_{n,T})-L_{\infty,T}(\eta_{\infty,T})|=\Theta_{\mathbb P}(n^{-1/2}),\qquad|\eta_{n,T}-\eta_{\infty,T}|=\Theta_{\mathbb P}(n^{-1/2}),
\end{equation}
while $L_{\infty,T}''(\eta_{\infty,T})=\Theta(1)$ and
\begin{equation}
L_{\infty,T}(\eta_{n,T})-L_{\infty,T}(\eta_{\infty,T})=\tfrac12L_{\infty,T}''(\eta_{\infty,T})(\eta_{n,T}-\eta_{\infty,T})^2+o_{\mathbb P}(n^{-1})=\Theta_{\mathbb P}(n^{-1}).
\end{equation}
\end{theorem}

This is the linear-model counterpart of Theorem~\ref{thm:polynomial-mlp-rates-main}.

\begin{figure}[t]
\centering
\panel{0.2318}{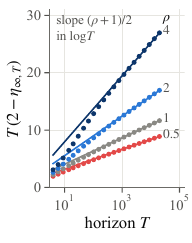}{0.612}{\textbf{(a)} Distance to the stability edge}%
\panel{0.2626}{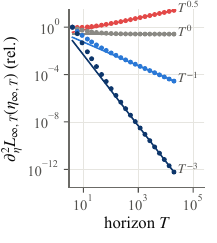}{0.630}{\textbf{(b)} Curvature at $\eta_{\infty,T}$}%
\panel{0.2588}{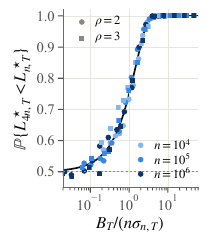}{0.612}{\textbf{(c)} Monotone gain from scale}%
\panel{0.2467}{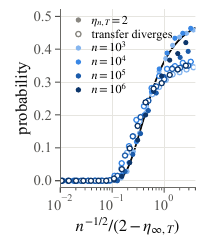}{0.61}{\textbf{(d)} Sharpness of $T\ll\sqrt n$}
\vspace{-2mm}
\caption{\small Sketched linear regression trained by population GD ($\alpha=2$, except $\alpha=1.5$ for $\rho=2$ in (c); Appendix~\ref{app:experiments}). \textbf{(a)} $T(2-\eta_{\infty,T})$ grows linearly in $\log T$ with slope $(\rho+1)/2$ (lines). \textbf{(b)} The curvature at the infinite-width optimal learning rate scales as $T^{1-\rho}$. \textbf{(c)} Probability that the wider of two independent models ($n$ vs.\ $4n$, common $T\le\sqrt n/2$) has a lower loss at its optimal learning rate, against the bias-to-fluctuation ratio $B_T(\eta_{\infty,T})/(n\sigma_{n,T})$. The curve is the prediction of Theorem~\ref{thm:growing-fast-transfer-main}, with no fitted parameter. \textbf{(d)} Probability that the optimal learning rate hits the stability edge (filled) and that using it in an independent model of the same width diverges, i.e., is worse than not training (open), for $\rho=1.5$; the curve is $\Phi(-(2-\eta_{\infty,T})\sqrt n/(2\sqrt2))$.}
\label{fig:slr}
\vspace{-2mm}
\end{figure}

\subsection{Transfer at prescribed horizons}\label{app:transfer-details}

The proofs of the results in this subsection are given in Appendix~\ref{app:prescribed-horizon-proofs}. 
For a width $k$ and horizon $T$, specialize the grid in~\eqref{eq:grid} to $[1,2]$ and write
\begin{equation}\label{eq:common-grid-main}
\mathcal G_k=\{1+j/G_k:0\le j\le G_k\},\qquad\bar\eta_{k,T}\in\argmin_{\eta\in\mathcal G_k}L_{k,T}(\eta).
\end{equation}
Suppose a grid search at width $k$ for $T$ steps costs $(G_k+1)k^rT$. We impose the following condition on the distance between the selected learning rate and the width-$k$ optimal learning rate.

\begin{assumption}[Grid proximity]\label{ass:native-grid-proximity-main}
For every sequence of widths $k$, horizons $T$, and grids $\mathcal G_k$ considered below, $|\bar\eta_{k,T}-\eta_{k,T}|\asymp_{\mathbb P}G_k^{-1}$.  
\end{assumption}
This is weaker than \cite[Appendix~B.3, Assumption~1]{ghosh2025understanding},
which requires the same bound with fixed constants for all sufficiently large
widths and grid sizes.
\begin{remark}\label{rem:native-grid-proximity-main}
If $T_n\to\infty$, $T_n^2/n\to0$, and $G_n^{-1}\gg(\log T_n)/T_n$, then $\mathbb P\{\bar\eta_{n,T_n}=2-G_n^{-1}\}\to1$ and $|\bar\eta_{n,T_n}-\eta_{n,T_n}|/G_n^{-1}\to1$ in probability, so Assumption~\ref{ass:native-grid-proximity-main} holds in this range.
\end{remark}

\paragraph{Joint width-horizon scaling.} Let $T_k\asymp k^\gamma$ be the horizon of every model of width $k$. 
Under joint width--horizon scaling, Definition~\ref{def:fast-transfer} compares each loss with the infinite-width optimum at its own horizon. Condition~\eqref{eq:fast-def} therefore reads
\[
\frac{|L_{m,T_m}(\bar\eta_{n,T_n})-L_{\infty,T_m}(\eta_{\infty,T_m})|}{|L_{k,T_k}(\bar\eta_{k,T_k})-L_{\infty,T_k}(\eta_{\infty,T_k})|}=o_{\mathbb P}(\mathcal F^{-\epsilon}).
\]
This must hold with the same $\epsilon>0$ for every feasible direct allocation.

\begin{proposition}[Fast transfer with rate separation under joint width--horizon scaling]\label{prop:native-horizon-transfer-main}
Suppose Assumptions~\ref{assump:source-capacity} and~\ref{ass:native-grid-proximity-main} hold, $r>0$, and $0<\gamma<1/2$.
\begin{enumerate}[leftmargin=*,itemsep=0pt]
\item If $0<\rho\le1$, transfer is fast with rate separation if and only if
\begin{equation}\label{eq:native-rho-low-main}
\rho>\frac{(1-2\gamma)(r+\gamma)(2r+3\gamma)}{\gamma(1+2\gamma)(r+2\gamma)}.
\end{equation}
\item If $\rho>1$, transfer is fast with rate separation if and only if $\rho<1/\gamma+s$ and $\rho$ is larger than the smaller root of
\begin{equation}\label{eq:native-rho-lower-root-main}
(r+2\gamma)(\gamma\rho)^2-[2r^2+(1+8\gamma)r+2\gamma+9\gamma^2]\gamma\rho+(r+\gamma)(1-\gamma)(2r+3\gamma)=0 .
\end{equation}
\end{enumerate}
When the condition holds, the optimal polynomial rate of transfer is attained by
\begin{equation}\label{eq:native-allocation-main}
n=\mathcal F^{1/(r+2\gamma)+o(1)},\qquad m=\mathcal F^{1/(r+\gamma)+o(1)},\qquad G_n\asymp T_n ,
\end{equation}
and $n$, $m$, $G_n$ can be chosen so that for some $q\in(0,1)$, every feasible direct allocation $(k,G_k)$ satisfies
\begin{equation}\label{eq:native-total-loss-comparison-main}
\mathbb P\{L_{m,T_m}(\bar\eta_{n,T_n})\le qL_{k,T_k}(\bar\eta_{k,T_k})\}\to1.
\end{equation}
Otherwise, transfer and direct tuning give the same optimal polynomial rate.
\end{proposition}

For $r=1$, the two cases combine into the single condition $\rho_-(\gamma)<\rho<1/\gamma+s$ of Proposition~\ref{prop:prescribed-informal} (see the hatched band in Figure~\ref{fig:phase}). Here $\rho_-(\gamma)$ is the right-hand side of \eqref{eq:native-rho-low-main} when that value is at most $1$, and the smaller root of \eqref{eq:native-rho-lower-root-main} otherwise. The left-hand side of \eqref{eq:native-rho-lower-root-main} equals $(1-2\gamma)(r+\gamma)(2r+3\gamma)-\gamma(1+2\gamma)(r+2\gamma)$ at $\rho=1$ and is negative at $\rho=1/\gamma-1>1$, so the smaller root is at most $1$ exactly when the right-hand side of \eqref{eq:native-rho-low-main} is; this is why the two cases combine. 

\paragraph{Common horizon scaling.} Let all models train for $T=\lfloor m^\gamma\rfloor$ steps, where $m$ is the larger width of transfer. 
Under common horizon scaling, Definition~\ref{def:fast-transfer} applies with both excess losses measured relative to the same value $L_{\infty,T}(\eta_{\infty,T})$.

\begin{theorem}[Fast transfer with rate separation under common horizon scaling]\label{thm:fast-transfer-common}
Suppose Assumption~\ref{assump:source-capacity} holds, $r>0$, $0<\gamma<1/2$, and
\begin{equation}\label{eq:common-rho-region-main}
\max\Bigl\{\frac1\gamma-1-\frac1r+\Bigl(2+\frac1r\Bigr)s,\ 2(r+1)+s-\frac r\gamma\Bigr\}<\rho<\frac1\gamma+s .
\end{equation}
There are $m$, $n=o(m)$, and $G_n\to\infty$, all fixed powers of $\mathcal F$, with $m^{r+\gamma}\asymp\mathcal F$, $(G_n+1)n^rT/\mathcal F\to0$, and $(G_n+1)n^rT+m^rT\le\mathcal F$ for large $\mathcal F$, for which transfer is fast with rate separation in the sense of Definition~\ref{def:fast-transfer}, with $\epsilon>0$ independent of $k$ and $G_k$. For every feasible direct allocation $(k,G_k)$, $\mathbb P\{L_{m,T}(\bar\eta_{n,T})<L_{k,T}(\bar\eta_{k,T})\}\to1$, and the optimal losses are ordered by width:
\begin{equation}\label{eq:width-ordering-main}
\mathbb P\{L_{n,T}(\eta_{n,T})>L_{m,T}(\eta_{m,T})\}\to1 .
\end{equation}
\end{theorem}

\begin{wrapfigure}{r}{0.44\textwidth}
\centering
\includegraphics[width=\linewidth]{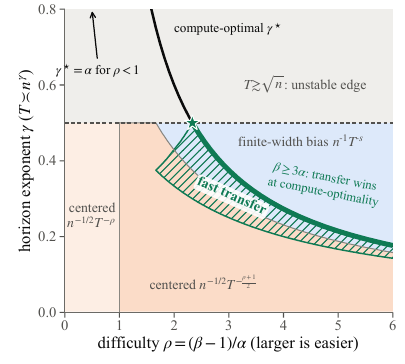}
\vspace{-8mm}
\caption{\small Phase diagram under common horizon scaling $T=\lfloor m^\gamma\rfloor$ ($\alpha=1.5$, cost $nT$), with the shading of Figure~\ref{fig:phase}. Hatched: the sufficient condition~\eqref{eq:common-rho-region-main} of Theorem~\ref{thm:fast-transfer-common}. Black: the compute-optimal exponent $\gamma^\star$; along its green part, $\beta\ge3\alpha$, transfer beats every direct grid search by a constant factor (Theorem~\ref{thm:compute-optimal-transfer}).}
\label{fig:phase-common}
\vspace{-4mm}
\end{wrapfigure}

For $r=1$, the region~\eqref{eq:common-rho-region-main} is the range $\max\{1/\gamma-2+3s,\,4+s-1/\gamma\}<\rho<1/\gamma+s$ of Proposition~\ref{prop:prescribed-informal}(ii), shown in Figure~\ref{fig:phase-common}. The region is nonempty for every $r>0$, $s\in(0,1)$, and $0<\gamma<1/2$: take $\rho=(1-\varepsilon)/\gamma+s$ with $\varepsilon>0$ small enough. Its upper boundary is the same as under joint width--horizon scaling, but its lower boundary has a different origin. Since the smaller model is now trained for as many steps as the larger one, the horizon mismatch behind the threshold $\rho_-(\gamma)$ disappears. For small $\rho$, however, the gain from increasing the width is smaller than the fluctuations across independent sketches, so the learning rate selected at the smaller width need not perform well at the larger width. Within the region, the positive finite-width bias and the effect of the grid on the infinite-width loss dominate these two-sided fluctuations, which is why the optimal losses themselves are ordered by width~\eqref{eq:width-ordering-main}. As the condition is only sufficient, transfer may also be fast with rate separation outside the hatched region.

\subsection{Compute-optimal scaling and transfer}

The proofs of the results in this subsection are given in Appendix~\ref{app:compute-optimal-proofs}. 
For $r=1$, we always have $r<1/s=\alpha/(\alpha-1)$, so only the case $r<1/s$ of Corollaries~\ref{cor:compute-optimal-scaling-critical} and~\ref{cor:compute-optimal-scaling-high} below arises, and Theorem~\ref{thm:compute-optimal-transfer} requires only $\beta\ge3\alpha$.

\begin{proposition}[Compute-optimal loss]\label{prop:compute-optimal-allocation}
Suppose Assumption~\ref{assump:source-capacity} holds and $r>0$. There is a positive deterministic function $\mathcal L_r(\mathcal F)$, given in Corollaries~\ref{cor:compute-optimal-scaling-low}--\ref{cor:compute-optimal-scaling-high}, such that for any fixed $\varepsilon>0$ and deterministic positive integers $n=n(\mathcal F)$, $T=T(\mathcal F)$ with $n^rT\le\mathcal F$,
\[
\mathbb P\{L_{n,T}(\eta_{n,T})<(1-\varepsilon)\mathcal L_r(\mathcal F)\}\to0 .
\]
Moreover, there are deterministic $n_{\mathcal F}$, $T_{\mathcal F}$ with $n_{\mathcal F}^rT_{\mathcal F}\le\mathcal F$ and $L_{n_{\mathcal F},T_{\mathcal F}}(\eta_{n_{\mathcal F},T_{\mathcal F}})/\mathcal L_r(\mathcal F)\to1$ in probability.
\end{proposition}

Under the conditions of Proposition~\ref{prop:compute-optimal-allocation},
define
\begin{equation}\label{eq:compute-frontier-exponent}
 E_r=
 \begin{cases}
  \alpha\rho/(r+\alpha),&0<\rho\leq 1,\\
  \rho/\{1+r(\rho-s)\},&\rho>1,\ 0<r<1/s,\\
  \alpha/(r+\alpha),&\rho>1,\ r\ge1/s.
 \end{cases}
\end{equation}
The positive constants $C_r$ below are identified in
Appendix~\ref{app:compute-optimal-scaling}.

\begin{corollary}[Compute-optimal scaling for $0<\rho<1$]
\label{cor:compute-optimal-scaling-low}
If $0<\rho<1$, then
\begin{equation}\label{eq:compute-low-rho-rates-main}
\mathcal L_r(\mathcal F)=C_r\mathcal F^{-E_r},
\end{equation}
and a feasible allocation has this loss order if and only if
\begin{equation}\label{eq:compute-low-rho-allocation-main}
n\asymp\mathcal F^{1/(r+\alpha)},\qquad T\asymp\mathcal F^{\alpha/(r+\alpha)}\asymp n^\alpha .
\end{equation}
\end{corollary}

\begin{corollary}[Compute-optimal scaling for $\rho=1$]
\label{cor:compute-optimal-scaling-critical}
Suppose $\rho=1$. If $0<r<1/s$, then $\mathcal L_r(\mathcal F)=C_r\mathcal F^{-E_r}(\log\mathcal F)^{rE_r}$, attained by
\begin{equation}\label{eq:compute-rho-one-short-allocation-main}
n\asymp\mathcal F^{1/(r+\alpha)}(\log\mathcal F)^{E_r},\qquad T\asymp\mathcal F^{E_r}(\log\mathcal F)^{-rE_r}\asymp\frac{n^\alpha}{(\log n)^\alpha}.
\end{equation}
If $r=1/s$, then $\mathcal L_r(\mathcal F)=\frac{s\Gamma(s)}{2\alpha^24^s}\mathcal F^{-s}\log\mathcal F$, attained by allocations with $T$ smaller than $n^\alpha$ by a logarithmic factor. If $r>1/s$, then $\mathcal L_r(\mathcal F)=C_r\mathcal F^{-E_r}\log\mathcal F$, attained if and only if $n\asymp\mathcal F^{1/(r+\alpha)}$ and $T\asymp n^\alpha$. Every allocation attaining the optimal order has $T=n^{\alpha+o(1)}$.
\end{corollary}

\begin{corollary}[Compute-optimal scaling for $\rho>1$]
\label{cor:compute-optimal-scaling-high}
Suppose $\rho>1$ and let $\gamma^\star=1/(\rho-s)=\alpha/(\beta-\alpha)$. If $0<r<1/s$, then $\mathcal L_r(\mathcal F)=C_r\mathcal F^{-E_r}$, attained by
\begin{equation}\label{eq:compute-optimal-rates-main}
n\asymp\mathcal F^{1/(r+\gamma^\star)},\qquad T\asymp\mathcal F^{\gamma^\star/(r+\gamma^\star)}.
\end{equation}
If $r=1/s$, then
\begin{equation}\label{eq:compute-critical-loss-main}
\mathcal L_r(\mathcal F)=\frac{\|w^\star\|^2\Gamma(s)}{2\alpha4^s}\mathcal F^{-s},
\end{equation}
and for every fixed $\gamma_0\in(\gamma^\star,\alpha)$ there are feasible allocations attaining it with
\begin{equation}\label{eq:compute-critical-rates-main}
n_{\mathcal F}\sim\mathcal F^{1/(r+\gamma_0)},\qquad T_{\mathcal F}\sim\mathcal F^{\gamma_0/(r+\gamma_0)}.
\end{equation}
At the endpoint choices $\gamma_0=\gamma^\star$ and $\gamma_0=\alpha$, feasible allocations attain the same optimal exponent.
If $r>1/s$, then $\mathcal L_r(\mathcal F)=C_r\mathcal F^{-\alpha/(r+\alpha)}$, attained if and only if
\begin{equation}\label{eq:compute-long-horizon-rates-main}
n\asymp\mathcal F^{1/(r+\alpha)},\qquad T\asymp\mathcal F^{\alpha/(r+\alpha)}\asymp n^\alpha .
\end{equation}
\end{corollary}

In the variables of~\cite{paquette2024phases} (covariance eigenvalues $j^{-2a}$ and target coefficients $j^{-b}$, so that $\alpha=2a$ and $\beta=2a+2b$), the exponent for $\rho>1$ and $r=1$ is $E_1=(2a+2b-1)/(2(a+b))$, with optimal width of order $\mathcal F^{b/(a+b)}$, as in their Phase~II. In their setting, online SGD enters a noise-dominated phase for $b>a$. Population GD has no such phase, and the formulas for $E_1$ and the optimal width hold for all $\rho>1$.

Under compute-optimal scaling, Theorem~\ref{thm:compute-optimal-transfer} below shows that if $\beta\ge3\alpha$ and $r\le1/s$, there exists a transfer allocation that beats every direct allocation by a constant factor. This allocation is $(n,G_n,m)$ with $n=\lfloor m/\log m\rfloor$ and $G_n=\lceil(\log m)^{r/2}\rceil$. Let $T_j$ be the compute-optimal horizon schedule~\eqref{eq:compute-optimal-horizon-main} of Appendix~\ref{app:compute-optimal-transfer}. The model of width $m$ is trained for $T_m$ steps, and the grid search at width $n$ uses the horizon $T_n$ under joint width--horizon scaling and $T_m$ under common horizon scaling. Here $m$ is the largest width that the budget allows. Direct tuning may choose any deterministic $k$, $T$, and $G_k$ with $(G_k+1)k^rT\le\mathcal F$.

\begin{theorem}[A constant-factor improvement over direct tuning]\label{thm:compute-optimal-transfer}
Suppose Assumption~\ref{assump:source-capacity} holds, $\beta\ge3\alpha$, and $0<r\le1/s$. Then $L_{m,T_m}(\bar\eta_{n,T_n})$ and $L_{m,T_m}(\bar\eta_{n,T_m})$ are both $\mathcal L_r(\mathcal F)\{1+o_{\mathbb P}(1)\}$. Every direct allocation satisfies
\begin{align}
\mathbb P\!\left\{L_{m,T_m}(\bar\eta_{n,T_n})
 \le \frac{1+2^{-s}}2L_{k,T}(\bar\eta_{k,T})\right\}&\to1,
 \label{eq:compute-native-transfer-comparison-main}\\
\mathbb P\!\left\{L_{m,T_m}(\bar\eta_{n,T_m})
 \le \frac{1+2^{-s}}2L_{k,T}(\bar\eta_{k,T})\right\}&\to1.
 \label{eq:compute-common-transfer-comparison-main}
\end{align}
\end{theorem}
Proposition~\ref{prop:compute-long-transfer-failure} below shows that the conditions $\beta\ge3\alpha$ and $r\le1/s$ are sharp.
\begin{proposition}[Failure of a uniform improvement over direct tuning]\label{prop:compute-long-transfer-failure}
Suppose Assumption~\ref{assump:source-capacity} holds and either $\beta<3\alpha$ or $r>1/s$. Let $T_j\to\infty$ be any deterministic horizon schedule attaining the compute-optimal loss order, $L_{j,T_j}(\eta_{j,T_j})=O_{\mathbb P}\{\mathcal L_r(j^rT_j)\}$. Let $m\to\infty$, and let $1\le n\le m$ and $G_n\ge1$ be deterministic, with independent sketches at widths $n$ and $m$.
\begin{enumerate}[leftmargin=*,itemsep=0pt]
\item Under joint width--horizon scaling, there are $k$ and $G_k\ge1$ with $(G_k+1)k^rT_k\le m^rT_m$ and for every fixed $q>0$,
\begin{equation}\label{eq:compute-long-native-failure-main}
\limsup_{m\to\infty}\mathbb P\{L_{m,T_m}(\bar\eta_{n,T_n})\le qL_{k,T_k}(\bar\eta_{k,T_k})\}<1.
\end{equation}
\item Under common horizon scaling, there are $k$ and $G_k\ge1$ with $(G_k+1)k^rT_m\le m^rT_m$ and for every fixed $q>0$,
\begin{equation}\label{eq:compute-long-common-failure-main}
\limsup_{m\to\infty}\mathbb P\{L_{m,T_m}(\bar\eta_{n,T_m})\le qL_{k,T_m}(\bar\eta_{k,T_m})\}<1.
\end{equation}
\end{enumerate}
\end{proposition}

Theorem~\ref{thm:compute-main} combines Theorem~\ref{thm:compute-optimal-transfer} and Proposition~\ref{prop:compute-long-transfer-failure}. With $r=1$, the condition $r>1/s$ in Proposition~\ref{prop:compute-long-transfer-failure} never holds, which gives the dichotomy $\beta\ge3\alpha$ versus $\beta<3\alpha$. The factor $(1+2^{-s})/2$ applies to every $0<r\le1/s$ because $E_r\ge s$ for these $r$.

\begin{remark}[A prescribed learning rate]\label{rem:gd-single-run}
In practice,   sometimes a model is trained at one prescribed learning rate instead of running a grid search. In the setting of Theorem~\ref{thm:compute-optimal-transfer} with $r<1/s$, transfer also beats such a model: Fix $\eta\in[1,2)$, let $k$ and $T$ be deterministic positive integers with $k^rT\le\mathcal F$, and consider one model of width $k$ that is trained at $\eta$ for $T$ steps. If $k$ or $T$ stays bounded, Step~1 of the proof of Proposition~\ref{prop:compute-optimal-allocation} bounds the loss of this model below in probability by a positive constant. If $T/k^\alpha$ stays bounded below, the budget gives $k\le C\mathcal F^{1/(r+\alpha)}$, so~\eqref{eq:rank-loss-lower-bound} bounds the loss of this model below by $c\mathcal F^{-\alpha/(r+\alpha)}$. This exceeds $\mathcal L_r(\mathcal F)$ by a polynomial factor, as $E_r>\alpha/(r+\alpha)$ for $\rho>1$ and $r<1/s$. Otherwise $T^{1/\alpha}/k\to0$, and Lemma~\ref{lem:compute-optimized-loss} with $\delta=2-\eta$ gives $L_{k,T}(\eta)\ge(2/\eta)^sL_{k,T}(\eta_{k,T})\{1-o_{\mathbb P}(1)\}$. Proposition~\ref{prop:compute-optimal-allocation} bounds the right-hand side below by $(2/\eta)^s\mathcal L_r(\mathcal F)\{1-o_{\mathbb P}(1)\}$. As the transferred losses in Theorem~\ref{thm:compute-optimal-transfer} are $\mathcal L_r(\mathcal F)\{1+o_{\mathbb P}(1)\}$, in each case they are at most $(\eta/2)^s+o_{\mathbb P}(1)$ times the loss of this model.
\end{remark}

\input{03_A6_replace_SGD_subsection}

\subsection{Experimental details}\label{app:experiments}

Figures~\ref{fig:teaser}(a) and~\ref{fig:tp} use $16$ training inputs and $256$ validation inputs $x\sim\cN(0,I_4)$ with labels $y=\sin(2\langle u,x\rangle)$ for a fixed unit vector $u$. The network starts from a standard Gaussian initialization and is trained by full-batch GD on the square loss. Within one grid search, we use the same initialization.  The limits $\eta_\infty^\star$ and $\cL_\infty^\star$ are extrapolated from finite widths by fitting power laws in $n$, with a free exponent for $\cL_\infty^\star$. In Figure~\ref{fig:tp}(b), $s(\eta_\infty^\star)$ is the sample standard deviation of $\sqrt n\,\cL_n^\star$ at $n=8192$.

In Figures~\ref{fig:teaser}(b), \ref{fig:regimes} and~\ref{fig:slr}, the loss is evaluated in closed form from~\eqref{eq:gd-loss}. We keep the first $d$ eigenvalues of $\Sigma$ and sample $A_n$ exactly from the Wishart law. As the loss is convex in $\eta$, the optimal learning rate is found by bisection on $[1,2]$. We take $d=600$ in Figures~\ref{fig:teaser}(b) and~\ref{fig:slr}(c), $d=160$ in Figure~\ref{fig:regimes}, $d=400$ in Figure~\ref{fig:slr}(d) and $d=2\times10^6$ in Figures~\ref{fig:slr}(a) and~(b). The probabilities in Figures~\ref{fig:slr}(c) and~(d) are averages over $400$ and $600$ pairs of independent sketches, respectively.

For Figures~\ref{fig:teaser}(c) and~\ref{fig:sgd}--\ref{fig:sgd-schedule-shape}, we simulate online SGD   in the eigenbasis of $A_n$. Within one run, we use the same sketch and samples for all learning rates. The expected loss given the sketch is computed from Proposition~\ref{prop:sgd-volterra}. Figure~\ref{fig:sgd} uses $d=2000$, and  (a) has $T=512$ and $B=16384$. Figure~\ref{fig:teaser}(c) shows the same simulation as Figure~\ref{fig:sgd}(b). Figure~\ref{fig:sgd-noise} uses $d=4096$, and  (c) takes $x=0.551$ for the constant learning rate and $x_0=0.341$ for the schedule. Figure~\ref{fig:sgd-schedule-shape} uses $x=x_0$ and $B=4$.

%% file: 03_A6_replace_SGD_subsection.tex
\subsection{Online SGD: additional details}\label{app:sgd-details}

The proofs of the results in this subsection are given in Appendix~\ref{app:sgd-proofs}.

\subsubsection{Exact dynamics}
Write $x_{t,i}=\Sigma^{1/2}g_{t,i}$ and $y_{t,i}=\langle x_{t,i},w^\star\rangle+\varepsilon_{t,i}$, where the $g_{t,i}\sim\cN(0,I)$ and the label noises $\varepsilon_{t,i}$ are independent across samples and steps. Then the residual $r_t:=\Sigma^{1/2}(W_n^\top\theta_t-w^\star)$ evolves from $r_0=-b$ by
\begin{equation}\label{eq:sgd-residual}
r_{t+1}=(I-\eta_tA_n\hat G_t)\,r_t+\eta_tA_n\xi_t,\qquad\hat G_t:=\frac1B\sum_{i=1}^Bg_{t,i}\otimes g_{t,i},\qquad\xi_t:=\frac1B\sum_{i=1}^B\varepsilon_{t,i}\,g_{t,i}.
\end{equation}
The excess population loss is $L^{\rm SGD}_{n,T}(\eta)=\frac12\|r_T\|^2$. Each batch is independent of the preceding iterates, with $\E\hat G_t=I$ and $\E\xi_t=0$. Thus conditional on the sketch, the mean residual follows population GD, that is,
\[
\E[r_{t+1}\mid W_n] =(I-\eta_tA_n)\E[r_t\mid W_n].
\] 
The expected loss also depends on the residual covariance, whose
evolution closes because the inputs are Gaussian (Appendix \ref{app:sgd-exact})
\cite{bordelon2022learning,paquette2024phases}. To express this evolution as a scalar equation, define
\[
q_t(\lambda):=(1-\eta_t\lambda)^2+\eta_t^2\lambda^2/B, \qquad Q_{t:r}:=\prod_{t\le u<r}q_u(A_n),  \qquad \kappa(r,t):=\frac{\eta_t^2}B\tr(A_n^2Q_{t+1:r}),
\]
with $Q_{r:r}=I$.

\begin{proposition}[Exact expected loss]\label{prop:sgd-volterra}
Conditional on the sketch, the expected loss satisfies the discrete
Volterra equation
\begin{equation}\label{eq:sgd-volterra}
2\bar L^{\rm SGD}_{n,r}(\eta)=\langle b,Q_{0:r}b\rangle+\sum_{t<r}\kappa(r,t)\,\bigl(2\bar L^{\rm SGD}_{n,t}(\eta)+\sigma^2\bigr),\qquad0\le r\le T .
\end{equation}
\end{proposition}

The first term is the contribution of the initial residual. In the sum, $2\bar L^{\rm SGD}_{n,t}(\eta)$ and $\sigma^2$ give the contributions from minibatch sampling and label noise at step $t$, and $\kappa(r,t)$ gives their contribution at step $r$. For a constant learning rate and $\sigma=0$, \eqref{eq:sgd-volterra} is the Volterra equation of~\cite{paquette2024phases} and their learning rate corresponds to $\eta/B$. However, such an equation describes only the expected loss. To study the fluctuation of a single run, Appendix~\ref{app:sgd-chaos} shows that the residual itself satisfies a Volterra equation with random weights.

\paragraph{Constant learning rates: stationary loss.} At a constant learning rate, the kernel $\kappa(r,t)$ depends only on $r-t$. Provided $\frac12(1+B^{-1})\eta<1$, the next proposition shows that the sum $\sum_{r>t}\kappa(r,t)$ converges in probability as $n\to\infty$ to
\begin{equation}\label{eq:sgd-kappa}
\bar m_\infty(\eta):=\frac{\eta}{2B}\tr\Bigl[\Sigma\Bigl\{I-\tfrac12(1+B^{-1})\,\eta\Sigma\Bigr\}^{-1}\Bigr]=\frac{\eta\tr\Sigma}{2B}\{1+O(\eta)\}.
\end{equation}

\begin{proposition}[Exact second moments]\label{prop:sgd-exact}
Fix the sketch, a constant learning rate $\eta>0$, a batch size
$B\ge1$, and $\sigma\ge0$. The second-moment matrix
$K_t:=\E[r_t\otimes r_t\mid W_n]$ satisfies $K_0=b\otimes b$ and
\begin{equation}\label{eq:sgd-second-moment}
K_{t+1}=(I-\eta A_n)\,K_t\,(I-\eta A_n)+\frac{\eta^2}{B}\bigl\{A_nK_tA_n+(\tr K_t+\sigma^2)\,A_n^2\bigr\},
\end{equation}
whose trace is $2\bar L^{\rm SGD}_{n,t+1}.$
Define $q(\lambda):=(1-\eta\lambda)^2+\eta^2\lambda^2/B$ and $ \kappa_\ell =\frac{\eta^2}B\tr[A_n^2q(A_n)^{\ell-1}]$. Then $\kappa(r,t)=\kappa_{r-t}$, and
\eqref{eq:sgd-volterra} becomes
\begin{equation}\label{eq:sgd-renewal}
2\bar L^{\rm SGD}_{n,T}(\eta)=\langle b,q(A_n)^Tb\rangle+\sum_{\ell=1}^T\kappa_\ell\,\bigl\{2\bar L^{\rm SGD}_{n,T-\ell}(\eta)+\sigma^2\bigr\}.
\end{equation}
In particular, the label noise injected at the final step gives $2\bar L^{\rm SGD}_{n,T}(\eta)\ge\eta^2\sigma^2\tr(A_n^2)/B$ for every $T\ge1$. Let $\bar m:=\sum_{\ell\ge1}\kappa_\ell$. If $q(\lambda)<1$ for every nonzero eigenvalue $\lambda$ of $A_n$, then
\[
\bar m=\frac{\eta}{2B}\tr\Bigl[A_n\Bigl\{I-\tfrac12(1+B^{-1})\,\eta A_n\Bigr\}^{-1}\Bigr].
\]
If in addition $\bar m<1$, then 
\[
\lim_{T\to\infty}2\bar L^{\rm SGD}_{n,T}(\eta)
=
\frac{\|\Pi_nb\|^2+\sigma^2\bar m}{1-\bar m},
\] where $\Pi_n$ is the orthogonal projection onto $\ker A_n$.
Finally, if $\frac12(1+B^{-1})\eta<1$, then
$\bar m\to\bar m_\infty(\eta)$ in probability as $n\to\infty$.
\end{proposition}

Without label noise, the component $\Pi_nb$ of the target, which the width-$n$ model cannot represent, plays the role of label noise. The GD loss converges to $\frac12\|\Pi_nb\|^2$, and the expected loss of SGD to $\frac12\|\Pi_nb\|^2/(1-\bar m)$.

\subsubsection{Noiseless SGD}

The next theorem gives the three-term expansion~\eqref{eq:sgd-three-terms}, on which Theorem~\ref{cor:sgd-interior} is based, together with its first two derivatives in $\eta$. Let Assumption~\ref{assump:source-capacity} hold with $\rho>1$ and $\sigma=0$, fix a compact interval $\mathcal E\subset(0,2)$, and let $n,T,B\to\infty$ with $T/n^\alpha\to0$. Let $\Lambda_{n,T,B}(\eta)$ be the right-hand side of~\eqref{eq:sgd-three-terms} without the factor $1+o_{\mathbb P}(1)$. We write
\[
\varepsilon_{n,T,B}:=T^{-\rho}+n^{-1}T^{-s}+B^{-1}T^{-(1+s)}\qquad(1\le B\le\infty)
\]
for the SGD loss scale, so that $\varepsilon_{n,T,\infty}=T^{-\rho}+n^{-1}T^{-s}$ is the GD loss scale.

\begin{theorem}[Loss curve of noiseless SGD]\label{thm:sgd-three-errors}
Under these assumptions, for $k\in\{0,1,2\}$,
\begin{equation}\label{eq:sgd-expansion}
\textstyle\sup_{\eta\in\mathcal E}\bigl|\partial_\eta^k\{L^{\rm SGD}_{n,T}(\eta)-\Lambda_{n,T,B}(\eta)\}\bigr|=o_{\mathbb P}(\varepsilon_{n,T,B}).
\end{equation}
If instead $B\le B_0$ for a fixed $B_0$, there is $c>0$, depending only on $B_0$, $\mathcal E$, $\alpha$ and $\beta$, such that for every $\eta\in\mathcal E$ and every positive $Q_n$ determined by the sketch,
\[
\liminf_{n\to\infty}\mathbb P\bigl\{|L^{\rm SGD}_{n,T}(\eta)/Q_n-1|>c\bigr\}\ge c .
\]
\end{theorem}

Theorem~\ref{cor:sgd-interior} normalizes by the contribution from minibatch sampling and therefore assumes that it is of leading order. The next proposition normalizes by $\varepsilon_{n,T,B}$ instead and allows any limits of the ratios of the three terms to $\varepsilon_{n,T,B}$.

\begin{proposition}[Curve collapse for general ratios]\label{prop:sgd-collapse-general}
In the setting of Theorem~\ref{thm:sgd-three-errors}, suppose that $T^{-\rho}$, $n^{-1}T^{-s}$ and $B^{-1}T^{-(1+s)}$, divided by $\varepsilon_{n,T,B}$, converge to $\omega_1$, $\omega_2$ and $\omega_3$. Then $\varepsilon_{n,T,B}^{-1}L^{\rm SGD}_{n,T}(\eta)$ converges in probability, uniformly over $\eta\in\mathcal E$ with its first two derivatives, to
\begin{equation}\label{eq:sgd-mixture}
G_\omega(\eta):=\tfrac12\bigl\{\omega_1c(\rho)\eta^{-\rho}+\omega_2c(s)\|w^\star\|^2\eta^{-s}+\omega_3c(1+s)\mathcal V(\eta)\eta^{-(1+s)}\bigr\}.
\end{equation}
If $\omega_3=0$, $G_\omega$ is strictly decreasing, and every minimizer of $L^{\rm SGD}_{n,T}$ on $\mathcal E$ converges to $\max\mathcal E$ in probability. If $\omega_3>0$, $G_\omega$ has a unique minimizer $\eta_\omega$ in $(0,2)$ and $G_\omega''(\eta_\omega)>0$. If moreover $\eta_\omega\in\operatorname{int}\mathcal E$ and $\hat\eta$ is a minimizer of $L^{\rm SGD}_{n,T}$ on $\mathcal E$, then $\hat\eta\to\eta_\omega$ in probability and
\begin{equation}\label{eq:sgd-interior-scales}
L^{\rm SGD}_{n,T}(\hat\eta)=\varepsilon_{n,T,B}\{G_\omega(\eta_\omega)+o_{\mathbb P}(1)\},\qquad\partial_\eta^2L^{\rm SGD}_{n,T}(\hat\eta)=\varepsilon_{n,T,B}\{G_\omega''(\eta_\omega)+o_{\mathbb P}(1)\}.
\end{equation}
\end{proposition}

The limit $G_\omega$ gives an exact functional scaling law~\cite{li2025functional} for constant learning rates. If $\omega_3>0$, then $\omega=(a,r,1)/(1+a+r)$ with $a$ and $r$ of Theorem~\ref{cor:sgd-interior}, and $G_\omega=G_{a,r}/\{2(1+a+r)\}$. By~\eqref{eq:sgd-interior-scales}, the curvature at the optimum is of the order of the loss, whereas for GD it exceeds the loss by a factor of order $T$ (Proposition~\ref{thm:slr-population-edge}).

\paragraph{When noiseless SGD matches population GD.} The next corollary of Theorem~\ref{thm:sgd-three-errors} compares the loss of a single run of SGD with the GD loss on the same sketch.

\begin{corollary}[Phases of noiseless online SGD]\label{cor:sgd-phases}
In the setting of Theorem~\ref{thm:sgd-three-errors}, fix $\eta\in\mathcal E$. Then $L^{\rm SGD}_{n,T}(\eta)/L_{n,T}(\eta)\to1$ in probability if and only if $B^{-1}T^{-(1+s)}=o(T^{-\rho}+n^{-1}T^{-s})$, which holds whenever $\rho\le1+s$. Suppose that $T\asymp n^\gamma$ and $B\asymp n^\delta$ with $0<\gamma<\alpha$ and $\delta>0$. The ratio then fails to converge to one exactly when
\begin{equation}\label{eq:sgd-phase-region}
\rho>1+s,\qquad\gamma<1,\qquad\delta\le\min\{\gamma(\rho-1-s),\,1-\gamma\},
\end{equation}
and in this regime $L^{\rm SGD}_{n,T}(\eta)\asymp_{\mathbb P}n^{-\delta-\gamma(1+s)}$. When both inequalities on $\delta$ are strict, the contribution from minibatch sampling dominates the other two terms of~\eqref{eq:sgd-three-terms}.
\end{corollary}

\subsubsection{Label noise and decaying schedules}

\paragraph{Vanishing constant learning rates.} If every $\hat G_t$ in~\eqref{eq:sgd-residual} is replaced by its mean $I$, the residual $r_T$ at a constant learning rate $\eta$ is the GD residual $-(I-\eta A_n)^Tb$ plus the accumulated label noise
\begin{equation}\label{eq:sgd-label-response}
\zeta_T(\eta):=\eta\sum_{t<T}(I-\eta A_n)^{T-1-t}A_n\xi_t.
\end{equation}
Let $Y$ be the Gaussian process of Theorem~\ref{thm:sgd-constant-curve}.

\begin{proposition}[Vanishing constant learning rates]\label{prop:sgd-weak}
Let Assumption~\ref{assump:source-capacity} hold. Fix $\sigma^2>0$, let the batch size $B\ge1$ be fixed or depend on $n$, and let $X\subset(0,\infty)$ be a compact interval. Let $n,T\to\infty$ and $\nu\to0$ satisfy
\[
\nu T\to\infty,
\qquad
(\nu T)^{\max(1/\alpha,\,\rho-s)}\,(\log(\nu T))^{\mathbf 1\{\rho=1\}}=o(n).
\]
Then
\begin{equation}\label{eq:sgd-weak-step}
2L^{\rm SGD}_{n,T}(\nu x)=\bigl\|(I-\nu xA_n)^Tb\bigr\|^2+\bigl\|\zeta_T(\nu x)\bigr\|^2+R_n(x),
\end{equation}
where $\|R_n\|_{C^k(X)}=o_{\mathbb P}((\nu T)^{-\rho}+\nu/B)$ for every $k$, $\frac{B}{\sigma^2\nu}\|\zeta_T(\nu\,\cdot)\|^2\Rightarrow\|Y_\cdot\|^2$ in distribution in $C^k(X)$, and~\eqref{eq:sgd-constant-mean} holds with $\eta=\nu x$, uniformly over $x\in X$. Fix $x\in X$. Then $L^{\rm SGD}_{n,T}(\nu x)/\bar L^{\rm SGD}_{n,T}(\nu x)\to1$ in probability if and only if $\nu^{\rho+1}T^\rho/B\to0$, and the same holds for $L^{\rm SGD}_{n,T}(\nu x)/L_{n,T}(\nu x)$.
\end{proposition}

\paragraph{Transfer setting.} We compare transfer with direct tuning as in Definition~\ref{def:fast-transfer}. Every run uses the same batch size $B$. Within one grid search, we use the same sketch and samples. Let $\gamma>0$, and write $T_k$ for the horizon of any model of width $k$ in transfer and in direct tuning. Under joint width-horizon scaling, $T_k:=\lfloor k^\gamma\rfloor$. Under common horizon scaling, $T_k:=\lfloor m^\gamma\rfloor$ for every width $k$, where $m$ is the larger width of transfer. In both cases, training a model of width $k$ costs $\mathcal C_k=kBT_k$. We write $L_{\rm tr}$ and $L_{\rm dir}$ for the losses of transfer and of direct tuning.

\paragraph{No fast transfer at constant learning rates.} Let $X=[x_-,x_+]$. Transfer selects a parameter $\hat x\in X$ and trains one model of width $m$ within the budget $\mathcal F$, for $T_m$ steps with the learning rate~\eqref{eq:sgd-constant-family} at $x=\hat x$. We compare transfer with the direct allocation that has width $k:=\lfloor m/4\rfloor$ and the grid $\{x_-,x_+\}$, which costs at most half as much as training the model of width $m$. Then
\[
L_{\rm tr}=L^{\rm SGD}_{m,T_m}(\eta(\hat x)),\qquad
L_{\rm dir}=\min\bigl\{L^{\rm SGD}_{k,T_k}(\eta(x_-)),\,L^{\rm SGD}_{k,T_k}(\eta(x_+))\bigr\}.
\]

\begin{theorem}[No fast transfer at constant learning rates]\label{thm:sgd-constant-obstruction}
Let Assumption~\ref{assump:source-capacity} hold, fix $\sigma^2>0$ and $\gamma>0$, and use joint width-horizon scaling or common horizon scaling. Let the batch size $B\ge1$, which may depend on $\mathcal F$, be such that the assumptions of Theorem~\ref{thm:sgd-constant-curve} hold for the model of width $m$, and let $\hat x$ and the sketches and samples used at widths $m$ and $k$ be independent. Then, however $\hat x$ is selected, the direct allocation above beats transfer with probability bounded away from zero, that is,
\[
\liminf_{\mathcal F\to\infty}\mathbb P\bigl\{L_{\rm tr}>L_{\rm dir}\bigr\}>0.
\]
\end{theorem}

\paragraph{Continuous-time schedule calculation.} This calculation is heuristic for discrete SGD, because the approximation~\eqref{eq:sgd-response} neglects the noise from minibatch sampling and replaces the updates by gradient flow. Theorems~\ref{thm:sgd-easy} and~\ref{thm:sgd-hard} and Proposition~\ref{prop:sgd-hard-lower} give the corresponding rigorous results for SGD afterwards. As the first term of~\eqref{eq:sgd-response} depends only on $\eta_{0:T}$, we fix $\eta_{0:T}$ and minimize the label-noise term $\sigma^2(2B)^{-1}\sum_{t<T}\eta_t^2\tr(A_n^2e^{-2\eta_{t+1:T}A_n})$ in its continuous analogue.  

Let $\mathcal M:(0,\infty)\to(0,\infty)$ be continuous and nonincreasing with $\int_0^1\mathcal M^{1/2}<\infty$. For a measurable learning rate schedule $\eta:[0,T]\to[0,\infty)$, let
\[
\eta_{t:T}:=\int_t^T\eta(t')\,dt',\qquad
\mathcal N[\eta]:=\int_0^T\eta(t)^2\mathcal M(\eta_{t:T})\,dt .
\]
Thus $\eta_{0:T}=\int_0^T\eta(t')\,dt'$. On $\{t:\eta_{t:T}=0\}$, set $\eta(t)^2\mathcal M(\eta_{t:T})$ and $\eta(t)\mathcal M(\eta_{t:T})^{1/2}$ to zero. This set is an interval ending at $T$, on which $\eta=0$ almost everywhere.

\begin{proposition}[Continuous-time minimization at fixed cumulative learning rate]\label{prop:sgd-capped}
If no pointwise upper bound is imposed, then for $\eta_{0:T}>0$,
\[
\mathcal N[\eta]\ge\frac1T\Bigl\{\int_0^{\eta_{0:T}}\mathcal M^{1/2}\Bigr\}^2,
\]
with equality if and only if $\eta(t)\mathcal M(\eta_{t:T})^{1/2}$ is constant almost everywhere. For $\mathcal M(u)=c(1+s)u^{-(1+s)}$, equality holds for $\eta(t)=2\alpha(\eta_{0:T}/T)(1-t/T)^{2\alpha-1}$ as in~\eqref{eq:sgd-cooldown}. 

For this $\mathcal M$, fix $\eta_{\max}>0$ and $0<\eta_{0:T}\le\eta_{\max}T$. If $2\alpha\eta_{0:T}/T\le\eta_{\max}$, the same schedule is also the minimizer under $0\le\eta(t)\le\eta_{\max}$. If $\eta_{\max}T/(2\alpha)<\eta_{0:T}<\eta_{\max}T$, the minimizer is unique almost everywhere and is
\[
\eta(t)=\eta_{\max}\min\left\{1,\left(\frac{T-t}{w}\right)^{2\alpha-1}\right\},
\qquad
w=\frac{2\alpha}{2\alpha-1}\left(T-\frac{\eta_{0:T}}{\eta_{\max}}\right).
\]
For $\eta_{0:T}=\eta_{\max}T$, the minimizer is $\eta(t)\equiv\eta_{\max}$.
\end{proposition}

\paragraph{The easy phase with growing batches and finite-width bias.} Theorem~\ref{thm:sgd-easy} assumes a fixed batch and~\eqref{eq:sgd-window}. The next proposition allows batches $B=B_n$ with $B=o(T^{\rho-s})$, for which the peak $2\alpha(B/T^{\rho-s})^{\alpha/\beta}$ still vanishes. For $\rho>1$, \eqref{eq:sgd-window} makes the finite-width bias negligible, and the proposition also allows widths at which this bias is of the same order as the loss. Let $n,T\to\infty$ with
\begin{equation}\label{eq:sgd-easy-window}
\begin{aligned}
\frac{\eta_{0:T}(1)^{1/\alpha}}n&\to0 &&(\rho<1),\\
\frac{\eta_{0:T}(1)^{1/\alpha}\log\eta_{0:T}(1)}n&\to0 &&(\rho=1),\\
\frac{c(s)\|w^\star\|^2}{c(\rho)}\frac{\eta_{0:T}(1)^{\rho-s}}n&\to\mu\in[0,\infty) &&(\rho>1).
\end{aligned}
\end{equation}
and set $\mu=0$ for $\rho\le1$. With $\mu=0$, these conditions imply~\eqref{eq:sgd-window} for $\eta_{0:T}=\eta_{0:T}(1)$.

\begin{proposition}[Easy phase with growing batches and finite-width bias]\label{prop:sgd-easy-general}
Let Assumption~\ref{assump:source-capacity} hold with $\rho>s$, let $\sigma^2>0$ be fixed and $B\ge1$ with $B=o(T^{\rho-s})$, fix a compact interval $X\subset(0,\infty)$, use the schedules~\eqref{eq:sgd-easy-family}, and let $n,T\to\infty$ with~\eqref{eq:sgd-easy-window}. Then in probability in every $C^k(X)$, $(BT)^{(\beta-1)/\beta}L^{\rm SGD}_{n,T}(\eta(x))$ and $(BT)^{(\beta-1)/\beta}\bar L^{\rm SGD}_{n,T}(\eta(x))$ converge to
\[
\Psi_{\mu}(x):=\tfrac12c(\rho)\bigl(x^{-\rho}+\mu x^{-s}\bigr)+\sigma^2\alpha(\alpha-1)c(s)\,x^{1/\alpha}.
\]
$\Psi_{\mu}$ has a unique minimizer $x_{\mu}$, with $\Psi_{\mu}''(x_{\mu})>0$, and if $x_{\mu}\in\operatorname{int}X$, every minimizer of the loss of a single run over $X$ converges to $x_{\mu}$ in probability. Conversely, every bounded deterministic schedule $\eta$ satisfies $(BT)^{(\beta-1)/\beta}\bar L^{\rm SGD}_{n,T}(\eta)\ge\Psi_{\mu}(x_{\mu})-o_{\mathbb P}(1)$. 
\end{proposition}
For a fixed batch and $\mu=0$, this is Theorem~\ref{thm:sgd-easy}, with $\Psi_0=\Psi$ and $x_0$ as there. The limit $\Psi_\mu$ is again an exact functional scaling law, now with the finite-width bias.

\paragraph{The hard phase $\beta < \alpha$.} In this case, the unconstrained optimal peak would diverge. We therefore impose a fixed upper bound $\eta_{\max}$ and consider schedules that remain at this bound before decaying over the final steps. To describe the decay, let $g:[0,\infty)\to[0,1]$ be nondecreasing, absolutely continuous on every compact subset of $(0,\infty)$, with $g(y)=1$ for $y\ge1$ and for some constants $0<c_g\le C_g$ and $K_g$,
\begin{equation}\label{eq:sgd-profile}
c_gy^{2\alpha-1}\le g(y)\le C_gy^{2\alpha-1}\quad(0<y\le1),\qquad|yg'(y)|\le K_gg(y)\quad\text{for almost every }y>0 .
\end{equation}
For $x>0$, let
\begin{equation}\label{eq:sgd-hard-family}
\eta_t(x):=\eta_{\max}\,g\Bigl(\frac{T-t}{xw_1}\Bigr),\qquad w_1:=\Bigl(\frac{T^{\rho+1}}B\Bigr)^{1/(1+s)}.
\end{equation}
Here $x$ controls the decay length in units of $w_1$, and $w_1=o(T)$ as $\beta<\alpha$. The choice $g_*(y):=\min\{1,y\}^{2\alpha-1}$ gives the polynomial decay~\eqref{eq:sgd-cooldown} truncated at $\eta_{\max}$. With $\bar g(y):=\int_0^yg$, define
\begin{equation}\label{eq:sgd-hard-constants}
A_g:=\rho c(\rho)\eta_{\max}^{-\rho}\int_0^1\{1-g(y)\}\,dy,\qquad D_g:=\frac{\sigma^2sc(s)}{2}\,\eta_{\max}^{1/\alpha}\int_0^\infty\frac{g(y)^2\,\bar g(y)^{-(1+s)}}{1-\bar m_\infty(\eta_{\max}g(y))}\,dy ,
\end{equation}
with $\bar m_\infty$ of~\eqref{eq:sgd-kappa}. In the next theorem, $A_gx$ comes from the contribution of the initial residual and $D_gx^{-s}$ from the label noise injected during the decay. The factor $1/(1-\bar m_\infty)$ is the amplification of label noise caused by minibatch sampling at a fixed batch (Proposition~\ref{prop:sgd-exact}).

\begin{theorem}[Hard phase]\label{thm:sgd-hard}
Let Assumption~\ref{assump:source-capacity} hold with $\beta<\alpha$, let $\sigma^2>0$, $B\ge1$ and $\eta_{\max}>0$ be fixed with $\eta_{\max}\tr\Sigma\le\frac16$, let $g$ satisfy~\eqref{eq:sgd-profile} with the schedules~\eqref{eq:sgd-hard-family}, and   $n,T\to\infty$ with $T=o(n^\alpha)$. Let $\varepsilon_T:=w_1T^{-\rho-1}=(BT^{s(\rho+1)})^{-1/(1+s)}$, and let $L_{n,T}(\eta_{\max})$ be the GD loss at the constant learning rate $\eta_{\max}$.
\begin{enumerate}[label=(\roman*),leftmargin=*,itemsep=0pt,topsep=0pt]
\item Uniformly over $x\in X$, in probability,
\begin{equation}\label{eq:sgd-hard-limit}
\frac{\bar L^{\rm SGD}_{n,T}(\eta(x))}{L_{n,T}(\eta_{\max})}\to1,\qquad\frac{\bar L^{\rm SGD}_{n,T}(\eta(x))-L_{n,T}(\eta_{\max})}{\varepsilon_T}\to\tfrac12\bigl(A_gx+D_gx^{-s}\bigr).
\end{equation}
\item The second limit in~\eqref{eq:sgd-hard-limit} has the unique minimizer $x_g=(sD_g/A_g)^{1/(1+s)}$ on $(0,\infty)$, and if $x_g\in\operatorname{int}X$, the minimizers of the expected loss over $X$ converge to $x_g$ in probability.
\end{enumerate}
\end{theorem}

The term $L_{n,T}(\eta_{\max})$ in~\eqref{eq:sgd-hard-limit} does not depend on $x$ or $g$. The next proposition  gives the lower bound over all bounded deterministic schedules.

\begin{proposition}[Lower bound in the hard phase]\label{prop:sgd-hard-lower}
Let Assumption~\ref{assump:source-capacity} hold with $\beta<\alpha$, let $\sigma^2>0$ and $B\ge1$ be fixed, let $\eta_{\max}>0$ with $\eta_{\max}\tr\Sigma\le\frac16$, and let $n,T\to\infty$ with $T=o(n^\alpha)$. Every sequence of deterministic schedules with $0\le\eta_t\le\eta_{\max}$ satisfies
\[
\bar L^{\rm SGD}_{n,T}(\eta)\ge L_{n,T}(\eta_{\max})+\tfrac12\{1-\bar m_\infty(\eta_{\max})\}\min_{x>0}\bigl(A_{g_*}x+D_{g_*}x^{-s}\bigr)\,\varepsilon_T-o_{\mathbb P}(\varepsilon_T).
\]
\end{proposition}

By Theorem~\ref{thm:sgd-hard}, the schedules~\eqref{eq:sgd-hard-family} with $g=g_*$ and $x=x_{g_*}$ have expected loss $L_{n,T}(\eta_{\max})+\frac12\min_{x>0}(A_{g_*}x+D_{g_*}x^{-s})\,\varepsilon_T+o_{\mathbb P}(\varepsilon_T)$. As $\bar m_\infty(\eta_{\max})=O(\eta_{\max})$ by~\eqref{eq:sgd-kappa}, they are optimal at order $\varepsilon_T$ up to a factor $1+O(\eta_{\max})$.

\subsubsection{Transfer of normalized schedules}

Under joint width-horizon scaling, transfer selects $x$ by a grid search over $\mathcal G_n$ of~\eqref{eq:grid} on $X$ at width $n$. Corollary~\ref{thm:sgd-proportional} below holds for every transfer allocation $(n,G_n,m)$ in which $n$ and $G_n$ are fixed positive powers of $\mathcal F$, the grid search costs $o(\mathcal F)$, and $m$ is the largest width with $(G_n+1)\mathcal C_n+\mathcal C_m\le\mathcal F$. Let $\iota:=\gamma(\beta-1)/\{(1+\gamma)\beta\}$.

\begin{corollary}[Transfer under joint width-horizon scaling]\label{thm:sgd-proportional}
Let Assumption~\ref{assump:source-capacity} hold with $\beta>\alpha$, fix $\sigma^2>0$ and $B\ge1$, and use joint width-horizon scaling and the schedules~\eqref{eq:sgd-easy-family} such that~\eqref{eq:sgd-window} holds. Then $\mathcal F^\iota L_{\rm tr}$ converges in probability to a positive constant, and every direct allocation satisfies $L_{\rm tr}\le\{2^{-\iota}+o_{\mathbb P}(1)\}L_{\rm dir}$. In particular, transfer is fast, and the selected parameter converges in probability to the point of $X$ closest to $x_0$.
\end{corollary}

\begin{remark}[A prescribed learning rate]\label{rem:sgd-single-run}
Similar to Remark~\ref{rem:gd-single-run}, in the setting of Corollary~\ref{thm:sgd-proportional} with $x_0\in\operatorname{int}X$, transfer beats   a model without a grid search: Fix $x\in X$ with $x\ne x_0$, let $k$ be a deterministic positive integer, and consider one model of width $k$ that is trained with the schedule~\eqref{eq:sgd-easy-family} at $x$ and costs at most $\mathcal F$. If $k$ stays bounded, \eqref{eq:fixed-width-uniform-residual} bounds the loss of this model below in probability by a positive constant, while the transferred loss tends to zero. If $k\to\infty$, the cost of this model is at most $\mathcal F$, so Theorem~\ref{thm:sgd-easy} and the proof of Corollary~\ref{thm:sgd-proportional} show that its loss is at least $\Psi(x)/\Psi(x_0)-o_{\mathbb P}(1)$ times the transferred loss. Since $\Psi(x)>\Psi(x_0)$, transfer beats this model with probability tending to one in both cases.
\end{remark}

Under common horizon scaling, all runs use $T=\lfloor m^\gamma\rfloor$ steps and the schedules~\eqref{eq:sgd-easy-family}. Proposition~\ref{prop:sgd-common} below shows that for $\alpha=2$ and $\beta=3$, there exists a direct allocation that beats transfer with probability bounded away from zero. This allocation has width $k:=\lfloor m/(T+1)\rfloor$ and the grid $\mathcal G_k$ of~\eqref{eq:grid} on $X$ with $G_k:=T$ intervals, so it costs at most as much as training the model of width $m$.
\begin{proposition}[Common horizon scaling]\label{prop:sgd-common}
Let Assumption~\ref{assump:source-capacity} hold with $\alpha=2$ and $\beta=3$, and fix $\sigma^2>0$, $B\ge1$ and $0<\gamma<\frac12$. For every $\hat x\in X$ independent of the sketches and samples used at widths $m$ and $k$, the direct allocation above satisfies
\[
\liminf_{m\to\infty}\mathbb P\bigl\{L^{\rm SGD}_{m,T}(\eta(\hat x))>L_{\rm dir}\bigr\}>0 .
\]
In particular, transfer is not fast.
\end{proposition}

%% file: TPproof.tex
\section{Second-order Tensor Programs}\label{app:second-order-TP}

This appendix proves Theorem~\ref{thm:scalar-clt}, following the proof sketch in Section~\ref{subsec:tp-clt}.

\subsection{Preliminaries}\label{sec:general}

This subsection explains the setup of this appendix and collects basic probability tools:  Gaussian conditioning, the rank-stability
reduction of query lists, stable convergence, and differentiation of Gaussian expectations in
the covariance.  For random vectors, we use the Euclidean norm by default.  If $a_n>0$,
then
\begin{align}
        X_n=O_{\mathbb P}(a_n)
        &\quad\Longleftrightarrow\quad
        \lim_{M\to\infty}\limsup_{n\to\infty}
        \mathbb P\{\|X_n\|>Ma_n\}=0,
        \label{eq:OP-definition}\\
        X_n=o_{\mathbb P}(a_n)
        &\quad\Longleftrightarrow\quad
        a_n^{-1}\|X_n\|\xrightarrow{\mathbb P}0 .
        \label{eq:oP-definition}
\end{align}
For nonnegative random variables $X_n,Y_n$ with
$\mathbb P\{X_nY_n>0\}\to1$, write $X_n\asymp_{\mathbb P}Y_n$ when
$X_n/Y_n=O_{\mathbb P}(1)$ and $Y_n/X_n=O_{\mathbb P}(1)$.
\subsubsection{First-order Tensor Program Master Theorem}\label{subsec:firstorder}

\begin{definition}[{Gaussian setup; \citealp[Setups~2.2 and E.2]{yang2020tensor}}]\label{def:tp3-setup}
A $\NETSOR^{\top+}$ program is sampled as follows.
\begin{enumerate}
\item Every initial scalar $c\in\mathcal C$ converges almost surely to a deterministic limit
$\mathring c\in\R$ as $n\to\infty$.
\item Every initial matrix $W\in\mathcal W$ has i.i.d.\ entries
$W_{\alpha\beta}\sim\cN(0,\sigma_W^2/n)$ for a variance $\sigma_W^2$ associated with $W$,
independently across $W\in\mathcal W$.
\item For a fixed multivariate Gaussian
$Z^{\mathcal V}=\{Z^h:h\in\mathcal V\}\in\R^{\mathcal V}$, the coordinate slices of the initial
vectors are sampled i.i.d.\ across coordinates:
$\{h_\alpha:h\in\mathcal V\}\sim Z^{\mathcal V}$ independently for each $\alpha\in[n]$.
\end{enumerate}
The initial matrices, the initial vectors, and the initial scalars are mutually independent.
\end{definition}

\begin{remark}[Normalization]\label{rem:normalization}
From Appendix~\ref{subsec:setup-programs} onward we write MatMul in the normalized form
$y=n^{-1/2}W_n^\mu x$ with order-one entries $(W_n^\mu)_{ij}\sim\cN(0,\sigma_{W^\mu}^2)$, as in
\eqref{eq:tp-matmul}.  This is the sampling of Definition \ref{def:tp3-setup} with
$W=n^{-1/2}W_n^\mu$ and the same variance parameter $\sigma_{W^\mu}$.  Definition \ref{def:gaussian-setup} also groups initial vectors sharing a coordinate index into row arrays. For the second-order theory, the same definition strengthens the initial-scalar hypothesis to the joint CLT \eqref{eq:initial-scalar-clt}.
\end{remark}

To every vector $h$ in the program, Tensor Programs III attaches a random variable $Z^h\in\R$,
and to every scalar $\theta$ a deterministic limit $\mathring\theta\in\R$.  The master theorems
below state that the empirical distribution of the coordinate slices of $(h^1,\ldots,h^k)$
converges to the law of $(Z^{h^1},\ldots,Z^{h^k})$, and that $\theta\to\mathring\theta$.  The
pair $(Z,\mathring\theta)$ is defined by the following recursion along the program
\citep[Box~1 and Definition~E.3]{yang2020tensor}.
\begin{itemize}
\item \textbf{ZInit.}  For $h\in\mathcal V$, the $Z^h$ are the coordinates of the multivariate
Gaussian $Z^{\mathcal V}$ of Definition \ref{def:tp3-setup}; set $\hat Z^h:=Z^h$ and
$\dot Z^h:=0$.  For $\theta\in\mathcal C$, $\mathring\theta$ is the limit in Definition
\ref{def:tp3-setup}.
\item \textbf{ZNonlin$^+$.}  For $\phi:\R^k\times\R^l\to\R$,
\begin{equation}\label{eq:znonlin-plus}
        Z^{\phi(x^1,\ldots,x^k;\theta_1,\ldots,\theta_l)}
        :=\phi\bigl(Z^{x^1},\ldots,Z^{x^k};\mathring\theta_1,\ldots,\mathring\theta_l\bigr).
\end{equation}
\item \textbf{ZMoment.}  For a Moment scalar
$\theta=\frac1n\sum_{\alpha=1}^n\phi(x^1_\alpha,\ldots,x^k_\alpha;\theta_1,\ldots,\theta_l)$,
\begin{equation}\label{eq:zmoment}
        \mathring\theta
        :=\E\,\phi\bigl(Z^{x^1},\ldots,Z^{x^k};\mathring\theta_1,\ldots,\mathring\theta_l\bigr),
\end{equation}
where the expectation is over $(Z^{x^1},\ldots,Z^{x^k})$, the parameters
$\mathring\theta_1,\ldots,\mathring\theta_l$ being deterministic.
\item \textbf{ZMatMul.}  $Z^{Wx}:=\hat Z^{Wx}+\dot Z^{Wx}$, where the two summands are defined
as follows.
\begin{itemize}
\item \textbf{ZHat.}  Let $\mathcal V_W$ denote the set of vectors in the program of the form
$Wy$.  The collection $\{\hat Z^{Wy}:Wy\in\mathcal V_W\}$ is jointly Gaussian with zero mean and
covariance
\begin{equation}\label{eq:zhat-cov}
        \Cov\bigl(\hat Z^{Wx},\hat Z^{Wy}\bigr):=\sigma_W^2\,\E\,Z^{x}Z^{y},
        \qquad Wx,Wy\in\mathcal V_W,
\end{equation}
and is independent of 
$\{\hat Z^{v}:v\in\mathcal V\cup\bigcup_{\bar W\neq W}\mathcal V_{\bar W}\}$, where $\bar W$
ranges over $\mathcal W\cup\{A^\top:A\in\mathcal W\}$.
\item \textbf{ZDot.}  By construction every $Z^{x}$ is a deterministic function of a finite
collection of the variables $\hat Z^{\bullet}$, so the formal partial derivative
$\partial Z^{x}/\partial\hat Z^{W^\top y}$ is again a random variable.  Set
\begin{equation}\label{eq:zdot}
        \dot Z^{Wx}
        :=\sigma_W^2
        \sum_{W^\top y\,\in\,\mathcal V_{W^\top}}
        Z^{y}\,
        \E\!\left[\frac{\partial Z^{x}}{\partial\hat Z^{W^\top y}}\right],
\end{equation}
where the sum ranges over those $W^\top y\in\mathcal V_{W^\top}$ such that $Z^{x}$ depends on
$\hat Z^{W^\top y}$.
\end{itemize}
\end{itemize}

\begin{definition}[{Pseudo-Lipschitz function; \citealp[Definition~E.4]{yang2020tensor}}]\label{def:pseudo-lipschitz}
A function $f:\R^k\to\R$ is \emph{pseudo-Lipschitz of degree $d$} if 
\begin{equation}\label{eq:pseudo-lipschitz}
        |f(x)-f(y)|\le C\|x-y\|
        \Bigl(1+\sum_{i=1}^k|x_i|^d+|y_i|^d\Bigr)
        \qquad\text{for all }x,y\in\R^k,
\end{equation}
for some constant $C>0$, and \emph{polynomially bounded} if $|f(x)|\le C\|x\|^p+c$ for some
$C,c,p>0$. Here $\|\cdot\|$ is any norm equivalent to the Euclidean norm on $\R^k$.  
\end{definition}

\begin{assumption}[{Rank stability; \citealp[Assumption~E.7]{yang2020tensor}}]\label{ass:rank-stability}
For every matrix $W$ used by the program (that is, $W\in\mathcal W$ or $W^\top\in\mathcal W$)
and every collection $\mathcal H$ of vectors $h$ such that $Wh$ appears in the program,
\begin{equation}\label{eq:rank-stability}
        \operatorname{rank}\mathcal H
        =\operatorname{rank}\{Z^{h}:h\in\mathcal H\}
\end{equation}
almost surely for all sufficiently large $n$, where the rank of a set of vectors (respectively,
of square-integrable random variables) is the dimension of its linear span.
\end{assumption}

Rank stability holds automatically whenever the $\{Z^{h}:h\in\mathcal H\}$ are linearly
independent, by lower semicontinuity of rank, and it also holds in every $\NETSOR^\top$
program without scalar parameters \citep[Theorem~6.3 and Remark~E.14]{yang2020tensor}.

\begin{theorem}[{$\NETSOR^{\top+}$ master theorem; \citealp[Theorems~E.5 and E.15]{yang2020tensor}}]\label{thm:netsor-master}
Fix a $\NETSOR^{\top+}$ program sampled according to Definition \ref{def:tp3-setup} and
suppose every nonlinearity used in a
Nonlin$^+$ or Moment command is pseudo-Lipschitz in all of its arguments.  Then the following
hold.
\begin{enumerate}
\item If the program satisfies Assumption \ref{ass:rank-stability}, then for every fixed $k$, every polynomially-bounded $\psi:\R^k\to\R$, and all vectors
$h^1,\ldots,h^k$ in the program,
\begin{equation}\label{eq:master-lln}
        \frac1n\sum_{\alpha=1}^n
        \psi\bigl(h^1_\alpha,\ldots,h^k_\alpha\bigr)
        \xrightarrow{\mathrm{a.s.}}
        \E\,\psi\bigl(Z^{h^1},\ldots,Z^{h^k}\bigr),
\end{equation}
with $Z^{h^1},\ldots,Z^{h^k}$ defined in Appendix~\ref{subsec:firstorder}.
\item Every scalar $\theta$ in the program converges almost surely to its limit
$\mathring\theta$.
\item If the test function $\psi:\R^k\to\R$ is pseudo-Lipschitz, then  \eqref{eq:master-lln} holds without  Assumption \ref{ass:rank-stability}.
\end{enumerate}
\end{theorem}

\begin{remark}[Parameter-controlled master theorem]\label{rem:master-variants}
Yang's Theorem~E.11~\citep{yang2020tensor} relaxes the pseudo-Lipschitz hypothesis to
\emph{parameter-control}: $\phi(-;-):\R^k\times\R^l\to\R$ is parameter-controlled at
$\mathring\Theta\in\R^l$ if $\phi(-;\mathring\Theta)$ is polynomially bounded and
\begin{equation}\label{eq:parameter-control}
        \bigl|\phi(x;\Theta)-\phi(x;\mathring\Theta)\bigr|
        \le f(\Theta)\,\bar\phi(x)
        \qquad\text{for all }x\in\R^k,\ \Theta\in\R^l,
\end{equation}
with $\bar\phi:\R^k\to\R$ polynomially bounded and $f:\R^l\to[0,\infty]$ continuous at
$\mathring\Theta$, $f(\mathring\Theta)=0$ \citep[Definition~E.8]{yang2020tensor}.  If every
unwound nonlinearity $\varphi^{u}$ in \eqref{eq:gvar-unwinding} is parameter-controlled at
its limit tuple $\mathring\Theta^{u}$, then \eqref{eq:master-lln} holds for G-vars
$h^1,\ldots,h^k$ and every function $\psi(-;\Theta)$ parameter-controlled at $\mathring\Theta$,
the parameter $\Theta$ possibly random with $\Theta\to\mathring\Theta$ almost surely, and
all scalars converge to their limits.  This covers nonlinearities such as
$\phi(z;\theta)=z/\theta$ at $\mathring\theta>0$, which are not pseudo-Lipschitz.
\end{remark}

Appendix~\ref{subsec:setup-programs} recasts this framework in the common-width row notation used by the
second-order analysis: vectors sharing a coordinate index are grouped into row arrays, MatMul is
written in the normalized form of Remark \ref{rem:normalization}, and a version sufficient for
the split programs used below is stated as Theorem~\ref{thm:greg}.  The master theorems above
identify the deterministic limits of Moment scalars.  The object of this appendix is the $n^{-1/2}$
fluctuation of these scalars around their limits.
\subsubsection{Setup}\label{subsec:setup-programs}

\begin{definition}[Common-width Gaussian setup]\label{def:gaussian-setup}
Fix finite index sets $\mathfrak W$, $\mathfrak V$, and $\mathfrak C$, and dimensions $d_v<\infty$ for $v\in\mathfrak V$.  A common-width Gaussian setup is
\begin{equation}\label{eq:gaussian-setup-tuple}
        \mathcal I_n:=
        \Bigl(\{W_n^\mu,\sigma_{W^\mu}\}_{\mu\in\mathfrak W},
        \{x_n^{v,0}\}_{v\in\mathfrak V},
        \{c_n^{u,0}\}_{u\in\mathfrak C}\Bigr)
\end{equation}
\nopagebreak
with
\begin{align}
        (W_n^\mu)_{ij}&\stackrel{\mathrm{ind}}{\sim}\cN(0,\sigma_{W^\mu}^2),
        \label{eq:gaussian-matrix-setup}\\
        \bigl((x_{n,i}^{v,0})_{v\in\mathfrak V}\bigr)_{i=1}^n
        &\stackrel{\mathrm{i.i.d.}}{\sim} Z^0,
        &x_{n,i}^{v,0}&\in\R^{d_v},
        &c_n^{u,0}&\in\R .
        \label{eq:gaussian-vector-scalar-setup}
\end{align}
The vector $Z^0$ is either deterministic or Gaussian.  The matrices, the initialization rows, and the initial scalars are mutually independent.  Writing
\begin{equation}\label{eq:initial-scalar-vector}
        c_n^0:=(c_n^{u,0})_{u\in\mathfrak C},
\end{equation}
the initial scalar vector is assumed to converge at the CLT rate to a deterministic vector $\mathring c$:
\begin{equation}\label{eq:initial-scalar-clt}
        \sqrt n\,(c_n^0-\mathring c)\Rightarrow\cN(0,\Sigma_c),
\end{equation}
independently of the Gaussian matrices and the initialization rows.  The deterministic case
$c_n^0=\mathring c+o(n^{-1/2})$ is included in \eqref{eq:initial-scalar-clt} by taking
$\Sigma_c=0$.
\end{definition}

This is the row-array normalization of Definition~\ref{def:tp3-setup}.  The first-order
result below uses only $c_n^0\to\mathring c$ in probability.  The joint CLT in
\eqref{eq:initial-scalar-clt} is the input for the second-order recursion.

\begin{definition}[Fixed finite $\NETSOR^{\top+}$ program]\label{def:typed-program}
A program $\Pi_n$ is a finite $\NETSOR^{\top+}$ program (Definition \ref{def:netsor-t-plus}) over the Gaussian setup \eqref{eq:gaussian-setup-tuple}, with ordered commands
\begin{equation}\label{eq:typed-program-tuple}
        \Pi_n=(\mathcal I_n;\mathsf{Cmd}_1,\ldots,\mathsf{Cmd}_{a_{\max}}).
\end{equation}
All row arrays and scalars produced from the initial variables in \eqref{eq:gaussian-vector-scalar-setup} are written in common-width row notation
\begin{equation}\label{eq:row-scalar-type}
        x^v=(x_i^v)_{i=1}^n\in(\R^{d_v})^n,
        \qquad
        c^u\in\R .
\end{equation}
In this notation, the commands are
\begin{align}
\mathrm{Nonlin}^+:\qquad
        y_i&:=\psi(x_i^1,\ldots,x_i^k;c),
        \label{eq:nonlin-plus-command}\\
\mathrm{Moment:}\qquad
        c^+&:=\frac1n\sum_{i=1}^n
        \psi(x_i^1,\ldots,x_i^k;c),
        \label{eq:moment-command}\\
\mathrm{MatMul:}\qquad
        y&:=n^{-1/2}W_n^\mu x
        \quad\text{or}\quad
        \tilde y:=n^{-1/2}(W_n^\mu)^\top\tilde x .
        \label{eq:tp-matmul}
\end{align}
  When $k=0$, a Moment command is a scalar function of the previous scalars.
\end{definition} 

The Gaussian phase $\pi_1$ of a split program (Definition~\ref{def:split-program}) satisfies Theorem~\ref{thm:netsor-master} almost surely.
For the scalar phase we use the following consequence.

\begin{theorem}[First-order limits for split programs]\label{thm:greg}
Let $\Pi_n$ be a finite split $\NETSOR^{\top+}$ program over the Gaussian setup of
Definition~\ref{def:gaussian-setup}.  Suppose its nonlinearities have polynomially bounded
first derivatives and its initial scalar vector converges in probability to a deterministic
limit.  Then every scalar of $\Pi_n$ converges in probability to its first-order limit.  The same
holds for empirical averages of pseudo-Lipschitz functions of any finite list of row arrays
of $\Pi_n$.  In the Gaussian phase, these empirical limits hold almost surely.
\end{theorem}

\begin{proof}
By the mean value theorem, the nonlinearities of $\Pi_n$ are pseudo-Lipschitz in all of their arguments.  Apply Theorem~\ref{thm:netsor-master} to the Gaussian phase and the finitely many polynomial
moment envelopes used below.  If $\Theta_n\to\Theta$ in probability, then, for some finite
$C,q$,
\[
 \left|\frac1n\sum_{i=1}^n
 \{\phi(g_i;\Theta_n)-\phi(g_i;\Theta)\}\right|
 \le C\|\Theta_n-\Theta\|
 \left(1+\|\Theta_n\|^q+\|\Theta\|^q+
 \frac1n\sum_{i=1}^n\|g_i\|^q\right)=o_{\mathbb P}(1).
\]
The frozen-parameter average converges by Theorem~\ref{thm:netsor-master}, and the last factor
is tight.  Induction over the scalar-phase commands proves the result.
\end{proof}

\subsubsection{Gaussian conditioning}\label{subsec:gaussian-conditioning}

Every MatMul command querying $W$ or $W^\top$ reveals a batch of linear observations of the
entries of $W$, and all information about $W$ available before a command is contained in finitely
many such observations.  Conditionally on linear observations, a Gaussian matrix is again
Gaussian, with a finite-rank conditional mean and a noise part multiplied on both sides by orthogonal projections \citep{bolthausen2014iterative,bayati2011dynamics}.  Throughout this subsection,
$W\in\R^{n\times n}$ has independent $\cN(0,\sigma_W^2)$ entries, and
$P_A:=AA^+$ denotes the orthogonal projector onto the column span of a
full-column-rank matrix $A$, with $P_A:=0$ when $A$ has zero columns.

\begin{lemma}[Conditioning on deterministic queries]\label{lem:master-conditioning}
Let $R\in\R^{n\times p}$ and $L\in\R^{n\times q}$ be deterministic matrices with full column
rank; $p=0$ or $q=0$ is allowed.  Let $\widetilde W$ be an independent copy of $W$.  Then,
conditionally on $(WR,\,W^\top L)$,
\begin{equation}\label{eq:master-conditioning-identity}
        W\ \overset{d}{=}\ \E[W\mid WR,\,W^\top L]
        +(I-P_L)\,\widetilde W\,(I-P_R),
\end{equation}
with the exact conditional mean
\begin{equation}\label{eq:master-conditional-mean}
        \E[W\mid WR,\,W^\top L]
        =(WR)(R^\top R)^{-1}R^\top
        +L(L^\top L)^{-1}(W^\top L)^\top(I-P_R).
\end{equation}
\end{lemma}

In a program, the queries are adaptive: the array multiplied by $W$ at a command is built from
earlier outputs, including earlier responses of $W$ itself.  At the command $a$, set
\begin{equation}\label{eq:filtration-before-command}
\begin{aligned}
        \cF_{a-}:=\sigma\big(&\{x_n^{v,0}:v\in\mathfrak V\},
        \{c_n^{u,0}:u\in\mathfrak C\},
        \text{ deterministic inputs},\\
        &\text{all row arrays and scalars generated by }
        \mathsf{Cmd}_1,\ldots,\mathsf{Cmd}_{a-1}\big).
\end{aligned}
\end{equation}
The entries of $W:=W_n^\mu$ enter $\cF_{a-}$ only through earlier MatMul outputs.  The unique query in a MatMul command at time $a$ is adapted if
\begin{equation}\label{eq:adapted-query-condition}
        x\text{ is }\cF_{a-}\text{-measurable}
        \quad\text{or}\quad
        \tilde x\text{ is }\cF_{a-}\text{-measurable},
\end{equation}
according to the side queried by that command.
For $W$, let its current right queries be $r_{W,a,j}$ and its current left queries be
$\ell_{W,a,j}$, and set two matrices of finite columns:
\begin{equation}\label{eq:current-query-blocks}
        R_{W,a,n}:=[r_{W,a,j}],
        \qquad
        L_{W,a,n}:=[\ell_{W,a,j}].
      \end{equation}
Let $R_{W,{<}a,n}$ and $L_{W,{<}a,n}$ be the matrices of previous right and left queries,
after the rank-stability reduction of Appendix~\ref{subsec:rank-stability}; we drop the $W,n$
subscripts when clear.  The observed responses are
\begin{equation}\label{eq:abstract-old-responses}
        n^{-1/2}W R_{{<}a},
        \qquad
        n^{-1/2}W^\top L_{{<}a},
\end{equation}
and the normalized Gram matrices and projectors are
\begin{align}
        Q_R&:=n^{-1}R_{<a}^\top R_{<a},
        &P_R&:=R_{<a}(R_{<a}^\top R_{<a})^{-1}R_{<a}^\top,
        \label{eq:old-query-grams}\\
        Q_L&:=n^{-1}L_{<a}^\top L_{<a},
        &P_L&:=L_{<a}(L_{<a}^\top L_{<a})^{-1}L_{<a}^\top,
        \label{eq:old-query-projectors}
\end{align}
with the zero projector for an empty list.  All identities below are asserted on the event
where the nonempty Gram matrices are invertible; Proposition \ref{ass:rank} makes the complement
negligible in every convergence statement.  Set each inverse Gram matrix to zero off its
invertibility event; this does not change any limit in probability or distribution.

\begin{lemma}[Conditioning on the program past]\label{lem:adaptive-conditioning}
Let all queries of $W$ up to command $a$ be adapted.  On the event where $R_{<a}$ and $L_{<a}$
have full column rank, the conditional law of $W$ given $\cF_{a-}$ is the law of Lemma
\ref{lem:master-conditioning} evaluated at the realized queries:
\begin{equation}\label{eq:adaptive-conditional-law}
        W\mid\cF_{a-}
        \ \overset{d}{=}\
        \widehat W_a+(I-P_L)\,\widetilde W\,(I-P_R),
\end{equation}
where $\widetilde W$ is an independent copy of $W$ and
\begin{equation}\label{eq:adaptive-conditional-mean}
        \widehat W_a
        :=(WR_{<a})(R_{<a}^\top R_{<a})^{-1}R_{<a}^\top
        +L_{<a}(L_{<a}^\top L_{<a})^{-1}(W^\top L_{<a})^\top(I-P_R)
        =\E[W\mid\cF_{a-}] .
\end{equation}
\end{lemma}

For a current right query $R_a\in\R^{n\times k}$, set
\begin{equation}\label{eq:right-conditioning-setup}
        R_{a,\perp}:=(I-P_R)R_a,
        \qquad
        \Sigma_{R,a}:=\sigma_W^2n^{-1}R_{a,\perp}^\top R_{a,\perp},
\end{equation}
and let $\widetilde E_R\in\R^{n\times k}$ have conditionally independent rows $\widetilde e_{R,i}^\top\sim\cN(0,\Sigma_{R,a})$ given $\cF_{a-}$.  For a current left query $L_a\in\R^{n\times k}$, set
\begin{equation}\label{eq:left-conditioning-setup}
        L_{a,\perp}:=(I-P_L)L_a,
        \qquad
        \Sigma_{L,a}:=\sigma_W^2n^{-1}L_{a,\perp}^\top L_{a,\perp},
\end{equation}
and let $\widetilde E_L\in\R^{n\times k}$ have conditionally independent rows $\widetilde
e_{L,i}^\top\sim\cN(0,\Sigma_{L,a})$ given $\cF_{a-}$.  The next identities are
representations of the conditional law given $\cF_{a-}$ on an extension of the probability
space on which $\widetilde E_R$ and $\widetilde E_L$ are defined.

\begin{lemma}[Exact conditioning for a previously queried matrix]\label{lem:exact-conditioning-same-matrix}
On the event where the nonempty selected Gram matrices in \eqref{eq:old-query-grams} are invertible, conditioning on $\cF_{a-}$ gives
\begin{align}
        n^{-1/2}WR_a
        &=(n^{-1/2}W R_{<a})Q_R^{-1}(n^{-1}R_{<a}^\top R_a)
          +n^{-1}L_{<a}Q_L^{-1}(n^{-1/2}W^\top L_{<a})^\top R_{a,\perp}
          +(I-P_L)\widetilde E_R,
          \label{eq:rightcond}
\end{align}
with the second term absent if $L_{{<}a}$ is empty, and
\begin{align}
        n^{-1/2}W^\top L_a
        &=(n^{-1/2}W^\top L_{<a})Q_L^{-1}(n^{-1}L_{<a}^\top L_a)
          +n^{-1}R_{<a}Q_R^{-1}(n^{-1/2}W R_{<a})^\top L_{a,\perp}
          +(I-P_R)\widetilde E_L,
          \label{eq:leftcond}
\end{align}
with the second term absent if $R_{{<}a}$ is empty.
\end{lemma}

For a finite-dimensional object $E$, write $\operatorname{coord}(E)$ for its real entries in
a fixed order.  For a finite family, $\operatorname{coord}$ concatenates these lists in a
fixed order and removes duplicate random variables.  The finite list of normalized Gram and mixed-Gram entries used at command $a$ is
\begin{align}
        \mathrm{Mix}_{W,a,n}:=\operatorname{coord}\Big(&
        n^{-1}R_{W,{<}a,n}^\top R_{W,a,n},
        n^{-1}L_{W,{<}a,n}^\top L_{W,a,n},
        n^{-1}R_{W,a,n}^\top R_{W,a,n},
        n^{-1}L_{W,a,n}^\top L_{W,a,n},
        \notag\\
        &n^{-1}\bigl(n^{-1/2}W^\top L_{W,{<}a,n}\bigr)^\top R_{W,a,n},
        n^{-1}\bigl(n^{-1/2}W R_{W,{<}a,n}\bigr)^\top L_{W,a,n}
        \Big).
        \label{eq:MWa-definition}
\end{align}
These are the coefficients appearing in \eqref{eq:rightcond}--\eqref{eq:leftcond} and in the conditional covariances \eqref{eq:right-conditioning-setup}--\eqref{eq:left-conditioning-setup}.
Define
\begin{equation}\label{eq:Scal-definition}
\begin{aligned}
        \Scal(\Pi_n):=\operatorname{coord}\Bigl(&\{\theta:\theta\ \text{a scalar of }\Pi_n\}\\
        &{}\cup\{Q_{R,W,{<}a,n},Q_{L,W,{<}a,n}:(W,a)\}\\
        &{}\cup\{Q_{R,W,{<}a,n}^{-1},Q_{L,W,{<}a,n}^{-1},
        \mathrm{Mix}_{W,a,n}:(W,a)\}\Bigr).
\end{aligned}
\end{equation}
Row arrays in \eqref{eq:row-scalar-type} are not elements of $\Scal(\Pi_n)$.  Adjoin a
Moment command to $\Pi_n$ whenever its output is needed, as the analysis below repeatedly
does.  This produces a larger finite program whose scalars include the new outputs,
including nonlinear Gram averages
$n^{-1}\sum_i f(X_i;c)\,g(Y_i;c)^\top$ among them, and $\Scal$ of the extension is defined
in the same way.

\subsubsection{Rank stability}\label{subsec:rank-stability}

The identities \eqref{eq:rightcond}--\eqref{eq:leftcond} use the previous query lists through
the projectors and the inverses of the Gram matrices
\begin{equation}\label{eq:QRQL}
        Q_{R,W,{<}a,n}:=n^{-1}R_{W,{<}a,n}^\top R_{W,{<}a,n},
        \qquad
        Q_{L,W,{<}a,n}:=n^{-1}L_{W,{<}a,n}^\top L_{W,{<}a,n},
\end{equation}
so these Gram matrices must be invertible, with inverses under control as $n\to\infty$.  The query
lists produced by a program often violate this: a program may query the same row array twice, and unrolled
training dynamics might create queries that are exact finite-$n$ linear combinations of earlier
ones.  Assumption~\ref{ass:rank-stability} states that, almost surely for all large $n$, the
finite-width and limiting query lists have the same rank.  Yang's rank-stability reduction
\citep[Theorem~6.3 and Remark~E.14]{yang2020tensor} then selects fixed bases for their common
spans.  Hence which query columns are linearly redundant does not depend on $n$, and
the deterministically dependent columns can be deleted by fixed selection matrices.  Each
deleted column is a linear combination of the remaining ones, with coefficients measurable
before the current query, so the deletion does not change the spans at finite $n$, and the
projectors $P_R,P_L$ are unchanged.  From this point on, $R_{<a}$ and $L_{<a}$
always denote the selected lists, whose Gram matrices \eqref{eq:QRQL} are the $Q_R,Q_L$ of
\eqref{eq:old-query-grams}.    The 
next
proposition  
gives 
the  
limits 
and 
expansions 
of 
the 
inverse   Gram   matrices used throughout.

\begin{proposition}[Selected query lists and inverse expansion]\label{prop:selected-conditioning}
  If a selected Gram matrix satisfies
\[ 
        Q_n\xrightarrow{\mathbb P}Q,
        \qquad Q\succ0,
\]
then
\[
        Q_n^{-1}\xrightarrow{\mathbb P}Q^{-1},
        \qquad Q_n^{-1}=O_{\mathbb P}(1).
\]
If in addition
\begin{equation}\label{eq:selected-gram-expansion}
        Q_n=Q+n^{-1/2}H_{Q,n}+o_{\mathbb P}(n^{-1/2}),
        \qquad Q\succ0,\qquad H_{Q,n}=O_{\mathbb P}(1),
\end{equation}
then
\begin{equation}\label{eq:selected-inverse-expansion}
        Q_n^{-1}=Q^{-1}-n^{-1/2}Q^{-1}H_{Q,n}Q^{-1}
        +o_{\mathbb P}(n^{-1/2}).
\end{equation}
\end{proposition}

\begin{proof}
The first point is Yang's Proposition~L.5~\citep{yang2020tensor}.
 If \eqref{eq:selected-gram-expansion} holds, set
\begin{equation}\label{eq:rank-proof-H}
        H_n:=Q_n-Q=n^{-1/2}H_{Q,n}+o_{\mathbb P}(n^{-1/2}).
\end{equation}
The resolvent identity gives
\begin{align}
        Q_n^{-1}-Q^{-1}
        &=(Q+H_n)^{-1}-Q^{-1}
        \nonumber\\
        &=-Q^{-1}H_nQ^{-1}
          +Q^{-1}H_n(Q+H_n)^{-1}H_nQ^{-1}
        \nonumber\\
        &=-n^{-1/2}Q^{-1}H_{Q,n}Q^{-1}
          +o_{\mathbb P}(n^{-1/2}),
        \label{eq:rank-proof-inverse-chain}
\end{align}
which is \eqref{eq:selected-inverse-expansion}.
\end{proof}

\subsubsection{Stable convergence}\label{subsec:stable-convergence}

  Stable convergence \citep{hausler2015stable} is a  
strengthening of weak convergence.  Let $\mathcal G_n$ be a sequence of $\sigma$-algebras.  A random
vector $X_n$ converges stably relative to $\mathcal G_n$ to $X$, if for every finite-dimensional $\mathcal G_n$-measurable
vector $P_n$ with $P_n\Rightarrow P$,
\begin{equation}\label{eq:stable-convergence-definition}
        (P_n,X_n)\Rightarrow(P,X),
\end{equation}
where $X$ is independent of $P$ and realized on an extension of the limiting probability space.  All stable limits in
this appendix are Gaussian and are verified through conditional characteristic functions, in the
following form, used in the proof of Lemma \ref{lem:projected-clt}.

\begin{lemma}[Conditional characteristic-function criterion]\label{lem:stable-cf-criterion}
Let $X_n\in\R^d$, let $\Lambda_n$ be $\mathcal G_n$-measurable random positive semidefinite
matrices with $\Lambda_n\xrightarrow{\mathbb P}\Lambda$ deterministic, and suppose that for
every $u\in\R^d$,
\begin{equation}\label{eq:stable-convergence-cf-criterion}
        \mathbb E\{\exp(iu^\top X_n)\mid\mathcal G_n\}
        -\exp\{-\tfrac12u^\top\Lambda_n u\}
        \xrightarrow{\mathbb P}0 .
\end{equation}
Then $X_n\Rightarrow_{\mathrm{stably}}\cN(0,\Lambda)$ relative to $\mathcal G_n$: for every
$\mathcal G_n$-measurable $P_n$ with $P_n\Rightarrow P$,
\begin{equation}\label{eq:stable-joint-limit}
        (P_n,X_n)\Rightarrow(P,X),
        \qquad X\sim\cN(0,\Lambda)\ \text{independent of}\ P .
\end{equation}
\end{lemma}

\begin{proof}
Fix $u\in\R^d$ and a bounded continuous $f$.  Conditioning on $\mathcal G_n$,
\begin{equation}\label{eq:stable-cf-computation}
        \E\bigl[f(P_n)e^{iu^\top X_n}\bigr]
        =\E\bigl[f(P_n)\,\E\{e^{iu^\top X_n}\mid\mathcal G_n\}\bigr]
        =  \E[f(P)]\,e^{-\frac12u^\top\Lambda u}+o(1).
\end{equation}

\end{proof}

\subsubsection{Differentiating Gaussian expectations in the covariance}\label{subsec:gauss-smooth}

\begin{lemma}[{Gaussian interpolation; \citealp[Lemma~7.2.5]{vershynin2026high}}]\label{lem:gaussian-interpolation}
Let $\phi(x,z)$ be $C^2$, with $\phi$, $\nabla_z\phi$, and $\nabla_z^2\phi$ of polynomial
growth in $(x,z)$.  Fix $x,m$ and positive semidefinite $\Sigma_0,\Sigma_1$, let
$z_0\sim\cN(0,\Sigma_0)$ and $z_1\sim\cN(0,\Sigma_1)$ be independent, and set
\begin{equation}\label{eq:slepian-path}
        z_t:=\sqrt{1-t}\,z_0+\sqrt t\,z_1
        \sim\cN\bigl(0,(1-t)\Sigma_0+t\Sigma_1\bigr),
        \qquad t\in[0,1].
\end{equation}
Then $F(t):=\E\,\phi(x,m+z_t)$ is $C^1$ on $[0,1]$ with
\begin{equation}\label{eq:slepian-derivative}
        F'(t)=\tfrac12\,
        \E\,\tr\!\bigl((\Sigma_1-\Sigma_0)\,\nabla_z^2\phi(x,m+z_t)\bigr).
\end{equation}
\end{lemma}

Averaging against a Gaussian law defines, for $\phi(x,z)$ of polynomial growth,
\begin{equation}\label{eq:Gamma-def}
        \Gamma_\phi(x,m,\Sigma):=\E\,\phi(x,m+Z_\Sigma),
        \qquad Z_\Sigma\sim\cN(0,\Sigma),\quad\Sigma\succeq0 .
\end{equation}
Every conditional moment of the second-order analysis is a value of $\Gamma_\phi$, of
$\Gamma_{\partial_{z_u}\phi}$, or of $\Gamma_{\phi\psi}$ (Appendix~\ref{sec:state}), so the
regularity of these maps on the closed cone, where $\Sigma$ may be singular, is needed
repeatedly.

\begin{lemma}[Gaussian expectation maps on the positive semidefinite cone]\label{lem:gausssmooth}
Let $k\ge2$ and let $\phi(x,z)$ be $C^k$ in its real arguments, with derivatives up to
order $k$ bounded by a polynomial in $(x,z)$.  Then $\Gamma_\phi$ of \eqref{eq:Gamma-def} is continuous on the positive semidefinite cone.  Moreover, if $(x_n,m_n,\Sigma_n)\to(x,m,\Sigma)$, $\Sigma_n\succeq0$, and $H_n=\Sigma_n-\Sigma$, then
\begin{align}
&\Gamma_\phi(x_n,m_n,\Sigma_n)-\Gamma_\phi(x,m,\Sigma)
        \nonumber\\
&\quad=D_x\Gamma_\phi(x,m,\Sigma)[x_n-x]
        +\E\,\nabla_z\phi(x,m+Z_\Sigma)^\top(m_n-m)
        \nonumber\\
&\qquad+\frac12\E\,\tr\!\big(H_n\nabla_z^2\phi(x,m+Z_\Sigma)\big)
        +o(\|x_n-x\|+\|m_n-m\|+\|H_n\|).
        \label{eq:PSD-cone-gaussian-linearization}
\end{align}
The same statement holds with $D^a\phi$ in place of $\phi$ when $|a|+2\le k$, and with a
finite product when that product has two polynomially bounded derivatives.
\end{lemma}

\begin{proof}
Fix $\Sigma_0,\Sigma_1\succeq0$, set $H=\Sigma_1-\Sigma_0$ and
$\Sigma_t=(1-t)\Sigma_0+t\Sigma_1$.  Integrating \eqref{eq:slepian-derivative},
\begin{equation}\label{eq:PSD-covariance-integral}
        \Gamma_\phi(x,m,\Sigma_1)-\Gamma_\phi(x,m,\Sigma_0)
        =\frac12\int_0^1
        \E\,\tr\!\big(H\nabla_z^2\phi(x,m+Z_{\Sigma_t})\big)\,dt.
\end{equation}
This identity gives continuity of $\Gamma_\phi$ on the cone.  As $\Sigma_1\to\Sigma_0$, the covariances $\Sigma_t\to\Sigma_0$ uniformly in $t$, and dominated convergence gives
\[
        \E\nabla_z^2\phi(x,m+Z_{\Sigma_t})\to
        \E\nabla_z^2\phi(x,m+Z_{\Sigma_0}),
\]
uniformly in $t$.  Therefore
\begin{equation}\label{eq:PSD-covariance-linearization}
        \Gamma_\phi(x,m,\Sigma_1)-\Gamma_\phi(x,m,\Sigma_0)
        =\frac12\E\,\tr\!\big((\Sigma_1-\Sigma_0)
        \nabla_z^2\phi(x,m+Z_{\Sigma_0})\big)
        +o(\|\Sigma_1-\Sigma_0\|).
\end{equation}
 Taylor expansion in $x$ and $m$, with the same domination, gives the remaining terms in
\eqref{eq:PSD-cone-gaussian-linearization}.
 
\end{proof}

\subsection{The CLT state and its closure}\label{sec:state}

This subsection constructs the \emph{CLT state}: the finite vector $S_n$ of scalars whose
joint $n^{-1/2}$ fluctuations the command-order induction of
Appendix~\ref{sec:conditioning} can follow.  The 
construction is built under the following facts.
  All randomness enters at the G-vars, one per \emph{conditioning step}
(Appendix~\ref{subsec:blocks}).  Every scalar is an average over the newest G-var in its
summand, and we can reduce it to a 
\emph{parameter-free average} (Appendix~\ref{subsec:scalar-averages}).
The one-step CLT for a parameter-free average uses auxiliary averages with explicit
representations involving only earlier G-vars (Appendix~\ref{subsec:block-clt-inputs}).
Alternating parameter freezing with the addition of these auxiliary averages therefore gives
a finite tree terminating at the initial scalars
(Appendix~\ref{subsec:finiteness-closure}).

\subsubsection{G-vars and moment bounds}\label{subsec:blocks}

Throughout Appendices~\ref{sec:state} and~\ref{sec:conditioning}, $\Pi_n$ is a finite split $\NETSOR^{\top+}$ program
(Definition \ref{def:split-program}) over the Gaussian setup of Definition
\ref{def:gaussian-setup}, satisfying condition~(i) of Assumption~\ref{ass:tp-main}; its MatMul queries are
adapted and the selected-Gram nondegeneracy holds (Proposition \ref{ass:rank}).

The G-vars of $\Pi_n$ are its initialization row arrays and its MatMul outputs
(Section~\ref{subsec:tp-definitions}).   The
MatMul outputs $g^{2},\ldots,g^{K}$ are created at the commands $a_2<\cdots<a_K$,
\begin{equation}\label{eq:block-index-set}
        g^{1}_{i}:=(x_{n,i}^{v,0})_{v\in\mathfrak V}\in\R^{k_1},
        \qquad
        g^{\kappa}=(g^{\kappa}_{i})_{i=1}^n,
        \quad g^{\kappa}_{i}\in\R^{k_\kappa}
        \quad(1\le\kappa\le K).
\end{equation}
Cutting the command list at the creations realizes $\Pi_n$ as a composition of subprograms in
the sense of Definition \ref{def:subprogram}, one per G-var.  With $\cF_{a-}$ as in
\eqref{eq:filtration-before-command}, the filtrations of the steps are
\begin{equation}\label{eq:block-filtration-before-after}
        \cF_{1-}:=\sigma\bigl(\{c_n^{u,0}\},\ \text{deterministic inputs}\bigr),
        \qquad
        \cF_{\kappa-}:=\cF_{a_\kappa-}
        \quad(2\le\kappa\le K),
\end{equation}
and $\cF_{\kappa+}:=\cF_{(\kappa+1)-}$, with $\cF_{K+}$ the $\sigma$-algebra generated by all program
variables.

The next lemma is an instance of Lemma \ref{lem:exact-conditioning-same-matrix}. We state it for a G-var created by a right MatMul query;
for a left query exchange $(R_{<a},L_{<a})$ and $(W,W^\top)$ throughout, and all conditioning
objects below refer to the   command $a=a_\kappa$.

\begin{lemma}[Conditioned G-var rows]\label{lem:projection-row-formula}
Let $g^{\kappa}$ be created by a right MatMul query $R_a$ of $W$, and write $\ell_i^\top$ for
the $i$th row of the selected list $L_{<a}$.  Conditionally on $\cF_{\kappa-}$, the rows
\begin{equation}\label{eq:block-random-row-law}
        z_{\kappa,i}\stackrel{\mathrm{ind}}{\sim}\cN(0,\Sigma_\kappa),
        \qquad
        \Sigma_\kappa:=\Sigma_{R,a}
        =\sigma_W^2n^{-1}R_{a,\perp}^\top R_{a,\perp},
\end{equation}
are independent, and
\begin{equation}\label{eq:block-row-representation}
        g^{\kappa}_{i}=\omega_{\kappa,i}+z_{\kappa,i}-\Delta_{\kappa,i},
\end{equation}
where the conditional-mean rows
\[
        \omega_{\kappa,i}
        =\Big[(n^{-1/2}W R_{<a})Q_R^{-1}(n^{-1}R_{<a}^\top R_a)
          +n^{-1}L_{<a}Q_L^{-1}(n^{-1/2}W^\top L_{<a})^\top R_{a,\perp}\Big]_{i,\cdot}^\top
\]
are $\cF_{\kappa-}$-measurable, and the finite-rank correction is
\begin{equation}\label{eq:PDelta-block}
        \mathcal P_\kappa:=n^{-1/2}\sum_{j=1}^n\ell_{j}
        z_{\kappa,j}^\top,
        \qquad
        \Delta_{\kappa,i}:=n^{-1/2}\mathcal P_\kappa^\top Q_L^{-1}\ell_{i},
\end{equation}
with $\Delta_{\kappa,i}:=0$ when $L_{<a}$ is empty.  For the initialization step, the
representation holds with $\omega_{1,i}=\E Z^0$ deterministic, $\Sigma_1=\Cov(Z^0)$, and
$\Delta_{1,i}=0$.
\end{lemma}
 
In \eqref{eq:block-row-representation},
$\omega_{\kappa,i}$ is measurable with respect to the past, the rows $z_{\kappa,i}$ are
conditionally i.i.d.\ Gaussian, and the correction $\Delta_{\kappa,i}$ is of size $O_{\mathbb P}(n^{-1/2})$. This correction is built from the same noise $(z_{\kappa,j})_j$ through $\mathcal P_\kappa$ and therefore still contributes to averages over $i$ at exactly the CLT scale.  Here the second order departs from the first:  the corresponding correction vanishes in the first-order limit
\citep[Lemma~L.22]{yang2020tensor}, but not at scale $n^{-1/2}$.

\begin{definition}[Conditioning-step notation]\label{def:conditioning-block}
For the $\kappa$th conditioning step we use the objects $\omega_{\kappa,i}$, $z_{\kappa,i}$, $\Sigma_\kappa$, $\Delta_{\kappa,i}$, and $\mathcal P_\kappa$ of Lemma \ref{lem:projection-row-formula}. When the opposite-side selected list is nonempty, we also use its rows $\ell_i^\top\in\R^{r_\kappa}$ and its normalized selected Gram matrix
\begin{equation}\label{eq:step-gram-notation}
        Q_\kappa:=n^{-1}L_{<a}^\top L_{<a},
        \qquad
        Q_{\kappa}\xrightarrow{\mathbb P}\mathring Q_\kappa\succ0
        \ \ \text{(Proposition \ref{ass:rank})}.
\end{equation}
For the initialization step and empty lists, set $r_\kappa:=0$ and $Q_\kappa:=0$, in which case every expression containing
$Q_\kappa^{-1}$ or $\ell_i$ below is zero.  Finally, write $g^{<\kappa}_{i}:=(g^{1}_{i},\ldots,g^{\kappa-1}_{i})\in\R^{k_{<\kappa}}$,
$k_{<\kappa}:=k_1+\cdots+k_{\kappa-1}$, for the slice of all G-vars created before step
$\kappa$.   
\end{definition}

For $N\in\mathbb N$, write $f\in\mathcal C_{\rm pb}^{N}$ if $f\in C^{N}$ and every derivative
of order at most $N$ is bounded by a polynomial; condition~(i) of Assumption~\ref{ass:tp-main} places all
program nonlinearities in $\mathcal C_{\rm pb}^{3K}$.  Summands on
$\R^{k_{<\kappa}}\times\R^{k_\kappa}$ are always written $\phi(x,z)$, with $x$ the slice of
earlier rows and $z$ the new-row argument; $\partial_{z_u}\phi$, $\nabla_z\phi$, and
$\nabla_z^2\phi$ denote derivatives in the row argument $z$.  By the mean value theorem,
every $f\in\mathcal C_{\rm pb}^{1}$ is pseudo-Lipschitz in the sense of Definition
\ref{def:pseudo-lipschitz}:
\begin{equation}\label{eq:pb-implies-pl}
        |f(x)-f(y)|
        \le\|x-y\|\sup_{0\le t\le1}\|\nabla f(tx+(1-t)y)\|
        \le C\|x-y\|\bigl(1+\|x\|^{d}+\|y\|^{d}\bigr).
\end{equation}

\begin{lemma}[Localized moment bounds]\label{lem:localized-moment-bounds}
Let
\begin{equation}\label{eq:global-localization-event}
        \mathcal E_n:=\bigcap_{\kappa:r_\kappa>0}
        \{\lambda_{\min}(Q_\kappa)\ge\lambda_{\min}(\mathring Q_\kappa)/2\}.
\end{equation}
 Then
\begin{equation}\label{eq:global-localization-bound}
        \mathbb P(\mathcal E_n)\to1,
        \qquad
        \|Q_\kappa^{-1}\|\mathbf 1_{\mathcal E_n}\le C
        \quad(r_\kappa>0).
\end{equation}
For every fixed exponent $0\le p<\infty$ and every row array $X_n=(X_{n,i})_{i=1}^n$ generated by
the program,
\begin{equation}\label{eq:localized-row-moment-bound}
        \frac1n\sum_{i=1}^n\|X_{n,i}\|^p\mathbf 1_{\mathcal E_n}
        =O_{\mathbb P}(1),
\end{equation}
and every scalar of $\Pi_n$ and every coordinate of $\Scal(\Pi_n)$ is
$O_{\mathbb P}(1)$ on $\mathcal E_n$.  Moreover, at every conditioning step,
$\|\Sigma_\kappa\|\mathbf 1_{\mathcal E_n}=O_{\mathbb P}(1)$,
$\mathcal P_\kappa\mathbf 1_{\mathcal E_n}=O_{\mathbb P}(1)$, and
$Q_\kappa^{-1}\mathcal P_\kappa\mathbf 1_{\mathcal E_n}=O_{\mathbb P}(1)$ when $r_\kappa>0$;
furthermore
\begin{equation}\label{eq:localized-gaussian-row-moment}
        \frac1n\sum_i
        \E[\|z_{\kappa,i}\|^p\mid\cF_{\kappa-}]\,\mathbf 1_{\mathcal E_n}
        =O_{\mathbb P}(1)
\end{equation}
for every fixed $0\le p<\infty$, and, for every finite list $\Phi_\kappa\subset
\mathcal C_{\rm pb}^{2}(\R^{k_{<\kappa}}\times\R^{k_\kappa})$ and every fixed
$0\le\delta<\infty$,
\begin{align}
&        \frac1n\sum_i
        (1+\|g^{<\kappa}_{i}\|^{\delta}+\|\omega_{\kappa,i}\|^{\delta}
        +\|z_{\kappa,i}\|^{\delta})\|\ell_{i}\|^2
        +\frac1n\sum_i\|\ell_{i}\|^{2+\delta}
        =O_{\mathbb P}(1),
        \label{eq:localized-hessian-product-control}\\
&     \max_{\phi\in\Phi_\kappa}
        \frac1n\sum_i
        \E\left[
        \|\ell_{i}\|^{2+\delta}
        \|\nabla_z\phi(g^{<\kappa}_{i},\omega_{\kappa,i}+z_{\kappa,i})\|^{2+\delta}
        \mid\cF_{\kappa-}\right]
        =O_{\mathbb P}(1).
        \label{eq:localized-derivative-product-control}
\end{align}
\end{lemma}

\begin{proof}
The command list is finite, so only finitely many exponents are needed.  For any  
$p\ge0$, choose an even integer $\bar p\ge\max\{p,2\}$ and use
$\|x\|^p\le1+\|x\|^{\bar p}$; it therefore suffices to establish the row bound for even
integer exponents.  The
localization \eqref{eq:global-localization-bound} follows from Proposition \ref{ass:rank}:
$Q_\kappa\to\mathring Q_\kappa\succ0$ in probability makes the probabilities of the events in
\eqref{eq:global-localization-event} tend to one, and on $\mathcal E_n$ the inverse
is bounded by $2/\lambda_{\min}(\mathring Q_\kappa)$.

For any row array $X_n$ of the program and any even integer $\bar p$, the function
$\psi(x)=\|x\|^{\bar p}$ is pseudo-Lipschitz, so
$n^{-1}\sum_i\|X_{n,i}\|^{\bar p}$ is an adjoined Moment output of $\Pi_n$, and
Theorem~\ref{thm:greg} gives
\begin{equation}\label{eq:first-order-row-moments}
        \frac1n\sum_{i=1}^n\|X_{n,i}\|^{\bar p}
        \xrightarrow{\mathbb P}
        \E\,\|Z^{X}\|^{\bar p}<\infty .
\end{equation}
The same theorem makes every scalar and every Gram and mixed-Gram coordinate of
$\Scal(\Pi_n)$ convergent, hence $O_{\mathbb P}(1)$.  This proves
\eqref{eq:localized-row-moment-bound} and the bounds on the scalars and on $\Scal(\Pi_n)$, as the inverse-Gram coordinates are bounded on $\mathcal E_n$ by
\eqref{eq:global-localization-bound}.    With \eqref{eq:first-order-row-moments} this gives
\begin{equation}\label{eq:localized-old-query-moments}
        \frac1n\sum_i\bigl(\|\omega_{\kappa,i}\|^p+\|\ell_{i}\|^p\bigr)
        \mathbf 1_{\mathcal E_n}
        =O_{\mathbb P}(1),
\end{equation}
the localized finite-$n$ form of Yang's Lemma~L.20~\citep{yang2020tensor}.  For a right query,
\eqref{eq:right-conditioning-setup} gives
$\|\Sigma_\kappa\|\le\sigma_W^{2}n^{-1}\sum_i\|r_{a,i}\|^{2}$, where $r_{a,i}$ are the rows of the current query, and \eqref{eq:first-order-row-moments} shows that the right-hand side is $O_{\mathbb P}(1)$. The same holds for a left query.  Since the rows $z_{\kappa,i}$ are conditionally independent
$\cN(0,\Sigma_\kappa)$,
\begin{equation}\label{eq:localized-e-moments}
        \frac1n\sum_i
        \E[\|z_{\kappa,i}\|^p\mid\cF_{\kappa-}]
        \le C\|\Sigma_\kappa\|^{p/2},
\end{equation}
which proves \eqref{eq:localized-gaussian-row-moment}; for $p=2$ it gives
$\mathcal P_\kappa\mathbf 1_{\mathcal E_n}=O_{\mathbb P}(1)$ from the exact conditional identity
\[
\E[\|\mathcal P_\kappa\|_F^2\mid\cF_{\kappa-}]
=\operatorname{tr}(\Sigma_\kappa)\operatorname{tr}(Q_\kappa)
=\operatorname{tr}(\Sigma_\kappa)\frac1n\sum_j\|\ell_j\|^2
\le k_\kappa\|\Sigma_\kappa\|_{\rm op}\frac1n\sum_j\|\ell_j\|^2.
\]
Hence also
$Q_\kappa^{-1}\mathcal P_\kappa\mathbf 1_{\mathcal E_n}=O_{\mathbb P}(1)$.

Finally, \eqref{eq:localized-hessian-product-control} follows from
\eqref{eq:first-order-row-moments}, \eqref{eq:localized-old-query-moments},
\eqref{eq:localized-e-moments},  and H\"older's inequality;
and \eqref{eq:localized-derivative-product-control} follows by  the polynomial
bound of $\nabla_z\phi$ from $\phi\in\mathcal C_{\rm pb}^2$ and applying
\eqref{eq:localized-gaussian-row-moment}.
\end{proof} 

\subsubsection{Reduction to parameter-free averages}\label{subsec:scalar-averages}
 For a finite list of functions
\begin{equation}\label{eq:block-test-list-definition}
        \Phi_\kappa\subset
        \mathcal C_{\rm pb}^{N_\kappa}(\R^{k_{<\kappa}}\times\R^{k_\kappa};\R),
        \qquad N_\kappa\ge2,
        \qquad |\Phi_\kappa|<\infty,
\end{equation}
define the \emph{parameter-free averages} and their first-order limits
\begin{equation}\label{eq:Obphi}
        O_{\kappa,n}^{\phi}:=\frac1n\sum_{i=1}^n\phi(g^{<\kappa}_{i},g^{\kappa}_{i}),
        \qquad \phi\in\Phi_\kappa,
\end{equation}
\begin{equation}\label{eq:block-average-limit-notation}
        \mathring O_\kappa^{\phi}:=\lim_{n\to\infty}O_{\kappa,n}^{\phi}
        \qquad\text{in probability},
\end{equation}
the limit existing by Theorem \ref{thm:greg} since \eqref{eq:pb-implies-pl} makes each such
average an admissible adjoined Moment output.  Every scalar of the program reduces to
parameter-free averages, in
the following sense.

\begin{definition}[G-var index and construction order]\label{def:birth-block}
For every row average in the program or the closure below, fix the representation
obtained by unwinding its defining formula in command order.  If $Y=(Y_n)_n$ is generated by
a Moment command with parameters, write
\begin{equation}\label{eq:birth-coordinate-form}
        Y_n=\frac1n\sum_{i=1}^n
        \varphi^{Y}(g^{<\lambda}_{i},g^{\lambda}_{i};\Theta^{Y}_{n}),
\end{equation}
where $g^{\lambda}$ is the newest G-var appearing in the summand, $\varphi^{Y}$ is a fixed
nonlinearity, and $\Theta^{Y}_{n}\in\R^{l_Y}$ is the finite vector of scalar arguments.  The \emph{G-var index} of $Y$ is
$\operatorname{row}(Y):=\lambda$.  If the summand contains no G-var, set
\[
        \operatorname{row}(Y):=
        \max_{1\le j\le l_Y}\operatorname{row}(\Theta^Y_{n,j}),
\]
with the maximum of an empty list equal to zero.  Initial scalars and constants have G-var
index zero.

Separately, order the scalars by their commands, with the initial scalars first and the
one-step CLT inputs ordered as in Proposition~\ref{prop:auxiliary-limits} below.  Every coordinate
of $\Theta_n^Y$ precedes $Y$ in this order.
\end{definition}

The scalar arguments $\Theta^{Y}_{n}$ are earlier scalars with deterministic limits
$\mathring\Theta^{Y}$ (Theorem~\ref{thm:greg}).
\begin{lemma}[Fixed-limit expansion]\label{lem:fixed-limit-expansion}
Let $Y_n$ be a row average with $\operatorname{row}(Y)=\lambda>0$, written as in
\eqref{eq:birth-coordinate-form}, and suppose
$\Theta^{Y}_{n}-\mathring\Theta^{Y}=O_{\mathbb P}(n^{-1/2})$.  Define the frozen value and derivative summands
\begin{equation}\label{eq:fixed-limit-derivative-tests}
        \phi_Y^0(x,r):=\varphi^{Y}(x,r;\mathring\Theta^{Y}),
        \qquad
        \phi_Y^j(x,r):=\partial_{\Theta_j}\varphi^{Y}(x,r;\mathring\Theta^{Y}),
        \quad 1\le j\le l_Y . 
\end{equation}
For a covariance coordinate, $\partial_{\Theta_j}$ denotes the cone derivative of
Lemma~\ref{lem:gausssmooth}.
If $\phi_Y^0,\ldots,\phi_Y^{l_Y}\in\Phi_\lambda$, then
\begin{equation}\label{eq:fixed-limit-expansion-rule}
        Y_n
        =O_{\lambda,n}^{\phi_Y^0}
          +\sum_{j=1}^{l_Y}\mathring O_\lambda^{\phi_Y^j}
             (\Theta^{Y}_{n,j}-\mathring\Theta^{Y}_{j})
          +o_{\mathbb P}(n^{-1/2}).
\end{equation}
\end{lemma}

\begin{proof}
Multiply the estimates below by the indicator of
$\mathcal E_n\cap\{\|\Theta^{Y}_{n}-\mathring\Theta^{Y}\|\le1\}$, whose probability tends
to one.  Taylor expansion in the ordinary scalar parameters and
Lemma~\ref{lem:gausssmooth} in the covariance parameters give, for each $i$,
\[
        \varphi^{Y}(g^{<\lambda}_{i},g^{\lambda}_{i};\Theta^{Y}_{n})
        =\phi_Y^0(g^{<\lambda}_{i},g^{\lambda}_{i})
        +\sum_{j=1}^{l_Y}\phi_Y^j(g^{<\lambda}_{i},g^{\lambda}_{i})
        (\Theta^{Y}_{n,j}-\mathring\Theta^{Y}_{j})
        +\mathrm{Rem}_i,
\]
where the part of the remainder from ordinary scalar parameters satisfies, for some finite
$q$,
\[
        |\mathrm{Rem}^{\rm ord}_i|
        \le\|\Theta^{Y}_{n}-\mathring\Theta^{Y}\|^2
        \sup_{\Theta\in[\mathring\Theta^{Y},\,\Theta^{Y}_{n}]}
        \|\partial_\Theta^2\varphi^{Y}(g^{<\lambda}_{i},g^{\lambda}_{i};\Theta)\|
        \le C\,\|\Theta^{Y}_{n}-\mathring\Theta^{Y}\|^2
        \bigl(1+\|g^{<\lambda}_{i}\|^{q}+\|g^{\lambda}_{i}\|^{q}\bigr),
\]
and therefore has average $O_{\mathbb P}(n^{-1})$ by
Lemma~\ref{lem:localized-moment-bounds}.  For a covariance increment, the
remainder in Lemma~\ref{lem:gausssmooth} is uniform when the row arguments range over a fixed
compact set.  Truncating those arguments to such a set and using the polynomial envelope and
the moment bounds for the complement gives
\[
        \frac1n\sum_i|\mathrm{Rem}^{\rm cov}_i|
        =o_{\mathbb P}(\|\Theta^{Y}_{n}-\mathring\Theta^{Y}\|)
        =o_{\mathbb P}(n^{-1/2}).
\]
Thus $n^{-1}\sum_i|\mathrm{Rem}_i|=o_{\mathbb P}(n^{-1/2})$.  In the linear term,
$O_{\lambda,n}^{\phi_Y^j}=\mathring O_\lambda^{\phi_Y^j}+o_{\mathbb P}(1)$ by
\eqref{eq:block-average-limit-notation}.  Collecting terms
gives \eqref{eq:fixed-limit-expansion-rule}.
\end{proof}

\subsubsection{Limiting quantities of the one-step CLT}\label{subsec:block-clt-inputs}

Fix a conditioning step $\kappa$ and a finite summand list $\Phi_\kappa$ as in
\eqref{eq:block-test-list-definition}. In Appendix~\ref{sec:conditioning}, we will prove a one-step
CLT in Lemma \ref{lem:projected-clt}: conditionally on $\cF_{\kappa-}$, the scaled averages
$\sqrt n(O^{\phi}_{\kappa,n}-\mu^{\phi}_{\kappa,n})_{\phi\in\Phi_\kappa}$ converge stably to a
Gaussian vector, where $\mu^{\phi}_{\kappa,n}$ is the conditional mean \eqref{eq:Maux} below.  This subsection  collects $\cF_{\kappa-}$-measurable observables needed for that
statement and proves   they converge to deterministic limits.  To motivate, recall
the row decomposition of Lemma \ref{lem:projection-row-formula}, plug
$g^{\kappa}_{i}=\omega_{\kappa,i}+z_{\kappa,i}-\Delta_{\kappa,i}$ into \eqref{eq:Obphi} and
Taylor-expand each summand in its row argument,
\begin{equation}\label{eq:one-step-linearization}
        O_{\kappa,n}^{\phi}
        =\frac1n\sum_{i=1}^n\phi_i
        -\frac1n\sum_{i=1}^n\nabla_z\phi_i^{\top}\Delta_{\kappa,i} 
        +\cdots,
        \qquad
        \phi_i:=\phi\bigl(g^{<\kappa}_{i},\omega_{\kappa,i}+z_{\kappa,i}\bigr),
\end{equation}
where $\nabla_z\phi_i$ is evaluated at the same point and the  remainder terms are $o_{\mathbb P}(n^{-1/2})$ (Lemma \ref{lem:projected-clt}).  Conditionally on
$\cF_{\kappa-}$, the first sum has independent summands whose mean is the Gaussian average
\eqref{eq:Gamma-def} at the conditioning data.  The middle sum
is \emph{not} negligible at scale $n^{-1/2}$: by \eqref{eq:PDelta-block} it equals 
\[
        n^{-1/2}\,\tr\Bigl(Q_\kappa^{-1}
        \Bigl[\frac1n\sum_{i=1}^n\ell_i\nabla_z\phi_i^{\top}\Bigr]
        \mathcal P_\kappa^{\top}\Bigr).
\]
 
Replacing the bracket by its conditional mean  and expanding $\mathcal P_\kappa$ turns the
middle sum into a second average, linear in the $z_{\kappa,j}$, which is combined with the
first sum.  The  centered summands and their conditional
covariance are the inputs of the step.

\begin{definition}[One-step CLT inputs]\label{def:clt-inputs}
Let $\phi,\psi\in\Phi_\kappa$, and abbreviate by $\Gamma_{\bullet}(i)$ the map
\eqref{eq:Gamma-def} evaluated at the conditioning data
$(x,m,\Sigma)=(g^{<\kappa}_{i},\omega_{\kappa,i},\Sigma_\kappa)$.  The \emph{one-step CLT
inputs} at step $\kappa$ are the conditional mean and Jacobian
\begin{align}
        \mu_{\kappa,n}^{\phi}
        &:=\frac1n\sum_{i=1}^n
          \E[\phi_i\mid\cF_{\kappa-}]
        =\frac1n\sum_{i=1}^n\Gamma_\phi(i),
        \label{eq:Maux}\\
        \mathcal J_{\kappa,n}^{\phi}
        &:=\frac1n\sum_{i=1}^n\ell_{i}\,
        \E[\nabla_z\phi_i\mid\cF_{\kappa-}]^{\top}
        \in\R^{r_\kappa\times k_\kappa},
        \qquad
        \mathcal J_{\kappa,n}^{\phi}[\alpha,u]
        =\frac1n\sum_{i=1}^n\ell_{i}^{\alpha}\,
        \Gamma_{\partial_{z_u}\phi}(i),
        \label{eq:Jaux}
\end{align}
the \emph{linearized summands}
\begin{equation}\label{eq:Ybiphi}
        \xi_{\kappa,i}^{\phi}
        :=\phi_i-\Gamma_\phi(i)
          -z_{\kappa,i}^{\top}b_{i}^{\phi},
        \qquad
        b_{i}^{\phi}
        :=(Q_\kappa^{-1}\mathcal J_{\kappa,n}^{\phi})^{\top}\ell_{i}
        \in\R^{k_\kappa},
\end{equation}
and their conditional covariance
\begin{equation}\label{eq:Lambdaaux}
        \Lambda_{\kappa,n}^{\phi,\psi}
        :=\frac1n\sum_{i=1}^n
          \E[\xi_{\kappa,i}^{\phi}\xi_{\kappa,i}^{\psi}\mid\cF_{\kappa-}] .
\end{equation}
When $r_\kappa=0$, in particular at the initialization step, $\mathcal J_{\kappa,n}^{\phi}$
is the empty matrix and $b_i^{\phi}:=0$, so $\xi_{\kappa,i}^{\phi}=\phi_i-\Gamma_\phi(i)$.
\end{definition}
 The covariance admits the following closed form.

\begin{lemma}[Conditional moments of the linearized summands]\label{lem:linearized-moments}
Conditionally on $\cF_{\kappa-}$, the vectors $(\xi_{\kappa,i}^{\phi})_{\phi\in\Phi_\kappa}$,
$1\le i\le n$, are independent across $i$ and centered,
\begin{equation}\label{eq:linearized-centering}
        \E[\xi_{\kappa,i}^{\phi}\mid\cF_{\kappa-}]=0,
\end{equation}
and, writing
$\Gamma_{\nabla\phi}:=(\Gamma_{\partial_{z_1}\phi},\ldots,\Gamma_{\partial_{z_{k_\kappa}}\phi})^{\top}$,
\begin{equation}\label{eq:linearized-covariance}
        \E[\xi_{\kappa,i}^{\phi}\xi_{\kappa,i}^{\psi}\mid\cF_{\kappa-}]
        =\bigl(\Gamma_{\phi\psi}-\Gamma_\phi\Gamma_\psi\bigr)(i)
        -\Gamma_{\nabla\phi}(i)^{\top}\Sigma_\kappa\,b_i^{\psi}
        -\Gamma_{\nabla\psi}(i)^{\top}\Sigma_\kappa\,b_i^{\phi}
        +(b_i^{\phi})^{\top}\Sigma_\kappa\,b_i^{\psi} .
\end{equation}
\end{lemma}

\begin{proof}
 \eqref{eq:linearized-centering} holds because
$\E[\phi_i\mid\cF_{\kappa-}]=\Gamma_\phi(i)$ and $\E[z_{\kappa,i}\mid\cF_{\kappa-}]=0$.
Expanding the product in \eqref{eq:Lambdaaux} by bilinearity, with all expectations
conditional on $\cF_{\kappa-}$,
\begin{align*}
        \E[\xi_{\kappa,i}^{\phi}\xi_{\kappa,i}^{\psi}]
        &=\E\bigl[(\phi_i-\Gamma_\phi(i))(\psi_i-\Gamma_\psi(i))\bigr]
        -\E\bigl[(\phi_i-\Gamma_\phi(i))\,z_{\kappa,i}^{\top}\bigr]b_i^{\psi}\\
        &\qquad
        -\E\bigl[(\psi_i-\Gamma_\psi(i))\,z_{\kappa,i}^{\top}\bigr]b_i^{\phi}
        +(b_i^{\phi})^{\top}\,\E\bigl[z_{\kappa,i}z_{\kappa,i}^{\top}\bigr]\,b_i^{\psi}.
\end{align*}
The first term is $(\Gamma_{\phi\psi}-\Gamma_\phi\Gamma_\psi)(i)$ and the last is
$(b_i^{\phi})^{\top}\Sigma_\kappa b_i^{\psi}$.  For the cross terms by Stein's identity,
\[
        \E\bigl[\phi(x,m+z)\,z\bigr]
        =\Sigma_\kappa\,\E\bigl[\nabla_z\phi(x,m+z)\bigr],
\]
valid for $\phi\in\mathcal C_{\rm pb}^{1}$, gives
$\E[(\phi_i-\Gamma_\phi(i))z_{\kappa,i}^{\top}]
=\Gamma_{\nabla\phi}(i)^{\top}\Sigma_\kappa$, and symmetrically for $\psi$.
\end{proof}

The closure of Appendix~\ref{subsec:finiteness-closure} adjoins the inputs
\eqref{eq:Maux}--\eqref{eq:Lambdaaux} as new scalars.  The next lemma proves the regularity of these operations.
It has two applications.  Pseudo-Lipschitzness   is the condition that the first-order
limit requires of Moment  and of their parameters (Definition
\ref{def:pseudo-lipschitz} and Remark \ref{rem:master-variants}), and the derivative formulas
produce the summands that the closure inserts when it freezes parameters.  Every statement is on the closed cone
$\{\Sigma\succeq0\}$.
 
\begin{lemma}[Stability of the regularity class]\label{lem:pb-stability}
Let $N\ge2$, let $\phi,\psi\in\mathcal C_{\rm pb}^{N}(\R^{d}\times\R^{k})$, and consider the
maps $\Gamma$ of \eqref{eq:Gamma-def} on $\R^{d}\times\R^{k}\times\{\Sigma\succeq0\}$.  
\begin{enumerate}
\item \textbf{Derivatives in $(x,m)$.}  For every multi-index $\alpha$ on the
variables $(x,m)$ with $|\alpha|\le N$,
\begin{equation}\label{eq:pb-xm-derivative}
        \partial^{\alpha}_{(x,m)}\,\Gamma_{\phi}
        =\Gamma_{\partial^{\alpha}_{(x,z)}\phi}
        \qquad\text{on }\R^{d}\times\R^{k}\times\{\Sigma\succeq0\},
\end{equation}
a derivative in $m_u$ acting on $\phi$ as $\partial_{z_u}$, and for some finite $C,q$,
\begin{equation}\label{eq:pb-envelope}
        \bigl|\Gamma_{\partial^{\alpha}_{(x,z)}\phi}(x,m,\Sigma)\bigr|
        \le C\bigl(1+\|x\|+\|m\|+\|\Sigma\|^{1/2}\bigr)^{q}.
\end{equation}
 
\item \textbf{Covariance derivatives.}  Let
$\Sigma_0,\Sigma_1\succeq0$ and $H:=\Sigma_1-\Sigma_0$.  Then   $\forall t \in [0,1]$, with
\begin{equation}\label{eq:pb-derivative-formula}
        \frac{d}{dt}\,\Gamma_{\phi}(x,m,\Sigma_0+tH)
        =\Gamma_{\frac12\langle H,\nabla_z^{2}\phi\rangle}(x,m,\Sigma_0+tH).
\end{equation}
\item \textbf{Pseudo-Lipschitz bound.}  There exist finite $C,q$ depending only
on the envelopes of the derivatives of $\phi$ up to order two, such that 
\begin{align}
        \bigl|\Gamma_\phi(x,m,\Sigma)-\Gamma_\phi(x',m',\Sigma')\bigr|
        &\le C\bigl(\|x-x'\|+\|m-m'\|+\|\Sigma-\Sigma'\|\bigr)
        \nonumber\\
        &\times
        \bigl(1+\|x\|+\|x'\|+\|m\|+\|m'\|+\|\Sigma\|^{1/2}+\|\Sigma'\|^{1/2}\bigr)^{q}.
        \label{eq:pb-cone-pl}
\end{align}
\item \textbf{Derived summands.}    $\partial_{z_u}\phi\in\mathcal C_{\rm pb}^{N-1}$,
$\phi\psi\in\mathcal C_{\rm pb}^{N}$, and
$\langle H,\nabla_z^{2}\phi\rangle\in\mathcal C_{\rm pb}^{N-2}$.  Compositions of $\mathcal C_{\rm pb}^{N}$ maps are in $\mathcal C_{\rm pb}^{N}$.  
\end{enumerate}
\end{lemma}

\begin{proof}
 For $|\alpha|=1$, dominated convergence gives
\eqref{eq:pb-xm-derivative}, and induction on $|\alpha|\le N$ repeats the argument for
$\partial^{\alpha}_{(x,z)}\phi\in\mathcal C_{\rm pb}^{N-|\alpha|}$.   $\E\|Z_\Sigma\|^{q}\le C(1+\|\Sigma\|)^{q/2}$
gives \eqref{eq:pb-envelope}.
 \eqref{eq:pb-derivative-formula} is Lemma
\ref{lem:gaussian-interpolation} for the pair $(\Sigma_0,\Sigma_1)$.   
 By the mean value theorem, \eqref{eq:pb-xm-derivative}, \eqref{eq:pb-envelope} and \eqref{eq:pb-derivative-formula} give \eqref{eq:pb-cone-pl}.   
Finally, differentiation, products and compositions preserve $\mathcal C_{\rm pb}$ with the stated
orders.
\end{proof}

\begin{remark}[Projection extension and cone derivatives]\label{rem:cone-extension}
The maps $\Gamma_{\bullet}$ are defined only on the closed cone $\{\Sigma\succeq0\}$.
Extend them to all symmetric matrices by
\begin{equation}\label{eq:aux-projection-extension}
        \Gamma_{\bullet}(x,m,\Sigma):=\Gamma_{\bullet}(x,m,\Sigma_{+}),
\end{equation}
$\Sigma_{+}$ the metric projection onto the cone.  Since
$\|\Sigma_{+}-\Sigma'_{+}\|\le\|\Sigma-\Sigma'\|$, the extension satisfies
\eqref{eq:pb-cone-pl} for all symmetric arguments, and it changes no realized value.  Derivatives in covariance coordinates are
throughout the \emph{cone derivatives} of Lemmas \ref{lem:gausssmooth} and
\ref{lem:pb-stability}, the linear maps
$H\mapsto\Gamma_{\frac12\langle H,\nabla_z^{2}\phi\rangle}$, defined for every symmetric
$H$ and jointly continuous up to the boundary of the cone.  Accordingly, a map with 
covariance arguments is called $C^1$   near a point when it is so in the remaining
coordinates and has the corresponding cone derivatives in the covariance coordinates.
The extension enters only through the Lipschitz bound \eqref{eq:pb-cone-pl}; every
expansion in covariance coordinates below is taken along positive semidefinite covariance arguments,
where \eqref{eq:PSD-cone-gaussian-linearization} applies.
\end{remark}

The covariance argument $\Sigma_\kappa$ of
these maps is itself a matrix of  
scalars:

\begin{lemma}[Conditional covariance coordinates]\label{lem:conditional-covariance-coordinates}
Under Proposition \ref{ass:rank}, the covariance $\Sigma_\kappa$ of Lemma
\ref{lem:projection-row-formula} is a fixed continuous function of Gram and mixed-Gram
coordinates of $\Scal(\Pi_n)$, and
\begin{equation}\label{eq:conditional-covariance-limit}
        \Sigma_\kappa\xrightarrow{\mathbb P}\mathring\Sigma_\kappa
\end{equation}
for a deterministic positive semidefinite matrix $\mathring\Sigma_\kappa$.  If the relevant Gram
and mixed-Gram coordinates admit $n^{-1/2}$ fluctuation expansions, then so does every entry
of $\Sigma_\kappa$.
\end{lemma}

\begin{proof}
Initialization G-vars have deterministic covariance.  For a right query, expanding
$P_R=R_{<a}(R_{<a}^{\top}R_{<a})^{-1}R_{<a}^{\top}$ in
$\Sigma_{R,a}=\sigma_W^2n^{-1}R_{a,\perp}^\top R_{a,\perp}$ gives
\begin{equation}\label{eq:right-conditional-covariance-coordinate}
        \Sigma_{R,a}
        =\sigma_W^2\left[
        n^{-1}R_a^\top R_a
        -(n^{-1}R_{<a}^{\top}R_a)^\top
        Q_R^{-1}
        (n^{-1}R_{<a}^{\top}R_a)
        \right].
\end{equation}
 
The   Gram and mixed-Gram entries are coordinates of $\Scal(\Pi_n)$ by
\eqref{eq:Scal-definition}, and on the events
$\{\lambda_{\min}(Q_R)\ge\lambda_{\min}(\mathring Q_R)/2\}$  whose probabilities tend to one by
Proposition \ref{ass:rank}, the inverse is a continuous function of the selected Gram entries.
Hence \eqref{eq:right-conditional-covariance-coordinate} 
converges in probability to deterministic positive semidefinite limits.
Proposition
\ref{prop:selected-conditioning} converts $n^{-1/2}$ expansions of the Gram coordinates into
entrywise expansions of $\Sigma_\kappa$.  The left-query case follows by the same calculation.
\end{proof}

\begin{proposition}[Deterministic limits of the one-step CLT inputs]\label{prop:auxiliary-limits}
Fix a conditioning step $\kappa$ and $\phi,\psi\in\Phi_\kappa$.  Then there are deterministic limits
\begin{equation}\label{eq:auxiliary-limits}
        \mu_{\kappa,n}^{\phi}\xrightarrow{\mathbb P}\mu_\kappa^{\phi},
        \qquad
        \mathcal J_{\kappa,n}^{\phi}[\alpha,u]\xrightarrow{\mathbb P}j_\kappa^{\phi}[\alpha,u],
        \qquad
        \Lambda_{\kappa,n}^{\phi,\psi}\xrightarrow{\mathbb P}\Lambda_\kappa(\phi,\psi).
\end{equation}
\end{proposition}

\begin{proof}
The selected Gram and mixed-Gram coordinates converge, and their limiting Gram matrices are positive
definite.  Hence $Q_\kappa^{-1}$, the coefficients in $\omega_{\kappa,i}$, and
$\Sigma_\kappa$ converge in probability.  Theorem~\ref{thm:greg} and
Lemma~\ref{lem:pb-stability} applied to \eqref{eq:Maux} and \eqref{eq:Jaux} give the limits of
$\mu_{\kappa,n}^{\phi}$ and $\mathcal J_{\kappa,n}^{\phi}$.  Substituting these limits into
\eqref{eq:linearized-covariance} and applying Theorem~\ref{thm:greg} once more gives the limit
of $\Lambda_{\kappa,n}^{\phi,\psi}$.  As $\Lambda_{\kappa,n}^{\phi,\psi}$ uses $\mathcal J_{\kappa,n}^{\phi}$ and $\mathcal J_{\kappa,n}^{\psi}$ through $b_i^{\phi}$ and $b_i^{\psi}$, placing the coordinates of these Jacobians before those of $\Lambda_{\kappa,n}^{\phi,\psi}$ gives a finite topological order.  Each formula uses only $g^{<\kappa}$, so every coordinate $Y$ of $\mu_{\kappa,n}^{\phi}$,
$\mathcal J_{\kappa,n}^{\phi}$ and $\Lambda_{\kappa,n}^{\phi,\psi}$ satisfies
\begin{equation}\label{eq:aux-row-strict-decrease}
        \operatorname{row}(Y)<\kappa.
\end{equation}
\end{proof}

\subsubsection{The closure tree and the CLT state}\label{subsec:finiteness-closure}\label{subsec:closed-state-coordinates}

\begin{definition}[Closure]\label{def:closure}
Start from
\begin{equation}\label{eq:closed-base-scalars}
        \mathcal Y^{(0)}
        :=\Scal(\Pi_n),
        \qquad
        \Phi_\kappa^{(0)}:=\varnothing
        \quad(1\le\kappa\le K),
\end{equation}
and alternate the following two rules, each applied to every eligible element of the current
generation.
\begin{itemize}
\item[(T)] \textbf{Freeze parameters.}  For every row average $Y\in\mathcal Y^{(g)}$ with
$\lambda=\operatorname{row}(Y)>0$, written as in \eqref{eq:birth-coordinate-form}, insert its
frozen value and derivative summands into the list at its G-var index:
\begin{equation}\label{eq:closure-birth-rule}
        \Phi_\lambda\leftarrow\Phi_\lambda\cup
        \{\varphi^{Y}(\cdot;\mathring\Theta^{Y}),
        \partial_{\Theta_j}\varphi^{Y}(\cdot;\mathring\Theta^{Y}):1\le j\le l_Y\}.
\end{equation}
\item[(A)] \textbf{Adjoin CLT inputs.}  For every $\kappa$ and $\phi,\psi\in\Phi_\kappa$,
insert the coordinates of the inputs \eqref{eq:Maux}--\eqref{eq:Lambdaaux}:
\begin{align}
        \mathrm{Aux}_{\kappa}(\Phi)
        &:=\{\mu_{\kappa,n}^{\phi}:\phi\in\Phi_\kappa\}
          \cup\{\mathcal J_{\kappa,n}^{\phi}[\alpha,u]:\phi\in\Phi_\kappa,
          \alpha\le r_\kappa,
          u\le k_\kappa\}
          \cup\{\Lambda_{\kappa,n}^{\phi,\psi}:\phi,\psi\in\Phi_\kappa\},
        \label{eq:block-aux-list}\\
        \mathcal Y&\leftarrow\mathcal Y\cup
        \operatorname{coord}\,\mathrm{Aux}(\Phi),
        \qquad
        \mathrm{Aux}(\Phi):=\bigcup_{\kappa}\mathrm{Aux}_{\kappa}(\Phi).
        \label{eq:closure-aux-update}
\end{align}
\end{itemize}
The \emph{closure pair} $(\mathcal Y,\Phi)$, $\Phi=(\Phi_\kappa)_\kappa$, is the union over
all generations; by construction it satisfies
\begin{equation}\label{eq:closure-state-rule}
        \Scal(\Pi_n)\cup\mathrm{Aux}(\Phi)
        \subset\mathcal Y,
        \qquad
        \phi_Y^0,\ldots,\phi_Y^{l_Y}\in\Phi_{\operatorname{row}(Y)}
        \ \text{for every row average }Y\in\mathcal Y .
\end{equation}
\end{definition}

\begin{figure}[t]
\centering
\begin{tikzpicture}[>=stealth,
        sc/.style={draw, rounded corners=2pt, fill=gray!13, inner sep=3pt, font=\footnotesize},
        ts/.style={draw, rounded corners=2pt, inner sep=3pt, font=\footnotesize},
        ed/.style={->, thin}]
\node[sc] (Y)  at (0,0)     {$Y_n$, $\operatorname{row}=\lambda$};
\node[ts] (p0) at (3.9,0.9) {$\varphi^{Y}(\cdot\,;\mathring\Theta^{Y})$};
\node[ts] (pj) at (3.9,-0.9){$\partial_{\Theta_j}\varphi^{Y}(\cdot\,;\mathring\Theta^{Y})$};
\node[draw, dashed, rounded corners, inner sep=4pt, fit=(p0)(pj),
        label={[font=\scriptsize]90:$\Phi_\lambda$}] (grp) {};
\node[sc] (mu) at (7.6,1.5)  {$\mu^{\phi}_{\lambda,n}$};
\node[sc] (J)  at (7.6,0.0)  {$\mathcal J^{\phi}_{\lambda,n}[\alpha,u]$};
\node[sc] (La) at (7.6,-1.5) {$\Lambda^{\phi,\psi}_{\lambda,n}$};
\node[ts] (P2) at (10.9,0)   {$\Phi_{\lambda'}$, $\lambda'<\lambda$};
\node[font=\footnotesize] (dd) at (12.9,0) {$\cdots$};
\node[sc] (c0) at (14.4,0)   {$c_n^{0}$};
\draw[ed] (Y) -- (p0) node[midway, above, sloped, font=\scriptsize] {(T)};
\draw[ed] (Y) -- (pj) node[midway, below, sloped, font=\scriptsize] {(T)};
\draw[ed] (p0) -- (mu) node[midway, above, sloped, font=\scriptsize] {(A)};
\draw[ed] (p0) -- (J);
\draw[ed] (pj) -- (J);
\draw[ed] (pj) -- (La) node[midway, below, sloped, font=\scriptsize] {(A)};
\draw[ed] (mu) -- (P2) node[midway, above, sloped, font=\scriptsize] {(T)};
\draw[ed] (J)  -- (P2);
\draw[ed] (La) -- (P2);
\draw[ed] (P2) -- (dd);
\draw[ed] (dd) -- (c0);
\draw[->, thin] (0.5,-2.3) -- (13.9,-2.3)
        node[midway, below, font=\scriptsize]
        {G-var index strictly decreases along every second edge};
\end{tikzpicture}
\caption{The closure tree rooted at a scalar $Y_n$ of $\Pi_n$.  Rule (T) freezes the scalar
parameters of a row average at their limits, inserting the value and derivative summands into
the list $\Phi_\lambda$ at its G-var index (Lemma \ref{lem:fixed-limit-expansion}).  Rule (A)
adjoins the one-step CLT inputs of each summand (the conditional mean, Jacobian, and
covariance averages \eqref{eq:Maux}--\eqref{eq:Lambdaaux}), whose formulas use only earlier
G-vars and therefore have strictly smaller G-var index.  Every branch terminates
at scalars of G-var index $0$, functions of the initial scalars $c_n^0$; hence the tree is finite
(Lemma \ref{lem:finite}).}
\label{fig:closure-tree}
\end{figure}
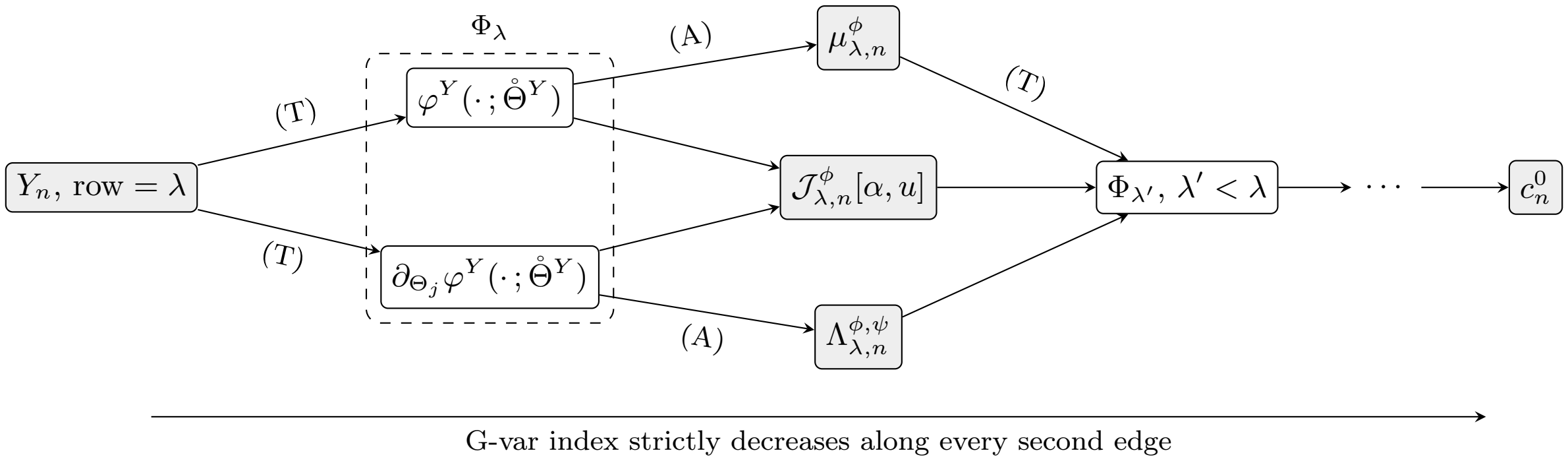

The iteration is best pictured as a tree (Figure \ref{fig:closure-tree}).  Nodes are scalars;
the children of a scalar under rule (T) live in the list at its G-var index.  The children of a
function $\phi\in\Phi_\kappa$ under rule (A) are the scalars in
$\mathrm{Aux}_\kappa$.  Their formulas involve only earlier G-vars, so their G-var indices are
strictly less than $\kappa$ by
\eqref{eq:aux-row-strict-decrease}.  Thus the
G-var index is nonincreasing along every path and strictly decreases every two steps: every
branch reaches scalars of G-var index $0$, functions of the initial
scalars alone, which have no children.

\begin{lemma}[Finite closure]\label{lem:finite}
For every finite program, the closure pair
$(\mathcal Y,\Phi)$ is finite.
\end{lemma}

\begin{proof}
We show by a  reverse induction on $\kappa=K,K-1,\ldots,1$ that $\Phi_\kappa$ is finite.  Summands
enter $\Phi_\kappa$ only through rule (T), applied to scalars of G-var index exactly $\kappa$, and
each such scalar contributes $1+l_Y$ summands.  The scalars of $\mathcal Y$ are of two kinds:
the base scalars \eqref{eq:closed-base-scalars}, of which there are finitely many; and the CLT inputs \eqref{eq:block-aux-list} of steps $\kappa'$, which have
G-var index $<\kappa'$ by
\eqref{eq:aux-row-strict-decrease}.  Consequently the inputs of G-var index $\kappa$ come from
steps $\kappa'>\kappa$ only.  For the base case $\kappa=K$ there are no such steps, so
$\Phi_K$ receives  only from the finitely many base scalars of G-var index $K$ and is finite.
For the inductive step, the lists $\Phi_{\kappa'}$ with $\kappa'>\kappa$ are finite by
hypothesis, so the lists $\mathrm{Aux}_{\kappa'}(\Phi)$ of \eqref{eq:block-aux-list} are finite.  Hence only finitely many CLT inputs have G-var index $\kappa$, and $\Phi_\kappa$ is finite.  At each
G-var index, Proposition~\ref{prop:auxiliary-limits} gives a finite topological order.  Finally
$\mathcal Y$ is the union of the base set and of
$\bigcup_{\kappa}\mathrm{Aux}_\kappa(\Phi)$, which is finite by
\eqref{eq:block-aux-list}.

The same induction explains the regularity condition $\mathcal C_{\rm pb}^{3K}$ in
condition~(i) of Assumption~\ref{ass:tp-main}.  Applying rule (T) to a base program scalar costs at most one
ordinary parameter derivative.  Each later (A),(T) descent to a smaller G-var index costs at
most three further derivatives: one $z$-derivative in \eqref{eq:Jaux} or
\eqref{eq:linearized-covariance} and at most two for a covariance derivative through
\eqref{eq:pb-derivative-formula}.  There are at most $K-1$ such descents.  Hence every summand
that reaches a list $\Phi_\kappa$ retains at least
$3K-1-3(K-1)=2$ polynomially bounded derivatives, as required in
Lemma~\ref{lem:projected-clt}.
\end{proof}

\begin{definition}[CLT state]\label{def:clt-state}
For the closure pair $(\mathcal Y,\Phi)$, order the coordinates as follows: initial scalars
and their deterministic functions come first; a program scalar is placed at its command; each
auxiliary coordinate in $\mathrm{Aux}_\kappa(\Phi)$ is placed immediately before step $\kappa$ in the finite
topological order of Proposition~\ref{prop:auxiliary-limits}; and each
$O_{\kappa,n}^{\phi}$ is placed at step $\kappa$.  The \emph{CLT state} is the finite vector
\begin{equation}\label{eq:birth-block-state-vector}
        S_n:=\operatorname{coord}\Bigl(\mathcal Y\cup
        \{O_{\kappa,n}^{\phi}:1\le\kappa\le K,\ \phi\in\Phi_\kappa\}\Bigr),
\end{equation}
with coordinates written in a fixed order, and with deterministic limit $s$ (Theorem
\ref{thm:greg} and Proposition \ref{prop:auxiliary-limits}).  For each step set
\begin{equation}\label{eq:block-average-vector}
        O_{\kappa,n}:=\operatorname{coord}\{O_{\kappa,n}^{\phi}:\phi\in\Phi_\kappa\},
        \qquad
        \mu_{\kappa,n}:=\operatorname{coord}\{\mu_{\kappa,n}^{\phi}:\phi\in\Phi_\kappa\}.
\end{equation}
The \emph{before} and \emph{after} subvectors of the state at a step $\kappa$ are the
coordinates appearing before and through that step:
\begin{equation}\label{eq:block-state-before-after}
        S_{n,\kappa}^{-}:=(S_n^j:S_n^j\text{ appears before }\kappa),
        \qquad
        S_{n,\kappa}^{+}:=(S_n^j:S_n^j\text{ appears through }\kappa),
\end{equation}
and the corresponding fluctuations, when the deterministic limits exist, are
\begin{equation}\label{eq:state-limit-fluctuation-notation}
        Z_{n,\kappa}^{\pm}:=\sqrt n\,(S_{n,\kappa}^{\pm}-s_\kappa^{\pm}),
\end{equation}
a limit point being written without the subscript $n$.
\end{definition}

By construction,
$\mu_{\kappa,n}\in\mathrm{Aux}_\kappa(\Phi)\subset\mathcal Y$ is placed before step
$\kappa$, so $\mu_{\kappa,n}=\mu_\kappa(S^-_{n,\kappa})$ for a fixed
coordinate projection $\mu_\kappa$, and by linearity
\begin{equation}\label{eq:meanmap-second-order-closure}
        \sqrt n\,\{\mu_{\kappa,n}-\mu_\kappa(s^-_\kappa)\}
        =\mu_\kappa\bigl(Z^-_{n,\kappa}\bigr).
\end{equation}

\subsection{One-step CLT and the command-order induction}\label{sec:conditioning}\label{sec:secondorder}

The second-order state CLT (Theorem \ref{thm:main} below) is proved
by induction.  
\subsubsection{The one-step CLT}

We use the Lindeberg exchange argument in the following quantitative form.

\begin{lemma}[Quantitative Lindeberg bound]\label{lem:lindeberg-exchange}
Let $X_1,\ldots,X_n$ be independent centered random vectors in $\R^p$ with
$\E\|X_i\|^{2+\delta}<\infty$ for some $0<\delta\le1$, and let
$\Lambda_n:=n^{-1}\sum_{i=1}^n\Cov(X_i)$.  Then for every $u\in\R^p$,
\begin{equation}\label{eq:lindeberg-exchange}
        \Bigl|\E\exp\Bigl(iu^\top n^{-1/2}\textstyle\sum_{i=1}^nX_i\Bigr)
        -\exp\bigl(-\tfrac12u^\top\Lambda_nu\bigr)\Bigr|
        \le C\,\|u\|^{2+\delta}\,n^{-\delta/2}\,
        \frac1n\sum_{i=1}^n\E\|X_i\|^{2+\delta}.
\end{equation}
\end{lemma}

\begin{proof}
Let $G_i\sim\cN(0,\Cov X_i)$ be independent of each other and of the $X_i$, so that
$n^{-1/2}\sum_iG_i\sim\cN(0,\Lambda_n)$, and replace the summands one at a time: with
$W_j:=n^{-1/2}(X_1+\cdots+X_{j-1}+G_{j+1}+\cdots+G_n)$,
\[
        \E e^{iu^\top n^{-1/2}\sum_iX_i}-\E e^{iu^\top n^{-1/2}\sum_iG_i}
        =\sum_{j=1}^n
        \E\Bigl[e^{iu^\top W_j}
        \bigl(e^{iu^\top X_j/\sqrt n}-e^{iu^\top G_j/\sqrt n}\bigr)\Bigr].
\]
Expand $e^{ix}=1+ix-\tfrac12x^2+R(x)$ with $|R(x)|\le\min(x^2,|x|^3)\le|x|^{2+\delta}$.  Since
$W_j$ is independent of $(X_j,G_j)$ and $X_j$, $G_j$ share their first two moments, the terms
of order $\le2$ cancel inside the $j$th expectation, leaving
\[
        \bigl|\E\bigl[e^{iu^\top W_j}
        \bigl(R(u^\top X_j/\sqrt n)-R(u^\top G_j/\sqrt n)\bigr)\bigr]\bigr|
        \le\|u\|^{2+\delta}n^{-(2+\delta)/2}
        \bigl(\E\|X_j\|^{2+\delta}+\E\|G_j\|^{2+\delta}\bigr),
\]
and $\E\|G_j\|^{2+\delta}\le C(\E\|G_j\|^{2})^{(2+\delta)/2}
=C(\E\|X_j\|^{2})^{(2+\delta)/2}\le C\,\E\|X_j\|^{2+\delta}$ .   
\end{proof}

\begin{lemma}[One-step CLT with conditioning correction]\label{lem:projected-clt}
Fix a conditioning step $\kappa$.  With the notation of Definition
\ref{def:conditioning-block} and \eqref{eq:Obphi}--\eqref{eq:Lambdaaux}, set
\begin{equation}\label{eq:zeta-def}
        \zeta_{\kappa,n}
        :=\bigl(\sqrt n\,(O_{\kappa,n}^{\phi}-\mu_{\kappa,n}^{\phi})\bigr)_{\phi\in\Phi_\kappa},
        \qquad
        \xi_{\kappa,i}:=(\xi_{\kappa,i}^{\phi})_{\phi\in\Phi_\kappa}.
\end{equation}
Then the following hold.
\begin{enumerate}
\item \emph{(Linearization.)}
\begin{equation}\label{eq:block-clt-main}
        \zeta_{\kappa,n}
        =\frac1{\sqrt n}\sum_{i=1}^{n}\xi_{\kappa,i}+o_{\mathbb P}(1).
\end{equation}
\item \emph{(Conditional CLT.)}  For every $u$,
\begin{equation}\label{eq:block-stable-characteristic}
        \E\Bigl[\exp\Bigl(iu^\top n^{-1/2}\textstyle\sum_i\xi_{\kappa,i}\Bigr)
        \Bigm|\cF_{\kappa-}\Bigr]
        -\exp\Bigl(-\tfrac12u^\top\Lambda_{\kappa,n}u\Bigr)
        \xrightarrow{\mathbb P}0,
        \qquad
        \Lambda_{\kappa,n}:=(\Lambda_{\kappa,n}^{\phi,\psi})_{\phi,\psi\in\Phi_\kappa}.
\end{equation}
\item \emph{(Stable convergence.)}  For every $\cF_{\kappa-}$-measurable $P_n$ with
$P_n\Rightarrow P$,
\begin{equation}\label{eq:one-step-stable}
        (P_n,\zeta_{\kappa,n})\Rightarrow(P,\zeta_\kappa),
        \qquad
        \zeta_\kappa\sim\cN(0,\Lambda_\kappa)
        \ \text{independent of }P,
\end{equation}
where $\Lambda_\kappa=(\Lambda_\kappa(\phi,\psi))$ is the deterministic limit of
$\Lambda_{\kappa,n}$ from Proposition \ref{prop:auxiliary-limits}.
\end{enumerate}
\end{lemma}

\begin{proof}
Multiply the bounds below by $\mathbf 1_{\mathcal E_n}$, where $\mathcal E_n$ is defined in
\eqref{eq:global-localization-event} and $\mathbb P(\mathcal E_n)\to1$.  Since
$\Phi_\kappa$ is a finite subset of $\mathcal C_{\rm pb}^{2}$,
there are $C,a$ with
\begin{equation}\label{eq:step-envelope}
        |\phi(x,z)|+\|\nabla_z\phi(x,z)\|+\|\nabla_z^2\phi(x,z)\|
        \le C(1+\|x\|^a+\|z\|^a),
        \qquad\phi\in\Phi_\kappa .
\end{equation}
Lemma \ref{lem:localized-moment-bounds} gives, on $\mathcal E_n$,
\begin{equation}\label{eq:block-lindeberg}
        \frac1n\sum_{i=1}^n
        \E[\|\xi_{\kappa,i}\|^{2+\delta}\mid\cF_{\kappa-}]
        =O_{\mathbb P}(1)
        \qquad\text{for every fixed }0<\delta\le1 .
\end{equation}
Write $\phi_i$ as \eqref{eq:one-step-linearization} and abbreviate $\nabla\phi_i:=
\nabla_z\phi(g^{<\kappa}_{i},\omega_{\kappa,i}+z_{\kappa,i})$.  Taylor's theorem in the second
argument of $\phi$ at $\omega_{\kappa,i}+z_{\kappa,i}$, with the row representation
\eqref{eq:block-row-representation}, gives
\begin{equation}\label{eq:taylorblock}
        \phi(g^{<\kappa}_{i},g^{\kappa}_{i})
        =\phi_i-\nabla\phi_i^{\top}\Delta_{\kappa,i}
        +\mathrm{Rem}_i,
        \qquad
        |\mathrm{Rem}_i|
        \le\tfrac12\|\Delta_{\kappa,i}\|^{2}
        \sup_{0\le t\le1}
        \|\nabla_z^2\phi(g^{<\kappa}_{i},\omega_{\kappa,i}+z_{\kappa,i}-t\Delta_{\kappa,i})\| .
\end{equation}
By \eqref{eq:step-envelope} the supremum is at most
$C(1+\|g^{<\kappa}_{i}\|^{a}+\|\omega_{\kappa,i}\|^{a}+\|z_{\kappa,i}\|^{a}
+\|\Delta_{\kappa,i}\|^{a})$, whose square has $O_{\mathbb P}(1)$ average over $i$ by the
moment bounds of Lemma~\ref{lem:localized-moment-bounds} and $\|\Delta_{\kappa,i}\|\le
n^{-1/2}\|\mathcal P_\kappa\|\,\|Q_\kappa^{-1}\|\,\|\ell_i\|$.  The same bound on
$\|\Delta_{\kappa,i}\|$ gives $\frac1n\sum_i\|\Delta_{\kappa,i}\|^{4}
=O_{\mathbb P}(n^{-2})$, so by Cauchy--Schwarz
\begin{equation}\label{eq:remainder-envelope-chain}
        \sqrt n\,\frac1n\sum_{i=1}^n|\mathrm{Rem}_i|
        \le\sqrt n\,C\Bigl(\frac1n\sum_i\|\Delta_{\kappa,i}\|^{4}\Bigr)^{1/2}
        O_{\mathbb P}(1)
        =O_{\mathbb P}(n^{-1/2}).
\end{equation}
For the linear term, $\Delta_{\kappa,i}=n^{-1/2}\mathcal P_\kappa^\top Q_\kappa^{-1}\ell_i$
gives the exact identity
\begin{equation}\label{eq:linearproj}
        \sqrt n\,\frac1n\sum_{i=1}^n
        \nabla\phi_i^{\top}\Delta_{\kappa,i}
        =\tr\Bigl[
          \mathcal P_\kappa^{\top}Q_\kappa^{-1}
          \Bigl(\frac1n\sum_{i=1}^n\ell_{i}\nabla\phi_i^{\top}\Bigr)
        \Bigr].
\end{equation}
Splitting $\frac1n\sum_i\ell_i\nabla\phi_i^\top
=\mathcal J_{\kappa,n}^{\phi}+H_{\kappa,n}^{\phi}$ into its conditional mean
\eqref{eq:Jaux} and the centered part,  so
\begin{equation}\label{eq:derivative-centered-L2}
        \E[\|H_{\kappa,n}^{\phi}\|_F^2\mid\cF_{\kappa-}]
        =\frac1{n}\cdot\frac1n\sum_{i=1}^n
        \E\bigl[\|\ell_i(\nabla\phi_i-\E[\nabla\phi_i\mid\cF_{\kappa-}])^\top\|_F^2
        \bigm|\cF_{\kappa-}\bigr]
        =O_{\mathbb P}(n^{-1}),
\end{equation}
by \eqref{eq:localized-derivative-product-control}; hence
$\tr(\mathcal P_\kappa^\top Q_\kappa^{-1}H_{\kappa,n}^{\phi})=o_{\mathbb P}(1)$.  For the
remaining part, $\mathcal P_\kappa=n^{-1/2}\sum_j\ell_jz_{\kappa,j}^\top$ gives
\begin{equation}\label{eq:linearproj2}
        \tr\bigl(\mathcal P_\kappa^{\top}Q_\kappa^{-1}\mathcal J_{\kappa,n}^{\phi}\bigr)
        =\frac1{\sqrt n}\sum_{j=1}^n
          z_{\kappa,j}^{\top}
          (Q_\kappa^{-1}\mathcal J_{\kappa,n}^{\phi})^{\top}\ell_{j} .
\end{equation}
  \eqref{eq:block-clt-main} is immediate.

Given $\cF_{\kappa-}$, the vectors $\xi_{\kappa,i}$, $1\le i\le n$, are independent (they are
fixed functions of the independent rows $z_{\kappa,i}$), centered
($z_{\kappa,i}$ is centered and $\mathcal J_{\kappa,n}^{\phi},\ell_i$ are
$\cF_{\kappa-}$-measurable), and their averaged conditional covariance is
$\Lambda_{\kappa,n}$ by the definition \eqref{eq:Lambdaaux}.  Applying Lemma
\ref{lem:lindeberg-exchange} under a regular conditional probability given $\cF_{\kappa-}$
therefore gives, for every $u$,
\[
        \Bigl|\E\Bigl[e^{iu^\top n^{-1/2}\sum_i\xi_{\kappa,i}}\Bigm|\cF_{\kappa-}\Bigr]
        -e^{-\frac12u^\top\Lambda_{\kappa,n}u}\Bigr|
        \le C\,\|u\|^{2+\delta}\,n^{-\delta/2}\,
        \frac1n\sum_i\E[\|\xi_{\kappa,i}\|^{2+\delta}\mid\cF_{\kappa-}]
        =O_{\mathbb P}(n^{-\delta/2})
\]
by \eqref{eq:block-lindeberg}, which is \eqref{eq:block-stable-characteristic}.  The matrices
$\Lambda_{\kappa,n}$ are $\cF_{\kappa-}$-measurable, positive semidefinite, and converge in
probability to the deterministic $\Lambda_\kappa$ (Proposition \ref{prop:auxiliary-limits}),
so Lemma \ref{lem:stable-cf-criterion}, applied with $\mathcal G_n=\cF_{\kappa-}$ and
$X_n=n^{-1/2}\sum_i\xi_{\kappa,i}$, yields
$(P_n,n^{-1/2}\sum_i\xi_{\kappa,i})\Rightarrow(P,\zeta_\kappa)$ with
$\zeta_\kappa\sim\cN(0,\Lambda_\kappa)$ independent of $P$; by \eqref{eq:block-clt-main} and
Slutsky's theorem the same holds for $\zeta_{\kappa,n}$, which is
\eqref{eq:one-step-stable}.
\end{proof}

\subsubsection{The command-order induction}
 The next lemma shows that, to the accuracy $o_{\mathbb P}(n^{-1/2})$ of the
induction, every state coordinate produced during step $\kappa$ is a fixed function of
$S^-_{n,\kappa}$ and of the vector $O_{\kappa,n}$ of parameter-free averages \eqref{eq:block-average-vector}.  Recall from \eqref{eq:meanmap-second-order-closure}
that $\mu_\kappa$ is the coordinate projection with
$\mu_{\kappa,n}=\mu_\kappa(S^-_{n,\kappa})$.

\begin{lemma}[End-of-step map]\label{lem:block-post-map}
Fix a conditioning step $\kappa$ and suppose
\begin{equation}\label{eq:post-block-tightness}
        Z^-_{n,\kappa}=O_{\mathbb P}(1),
        \qquad
        \sqrt n\{O_{\kappa,n}-\mu_\kappa(s^-_\kappa)\}=O_{\mathbb P}(1).
\end{equation}
Then there is a map $\Psi_\kappa$ that is $C^1$ near
$(s^-_\kappa,\mu_\kappa(s^-_\kappa))$ in the sense of
Remark~\ref{rem:cone-extension}, with
\begin{equation}\label{eq:post-block-state-map-def}
        S^+_{n,\kappa}
        =\Psi_\kappa\bigl(S^-_{n,\kappa},O_{\kappa,n}\bigr)+o_{\mathbb P}(n^{-1/2}),
        \qquad
        s^+_\kappa=\Psi_\kappa\bigl(s^-_\kappa,\mu_\kappa(s^-_\kappa)\bigr),
\end{equation}
and consequently
\begin{equation}\label{eq:post-block-state-map-linear}
        Z^+_{n,\kappa}
        =D_1\Psi_\kappa\,Z^-_{n,\kappa}
        +D_2\Psi_\kappa\,\sqrt n\{O_{\kappa,n}-\mu_\kappa(s^-_\kappa)\}
        +o_{\mathbb P}(1),
\end{equation}
the derivatives being evaluated at $(s^-_\kappa,\mu_\kappa(s^-_\kappa))$.
\end{lemma}

\begin{proof}
Call a scalar sequence $X_n$ \emph{representable} if
$X_n=F_X(S^-_{n,\kappa},O_{\kappa,n})+o_{\mathbb P}(n^{-1/2})$ for a fixed map $F_X$ that
is $C^1$ near
$(s^-_\kappa,\mu_\kappa(s^-_\kappa))$ in the sense of
Remark~\ref{rem:cone-extension}.  By
\eqref{eq:post-block-tightness}, a representable $X_n$ satisfies
$X_n=\mathring X+O_{\mathbb P}(n^{-1/2})$, and so converges in probability to
$\mathring X:=F_X(s^-_\kappa,\mu_\kappa(s^-_\kappa))$.  We show by induction along the
commands $a_\kappa\le a<a_{\kappa+1}$ that every coordinate of $S_n$ produced by the end of
the current command is representable.  Recall that each coordinate produced during the step
arises from an adjoined Moment command, and a scalar function composition is a Moment command
without G-var arguments.

  Let $X_n$ be a Moment output written in the form
\eqref{eq:birth-coordinate-form} with G-var index $\lambda\le\kappa$ and parameters
$\Theta^{X}_{n}$, which are earlier scalar coordinates, hence representable, so
$\Theta^{X}_{n}-\mathring\Theta^{X}=O_{\mathbb P}(n^{-1/2})$.  The closure rule
\eqref{eq:closure-birth-rule} has placed the   $\phi_X^0,\ldots,\phi_X^{l_X}$ in
$\Phi_\lambda$, so Lemma \ref{lem:fixed-limit-expansion} gives
\begin{equation}\label{eq:block-map-row-average-expansion}
        X_n
        =O_{\lambda,n}^{\phi_X^0}
          +\sum_{j=1}^{l_X}\mathring O_\lambda^{\phi_X^j}
          \bigl(\Theta^{X}_{n,j}-\mathring\Theta^{X}_{j}\bigr)
          +o_{\mathbb P}(n^{-1/2}),
\end{equation}
an affine combination, with constant coefficients, of representable sequences
($O_{\lambda,n}^{\phi_X^0}$ belongs to $S^-_{n,\kappa}$ if $\lambda<\kappa$ and is a
coordinate of $O_{\kappa,n}$ if
$\lambda=\kappa$): $X_n$ is representable, and the induction is complete.

The coordinates of $S^+_{n,\kappa}$ are exactly those produced by the end of the step, so
stacking their maps $F_X$ defines $\Psi_\kappa$, $C^1$ near
$(s^-_\kappa,\mu_\kappa(s^-_\kappa))$ in the sense of
Remark~\ref{rem:cone-extension}, with
$S^+_{n,\kappa}=\Psi_\kappa(S^-_{n,\kappa},O_{\kappa,n})+o_{\mathbb P}(n^{-1/2})$; and
$S^+_{n,\kappa}\to s^+_\kappa$ identifies
$s^+_\kappa=\Psi_\kappa(s^-_\kappa,\mu_\kappa(s^-_\kappa))$.  This is
\eqref{eq:post-block-state-map-def}, and since \eqref{eq:post-block-tightness} makes the
argument an $O_{\mathbb P}(n^{-1/2})$ perturbation of
$(s^-_\kappa,\mu_\kappa(s^-_\kappa))$ with positive semidefinite covariance coordinates,
the delta method along the positive semidefinite cone turns
\eqref{eq:post-block-state-map-def} into
\eqref{eq:post-block-state-map-linear}.
\end{proof} 

Lemma \ref{lem:block-post-map} and the centering identity
\eqref{eq:meanmap-second-order-closure} produce one linear update of the fluctuation per
step, with coefficients
\begin{equation}\label{eq:linear-item-recursion-data}
        A_\kappa:=D_1\Psi_\kappa+D_2\Psi_\kappa\,\mu_\kappa,
        \qquad
        B_\kappa:=D_2\Psi_\kappa,
        \qquad 1\le\kappa\le K,
\end{equation}
the derivatives evaluated at $(s^-_\kappa,\mu_\kappa(s^-_\kappa))$, in covariance
coordinates the cone derivatives of Remark \ref{rem:cone-extension}.
 
\begin{theorem}[Second-order state CLT]\label{thm:main}\label{thm:secondorder}
Let $\Pi_n$ be a finite split $\NETSOR^{\top+}$ program over the Gaussian setup of Definition~\ref{def:gaussian-setup}, satisfying condition~(i) of
Assumption~\ref{ass:tp-main}.  Let $(\mathcal Y,\Phi)$ be the closure pair of $\Pi_n$ (Definition
\ref{def:closure}), let $S_n$ be the CLT state \eqref{eq:birth-block-state-vector} with
deterministic limit $s$, and let $S_{n,0}$ be the subvector placed before step $1$
(functions of the initial scalars and the deterministic inputs), with limit $s_0$.  Assume
\begin{equation}\label{eq:initial-state-clt}
        Z_{n,0}:=\sqrt n\,(S_{n,0}-s_0)\Rightarrow Z_0,
        \qquad Z_0\sim\cN(0,\Sigma_{\mathrm{init}}).
\end{equation}
Then
\begin{equation}\label{eq:stateCLT}
        \sqrt n\,(S_n-s)\Rightarrow Z,
        \qquad Z\sim\cN(0,\Sigma),
\end{equation}
where $\Sigma:=\Sigma^{(K)}$ is given by the following recursion along the conditioning
steps, with $A_\kappa,B_\kappa$ as in \eqref{eq:linear-item-recursion-data} and
$\Lambda_\kappa$ as in \eqref{eq:one-step-stable}:
\begin{equation}\label{eq:SigmaRec2}
        \Sigma^{(0)}:=\Sigma_{\mathrm{init}},
        \qquad
        \Sigma^{(\kappa)}
        :=A_\kappa\,\Sigma^{(\kappa-1)}A_\kappa^{\top}
        +B_\kappa\Lambda_{\kappa}B_\kappa^{\top},
        \qquad 1\le\kappa\le K.
\end{equation}
\end{theorem}

\begin{proof}
The initialization step precedes every command, so the order in
Definition~\ref{def:clt-state} gives $S^-_{n,1}=S_{n,0}$.  For
$1\le\kappa\le K$ let $\zeta_{\kappa,n}$ be as in \eqref{eq:zeta-def} and set
\[
        P_{n,\kappa}:=(Z_{n,0},\zeta_{1,n},\ldots,\zeta_{\kappa-1,n}),
\]
an $\cF_{\kappa-}$-measurable vector, since $\zeta_{\lambda,n}$ is
$\cF_{\lambda+}$-measurable and $\cF_{\lambda+}\subseteq\cF_{\kappa-}$ for $\lambda<\kappa$.
We prove by induction on $\kappa$ that
\begin{equation}\label{eq:induction-hypothesis}
        P_{n,\kappa}\Rightarrow
        P_\kappa:=(Z_0,\zeta_1,\ldots,\zeta_{\kappa-1})
        \quad\text{with independent components,}
        \qquad
        Z^-_{n,\kappa}=M_\kappa P_{n,\kappa}+o_{\mathbb P}(1)
\end{equation}
for fixed matrices $M_\kappa$, where $\zeta_\lambda\sim\cN(0,\Lambda_\lambda)$.  For
$\kappa=1$ this is \eqref{eq:initial-state-clt} with $M_1$ the identity.

Assume \eqref{eq:induction-hypothesis} for $\kappa$.  Lemma \ref{lem:projected-clt}, item 3,
applied with $P_n=P_{n,\kappa}$, gives
\begin{equation}\label{eq:joint-step-limit}
        P_{n,\kappa+1}=(P_{n,\kappa},\zeta_{\kappa,n})
        \Rightarrow(P_\kappa,\zeta_\kappa),
        \qquad
        \zeta_\kappa\sim\cN(0,\Lambda_\kappa)\ \text{independent of }P_\kappa,
\end{equation}
which is the first half of \eqref{eq:induction-hypothesis} for $\kappa+1$.  In particular
$Z^-_{n,\kappa}$ and $\zeta_{\kappa,n}$ are $O_{\mathbb P}(1)$, and with the definition
\eqref{eq:zeta-def} and the exact expansion \eqref{eq:meanmap-second-order-closure} of the
centering,
\begin{equation}\label{eq:meanmap-expansion}
        \sqrt n\{O_{\kappa,n}-\mu_\kappa(s^-_\kappa)\}
        =\zeta_{\kappa,n}+\sqrt n\{\mu_{\kappa,n}-\mu_\kappa(s^-_\kappa)\}
        =\zeta_{\kappa,n}+\mu_\kappa(Z^-_{n,\kappa})
        =O_{\mathbb P}(1).
\end{equation}
The hypotheses \eqref{eq:post-block-tightness} of Lemma \ref{lem:block-post-map} are
therefore satisfied, and substituting \eqref{eq:meanmap-expansion} into
\eqref{eq:post-block-state-map-linear} gives, with the coefficients
\eqref{eq:linear-item-recursion-data},
\begin{equation}\label{eq:blockprop}
        Z^+_{n,\kappa}
        =A_\kappa Z^-_{n,\kappa}
        +B_\kappa\zeta_{\kappa,n}
        +o_{\mathbb P}(1).
\end{equation}
By Definition~\ref{def:clt-state},
$S^+_{n,\kappa}=S^-_{n,\kappa+1}$, and \eqref{eq:blockprop} together with the induction
hypothesis expresses $Z^-_{n,\kappa+1}$ as a fixed linear function of $P_{n,\kappa+1}$ up to
$o_{\mathbb P}(1)$.  This completes the induction.

After the last step, 
$\sqrt n\,(S_n-s)=Z^+_{n,K}$.  By \eqref{eq:blockprop}, \eqref{eq:joint-step-limit} at
$\kappa=K$, and Slutsky's theorem, the fluctuations $Z^+_{n,\kappa}$ converge jointly to
limits $Z^+_\kappa$ satisfying, with $Z^+_0:=Z_0$,
\begin{equation}\label{eq:limit-blockprop}
        Z^+_\kappa=A_\kappa Z^+_{\kappa-1}+B_\kappa\zeta_\kappa,
        \qquad
        \zeta_\kappa\ \text{independent of }(Z_0,\zeta_1,\ldots,\zeta_{\kappa-1}),
        \qquad 1\le\kappa\le K.
\end{equation}
Hence $Z:=Z^+_K$ is centered Gaussian, which is \eqref{eq:stateCLT}, and
\[
        \Cov(Z^+_\kappa)
        =A_\kappa\Cov(Z^+_{\kappa-1})A_\kappa^{\top}
        +B_\kappa\Lambda_{\kappa}B_\kappa^{\top},
        \qquad
        \Cov(Z^+_0)=\Sigma_{\mathrm{init}},
\]
so $\Cov(Z^+_\kappa)=\Sigma^{(\kappa)}$ by induction, and
$\Sigma=\Cov(Z)=\Sigma^{(K)}$, which is \eqref{eq:SigmaRec2}.  
\end{proof}

\begin{proof}[Proof of Theorem \ref{thm:scalar-clt}]
Before step $1$, the state has the form $S_{n,0}=F_0(c_n^0)$ for a fixed map $F_0$ that is
$C^1$ near $\mathring c$, with limit $s_0=F_0(\mathring c)$.
The initial-scalar CLT \eqref{eq:initial-scalar-clt} and the delta method therefore give
\begin{equation}\label{eq:initial-state-clt-from-scalars}
        \sqrt n\,(S_{n,0}-s_0)
        =DF_0(\mathring c)\sqrt n\,(c_n^0-\mathring c)+o_{\mathbb P}(1)
        \Rightarrow\cN(0,\Sigma_{\mathrm{init}}),
        \qquad
        \Sigma_{\mathrm{init}}
        :=DF_0(\mathring c)\Sigma_cDF_0(\mathring c)^\top.
\end{equation}
Thus the initial-state hypothesis \eqref{eq:initial-state-clt} of
Theorem~\ref{thm:main} follows from condition~(ii) of Assumption~\ref{ass:tp-main}.
Theorem \ref{thm:main} now gives $\sqrt n\,(S_n-s)\Rightarrow
Z\sim\cN(0,\Sigma)$.  The scalars $Y_n$ are coordinates of
$\Scal(\Pi_n)\subset\mathcal Y\subset S_n$ with limits $\mathring y$, so projecting onto these
coordinates yields \eqref{eq:scalar-clt}, with $\Sigma_Y$ the corresponding principal
submatrix of $\Sigma$.
\end{proof}

By the delta method, Theorem~\ref{thm:main} trivially extends to smooth functions.

\begin{corollary}[Smooth functionals of the state]\label{cor:smooth-functional}
Under the assumptions of Theorem \ref{thm:main}, if $f$ is $C^1$ on a neighborhood
of $s$, then
\begin{equation}\label{eq:general-functional-clt}
        \sqrt n\{f(S_n)-f(s)\}\Rightarrow Df(s)Z
        \sim\cN\bigl(0,\ Df(s)\Sigma Df(s)^\top\bigr).
\end{equation}
\end{corollary}

\clearpage

\section{Proofs for the polynomial MLP results}\label{sec:model}

This appendix proves Theorem~\ref{thm:polynomial-mlp-clt-main} and the results of
Appendix~\ref{app:mlp}.  We first write the exact forward, backward, and
gradient-descent recursions, then construct the $\eta$-free split program used in the main
text, establish nondegeneracy of the loss CLT, and finally prove the minimizer and loss
rates.  Throughout, the activation $\sigma$ and the loss $\ell(F,y)$ are fixed-degree polynomials.
\subsection{Network and training dynamics}
Fix a deterministic dataset
\[
        X=(x_1,\ldots,x_m)\in\R^{d\times m},\qquad
        y=(y_1,\ldots,y_m)\in\R^{q\times m}.
\]
The sample size $m$, input dimension $d$, output dimension $q$, depth $L$, and training horizon $T$ are fixed.  All hidden layers have the same width $n$, and $n\to\infty$ is the only large parameter.

The hidden weights and output-layer weights are
\[
        W_1^t\in\R^{n\times d},\qquad
        W_i^t\in\R^{n\times n}\quad (2\le i\le L-1),\qquad
        V^t\in\R^{q\times n}.
\]
Initialization is independent Gaussian:
\begin{equation}\label{eq:init}
        (W_i^0)_{jk}\sim\cN(0,\sigma_{W_i}^2),\qquad
        (V^0)_{\alpha j}\sim\cN(0,\sigma_V^2),
\end{equation}
with all entries independent across layers and the output layer.  The forward pass is
\begin{align}
        H_0^t&=X,\nonumber\\
        G_1^t&=d^{-1/2}W_1^tX,              &H_1^t&=\sigma(G_1^t),\label{eq:forward1}\\
        G_i^t&=n^{-1/2}W_i^tH_{i-1}^t,
            &H_i^t&=\sigma(G_i^t),\qquad 2\le i\le L-1,\label{eq:forward}\\
        F_n^t&=n^{-1}V^tH_{L-1}^t\in\R^{q\times m}.\label{eq:output}
\end{align}
The activation is applied entrywise.  Let
\begin{equation}\label{eq:lossgrad}
        U^t:=\nabla_F\ell(F_n^t,y)\in\R^{q\times m}.
\end{equation}

Let $D_i^t=\nabla_{G_i}\ell(F_n^t,y)$ be the ordinary preactivation gradient and define the order-one backpropagation variables
\begin{equation}\label{eq:Bdef}
        B_i^t:=n D_i^t.
\end{equation}
Then exact backpropagation gives
\begin{align}
        B_{L-1}^t
        &= (V^t)^\T U^t\odot\sigma'(G_{L-1}^t),\label{eq:topback}\\
        B_i^t
        &=n^{-1/2}(W_{i+1}^t)^\T B_{i+1}^t
          \odot\sigma'(G_i^t),\qquad 1\le i\le L-2 .\label{eq:lowerback}
\end{align}
The exact gradients are
\begin{align}
        \nabla_V\ell(F_n^t,y)&=n^{-1}U^t(H_{L-1}^t)^\T,\label{eq:gradV}\\
        \nabla_{W_1}\ell(F_n^t,y)&=(n\sqrt d)^{-1}B_1^tX^\T,\label{eq:gradW1}\\
        \nabla_{W_i}\ell(F_n^t,y)&=n^{-3/2}B_i^t(H_{i-1}^t)^\T,
        \qquad 2\le i\le L-1.\label{eq:gradW}
\end{align}
Training uses gradient descent with a constant learning rate.  Under $\mu$P, the width-dependent learning rate is
\begin{equation}\label{eq:lr}
        \eta_{V,n}=\eta n,\qquad
        \eta_{W_i,n}=\eta n,
        \qquad 1\le i\le L-1,
\end{equation}
where the constant $\eta$ does not depend on the width.  Therefore the gradient descent iterates are exactly
\begin{align}
        V^{t+1}&=V^t-\eta U^t(H_{L-1}^t)^\T,\label{eq:updateV}\\
        W_1^{t+1}&=W_1^t-\frac{\eta}{\sqrt d}B_1^tX^\T,\label{eq:updateW1}\\
        W_i^{t+1}&=W_i^t-\frac{\eta}{\sqrt n}
              B_i^t(H_{i-1}^t)^\T,
              \qquad 2\le i\le L-1.\label{eq:updateW}
\end{align}

Equations \eqref{eq:forward1}--\eqref{eq:updateW} give the $\mu$P updates
for an MLP.  We use a reformulation of Yang and Hu's original
MLP $\mu$P rule~\citep[Definition~5.1]{yang2021tensor}.  In abcd notation, the same
rule is stated by Yang and Littwin~\citep[Definition~2.5.1]{yang2023tensor}.

\subsection{Polynomial  representations}
Unrolling \eqref{eq:updateV}--\eqref{eq:updateW},
\begin{align}
        V^t&=V^0-\eta\sum_{r<t}U^r(H_{L-1}^r)^\T,\label{eq:Vunroll}\\
        W_1^t&=W_1^0-\frac{\eta}{\sqrt d}\sum_{r<t}B_1^rX^\T,\label{eq:W1unroll}\\
        W_i^t&=W_i^0-\frac{\eta}{\sqrt n}
            \sum_{r<t}B_i^r(H_{i-1}^r)^\T,
            \qquad 2\le i\le L-1.\label{eq:Wunroll}
\end{align}
 
Substituting \eqref{eq:Vunroll}--\eqref{eq:Wunroll} into the forward pass
\eqref{eq:forward1}--\eqref{eq:output} and the backward pass
\eqref{eq:topback}--\eqref{eq:lowerback} eliminates the trained weights from the trajectory:
for $0\le t\le T$, with empty sums at $t=0$,
\begin{align}
        G_1^t&=d^{-1/2}W_1^0X-\frac{\eta}{d}\sum_{r<t}B_1^r\,X^\T X,\label{eq:subst-G1}\\
        G_i^t&=n^{-1/2}W_i^0H_{i-1}^t
            -\eta\sum_{r<t}B_i^r\,\bigl[n^{-1}(H_{i-1}^r)^\T H_{i-1}^t\bigr],
            \qquad 2\le i\le L-1,\label{eq:subst-G}\\
        F_n^t&=n^{-1}V^0H_{L-1}^t
            -\eta\sum_{r<t}U^r\,\bigl[n^{-1}(H_{L-1}^r)^\T H_{L-1}^t\bigr],\label{eq:subst-F}\\
        B_{L-1}^t&=\Bigl((V^0)^\T U^t
            -\eta\sum_{r<t}H_{L-1}^r\,(U^r)^\T U^t\Bigr)
            \odot\sigma'(G_{L-1}^t),\label{eq:subst-Btop}\\
        B_i^t&=\Bigl(n^{-1/2}(W_{i+1}^0)^\T B_{i+1}^t
            -\eta\sum_{r<t}H_i^r\,\bigl[n^{-1}(B_{i+1}^r)^\T B_{i+1}^t\bigr]\Bigr)
            \odot\sigma'(G_i^t),
            \qquad 1\le i\le L-2,\label{eq:subst-B}
\end{align}
together with $H_i^t=\sigma(G_i^t)$ and $U^t=\nabla_F\ell(F_n^t,y)$.   

\begin{proposition}[The trajectory as an $\eta$-free split program]\label{prop:eta-poly}
There exist a finite split $\NETSOR^{\top+}$ program $\Pi_n^0=\pi_1\mid\pi_2$ over the Gaussian setup
of Definition~\ref{def:gaussian-setup}, whose command list does not involve $\eta$, and an integer
$D $ such that, for every $n$, realization of \eqref{eq:init},
  $\eta\in\R$,   $0\le t\le T$, and every $1\le i\le L-1$:
\begin{enumerate} 
\item each column $x$ of $G_i^t$, $H_i^t$, $B_i^t$ has the form
\begin{equation}\label{eq:eta-poly-vector}
        x=\sum_{k=0}^{D}\eta^{k}\sum_{a}c_{k,a}\,\xi^{a},
\end{equation}
a finite sum with vectors $\xi^{a}$ of the Gaussian phase $\pi_1$ and scalars
$c_{k,a}$ of $\Pi_n^0$;
\item every entry of $F_n^t$ and of $U^t$, and the loss $\ell(F_n^t,y)$, has the form
$\sum_{k=0}^{D}\eta^{k}c_k$ with scalars $c_k$ of $\Pi_n^0$.
\end{enumerate}
\end{proposition}

\begin{proof}
Within each time $t$, order the variables as
\begin{equation}\label{eq:training-order}
        G_1^t,H_1^t,\ldots,G_{L-1}^t,H_{L-1}^t,\
        F_n^t,\ U^t,\
        B_{L-1}^t,\ldots,B_1^t,\ \ell(F_n^t,y),
\end{equation}
time $t$ after time $t-1$: every right-hand side uses only
strictly earlier variables.  Call a vector  \emph{represented} if it has the form
\eqref{eq:eta-poly-vector}, and define represented scalars analogously.

Let $\pi_1$ contain the rows of $W_1^0$, the columns of $V^0$, and the basis arrays $\xi^a$
that appear in the induction below.  These arrays are obtained from the initialization rows by coordinatewise polynomials and MatMul commands involving
$W_2^0,\ldots,W_{L-1}^0$ and their transposes.  In particular,
$d^{-1/2}W_1^0X$ is a coordinatewise linear function of the rows of $W_1^0$.  Let $\pi_2$
contain the empirical inner products of the basis arrays and the polynomial
combinations of these inner products that appear in the induction.  Thus $\pi_1$ contains every MatMul command and no scalar coefficient.  Both
blocks are finite because $L,T,d,m,q$ and all polynomial degrees are fixed.

For represented $x=\sum_k\eta^k\sum_ac_{k,a}\xi^a$, $y=\sum_k\eta^k\sum_bc'_{k,b}\psi^b$,
$\theta=\sum_k\eta^kc_k$, and $2\le i\le L-1$,
\begin{align}
        \theta\,x&=\sum_{k,k'}\eta^{k+k'}\sum_{a}c_{k}c_{k',a}\,\xi^a,
        \label{eq:cl-scalar}\\
        n^{-1/2}W_i^0x&=\sum_{k}\eta^{k}\sum_{a}c_{k,a}\,\bigl(n^{-1/2}W_i^0\xi^a\bigr),
        \label{eq:cl-matmul}\\
        x\odot y&=\sum_{k,k'}\eta^{k+k'}\sum_{a,b}c_{k,a}c'_{k',b}\;\xi^a\odot\psi^b,
        \label{eq:cl-odot}\\
        n^{-1}x^\T y&=\sum_{k,k'}\eta^{k+k'}\sum_{a,b}c_{k,a}c'_{k',b}
        \,n^{-1}(\xi^a)^\T\psi^b,
        \label{eq:cl-moment}
\end{align}
and the right-hand sides are represented.

For $t=0$, the construction above and the same closure operations show that
$G_i^0$, $H_i^0$, $F_n^0$, $U^0$, $B_i^0$ and $\ell(F_n^0,y)$ are represented.  Since represented
variables are closed under \eqref{eq:cl-scalar}--\eqref{eq:cl-moment}, induction in the order
\eqref{eq:training-order} gives the result.
\end{proof}
From  Proposition \ref{prop:eta-poly},
\begin{equation}\label{eq:eta-poly-output}
        F_n^t=\sum_{k=0}^{D}\eta^{k}F_n^{t,(k)},
        \qquad
        \ell(F_n^t,y)=\sum_{k=0}^{D}\eta^{k}\cL_n^{t,(k)} .
\end{equation}The coefficients are scalars of $\Pi_n^0$.

As the nonlinearities of $\Pi_n^0$ are polynomials, Theorem~\ref{thm:scalar-clt} applies to these coefficients
and gives the loss CLT~\eqref{eq:loss-clt-poly} of Appendix~\ref{app:mlp}.
\begin{remark}[Beyond polynomial activations]\label{rem:smooth-activations}
Theorem~\ref{thm:scalar-clt} does not use polynomial nonlinearities: it holds for every split program whose nonlinearities satisfy Assumption~\ref{ass:tp-main}, as tanh does. A polynomial activation and loss are needed only in Proposition~\ref{prop:eta-poly}, to recast GD training as a split program. After the first update, the inputs of the matrix multiplications depend on scalars such as the loss derivative $U^t$, and only for polynomials can these scalar factors be pulled out exactly, as in the proof of Proposition~\ref{prop:eta-poly}. For an activation and a loss that are smooth with all derivatives polynomially bounded, so that Assumption~\ref{ass:tp-main} also holds for the enlarged program below, GD training can still be recast as a split program through a linear approximation. Let a MatMul act on $x=\varphi(g;\Theta_n)$, where $g$ collects the G-vars of the split program built so far and $\Theta_n$ all earlier scalars, including the coefficients of earlier linearizations, with deterministic limit $\mathring\Theta$ and $\Theta_n-\mathring\Theta=O_{\mathbb P}(n^{-1/2})$ (by induction over the commands; see also \citep[Theorem~2.6.10]{yang2023tensor}). A first-order Taylor expansion in the scalar arguments gives
\[
n^{-1/2}Wx=n^{-1/2}W\varphi(g;\mathring\Theta)+\sum_j(\Theta_{n,j}-\mathring\Theta_j)\,n^{-1/2}W\partial_{\Theta_j}\varphi(g;\mathring\Theta)+n^{-1/2}Wr .
\]
The first two terms are matrix multiplications of vectors that contain no scalar variable, i.e., G-vars of a split program, combined with scalar coefficients in the scalar phase. The last term is negligible. The remainder $r$ has Euclidean norm $O_{\mathbb P}(\sqrt n\,\|\Theta_n-\mathring\Theta\|^2)=O_{\mathbb P}(n^{-1/2})$, whereas the vectors of the program have norm of order $\sqrt n$. An error of this size stays of this size, up to a factor $n^{\epsilon}$ for any fixed $\epsilon>0$, under later MatMul and Nonlin commands, because $\|n^{-1/2}W\|_{\op}=O_{\mathbb P}(1)$ and the nonlinearities have polynomially bounded derivatives. A Moment is an average over $n$ coordinates, so an error of norm $\delta$ in a vector changes it by $O_{\mathbb P}(n^{-1/2}\delta)$. Dropping $r$ therefore changes every scalar by $O_{\mathbb P}(n^{-1+\epsilon})=o_{\mathbb P}(n^{-1/2})$, below the scale of the CLT. By induction over the commands, every scalar of the training program equals a scalar of a split program up to $o_{\mathbb P}(n^{-1/2})$, and Theorem~\ref{thm:scalar-clt} then gives the CLT of the loss at any fixed learning rate. The same holds jointly for finitely many learning rates and for the derivatives of the loss in $\eta$, which are scalars of programs of the same form.

Theorem~\ref{thm:polynomial-mlp-clt-main} contains two further statements, and these are where the polynomial structure is used. Since $\cL_n(\eta)$ is a polynomial in $\eta$ with finitely many random coefficients, the convergence is automatically uniform in $\eta$; and since $s^2(\eta)$ is a polynomial that is positive at $\eta=0$, it vanishes at only finitely many learning rates. For a general smooth activation, uniformity in $\eta$ requires in addition a bound on the $\eta$-derivative of $\sqrt n(\cL_n-\cL_\infty)$ that holds simultaneously for all learning rates in the interval, and $s(\eta)>0$ becomes an assumption on the learning rate at hand, as in Corollary~\ref{cor:mlp-rates}. We do not carry out this extension in full: it would make the proof longer, and the polynomial case already gives the conclusions of Section~\ref{sec:tp}. The tanh experiment of Figure~\ref{fig:tp} illustrates this extension.
\end{remark}
\subsection{Nondegeneracy of the loss CLT}\label{sec:loss-clt}

We show that conditions~(i)--(iii) of Theorem~\ref{thm:polynomial-mlp-clt-main} give $s_t^2(0)>0$
for every $t\le T$.

\begin{proposition}[Layer-\(L\) initialization covariance]\label{prop:init-layerL-full-rank}
At time $t=0$, suppose $\sigma_V^2>0$ and $K_{L-1}^{0,0}:=\lim_{n\to\infty}n^{-1}(H_{L-1}^0)^\top H_{L-1}^0\succ0$.
Then $F_n^0\to0$ in probability and
\begin{equation}\label{eq:init-output-clt}
        \sqrt n\,\operatorname{vec}_{\rm r}(F_n^0)
        \Rightarrow\cN(0,\Sigma_0),
\end{equation}
where $\operatorname{vec}_{\rm r}$ denotes row-stacking and
\begin{equation}\label{eq:init-layerL-full-cov}
        \Sigma_0
        =\sigma_V^2\,(I_q\otimes K_{L-1}^{0,0})\succ0.
\end{equation}
\end{proposition}

\begin{proof}
Conditionally on $H_{L-1}^0$, the columns $v_j^0\in\R^q$ of $V^0$ satisfy
\begin{equation}\label{eq:init-layerL-row-law}
        v_j^0\stackrel{\mathrm{ind}}{\sim}\cN(0,\sigma_V^2I_q),
        \qquad
        v_j^0\perp H_{L-1}^0.
\end{equation}
Thus
\[
        n\,\Cov\{\operatorname{vec}_{\rm r}(F_n^0)\mid H_{L-1}^0\}
        =\sigma_V^2\,I_q\otimes K_{L-1,n}^{0,0},
        \qquad
        K_{L-1,n}^{0,0}:=n^{-1}(H_{L-1}^0)^\top H_{L-1}^0 .
\]
Conditional on $H_{L-1}^0$,
$\sqrt n\,\operatorname{vec}_{\rm r}(F_n^0)$ is exactly Gaussian with mean zero.  Since $K_{L-1,n}^{0,0}\to K_{L-1}^{0,0}$ in probability, conditional
characteristic functions converge to that of
$\cN(0,\sigma_V^2(I_q\otimes K_{L-1}^{0,0}))$, proving
\eqref{eq:init-output-clt}.  Hence $F_n^0\to0$ in probability.  Positive definiteness follows from
$\sigma_V^2>0$ and $K_{L-1}^{0,0}\succ0$.
\end{proof}

Now fix $t\le T$.  At $\eta=0$ there is no training, so $\cL_n^t(0)=\ell(F_n^0,y)$, and
$\cL_\infty^t(0)=\ell(0,y)$ by continuity.  By \eqref{eq:init-output-clt} and the delta method,
\[
        \sqrt n\,\bigl\{\ell(F_n^0,y)-\ell(0,y)\bigr\}
        \Rightarrow\cN\bigl(0,\ g_0^\T\Sigma_0g_0\bigr),
        \qquad
        g_0:=\operatorname{vec}_{\rm r}\bigl(\nabla_F\ell(0,y)\bigr).
\]
Uniqueness of the weak limit and \eqref{eq:loss-clt-poly} at $\eta=0$ give
$s_t^2(0)=g_0^\T\Sigma_0g_0$, positive since $\Sigma_0\succ0$ (Proposition
\ref{prop:init-layerL-full-rank}) and $g_0\ne0$ by condition~(iii).

\subsection{Finite-width minimizer and loss rates at finite time}\label{sec:fast-lr-transfer}

Fix $t\le T$ and a compact learning-rate interval $\mathcal E\subset\R$.  For each
realization of the Gaussian initialization, define
\begin{equation}\label{eq:finite-loss-curves}
        \cL_n^t(\eta):=\ell(F_n^t(\eta),y),
        \qquad
        \cL_\infty^t(\eta)
        :=\sum_{k=0}^{D}\eta^k\mathring\cL^{t,(k)} .
\end{equation}
By \eqref{eq:eta-poly-output},
\begin{equation}\label{eq:finite-loss-polynomial}
        \cL_n^t(\eta)
        =\sum_{k=0}^{D}\eta^k\cL_n^{t,(k)},
\end{equation}
so $\cL_n^t$ and $\cL_\infty^t$ are polynomials of degree at most $D$, where
$D$ does not depend on $n$.  Let
\begin{equation}\label{eq:finite-loss-optimizers}
        \eta_n^\star\in\operatorname*{arg\,min}_{\eta\in\mathcal E}
        \cL_n^t(\eta),
        \qquad
        \eta_\infty^\star\in\operatorname*{arg\,min}_{\eta\in\mathcal E}
        \cL_\infty^t(\eta),
\end{equation}
and define
\begin{equation}\label{eq:finite-transfer-gaps}
        a_n:=\left|\cL_n^t(\eta_n^\star)
        -\cL_\infty^t(\eta_\infty^\star)\right|,
        \qquad
        b_n:=|\eta_n^\star-\eta_\infty^\star|.
\end{equation}

Theorem~\ref{thm:scalar-clt} gives the joint convergence of the finitely many
coefficients in \eqref{eq:finite-loss-polynomial}.  Since $\mathcal E$ is compact,
it follows directly that
\begin{equation}\label{eq:finite-loss-uniform-rate}
        \sup_{\eta\in\mathcal E}
        \left|\cL_n^t(\eta)-\cL_\infty^t(\eta)\right|
        =O_{\mathbb P}(n^{-1/2}).
\end{equation}
In particular, $\cL_n^t$ converges uniformly in probability to
$\cL_\infty^t$ on $\mathcal E$.

As in Theorem~\ref{thm:polynomial-mlp-rates-main}, the limiting loss $\cL_\infty^t$ has a unique minimizer
$\eta_\infty^\star\in\operatorname{int}(\mathcal E)$.  Let $p\ge2$ be the smallest integer such that
\begin{equation}\label{eq:finite-order}
        \frac{d^p}{d\eta^p}\cL_\infty^t(\eta_\infty^\star)\ne0.
\end{equation}
Since $\eta_\infty^\star$ is an interior minimizer, $p$ is even and the derivative
in \eqref{eq:finite-order} is positive.

On a closed neighborhood of $\eta_\infty^\star$ contained in $\mathcal E_\star$, the supremum of $|\cL_n^t-\cL_\infty^t|$ lies between
$|\cL_n^t(\eta_\infty^\star)-\cL_\infty^t(\eta_\infty^\star)|$ and the supremum $r_n$ in Theorem~\ref{thm:polynomial-mlp-rates-main}.  By the assumption on $r_n$, the two bounds are of the same order.  So the supremum on the smaller neighborhood satisfies the same assumption and is of the order of $r_n$.  We may therefore shrink $\mathcal E_\star$ to a small interval.  For all sufficiently small $\delta>0$, there is a
fixed closed interval
\begin{equation}\label{eq:local-interval}
        \mathcal E_\star
        :=[\eta_\infty^\star-\delta,\eta_\infty^\star+\delta]
        \subset\operatorname{int}(\mathcal E)
\end{equation}
and a constant $c>1$ such that for every $\eta\in\mathcal E_\star$,
\begin{align}
        c^{-1}|\eta-\eta_\infty^\star|^p
        &\le \cL_\infty^t(\eta)-\cL_\infty^t(\eta_\infty^\star)
        \le c|\eta-\eta_\infty^\star|^p,
        \label{eq:finite-order-growth}\\
        \left|\frac{d}{d\eta}\cL_\infty^t(\eta)\right|
        &\ge c^{-1}|\eta-\eta_\infty^\star|^{p-1}.
        \label{eq:finite-order-derivative}
\end{align}

Write
 $
        r_n:=\sup_{\eta\in\mathcal E_\star}
        \left|\cL_n^t(\eta)-\cL_\infty^t(\eta)\right|.
 $
By \eqref{eq:finite-loss-uniform-rate},
$
        r_n=O_{\mathbb P}(n^{-1/2}),
        r_n\xrightarrow{\mathbb P}0.
 $

\begin{proof}[Proof of Theorem~\ref{thm:polynomial-mlp-rates-main}]
The uniform convergence in \eqref{eq:finite-loss-uniform-rate} and the uniqueness
of $\eta_\infty^\star$ first imply
$\eta_n^\star\to\eta_\infty^\star$ in probability.  

Let
$
        \Delta_n(\eta):=\cL_n^t(\eta)-\cL_\infty^t(\eta).
$
The polynomial $\Delta_n$ has degree at most $D$.  Markov's inequality for
  polynomials \cite[Theorem 1.1]{pierzchala2016markov} on the fixed interval $\mathcal E_\star$ gives, after increasing
$c$ if necessary,
\begin{equation}\label{eq:fluctuation-derivative-bound}
        \sup_{\eta\in\mathcal E_\star}|\Delta_n'(\eta)|
        \le c r_n.
\end{equation}
Since $\eta_n^\star$ is an interior minimizer with probability tending to one,
\[
        0
        =\frac{d}{d\eta}\cL_n^t(\eta_n^\star)
        =\frac{d}{d\eta}\cL_\infty^t(\eta_n^\star)
        +\Delta_n'(\eta_n^\star).
\]
Together with \eqref{eq:finite-order-derivative} and
\eqref{eq:fluctuation-derivative-bound}, this gives
 $
        b_n^{p-1}\le c r_n
$
with probability tending to one, proving the bound on $b_n$ in~\eqref{eq:main-optimal-loss-rate}.

Next by the
optimality of $\eta_n^\star$,
\[
        \cL_n^t(\eta_\infty^\star)-\cL_n^t(\eta_n^\star)\ge0.
\]
Using $\cL_n^t=\cL_\infty^t+\Delta_n$ and the optimality of
$\eta_\infty^\star$ for $\cL_\infty^t$,
\begin{align}
        0
        &\le \cL_n^t(\eta_\infty^\star)-\cL_n^t(\eta_n^\star)\notag\\
        &\le
        |\Delta_n(\eta_\infty^\star)-\Delta_n(\eta_n^\star)|\notag\\
        &\le c r_n b_n
        =O_{\mathbb P}\bigl(r_n^{p/(p-1)}\bigr).
        \label{eq:retuning-bound}
\end{align}
Since $r_n\to0$ in probability,
\begin{equation}\label{eq:retuning-small}
        \cL_n^t(\eta_\infty^\star)-\cL_n^t(\eta_n^\star)
        =o_{\mathbb P}(r_n).
\end{equation}

The optimal losses satisfy the exact decomposition
\begin{align}
        \cL_n^t(\eta_n^\star)-\cL_\infty^t(\eta_\infty^\star)
        &=
        \Delta_n(\eta_\infty^\star)
        -\bigl\{\cL_n^t(\eta_\infty^\star)
        -\cL_n^t(\eta_n^\star)\bigr\}.
        \label{eq:optimal-gap-decomposition}
\end{align}
The first term has magnitude at most $r_n$, while the
assumption on $r_n$ gives the matching lower bound with arbitrarily high
probability.  The second term is $o_{\mathbb P}(r_n)$ by
\eqref{eq:retuning-small}.  Hence
 $
        a_n\asymp_{\mathbb P}r_n,
$
which proves the claim on $a_n$ in~\eqref{eq:main-optimal-loss-rate}.
\eqref{eq:retuning-bound} then gives the bound on
$\cL_n^t(\eta_\infty^\star)-\cL_n^t(\eta_n^\star)$ in~\eqref{eq:main-population-excess-rate}.

\eqref{eq:finite-order-growth} and the bound on $b_n$ give
\[
        0\le
        \cL_\infty^t(\eta_n^\star)-\cL_\infty^t(\eta_\infty^\star)
        \le c b_n^p
        =O_{\mathbb P}\bigl(r_n^{p/(p-1)}\bigr),
\]
which proves the bound on $\cL_\infty^t(\eta_n^\star)-\cL_\infty^t(\eta_\infty^\star)$ in~\eqref{eq:main-population-excess-rate}.  Finally,
$a_n\asymp_{\mathbb P}r_n$ and the bound on $b_n$ give
\[
        \frac{b_n}{a_n^{1/p}}
        =O_{\mathbb P}\!\left(r_n^{1/(p-1)-1/p}\right)
        =o_{\mathbb P}(1),
\]
which proves $b_n=o_{\mathbb P}(a_n^{1/p})$.
\end{proof}

%% file: sketched_lr_proof_roadmap.tex
\section{Loss and learning-rate asymptotics for sketched linear regression}

\subsection{Main ideas in the GD proofs for sketched linear regression}
\label{app:slr-proof-sketch}

Appendix~\ref{app:slr-exact-gd} derives the identity $L_{n,T}(\eta)=L_T(A_n,\eta)$ in~\eqref{eq:gd-loss}, so the loss and its derivatives in $\eta$ are polynomials in $A_n$. We expand them around $\Sigma$ at a fixed horizon (Appendix~\ref{app:fixed-horizon}) and get the fluctuations of both the optimal loss and the optimal learning rate by the standard CLT.

Growing horizons (Appendix~\ref{app:sharp-growing}) create the main difficulty as they may inflate the effects of finite width behaviors. As $\eta_{\infty,T}$ approaches the stability edge $2$ (Proposition~\ref{thm:slr-population-edge} and Appendix~\ref{app:population-learning-rate}), the contribution of the largest eigenvalue $\widehat\lambda_{n,1}=1+O_{\mathbb P}(n^{-1/2})$ of $A_n$ is no longer negligible. Near the stability edge, a change of order $n^{-1/2}$ in $\widehat\lambda_{n,1}$ changes the factor $(1-\eta\widehat\lambda_{n,1})^{2T}$ of this contribution by a relative amount of order $T/\sqrt n$. The condition $T^2/n\to0$ of Theorem~\ref{thm:growing-fast-transfer-main} comes from this, and the exponent $2$ cannot be lowered (Appendix~\ref{app:quadratic-horizon-sharpness}).

For the other eigenvalues, we write the loss as a contour integral of the resolvent of $A_n$ and expand this resolvent at $\Sigma$. Most of the work is about controlling this expansion. The contour passes at distance of order $1/T$ from the eigenvalues of $\Sigma$ near zero (Figure~\ref{fig:contour}). Hence the resolvent of $\Sigma$ has norm up to order $T$ on the contour, and a direct expansion in $A_n-\Sigma$ would need $T/\sqrt n\to0$, which is not enough for the analysis at compute-optimal horizon. However, multiplied by $(\Sigma+T^{-1}I)^{1/2}$ on both sides, we find that the resolvent of $\Sigma$ stays bounded on the contour, so we expand in $(\Sigma+T^{-1}I)^{-1/2}(A_n-\Sigma)(\Sigma+T^{-1}I)^{-1/2}$ instead. This operator is the error of a sample covariance of $n$ Gaussian vectors with covariance $\Sigma(\Sigma+T^{-1}I)^{-1}$,  and the norm of this error is at most of order $(T^{1/\alpha}/n)^{1/2}$. So the expansion converges when $T^{1/\alpha}/n\to0$. The linear terms of this expansion and of the contribution of $\widehat\lambda_{n,1}$ give the fluctuation $Z_{n,T}$. For $\rho>1$, the expectation of the quadratic term gives the bias $n^{-1}B_T(\eta_{\infty,T})$.

Appendix~\ref{app:prescribed-horizon-proofs} compares transfer with direct tuning through the polynomial rates of their excess losses. At the learning rate selected by a grid search, the expansions above split the excess loss into the increase of the infinite-width loss at this learning rate, the fluctuation and the finite-width bias (Lemma~\ref{lem:native-loss-expansion}). The increase is of order $T^{1-\rho}$ times the squared distance to the infinite-width optimal learning rate when this distance is much smaller than $1/T$, and of order $T^{-\rho}$ times the distance when the selected learning rate is lower by much more than $1/T$ (Lemma~\ref{lem:native-population-geometry}).

Transfer runs its grid search at a smaller width, so it can afford a finer grid and still train the larger model with most of the budget. The excess loss of transfer then depends mostly on how far the learning rate selected by the smaller model lies from the infinite-width optimal learning rate at the horizon of the larger model.
\begin{itemize}
\item Under joint width-horizon scaling, the contribution of the largest eigenvalue keeps the learning rate selected by the smaller model at least a multiple of $(\log T_n)/T_n$ below $2$ for every grid, while the infinite-width optimal learning rate at the longer horizon $T_m$ is much closer to $2$ (Lemma~\ref{lem:native-learning-rate-comparison}). The two learning rates differ by much more than $1/T_m$, so the increase is linear, at least of order $T_m^{-\rho}(\log T_n)/T_n$. Direct tuning instead selects the learning rate at the horizon of the model it trains. A grid finer than $1/T_k$ at width $k$ then makes the increase quadratic but leaves less of the budget for the width, and the best spacing balances this increase with the fluctuation. The lower bound on $\rho$ in Proposition~\ref{prop:native-horizon-transfer-main} is where the optimal polynomial rates of transfer and direct tuning are equal (Lemma~\ref{lem:native-rate-separation-range}).
\item Under common horizon scaling, both models have the same horizon and hence the same infinite-width optimal learning rate. A coarse grid then selects the same point $2-G_n^{-1}$ at both widths, about one spacing below this optimal learning rate (Lemma~\ref{lem:coarse-grid-penultimate}). Transfer thus loses nothing by searching at the smaller width and keeps both the finer grid and the larger width.  The lower bounds on $\rho$ in Theorem~\ref{thm:fast-transfer-common} let the smaller width of transfer stay above $T^2$, as Theorem~\ref{thm:growing-fast-transfer-main} requires, while its grid is still finer than that of direct tuning.
\end{itemize}
In both scalings, the range of $\rho$ with rate separation ends at $1/\gamma+s$, where the finite-width bias of the larger model, of order $m^{-1}T^{-s}$ at its horizon $T\asymp m^\gamma$, reaches the order of the infinite-width loss $T^{-\rho}$. For $\rho\ge1/\gamma+s$, no learning rate removes this bias, direct tuning with the coarsest grid $\{1,2\}$   can use a width of the same order as $m$ and already has the rate of transfer (Lemma~\ref{lem:native-rate-separation-range}).

Compute-optimal horizons can be of order $n^\alpha$, where we do not work with the expansion above. Appendix~\ref{app:compute-optimal-scaling} then finds the limit of the rescaled optimal loss through the resolvent of $n^\alpha W_n\Sigma W_n^\top$ and minimizes the loss under the budget (Proposition~\ref{prop:compute-optimal-allocation} and Corollaries~\ref{cor:compute-optimal-scaling-low}\nobreakdash--\ref{cor:compute-optimal-scaling-high}).  Appendix~\ref{app:compute-optimal-transfer} compares transfer with direct tuning under compute-optimal scaling (Theorem~\ref{thm:compute-optimal-transfer} and Proposition~\ref{prop:compute-long-transfer-failure}).

%% file: sketched_lr_full_proofs.tex
\subsection{Notation and the exact gradient-descent identity}
\label{app:slr-exact-gd}

We use the model and notation of Section~\ref{sec:slr} and Appendix~\ref{app:slr-details}.
For $u,v\in\cH$, the rank-one operator $u\otimes v$ acts by
$(u\otimes v)h=u\langle v,h\rangle$.  We write $\|B\|_{\op}$ and
$\|B\|_F$ for the operator and Frobenius norms.  For a Hilbert--Schmidt
operator $B$ on $\cH$, $\|B\|_F^2=\operatorname{tr}(B^*B)$.  When the width
and the horizon grow together, we let $n\to\infty$ and write $T=T_n$.  We use
the standard meanings of $O_{\mathbb P}$, $o_{\mathbb P}$ and
$\Theta_{\mathbb P}$, and deterministic comparisons use $O$, $o$, $\Theta$,
$\lesssim$, $\ll$ and $\asymp$.  The constants $c,C>0$ do not depend on the
width, the horizon or the sketch, and their values may change from line to
line.  Throughout the appendix, $E_n:=A_n-\Sigma$.  In the proofs, bounds on random quantities hold with probability tending to one unless stated otherwise.

\paragraph{The loss of the sketched model.}
Let $\theta\in\mathbb R^n$.  Conditional on $W_n$, the prediction
$f_n(x;\theta)=\langle W_nx,\theta\rangle$ is the $L^2$ limit of
$\sum_{j\le N}\langle W_ne_j,\theta\rangle\langle x,e_j\rangle$, which exists
because $\sum_j\lambda_j\|W_ne_j\|^2<\infty$ almost surely.  In particular,
$W_n\Sigma^{1/2}$ is Hilbert--Schmidt, and $\Sigma^{1/2}W_n^\top$ denotes its
adjoint.  Since the response $y$ is the $L^2$ limit
in~\eqref{eq:generalized-response-main} and
$\E\{\langle x,e_i\rangle\langle x,e_j\rangle\}=\lambda_j\mathbf 1_{\{i=j\}}$,
\begin{equation*}
 \frac12\E\{(y-f_n(x;\theta))^2\mid W_n\}
 =\frac12\sum_{j\ge1}
   \{b_j-\sqrt{\lambda_j}\langle W_ne_j,\theta\rangle\}^2
 =\frac12\|\Sigma^{1/2}W_n^\top\theta-b\|^2.
\end{equation*}
With the independent $\cN(0,\Sigma)$ vectors
\begin{equation*}
 z_i:=\sqrt n\,\Sigma^{1/2}(W_n)_{i,:}^\top,
 \qquad i\le n,
\end{equation*}
we have $\Sigma^{1/2}W_n^\top\theta=n^{-1/2}\sum_i\theta_iz_i$, so the right-hand
side is the loss $L_n(\theta)$ in~\eqref{eq:slr-population-loss}, and
\begin{equation*}
 A_n=\Sigma^{1/2}W_n^\top W_n\Sigma^{1/2}=\frac1n\sum_{i=1}^nz_i\otimes z_i .
\end{equation*}

\paragraph{Gradient descent.}
The gradient of the loss is
$\nabla L_n(\theta)=W_n\Sigma^{1/2}(\Sigma^{1/2}W_n^\top\theta-b)$.
Multiplying the update $\theta_{t+1}=\theta_t-\eta\nabla L_n(\theta_t)$ by
$\Sigma^{1/2}W_n^\top$, we obtain
\begin{equation*}
 b-\Sigma^{1/2}W_n^\top\theta_{t+1}
 =(I-\eta A_n)(b-\Sigma^{1/2}W_n^\top\theta_t).
\end{equation*}
Since $\theta_0=0$, the residual after $T$ steps is $-(I-\eta A_n)^Tb$, and
\begin{equation*}
 L_{n,T}(\eta)=L_n(\theta_T)=\frac12\langle b,(I-\eta A_n)^{2T}b\rangle.
\end{equation*}
The same calculation with $\Sigma$ in place of $A_n$ gives
$L_{\infty,T}(\eta)=\frac12\langle b,(I-\eta\Sigma)^{2T}b\rangle$.  This
proves~\eqref{eq:gd-loss}.

\subsection{Technical lemmas}
\label{app:slr-basic-bounds}

This subsection collects results used in several later subsections and may
be skipped on a first reading.

\subsubsection{The sample covariance}

\begin{lemma}\label{lem:sample-covariance-basic}
We have
\begin{equation}\label{eq:eq1_sample-covariance-basic}
  \E\norm{E_n}_F^2
  =O(n^{-1}),
\end{equation}
and hence
\begin{equation}\label{eq:eq2_sample-covariance-basic}
  \norm{E_n}_{\op}=O_{\mathbb P}(n^{-1/2}).
\end{equation}
\end{lemma}

\begin{proof}
The $z_i$ are independent, so
\begin{equation*}
 \E\|E_n\|_F^2
 =\frac1n\E\|z_1\otimes z_1-\Sigma\|_F^2
 \le\frac1n\E\|z_1\|^4,
\end{equation*}
and $\E\|z_1\|^4<\infty$.  As $\|E_n\|_{\op}\le\|E_n\|_F$, Markov's
inequality proves~\eqref{eq:eq2_sample-covariance-basic}.
\end{proof}

The loss is a polynomial in $A_n$, so its linear term in $E_n$ is a
linear statistic $\tr(E_nQ)$ for a bounded self-adjoint operator $Q$
(Lemma~\ref{lem:fixed-derivative-uniform} below).  We need the covariance of
these statistics, their normal approximation, and a bound that is uniform over
a family of operators indexed by the learning rate.  The covariance and the
normal approximation also hold conditionally on $Q$ when $Q$ is random and independent of $A_n$, as
when $Q$ depends on a learning rate selected with an independent sketch.

\begin{lemma}\label{lem:sample-covariance-linear-statistics}
For bounded self-adjoint $Q,Q'$,
\begin{equation}
 \operatorname{Cov}\{\tr(E_nQ),\tr(E_nQ')\}
 =\frac2n\tr(\Sigma Q\Sigma Q').
 \label{eq:sample-covariance-linear-covariance}
\end{equation}
Whenever $\Sigma^{1/2}Q\Sigma^{1/2}\ne0$,
\begin{equation}\label{eq:gaussian-quadratic-berry-esseen}
 \sup_{x\in\mathbb R}
 \left|\mathbb P\left\{
 \frac{\tr(E_nQ)}{\sqrt{2/n}\|\Sigma^{1/2}Q\Sigma^{1/2}\|_F}\le x
 \right\}-\Phi(x)\right|\le \frac C{\sqrt n},
\end{equation}
where $C$ is an absolute constant.
  Finally, for every continuously differentiable deterministic family
of self-adjoint operators $(Q_\eta)_{\eta\in[1,2]}$,
\begin{equation}\label{eq:sample-covariance-uniform-linear-functional}
 \E\sup_{\eta\in[1,2]}|\tr(E_nQ_\eta)|
 \le \sqrt{\frac2n}\left\{
 \|\Sigma^{1/2}Q_1\Sigma^{1/2}\|_F+
 \int_1^2\|\Sigma^{1/2}(\partial_\eta Q_\eta)\Sigma^{1/2}\|_F\,d\eta
 \right\}.
\end{equation}
\end{lemma}

\begin{proof}
Set
$\xi_i(Q)=\langle z_i,Qz_i\rangle-\tr(\Sigma Q)$, so that
$\tr(E_nQ)=n^{-1}\sum_{i\le n}\xi_i(Q)$ with independent centered summands.
Isserlis' formula~\citep{isserlis1918formula} for $z_i\sim\cN(0,\Sigma)$ gives
$\E\{\xi_i(Q)\xi_i(Q')\}=2\tr(\Sigma Q\Sigma Q')$, which
proves~\eqref{eq:sample-covariance-linear-covariance}. We also have $\E|\xi_1(Q)|^4\le C\|\Sigma^{1/2}Q\Sigma^{1/2}\|_F^4$ for an
absolute constant $C$, so H\"older's inequality gives
$\E|\xi_1(Q)|^3\le C\|\Sigma^{1/2}Q\Sigma^{1/2}\|_F^3$.  The Berry--Esseen theorem
proves~\eqref{eq:gaussian-quadratic-berry-esseen}.  

For the last bound, write
$\tr(E_nQ_\eta)=\tr(E_nQ_1)+\int_1^\eta\tr(E_n\partial_uQ_u)\,du$.  Hence
\begin{equation*}
 \sup_{\eta\in[1,2]}|\tr(E_nQ_\eta)|
 \le|\tr(E_nQ_1)|+\int_1^2|\tr(E_n\partial_uQ_u)|\,du.
\end{equation*}
The bound $\E|\tr(E_nQ)|\le\sqrt{2/n}\,\|\Sigma^{1/2}Q\Sigma^{1/2}\|_F$
holds for every bounded self-adjoint $Q$
by~\eqref{eq:sample-covariance-linear-covariance}, so taking expectations and
using Tonelli's theorem gives~\eqref{eq:sample-covariance-uniform-linear-functional}.
\end{proof}

\subsubsection{Loss bounds for a fixed-width sketch}

In the rest of this subsection, Assumption~\ref{assump:source-capacity}
holds.  We bound the loss of the width-$k$ model from below for every
parameter and from above at the learning rate $1$, and we count the small
eigenvalues of the $k\times k$ matrix
\begin{equation*}
 W_k\Sigma W_k^\top=\sum_{j\ge1}\lambda_j(W_ke_j)(W_ke_j)^\top,
\end{equation*}
whose nonzero eigenvalues are those of
$A_k=\Sigma^{1/2}W_k^\top W_k\Sigma^{1/2}$.  These bounds hold for every
horizon and are used from Appendix~\ref{app:quadratic-horizon-sharpness}
on, where the horizon may be too long for the expansions of
Appendix~\ref{app:sharp-growing}.  Since every gradient-descent iterate is a
parameter $\theta\in\mathbb R^k$, a lower bound for
$\inf_\theta\frac12\|\Sigma^{1/2}W_k^\top\theta-b\|^2$ bounds $L_{k,T}(\eta)$
from below for every $\eta$ and $T$.

\begin{lemma}\label{lem:rank-loss-lower-bound}
As $k\to\infty$, with probability tending to one,
\begin{equation}\label{eq:rank-loss-lower-bound}
 \inf_{\theta\in\mathbb R^k}\frac12
 \|\Sigma^{1/2}W_k^\top\theta-b\|^2
 \ge ck^{-\alpha}\sum_{j\le2k}j^{\alpha-\beta}
 \ge
 \begin{cases}
  ck^{-\alpha\rho},&0<\rho<1,\\
  ck^{-\alpha}\log k,&\rho=1,\\
  ck^{-\alpha},&\rho>1.
 \end{cases}
\end{equation}
For every fixed positive integer $k$,
\begin{equation}\label{eq:fixed-width-positive-residual}
 \inf_{\theta\in\mathbb R^k}\frac12
 \|\Sigma^{1/2}W_k^\top\theta-b\|^2>0
 \qquad\text{almost surely}.
\end{equation}
Consequently, for every fixed $K$,
\begin{equation}\label{eq:fixed-width-uniform-residual}
 \max_{1\le k\le K}
 \mathbb P\!\left\{\inf_{\theta\in\mathbb R^k}
 \frac12\|\Sigma^{1/2}W_k^\top\theta-b\|^2\le\varepsilon\right\}
 \longrightarrow0
 \qquad(\varepsilon\downarrow0).
\end{equation}
\end{lemma}

\begin{proof}
Keep only the first $2k$ coordinates of the residual.  Since
$b_j=\sqrt{\lambda_j}w^\star_j$ and $\lambda_j\ge\lambda_{2k}$ for $j\le2k$,
\begin{equation*}
 \|\Sigma^{1/2}W_k^\top\theta-b\|^2
 \ge\sum_{j\le2k}\lambda_j\{\langle W_ke_j,\theta\rangle-w^\star_j\}^2
 \ge\lambda_{2k}\sum_{j\le2k}\{\langle W_ke_j,\theta\rangle-w^\star_j\}^2.
\end{equation*}
The vectors
$(\langle W_ke_j,\theta\rangle)_{j\le2k}$, $\theta\in\mathbb R^k$, form the
column space of the $2k\times k$ Gaussian matrix with rows
$(W_ke_j)^\top$, which is a uniformly distributed $k$-dimensional subspace
of $\mathbb R^{2k}$.  The squared distance from the fixed vector
$w^\star_{1:2k}$ to this subspace, divided by $\|w^\star_{1:2k}\|^2$,
therefore has the $\mathrm{Beta}(k/2,k/2)$ law~\citep{frankl1990some}, with mean $1/2$ and variance
$O(k^{-1})$.  By Chebyshev's inequality, it is at least $1/4$ with
probability tending to one.  Since
$\|w^\star_{1:2k}\|^2=\sum_{j\le2k}j^{\alpha-\beta}$ and
$\lambda_{2k}=(2k)^{-\alpha}$, this proves the first inequality
in~\eqref{eq:rank-loss-lower-bound}, and integral comparison gives the second.

For fixed $k$, keep the first $k+1$ coordinates.  The $(k+1)\times k$ matrix
with rows $\sqrt{\lambda_j}(W_ke_j)^\top$, $j\le k+1$, has a Gaussian law
with a density, so its column space almost surely does not contain the
fixed nonzero vector $b_{1:k+1}$.  This
proves~\eqref{eq:fixed-width-positive-residual},
and~\eqref{eq:fixed-width-uniform-residual} follows because the maximum is
over finitely many $k$.
\end{proof}

For the upper bounds, we fit the first coordinates of a vector exactly
using the first columns of the sketch.  For $p\le k$, let $X_p$ be the
$p\times k$ matrix with rows $(W_ke_j)^\top$, $j\le p$.  For a deterministic
$v\in\cH$ with $S_v:=\sum_jv_j^2/\lambda_j<\infty$, define
\begin{equation*}
 \theta_v:=X_p^\top(X_pX_p^\top)^{-1}(v_j/\sqrt{\lambda_j})_{j\le p}
\end{equation*}
whenever $X_pX_p^\top$ is invertible.

\begin{lemma}\label{lem:compute-coordinate-approximation}
There is a fixed $\kappa\in(0,1)$ such that as $k\to\infty$,
$X_pX_p^\top\succeq I_p/2$ with probability tending to one, both for
$p=\lfloor\kappa k\rfloor$ and for every fixed $p$.  On this event,
$\|\theta_v\|^2\le2S_v$, and the first $p$ coordinates of
$\Sigma^{1/2}W_k^\top\theta_v$ equal $v_1,\ldots,v_p$.  Conditional on
$W_ke_1,\ldots,W_ke_p$, the remaining coordinates
$\sqrt{\lambda_j}\langle W_ke_j,\theta_v\rangle$, $j>p$, are independent,
with laws $\cN(0,\lambda_j\|\theta_v\|^2/k)$.  For $p=\lfloor\kappa k\rfloor$,
moreover,
\begin{equation}\label{eq:compute-deterministic-vector-approximation}
 \E\!\left[\|\Sigma^{1/2}W_k^\top\theta_v-v\|^2
 \mid W_ke_1,\ldots,W_ke_p\right]
 \le Ck^{-\alpha}S_v.
\end{equation}
\end{lemma}

\begin{proof}
The matrix $\sqrt k\,X_p^\top$ has independent standard Gaussian entries, so
the claim on $X_pX_p^\top$ follows from
Vershynin~\citep[Theorem~4.6.1]{vershynin2026high}.  On the event
$X_pX_p^\top\succeq I_p/2$, we have
$X_p\theta_v=(v_j/\sqrt{\lambda_j})_{j\le p}$ and
$\|\theta_v\|^2\le2\sum_{j\le p}v_j^2/\lambda_j\le2S_v$.  The columns $W_ke_j$,
$j>p$, are independent of $\theta_v$ and $\cN(0,k^{-1}I_k)$, which gives the
conditional law.  For $p=\lfloor\kappa k\rfloor$, the conditional mean is
\begin{equation*}
 \sum_{j>p}\left(\frac{\lambda_j\|\theta_v\|^2}k+v_j^2\right)
 \le\frac{2S_v}k\sum_{j>p}\lambda_j+\lambda_{p+1}S_v
 \le Ck^{-\alpha}S_v.\qedhere
\end{equation*}
\end{proof}

\begin{lemma}\label{lem:compute-stable-long-horizon}
If $k,T\to\infty$, then
\begin{equation}\label{eq:compute-stable-loss-vanishes}
 L_{k,T}(1)\longrightarrow0
 \quad\text{in probability}.
\end{equation}
\end{lemma}

\begin{proof}
Suppose $\|A_k\|_{\op}\le3/2$, an event whose probability tends to one by
Lemma~\ref{lem:sample-covariance-basic}.  Then $\|I-A_k\|_{\op}\le1$, and the
eigenvalues of $W_k\Sigma W_k^\top$ lie in $[0,3/2]$.  For every
$\theta\in\mathbb R^k$, split
$b=(b-\Sigma^{1/2}W_k^\top\theta)+\Sigma^{1/2}W_k^\top\theta$.  The identity
$(I-A_k)^T\Sigma^{1/2}W_k^\top\theta
=\Sigma^{1/2}W_k^\top(I-W_k\Sigma W_k^\top)^T\theta$ gives
\begin{equation*}
 L_{k,T}(1)=\frac12\|(I-A_k)^Tb\|^2
 \le\|b-\Sigma^{1/2}W_k^\top\theta\|^2
 +\sup_{0\le x\le3/2}x(1-x)^{2T}\,\|\theta\|^2
 \le\|b-\Sigma^{1/2}W_k^\top\theta\|^2+\frac CT\|\theta\|^2,
\end{equation*}
since the supremum is $O(T^{-1})$ on $[0,1]$ and $O(4^{-T})$ on $[1,3/2]$.

Fix $J$ and apply
Lemma~\ref{lem:compute-coordinate-approximation} with $p=J$ and
$v=\sum_{j\le J}b_je_j$.  Then
$\|\theta_v\|^2\le2S_v$ and
$\|b-\Sigma^{1/2}W_k^\top\theta_v\|^2
\le2\sum_{j>J}b_j^2+2\sum_{j>J}\lambda_j\langle W_ke_j,\theta_v\rangle^2$,
where the last sum has conditional mean at most $CS_v/k$.  Hence
$L_{k,T}(1)\le2\sum_{j>J}b_j^2+o_{\mathbb P}(1)$ as $k,T\to\infty$, and
letting $J\to\infty$ proves the claim, because $\sum_jb_j^2<\infty$.
\end{proof}

\begin{lemma}\label{lem:compute-small-dual-eigenvalues}
There are constants $c,C>0$ such that
\begin{equation}\label{eq:compute-many-small-dual-eigenvalues}
 \mathbb P\!\left\{
 \operatorname{rank}\mathbf1_{[0,Ck^{-\alpha}]}
 (W_k\Sigma W_k^\top)\ge ck
 \right\}\longrightarrow1.
\end{equation}
\end{lemma}

\begin{proof}
By the min--max principle, it suffices to show that with probability tending
to one, the quadratic form of $k^\alpha W_k\Sigma W_k^\top$ is at most a
constant on a subspace of $\mathbb R^k$ of dimension at least $k/2-1$.  Let
$p=\lfloor k/4\rfloor$ and split
\begin{equation*}
 k^\alpha W_k\Sigma W_k^\top
 =\sum_{j\le p}\left(\frac kj\right)^\alpha(W_ke_j)(W_ke_j)^\top
 +\sum_{j>p}\left(\frac kj\right)^\alpha(W_ke_j)(W_ke_j)^\top.
\end{equation*}
The first sum has rank at most $k/4$.  The second sum has trace
$\sum_{j>p}(k/j)^\alpha\|W_ke_j\|^2$.  Since
$\E\|W_ke_j\|^2=1$ and $\operatorname{Var}\|W_ke_j\|^2=2/k$, this trace has
mean $\sum_{j>p}(k/j)^\alpha=O(k)$ and variance
$\frac2k\sum_{j>p}(k/j)^{2\alpha}=O(1)$.  Thus this trace is at most $C_0k$ with
probability tending to one, and then at most $k/4$ eigenvalues of the second
sum exceed $4C_0$.  The null space of the first sum and the span of the
eigenvectors of the second sum with eigenvalues at most $4C_0$ intersect in a
subspace of dimension at least $k/2-1$.  On this subspace, the quadratic form
of $k^\alpha W_k\Sigma W_k^\top$ is at most $4C_0$.
\end{proof}

\subsubsection{Power-law tail sums}

\begin{lemma}\label{lem:Wu}
Let $u>1$, and fix a compact interval in $(0,2]$.  There exist constants
$c,C>0$, depending only on $u$, $\alpha$ and the interval, such
that for every integer $t\ge0$ and every $\eta$ in the interval,
\begin{equation*}
 c\,(t+1)^{-(u-1)/\alpha}
 \le\sum_{j\ge2}j^{-u}(1-\eta j^{-\alpha})^t
 \le C(t+1)^{-(u-1)/\alpha}.
\end{equation*}
The upper bound also holds with $e^{-\eta tj^{-\alpha}}$ in place of
$(1-\eta j^{-\alpha})^t$.  Moreover, as $t\to\infty$, uniformly for $\eta$ in the interval,
\begin{equation}\label{eq:power-law-sum-equivalent}
 \sum_{j\ge2}j^{-u}(1-\eta j^{-\alpha})^t
 \sim
 \frac{\Gamma((u-1)/\alpha)}
 {\alpha(\eta t)^{(u-1)/\alpha}}.
\end{equation}
\end{lemma}

\begin{proof}
For $j\ge2$ and $\eta$ in the interval, $0<\eta j^{-\alpha}\le2^{1-\alpha}<1$,
so $0<(1-\eta j^{-\alpha})^t\le e^{-t\eta j^{-\alpha}}$.  To
prove~\eqref{eq:power-law-sum-equivalent}, let $t\ge1$ and
$a=(\eta t)^{1/\alpha}$.  Then $a^{u-1}$ times the sum is the Riemann sum
\begin{equation*}
 \frac1a\sum_{j\ge2}
 \left(\frac{j}{a}\right)^{-u}
 \left\{1-\frac{(j/a)^{-\alpha}}t\right\}^{t}
\end{equation*}
over the points $x=j/a$, whose mesh $1/a$ tends to zero uniformly for $\eta$
in the interval.  Its summands are at most $x^{-u}e^{-x^{-\alpha}}$, which
is integrable on $(0,\infty)$, increasing near $0$ and decreasing near
$\infty$, and they converge to this bound uniformly for $x$ in compact
subsets of $(0,\infty)$ as $t\to\infty$.  Splitting the sum at $x=\delta$
and $x=M$, bounding the two outer parts by integrals of the monotone bound,
and letting $\delta\downarrow0$ and $M\to\infty$, we find that the Riemann
sums converge uniformly to
\begin{equation*}
 \int_0^\infty x^{-u}e^{-x^{-\alpha}}\,dx
 =\frac1\alpha\Gamma\left(\frac{u-1}{\alpha}\right),
\end{equation*}
which is~\eqref{eq:power-law-sum-equivalent}.  The two-sided bounds follow
for all large $t$.  For each of the finitely many remaining $t$, the sum
lies between its term $j=2$, which is at least $2^{-u}(1-2^{1-\alpha})^t$,
and $\sum_{j\ge2}j^{-u}$.  Finally, $e^{-x}\le1-x/2$ for $0\le x\le1$, so
$e^{-\eta tj^{-\alpha}}\le(1-\eta j^{-\alpha}/2)^t$, and the upper bound with
$e^{-\eta tj^{-\alpha}}$ is the upper bound for the interval scaled by
$\frac12$.
\end{proof}

\subsection{Fixed-horizon finite-width fluctuations}\label{app:fixed-horizon}

Theorem~\ref{thm:fixed-horizon-transfer} appeared in our earlier workshop
paper~\citep{wen2026fast}, and we include its proof for completeness.
Throughout this subsection, $T$ is fixed, and $\eta_{n,T}$ and $\eta_{\infty,T}$ minimize
$L_{n,T}$ and $L_{\infty,T}$ over $\eta\ge0$.  We first linearize the loss
and its derivative in $A$ at $\Sigma$, then locate $\eta_{n,T}$ as the zero of
the derivative, and finally compare the losses.

\paragraph{The first-order condition.}
With $F_T$ as in Appendix~\ref{app:slr-details}, set
\begin{equation*}
  F_{n,T}(\eta):=F_T(A_n,\eta),
  \qquad
  F_{\infty,T}(\eta):=F_T(\Sigma,\eta),
\end{equation*}
so that $L_{n,T}'=-TF_{n,T}$ and $L_{\infty,T}'=-TF_{\infty,T}$.  For
$A\in\{A_n,\Sigma\}$,
\begin{equation*}
 \partial_\eta^2L_T(A,\eta)=T(2T-1)\|A(I-\eta A)^{T-1}b\|^2.
\end{equation*}
This polynomial in $\eta$ is nonnegative and not identically zero, because
$Ab\ne0$ for $\Sigma$ and almost surely for $A_n$.  Hence $L_T(A,\cdot)$ is
strictly convex and $F_T(A,\cdot)$ is strictly decreasing, from
$F_T(A,0)=\langle b,Ab\rangle>0$ to $-\infty$, so the minimizers
$\eta_{n,T}$ and $\eta_{\infty,T}$ of $L_{n,T}$ and $L_{\infty,T}$ over
$\eta\ge0$ are the unique zeros of $F_{n,T}$ and $F_{\infty,T}$.

\paragraph{Linearization.}
Define
\begin{equation*}
 f_\eta(x)=\tfrac12(1-\eta x)^{2T},
 \qquad
 g_\eta(x)=x(1-\eta x)^{2T-1},
\end{equation*}
so that $L_T(A,\eta)=\langle b,f_\eta(A)b\rangle$ and
$F_T(A,\eta)=\langle b,g_\eta(A)b\rangle$.  We compute the derivatives of
these functions of $A$ at $\Sigma$ in the eigenbasis $(e_j)$ of $\Sigma$.  For a self-adjoint Hilbert--Schmidt operator $E$, the derivative of
$A\mapsto A^m$ at $\Sigma$ in the direction $E$ is
$\sum_{q=0}^{m-1}\Sigma^qE\Sigma^{m-1-q}$, so the derivative of
$A\mapsto\langle b,A^mb\rangle$ is
\begin{equation*}
 \sum_{i,j\ge1}\langle e_i,Ee_j\rangle\,b_ib_j
 \sum_{q=0}^{m-1}\lambda_i^q\lambda_j^{m-1-q},
\end{equation*}
and the inner sum equals $(\lambda_i^m-\lambda_j^m)/(\lambda_i-\lambda_j)$
if $\lambda_i\ne\lambda_j$ and $m\lambda_i^{m-1}$ if $\lambda_i=\lambda_j$.
By linearity, for every polynomial $h$, the derivative of
$A\mapsto\langle b,h(A)b\rangle$ at $\Sigma$ in the direction $E$ is
$\sum_{i,j}\langle e_i,Ee_j\rangle\,b_ib_j\{h(\lambda_i)-h(\lambda_j)\}/(\lambda_i-\lambda_j)$,
where the quotient is replaced by $h'(\lambda_i)$ if $\lambda_i=\lambda_j$.  We
let $M_T$ and $N_{T,\eta}$ be the operators with these entries for
$h=f_{\eta_{\infty,T}}$ and $h=g_\eta$:
\begin{align}
 \langle e_i,M_Te_j\rangle
 &=b_ib_j\,\frac{f_{\eta_{\infty,T}}(\lambda_i)-f_{\eta_{\infty,T}}(\lambda_j)}
  {\lambda_i-\lambda_j},
 \label{eq:loss-derivative-kernel}\\
 \langle e_i,N_{T,\eta}e_j\rangle
 &=b_ib_j\,\frac{g_\eta(\lambda_i)-g_\eta(\lambda_j)}{\lambda_i-\lambda_j}.
 \label{eq:derivative-kernel-fixed}
\end{align}
The quotients are symmetric in $i$ and $j$ and bounded by the maximum of
$|h'|$ on $[0,1]$, so both operators are self-adjoint and Hilbert--Schmidt.
For every self-adjoint Hilbert--Schmidt operator $E$,
\begin{equation*}
 D_A F_T(\Sigma,\eta)[E]=\tr(EN_{T,\eta}),
 \qquad
 D_A L_T(\Sigma,\eta_{\infty,T})[E]=\tr(EM_T).
\end{equation*}

\begin{lemma}\label{lem:fixed-derivative-uniform}
For every fixed $T$ and $R<\infty$, uniformly for $|\eta|\le R$,
\begin{equation}\label{eq:fixed-linearization}
 L_T(A_n,\eta)-L_T(\Sigma,\eta)
 =D_AL_T(\Sigma,\eta)[E_n]+O_{\mathbb P}(n^{-1}),
\end{equation}
and the same holds with $F_T$ or $\partial_\eta F_T$ in place of $L_T$.  In
particular,
\begin{equation*}
 \sup_{|\eta|\le R}\bigl\{|F_{n,T}(\eta)-F_{\infty,T}(\eta)|
 +|F'_{n,T}(\eta)-F'_{\infty,T}(\eta)|\bigr\}
 =O_{\mathbb P}(n^{-1/2}).
\end{equation*}
\end{lemma}

\begin{proof}
For fixed $T$ and $|\eta|\le R$, the three functions are linear
combinations, with uniformly bounded coefficients, of
$\langle b,A^mb\rangle$ for $m\le2T$.  Every term of
\begin{equation*}
  (\Sigma+E_n)^m-\Sigma^m
  -\sum_{q=0}^{m-1}\Sigma^qE_n\Sigma^{m-1-q}
\end{equation*}
contains at least two factors $E_n$, so on the event $\|E_n\|_{\op}\le1$,
and because $\|\Sigma\|_{\op}=1$, this operator has norm at most
$2^m\|E_n\|_{\op}^2$, which is $O_{\mathbb P}(n^{-1})$ by
Lemma~\ref{lem:sample-covariance-basic}.  This
proves~\eqref{eq:fixed-linearization} and its analogues.  The linear terms
are $O(\|E_n\|_{\op})=O_{\mathbb P}(n^{-1/2})$ uniformly for $|\eta|\le R$,
and the uniform bound follows.
\end{proof}

\begin{proof}[Proof of Theorem~\ref{thm:fixed-horizon-transfer}]
This is the delta method for the zero of $F_{n,T}$.  Since $F_{\infty,T}$
is strictly decreasing with zero $\eta_{\infty,T}$, for every small fixed
$\varepsilon>0$ it is positive at $\eta_{\infty,T}-\varepsilon$ and negative
at $\eta_{\infty,T}+\varepsilon$, and by
Lemma~\ref{lem:fixed-derivative-uniform} so is $F_{n,T}$ with probability
tending to one.  Then $\eta_{n,T}$ lies between these two points, so
$\eta_{n,T}\to\eta_{\infty,T}$ in probability, and the mean-value theorem
gives
\begin{equation}\label{eq:fixed-root-mvt-detailed}
  0=F_{n,T}(\eta_{n,T})
  =F_{n,T}(\eta_{\infty,T})
   +F_{n,T}'(\widetilde\eta_{n,T})(\eta_{n,T}-\eta_{\infty,T})
\end{equation}
for some $\widetilde\eta_{n,T}$ between the two learning rates.  Here
\begin{equation*}
  F_{\infty,T}'(\eta_{\infty,T})
  =-(2T-1)\sum_{j\ge1}\lambda_j^2b_j^2(1-\eta_{\infty,T}\lambda_j)^{2T-2}<0,
\end{equation*}
because by the assumption on $b$ we have $b_j\ne0$ for two
indices $j$ with distinct $\lambda_j$, and at most one of these has
$1-\eta_{\infty,T}\lambda_j=0$.  By
Lemma~\ref{lem:fixed-derivative-uniform} and continuity,
$F'_{n,T}(\widetilde\eta_{n,T})\to F'_{\infty,T}(\eta_{\infty,T})$ in
probability and
$F_{n,T}(\eta_{\infty,T})=\tr(E_nN_{T,\eta_{\infty,T}})+O_{\mathbb P}(n^{-1})
=O_{\mathbb P}(n^{-1/2})$,
so~\eqref{eq:fixed-root-mvt-detailed} yields
\begin{equation*}
 \eta_{n,T}-\eta_{\infty,T}
 =-\frac{\tr(E_nN_{T,\eta_{\infty,T}})}{F'_{\infty,T}(\eta_{\infty,T})}
 +o_{\mathbb P}(n^{-1/2}).
\end{equation*}
For the loss, $L_{n,T}'(\eta_{n,T})=0$ and $L_{n,T}''=-TF_{n,T}'$ is
$O_{\mathbb P}(1)$ uniformly near $\eta_{\infty,T}$, so Taylor's theorem
gives $0\le L_{n,T}(\eta_{\infty,T})-L_{n,T}(\eta_{n,T})
=O_{\mathbb P}(n^{-1})$, and with~\eqref{eq:fixed-linearization} at
$\eta_{\infty,T}$,
\begin{equation*}
 L_{n,T}(\eta_{n,T})-L_{\infty,T}(\eta_{\infty,T})
 =\tr(E_nM_T)+O_{\mathbb P}(n^{-1}).
\end{equation*}
The leading terms of both expansions are linear statistics $\tr(E_nQ)$, that is, averages of
independent centered terms with covariances given
by~\eqref{eq:sample-covariance-linear-covariance}.  The two-dimensional
central limit theorem therefore yields~\eqref{eq:fixed-joint-clt-main}, where
$(G_{\eta,T},G_{L,T})$ is the centered Gaussian vector with
$\operatorname{Var}G_{L,T}=2\|\Sigma^{1/2}M_T\Sigma^{1/2}\|_F^2$ and
\begin{equation*}
 \operatorname{Var}G_{\eta,T}
 =\frac{2\|\Sigma^{1/2}N_{T,\eta_{\infty,T}}\Sigma^{1/2}\|_F^2}{F'_{\infty,T}(\eta_{\infty,T})^2},
 \qquad
 \operatorname{Cov}(G_{\eta,T},G_{L,T})
 =-\frac{2\tr(\Sigma N_{T,\eta_{\infty,T}}\Sigma M_T)}{F'_{\infty,T}(\eta_{\infty,T})}.
\end{equation*}

We now show that the two variances are positive, or equivalently that the
operators $\Sigma^{1/2}M_T\Sigma^{1/2}$ and
$\Sigma^{1/2}N_{T,\eta_{\infty,T}}\Sigma^{1/2}$ are nonzero.  The $j$th
diagonal entry of $\Sigma^{1/2}Q\Sigma^{1/2}$ is
$\lambda_j\langle e_j,Qe_j\rangle$, with $\lambda_j>0$, and
by~\eqref{eq:loss-derivative-kernel}
and~\eqref{eq:derivative-kernel-fixed} at $i=j$,
\begin{align*}
 \langle e_j,M_Te_j\rangle
 &=-T\eta_{\infty,T}(1-\eta_{\infty,T}\lambda_j)^{2T-1}b_j^2,\\
 \langle e_j,N_{T,\eta_{\infty,T}}e_j\rangle
 &=(1-\eta_{\infty,T}\lambda_j)^{2T-2}(1-2T\eta_{\infty,T}\lambda_j)\,b_j^2.
\end{align*}
Both are nonzero when $b_j\ne0$ and $\lambda_j>\eta_{\infty,T}^{-1}$.  To see
that such an index exists, write the first-order condition as
\begin{equation*}
 0=F_{\infty,T}(\eta_{\infty,T})
 =\sum_{j\ge1}\lambda_jb_j^2(1-\eta_{\infty,T}\lambda_j)^{2T-1}.
\end{equation*}
If there were no such index, all summands would be nonnegative, and at
least one would be positive, because $b_j\ne0$ for two indices with
distinct $\lambda_j$, at most one of which has
$\lambda_j=\eta_{\infty,T}^{-1}$; this is impossible.

The rates $\Theta_{\mathbb P}(n^{-1/2})$ of the theorem follow.  Finally, the
curvature $L_{\infty,T}''(\eta_{\infty,T})=-TF'_{\infty,T}(\eta_{\infty,T})$
is positive and does not depend on $n$.  Taylor's theorem at
$\eta_{\infty,T}$ and $\eta_{n,T}-\eta_{\infty,T}=O_{\mathbb P}(n^{-1/2})$
give
\begin{equation*}
  L_{\infty,T}(\eta_{n,T})-L_{\infty,T}(\eta_{\infty,T})
  =\frac12L_{\infty,T}''(\eta_{\infty,T})
   (\eta_{n,T}-\eta_{\infty,T})^2+O_{\mathbb P}(n^{-3/2}),
\end{equation*}
which is $\Theta_{\mathbb P}(n^{-1})$.
\end{proof}

\subsection{The infinite-width optimal learning rate}
\label{app:population-learning-rate}

We prove Proposition~\ref{thm:slr-population-edge}.  By
\eqref{eq:gd-loss} and Assumption~\ref{assump:source-capacity},
\begin{equation*}
  L_{\infty,T}(\eta)=\frac12\sum_{j\ge1}j^{-\beta}(1-\eta j^{-\alpha})^{2T},
  \qquad
  F_{\infty,T}(\eta)
  =\sum_{j\ge1}j^{-(\alpha+\beta)}(1-\eta j^{-\alpha})^{2T-1},
\end{equation*}
and
\begin{equation}\label{eq:population-derivative-sum}
 -F_{\infty,T}'(\eta)
 =(2T-1)\sum_{j\ge1}j^{-(2\alpha+\beta)}(1-\eta j^{-\alpha})^{2T-2}.
\end{equation}
The $j=1$ terms are $\frac12(1-\eta)^{2T}$, $(1-\eta)^{2T-1}$ and
$(2T-1)(1-\eta)^{2T-2}$.  On $[1,2]$, the $j=1$ term of $L_{\infty,T}$
increases with $\eta$, whereas the other terms decrease.  By
Appendix~\ref{app:fixed-horizon}, $F_{\infty,T}$ is strictly decreasing.

\begin{lemma}[Asymptotics of $\eta_{\infty,T}$]\label{lem:eta-infty}
For every $T\ge1$, $F_{\infty,T}(1)>0>F_{\infty,T}(2)$.  Hence the
minimizer $\eta_{\infty,T}$ of $L_{\infty,T}$ over $[1,2]$ is the unique zero
of $F_{\infty,T}$, lies in $(1,2)$, and also minimizes $L_{\infty,T}$ over
$\eta\ge0$.  As $T\to\infty$,
\begin{equation}\label{eq:eta-asymp}
  \eta_{\infty,T}
  =2-\frac{(\rho+1)\log T+O(1)}{2T}.
\end{equation}
\end{lemma}

\begin{proof}
At $\eta=1$, the $j=1$ term of $F_{\infty,T}$ vanishes and the others are
positive.  At $\eta=2$, the $j=1$ term is $-1$, while $\alpha+\beta>2$ and
$|1-2j^{-\alpha}|<1$ give
\begin{equation*}
  \sum_{j\ge2}j^{-(\alpha+\beta)}|1-2j^{-\alpha}|^{2T-1}
  < \sum_{j\ge2}j^{-2}<1.
\end{equation*}
So $F_{\infty,T}(1)>0>F_{\infty,T}(2)$.  As $F_{\infty,T}$ is strictly
decreasing and $L_{\infty,T}'=-TF_{\infty,T}$, its unique zero lies in
$(1,2)$ and minimizes $L_{\infty,T}$ over $\eta\ge0$, hence over $[1,2]$.
At the zero, the $j=1$ term equals $-(\eta_{\infty,T}-1)^{2T-1}$, so
\begin{equation*}
  (\eta_{\infty,T}-1)^{2T-1}
  =\sum_{j\ge2}j^{-(\alpha+\beta)}(1-\eta_{\infty,T}j^{-\alpha})^{2T-1}.
\end{equation*}
Since $(\alpha+\beta-1)/\alpha=\rho+1$, Lemma~\ref{lem:Wu} on the interval
$[1,2]$ gives
\begin{equation}\label{eq:alpha-power}
  (\eta_{\infty,T}-1)^{2T-1}\asymp T^{-(\rho+1)}.
\end{equation}
Taking logarithms gives
$(2T-1)\log(\eta_{\infty,T}-1)=-(\rho+1)\log T+O(1)$, so
$2-\eta_{\infty,T}=O((\log T)/T)$.  As
$\log(\eta_{\infty,T}-1)=-(2-\eta_{\infty,T})+O((2-\eta_{\infty,T})^2)$ and
$(2T-1)(2-\eta_{\infty,T})^2=O((\log T)^2/T)$, it follows that
$(2T-1)(2-\eta_{\infty,T})=(\rho+1)\log T+O(1)$, which
proves~\eqref{eq:eta-asymp}.
\end{proof}

Near $\eta_{\infty,T}$, the $j=1$ terms and the remaining terms have the
following orders.

\begin{lemma}\label{lem:population-orders}
For every fixed $C_1>0$ and all large $T$, the interval
$|\eta-\eta_{\infty,T}|\le C_1/T$ lies in $(1,2)$, and uniformly on this interval,
\begin{align}
 (\eta-1)^{2T-2}&\asymp T^{-(\rho+1)},&
 \sum_{j\ge2}j^{-(2\alpha+\beta)}
 (1-\eta j^{-\alpha})^{2T-2}&\asymp T^{-(\rho+2)}.
 \label{eq:population-top-tail-derivative}
\end{align}
Moreover,
\begin{align}
 (\eta_{\infty,T}-1)^{2T}&\asymp T^{-(\rho+1)},&
 \sum_{j\ge2}j^{-\beta}
 (1-\eta_{\infty,T}j^{-\alpha})^{2T}&\asymp T^{-\rho}.
 \label{eq:population-top-tail-loss}
\end{align}
Consequently,
\begin{align}
 -F_{\infty,T}'(\eta)&\asymp T^{-\rho}
 \quad\text{uniformly for }|\eta-\eta_{\infty,T}|\le C_1T^{-1},
 \label{eq:population-derivative-near-root}\\
 L_{\infty,T}(\eta_{\infty,T})&\asymp T^{-\rho}.
 \label{eq:population-loss-order}
\end{align}
\end{lemma}

\begin{proof}
By~\eqref{eq:eta-asymp}, the interval lies in $(1,2)$ for large $T$.  In
\eqref{eq:population-top-tail-derivative}
and~\eqref{eq:population-top-tail-loss}, the bounds on $(\eta-1)^{2T-2}$ and $(\eta_{\infty,T}-1)^{2T}$ follow
from~\eqref{eq:alpha-power}, since $\{(\eta-1)/(\eta_{\infty,T}-1)\}^{2T}$
stays between two positive constants on the interval.  The bounds on the two sums
follow from Lemma~\ref{lem:Wu} on the interval $[1,2]$, with $u=2\alpha+\beta$
and $t=2T-2$, and with $u=\beta$ and $t=2T$.  Here $(u-1)/\alpha$ equals
$\rho+2$ and $\rho$, respectively.  By~\eqref{eq:population-derivative-sum}
and~\eqref{eq:population-top-tail-derivative}, the $j=1$ term of
$-F_{\infty,T}'(\eta)$ is of order $T^{-\rho}$ and the sum of the others is
of order $T^{-(\rho+1)}$, which
proves~\eqref{eq:population-derivative-near-root}.
Similarly, \eqref{eq:population-top-tail-loss} shows that the $j=1$ term of
$L_{\infty,T}(\eta_{\infty,T})$ is of order $T^{-(\rho+1)}$ and the others
contribute order $T^{-\rho}$, which
proves~\eqref{eq:population-loss-order}.
\end{proof}

\begin{proof}[Proof of Proposition~\ref{thm:slr-population-edge}]
Lemma~\ref{lem:eta-infty} gives the asymptotics of $\eta_{\infty,T}$,
and $L_{\infty,T}(\eta_{\infty,T})\asymp T^{-\rho}$
is~\eqref{eq:population-loss-order}.  Since
$L_{\infty,T}''=-TF_{\infty,T}'$,
\eqref{eq:population-derivative-near-root} implies
$L_{\infty,T}''(\eta_{\infty,T})\asymp T^{1-\rho}$.
\end{proof}

\subsection{Sharp growing-horizon loss expansion}\label{app:sharp-growing}

We prove Theorem~\ref{thm:growing-fast-transfer-main} in this subsection.  We then find the asymptotics of the optimal loss
when the width is much larger than $T^{1/\alpha}$.

\subsubsection{Largest eigenvalue and resolvent expansion for the remaining spectrum}

\paragraph{The largest eigenvalue.}
Fix $h_0$ with $\lambda_2<h_0<1/2$, and write
\[
 \widehat\lambda_{n,1}:=\|A_n\|_{\op},
 \qquad
 P_n:=\mathbf 1_{\{\widehat\lambda_{n,1}\}}(A_n),
 \qquad
 P:=\mathbf 1_{\{1\}}(\Sigma)=e_1\otimes e_1 .
\]
Since $\|E_n\|_{\op}=O_{\mathbb P}(n^{-1/2})$ by
Lemma~\ref{lem:sample-covariance-basic}, Weyl's inequality~\citep[Section~1.3]{tao2012topics} shows that $\widehat\lambda_{n,1}$ is the only eigenvalue of
$A_n$ above $h_0$ with
probability tending to one.  On this event, $P_n=\mathbf 1_{(h_0,\infty)}(A_n)$ has rank one.  The fixed
population eigengap and the perturbation formulas for a simple eigenvalue and
its eigenprojection~\citep[Section~1.3.4]{tao2012topics} give
\begin{equation}\label{eq:top-eigen-expansion}
 \begin{aligned}
  \widehat\lambda_{n,1}
  &=1+\langle e_1,E_ne_1\rangle+O_{\mathbb P}(n^{-1}),\\
  \langle b,P_nb\rangle
  &=1+2b_1\sum_{j\ge2}
    \frac{b_j\langle e_j,E_ne_1\rangle}{1-\lambda_j}
    +O_{\mathbb P}(n^{-1}).
 \end{aligned}
\end{equation}
Since $\langle e_1,E_ne_1\rangle=\|W_ne_1\|^2-1$ and $n\|W_ne_1\|^2$ has the
$\chi^2_n$ law, it follows that
$\sqrt n(\widehat\lambda_{n,1}-1)\Rightarrow\cN(0,2)$, and in particular
$\widehat\lambda_{n,1}-1=O_{\mathbb P}(n^{-1/2})$.  The next lemma shows that below the
stability edge, the contribution of the largest eigenvalue is exponentially small.

\begin{lemma}\label{lem:top-eigen-below-edge}
Let $k\to\infty$, let $T\ge1$ and $\delta\in(0,1]$ depend on $k$, and suppose
$\widehat\lambda_{k,1}-1=o_{\mathbb P}(\delta)$.  By~\eqref{eq:top-eigen-expansion},
this holds whenever $k^{-1/2}=o(\delta)$.  Then with probability tending to
one, $|1-\eta\widehat\lambda_{k,1}|\le1-\delta/2$ for all
$\eta\in[1,2-\delta]$.  Consequently, the contributions
$\frac12\langle b,P_kb\rangle(1-\eta\widehat\lambda_{k,1})^{2T}$ and
$\langle b,P_kb\rangle\widehat\lambda_{k,1}(1-\eta\widehat\lambda_{k,1})^{2T-1}$
of the largest eigenvalue to $L_{k,T}(\eta)$ and $F_{k,T}(\eta)$ are at most
$Ce^{-T\delta}$ in absolute value on $[1,2-\delta]$, and so are their
infinite-width
counterparts $\frac12(1-\eta)^{2T}$ and $(1-\eta)^{2T-1}$.
\end{lemma}

\begin{proof}
On the event $|\widehat\lambda_{k,1}-1|\le\delta/4$, every
$\eta\in[1,2-\delta]$ satisfies
$-1+\delta/2\le1-(2-\delta)(1+\delta/4)\le1-\eta\widehat\lambda_{k,1}
\le1-\widehat\lambda_{k,1}\le\delta/4$,
so $|1-\eta\widehat\lambda_{k,1}|\le1-\delta/2$; the same holds with
$\widehat\lambda_{k,1}$ replaced by $1$.  The claims follow, because
$(1-\delta/2)^{2T-1}\le Ce^{-T\delta}$,
$\langle b,P_kb\rangle\le\|b\|^2$ and $\widehat\lambda_{k,1}\le2$.
\end{proof}

\paragraph{The remaining eigenvalues.}
We write the contributions of the remaining eigenvalues as contour integrals.
We use the polynomials $f_\eta(z)=\frac12(1-\eta z)^{2T}$ and
$g_\eta(z)=z(1-\eta z)^{2T-1}$ of Appendix~\ref{app:fixed-horizon}, now at
complex arguments, and $\partial_\eta f_\eta=-Tg_\eta$.  On the event that $\widehat\lambda_{n,1}$ is the only eigenvalue of $A_n$
above $h_0$, the losses excluding the largest eigenvalue and their normalized
negative derivatives are
\begin{align*}
 L^{\perp}_{n,T}(\eta)
 &=\langle b,f_\eta(A_n)(I-P_n)b\rangle,
 &L^{\perp}_{\infty,T}(\eta)
 &=\langle b,f_\eta(\Sigma)(I-P)b\rangle,\\
 F^{\perp}_{n,T}(\eta)
 &=\langle b,g_\eta(A_n)(I-P_n)b\rangle,
 &F^{\perp}_{\infty,T}(\eta)
 &=\langle b,g_\eta(\Sigma)(I-P)b\rangle.
\end{align*}
For each $T$, let $\Gamma_T$ be the positively oriented quadrilateral
with slanted sides
\[
 z=x\pm i\varepsilon(x+2T^{-1}),\qquad -T^{-1}\le x\le h_0,
\]
and vertical sides at $-T^{-1}$ and $h_0$, where $\varepsilon>0$ is a
sufficiently small fixed constant.  For $A\in\{\Sigma,A_n\}$, on the event that
$\widehat\lambda_{n,1}$ is the only eigenvalue of $A_n$ above $h_0$,
$\Gamma_T$ encloses exactly the eigenvalues of $A$ below $h_0$.  We work in
the complexified Hilbert space, and let $h\in\{f_\eta,g_\eta\}$.  Expanding
$\langle b,(zI-A)^{-1}b\rangle$ in an eigenbasis of $A$ and applying
Cauchy's integral formula to each eigenvalue $\lambda$, which contributes
$h(\lambda)$ if $\lambda<h_0$ and nothing if $\lambda>h_0$, we obtain
\begin{equation}\label{eq:contour-cauchy}
 \langle b,h(A)\mathbf 1_{[0,h_0)}(A)b\rangle
 =\frac{1}{2\pi i}\int_{\Gamma_T}
 h(z)\langle b,(zI-A)^{-1}b\rangle\,dz .
\end{equation}
With $A=A_n$, this represents $L^\perp_{n,T}$ and $F^\perp_{n,T}$, and with
$A=\Sigma$ it represents $L^\perp_{\infty,T}$ and $F^\perp_{\infty,T}$.
Lemma~\ref{lem:uniform-resolvent-expansion} below expands these integrals
in powers of $E_n$ and writes $L^\perp_{n,T}-L^\perp_{\infty,T}$ and
$F^\perp_{n,T}-F^\perp_{\infty,T}$ as a term linear in $E_n$, a term
quadratic in $E_n$ and a remainder.

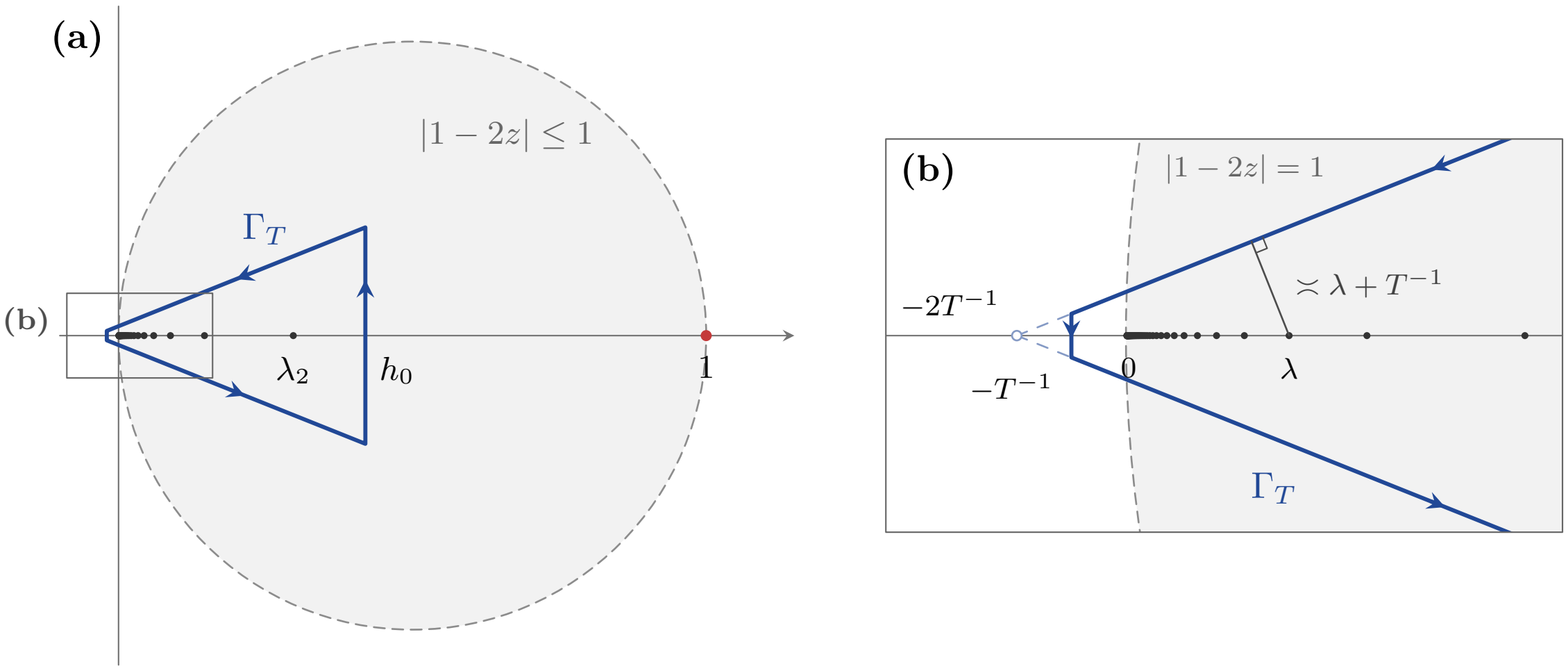
\begin{figure}[t]
\centering
\definecolor{ctrblue}{RGB}{33,72,150}
\definecolor{ctrred}{RGB}{196,58,58}
\begin{tikzpicture}[>=stealth, line cap=round, line join=round]
\pgfmathsetmacro{\ctrEps}{0.4}%
\begin{scope}[x=5.6cm, y=5.6cm]
 \pgfmathsetmacro{\ctrIT}{0.02}%
 \pgfmathsetmacro{\ctrH}{0.42}%
 \pgfmathsetmacro{\ctrYr}{\ctrEps*(\ctrH+2*\ctrIT)}
 \pgfmathsetmacro{\ctrYl}{\ctrEps*\ctrIT}
 \fill[black!5] (0.5,0) circle (0.5);
 \draw[black!45, densely dashed, line width=0.5pt] (0.5,0) circle (0.5);
 \node[black!60, font=\footnotesize] at (0.66,0.34) {$|1-2z|\le1$};
 \draw[black!55, line width=0.4pt, ->] (-0.1,0) -- (1.15,0);
 \draw[black!55, line width=0.4pt] (0,-0.56) -- (0,0.56);
 \draw[ctrblue, line width=1.1pt]
   (-\ctrIT,-\ctrYl) -- (\ctrH,-\ctrYr) -- (\ctrH,\ctrYr) -- (-\ctrIT,\ctrYl) -- cycle;
 \draw[ctrblue, line width=1.1pt, ->]
   (0.2,{-\ctrEps*(0.2+2*\ctrIT)}) -- (0.215,{-\ctrEps*(0.215+2*\ctrIT)});
 \draw[ctrblue, line width=1.1pt, ->] (\ctrH,0.08) -- (\ctrH,0.095);
 \draw[ctrblue, line width=1.1pt, ->]
   (0.215,{\ctrEps*(0.215+2*\ctrIT)}) -- (0.2,{\ctrEps*(0.2+2*\ctrIT)});
 \node[ctrblue, font=\small, anchor=south] at (0.25,{\ctrEps*(0.25+2*\ctrIT)+0.015}) {$\Gamma_T$};
 \foreach \ctrJ in {2,...,60} {
   \pgfmathsetmacro{\ctrL}{\ctrJ^(-1.75)}
   \fill[black!80] (\ctrL,0) circle[radius=0.95pt];
 }
 \fill[ctrred] (1,0) circle[radius=1.5pt];
 \node[font=\footnotesize, anchor=north] at (0.2973,-0.012) {$\lambda_2$};
 \node[font=\footnotesize, anchor=north] at (1,-0.012) {$1$};
 \node[font=\footnotesize, anchor=north west] at (\ctrH,-0.012) {$h_0$};
 \draw[black!60, line width=0.4pt] (-0.088,-0.072) rectangle (0.16,0.072);
 \node[black!70, font=\scriptsize\bfseries, anchor=north east] at (-0.092,0.072) {(b)};
 \node[font=\small\bfseries, anchor=north west] at (-0.14,0.56) {(a)};
\end{scope}
\begin{scope}[shift={(9.6cm,0)}, x=0.52cm, y=0.52cm]
 \pgfmathsetmacro{\ctrT}{50}%
 \begin{scope}
  \clip (-4.4,-3.6) rectangle (8,3.6);
  \fill[black!5] ({\ctrT/2},0) circle ({\ctrT/2});
  \draw[black!45, densely dashed, line width=0.5pt] ({\ctrT/2},0) circle ({\ctrT/2});
  \draw[black!55, line width=0.4pt] (-4.4,0) -- (8,0);
  \draw[ctrblue!55, line width=0.5pt, dashed] (-2,0) -- (-1,\ctrEps);
  \draw[ctrblue!55, line width=0.5pt, dashed] (-2,0) -- (-1,-\ctrEps);
  \draw[ctrblue!55, line width=0.5pt, fill=white] (-2,0) circle[radius=1.3pt];
  \draw[ctrblue, line width=1.1pt]
    (8,{-\ctrEps*10}) -- (-1,-\ctrEps) -- (-1,\ctrEps) -- (8,{\ctrEps*10});
  \draw[ctrblue, line width=1.1pt, ->] (5.6,{-\ctrEps*7.6}) -- (5.85,{-\ctrEps*7.85});
  \draw[ctrblue, line width=1.1pt, ->] (5.85,{\ctrEps*7.85}) -- (5.6,{\ctrEps*7.6});
  \draw[ctrblue, line width=1.1pt, ->] (-1,0.12) -- (-1,-0.05);
  \foreach \ctrJ in {3,...,90} {
    \pgfmathsetmacro{\ctrL}{\ctrT*\ctrJ^(-1.75)}
    \fill[black!80] (\ctrL,0) circle[radius=0.95pt];
  }
  \pgfmathsetmacro{\ctrLa}{\ctrT*5^(-1.75)}
  \pgfmathsetmacro{\ctrN}{sqrt(1+\ctrEps*\ctrEps)}
  \pgfmathsetmacro{\ctrFx}{-2+(\ctrLa+2)/(1+\ctrEps*\ctrEps)}
  \pgfmathsetmacro{\ctrFy}{\ctrEps*(\ctrLa+2)/(1+\ctrEps*\ctrEps)}
  \draw[black!70, line width=0.5pt] (\ctrLa,0) -- (\ctrFx,\ctrFy);
  \draw[black!70, line width=0.4pt]
    ({\ctrFx+0.22*\ctrEps/\ctrN},{\ctrFy-0.22/\ctrN})
    -- ({\ctrFx+0.22*(\ctrEps+1)/\ctrN},{\ctrFy+0.22*(\ctrEps-1)/\ctrN})
    -- ({\ctrFx+0.22/\ctrN},{\ctrFy+0.22*\ctrEps/\ctrN});
 \end{scope}
 \draw[black!60, line width=0.4pt] (-4.4,-3.6) rectangle (8,3.6);
 \node[black!60, font=\scriptsize, anchor=west] at (0.45,3.05) {$|1-2z|=1$};
 \node[ctrblue, font=\small, anchor=north east] at (3.4,-2.25) {$\Gamma_T$};
 \node[font=\scriptsize, anchor=south east] at (-2.05,0.06) {$-2T^{-1}$};
 \node[font=\scriptsize, anchor=north east] at (-1.07,-0.44) {$-T^{-1}$};
 \node[font=\scriptsize, anchor=north] at (0.05,-0.15) {$0$};
 \pgfmathsetmacro{\ctrLa}{\ctrT*5^(-1.75)}
 \node[font=\scriptsize, anchor=north] at (\ctrLa,-0.15) {$\lambda$};
 \node[font=\scriptsize, black!75, anchor=west] at (2.85,0.95) {$\asymp\lambda+T^{-1}$};
 \node[font=\small\bfseries, anchor=north west] at (-4.4,3.6) {(b)};
\end{scope}
\end{tikzpicture}
\caption{The contour $\Gamma_T$.  \textbf{(a)} The dots are the eigenvalues of $\Sigma$.  Those below $h_0$, which accumulate at $0$, lie inside $\Gamma_T$, and the largest one, $1$, lies outside.  In the shaded disk, $|1-\eta z|\le1$ for every $\eta\in[1,2]$.  \textbf{(b)} An enlargement of the box in (a).  The slanted sides lie on the lines through $-2T^{-1}$ with slopes $\pm\varepsilon$, so the distance from an eigenvalue $\lambda$ to $\Gamma_T$ is of order $\lambda+T^{-1}$.}
\label{fig:contour}
\end{figure}

\paragraph{The shape of $\Gamma_T$.}
The integrands $f_\eta$ and $g_\eta$ contain the factor $(1-\eta z)^{2T-1}$.
For all $\eta\in[1,2]$, this factor stays bounded only within distance of
order $T^{-1}$ of the disk $|1-2z|\le1$, which touches the imaginary axis at
$0$.  As the eigenvalue $0$ of $A_n$ lies inside $\Gamma_T$, the contour
crosses the real axis at distance of order $T^{-1}$ to the left of $0$.  The
slanted sides keep the distance from every eigenvalue $\lambda<h_0$ of
$\Sigma$ to $\Gamma_T$ of order $\lambda+T^{-1}$, and the largest eigenvalue
$1$ lies at distance more than $1/2$.  So the resolvent of
$\Sigma$ stays bounded on $\Gamma_T$ after multiplication by
$(\Sigma+T^{-1}I)^{1/2}$ on both sides.  The small slope of these sides keeps
$|1-\eta z|^{2T}$ below $Ce^{-cTx}$ for $x\ge0$
(Lemma~\ref{lem:contour-estimates}).   

\paragraph{Regularization at the scale $T^{-1}$.}
The resolvent $R(z):=(zI-\Sigma)^{-1}$ has norm up to order $T$ on $\Gamma_T$,
because $\Gamma_T$ passes at distance of order $T^{-1}$ from the eigenvalues
of $\Sigma$ near zero.  Since $\|E_n\|_{\op}$ is of order $n^{-1/2}$, the
bound $\|R(z)E_n\|_{\op}\le\|R(z)\|_{\op}\|E_n\|_{\op}$ is small only when
$T/\sqrt n\to0$.  We only assume $T^{1/\alpha}/n\to0$, because the
expansion below is also used when $T/\sqrt n$ does not tend to zero
(Appendices~\ref{app:common-horizon-transfer},
\ref{app:compute-optimal-scaling}, \ref{app:compute-optimal-transfer}
and~\ref{app:sgd-spectral}).
We therefore
measure $E_n$ relative to $\Sigma+T^{-1}I$ and define
\begin{equation}\label{eq:regularized-covariance}
 C_T(z):=(\Sigma+T^{-1}I)^{1/2}R(z)(\Sigma+T^{-1}I)^{1/2},
 \qquad
 E_{k,T}:=(\Sigma+T^{-1}I)^{-1/2}E_k(\Sigma+T^{-1}I)^{-1/2}
\end{equation}
for every integer $k\ge1$.  For $z\in\Gamma_T$,
\begin{equation*}
 zI-A_n
 =(\Sigma+T^{-1}I)^{1/2}\{C_T(z)^{-1}-E_{n,T}\}(\Sigma+T^{-1}I)^{1/2},
\end{equation*}
so the operator $zI-A_n$ is invertible whenever $\|C_T(z)\|_{\op}\|E_{n,T}\|_{\op}<1$, and then
\begin{equation}\label{eq:regularized-neumann-series}
 (\Sigma+T^{-1}I)^{1/2}(zI-A_n)^{-1}(\Sigma+T^{-1}I)^{1/2}
 =\sum_{q\ge0}\{C_T(z)E_{n,T}\}^qC_T(z).
\end{equation}
Let
\begin{equation*}
  d_T
  :=\tr\!\left\{\Sigma(\Sigma+T^{-1}I)^{-1}\right\}
  =\sum_{j\ge1}\frac{\lambda_j}{\lambda_j+T^{-1}}
  =\sum_{j\ge1}\frac1{1+T^{-1}j^\alpha}
\end{equation*}
be the effective dimension.  By integral comparison,
\begin{equation}\label{eq:regularized-scales}
 d_T\asymp T^{1/\alpha}.
\end{equation}
The series~\eqref{eq:regularized-neumann-series} is useful once we know that
$\|C_T(z)\|_{\op}\le C$ on $\Gamma_T$ and that
$\|E_{n,T}\|_{\op}=O_{\mathbb P}(\sqrt{d_T/n})$ when $d_T/n\to0$; these are
the next two lemmas.

\begin{lemma}\label{lem:contour-estimates}
For all large $T$, every $z\in\Gamma_T$ and every $\lambda$ in the spectrum
of $\Sigma$ satisfy $|z-\lambda|\ge c\,(\lambda+T^{-1})$.  Consequently,
$\sup_{z\in\Gamma_T}\|C_T(z)\|_{\op}\le C$.  On the slanted sides, at the
points $z$ with real part $x\ge0$,
\begin{equation*}
 \sup_{\eta\in[1,2]}|f_\eta(z)|\le Ce^{-cTx},
 \qquad
 \sup_{\eta\in[1,2]}|g_\eta(z)|\le C(x+T^{-1})e^{-cTx},
\end{equation*}
and
\begin{equation}\label{eq:contour-envelopes}
  \int_{\Gamma_T}\sup_{\eta\in[1,2]}|f_\eta(z)|\,|dz|\le CT^{-1},
  \qquad
  \int_{\Gamma_T}\sup_{\eta\in[1,2]}|g_\eta(z)|\,|dz|\le CT^{-2}.
\end{equation}
\end{lemma}

\begin{proof}
On a slanted side, write $z=x+iy$, so that
$|y|=\varepsilon(x+2T^{-1})\ge\varepsilon(x+T^{-1})$.  If
$\lambda+T^{-1}\le2(x+T^{-1})$, then
$|z-\lambda|\ge|y|\ge c\,(\lambda+T^{-1})$.  Otherwise
$\lambda>2x+T^{-1}$, and $|z-\lambda|\ge\lambda-x\ge c\,(\lambda+T^{-1})$.  On
the left vertical side, $|z-\lambda|\ge\lambda+T^{-1}$.  The right vertical
side stays a fixed distance from both $[0,\lambda_2]$ and $1$.  This proves
the first claim, and the bound on $C_T(z)$ follows because, by spectral
calculus,
\begin{equation*}
 \|C_T(z)\|_{\op}
 =\sup_{\lambda}
 \frac{\lambda+T^{-1}}{|z-\lambda|},
\end{equation*}
where the supremum is over the spectrum of $\Sigma$.

The bounds on $f_\eta$ and $g_\eta$ are where the small slope and
$h_0<1/2$ enter.  On either slanted side with $x\ge0$, for every
$\eta\in[1,2]$,
\[
 |1-\eta z|^2
 =1-\eta x(2-\eta x)+\eta^2\varepsilon^2(x+2T^{-1})^2
 \le1-x+8\varepsilon^2(h_0x+4T^{-2}),
\]
because $\eta x\le2h_0<1$ implies $\eta x(2-\eta x)\ge x$, and
$(x+2T^{-1})^2\le2h_0x+8T^{-2}$.  If $\varepsilon$ is small enough, the
right-hand side is at most $1-cx+CT^{-2}$.  Since also
$|z|\le C(x+T^{-1})$, the inequality $1+t\le e^t$ yields the bounds on
$f_\eta$ and $g_\eta$, and integrating them over $0\le x\le h_0$ shows that
these parts of $\Gamma_T$ contribute $O(T^{-1})$ for $f_\eta$ and
$O(T^{-2})$ for $g_\eta$.  The slanted parts with $-T^{-1}\le x\le0$ and the
left vertical side have total length $O(T^{-1})$, and on them
$|z|\le CT^{-1}$ and $|1-\eta z|^{2T}\le(1+CT^{-1})^{2T}\le e^{2C}$, so they
contribute the same orders.  On the right vertical side,
$\sup_{\eta\in[1,2]}|1-\eta z|\le1-c$, and its contribution is
$O(e^{-cT})$.
\end{proof}

To bound $\|E_{n,T}\|_{\op}$, we write $E_{n,T}$ as an average of
independent centered terms.  With $z_i$ as in Appendix~\ref{app:slr-exact-gd}, define
\begin{equation}\label{eq:regularized-row-increment}
 a_i:=(\Sigma+T^{-1}I)^{-1/2}z_i,
 \qquad
 Y_i:=a_i\otimes a_i-\Sigma(\Sigma+T^{-1}I)^{-1}.
\end{equation}
Then $E_{n,T}=n^{-1}\sum_{i\le n}Y_i$.  The $a_i$ are independent centered
Gaussian elements with covariance $\Sigma(\Sigma+T^{-1}I)^{-1}$, which has
operator norm at most one and trace $d_T$.

\begin{lemma}\label{lem:regularized-sample-covariance}
If $d_T/n\to0$, then
\begin{equation}\label{eq:regularized-concentration}
  \|E_{n,T}\|_{\op}
  =O_{\mathbb P}\!\left(\sqrt{\frac{d_T}{n}}+\frac{d_T}{n}\right)
  =o_{\mathbb P}(1).
\end{equation}
\end{lemma}

\begin{proof}
Let $P_{\le N}$ project onto the first $N$ eigenvectors of $\Sigma$.  Since
$P_{\le N}a_i$ is Gaussian, the subgaussian constant in
Vershynin~\citep[Theorem~9.2.2]{vershynin2026high} does not depend on $N$.
As $\|P_{\le N}\Sigma(\Sigma+T^{-1}I)^{-1}P_{\le N}\|_{\op}\le1$ and
$\tr\{P_{\le N}\Sigma(\Sigma+T^{-1}I)^{-1}P_{\le N}\}\le d_T$, that theorem gives
\begin{equation}\label{eq:finite-truncation-covariance-bound}
 \E\left\|\frac1n\sum_{i=1}^n
 \left\{P_{\le N}a_i\otimes P_{\le N}a_i
 -P_{\le N}\Sigma(\Sigma+T^{-1}I)^{-1}P_{\le N}\right\}\right\|_{\op}
 \le C\left\{\sqrt{\frac{d_T}{n}}+\frac{d_T}{n}\right\}
\end{equation}
for every $N$.  The covariance of $a_i$ is trace class, so $P_{\le N}a_i\to a_i$
in $L^4(\cH)$, and the projected covariances converge in trace norm.  The
inequality $\|u\otimes u-v\otimes v\|_F\le(\|u\|+\|v\|)\|u-v\|$ then shows
that the random operators in~\eqref{eq:finite-truncation-covariance-bound}
converge to $E_{n,T}$ in $L^1$ operator norm.  Letting $N\to\infty$ and
then applying Markov's inequality and $d_T/n\to0$
proves~\eqref{eq:regularized-concentration}.
\end{proof}

\paragraph{The terms of the expansion.}
Let $u_T:=(\Sigma+T^{-1}I)^{-1/2}b$, so that $b=(\Sigma+T^{-1}I)^{1/2}u_T$.
When $\|C_T(z)\|_{\op}\|E_{n,T}\|_{\op}<1$,
\eqref{eq:regularized-neumann-series} gives
\begin{equation*}
 \langle b,(zI-A_n)^{-1}b\rangle
 =\sum_{q\ge0}\langle u_T,\{C_T(z)E_{n,T}\}^qC_T(z)u_T\rangle,
\end{equation*}
and the terms with $q=0,1,2$ are $\langle b,R(z)b\rangle$,
$\langle b,R(z)E_nR(z)b\rangle$ and $\langle b,R(z)E_nR(z)E_nR(z)b\rangle$.
Substituted into~\eqref{eq:contour-cauchy} with $h=f_\eta$ and $h=g_\eta$,
the term $q=0$ becomes $L^\perp_{\infty,T}(\eta)$ and
$F^\perp_{\infty,T}(\eta)$.

The term $q=1$ is linear in $E_n$.  For
$\eta\in[1,2]$, define the self-adjoint Hilbert--Schmidt operator
$M^\perp_{T,\eta}$ by
\begin{equation}\label{eq:frechet-linear-notation}
 \tr(EM^{\perp}_{T,\eta})
 =\frac1{2\pi i}\int_{\Gamma_T}f_\eta(z)\langle b,R(z)ER(z)b\rangle\,dz
\end{equation}
for every self-adjoint Hilbert--Schmidt operator $E$.  Replacing $f_\eta$ by
$g_\eta=-T^{-1}\partial_\eta f_\eta$ replaces $M^\perp_{T,\eta}$ by
$-T^{-1}\partial_\eta M^\perp_{T,\eta}$.  In the eigenbasis of $\Sigma$, the
integrand for the $(i,j)$ entry has poles at $\lambda_i$ and $\lambda_j$, and
only those inside $\Gamma_T$ contribute.  As $1$ lies outside $\Gamma_T$,
the residue theorem gives
\begin{equation}\label{eq:frechet-derivative-entries}
 \langle e_i,M^\perp_{T,\eta}e_j\rangle=b_ib_j
 \begin{cases}
  0,&i=j=1,\\
  -f_\eta(\lambda_j)/(1-\lambda_j),&i=1,\ j\ge2,\\
  -f_\eta(\lambda_i)/(1-\lambda_i),&j=1,\ i\ge2,\\
  \dfrac{f_\eta(\lambda_i)-f_\eta(\lambda_j)}
        {\lambda_i-\lambda_j},&i,j\ge2,\ i\ne j,\\[7pt]
  f_\eta'(\lambda_i),&i=j\ge2.
 \end{cases}
\end{equation}
The entries in the first row and column come from the variation of the
eigenprojection.  Substituted into~\eqref{eq:contour-cauchy} with $h=f_\eta$
and $h=g_\eta$, the term $q=1$ gives
\[
 Z^\perp_{n,T}(\eta):=\tr(E_nM^\perp_{T,\eta})
 \qquad\text{and}\qquad
 {-T^{-1}\partial_\eta Z^\perp_{n,T}(\eta)}.
\]

The terms with $q\ge2$ are controlled by $\|u_T\|$: the $q$th term is at
most $\|u_T\|^2\|C_T(z)\|_{\op}^{q+1}\|E_{n,T}\|_{\op}^q$ in absolute value.
Since $\lambda_j=j^{-\alpha}$, $b_j^2=j^{-\beta}$ and $\beta=\alpha\rho+1$,
\begin{equation*}
 \|u_T\|^2=\sum_{j\ge1}\frac{b_j^2}{\lambda_j+T^{-1}}
 =\sum_{j\ge1}\frac{j^{\alpha(1-\rho)-1}}{1+T^{-1}j^\alpha},
\end{equation*}
and splitting the sum at $j=T^{1/\alpha}$, we get
\begin{equation}\label{eq:regularized-vector-scale}
 \|u_T\|^2
 \lesssim
 \begin{cases}
  T^{1-\rho},&0<\rho<1,\\
  \log T,&\rho=1,\\
  1,&\rho>1.
 \end{cases}
\end{equation}
For $h\in\{f_\eta,g_\eta\}$ and $k\ge1$, define
\begin{align*}
 Q_{2,h,k}
 &:=\frac{1}{2\pi i}\int_{\Gamma_T}h(z)
 \langle b,R(z)E_k R(z)E_k R(z)b\rangle\,dz,
\end{align*}
and whenever $\sup_{z\in\Gamma_T}\|C_T(z)\|_{\op}\|E_{k,T}\|_{\op}<1$,
\begin{align*}
 \mathcal R_{3,h,k}
 &:=\frac{1}{2\pi i}\int_{\Gamma_T}h(z)
 \sum_{q=3}^{\infty}
 \left\langle u_T,
   \{C_T(z)E_{k,T}\}^{q}C_T(z)u_T
 \right\rangle dz.
\end{align*}

\begin{lemma}\label{lem:uniform-resolvent-expansion}
Suppose $d_T/n\to0$.  On an event of probability tending to one,
uniformly for $\eta\in[1,2]$,
\begin{align*}
 L^{\perp}_{n,T}(\eta)
 &=L^{\perp}_{\infty,T}(\eta)
   +Z^\perp_{n,T}(\eta)
   +Q_{2,f_\eta,n}+\mathcal R_{3,f_\eta,n},\\
 F^{\perp}_{n,T}(\eta)
 &=F^{\perp}_{\infty,T}(\eta)
   -T^{-1}\partial_\eta Z^\perp_{n,T}(\eta)
   +Q_{2,g_\eta,n}+\mathcal R_{3,g_\eta,n}.
\end{align*}
Moreover,
\begin{equation}\label{eq:uniform-resolvent-remainders}
 \begin{aligned}
  \sup_{\eta\in[1,2]}|Q_{2,f_\eta,n}+\mathcal R_{3,f_\eta,n}|
  &\le CT^{-1}\|u_T\|^2\|E_{n,T}\|_{\op}^2,
  &\quad
  \sup_{\eta\in[1,2]}|\mathcal R_{3,f_\eta,n}|
  &\le CT^{-1}\|u_T\|^2\|E_{n,T}\|_{\op}^3,\\
  \sup_{\eta\in[1,2]}|Q_{2,g_\eta,n}+\mathcal R_{3,g_\eta,n}|
  &\le CT^{-2}\|u_T\|^2\|E_{n,T}\|_{\op}^2,
  &\quad
  \sup_{\eta\in[1,2]}|\mathcal R_{3,g_\eta,n}|
  &\le CT^{-2}\|u_T\|^2\|E_{n,T}\|_{\op}^3.
 \end{aligned}
\end{equation}
\end{lemma}

\begin{proof}
By Lemmas~\ref{lem:regularized-sample-covariance}
and~\ref{lem:contour-estimates}, the event
\begin{equation*}
 \sup_{z\in\Gamma_T}\|C_T(z)\|_{\op}\|E_{n,T}\|_{\op}\le\frac12
\end{equation*}
has probability tending to one.  On this event, the series for
$\langle b,(zI-A_n)^{-1}b\rangle$ converges uniformly on $\Gamma_T$, and
summing the geometric series shows that, for $\ell=2,3$, its tail from
$q=\ell$ on is at most $C\|u_T\|^2\|E_{n,T}\|_{\op}^{\ell}$ uniformly on
$\Gamma_T$.  On the intersection of this event with the event
that $\widehat\lambda_{n,1}$ is the only eigenvalue of $A_n$ above $h_0$, \eqref{eq:contour-cauchy}
represents $L^\perp_{n,T}$ and $F^\perp_{n,T}$, and~\eqref{eq:contour-envelopes} allows us to substitute the series into~\eqref{eq:contour-cauchy}
and integrate it term by term for $h\in\{f_\eta,g_\eta\}$, uniformly for
$\eta\in[1,2]$.  The terms $q=0$,
$q=1$ and $q=2$ give the infinite-width quantity, the linear term and
$Q_{2,h,n}$, and the remaining sum is $\mathcal R_{3,h,n}$.  The tail bounds
with $\ell=2,3$ and~\eqref{eq:contour-envelopes}
give~\eqref{eq:uniform-resolvent-remainders}.
\end{proof}

If $d_T/n\to0$, then~\eqref{eq:uniform-resolvent-remainders}
and~\eqref{eq:regularized-concentration} bound the terms of order at least
two: uniformly for $\eta\in[1,2]$,
\begin{equation}\label{eq:second-order-crude-bound}
 Q_{2,f_\eta,n}+\mathcal R_{3,f_\eta,n}
 =O_{\mathbb P}\!\left(\frac{\|u_T\|^2d_T}{nT}\right),
 \qquad
 Q_{2,g_\eta,n}+\mathcal R_{3,g_\eta,n}
 =O_{\mathbb P}\!\left(\frac{\|u_T\|^2d_T}{nT^2}\right),
\end{equation}
where~\eqref{eq:regularized-vector-scale}
and~\eqref{eq:regularized-scales} give
\begin{equation}\label{eq:regularized-remainder-scale}
 \|u_T\|^2d_T\lesssim
 \begin{cases}
  T^{2-\rho-s},&0<\rho<1,\\
  T^{1-s}\log T,&\rho=1,\\
  T^{1-s},&\rho>1.
 \end{cases}
\end{equation}
For $\rho\ge1$, we compute the expectation of $Q_{2,f_\eta,n}$ instead of bounding it, as Lemma~\ref{lem:uniform-lperp-expansion} below shows that this expectation is of the same order as the first bound in~\eqref{eq:second-order-crude-bound}.

\subsubsection{Loss fluctuation and its Gaussian limit}
\label{app:growing-leading-fluctuation}

The fluctuation in Theorem~\ref{thm:growing-fast-transfer-main} is the
linear statistic $Z_{n,T}=\tr(E_nM_T)$, with $M_T$ as
in~\eqref{eq:loss-derivative-kernel}.  By
Lemma~\ref{lem:sample-covariance-linear-statistics},
\begin{equation}\label{eq:loss-kernel-variance}
  \sigma_{n,T}^2=\frac2n
  \|\Sigma^{1/2}M_T\Sigma^{1/2}\|_F^2.
\end{equation}
The next lemma gives the order of this norm, and of the corresponding norms
for $M^\perp_{T,\eta}$ uniformly in $\eta$.

\begin{lemma}
\label{lem:sharp-loss-kernel}
As $T\to\infty$,
\begin{equation}\label{eq:sharp-loss-kernel-scale}
 \|\Sigma^{1/2}M_T\Sigma^{1/2}\|_F
 \asymp
 \begin{cases}
  T^{-\rho},&0<\rho<1,\\
  T^{-1}\sqrt{\log T},&\rho=1,\\
  T^{-(\rho+1)/2},&\rho>1.
 \end{cases}
\end{equation}
Uniformly for $\eta\in[1,2]$,
\begin{equation}\label{eq:uniform-lower-loss-kernel-scale}
 \|\Sigma^{1/2}M^{\perp}_{T,\eta}\Sigma^{1/2}\|_F
 \asymp
 \|\Sigma^{1/2}M_T\Sigma^{1/2}\|_F,
\end{equation}
and the first two derivatives in $\eta$ satisfy
\begin{equation}\label{eq:uniform-lower-derivative-kernel-scale}
 \max_{r=1,2}
 \|\Sigma^{1/2}\partial_\eta^rM^\perp_{T,\eta}\Sigma^{1/2}\|_F
 \lesssim
 \|\Sigma^{1/2}M_T\Sigma^{1/2}\|_F.
\end{equation}
\end{lemma}

\begin{proof}
Recall from~\eqref{eq:loss-derivative-kernel} that the $(i,j)$ entry of $M_T$ in the eigenbasis of $\Sigma$ is $b_ib_j\{f_{\eta_{\infty,T}}(\lambda_i)-f_{\eta_{\infty,T}}(\lambda_j)\}/(\lambda_i-\lambda_j)$ for $i\ne j$ and $b_i^2f_{\eta_{\infty,T}}'(\lambda_i)$ for $i=j$.  For $i,j\ge2$, the entries of $M^\perp_{T,\eta_{\infty,T}}$ in~\eqref{eq:frechet-derivative-entries} are the same, so the two operators differ only in the first row and column.

\medskip
\noindent\textbf{Step 1: The entries with $i,j\ge2$.} By~\eqref{eq:frechet-derivative-entries}, for $r\in\{0,1,2\}$ and $2\le i\le j$ the $(i,j)$ entry of $\Sigma^{1/2}\partial_\eta^rM^\perp_{T,\eta}\Sigma^{1/2}$ is $\sqrt{\lambda_i\lambda_j}\,b_ib_j$ times the quotient $\{\partial_\eta^r f_\eta(x)-\partial_\eta^r f_\eta(y)\}/(x-y)$ at $(x,y)=(\lambda_i,\lambda_j)$, or times $\partial_x\partial_\eta^r f_\eta(\lambda_i)$ when $i=j$.  For $\eta\in[1,2]$ and $0<x\le h_0$, the derivatives of order $r$ in $\eta$ satisfy $|\partial_\eta^r f_\eta(x)|\le C(Tx)^re^{-cTx}\le Ce^{-c'Tx}$ and $|\partial_x\partial_\eta^r f_\eta(x)|\le Cx^{-1}e^{-c'Tx}$.  Let $0<y<x\le h_0$.  If $x\le2y$, we use the mean-value theorem.  If $x>2y$, we bound the numerator directly and use $x-y\ge x/2$.  In both cases,
\[
 \left|\frac{\partial_\eta^r f_\eta(x)-
 \partial_\eta^r f_\eta(y)}{x-y}\right|
 \le Cx^{-1}e^{-c'Ty}.
\]
The square of the $(i,j)$ entry is therefore at most $C\lambda_jb_j^2e^{-cT\lambda_j}\,b_i^2/\lambda_i$.  By symmetry, uniformly
for $\eta\in[1,2]$ and $r\in\{0,1,2\}$,
\begin{equation*}
 \|(I-P)\Sigma^{1/2}\partial_\eta^rM^\perp_{T,\eta}
       \Sigma^{1/2}(I-P)\|_F^2
 \le C\sum_{j\ge2}\lambda_jb_j^2e^{-cT\lambda_j}
       \sum_{2\le i\le j}\frac{b_i^2}{\lambda_i}.
\end{equation*}
Since $b_i^2/\lambda_i=i^{\alpha(1-\rho)-1}$, the inner sum is of order
$j^{\alpha(1-\rho)}$, $\log j$ or $1$ for $\rho<1$, $\rho=1$ or $\rho>1$.  For
$\rho<1$, $\lambda_jj^{\alpha(1-\rho)}=\lambda_j^\rho$, and Lemma~\ref{lem:Wu},
in its exponential form with $t=T$ and $u=\alpha\rho+\beta$, bounds the
right-hand side by
$CT^{-2\rho}$.  For $\rho>1$, the same lemma with $u=\alpha+\beta$ gives $CT^{-(\rho+1)}$.
For $\rho=1$, splitting the outer sum at $j=T^{1/\alpha}$, we obtain
$CT^{-2}\log T$.  Hence
\begin{equation*}
 \|(I-P)\Sigma^{1/2}\partial_\eta^rM^\perp_{T,\eta}
       \Sigma^{1/2}(I-P)\|_F^2
 \lesssim
 \begin{cases}
  T^{-2\rho},&0<\rho<1,\\
  T^{-2}\log T,&\rho=1,\\
  T^{-(\rho+1)},&\rho>1.
 \end{cases}
\end{equation*}

For the lower bound when $r=0$, fix $K>0$ and keep only the terms of the
squared norm with
\begin{equation*}
 2\le i\le T^{1/\alpha}/K,
 \qquad KT^{1/\alpha}\le j\le2KT^{1/\alpha}.
\end{equation*}
If $K$ is large enough, then uniformly for $\eta\in[1,2]$, $f_\eta(\lambda_j)$ is bounded
below and $f_\eta(\lambda_i)$ is less than half of this bound, while
$\lambda_i\ge2\lambda_j$.  Hence the quotient
$\{f_\eta(\lambda_i)-f_\eta(\lambda_j)\}/(\lambda_i-\lambda_j)$ is at least
$c/\lambda_i$ in absolute value, and the squared norm is at least
\begin{equation*}
 c\,\left(\sum_{2\le i\le T^{1/\alpha}/K}\frac{b_i^2}{\lambda_i}\right)
  \left(\sum_{KT^{1/\alpha}\le j\le2KT^{1/\alpha}}\lambda_jb_j^2\right)
 \gtrsim
 \begin{cases}
  T^{-2\rho},&0<\rho<1,\\
  T^{-2}\log T,&\rho=1,\\
  T^{-(\rho+1)},&\rho>1.
 \end{cases}
\end{equation*}

\medskip
\noindent\textbf{Step 2: The entries in the first row and column.} For $M_T$, the $(1,1)$ entry of $\Sigma^{1/2}M_T\Sigma^{1/2}$ is
$f'_{\eta_{\infty,T}}(1)=-T\eta_{\infty,T}(1-\eta_{\infty,T})^{2T-1}$, of order
$T^{-\rho}$ by~\eqref{eq:alpha-power}.  For $j\ge2$, the $(1,j)$ entry is
$\sqrt{\lambda_j}b_j\{f_{\eta_{\infty,T}}(1)-f_{\eta_{\infty,T}}(\lambda_j)\}/(1-\lambda_j)$,
where $1-\lambda_j\ge1-\lambda_2>0$.  By~\eqref{eq:population-top-tail-loss}
and Lemma~\ref{lem:Wu} with $u=\alpha+\beta$, these entries have squared sum
$O(T^{-(\rho+1)})$.  With Step~1, this
proves~\eqref{eq:sharp-loss-kernel-scale}.

For $M^\perp_{T,\eta}$, the $(1,1)$ entry vanishes, and by
\eqref{eq:frechet-derivative-entries} and Lemma~\ref{lem:Wu} with $u=\alpha+\beta$,
uniformly for $\eta\in[1,2]$,
\begin{equation}\label{eq:projected-derivative-bounds}
 \max_{r\in\{0,1,2\}}
 \|P\Sigma^{1/2}\partial_\eta^rM^\perp_{T,\eta}
       \Sigma^{1/2}(I-P)\|_F^2
 \le C\sum_{j\ge2}\lambda_jb_j^2e^{-cT\lambda_j}
 \lesssim T^{-\rho-1}.
\end{equation}
The transposed block has the same norm.  For $\rho\le1$, this is of smaller
order than the block in Step~1, and for $\rho>1$ it is of the same order.
Together with Step~1, this
proves~\eqref{eq:uniform-lower-loss-kernel-scale}
and~\eqref{eq:uniform-lower-derivative-kernel-scale}.
\end{proof}

Since $Z_{n,T}$ and $Z^\perp_{n,T}(\eta)$ are linear statistics,
Lemma~\ref{lem:sample-covariance-linear-statistics} now yields the Gaussian
limit of $Z_{n,T}$ and bounds on $Z^\perp_{n,T}$ that are uniform in the
learning rate.  The last part of the corollary, for a learning rate chosen
independently of $A_n$, is used in
Appendix~\ref{app:native-horizon-transfer}.

\begin{corollary}\label{cor:sharp-loss-kernel-fluctuations}
For every $\rho>0$ and every sequence $n,T\to\infty$,
$Z_{n,T}/\sigma_{n,T}\Rightarrow\cN(0,1)$.  Moreover,
\begin{equation}\label{eq:lower-linear-random-supremum}
 \E\sup_{\eta\in[1,2]}|Z^\perp_{n,T}(\eta)|\lesssim\sigma_{n,T},
 \qquad
 \sup_{\eta\in[1,2]}|Z^\perp_{n,T}(\eta)|
 =O_{\mathbb P}(\sigma_{n,T}).
\end{equation}
The same bounds hold for $\partial_\eta Z^\perp_{n,T}$.  If $\eta$ is any $[1,2]$-valued random variable independent of $A_n$, then
\begin{align}
 \operatorname{Var}\{Z^\perp_{n,T}(\eta)\mid\eta\}^{1/2}
 &\asymp\sigma_{n,T},
 \label{eq:native-width-m-conditional-variance}\\
 \frac{Z^\perp_{n,T}(\eta)}
 {\operatorname{Var}\{Z^\perp_{n,T}(\eta)\mid\eta\}^{1/2}}
 &\Rightarrow\cN(0,1),
 \label{eq:native-width-m-conditional-clt}
\end{align}
where~\eqref{eq:native-width-m-conditional-clt} is convergence of the
conditional distribution in probability.
\end{corollary}

\begin{proof}
Lemma~\ref{lem:sample-covariance-linear-statistics} with $Q=M_T$ gives
$Z_{n,T}/\sigma_{n,T}\Rightarrow\cN(0,1)$.
Applying~\eqref{eq:sample-covariance-uniform-linear-functional} with
$Q_\eta=M^\perp_{T,\eta}$ and with $Q_\eta=\partial_\eta M^\perp_{T,\eta}$
and bounding its right-hand side by~\eqref{eq:uniform-lower-loss-kernel-scale},
\eqref{eq:uniform-lower-derivative-kernel-scale}
and~\eqref{eq:loss-kernel-variance}, we obtain the first bound
in~\eqref{eq:lower-linear-random-supremum} and its analogue for
$\partial_\eta Z^\perp_{n,T}=\tr(E_n\partial_\eta M^\perp_{T,\eta})$, and the
second follows by Markov's inequality.  Conditional on $\eta$,
\eqref{eq:sample-covariance-linear-covariance}
and~\eqref{eq:uniform-lower-loss-kernel-scale} give
$\operatorname{Var}\{Z^\perp_{n,T}(\eta)\mid\eta\}
=\frac2n\|\Sigma^{1/2}M^\perp_{T,\eta}\Sigma^{1/2}\|_F^2\asymp\sigma_{n,T}^2$,
and~\eqref{eq:native-width-m-conditional-clt} follows
from~\eqref{eq:gaussian-quadratic-berry-esseen}, which is uniform in $Q$.
\end{proof}

By~\eqref{eq:loss-kernel-variance} and~\eqref{eq:sharp-loss-kernel-scale},
$\sigma_{n,T}$ has the orders in~\eqref{eq:growing-loss-scale-main}.

\subsubsection{The quadratic term}

We first compare $\sigma_{n,T}$ with the finite-width bias
$n^{-1}B_T(\eta_{\infty,T})$ and with $L_{\infty,T}(\eta_{\infty,T})$, which
is of order $T^{-\rho}$ by~\eqref{eq:population-loss-order}.
By~\eqref{eq:power-law-sum-equivalent} with $u=\alpha$ and $t=2T$ and with the
function $c$ of~\eqref{eq:sgd-memory}, uniformly for $\eta\in[1,2]$,
\begin{equation}\label{eq:quadratic-trace-limit}
  T^s\sum_{j\ge2}\lambda_j(1-\eta\lambda_j)^{2T}
  \longrightarrow c(s)\eta^{-s}.
\end{equation}
For $\rho>1$, it follows that $B_T(\eta)\asymp T^{-s}$ uniformly on
$[1,2]$, and
\begin{equation}\label{eq:common-bias-noise-ratio}
 \frac{n^{-1}B_T(\eta_{\infty,T})}{\sigma_{n,T}}
 \asymp\sqrt{\frac{T^{\rho+1-2s}}n},
 \qquad
 \sigma_{n,T}\lesssim T^{-(1-s)/2}\sqrt{T^{-\rho}\,n^{-1}T^{-s}}
 \le T^{-(1-s)/2}\{T^{-\rho}+n^{-1}T^{-s}\}.
\end{equation}
In particular, $\sigma_{n,T}=o(T^{-\rho}+n^{-1}T^{-s})$.

We now show that for $\rho>1$ the quadratic term $Q_{2,f_\eta,n}$ has
expectation $n^{-1}B_T(\eta)+o(n^{-1}T^{-s})$, and that its fluctuation and
the higher-order terms are $o_{\mathbb P}(n^{-1}T^{-s})$.  For $\rho=1$, we show
that the expectation of $Q_{2,f_\eta,n}$ is of order $n^{-1}T^{-s}\log T$.  The next lemma bounds the
fluctuation.

\begin{lemma}\label{lem:centered-quadratic-covariance}
For every $n\ge1$,
\begin{align}
 \Bigl\|\sup_{\eta\in[1,2]}
 |Q_{2,f_\eta,n}-\E Q_{2,f_\eta,n}|\Bigr\|_{L^2}
 &\lesssim T^{-1}\|u_T\|^2\left(\frac{\sqrt{d_T}}n
 +\frac{d_T}{n^{3/2}}\right),\nonumber\\
 \Bigl\|\sup_{\eta\in[1,2]}
 |Q_{2,g_\eta,n}-\E Q_{2,g_\eta,n}|\Bigr\|_{L^2}
 &\lesssim T^{-2}\|u_T\|^2\left(\frac{\sqrt{d_T}}n
 +\frac{d_T}{n^{3/2}}\right).
 \label{eq:uniform-centered-quadratic-rates}
\end{align}
\end{lemma}

\begin{proof}
We first show that uniformly over $z\in\Gamma_T$,
\begin{equation}\label{eq:centered-quadratic-bound}
 \bigl\|\langle b,R(z)E_nR(z)E_nR(z)b\rangle
 -\E\langle b,R(z)E_nR(z)E_nR(z)b\rangle\bigr\|_{L^2}
 \le C\|u_T\|^2
 \left(\frac{\sqrt{d_T}}{n}+\frac{d_T}{n^{3/2}}\right).
\end{equation}
Since $b=(\Sigma+T^{-1}I)^{1/2}u_T$, the
definitions~\eqref{eq:regularized-covariance}
and~\eqref{eq:regularized-row-increment} give
\begin{equation}\label{eq:centered-quadratic-split}
 \begin{aligned}
 \langle b,R(z)E_nR(z)E_nR(z)b\rangle
 &=\frac1{n^2}\sum_{i\ne j}
 \left\langle C_T(z)^*u_T,
 Y_iC_T(z)Y_jC_T(z)u_T\right\rangle\\
 &\quad+\frac1{n^2}\sum_i
 \left\langle C_T(z)^*u_T,
 Y_iC_T(z)Y_iC_T(z)u_T\right\rangle.
 \end{aligned}
\end{equation}
For $i\ne j$, conditioning first on $Y_i$ or first on $Y_j$ shows that the
summand has mean zero.  Hence in the second moment of the first sum, two
summands are correlated only if their ordered index pairs are equal or
reversed.  For a deterministic vector $v$, possibly complex, $Y_iv$ is
$a_i\langle a_i,v\rangle$ minus its mean, and the covariance of $a_i$ has
operator norm at most one and trace $d_T$.  The Cauchy--Schwarz inequality
and the Gaussian fourth moments $\E|\langle a_i,v\rangle|^4\le C\|v\|^4$ and
$\E\|a_i\|^4\le Cd_T^2$ therefore give
\begin{equation}\label{eq:gaussian-Y-covariance}
 \E|\langle C_T(z)^*u_T,Y_iv\rangle|^2
 \le C\|u_T\|^2\|v\|^2,
\end{equation}
and
\begin{equation}\label{eq:gaussian-Y-second-moment}
 \E\|Y_jC_T(z)u_T\|^2
 \le Cd_T\|u_T\|^2.
\end{equation}
Applying~\eqref{eq:gaussian-Y-covariance} conditionally on $Y_j$ with
$v=C_T(z)Y_jC_T(z)u_T$, and then~\eqref{eq:gaussian-Y-second-moment},
bounds each nonzero covariance by $Cd_T\|u_T\|^4$.  There are $O(n^2)$ of
them, so the first sum has squared $L^2$ norm at most
$Cd_T\|u_T\|^4/n^2$.

For the diagonal sum we need the fourth moment of $Y_iv$ for a deterministic vector $v$.  Diagonalizing
$\Sigma(\Sigma+T^{-1}I)^{-1}$ and using Gaussian moments, we get
$\E\|a_i\|^8\le Cd_T^4$ and $\E|\langle a_i,v\rangle|^8\le C\|v\|^8$, so the
Cauchy--Schwarz inequality yields
\begin{equation*}
 \E\|Y_iv\|^4\le Cd_T^2\|v\|^4.
\end{equation*}
Since
\begin{equation*}
 |\langle C_T(z)^*u_T,Y_iC_T(z)Y_iC_T(z)u_T\rangle|
 \le\|C_T(z)\|_{\op}\|Y_iC_T(z)^*u_T\|\,\|Y_iC_T(z)u_T\|,
\end{equation*}
the Cauchy--Schwarz inequality and the bound on $\E\|Y_iv\|^4$ show that
each diagonal summand has second moment at most $Cd_T^2\|u_T\|^4$.
After centering, independence bounds the squared $L^2$ norm of the diagonal
sum by $Cd_T^2\|u_T\|^4/n^3$.  As the first sum has mean zero, Minkowski's
inequality proves~\eqref{eq:centered-quadratic-bound}.

Finally, $Q_{2,h,n}-\E Q_{2,h,n}$ is the integral over $\Gamma_T$ of $h(z)/(2\pi i)$
times the centered quadratic form in~\eqref{eq:centered-quadratic-bound}.
With the supremum over $\eta$ taken inside the integral, Minkowski's integral inequality, \eqref{eq:centered-quadratic-bound} and~\eqref{eq:contour-envelopes} prove~\eqref{eq:uniform-centered-quadratic-rates}.
\end{proof}

We can now expand the loss excluding the largest eigenvalue, for every
$\rho$.

\begin{lemma}\label{lem:uniform-lperp-expansion}
Let $k,T\to\infty$ with $T^{1/\alpha}/k\to0$.  Uniformly for $\eta\in[1,2]$,
\begin{equation}\label{eq:uniform-lower-loss}
 L^{\perp}_{k,T}(\eta)
 =L^{\perp}_{\infty,T}(\eta)+Z^{\perp}_{k,T}(\eta)
  +\frac{B_T(\eta)}k+o_{\mathbb P}(k^{-1}T^{-s})
 \qquad(\rho>1),
\end{equation}
\begin{equation}\label{eq:uniform-lower-loss-low-rho}
 L^{\perp}_{k,T}(\eta)
 =L^{\perp}_{\infty,T}(\eta)+Z^{\perp}_{k,T}(\eta)
  +\begin{cases}
   O_{\mathbb P}(k^{-1}T^{1/\alpha-\rho}),&0<\rho<1,\\
   c_2(2/\eta)^sk^{-1}T^{-s}\log T\{1+o_{\mathbb P}(1)\},&\rho=1,
  \end{cases}
\end{equation}
where $c_2:=c(s)/(\alpha2^{s+1})$, with $c$ as in~\eqref{eq:sgd-memory}.  For the normalized negative
derivative, uniformly for $\eta\in[1,2]$,
\begin{equation}\label{eq:lower-derivative-uniform}
 F^{\perp}_{k,T}(\eta)-F^{\perp}_{\infty,T}(\eta)
 =O_{\mathbb P}\bigl(T^{-1}\sigma_{k,T}+k^{-1}T^{-2}\|u_T\|^2d_T\bigr).
\end{equation}
If $\rho>1$, or if $\rho\le1$ and $T^{1/\alpha}\log T/k\to0$, then with
probability tending to one,
\begin{equation}\label{eq:lower-derivative-two-sided}
 c\{T^{-\rho-1}+k^{-1}T^{-s-1}\}
 \le F^{\perp}_{k,T}(\eta)
 \le C\{T^{-\rho-1}+k^{-1}T^{-s-1}\}
 \qquad(1\le\eta\le2).
\end{equation}
\end{lemma}

\begin{proof}
By~\eqref{eq:regularized-scales}, $d_T/k\to0$, so
Lemmas~\ref{lem:uniform-resolvent-expansion}
and~\ref{lem:centered-quadratic-covariance}
and~\eqref{eq:second-order-crude-bound} apply at width $k$.
Lemma~\ref{lem:uniform-resolvent-expansion} gives, uniformly for
$\eta\in[1,2]$,
\begin{align*}
 L^{\perp}_{k,T}(\eta)-L^{\perp}_{\infty,T}(\eta)
 &=Z^\perp_{k,T}(\eta)+Q_{2,f_\eta,k}+\mathcal R_{3,f_\eta,k},\\
 F^{\perp}_{k,T}(\eta)-F^{\perp}_{\infty,T}(\eta)
 &=-T^{-1}\partial_\eta Z^\perp_{k,T}(\eta)
   +Q_{2,g_\eta,k}+\mathcal R_{3,g_\eta,k}.
\end{align*}
For $\rho<1$, \eqref{eq:second-order-crude-bound}
and~\eqref{eq:regularized-remainder-scale} bound the terms of order at least two in
the loss by $O_{\mathbb P}(k^{-1}T^{1-\rho-s})
=O_{\mathbb P}(k^{-1}T^{1/\alpha-\rho})$, which
proves~\eqref{eq:uniform-lower-loss-low-rho} for $\rho<1$.

Isserlis' formula gives
$\E\{E_kR(z)E_k\}=k^{-1}\{\Sigma R(z)\Sigma+\tr(\Sigma R(z))\Sigma\}$, since
the rows of $W_k$ are independent.
Hence for $h\in\{f_\eta,g_\eta\}$,
\begin{equation}\label{eq:quadratic-resolvent-expectation}
 k\E Q_{2,h,k}
 =\frac{1}{2\pi i}\int_{\Gamma_T}h(z)
 \left\{\langle b,\Sigma^2R(z)^3b\rangle
 +\tr(\Sigma R(z))\langle b,\Sigma R(z)^2b\rangle\right\}\,dz.
\end{equation}
We write the estimates below for $h=f_\eta$.  For $h=g_\eta$,
\eqref{eq:contour-envelopes} and Lemma~\ref{lem:contour-estimates} give the same estimates
multiplied by $T^{-1}$.  For $M>0$, let $\Gamma_{T,M}=\Gamma_T\cap\{|z|\le M/T\}$.  For $\rho>1$, we show that the first
term in~\eqref{eq:quadratic-resolvent-expectation} is negligible, and
that in the second term we may replace $\langle b,\Sigma R(z)^2b\rangle$ by
$\|w^\star\|^2$.  For $\rho=1$, we show the same with $\alpha^{-1}\log T$
in place of $\|w^\star\|^2$.

\medskip
\noindent\textbf{Step 1: The expectation for $\rho>1$.} We first show that
\begin{equation}\label{eq:quadratic-resolvent-bounds}
 \begin{aligned}
 &\lim_{T\to\infty}\sup_{z\in\Gamma_{T,M}}
 \left|\langle b,\Sigma R(z)^2b\rangle-\|w^\star\|^2\right|=0
 &&\text{for every fixed }M<\infty,\\
 &|\tr(\Sigma R(z))|\le Cd_T,\qquad
 |\langle b,\Sigma R(z)^2b\rangle|+|\langle b,\Sigma^2R(z)^3b\rangle|\le C\|w^\star\|^2
 &&\text{on }\Gamma_T.
 \end{aligned}
\end{equation}
On $\Gamma_T$, Lemma~\ref{lem:contour-estimates} shows that
$|\lambda_j/(z-\lambda_j)|\le C\lambda_j/(\lambda_j+T^{-1})$ and
$|\lambda_j^q/(z-\lambda_j)^{q+1}|\le C/\lambda_j$ for $q=1,2$.  Summing
these bounds over $j$ gives the bounds
in~\eqref{eq:quadratic-resolvent-bounds}.  For the limit, fix
$M$, and write
\begin{equation*}
 \langle b,\Sigma R(z)^2b\rangle-\|w^\star\|^2
 =\sum_{j\ge1}b_j^2\left\{\frac{\lambda_j}{(z-\lambda_j)^2}-\frac1{\lambda_j}\right\},
 \qquad
 \left|\frac{\lambda_j}{(z-\lambda_j)^2}-\frac1{\lambda_j}\right|
 =\frac{|z|\,|2\lambda_j-z|}{\lambda_j|z-\lambda_j|^2}.
\end{equation*}
For every fixed $N$, the terms with $j\le N$ tend to zero uniformly on
$\Gamma_{T,M}$ as $T\to\infty$, and the terms with $j>N$ are at most
$C\sum_{j>N}b_j^2/\lambda_j$ in total.  Letting $T\to\infty$ and then
$N\to\infty$ and using $\|w^\star\|^2<\infty$ gives the limit
in~\eqref{eq:quadratic-resolvent-bounds}.
By~\eqref{eq:contour-envelopes}, the first term
in~\eqref{eq:quadratic-resolvent-expectation} contributes $O(T^{-1})$, which
is $o(T^{-1}d_T)$.  In the second term, replace
$\langle b,\Sigma R(z)^2b\rangle$ by $\|w^\star\|^2$.  On $\Gamma_{T,M}$, the
limit in~\eqref{eq:quadratic-resolvent-bounds} shows that the error of this
replacement is $o(T^{-1}d_T)$ as $T\to\infty$.  For large $M$, the rest of $\Gamma_T$
consists of the right vertical side and of points on the slanted sides with real part $x\ge cM/T$. The right vertical side contributes $O(e^{-cT})$, and at the points on the slanted sides the bound on $f_\eta$ in Lemma~\ref{lem:contour-estimates} gives an error at most $Cd_TT^{-1}e^{-cM}$.  Letting $T\to\infty$ and then $M\to\infty$ shows that
the replacement changes $k\E Q_{2,f_\eta,k}$ by $o(T^{-1}d_T)$.  After the
replacement, the residue theorem gives
\begin{equation*}
 \frac{\|w^\star\|^2}{2\pi i}\int_{\Gamma_T}f_\eta(z)\tr(\Sigma R(z))\,dz
 =\frac{\|w^\star\|^2}{2}\sum_{j\ge2}\lambda_j(1-\eta\lambda_j)^{2T}
 =B_T(\eta),
\end{equation*}
and the same computation with $g_\eta$ gives
$-T^{-1}B_T'(\eta)=\|w^\star\|^2\sum_{j\ge2}\lambda_j^2(1-\eta\lambda_j)^{2T-1}$.
Since $d_T\asymp T^{1/\alpha}=T^{1-s}$,
\begin{equation}
 \E Q_{2,f_\eta,k}
 =\frac{B_T(\eta)}k+o(k^{-1}T^{-s}),
 \qquad
 \E Q_{2,g_\eta,k}
 =-\frac{B_T'(\eta)}{kT}+o(k^{-1}T^{-s-1}),
 \label{eq:quadratic-loss-mean}
\end{equation}
uniformly for $\eta\in[1,2]$.

\medskip
\noindent\textbf{Step 2: The fluctuation and the higher-order terms.} By~\eqref{eq:uniform-resolvent-remainders}
and~\eqref{eq:regularized-concentration},
\begin{equation}\label{eq:higher-resolvent-rates}
 \sup_{\eta\in[1,2]}|\mathcal R_{3,f_\eta,k}|
 =O_{\mathbb P}\!\left(T^{-1}\|u_T\|^2
       \left(\frac{d_T}{k}\right)^{3/2}\right),
 \qquad
 \sup_{\eta\in[1,2]}|\mathcal R_{3,g_\eta,k}|
 =O_{\mathbb P}\!\left(T^{-2}\|u_T\|^2
       \left(\frac{d_T}{k}\right)^{3/2}\right).
\end{equation}
Relative to $k^{-1}T^{-1}\|u_T\|^2d_T$ and $k^{-1}T^{-2}\|u_T\|^2d_T$, the
bounds in~\eqref{eq:uniform-centered-quadratic-rates} are
$O(d_T^{-1/2}+k^{-1/2})$ and those in~\eqref{eq:higher-resolvent-rates} are
$O_{\mathbb P}(\sqrt{d_T/k})$, all tending to zero.  For $\rho>1$,
$\|u_T\|^2=O(1)$ and $k^{-1}T^{-1}d_T\asymp k^{-1}T^{-s}$, so~\eqref{eq:quadratic-loss-mean} gives, uniformly for $\eta\in[1,2]$,
\begin{align}
 Q_{2,f_\eta,k}+\mathcal R_{3,f_\eta,k}
 &=\frac1kB_T(\eta)+o_{\mathbb P}(k^{-1}T^{-s}),
 \label{eq:capacity-bias-loss}\\
 Q_{2,g_\eta,k}+\mathcal R_{3,g_\eta,k}
 &=-\frac{B_T'(\eta)}{kT}
   +o_{\mathbb P}(k^{-1}T^{-s-1}).
 \label{eq:capacity-bias-derivative}
\end{align}
Lemma~\ref{lem:uniform-resolvent-expansion} and the expansion~\eqref{eq:capacity-bias-loss} prove~\eqref{eq:uniform-lower-loss}.

\medskip
\noindent\textbf{Step 3: The expectation for $\rho=1$.} Now $b_j^2\lambda_j/(z-\lambda_j)^2=j^{-1}/(1-zj^\alpha)^2$, and on $\Gamma_T$,
Lemma~\ref{lem:contour-estimates} gives
$|1-zj^\alpha|=j^\alpha|z-\lambda_j|\ge c\,(1+j^\alpha T^{-1})$.
On $\Gamma_{T,M}$, the terms with $j\le T^{1/\alpha}$ differ from $j^{-1}$ by at most $C_M|z|j^{\alpha-1}$, the terms with $j>T^{1/\alpha}$ are at most $CT^2j^{-2\alpha-1}$, and both bounds have bounded sums over $j$.  Hence
\begin{equation}\label{eq:compute-logarithmic-resolvent-sum}
 \langle b,\Sigma R(z)^2b\rangle
 =\frac1\alpha\log T+O_M(1)
 \qquad(z\in\Gamma_{T,M}),
\end{equation}
while
$|\langle b,\Sigma R(z)^2b\rangle|+|\langle b,\Sigma^2R(z)^3b\rangle|\le C\log T$
on all of $\Gamma_T$.  By this bound and~\eqref{eq:contour-envelopes}, the first term
in~\eqref{eq:quadratic-resolvent-expectation} now contributes
$O(T^{-1}\log T)$, and in the second term we replace
$\langle b,\Sigma R(z)^2b\rangle$ by $\alpha^{-1}\log T$.
The change of the integral
over $\Gamma_{T,M}$ is $O_M(T^{-1}d_T)=O_M(T^{-s})$ by~\eqref{eq:compute-logarithmic-resolvent-sum}. With the bound $C\log T$, the estimate of Step~1 bounds the change of the integral over the
rest of $\Gamma_T$ by $Cd_TT^{-1}e^{-cM}\log T$ for large $T$.  Letting
$T\to\infty$ and then $M\to\infty$ and applying the residue theorem, we find
that $k\E Q_{2,f_\eta,k}$ equals
$(2\alpha)^{-1}\log T\sum_{j\ge2}\lambda_j(1-\eta\lambda_j)^{2T}$ up to
$o(T^{-s}\log T)$, and~\eqref{eq:quadratic-trace-limit} gives
$\E Q_{2,f_\eta,k}=c_2(2/\eta)^sk^{-1}T^{-s}\log T\{1+o(1)\}$.  As
$\|u_T\|^2\lesssim\log T$, Step~2 shows that the fluctuation and the
higher-order terms are $o_{\mathbb P}(k^{-1}T^{-s}\log T)$, which
proves~\eqref{eq:uniform-lower-loss-low-rho} for $\rho=1$.

\medskip
\noindent\textbf{Step 4: Expand the derivative.} For~\eqref{eq:lower-derivative-uniform}, Corollary~\ref{cor:sharp-loss-kernel-fluctuations} bounds the linear term
$-T^{-1}\partial_\eta Z^\perp_{k,T}(\eta)$ by $O_{\mathbb P}(T^{-1}\sigma_{k,T})$
uniformly for $\eta\in[1,2]$, and~\eqref{eq:second-order-crude-bound}
bounds the other two terms by $O_{\mathbb P}(k^{-1}T^{-2}\|u_T\|^2d_T)$.

For~\eqref{eq:lower-derivative-two-sided}, let $\rho>1$.  Then $T^{-1}\sigma_{k,T}=o(T^{-\rho-1}+k^{-1}T^{-s-1})$ by~\eqref{eq:common-bias-noise-ratio}, so the linear term is negligible and~\eqref{eq:capacity-bias-derivative} gives, uniformly for $\eta\in[1,2]$,
\begin{equation*}
 F^{\perp}_{k,T}(\eta)
 =F^{\perp}_{\infty,T}(\eta)-\frac{B_T'(\eta)}{kT}
 +o_{\mathbb P}(T^{-\rho-1}+k^{-1}T^{-s-1}).
\end{equation*}
Lemma~\ref{lem:Wu} with $u=\alpha+\beta$ and $u=2\alpha$ gives
$F^{\perp}_{\infty,T}(\eta)\asymp T^{-\rho-1}$ and
$-T^{-1}B_T'(\eta)\asymp T^{-s-1}$ uniformly for $\eta\in[1,2]$, and both are positive.

Let $\rho\le1$.  Then $\sigma_{k,T}\lesssim k^{-1/2}T^{-\rho}\sqrt{\log T}$,
and $k^{-1}T^{-2}\|u_T\|^2d_T\lesssim k^{-1}T^{-\rho-s}\log T$
by~\eqref{eq:regularized-remainder-scale}.  So the right-hand side
of~\eqref{eq:lower-derivative-uniform} is
$O_{\mathbb P}(T^{-\rho-1}\{k^{-1/2}\sqrt{\log T}+k^{-1}T^{1/\alpha}\log T\})$,
which is $o_{\mathbb P}(T^{-\rho-1})$ when $T^{1/\alpha}\log T/k\to0$.  Together with
$F^{\perp}_{\infty,T}\asymp T^{-\rho-1}$ and
$k^{-1}T^{-s-1}\le T^{-\rho-1}\,T^{1/\alpha}/k$,
this proves~\eqref{eq:lower-derivative-two-sided} for $\rho\le1$.
\end{proof}

\subsubsection{Loss expansion at the finite-width optimal learning rate}

We first expand the loss and bound its derivative near $\eta_{\infty,T}$, where the
contribution of the largest eigenvalue is no longer negligible.  The last
claim of the next proposition is used in Appendix~\ref{app:native-horizon-transfer}
to compare losses at learning rates near $\eta_{\infty,T}$.

\begin{proposition}[Local loss and derivative expansions]
\label{prop:sharp-loss-derivative-expansion}
Suppose $T\to\infty$ and $T^2/n\to0$.  Then
\begin{equation}\label{eq:sharp-uniform-loss}
 L_{n,T}(\eta_{\infty,T})-L_{\infty,T}(\eta_{\infty,T})
 =Z_{n,T}+n^{-1}B_T(\eta_{\infty,T})
  +o_{\mathbb P}(\sigma_{n,T}+n^{-1}B_T(\eta_{\infty,T})),
\end{equation}
where $B_T\equiv0$ for $\rho\le1$.  Moreover, for every $r_T=o(T^{-1})$,
\begin{equation}\label{eq:derivative-at-local-points}
 \sup_{|\eta-\eta_{\infty,T}|\le r_T}
 |F_{n,T}(\eta)-F_{\infty,T}(\eta)|
 =O_{\mathbb P}\!\left(
   n^{-1/2}\{T^{-\rho}+T^{-(\rho+3)/2}\}
   +n^{-1}\{T^{1-\rho}+T^{-s-1}\}\right)
\end{equation}
and
\begin{equation}\label{eq:sharp-local-loss-increment}
 \sup_{|\eta-\eta_{\infty,T}|\le r_T}
 \bigl|\{L_{n,T}(\eta)-L_{\infty,T}(\eta)\}
 -\{L_{n,T}(\eta_{\infty,T})-L_{\infty,T}(\eta_{\infty,T})\}\bigr|
 =o_{\mathbb P}\bigl(\sigma_{n,T}+n^{-1}B_T(\eta_{\infty,T})\bigr).
\end{equation}
\end{proposition}

\begin{proof}
On the event that $\widehat\lambda_{n,1}$ is the only eigenvalue of
$A_n$ above $h_0$,
\begin{align*}
 L_{n,T}(\eta)-L_{\infty,T}(\eta)
 &=\frac12\left\{
   \langle b,P_nb\rangle(1-\eta\widehat\lambda_{n,1})^{2T}
   -(1-\eta)^{2T}\right\}
   +L^\perp_{n,T}(\eta)-L^\perp_{\infty,T}(\eta),\\
 F_{n,T}(\eta)-F_{\infty,T}(\eta)
 &=\left\{
   \langle b,P_nb\rangle\widehat\lambda_{n,1}
   (1-\eta\widehat\lambda_{n,1})^{2T-1}
   -(1-\eta)^{2T-1}\right\}
   +F^\perp_{n,T}(\eta)-F^\perp_{\infty,T}(\eta).
\end{align*}
The same decomposition holds with $A_n$ replaced by $\Sigma+tE_n$ for small
$t$, so the linear terms of the two parts of the loss add up to
$D_AL_T(\Sigma,\eta)[E_n]$, which is $Z_{n,T}$ at $\eta_{\infty,T}$.  We
bound the remainder of each part.

The contribution of the largest eigenvalue to $L_{n,T}(\eta)$ is the value of
$\frac12\omega(1-\eta x)^{2T}$ at $\omega=\langle b,P_nb\rangle$ and
$x=\widehat\lambda_{n,1}$, and its infinite-width counterpart is the value at
$\omega=x=1$.
By~\eqref{eq:top-eigen-expansion}, $\langle b,P_nb\rangle$ and
$\widehat\lambda_{n,1}$ are $1$ plus a term linear in $E_n$ plus $O_{\mathbb P}(n^{-1})$.  Lemma~\ref{lem:sample-covariance-basic} and $T^2/n\to0$ give $T\|E_n\|_{\op}=o_{\mathbb P}(1)$, and then the pair $(\langle b,P_nb\rangle,\widehat\lambda_{n,1})$ lies in the set $\{|\omega-1|\le1/2,\ T|x-1|\le1\}$.  We expand $\frac12\omega(1-\eta x)^{2T}$ around $(1,1)$ and bound the remainder after the linear terms by the second derivatives.  On this
set and for $|\eta-\eta_{\infty,T}|\le r_T$, we have
$|\eta x-\eta_{\infty,T}|\le r_T+2|x-1|\le3T^{-1}$, so the second
derivatives in $(\omega,x)$ are at most
$CT^2(\eta x-1)^{2T-2}\le CT^{1-\rho}$
by~\eqref{eq:population-top-tail-derivative}, and the first derivatives at
$(1,1)$ are $O(T^{-\rho})$.  Hence the remainder of this part is
$O_{\mathbb P}(T^{1-\rho}\|E_n\|_{\op}^2+T^{-\rho}n^{-1})
=O_{\mathbb P}(n^{-1}T^{1-\rho})$.

For the other eigenvalues, Lemma~\ref{lem:uniform-lperp-expansion} applies
because $T^{1/\alpha}\le T^2$.  At $\eta_{\infty,T}$, its remainder is
$n^{-1}B_T(\eta_{\infty,T})+o_{\mathbb P}(n^{-1}T^{-s})$ for $\rho>1$, where
$n^{-1}T^{-s}\asymp n^{-1}B_T(\eta_{\infty,T})$.  For $\rho<1$ and $\rho=1$,
it is $O_{\mathbb P}(n^{-1}T^{1/\alpha-\rho})$ and
$O_{\mathbb P}(n^{-1}T^{-s}\log T)$, and dividing by $\sigma_{n,T}$ gives
$O_{\mathbb P}(T^{1/\alpha}/\sqrt n)$ and
$O_{\mathbb P}(T^{1/\alpha}\sqrt{\log T}/\sqrt n)$.  For the largest eigenvalue,
dividing the remainder $O_{\mathbb P}(n^{-1}T^{1-\rho})$ by $\sigma_{n,T}$ gives
$O_{\mathbb P}(T/\sqrt n)$ for every $\rho$, which tends to zero because
$T^2/n\to0$.  Since also $1/\alpha<1$, the other two
ratios tend to zero as well, which proves~\eqref{eq:sharp-uniform-loss}.

For~\eqref{eq:derivative-at-local-points}, let
$|\eta-\eta_{\infty,T}|\le r_T$.  The contributions of the largest eigenvalue
to $F_{n,T}$ and $F_{\infty,T}$ differ by
\[
 (\eta-1)^{2T-1}\left|\langle b,P_nb\rangle\widehat\lambda_{n,1}
 \left\{1+\frac{\eta(\widehat\lambda_{n,1}-1)}{\eta-1}\right\}^{2T-1}-1\right|
 =O_{\mathbb P}(n^{-1/2}T^{-\rho}),
\]
by~\eqref{eq:population-top-tail-derivative}
and~\eqref{eq:top-eigen-expansion}, and the other contributions differ by
$O_{\mathbb P}(T^{-1}\sigma_{n,T}+n^{-1}T^{-2}\|u_T\|^2d_T)$
by~\eqref{eq:lower-derivative-uniform}, uniformly over these $\eta$.
By~\eqref{eq:growing-loss-scale-main}, $T^{-1}\sigma_{n,T}$ is at most a
constant times $n^{-1/2}T^{-\rho}$ for $\rho\le1$ and
$n^{-1/2}T^{-(\rho+3)/2}$ for $\rho>1$.  By~\eqref{eq:regularized-remainder-scale},
$n^{-1}T^{-2}\|u_T\|^2d_T$ is $O(n^{-1}T^{-\rho-s}\log T)=O(n^{-1}T^{1-\rho})$
for $\rho\le1$ and $O(n^{-1}T^{-s-1})$ for $\rho>1$.

For~\eqref{eq:sharp-local-loss-increment}, since
$\partial_\eta(L_{n,T}-L_{\infty,T})=-T(F_{n,T}-F_{\infty,T})$, the left-hand side
is at most $Tr_T$ times the supremum of $|F_{n,T}-F_{\infty,T}|$ over the
interval.  The bounds of the previous paragraph are
$O_{\mathbb P}(\sigma_{n,T}+n^{-1}B_T(\eta_{\infty,T}))$, because
$n^{-1/2}T^{-\rho}\lesssim\sigma_{n,T}$ by~\eqref{eq:growing-loss-scale-main},
and the term $n^{-1}T^{-2}\|u_T\|^2d_T$ is $o(\sigma_{n,T})$ for $\rho\le1$
and $O(n^{-1}T^{-s-1})$ for $\rho>1$.  Since $Tr_T\to0$, the left-hand side is
$o_{\mathbb P}(\sigma_{n,T}+n^{-1}B_T(\eta_{\infty,T}))$.
\end{proof}

We now locate $\eta_{n,T}$.  For $\rho>1$, the condition
$T^{\rho+1-2s}/n\to0$ of the next lemma means that the finite-width bias
$n^{-1}B_T(\eta_{\infty,T})$ is of smaller order than $\sigma_{n,T}$,
by~\eqref{eq:common-bias-noise-ratio}.

\begin{lemma}
\label{lem:optimizer-localization}
Suppose $T\to\infty$ and $T^2/n\to0$.  Then $\eta_{n,T}\in(1,2)$ with probability tending to
one.  If $T^{\rho+1-2s}/n\to0$, which always holds for $\rho\le1$, then
\begin{equation}\label{eq:low-rho-localization}
  |\eta_{n,T}-\eta_{\infty,T}|
  =O_{\mathbb P}\left(\frac{1+T^{(\rho-3)/2}}{\sqrt n}\right).
\end{equation}
If $\rho>1$, then
\begin{equation}\label{eq:high-rho-coarse-localization}
 |\eta_{n,T}-\eta_{\infty,T}|=O_{\mathbb P}(T^{-1}\log T).
\end{equation}
In every case,
\begin{equation}\label{eq:optimizer-loss-negligible}
 \begin{aligned}
 L_{\infty,T}(\eta_{n,T})-L_{\infty,T}(\eta_{\infty,T})
 &=o_{\mathbb P}(\sigma_{n,T}+n^{-1}B_T(\eta_{\infty,T})),\\
 L_{n,T}(\eta_{\infty,T})-L_{n,T}(\eta_{n,T})
 &=o_{\mathbb P}(\sigma_{n,T}+n^{-1}B_T(\eta_{\infty,T})).
 \end{aligned}
\end{equation}
\end{lemma}

\begin{proof}
We first bound the distance from $\eta_{n,T}$ to $\eta_{\infty,T}$.  When
$T^{\rho+1-2s}/n\to0$, which holds for every $\rho\le1$, we compare the signs of
$F_{n,T}$ at two points near $\eta_{\infty,T}$, using~\eqref{eq:derivative-at-local-points}.
For $\rho>1$, we use the exact form of the contribution of the largest
eigenvalue to $F_{n,T}$.  Both arguments show that
$\eta_{n,T}\in(1,2)$ with probability tending to one.  Finally, we show that the two loss
differences in the lemma are negligible.  

\medskip
\noindent\textbf{Step 1: Bracket $\eta_{n,T}$ when $T^{\rho+1-2s}/n\to0$.} For $\rho\le1$, $\rho+1-2s<2$, so $T^{\rho+1-2s}/n\to0$ follows from
$T^2/n\to0$.  For~\eqref{eq:low-rho-localization}, let $M>0$ and consider the two points
\begin{equation*}
 \eta_{\infty,T}\pm\frac{M\{1+T^{(\rho-3)/2}\}}{\sqrt n}.
\end{equation*}
Since $T\{1+T^{(\rho-3)/2}\}/\sqrt n=T/\sqrt n+\sqrt{T^{\rho-1}/n}$ and
$T^{\rho-1}\le T^{\rho+1-2s}$, both points lie within $o(T^{-1})$ of
$\eta_{\infty,T}$, and in $(1,2)$ by Lemma~\ref{lem:eta-infty}.  Integrating~\eqref{eq:population-derivative-near-root}
shows that $F_{\infty,T}$ is at least
$cMT^{-\rho}\{1+T^{(\rho-3)/2}\}/\sqrt n$ at the left point and at most the
negative of this bound at the right point.

To bound $F_{n,T}-F_{\infty,T}$ at the two points uniformly in $M$, let $r_T$
be the geometric mean of $T^{-1}$ and $\{1+T^{(\rho-3)/2}\}/\sqrt n$, so that
$r_T=o(T^{-1})$ and both points lie within $r_T$ of $\eta_{\infty,T}$ for
large $n$.  The terms with $n^{-1}$ in~\eqref{eq:derivative-at-local-points}
are smaller than the corresponding terms with $n^{-1/2}$ by the factors
$T/\sqrt n$ and $\sqrt{T^{\rho+1-2s}/n}$.  So~\eqref{eq:derivative-at-local-points}
with this $r_T$ gives
$|F_{n,T}-F_{\infty,T}|=O_{\mathbb P}(T^{-\rho}\{1+T^{(\rho-3)/2}\}/\sqrt n)$
uniformly for $|\eta-\eta_{\infty,T}|\le r_T$.  This $O_{\mathbb P}$ bound does not depend on $M$, because $r_T$ does not.
Hence for every $\varepsilon>0$ there is $M$ such that $F_{n,T}$ is positive
at the left point and negative at the right point with probability at least
$1-\varepsilon$ for all large $n$.  As $F_{n,T}$ is decreasing, $\eta_{n,T}$
then lies between the two points and hence in $(1,2)$.

\medskip
\noindent\textbf{Step 2: Locate $\eta_{n,T}$ for $\rho>1$.} On the event that $\widehat\lambda_{n,1}$ is the only eigenvalue of $A_n$
above $h_0$,
\begin{equation}\label{eq:exact-leading-derivative-decomposition}
 F_{n,T}(\eta)=\langle b,P_nb\rangle\widehat\lambda_{n,1}
 (1-\eta\widehat\lambda_{n,1})^{2T-1}+F^{\perp}_{n,T}(\eta).
\end{equation}
By~\eqref{eq:top-eigen-expansion},
$\langle b,P_nb\rangle\widehat\lambda_{n,1}=1+o_{\mathbb P}(1)$, and
$T|\widehat\lambda_{n,1}-1|=o_{\mathbb P}(1)$ because $T^2/n\to0$.  At $\eta=2$, the first term
in~\eqref{eq:exact-leading-derivative-decomposition} is
$-1+o_{\mathbb P}(1)$, while~\eqref{eq:lower-derivative-two-sided} gives
$F^\perp_{n,T}(2)=o_{\mathbb P}(1)$.  So $F_{n,T}(2)<0$.  At the point $\eta=2-(\rho+1)T^{-1}\log T$,
\begin{equation*}
 |1-\eta\widehat\lambda_{n,1}|^{2T-1}
 =\left\{1-(\rho+1)T^{-1}\log T+o_{\mathbb P}(T^{-1})\right\}^{2T-1}
 =O_{\mathbb P}(T^{-2(\rho+1)}),
\end{equation*}
so the first term in~\eqref{eq:exact-leading-derivative-decomposition} is
$o_{\mathbb P}(T^{-\rho-1})$, whereas~\eqref{eq:lower-derivative-two-sided}
bounds $F^{\perp}_{n,T}(\eta)$ below by $c\{T^{-\rho-1}+n^{-1}T^{-s-1}\}$.
Thus $F_{n,T}(2-(\rho+1)T^{-1}\log T)>0$ with probability tending to one, and
$\eta_{n,T}$ lies in the interval $(2-(\rho+1)T^{-1}\log T,2)$.  By
Lemma~\ref{lem:eta-infty}, this interval also contains $\eta_{\infty,T}$ for
large $T$, which proves~\eqref{eq:high-rho-coarse-localization} and
$\eta_{n,T}\in(1,2)$.

For Step~3, we also bound $(\eta_{n,T}-1)^{2T}$.  On the interval
$(2-(\rho+1)T^{-1}\log T,2)$, both
$\eta-1$ and $\eta\widehat\lambda_{n,1}-1$ exceed
$1/2$, so
\begin{equation*}
 (2T-1)\left|
 \log\frac{\eta_{n,T}-1}{\eta_{n,T}\widehat\lambda_{n,1}-1}\right|
 \le CT|\widehat\lambda_{n,1}-1|=o_{\mathbb P}(1).
\end{equation*}
At $\eta_{n,T}$, \eqref{eq:exact-leading-derivative-decomposition} gives
\begin{equation}\label{eq:root-leading-eigenvalue-amplitude}
 \langle b,P_nb\rangle\widehat\lambda_{n,1}
 (\eta_{n,T}\widehat\lambda_{n,1}-1)^{2T-1}
 =F^{\perp}_{n,T}(\eta_{n,T}).
\end{equation}
Dividing~\eqref{eq:root-leading-eigenvalue-amplitude} by
$\langle b,P_nb\rangle\widehat\lambda_{n,1}=1+o_{\mathbb P}(1)$ and using the
upper bound in~\eqref{eq:lower-derivative-two-sided} gives
$(\eta_{n,T}\widehat\lambda_{n,1}-1)^{2T-1}
=O_{\mathbb P}(T^{-\rho-1}+n^{-1}T^{-s-1})$.  By the bound on the logarithm
above, $(\eta_{n,T}-1)^{2T-1}$ is $e^{o_{\mathbb P}(1)}$ times
$(\eta_{n,T}\widehat\lambda_{n,1}-1)^{2T-1}$, and
$(\eta_{n,T}-1)^{2T}\le(\eta_{n,T}-1)^{2T-1}$ because $1<\eta_{n,T}<2$.
Hence
\begin{equation}\label{eq:high-rho-top-power}
 (\eta_{n,T}-1)^{2T}
 =O_{\mathbb P}(T^{-\rho-1}+n^{-1}T^{-s-1}).
\end{equation}

\medskip
\noindent\textbf{Step 3: Bound the two loss differences.} By~\eqref{eq:common-bias-noise-ratio}, every sequence has a subsequence on
which either $T^{\rho+1-2s}/n\to0$, or $\rho>1$ and
$n^{-1}B_T(\eta_{\infty,T})/\sigma_{n,T}$ is bounded below by a positive
constant, that is, $n\le CT^{\rho+1-2s}$.  It suffices to
prove~\eqref{eq:optimizer-loss-negligible} along each such subsequence.

Suppose first $T^{\rho+1-2s}/n\to0$.  By~\eqref{eq:low-rho-localization},
$\eta_{n,T}$ lies within $o_{\mathbb P}(T^{-1})$ of $\eta_{\infty,T}$, where
$L''_{\infty,T}\asymp T^{1-\rho}$ by
\eqref{eq:population-derivative-near-root}.  Taylor's theorem gives
\begin{equation}\label{eq:centered-population-optimizer-penalty}
 L_{\infty,T}(\eta_{n,T})-L_{\infty,T}(\eta_{\infty,T})
 =O_{\mathbb P}\left(\frac{T^{1-\rho}+T^{-2}}n\right).
\end{equation}
Convexity gives the deterministic inequality
\begin{equation}\label{eq:finite-reverse-gain-convexity}
 0\le L_{n,T}(\eta_{\infty,T})-L_{n,T}(\eta_{n,T})
 \le T|F_{n,T}(\eta_{\infty,T})|
       |\eta_{n,T}-\eta_{\infty,T}|.
\end{equation}
By~\eqref{eq:derivative-at-local-points} at $\eta_{\infty,T}$
and~\eqref{eq:low-rho-localization}, the right-hand side is also
$O_{\mathbb P}((T^{1-\rho}+T^{-2})/n)$.  Divided by $\sigma_{n,T}$, this
bound is $O(T/\sqrt n)$ for $\rho\le1$, and at most
$C\{T^{(3-\rho)/2}+T^{(\rho-3)/2}\}/\sqrt n$ for $\rho>1$, which tends to
zero because $T^2/n\to0$ and $T^{\rho+1-2s}/n\to0$.

Suppose next that $\rho>1$ and $n\le CT^{\rho+1-2s}$.  Then
$n^{-1}B_T(\eta_{\infty,T})\asymp n^{-1}T^{-s}$, and $\rho+1-2s>2$ since $T^2/n\to0$.  Writing
$L_{\infty,T}(\eta)=\frac12(1-\eta)^{2T}+L^\perp_{\infty,T}(\eta)$ and integrating
$\partial_\eta L^\perp_{\infty,T}=-TF^\perp_{\infty,T}$ gives
\begin{equation*}
 L_{\infty,T}(\eta_{n,T})-L_{\infty,T}(\eta_{\infty,T})
 =\frac12\{(\eta_{n,T}-1)^{2T}-(\eta_{\infty,T}-1)^{2T}\}
 -T\int_{\eta_{\infty,T}}^{\eta_{n,T}}
 F^{\perp}_{\infty,T}(u)\,du .
\end{equation*}
By~\eqref{eq:high-rho-top-power}, \eqref{eq:population-top-tail-loss},
\eqref{eq:high-rho-coarse-localization} and
$\sup_{1\le u\le2}F^{\perp}_{\infty,T}(u)\lesssim T^{-\rho-1}$,
\begin{equation}\label{eq:bias-regime-population-penalty}
 L_{\infty,T}(\eta_{n,T})-L_{\infty,T}(\eta_{\infty,T})
 =O_{\mathbb P}(T^{-\rho-1}\log T+n^{-1}T^{-s-1}).
\end{equation}
Divided by $n^{-1}T^{-s}$, this is at most
$C(T^{-s}\log T+T^{-1})\to0$.  By~\eqref{eq:finite-reverse-gain-convexity},
\eqref{eq:derivative-at-local-points} at $\eta_{\infty,T}$
and~\eqref{eq:high-rho-coarse-localization},
\begin{equation*}
 L_{n,T}(\eta_{\infty,T})-L_{n,T}(\eta_{n,T})
 =O_{\mathbb P}\left[\log T\left\{
 \frac{T^{-\rho}+T^{-(\rho+3)/2}}{\sqrt n}
 +\frac{T^{1-\rho}+T^{-s-1}}n\right\}\right].
\end{equation*}
Since $\sqrt n\le CT^{(\rho+1)/2-s}$, dividing by $n^{-1}T^{-s}$ gives
\begin{equation*}
 \frac{L_{n,T}(\eta_{\infty,T})-L_{n,T}(\eta_{n,T})}{n^{-1}T^{-s}}
 =O_{\mathbb P}\bigl\{(T^{-(\rho-1)/2}+T^{1-\rho+s}+T^{-1})\log T\bigr\},
\end{equation*}
which tends to zero because $\rho>1$ and because $\rho+1-2s>2$ gives $1-\rho+s<-s$.
\end{proof}

\begin{proof}[Proof of Theorem~\ref{thm:growing-fast-transfer-main}]
We have
\begin{equation*}
 L_{n,T}(\eta_{n,T})-L_{\infty,T}(\eta_{\infty,T})
 =\{L_{n,T}(\eta_{\infty,T})-L_{\infty,T}(\eta_{\infty,T})\}
 -\{L_{n,T}(\eta_{\infty,T})-L_{n,T}(\eta_{n,T})\}.
\end{equation*}
By Proposition~\ref{prop:sharp-loss-derivative-expansion}, the first
bracket is
$Z_{n,T}+n^{-1}B_T(\eta_{\infty,T})+o_{\mathbb P}(\sigma_{n,T}+n^{-1}B_T(\eta_{\infty,T}))$,
and by Lemma~\ref{lem:optimizer-localization} the second is
$o_{\mathbb P}(\sigma_{n,T}+n^{-1}B_T(\eta_{\infty,T}))$.  This
proves~\eqref{eq:growing-shifted-main}.
Lemma~\ref{lem:optimizer-localization} also gives
$\mathbb P\{\eta_{n,T}\in(1,2)\}\to1$
and~\eqref{eq:growing-transfer-penalty-main}.
Corollary~\ref{cor:sharp-loss-kernel-fluctuations} gives
$Z_{n,T}/\sigma_{n,T}\Rightarrow\cN(0,1)$, \eqref{eq:loss-kernel-variance}
and~\eqref{eq:sharp-loss-kernel-scale} give~\eqref{eq:growing-loss-scale-main},
and \eqref{eq:quadratic-trace-limit} with $\eta_{\infty,T}\to2$ gives~\eqref{eq:quadratic-correction-asymptotic-main}.
Since $Z_{n,T}/\sigma_{n,T}\Rightarrow\cN(0,1)$ and $B_T\ge0$, \eqref{eq:growing-shifted-main} gives~\eqref{eq:growing-loss-rates-main}.
\end{proof}

\subsubsection{The optimal loss}

We now find the asymptotics of the optimal loss when the width is much larger
than $T^{1/\alpha}$.  Write
\begin{equation*}
 c_0=\frac{c(\rho)}{2^{\rho+1}},
 \qquad
 c_1=\frac{\|w^\star\|^2c(s)}{2^{s+1}}\quad(\rho>1),
 \qquad
 \ell(k,T)=c_0T^{-\rho}+c_1k^{-1}T^{-s},
\end{equation*}
with $c$ as in~\eqref{eq:sgd-memory}, and recall the constant $c_2$ of
Lemma~\ref{lem:uniform-lperp-expansion}.
By~\eqref{eq:power-law-sum-equivalent} with $u=\beta$ and $t=2T$, uniformly
for $\eta\in[1,2]$,
\begin{equation}\label{eq:compute-population-loss-constant}
 L^\perp_{\infty,T}(\eta)
 =c_0\left(\frac2\eta\right)^\rho T^{-\rho}\{1+o(1)\}.
\end{equation}
Similarly, for $\rho>1$, \eqref{eq:quadratic-trace-limit} gives, uniformly for
$\eta\in[1,2]$,
\begin{equation}
 \frac{B_T(\eta)}k
 =c_1\left(\frac2\eta\right)^s k^{-1}T^{-s}\{1+o(1)\}.
 \label{eq:compute-finite-loss-constant}
\end{equation}

\begin{lemma}
\label{lem:compute-optimized-loss}
Suppose $k,T\to\infty$ and $T^{1/\alpha}/k\to0$.  Let $\delta\in(0,1]$ depend on
$k$ and $T$, with $k^{-1/2}=o(\delta)$ and $T\delta-\rho\log T\to\infty$.  For
instance, $\delta$ may be fixed.  Uniformly for $\eta\in[1,2-\delta]$,
\begin{equation}\label{eq:compute-loss-at-one-appendix}
 L_{k,T}(\eta)=
 \begin{cases}
  c_0(2/\eta)^\rho T^{-\rho}\{1+o_{\mathbb P}(1)\},&0<\rho<1,\\
  c_0(2/\eta)T^{-1}+c_2(2/\eta)^sk^{-1}T^{-s}\log T
   +o_{\mathbb P}(T^{-1}+k^{-1}T^{-s}\log T),&\rho=1,\\
  c_0(2/\eta)^\rho T^{-\rho}+c_1(2/\eta)^sk^{-1}T^{-s}
   +o_{\mathbb P}\{\ell(k,T)\},&\rho>1.
 \end{cases}
\end{equation}
The optimal loss satisfies
\begin{equation}\label{eq:compute-low-rho-optimized-loss}
 L_{k,T}(\eta_{k,T})=
 \begin{cases}
  c_0T^{-\rho}\{1+o_{\mathbb P}(1)\},&0<\rho<1,\\
  \{c_0T^{-1}+c_2k^{-1}T^{-s}\log T\}
  \{1+o_{\mathbb P}(1)\},&\rho=1,
 \end{cases}
\end{equation}
\begin{equation}\label{eq:compute-optimized-loss-appendix}
 L_{k,T}(\eta_{k,T})=\ell(k,T)\{1+o_{\mathbb P}(1)\},
 \qquad\rho>1.
\end{equation}
\end{lemma}

\begin{proof}
The loss $L_{k,T}$ is $L^\perp_{k,T}$ plus the nonnegative contribution of
the largest eigenvalue.  We first show that
$L^\perp_{k,T}(\eta)$ equals the right-hand side
of~\eqref{eq:compute-loss-at-one-appendix} uniformly for $\eta\in[1,2]$.  By Lemma~\ref{lem:uniform-lperp-expansion},
\eqref{eq:compute-population-loss-constant}
and~\eqref{eq:compute-finite-loss-constant}, it suffices to show that
$\sup_{\eta\in[1,2]}|Z^\perp_{k,T}(\eta)|$ is of smaller order than the
deterministic terms, and that for $\rho<1$ so is the term
$O_{\mathbb P}(k^{-1}T^{1/\alpha-\rho})$ in~\eqref{eq:uniform-lower-loss-low-rho}.
By~\eqref{eq:lower-linear-random-supremum},
$\sup_{\eta\in[1,2]}|Z^\perp_{k,T}(\eta)|=O_{\mathbb P}(\sigma_{k,T})$.  For $\rho\le1$, \eqref{eq:growing-loss-scale-main} gives $\sigma_{k,T}\lesssim k^{-1/2}T^{-\rho}\sqrt{\log T}=o(T^{-\rho})$, as $\log T/k\to0$. For $\rho<1$, also $k^{-1}T^{1/\alpha-\rho}=o(T^{-\rho})$. For $\rho>1$, $\sigma_{k,T}=o(T^{-\rho}+k^{-1}T^{-s})$ by~\eqref{eq:common-bias-noise-ratio}.

As $k^{-1/2}=o(\delta)$, Lemma~\ref{lem:top-eigen-below-edge} bounds the contribution of the largest eigenvalue on $[1,2-\delta]$ by $Ce^{-T\delta}$, which is $o(T^{-\rho})$ because $T\delta-\rho\log T\to\infty$.  This proves~\eqref{eq:compute-loss-at-one-appendix}.

For the optimal loss, the deterministic terms in the expansion of
$L^\perp_{k,T}(\eta)$ are positive and decrease in $\eta$, so their infimum
over $[1,2]$ is attained at $\eta=2$, where they equal $c_0T^{-\rho}$,
$c_0T^{-1}+c_2k^{-1}T^{-s}\log T$ or $\ell(k,T)$.  Since
$L_{k,T}\ge L^\perp_{k,T}$ and $\eta_{k,T}\in[1,2]$, the lower bound
follows.  For the upper bound, take $\delta=k^{-1/4}+(\rho+1)T^{-1}\log T$, which
satisfies the conditions above.  Then $L_{k,T}(\eta_{k,T})\le L_{k,T}(2-\delta)$,
and~\eqref{eq:compute-loss-at-one-appendix} at $2-\delta$ gives the values at
$2$ because $\delta\to0$.
\end{proof}

\subsection{Sharpness of the quadratic horizon condition}
\label{app:quadratic-horizon-sharpness}

We prove Proposition~\ref{prop:quadratic-horizon-sharpness}, which shows
that the condition $T^2/n\to0$ of
Theorem~\ref{thm:growing-fast-transfer-main} cannot be replaced by
$T^q/n\to0$ for any $q<2$.

\begin{proposition}[Sharpness of $T^2/n\to0$]
\label{prop:quadratic-horizon-sharpness}
Suppose Assumption~\ref{assump:source-capacity} holds, and let
$T=\lfloor n^\gamma\rfloor$ with $\gamma>1/2$.  Then
$
 \liminf_{n\to\infty}\mathbb P\{\eta_{n,T}=2\}>0.
$
Moreover,
$|L_{n,T}(\eta_{n,T})-L_{\infty,T}(\eta_{\infty,T})|\to0$ in probability,
whereas on the event $\{\eta_{n,T}=2\}$,
\[
 L_{\infty,T}(\eta_{n,T})-L_{\infty,T}(\eta_{\infty,T})\longrightarrow\frac12.
\]
Consequently, for every fixed $q<2$ there is a sequence of horizons satisfying $T^q/n\to0$ along which $\mathbb P\{\eta_{n,T}=2\}$ stays bounded away from zero.
\end{proposition}

The next lemma shows that $\eta_{n,T}=2$ with probability bounded away from zero when $T$ is of order at least $\sqrt n\log n$. Appendix~\ref{app:compute-optimal-transfer} also uses this lemma.

\begin{lemma}
\label{lem:compute-long-horizon-endpoint}
Suppose Assumption~\ref{assump:source-capacity} holds, $n,T\to\infty$, and
\begin{equation}\label{eq:compute-endpoint-horizon-condition}
 \liminf_{n\to\infty}\frac{T}{\sqrt n\log n}>0.
\end{equation}
With probability bounded away from zero, the loss $L_{n,T}$ is strictly
decreasing on $[1,2]$.  On this event,
$\eta_{n,T}=2$, and $2$ is also the minimizer of $L_{n,T}$ over every grid
in $[1,2]$ that contains $2$.   Moreover, for each fixed $n$, with positive
probability, $L_{n,T}$ is strictly decreasing on $[1,2]$ simultaneously for
all $T\ge1$.
\end{lemma}

\begin{proof}
Since $L_{n,T}'=-TF_{n,T}$ and $F_{n,T}$ is decreasing
(Appendix~\ref{app:fixed-horizon}), $F_{n,T}(2)>0$ implies that $L_{n,T}$ is
strictly decreasing on $[1,2]$.  We write $F_{n,T}$ in terms of the
$n\times n$ matrix $W_n\Sigma W_n^\top$, whose nonzero eigenvalues are those
of $A_n$.  Let $u=W_n\Sigma^{1/2}b$.  Since
$A_n(I-\eta A_n)^{2T-1}
=\Sigma^{1/2}W_n^\top(I-\eta W_n\Sigma W_n^\top)^{2T-1}W_n\Sigma^{1/2}$,
\begin{equation*}
 F_{n,T}(\eta)
 =\langle b,A_n(I-\eta A_n)^{2T-1}b\rangle
 =u^\top(I-\eta W_n\Sigma W_n^\top)^{2T-1}u.
\end{equation*}
In an eigenbasis of $W_n\Sigma W_n^\top$, $F_{n,T}(2)$ is a sum of one term
for each eigenvalue, and the terms of the eigenvalues below $1/2$ are
nonnegative.  Let $C$ be the constant of
Lemma~\ref{lem:compute-small-dual-eigenvalues}, so that at least $cn$
eigenvalues lie in $[0,Cn^{-\alpha}]$ with probability tending to one. 

\medskip
\noindent\textbf{Step 1: The contribution of the small eigenvalues.} Let $\Pi=\mathbf1_{[0,Cn^{-\alpha}]}(W_n\Sigma W_n^\top)$.  Condition on the rank-one
matrices $(W_ne_j)(W_ne_j)^\top$, $j\ge1$.  They determine
$W_n\Sigma W_n^\top=\sum_j\lambda_j(W_ne_j)(W_ne_j)^\top$ and hence $\Pi$.
Conditionally, the columns $W_ne_j$ have independent uniformly random signs,
so $\Pi u=\sum_j\sqrt{\lambda_j}b_j\Pi W_ne_j$ is a Rademacher sum,
with
\begin{equation*}
 \E\!\left[\|\Pi u\|^2\mid((W_ne_j)(W_ne_j)^\top)_j\right]
 =\tr\left\{\Pi\sum_{j\ge1}\lambda_jb_j^2(W_ne_j)(W_ne_j)^\top\right\}.
\end{equation*}
For an integer $K\ge2$, the $(K-1)n\times n$ matrix with rows
$\sqrt n(W_ne_j)^\top$, $n<j\le Kn$, has independent standard Gaussian
entries.  For a fixed $K$ large enough, Vershynin~\citep[Theorem~4.6.1]{vershynin2026high} with
$t=\sqrt n$ bounds its smallest singular value below by $\sqrt n$ with probability tending
to one, and then $\sum_{n<j\le Kn}(W_ne_j)(W_ne_j)^\top\succeq I_n$.  Since $\lambda_jb_j^2=j^{-\alpha-\beta}\ge(Kn)^{-\alpha-\beta}$ for
$j\le Kn$, it follows that
\begin{equation}\label{eq:compute-signal-covariance-lower-bound}
 \sum_{j\ge1}\lambda_jb_j^2(W_ne_j)(W_ne_j)^\top
 \succeq cn^{-\alpha-\beta}I_n
\end{equation}
with probability tending to one.  By the choice of $C$, $\tr\Pi\ge cn$ with
probability tending to one.  On both events, the conditional mean above is at
least $cn^{1-\alpha-\beta}=cn^{-\alpha(\rho+1)}$.  Every Rademacher sum $V$
in $\mathbb R^n$ satisfies $\E\|V\|^4\le3(\E\|V\|^2)^2$, so the
Paley--Zygmund inequality~\citep{paley1932note} gives
\begin{equation}\label{eq:compute-low-spectrum-signal-mass}
 \|\Pi u\|^2\ge cn^{-\alpha(\rho+1)}
\end{equation}
with conditional probability bounded away from zero.  Since $\log(1-x)\ge-2x$ for $0\le x\le1/2$, on this event and for large
$n$, the eigenvalues in $[0,Cn^{-\alpha}]$ contribute to $F_{n,T}(2)$ at
least
\begin{equation*}
 (1-2Cn^{-\alpha})^{2T-1}\|\Pi u\|^2
 \ge e^{-4C(2T-1)/n^\alpha}\|\Pi u\|^2
 \ge e^{-8CT/n^\alpha}cn^{-\alpha(\rho+1)}.
\end{equation*}

\medskip
\noindent\textbf{Step 2: The contribution of the largest eigenvalue.} By~\eqref{eq:compute-endpoint-horizon-condition}, we may fix $a>0$ such that
$aT/(\sqrt n\log n)>\alpha(\rho+1)+1$ for all large $n$.  Then
$e^{-aT/\sqrt n}$ is smaller than $n^{-\alpha(\rho+1)}$ by more than the
factor $n$.  Let $\widehat\lambda_{n,2}$ be the second largest eigenvalue of
$A_n$, and let $\lambda_2<h_0<1/2$ be the constant of
Appendix~\ref{app:sharp-growing}.  By~\eqref{eq:top-eigen-expansion},
$\sqrt n(\widehat\lambda_{n,1}-1)\Rightarrow\cN(0,2)$, and Weyl's inequality~\citep[Section~1.3]{tao2012topics}
and Lemma~\ref{lem:sample-covariance-basic} give
$\widehat\lambda_{n,2}\le\lambda_2+\|E_n\|_{\op}=\lambda_2+o_{\mathbb P}(1)$.
Hence the event
\begin{equation}\label{eq:compute-below-edge-top-eigenvalue}
 \frac34\le\widehat\lambda_{n,1}\le1-\frac a{\sqrt n},
 \qquad \widehat\lambda_{n,2}\le h_0
\end{equation}
has probability tending to $\Phi(-a/\sqrt2)>0$.  This event depends only on
the eigenvalues of $W_n\Sigma W_n^\top$, and hence only on the rank-one
matrices.  Its intersection with~\eqref{eq:compute-low-spectrum-signal-mass}
therefore has probability bounded away from zero.

On this intersection, the eigenvalues other than $\widehat\lambda_{n,1}$ are
at most $h_0<1/2$, so their terms are nonnegative.  Since
$-1+2a/\sqrt n\le1-2\widehat\lambda_{n,1}\le-1/2$, the term of
$\widehat\lambda_{n,1}$ is at least
$-\|u\|^2(1-2a/\sqrt n)^{2T-1}\ge-\|u\|^2e^{-2aT/\sqrt n}$, where
$\|u\|^2=\langle b,A_nb\rangle\le\|b\|^2$ because
$\widehat\lambda_{n,1}\le1$.  It remains to compare $\|b\|^2e^{-2aT/\sqrt n}$ with the lower bound of
Step~1.  Since $\alpha>1$, we have $8CT/n^\alpha\le aT/\sqrt n$ for large
$n$, so by the choice of $a$,
\begin{equation*}
 \log\frac{e^{-8CT/n^\alpha}\,cn^{-\alpha(\rho+1)}}
 {\|b\|^2e^{-2aT/\sqrt n}}
 \ge\frac{aT}{\sqrt n}-\alpha(\rho+1)\log n+\log\frac{c}{\|b\|^2}
 \ge\log n+\log\frac{c}{\|b\|^2}
 \longrightarrow\infty.
\end{equation*}
Hence $F_{n,T}(2)>0$ on this intersection for all sufficiently
large $n$, and the first claim follows because the intersection has
probability bounded away from zero.

\medskip
\noindent\textbf{Step 3: All horizons at a fixed width.} Now fix $n$, and choose $J$ such that $\sum_{j>J}\lambda_j<1/4$.  Consider
the events
\begin{equation*}
 \Bigl\|\sum_{j\le J}\lambda_j(W_ne_j)(W_ne_j)^\top\Bigr\|_{\op}<\frac14,
 \qquad
 \tr\sum_{j>J}\lambda_j(W_ne_j)(W_ne_j)^\top<\frac14.
\end{equation*}
The first has positive probability, because the Gaussian vector
$(W_ne_j)_{j\le J}$ lies in every neighborhood of $0$ with positive
probability.  The second is independent of the first and has positive probability by Markov's inequality, as $\E\|W_ne_j\|^2=1$.  On
their intersection, $\|W_n\Sigma W_n^\top\|_{\op}<1/2$, so
$I-\eta W_n\Sigma W_n^\top$ is positive definite for every $\eta\in[1,2]$.
Since $u\sim\cN(0,n^{-1}\sum_j\lambda_jb_j^2I_n)$ is nonzero almost surely,
$F_{n,T}(\eta)>0$ for every $\eta\in[1,2]$ and every $T\ge1$.
\end{proof}

\begin{proof}[Proof of Proposition~\ref{prop:quadratic-horizon-sharpness}]
Since $\gamma>1/2$, $T/(\sqrt n\log n)\to\infty$, and
Lemma~\ref{lem:compute-long-horizon-endpoint} gives the first claim.
For the second claim, $0\le L_{n,T}(\eta_{n,T})\le L_{n,T}(1)\to0$ in
probability by~\eqref{eq:compute-stable-loss-vanishes}, and
$L_{\infty,T}(\eta_{\infty,T})\to0$ by~\eqref{eq:population-loss-order}.  By dominated convergence,
\[
 L_{\infty,T}(2)
 =\frac12+\frac12\sum_{j\ge2}j^{-\beta}(1-2j^{-\alpha})^{2T}
 \longrightarrow\frac12,
\]
which proves the third claim.  Finally, given $q<2$, choose $\gamma>1/2$ with $\gamma q<1$.  Then $T^q/n\to0$, and the first claim applies at this $\gamma$.
\end{proof}

\clearpage

\section{Fast transfer at prescribed training horizons}\label{app:prescribed-horizon-proofs}

\subsection{Fast transfer with rate separation under joint width-horizon scaling}\label{app:native-horizon-transfer}

We prove Remark~\ref{rem:native-grid-proximity-main} and
Proposition~\ref{prop:native-horizon-transfer-main}.  We first describe the
infinite-width loss and the loss of a width-$k$ model, then find the optimal
polynomial rates of direct tuning and of transfer, and finally compare
these rates and the losses themselves.

\begin{lemma}
\label{lem:native-population-geometry}
There are constants $c,C,C_0>0$ such that for all large $T$:
\begin{enumerate}[label={\rm(\roman*)}]
 \item If $1\le\eta\le\eta_{\infty,T}$ and
 $T(\eta_{\infty,T}-\eta)\ge C_0$, then
 \begin{equation}\label{eq:native-population-left}
  cT^{-\rho}(\eta_{\infty,T}-\eta)
  \le L_{\infty,T}(\eta)-L_{\infty,T}(\eta_{\infty,T})
  \le CT^{-\rho}(\eta_{\infty,T}-\eta).
 \end{equation}
 \item If $\eta_{\infty,T}\le\eta\le2$ and
 $T(\eta-\eta_{\infty,T})\ge C_0$, then
 \begin{equation}\label{eq:native-population-right}
  L_{\infty,T}(\eta)-L_{\infty,T}(\eta_{\infty,T})
  \ge cT^{-\rho}(\eta-\eta_{\infty,T}).
 \end{equation}
 \item For each fixed $C_1>0$, uniformly for
 $|\eta-\eta_{\infty,T}|\le C_1T^{-1}$,
 \begin{equation}\label{eq:native-population-local}
  L_{\infty,T}(\eta)-L_{\infty,T}(\eta_{\infty,T})
  \asymp T^{1-\rho}(\eta-\eta_{\infty,T})^2.
 \end{equation}
 \item If a uniform grid on $[1,2]$ has $G=G_T$ intervals and
 $G^{-1}\gg(\log T)/T$, then $2-G^{-1}$ minimizes $L_{\infty,T}$ over the
 grid, and
 \begin{equation}\label{eq:native-population-coarse}
  L_{\infty,T}(2-G^{-1})-L_{\infty,T}(\eta_{\infty,T})\asymp T^{-\rho}G^{-1}.
 \end{equation}
\end{enumerate}
\end{lemma}

\begin{proof}
Recall that $L_{\infty,T}(\eta)=\frac12(1-\eta)^{2T}+L^\perp_{\infty,T}(\eta)$,
$F_{\infty,T}(\eta)=(1-\eta)^{2T-1}+F^\perp_{\infty,T}(\eta)$ and
$L_{\infty,T}'=-TF_{\infty,T}$.  On $[1,2]$, the first term of $F_{\infty,T}$
is nonpositive and $F^\perp_{\infty,T}\asymp T^{-\rho-1}$ uniformly,
by Lemma~\ref{lem:Wu}, and at $\eta_{\infty,T}$ the two terms cancel.  As
$L_{\infty,T}$ is convex, $F_{\infty,T}$ is nonincreasing.

(i) Let $\eta\le\eta_{\infty,T}-C_0/(2T)$.  Since $\eta_{\infty,T}-1\le1$,
\begin{equation*}
 (\eta-1)^{2T-1}
 \le(\eta_{\infty,T}-1)^{2T-1}\{1-(\eta_{\infty,T}-\eta)\}^{2T-1}
 \le e^{-C_0/2}F^\perp_{\infty,T}(\eta_{\infty,T}).
\end{equation*}
If $C_0$ is large enough, it follows that
$cT^{-\rho-1}\le F_{\infty,T}(\eta)\le CT^{-\rho-1}$.  On
$[\eta_{\infty,T}-C_0/(2T),\eta_{\infty,T}]$, we have
$0\le F_{\infty,T}\le CT^{-\rho-1}$.  If $T(\eta_{\infty,T}-\eta)\ge C_0$, the
interval $[\eta,\eta_{\infty,T}-C_0/(2T)]$ covers at least half of
$[\eta,\eta_{\infty,T}]$,
and integrating $TF_{\infty,T}$ over $[\eta,\eta_{\infty,T}]$
proves~\eqref{eq:native-population-left}.

(ii) For $u\ge\eta_{\infty,T}$, keeping only the first term of
$L_{\infty,T}''=-TF_{\infty,T}'$ and
using~\eqref{eq:population-top-tail-derivative},
\begin{equation*}
 L_{\infty,T}''(u)\ge T(2T-1)(u-1)^{2T-2}
 \ge T(2T-1)(\eta_{\infty,T}-1)^{2T-2}\ge cT^{1-\rho}.
\end{equation*}
Since $L_{\infty,T}'(\eta_{\infty,T})=0$, Taylor's formula gives
$L_{\infty,T}(\eta)-L_{\infty,T}(\eta_{\infty,T})\ge
cT^{1-\rho}(\eta-\eta_{\infty,T})^2$, which
implies~\eqref{eq:native-population-right} when
$T(\eta-\eta_{\infty,T})\ge C_0$.

(iii) By~\eqref{eq:population-derivative-near-root},
$L_{\infty,T}''=-TF_{\infty,T}'\asymp T^{1-\rho}$ uniformly for
$|u-\eta_{\infty,T}|\le C_1T^{-1}$, and~\eqref{eq:native-population-local}
follows from Taylor's formula.

(iv) By Lemma~\ref{lem:eta-infty},
$2-\eta_{\infty,T}=O((\log T)/T)=o(G^{-1})$, so
$\eta_{\infty,T}-(2-G^{-1})=G^{-1}\{1+o(1)\}$, which is much larger than
$T^{-1}$.  Part~(i) therefore implies~\eqref{eq:native-population-coarse}.  Since
$L_{\infty,T}$ is convex and $\eta_{\infty,T}\in(2-G^{-1},2)$, the minimizer of
$L_{\infty,T}$ over the grid is $2-G^{-1}$ or $2$.  Finally, $L_{\infty,T}(2)\ge\frac12$,
whereas $L_{\infty,T}(2-G^{-1})\to0$ by~\eqref{eq:native-population-coarse}
and~\eqref{eq:population-loss-order}.
\end{proof}

For a grid that is coarse on the scale $(\log T)/T$, the infinite-width loss
is minimized over the grid at $2-G^{-1}$.  The search at width $k$ selects
the same point as long as $T/(\sqrt k\log T)\to0$: the fluctuation of the
largest eigenvalue of $A_k$, which is $O_{\mathbb P}(k^{-1/2})$, then has a
negligible effect on $[1,2-G^{-1}]$ and is too small to make the endpoint $2$
competitive.  Lemma~\ref{lem:coarse-grid-penultimate} makes this precise; it is used in
the rest of this appendix and in the proof of
Theorem~\ref{thm:compute-optimal-transfer}.

\begin{lemma}
\label{lem:coarse-grid-penultimate}
Suppose $k,T\to\infty$, a uniform grid on $[1,2]$ has $G$ intervals, and
\begin{equation}\label{eq:coarse-grid-width-condition}
 G^{-1}\gg\frac{\log T}{T}.
\end{equation}
If $T/(\sqrt k\log T)\to0$, then the grid point selected at width $k$ is
$2-G^{-1}$ with probability tending to one.  If moreover $\rho>1$, then for
every fixed $N$,
\begin{align}
 L_{k,T}(2-G^{-1})-L_{\infty,T}(\eta_{\infty,T})
 &=\{L_{\infty,T}(2-G^{-1})-L_{\infty,T}(\eta_{\infty,T})\}
   +\frac{B_T(2-G^{-1})}k\nonumber\\
 &\quad+Z^{\perp}_{k,T}(2-G^{-1})
   +o_{\mathbb P}(k^{-1}T^{-s})+o_{\mathbb P}(T^{-N}),
 \label{eq:coarse-grid-expansion}
\end{align}
and the first term is of order $T^{-\rho}G^{-1}$.
\end{lemma}

\begin{proof}
Since $T/(\sqrt k\log T)\to0$, \eqref{eq:top-eigen-expansion} implies $\widehat\lambda_{k,1}-1=O_{\mathbb P}(k^{-1/2})=o_{\mathbb P}(G^{-1})$.
Lemma~\ref{lem:top-eigen-below-edge} with $\delta=G^{-1}$ therefore bounds the
contributions of the largest eigenvalue to $L_{k,T}$, $F_{k,T}$,
$L_{\infty,T}$ and $F_{\infty,T}$ on $[1,2-G^{-1}]$ by $Ce^{-T/G}$, which is
$o(T^{-N})$ for every fixed $N$ by~\eqref{eq:coarse-grid-width-condition}.
Also $T^{1/\alpha}\log T/k\to0$, so Lemma~\ref{lem:uniform-lperp-expansion}
applies,
including~\eqref{eq:lower-derivative-two-sided}.

By~\eqref{eq:lower-derivative-two-sided},
$F_{k,T}(2-G^{-1})\ge c\{T^{-\rho-1}+k^{-1}T^{-s-1}\}-Ce^{-T/G}>0$.  Since $L_{k,T}$ is convex and
$L_{k,T}'=-TF_{k,T}$, the loss decreases on $[1,2-G^{-1}]$, so the selected
grid point is $2-G^{-1}$ or $2$.  It remains to compare the losses at these
two points.  At $2$, the contribution of the largest
eigenvalue is $\frac12\langle b,P_kb\rangle(2\widehat\lambda_{k,1}-1)^{2T}$.
By~\eqref{eq:top-eigen-expansion}, $\langle b,P_kb\rangle\to1$ in probability
and
$2T\log(2\widehat\lambda_{k,1}-1)
=4T(\widehat\lambda_{k,1}-1)\{1+o_{\mathbb P}(1)\}=O_{\mathbb P}(T/\sqrt k)$,
which is $o_{\mathbb P}(\log T)$ because $T/(\sqrt k\log T)\to0$.  So
for every fixed $\varepsilon>0$,
\begin{equation}\label{eq:coarse-grid-endpoint-lower-bound}
 \mathbb P\{L_{k,T}(2)\ge T^{-\varepsilon}\}\longrightarrow1.
\end{equation}
Lemma~\ref{lem:compute-optimized-loss} applies at $2-G^{-1}$ with $\delta=G^{-1}$, because $k^{-1/2}=o(G^{-1})$ and $TG^{-1}/\log T\to\infty$, and~\eqref{eq:compute-loss-at-one-appendix} gives
$L_{k,T}(2-G^{-1})=O_{\mathbb P}(T^{-\rho}+k^{-1}T^{-s}\log T)$, which is
$o_{\mathbb P}(T^{-c})$ for a fixed $c>0$.  Taking $\varepsilon<c$
in~\eqref{eq:coarse-grid-endpoint-lower-bound} shows that $2-G^{-1}$ is
selected with probability tending to one.

Now let $\rho>1$.  By Lemma~\ref{lem:native-population-geometry}(iv), the
first term in~\eqref{eq:coarse-grid-expansion} is of order $T^{-\rho}G^{-1}$.
The contributions of the largest eigenvalue to $L_{k,T}(2-G^{-1})$ and
$L_{\infty,T}(2-G^{-1})$ are $o(T^{-N})$, and~\eqref{eq:uniform-lower-loss}
expands $L^\perp_{k,T}(2-G^{-1})-L^\perp_{\infty,T}(2-G^{-1})$.  Adding these,
we obtain~\eqref{eq:coarse-grid-expansion}.
\end{proof}

\begin{proof}[Proof of Remark~\ref{rem:native-grid-proximity-main}]
Since $T_n^2/n\to0$, Lemma~\ref{lem:coarse-grid-penultimate} with $k=n$,
$T=T_n$ and $G=G_n$ gives $\bar\eta_{n,T_n}=2-G_n^{-1}$.  Lemma~\ref{lem:eta-infty},
\eqref{eq:low-rho-localization} for $\rho\le1$
and~\eqref{eq:high-rho-coarse-localization} for $\rho>1$ show that
$2-\eta_{n,T_n}=O_{\mathbb P}((\log T_n)/T_n)=o_{\mathbb P}(G_n^{-1})$.  Hence
with probability tending to one, $\eta_{n,T_n}>2-G_n^{-1}$ and
\begin{equation*}
 |\bar\eta_{n,T_n}-\eta_{n,T_n}|
 =G_n^{-1}-(2-\eta_{n,T_n})
 =\{1-o_{\mathbb P}(1)\}G_n^{-1}.
 \qedhere
\end{equation*}
\end{proof}

In the rest of this subsection, $0<\gamma<1/2$, $T_k\asymp k^\gamma$, and
Assumption~\ref{ass:native-grid-proximity-main} holds.  Then $T_k^2/k\to0$,
so Theorem~\ref{thm:growing-fast-transfer-main} and the results of
Appendix~\ref{app:sharp-growing} apply at every width $k$ with horizon
$T_k$.  By~\eqref{eq:growing-loss-scale-main},
\begin{equation*}
 \sigma_{k,T_k}=k^{-\frac12-\gamma p(\rho)+o(1)},
 \qquad\text{where }
 p(\rho)=\min\left\{\rho,\frac{\rho+1}2\right\}.
\end{equation*}
If $\rho<1/\gamma+s$, then $\gamma(\rho-1)<1$ and $\gamma(\rho-s)<1$, so the fluctuation is of smaller order than $L_{\infty,T_k}(\eta_{\infty,T_k})\asymp T_k^{-\rho}$, and so is the finite-width bias for $\rho>1$:
\begin{equation}\label{eq:native-noise-below-population}
 \sigma_{k,T_k}+\mathbf 1_{\{\rho>1\}}k^{-1}T_k^{-s}=o(T_k^{-\rho}).
\end{equation}
Grid points may lie anywhere in $[1,2]$, so we need a comparison of
$L_{k,T_k}$ with $L_{\infty,T_k}$ that is uniform in the learning rate.  For
the loss excluding the largest eigenvalue this is
Lemma~\ref{lem:uniform-lperp-expansion}.  The contribution of the largest
eigenvalue is not small near $2$, and we control it relative to the increase
of the infinite-width loss over its minimum.

\begin{lemma}\label{lem:native-loss-expansion}
Uniformly for $\eta\in[1,2]$,
\begin{equation}\label{eq:native-lperp-expansion}
 L^\perp_{k,T_k}(\eta)-L^\perp_{\infty,T_k}(\eta)
 =Z^\perp_{k,T_k}(\eta)+\frac{B_{T_k}(\eta)}k
  +o_{\mathbb P}\bigl(\sigma_{k,T_k}+\mathbf 1_{\{\rho>1\}}k^{-1}T_k^{-s}\bigr).
\end{equation}
The contributions of the largest eigenvalue to $L_{k,T_k}(\eta)$ and to
$L_{\infty,T_k}(\eta)$ differ by at most
\begin{equation*}
 o_{\mathbb P}(1)\{L_{\infty,T_k}(\eta)-L_{\infty,T_k}(\eta_{\infty,T_k})\}
 +O_{\mathbb P}(k^{-1/2}T_k^{-\rho}),
\end{equation*}
where the $o_{\mathbb P}(1)$ and $O_{\mathbb P}$ factors do not depend on
$\eta\in[1,2]$.  Moreover, $k^{-1/2}T_k^{-\rho}\lesssim\sigma_{k,T_k}$, and
$k^{-1/2}T_k^{-\rho}=o(\sigma_{k,T_k})$ if $\rho>1$.
\end{lemma}

\begin{proof}
For $\rho>1$, \eqref{eq:native-lperp-expansion}
is~\eqref{eq:uniform-lower-loss}.  For $\rho<1$ and $\rho=1$, the remainders
in~\eqref{eq:uniform-lower-loss-low-rho}, divided by $\sigma_{k,T_k}$, are
$O_{\mathbb P}(T_k^{1/\alpha}/\sqrt k)$ and
$O_{\mathbb P}(T_k^{1/\alpha}\sqrt{\log T_k}/\sqrt k)$, which tend to zero
because $\gamma<1/2$ and $1/\alpha<1$.

The contributions of the largest eigenvalue are
$\frac12\langle b,P_kb\rangle(1-\eta\widehat\lambda_{k,1})^{2T_k}$ and
$\frac12(1-\eta)^{2T_k}$, and by~\eqref{eq:top-eigen-expansion}
$T_k|\widehat\lambda_{k,1}-1|+|\langle b,P_kb\rangle-1|
=O_{\mathbb P}(T_k/\sqrt k)=o_{\mathbb P}(1)$.  For $\eta\in[3/2,2]$,
\begin{equation*}
 (\eta\widehat\lambda_{k,1}-1)^{2T_k}
 =(\eta-1)^{2T_k}\left\{1+\frac{\eta(\widehat\lambda_{k,1}-1)}{\eta-1}\right\}^{2T_k},
\end{equation*}
and $\eta(\widehat\lambda_{k,1}-1)/(\eta-1)=O(|\widehat\lambda_{k,1}-1|)$
uniformly, so the
two contributions differ by $O_{\mathbb P}(T_k/\sqrt k)$ times
$\frac12(\eta-1)^{2T_k}$.  Both are at most
$e^{-cT_k}=o(k^{-1/2}T_k^{-\rho})$ for $\eta\in[1,3/2]$.  Since
$(T_k/\sqrt k)T_k^{-\rho-1}=k^{-1/2}T_k^{-\rho}$, it remains to show that
\begin{equation*}
 \tfrac12(\eta-1)^{2T_k}
 \le C\{L_{\infty,T_k}(\eta)-L_{\infty,T_k}(\eta_{\infty,T_k})+T_k^{-\rho-1}\},
 \qquad\eta\in[1,2].
\end{equation*}
For $\eta\le\eta_{\infty,T_k}$, this follows
from~\eqref{eq:population-top-tail-loss}.  For $\eta>\eta_{\infty,T_k}$,
\begin{equation*}
 \tfrac12(\eta-1)^{2T_k}
 =\{L_{\infty,T_k}(\eta)-L_{\infty,T_k}(\eta_{\infty,T_k})\}
 +\tfrac12(\eta_{\infty,T_k}-1)^{2T_k}
 +L^\perp_{\infty,T_k}(\eta_{\infty,T_k})-L^\perp_{\infty,T_k}(\eta),
\end{equation*}
and the last difference is at most
$T_k(\eta-\eta_{\infty,T_k})\sup_{[1,2]}F^\perp_{\infty,T_k}
\le CT_k^{-\rho}(\eta-\eta_{\infty,T_k})$.  This is at most
$CT_k^{-\rho-1}$ if $T_k(\eta-\eta_{\infty,T_k})\le C_0$, with $C_0$ the constant
of Lemma~\ref{lem:native-population-geometry}, and at most a constant multiple
of the first term otherwise,
by~\eqref{eq:native-population-right}.  The last claims follow from the
scales of $\sigma_{k,T_k}$ in~\eqref{eq:growing-loss-scale-main}.
\end{proof}

\paragraph{Fluctuation and finite-width bias versus $T_k^{-\rho-1}$.}
By~\eqref{eq:native-noise-below-population}, the fluctuation and the finite-width bias are of
smaller order than $T_k^{-\rho}$.  We distinguish two ranges of $\rho$,
according to whether these two terms are also smaller than
$T_k^{-\rho-1}=k^{-\gamma(\rho+1)+o(1)}$, the order of
$L_{\infty,T_k}(\eta)-L_{\infty,T_k}(\eta_{\infty,T_k})$ for
$|\eta-\eta_{\infty,T_k}|\asymp T_k^{-1}$ (Lemma~\ref{lem:native-population-geometry}(iii)).  This comparison decides whether a grid finer than $T_k^{-1}$ can make
the absolute excess loss of direct tuning at width $k$ smaller than
$T_k^{-\rho-1}$ by a polynomial factor (Lemma~\ref{lem:native-direct-tuning-rate} below).

For $0<\rho<1/\gamma-1$, the fluctuation and the finite-width bias are smaller than
$T_k^{-\rho-1}$ by a polynomial factor.  Since
$\sigma_{k,T_k}=k^{-\frac12-\gamma p(\rho)+o(1)}$, the fluctuation is smaller
than $T_k^{-\rho-1}$ by a polynomial factor if and only if
\begin{equation}
 \gamma\{1+\rho-p(\rho)\}<\frac12,
 \label{eq:native-locality-appendix}
\end{equation}
which is $\gamma<1/2$ for $\rho\le1$ and $\gamma(\rho+1)<1$ for $\rho>1$.  For
$\rho>1$, also $\gamma(\rho+1-2s)<1$, so $k^{-1}T_k^{-s}=o(\sigma_{k,T_k})$
by~\eqref{eq:common-bias-noise-ratio}.

In the range
\begin{equation}\label{eq:native-extended-rho-range}
 \frac1\gamma-1\le\rho<\frac1\gamma+s,
\end{equation}
let
\begin{equation*}
 \chi=\min\left\{\frac{1+\gamma(\rho+1)}2,\,1+\gamma s\right\},
\end{equation*}
so that $\sigma_{k,T_k}+k^{-1}T_k^{-s}=k^{-\chi+o(1)}$.  Here
$\gamma(\rho+1)\ge1$, so $\chi\le\gamma(\rho+1)$ and $\sigma_{k,T_k}+k^{-1}T_k^{-s}$
is at least of order $T_k^{-\rho-1}$.

\paragraph{Exponents.}
We compare allocations through the polynomial rate of their absolute excess
loss in~\eqref{eq:fast-def}.  An
allocation has exponent $E$ if its absolute excess loss is
$\mathcal F^{-E+o_{\mathbb P}(1)}$, and exponent at most $E$ if this absolute excess loss is at least
$\mathcal F^{-E-o(1)}$ with
probability bounded away from zero.  A larger exponent means a smaller absolute
excess loss.  For direct tuning and for transfer, the absolute excess
losses are
\begin{equation*}
 |L_{k,T_k}(\bar\eta_{k,T_k})-L_{\infty,T_k}(\eta_{\infty,T_k})|
 \qquad\text{and}\qquad
 |L_{m,T_m}(\bar\eta_{n,T_n})-L_{\infty,T_m}(\eta_{\infty,T_m})|.
\end{equation*}

\paragraph{Direct tuning.}
Direct tuning at width $k$ runs a grid search over $\mathcal G_k$ with
$G_k=k^{d+o(1)}$ intervals, $d\ge0$.  A finer grid places the selected
learning rate closer to the optimal learning rate, but it costs more, so less
of the budget is left for the width.  The next lemma
gives the absolute excess loss for each $d$, and
Corollary~\ref{cor:native-direct-tuning-exponent} optimizes over $d$ and the
width.

\begin{lemma}\label{lem:native-direct-tuning-rate}
If $0<\rho<1/\gamma-1$, then
\begin{equation}
 \left|L_{k,T_k}(\bar\eta_{k,T_k})
 -L_{\infty,T_k}(\eta_{\infty,T_k})\right|
 =\begin{cases}
 k^{-(\gamma\rho+d)+o_{\mathbb P}(1)},&0\le d\le\gamma,\\
 k^{-\min\{\frac12+\gamma p(\rho),\,2d+\gamma(\rho-1)\}
      +o_{\mathbb P}(1)},&d\ge\gamma.
 \end{cases}
 \label{eq:native-direct-gap}
\end{equation}
In the range~\eqref{eq:native-extended-rho-range},
\begin{equation}
 \left|L_{k,T_k}(\bar\eta_{k,T_k})
 -L_{\infty,T_k}(\eta_{\infty,T_k})\right|
 =k^{-\min\{\gamma\rho+d,\chi\}+o_{\mathbb P}(1)}.
 \label{eq:native-extended-direct-gap}
\end{equation}
In both ranges, the excess loss is positive with probability bounded away
from zero.
\end{lemma}

\begin{corollary}\label{cor:native-direct-tuning-exponent}
If $0<\rho<1/\gamma-1$, the largest direct-tuning exponent is
\begin{equation}
 E_{\rm dir}(\rho)=\max\left\{
 \frac{\frac12+\gamma p(\rho)}
 {r+\gamma+\frac14+\frac\gamma2\{p(\rho)+1-\rho\}},
 \frac{\gamma\rho}{r+\gamma},
 \frac{\gamma(\rho+1)}{r+2\gamma}\right\},
 \label{eq:native-direct-exponent-appendix}
\end{equation}
and its three terms are attained by direct tuning at the largest feasible
width with
\begin{equation}
 d=\frac14+\frac\gamma2\{p(\rho)+1-\rho\},
 \label{eq:native-direct-optimal-spacing}
\end{equation}
with $d=0$ and with $d=\gamma$, respectively.  In the
range~\eqref{eq:native-extended-rho-range}, it is
\begin{equation}
 E_{\rm dir}(\rho)
 =\max\left\{\frac{\gamma\rho}{r+\gamma},
 \frac\chi{r+\gamma+\chi-\gamma\rho}\right\}.
 \label{eq:native-extended-direct-exponent}
\end{equation}
\end{corollary}

\begin{proof}[Proof of Lemma~\ref{lem:native-direct-tuning-rate}]

\medskip
\noindent\textbf{Step 1: Preliminary estimates.} First, let $\eta^g_k$ minimize $L_{\infty,T_k}$ over $\mathcal G_k$.  Restricting
the learning rate to $\mathcal G_k$ increases the infinite-width loss by
\begin{equation*}
 \Delta_k=L_{\infty,T_k}(\eta^g_k)-L_{\infty,T_k}(\eta_{\infty,T_k}).
\end{equation*}
The grid point immediately to the left of $\eta_{\infty,T_k}$ lies within
$G_k^{-1}$ of it, so parts~(i) and~(iii) of
Lemma~\ref{lem:native-population-geometry} give
\begin{equation}\label{eq:native-grid-penalty-upper}
 \Delta_k\le C(T_k^{-\rho}G_k^{-1}+T_k^{-\rho-1}).
\end{equation}

Second, we expand the loss at width $k$.  By
Lemma~\ref{lem:native-loss-expansion}, uniformly for $\eta\in[1,2]$,
\begin{equation}\label{eq:native-direct-uniform}
 \begin{aligned}
 L_{k,T_k}(\eta)-L_{\infty,T_k}(\eta_{\infty,T_k})
 &=\{L_{\infty,T_k}(\eta)-L_{\infty,T_k}(\eta_{\infty,T_k})\}
 \{1+o_{\mathbb P}(1)\}
 +Z^\perp_{k,T_k}(\eta)+\frac{B_{T_k}(\eta)}k\\
 &\quad+O_{\mathbb P}(k^{-1/2}T_k^{-\rho})
 +o_{\mathbb P}(\sigma_{k,T_k}+\mathbf 1_{\{\rho>1\}}k^{-1}T_k^{-s}),
 \end{aligned}
\end{equation}
where the term $O_{\mathbb P}(k^{-1/2}T_k^{-\rho})$ is
$O_{\mathbb P}(\sigma_{k,T_k})$, and $o_{\mathbb P}(\sigma_{k,T_k})$ if
$\rho>1$.  The terms after the first
are $O_{\mathbb P}(\sigma_{k,T_k}+\mathbf 1_{\{\rho>1\}}k^{-1}T_k^{-s})$
uniformly, by~\eqref{eq:lower-linear-random-supremum} and the bound
$B_{T_k}\lesssim T_k^{-s}$ on $[1,2]$ for $\rho>1$.  Since $\bar\eta_{k,T_k}$ minimizes $L_{k,T_k}$ and $\eta^g_k$
minimizes $L_{\infty,T_k}$ over $\mathcal G_k$,
\eqref{eq:native-direct-uniform} at these two points shows that
\begin{equation}\label{eq:native-direct-population-sandwich}
 \Delta_k
 \le L_{\infty,T_k}(\bar\eta_{k,T_k})-L_{\infty,T_k}(\eta_{\infty,T_k})
 \le\Delta_k\{1+o_{\mathbb P}(1)\}
 +O_{\mathbb P}(\sigma_{k,T_k}+\mathbf 1_{\{\rho>1\}}k^{-1}T_k^{-s}).
\end{equation}

Third, since $L_{k,T_k}$ is convex, the selected grid point is adjacent to
$\eta_{k,T_k}$, so for fine grids we need the distance from $\eta_{k,T_k}$ to
$\eta_{\infty,T_k}$.  For $0<\rho<1/\gamma-1$, we have
$\gamma(\rho+1-2s)<\gamma(\rho+1)<1$, so
Lemma~\ref{lem:optimizer-localization} applies,
and by~\eqref{eq:low-rho-localization}
\begin{equation}\label{eq:native-width-n-localization}
 |\eta_{k,T_k}-\eta_{\infty,T_k}|
 =O_{\mathbb P}\bigl(k^{-1/2}\{1+T_k^{(\rho-3)/2}\}\bigr).
\end{equation}
As $\gamma<\frac12$ and $\gamma(\rho+1)<1$, the right-hand side is smaller than
$T_k^{-1}\asymp k^{-\gamma}$ by a polynomial factor.  In particular,
$\eta_{k,T_k}-\eta_{\infty,T_k}=o_{\mathbb P}(T_k^{-1})$,
so~\eqref{eq:native-population-local}
and~\eqref{eq:growing-transfer-penalty-main} give
\begin{equation}\label{eq:native-direct-optimizer-gap}
 T_k^{1-\rho}(\eta_{k,T_k}-\eta_{\infty,T_k})^2
 =o_{\mathbb P}(\sigma_{k,T_k}).
\end{equation}

\medskip
\noindent\textbf{Step 2: The case $0<\rho<1/\gamma-1$ and $0\le d\le\gamma$.} In this range, the terms after the first
in~\eqref{eq:native-direct-uniform} are $O_{\mathbb P}(\sigma_{k,T_k})$.  If
$d<\gamma$, then $G_k^{-1}\gg(\log T_k)/T_k$, and
Lemma~\ref{lem:native-population-geometry}(iv) gives
$\Delta_k\asymp T_k^{-\rho}G_k^{-1}=k^{-(\gamma\rho+d)+o(1)}$.  This is larger
than $\sigma_{k,T_k}$ by a polynomial factor, because
$\gamma\rho+d<\gamma(\rho+1)<\frac12+\gamma p(\rho)$
by~\eqref{eq:native-locality-appendix}.
By~\eqref{eq:native-direct-uniform}
and~\eqref{eq:native-direct-population-sandwich}, the excess loss is
$\Delta_k\{1+o_{\mathbb P}(1)\}$.

Let $d=\gamma$.  Then $\Delta_k\le k^{-\gamma(\rho+1)+o(1)}$
by~\eqref{eq:native-grid-penalty-upper}.  For a lower bound, we use
Assumption~\ref{ass:native-grid-proximity-main}, which enters this proof only
here and in Step~3.  The assumption gives
$|\bar\eta_{k,T_k}-\eta_{k,T_k}|=\Theta_{\mathbb P}(G_k^{-1})$,
and $|\eta_{k,T_k}-\eta_{\infty,T_k}|=o_{\mathbb P}(G_k^{-1})$
by~\eqref{eq:native-width-n-localization}, as
$G_k^{-1}=k^{-\gamma+o(1)}$.  Hence $|\bar\eta_{k,T_k}-\eta_{\infty,T_k}|=k^{-\gamma+o_{\mathbb P}(1)}$, and
parts~(i)--(iii) of Lemma~\ref{lem:native-population-geometry} give
$L_{\infty,T_k}(\bar\eta_{k,T_k})-L_{\infty,T_k}(\eta_{\infty,T_k})
\ge k^{-\gamma(\rho+1)-o_{\mathbb P}(1)}$.
With~\eqref{eq:native-direct-uniform}
and~\eqref{eq:native-direct-population-sandwich}, the excess loss is
$k^{-\gamma(\rho+1)+o_{\mathbb P}(1)}$ and positive with probability tending
to one.

\medskip
\noindent\textbf{Step 3: The case $0<\rho<1/\gamma-1$ and $d>\gamma$.} Now $G_k^{-1}=o(T_k^{-1})$, and $\Delta_k$ can be as small as the
fluctuation, so the two are no longer separated as in Step~2.  We split the
excess loss into the excess loss at the continuous optimum and the increase
of $L_{k,T_k}$ due to the grid:
\begin{equation*}
 L_{k,T_k}(\bar\eta_{k,T_k})-L_{\infty,T_k}(\eta_{\infty,T_k})
 =\{L_{k,T_k}(\eta_{k,T_k})-L_{\infty,T_k}(\eta_{\infty,T_k})\}
 +\{L_{k,T_k}(\bar\eta_{k,T_k})-L_{k,T_k}(\eta_{k,T_k})\}.
\end{equation*}
As $k^{-1}T_k^{-s}=o(\sigma_{k,T_k})$ in this range,
Theorem~\ref{thm:growing-fast-transfer-main} gives, for the first part,
\begin{equation}
 L_{k,T_k}(\eta_{k,T_k})
 -L_{\infty,T_k}(\eta_{\infty,T_k})
 =Z_{k,T_k}+o_{\mathbb P}(\sigma_{k,T_k}),
 \qquad
 \frac{Z_{k,T_k}}{\sigma_{k,T_k}}\Rightarrow\cN(0,1).
 \label{eq:native-direct-continuous-gap}
\end{equation}
The second part is nonnegative.  Here $\bar\eta_{k,T_k}$ is selected with the
same sketch that enters the loss, but this dependence is not important: we show that the
second part is the deterministic $\Delta_k$ up to a negligible error,
\begin{equation}
 L_{k,T_k}(\bar\eta_{k,T_k})-L_{k,T_k}(\eta_{k,T_k})
 =\Delta_k+o_{\mathbb P}(\sigma_{k,T_k}),
 \qquad
 \sigma_{k,T_k}+\Delta_k\asymp\sigma_{k,T_k}+T_k^{1-\rho}G_k^{-2}.
 \label{eq:native-direct-grid-penalty}
\end{equation}

By~\eqref{eq:native-width-n-localization}, $\eta_{k,T_k}$ lies within
$o_{\mathbb P}(T_k^{-1})$ of $\eta_{\infty,T_k}$. By convexity, $\bar\eta_{k,T_k}$ and $\eta^g_k$ are grid points adjacent to
$\eta_{k,T_k}$ and to $\eta_{\infty,T_k}$, respectively.  All these
points therefore lie in a deterministic $o(T_k^{-1})$ neighborhood of
$\eta_{\infty,T_k}$ with probability tending to one.  Since
$k^{-1}B_{T_k}(\eta_{\infty,T_k})=O(k^{-1}T_k^{-s})=o(\sigma_{k,T_k})$,
\eqref{eq:sharp-local-loss-increment} shows that $L_{k,T_k}-L_{\infty,T_k}$ differs from its value at
$\eta_{\infty,T_k}$ by $o_{\mathbb P}(\sigma_{k,T_k})$ uniformly on this
neighborhood.

As $\bar\eta_{k,T_k}$ minimizes $L_{k,T_k}$ and $\eta^g_k$ minimizes
$L_{\infty,T_k}$ over $\mathcal G_k$, it follows that
\begin{equation*}
 0\le L_{\infty,T_k}(\bar\eta_{k,T_k})-L_{\infty,T_k}(\eta^g_k)
 \le L_{k,T_k}(\bar\eta_{k,T_k})-L_{k,T_k}(\eta^g_k)
 +o_{\mathbb P}(\sigma_{k,T_k})
 \le o_{\mathbb P}(\sigma_{k,T_k}),
\end{equation*}
that is, $L_{\infty,T_k}(\bar\eta_{k,T_k})-L_{\infty,T_k}(\eta_{\infty,T_k})
=\Delta_k+o_{\mathbb P}(\sigma_{k,T_k})$.  Together with
$L_{\infty,T_k}(\eta_{k,T_k})-L_{\infty,T_k}(\eta_{\infty,T_k})
=o_{\mathbb P}(\sigma_{k,T_k})$ from~\eqref{eq:growing-transfer-penalty-main},
this gives
\begin{equation*}
 L_{k,T_k}(\bar\eta_{k,T_k})-L_{k,T_k}(\eta_{k,T_k})
 =L_{\infty,T_k}(\bar\eta_{k,T_k})-L_{\infty,T_k}(\eta_{k,T_k})
 +o_{\mathbb P}(\sigma_{k,T_k})
 =\Delta_k+o_{\mathbb P}(\sigma_{k,T_k}).
\end{equation*}

For the second claim in~\eqref{eq:native-direct-grid-penalty}, a grid point
within $G_k^{-1}$ of $\eta_{\infty,T_k}$ and
Lemma~\ref{lem:native-population-geometry}(iii) give
$\Delta_k\le CT_k^{1-\rho}G_k^{-2}$.  Conversely, by
Lemma~\ref{lem:native-population-geometry}(iii),
\begin{align*}
 L_{\infty,T_k}(\bar\eta_{k,T_k})-L_{\infty,T_k}(\eta_{\infty,T_k})
 &\ge cT_k^{1-\rho}(\bar\eta_{k,T_k}-\eta_{\infty,T_k})^2\\
 &\ge cT_k^{1-\rho}\bigl\{\tfrac12(\bar\eta_{k,T_k}-\eta_{k,T_k})^2
 -(\eta_{k,T_k}-\eta_{\infty,T_k})^2\bigr\}.
\end{align*}
By Assumption~\ref{ass:native-grid-proximity-main}
and~\eqref{eq:native-direct-optimizer-gap}, the right-hand side is at least
$cT_k^{1-\rho}G_k^{-2}-o_{\mathbb P}(\sigma_{k,T_k})$ with probability bounded
away from zero.  As the left-hand side is the deterministic $\Delta_k$ up to
$o_{\mathbb P}(\sigma_{k,T_k})$, it follows that
$\Delta_k\ge cT_k^{1-\rho}G_k^{-2}-o(\sigma_{k,T_k})$.

By~\eqref{eq:native-direct-continuous-gap}
and~\eqref{eq:native-direct-grid-penalty}, the excess loss is
$Z_{k,T_k}+\Delta_k+o_{\mathbb P}(\sigma_{k,T_k})$, a deterministic
nonnegative shift of an asymptotically normal variable.  Such a sum cannot be
much smaller than either term: as
$Z_{k,T_k}/\sigma_{k,T_k}\Rightarrow\cN(0,1)$ and the normal density is at
most $1/\sqrt{2\pi}$, we have
$\mathbb P\{|Z_{k,T_k}+x|\le\varepsilon\sigma_{k,T_k}\}\le\varepsilon+o(1)$
for every $\varepsilon>0$, uniformly in $x\in\mathbb R$, while
$Z_{k,T_k}=O_{\mathbb P}(\sigma_{k,T_k})$.  Hence
\begin{equation*}
 \left|L_{k,T_k}(\bar\eta_{k,T_k})-L_{\infty,T_k}(\eta_{\infty,T_k})\right|
 =\Theta_{\mathbb P}(\sigma_{k,T_k}+\Delta_k)
 =\Theta_{\mathbb P}(\sigma_{k,T_k}+T_k^{1-\rho}G_k^{-2}),
\end{equation*}
which is~\eqref{eq:native-direct-gap} for $d>\gamma$.  On the event
$Z_{k,T_k}\ge\sigma_{k,T_k}$, whose probability is bounded away from zero,
the excess loss is at least
$\sigma_{k,T_k}+\Delta_k+o_{\mathbb P}(\sigma_{k,T_k})$, so it is
positive with probability bounded away from zero.  At $d=\gamma$, the two cases
of~\eqref{eq:native-direct-gap} agree, because
$\gamma(\rho+1)<\frac12+\gamma p(\rho)$.

\medskip
\noindent\textbf{Step 4: The range~\eqref{eq:native-extended-rho-range}.} Now $\rho>1$, so the term $O_{\mathbb P}(k^{-1/2}T_k^{-\rho})$
in~\eqref{eq:native-direct-uniform} is $o_{\mathbb P}(\sigma_{k,T_k})$.
Moreover, $\sigma_{k,T_k}+k^{-1}T_k^{-s}=k^{-\chi+o(1)}$ and
$\chi-\gamma\rho=\min\{(1+\gamma-\gamma\rho)/2,\,1+\gamma s-\gamma\rho\}$.
Both terms are positive because $\rho<1/\gamma+s$, and the first is at most
$\gamma$ because $\rho\ge1/\gamma-1$, so
$0<\chi-\gamma\rho\le\gamma$.

Passing to subsequences, we may assume that $G_k$ is bounded or that
$G_k\to\infty$.  If $G_k$ is bounded, then
$\Delta_k\asymp T_k^{-\rho}=k^{-\gamma\rho+o(1)}$ by Lemma~\ref{lem:native-population-geometry}(iv). As $\Delta_k$ exceeds $k^{-\chi}$ by a polynomial factor, the excess loss is $\Delta_k\{1+o_{\mathbb P}(1)\}$.

If $G_k\to\infty$, we show that $\eta^g_k$ and
$\bar\eta_{k,T_k}$ tend to $2$, so that $Z^\perp_{k,T_k}$ and $B_{T_k}$ may be
replaced by their values at $2$.  By convexity, the grid point $\eta^g_k$ is
adjacent to $\eta_{\infty,T_k}$, so $\eta^g_k$ tends to $2$, and
$\Delta_k=o(T_k^{-\rho})$ by~\eqref{eq:native-grid-penalty-upper}.  Since also
$\sigma_{k,T_k}+k^{-1}T_k^{-s}=o(T_k^{-\rho})$
by~\eqref{eq:native-noise-below-population}, the bounds~\eqref{eq:native-direct-population-sandwich} give
$L_{\infty,T_k}(\bar\eta_{k,T_k})-L_{\infty,T_k}(\eta_{\infty,T_k})
=o_{\mathbb P}(T_k^{-\rho})$, and
Lemma~\ref{lem:native-population-geometry}(i) then shows that
$\bar\eta_{k,T_k}\to2$ in probability.

By Corollary~\ref{cor:sharp-loss-kernel-fluctuations},
$\sup_{[1,2]}|\partial_\eta Z^\perp_{k,T_k}|=O_{\mathbb P}(\sigma_{k,T_k})$,
and $|B_{T_k}'|\lesssim T_k^{-s}$ on $[1,2]$
by Lemma~\ref{lem:Wu} with $u=2\alpha$.  So with
$Z^\perp_{k,T_k}(\eta)$ and $B_{T_k}(\eta)$ replaced by their values at $2$,
\eqref{eq:native-direct-uniform} becomes, for
$\eta\in\{\bar\eta_{k,T_k},\eta^g_k\}$,
\begin{equation}\label{eq:native-extended-two-points}
 \begin{aligned}
 L_{k,T_k}(\eta)-L_{\infty,T_k}(\eta_{\infty,T_k})
 &=\{L_{\infty,T_k}(\eta)-L_{\infty,T_k}(\eta_{\infty,T_k})\}
 \{1+o_{\mathbb P}(1)\}\\
 &\quad+Z^\perp_{k,T_k}(2)+\frac{B_{T_k}(2)}k
 +o_{\mathbb P}(\sigma_{k,T_k}+k^{-1}T_k^{-s}).
 \end{aligned}
\end{equation}
The terms $Z^\perp_{k,T_k}(2)$ and $B_{T_k}(2)/k$
cancel in the difference of~\eqref{eq:native-extended-two-points}
at $\bar\eta_{k,T_k}$ and at $\eta^g_k$.  As $\bar\eta_{k,T_k}$ minimizes
$L_{k,T_k}$ and $\eta^g_k$ minimizes $L_{\infty,T_k}$ over $\mathcal G_k$, this
difference shows that
\begin{equation*}
 0\le L_{\infty,T_k}(\bar\eta_{k,T_k})-L_{\infty,T_k}(\eta^g_k)
 =o_{\mathbb P}(\Delta_k+\sigma_{k,T_k}+k^{-1}T_k^{-s}),
\end{equation*}
and~\eqref{eq:native-extended-two-points} at $\bar\eta_{k,T_k}$ gives
\begin{equation*}
 L_{k,T_k}(\bar\eta_{k,T_k})-L_{\infty,T_k}(\eta_{\infty,T_k})
 =\Delta_k+\frac{B_{T_k}(2)}k+Z^\perp_{k,T_k}(2)
 +o_{\mathbb P}(\Delta_k+\sigma_{k,T_k}+k^{-1}T_k^{-s}).
\end{equation*}
The term $Z^\perp_{k,T_k}(2)$ is centered, and Corollary~\ref{cor:sharp-loss-kernel-fluctuations} with the deterministic learning rate $2$ shows that this term has standard deviation between $c\sigma_{k,T_k}$ and
$C\sigma_{k,T_k}$ and is asymptotically normal.
The other two terms are deterministic and nonnegative, and
$B_{T_k}(2)\asymp T_k^{-s}$.  With $Z^\perp_{k,T_k}(2)$ and $\Delta_k+B_{T_k}(2)/k$ in place of $Z_{k,T_k}$ and $\Delta_k$, the argument at the end of Step~3 shows that the excess loss is positive with probability
bounded away from zero, and gives
\begin{equation}\label{eq:native-extended-shift-order}
 \left|L_{k,T_k}(\bar\eta_{k,T_k})-L_{\infty,T_k}(\eta_{\infty,T_k})\right|
 =\Theta_{\mathbb P}(\Delta_k+\sigma_{k,T_k}+k^{-1}T_k^{-s}).
\end{equation}
Finally, if $d<\gamma$, then $\Delta_k=k^{-(\gamma\rho+d)+o(1)}$ as in Step~2,
and if $d\ge\gamma$, then
$\Delta_k\le k^{-\gamma(\rho+1)+o(1)}\le k^{-\chi+o(1)}$
by~\eqref{eq:native-grid-penalty-upper}.  This
proves~\eqref{eq:native-extended-direct-gap}.
\end{proof}

\begin{proof}[Proof of Corollary~\ref{cor:native-direct-tuning-exponent}]
A direct allocation with $G_k=k^{d+o(1)}$ costs
$(G_k+1)k^rT_k=k^{r+\gamma+d+o(1)}$, so its width is at most
$\mathcal F^{1/(r+\gamma+d)+o(1)}$.  With this bound,
Lemma~\ref{lem:native-direct-tuning-rate} shows that the exponent of this
allocation is at most the power of $k^{-1}$ in~\eqref{eq:native-direct-gap}
or~\eqref{eq:native-extended-direct-gap} divided by $r+\gamma+d$.  Equality
holds for the largest feasible width.  Thus the largest direct-tuning
exponent is the maximum of this ratio over $d\ge0$.

Let $0<\rho<1/\gamma-1$.  The value of $d$
in~\eqref{eq:native-direct-optimal-spacing} balances the two terms
$\sigma_{k,T_k}$ and $T_k^{1-\rho}G_k^{-2}$ in~\eqref{eq:native-direct-grid-penalty} and exceeds $\gamma$
by~\eqref{eq:native-locality-appendix}.  By~\eqref{eq:native-direct-gap}, the
power of $k^{-1}$ is $\gamma\rho+d$ for $d\le\gamma$, $2d+\gamma(\rho-1)$
between $\gamma$ and this value, and $\frac12+\gamma p(\rho)$ beyond it.  The
ratio is monotone on the first two intervals and decreases on the third, so
its maximum is attained at $d=0$, at $d=\gamma$ or
at~\eqref{eq:native-direct-optimal-spacing}.  These three values give the
three terms in~\eqref{eq:native-direct-exponent-appendix}.  In the
range~\eqref{eq:native-extended-rho-range}, the power
in~\eqref{eq:native-extended-direct-gap} is $\gamma\rho+d$ for
$d\le\chi-\gamma\rho$ and $\chi$ for $d\ge\chi-\gamma\rho$.  By the same
argument, the maximum is attained at $d=0$ or at $d=\chi-\gamma\rho$.  These
two values give~\eqref{eq:native-extended-direct-exponent}.
\end{proof}

\paragraph{Transfer.}
For a transfer allocation, write
\begin{equation*}
 n=\mathcal F^{a_n+o(1)},\qquad
 m=\mathcal F^{a_m+o(1)},\qquad
 G_n=\mathcal F^{a_G+o(1)},
\end{equation*}
with $a_n,a_m>0$ and $a_G\ge0$.  The costs of the grid search at width $n$ and
of training the final model of width $m$ give
\begin{equation}\label{eq:native-transfer-budget}
 a_n(r+\gamma)+a_G\le1,\qquad a_m(r+\gamma)\le1.
\end{equation}
Under joint width-horizon scaling the smaller model is trained for a shorter
horizon, and this limits transfer whatever the grid: when $m/n\to\infty$, the
learning rate selected at horizon $T_n$ stays further below $2$ than the
infinite-width optimal learning rate at the longer horizon $T_m$.

\begin{lemma}
\label{lem:native-learning-rate-comparison}
Consider the uniform grid $\mathcal G_n$ at width $n$, with deterministic
$G_n\ge1$.
\begin{enumerate}[label={\rm(\roman*)}]
 \item There is a constant $c>0$, not depending on $G_n$,
 such that
 \begin{equation}\label{eq:native-grid-before-boundary}
  \mathbb P\left\{\bar\eta_{n,T_n}\le
  2-c\frac{\log T_n}{T_n}\right\}\longrightarrow1.
 \end{equation}
 \item If $m/n\to\infty$, then with probability tending to one,
 $\bar\eta_{n,T_n}\le\eta_{\infty,T_m}$, and
 \begin{align}
  \eta_{\infty,T_m}-\bar\eta_{n,T_n}
  &=\Theta_{\mathbb P}\!\left(
  \max\left\{\frac{\log T_n}{T_n},G_n^{-1}\right\}\right),
  \label{eq:native-learning-rate-distance}\\
  L_{\infty,T_m}(\bar\eta_{n,T_n})
  -L_{\infty,T_m}(\eta_{\infty,T_m})
  &=\Theta_{\mathbb P}\!\left(T_m^{-\rho}
  \max\left\{\frac{\log T_n}{T_n},G_n^{-1}\right\}\right).
  \label{eq:native-population-loss-difference}
 \end{align}
\end{enumerate}
\end{lemma}

\begin{proof}
(i) Fix $0<c<\min\{\rho,1\}/2$.
We compare the loss on $[2-c\,(\log T_n)/T_n,2]$ with the
loss at the grid point $1$.  By~\eqref{eq:compute-loss-at-one-appendix} at
$\eta=1$, $L_{n,T_n}(1)=O_{\mathbb P}(T_n^{-\rho}+n^{-1}T_n^{-s}\log T_n)$.
The largest eigenvalue contributes
$\frac12\langle b,P_nb\rangle(\eta\widehat\lambda_{n,1}-1)^{2T_n}$ to
$L_{n,T_n}(\eta)$.  For $\eta\ge2-c\,(\log T_n)/T_n$, this contribution increases with $\eta$, so~\eqref{eq:top-eigen-expansion} and $T_n/\sqrt n\to0$ show that this contribution is at least
\begin{equation*}
 \tfrac12\langle b,P_nb\rangle
 \left\{1-c\frac{\log T_n}{T_n}
 +O_{\mathbb P}(n^{-1/2})\right\}^{2T_n}
 =\tfrac12T_n^{-2c}\{1+o_{\mathbb P}(1)\}.
\end{equation*}
Since $2c<\min\{\rho,1\}$ and $n^{-1}\le T_n^{-2}$ for large
$n$, this exceeds $L_{n,T_n}(1)$ with probability tending to one.  As
$1\in\mathcal G_n$, no grid point in
$[2-c\,(\log T_n)/T_n,2]$ minimizes $L_{n,T_n}$ over
$\mathcal G_n$.

(ii) Since $m/n\to\infty$, also $T_m/T_n\to\infty$, and by~\eqref{eq:eta-asymp}
$2-\eta_{\infty,T_n}=O((\log T_n)/T_n)$ and
$2-\eta_{\infty,T_m}=o((\log T_n)/T_n)$.  With part~(i), this yields $\bar\eta_{n,T_n}\le\eta_{\infty,T_m}$ and
$\eta_{\infty,T_m}-\bar\eta_{n,T_n}\ge\frac12c\,(\log T_n)/T_n$.
In the other direction, $\bar\eta_{n,T_n}$ is one of the two grid points adjacent to
$\eta_{n,T_n}$, by convexity, so $|\bar\eta_{n,T_n}-\eta_{n,T_n}|\le G_n^{-1}$, and
$|\eta_{n,T_n}-\eta_{\infty,T_n}|=O_{\mathbb P}((\log T_n)/T_n)$ by
Lemma~\ref{lem:optimizer-localization}.  Hence
$\eta_{\infty,T_m}-\bar\eta_{n,T_n}\le2-\bar\eta_{n,T_n}
=O_{\mathbb P}((\log T_n)/T_n+G_n^{-1})$.  These two bounds
prove~\eqref{eq:native-learning-rate-distance} along every subsequence on
which $G_n^{-1}=O((\log T_n)/T_n)$.  Passing to subsequences, we may
therefore assume that $G_n^{-1}T_n/\log T_n\to\infty$.  Then
$\bar\eta_{n,T_n}=2-G_n^{-1}$ by Lemma~\ref{lem:coarse-grid-penultimate},
and $\eta_{\infty,T_m}-\bar\eta_{n,T_n}=G_n^{-1}-(2-\eta_{\infty,T_m})
=G_n^{-1}\{1+o(1)\}$.
The right-hand side of~\eqref{eq:native-learning-rate-distance} is much larger
than $T_m^{-1}$, so~\eqref{eq:native-population-loss-difference} follows from
Lemma~\ref{lem:native-population-geometry}(i).
\end{proof}

\begin{lemma}\label{lem:native-transfer-tuning-rate}
\begin{enumerate}[label={\rm(\roman*)}]
 \item If $a_n<a_m$, then
 \begin{equation}
  \left|L_{m,T_m}(\bar\eta_{n,T_n})
  -L_{\infty,T_m}(\eta_{\infty,T_m})\right|
  =\Theta_{\mathbb P}\!\left(
  T_m^{-\rho}\max\left\{\frac{\log T_n}{T_n},G_n^{-1}\right\}
  +\sigma_{m,T_m}
  +\mathbf 1_{\{\rho>1\}}m^{-1}T_m^{-s}\right).
  \label{eq:native-transfer-gap}
 \end{equation}
 \item If $0<\rho<1/\gamma-1$, the largest exponent among transfer
 allocations with $a_n<a_m$ is
 \begin{equation}
  E_{\rm tr}(\rho)=\frac{\gamma\rho}{r+\gamma}
  +\frac\gamma{r+2\gamma}.
  \label{eq:native-transfer-exponent-appendix}
 \end{equation}
 In the range~\eqref{eq:native-extended-rho-range}, it is
 \begin{equation}
  E_{\rm tr}(\rho)
  =\min\left\{\frac{\gamma\rho}{r+\gamma}
  +\frac\gamma{r+2\gamma},\frac\chi{r+\gamma}\right\}.
  \label{eq:native-extended-transfer-exponent}
 \end{equation}
 In each range, the allocation~\eqref{eq:native-allocation-main} attains
 $E_{\rm tr}(\rho)$.
 \item In these two ranges, every transfer allocation with $a_n\ge a_m$ has
 exponent at most $E_{\rm dir}(\rho)$.
\end{enumerate}
\end{lemma}

\begin{proof}
(i) Let $a_n<a_m$, so that $m/n\to\infty$ polynomially, and recall that $A_n$ and
$A_m$ are independent.
By Lemma~\ref{lem:native-learning-rate-comparison}(i), $\bar\eta_{n,T_n}\le2-\delta$, where $\delta=c\,(\log T_n)/T_n$.  Since $m^{-1/2}\le n^{-1/2}=o(\delta)$,
Lemma~\ref{lem:top-eigen-below-edge} at width $m$ and horizon $T_m$ bounds
the contributions of the largest eigenvalue to
$L_{m,T_m}(\bar\eta_{n,T_n})$ and $L_{\infty,T_m}(\bar\eta_{n,T_n})$ by
$Ce^{-T_m\delta}$.  These contributions are
$o(T_m^{-N})$ for every fixed $N$, because
$T_m\delta=c\,(T_m/T_n)\log T_n$ exceeds every fixed multiple
of $\log T_m$, as $T_m/T_n$ grows polynomially.
By Lemma~\ref{lem:native-loss-expansion} at width $m$,
\begin{align*}
 L_{m,T_m}(\bar\eta_{n,T_n})-L_{\infty,T_m}(\eta_{\infty,T_m})
 &=\Bigl\{L_{\infty,T_m}(\bar\eta_{n,T_n})-L_{\infty,T_m}(\eta_{\infty,T_m})
 +\frac{B_{T_m}(\bar\eta_{n,T_n})}m\Bigr\}\\
 &\quad+Z^\perp_{m,T_m}(\bar\eta_{n,T_n})
 +o_{\mathbb P}(\sigma_{m,T_m}+\mathbf 1_{\{\rho>1\}}m^{-1}T_m^{-s}).
\end{align*}
The first term on the right-hand side, which we denote by $D$, is nonnegative
and depends only on $A_n$.
With~\eqref{eq:native-population-loss-difference} and
$B_{T_m}\asymp T_m^{-s}$ on $[1,2]$ for $\rho>1$, it is of the order of the
first and last terms in~\eqref{eq:native-transfer-gap}.  The independence of
$A_m$ and $A_n$ now plays the role that the determinism of $\Delta_k$ played
in Step~3 of the proof of Lemma~\ref{lem:native-direct-tuning-rate}.  Given
$A_n$, the learning rate $\bar\eta_{n,T_n}$ and $D$ are fixed,
$Z^\perp_{m,T_m}(\bar\eta_{n,T_n})$ is centered, and
by~\eqref{eq:native-width-m-conditional-variance}
and~\eqref{eq:native-width-m-conditional-clt} it has conditional standard
deviation of order $\sigma_{m,T_m}$ and is asymptotically normal.  As at the
end of that step, the conditional probability that
$|D+Z^\perp_{m,T_m}(\bar\eta_{n,T_n})|\le\varepsilon\sigma_{m,T_m}$ is
therefore at most $C\varepsilon+o_{\mathbb P}(1)$ for every $\varepsilon>0$,
whatever the value of $D$, while
$Z^\perp_{m,T_m}(\bar\eta_{n,T_n})=O_{\mathbb P}(\sigma_{m,T_m})$.  So the sum
is $\Theta_{\mathbb P}(D+\sigma_{m,T_m})$ in absolute value, as
in~\eqref{eq:native-extended-shift-order}.  The remainder above is $o_{\mathbb P}(D+\sigma_{m,T_m})$, because $D\ge cm^{-1}T_m^{-s}$ for
$\rho>1$, and~\eqref{eq:native-transfer-gap} follows.

(ii) Since $T_m^{-\rho}=\mathcal F^{-\gamma\rho a_m+o(1)}$ and
$\max\{(\log T_n)/T_n,G_n^{-1}\}=\mathcal F^{-\min\{\gamma a_n,a_G\}+o(1)}$, the
first term in~\eqref{eq:native-transfer-gap} has exponent
\begin{equation}\label{eq:native-transfer-general-rate}
 \gamma\rho a_m+\min\{\gamma a_n,a_G\},
\end{equation}
so~(i) shows that the exponent of an allocation with $a_n<a_m$ is at most~\eqref{eq:native-transfer-general-rate}.
Write $x=\min\{\gamma a_n,a_G\}$.  Then $a_n\ge x/\gamma$ and $a_G\ge x$, so
\eqref{eq:native-transfer-budget} implies
\begin{equation*}
 \frac{r+2\gamma}{\gamma}\,x
 \le a_n(r+\gamma)+a_G\le1,
 \qquad a_m\le\frac1{r+\gamma},
\end{equation*}
and~\eqref{eq:native-transfer-general-rate} is at most
$\gamma\rho/(r+\gamma)+\gamma/(r+2\gamma)$, with equality only if all these
inequalities are equalities, namely for
$a_n=1/(r+2\gamma)$, $a_m=1/(r+\gamma)$ and $a_G=\gamma/(r+2\gamma)$,
which is the allocation~\eqref{eq:native-allocation-main}.  There
$a_G=\gamma a_n$, which means that $G_n=T_n^{1+o(1)}$: a finer grid would be wasted,
because the distance in~\eqref{eq:native-learning-rate-distance} stays of
order $(\log T_n)/T_n$.

Let $0<\rho<1/\gamma-1$.  Under~\eqref{eq:native-allocation-main}, the other
two terms in~\eqref{eq:native-transfer-gap} have exponents
$(\frac12+\gamma p(\rho))/(r+\gamma)$ and, for $\rho>1$,
$(1+\gamma s)/(r+\gamma)$.  They exceed $\gamma\rho/(r+\gamma)$ by
$1/\{2(r+\gamma)\}$ if $\rho\le1$, and by
$(1+\gamma-\gamma\rho)/\{2(r+\gamma)\}$ and
$(1+\gamma s-\gamma\rho)/(r+\gamma)$ if $\rho>1$.  Each of these differences
is larger than $\gamma/(r+\gamma)>\gamma/(r+2\gamma)$, because $2\gamma<1$ and
$\gamma\rho<1-\gamma$.  Thus the
first term in~\eqref{eq:native-transfer-gap} is the largest, and the
allocation attains~\eqref{eq:native-transfer-exponent-appendix}.  In the
range~\eqref{eq:native-extended-rho-range}, the last two terms
in~\eqref{eq:native-transfer-gap} together have exponent
$\chi a_m\le\chi/(r+\gamma)$, and~\eqref{eq:native-allocation-main} attains
both bounds, which proves~\eqref{eq:native-extended-transfer-exponent}.

(iii) Let $a_n\ge a_m$, that is, $n\ge m^{1+o(1)}$, and write
$G_n=m^{d+o(1)}$.  The cost of the grid search at width $n\ge m^{1+o(1)}$ gives
\begin{equation}
 m\le\mathcal F^{1/(r+\gamma+d)+o(1)},
 \label{eq:native-same-power-budget}
\end{equation}
the same bound as for direct tuning at width $m$ with the grid
$\mathcal G_n$.  The learning rate selected at width $n$ cannot do better than the
best point of this grid for the final model: since
$\bar\eta_{n,T_n}\in\mathcal G_n$,
\begin{equation*}
 L_{m,T_m}(\bar\eta_{n,T_n})-L_{\infty,T_m}(\eta_{\infty,T_m})
 \ge\min_{\eta\in\mathcal G_n}L_{m,T_m}(\eta)
 -L_{\infty,T_m}(\eta_{\infty,T_m}),
\end{equation*}
and the right-hand side is the excess loss of direct tuning at width $m$ with
the grid $\mathcal G_n$.  Let $y$ be the power of $k^{-1}$
in~\eqref{eq:native-direct-gap} or~\eqref{eq:native-extended-direct-gap}.  By
Lemma~\ref{lem:native-direct-tuning-rate} at width $m$, this excess loss is
positive with probability at least $c$ for some $c>0$ and all large $m$, and for every
fixed $\delta>0$ its absolute value is at least $m^{-y-\delta}$ with
probability tending to one.  On the intersection of these two events, whose
probability is at least $c/2$ for large $m$, the left-hand side is at least
$m^{-y-\delta}$.  With~\eqref{eq:native-same-power-budget}, the exponent of
the allocation is therefore at most $y/(r+\gamma+d)$, which is at most
$E_{\rm dir}(\rho)$ by the proof of
Corollary~\ref{cor:native-direct-tuning-exponent}.
\end{proof}

\begin{lemma}\label{lem:native-rate-separation-range}
The largest exponent of transfer is strictly larger than that of
direct tuning exactly in the following ranges:
\begin{enumerate}[label={\rm(\roman*)}]
 \item $0<\rho\le1$ and~\eqref{eq:native-rho-low-main} holds.
 \item $1<\rho<1/\gamma-1$ and $\rho$ is larger than the smaller root
 of~\eqref{eq:native-rho-lower-root-main}.
 \item $1/\gamma-1\le\rho<1/\gamma+s$.
\end{enumerate}
Outside these ranges, the two largest exponents are equal.  If
$\rho\ge1/\gamma+s$, both equal $(1+\gamma s)/(r+\gamma)$, and direct tuning
with $G_k=1$ attains this exponent.
\end{lemma}

\begin{proof}
By Lemma~\ref{lem:native-transfer-tuning-rate}, for $\rho<1/\gamma+s$ the
largest exponent of transfer exceeds $E_{\rm dir}(\rho)$ if and only
if $E_{\rm tr}(\rho)>E_{\rm dir}(\rho)$.  Let $0<\rho<1/\gamma-1$.  The
quantity $E_{\rm tr}(\rho)$ in~\eqref{eq:native-transfer-exponent-appendix}
exceeds the second and third terms
of~\eqref{eq:native-direct-exponent-appendix} by $\gamma/(r+2\gamma)$ and by
$\gamma^2\rho/\{(r+\gamma)(r+2\gamma)\}$, so only the first term matters: the
competitor of transfer is direct tuning with $d$ as
in~\eqref{eq:native-direct-optimal-spacing}, whose grid is finer than
$T_k^{-1}$.  For $0<\rho\le1$, we have
$p(\rho)=\rho$ and this first term is $(2+4\gamma\rho)/(4r+6\gamma+1)$.
Multiplying $E_{\rm tr}(\rho)>(2+4\gamma\rho)/(4r+6\gamma+1)$ by the three
denominators, expanding and collecting the terms with $\rho$, we find that
it is equivalent to
\begin{equation*}
 \gamma(1+2\gamma)(r+2\gamma)\rho
 >(1-2\gamma)(r+\gamma)(2r+3\gamma),
\end{equation*}
which is~\eqref{eq:native-rho-low-main}.  For $1<\rho<1/\gamma-1$, we have
$p(\rho)=(\rho+1)/2$ and the first term is
$2(1+\gamma+\gamma\rho)/(4r+1+7\gamma-\gamma\rho)$, whose denominator is
positive because $\gamma\rho<1-\gamma$.  The same computation, now in powers
of $\gamma\rho$, shows that $E_{\rm tr}(\rho)>E_{\rm dir}(\rho)$ is
equivalent to
\begin{equation}\label{eq:native-rho-quadratic-appendix}
 (r+2\gamma)(\gamma\rho)^2
 -[2r^2+(1+8\gamma)r+2\gamma+9\gamma^2]\gamma\rho
 +(r+\gamma)(1-\gamma)(2r+3\gamma)<0.
\end{equation}
The leading coefficient is positive, and at $\rho=1/\gamma-1$ the left-hand side
of~\eqref{eq:native-rho-quadratic-appendix} equals
$-4\gamma(1-\gamma)(r+2\gamma)<0$, so the quadratic has two real roots and
$1/\gamma-1$ lies strictly between them.  Hence on $1<\rho<1/\gamma-1$, the
inequality~\eqref{eq:native-rho-quadratic-appendix} is equivalent to $\rho$
being larger than the smaller root of~\eqref{eq:native-rho-lower-root-main}.

In the range~\eqref{eq:native-extended-rho-range}, $E_{\rm tr}(\rho)$ is the
minimum of $\gamma\rho/(r+\gamma)+\gamma/(r+2\gamma)$ and $\chi/(r+\gamma)$,
and $E_{\rm dir}(\rho)$ is the maximum of $\gamma\rho/(r+\gamma)$ and
$\chi/(r+\gamma+\chi-\gamma\rho)$.  Since $0<\chi-\gamma\rho\le\gamma$, the
quantity $\chi/(r+\gamma)$ exceeds both terms of $E_{\rm dir}(\rho)$, and
$\gamma\rho/(r+\gamma)+\gamma/(r+2\gamma)$ exceeds $\gamma\rho/(r+\gamma)$.
Moreover,
\begin{equation*}
 \frac{\gamma\rho}{r+\gamma}+\frac\gamma{r+2\gamma}
 -\frac\chi{r+\gamma+\chi-\gamma\rho}
 =\frac\gamma{r+2\gamma}
 +\frac{(\chi-\gamma\rho)\{\gamma\rho-(r+\gamma)\}}
 {(r+\gamma)(r+\gamma+\chi-\gamma\rho)}.
\end{equation*}
If the second term on the right is negative, its absolute value is at most
$\gamma(r+\gamma-\gamma\rho)/\{(r+\gamma)(r+2\gamma)\}<\gamma/(r+2\gamma)$,
because $(\chi-\gamma\rho)/(r+\gamma+\chi-\gamma\rho)$ increases in
$\chi-\gamma\rho\le\gamma$.  Thus $E_{\rm tr}(\rho)>E_{\rm dir}(\rho)$
throughout this range.

Outside the ranges (i)--(iii) with $\rho<1/\gamma-1$, we have
$E_{\rm tr}(\rho)\le E_{\rm dir}(\rho)$, so
Lemma~\ref{lem:native-transfer-tuning-rate} shows that no transfer allocation
has an exponent larger than $E_{\rm dir}(\rho)$.  It remains to exhibit one
that attains $E_{\rm dir}(\rho)$.  As $E_{\rm tr}(\rho)$ exceeds the last two terms
in~\eqref{eq:native-direct-exponent-appendix}, $E_{\rm dir}(\rho)$ is the first
term, attained by direct tuning with $d$ as
in~\eqref{eq:native-direct-optimal-spacing}.

Take the transfer allocation with $m=n$ and the same grid, so that the final
model uses an independent sketch of width $n$.  As $\bar\eta_{n,T_n}$ lies within
$G_n^{-1}=o(T_n^{-1})$ of $\eta_{n,T_n}$, \eqref{eq:native-population-local}
and~\eqref{eq:native-direct-optimizer-gap} give
\[
 L_{\infty,T_n}(\bar\eta_{n,T_n})-L_{\infty,T_n}(\eta_{\infty,T_n})
 =O_{\mathbb P}(T_n^{1-\rho}G_n^{-2})+o_{\mathbb P}(\sigma_{n,T_n}),
\]
which is at most $n^{-\frac12-\gamma p(\rho)+o_{\mathbb P}(1)}$
by~\eqref{eq:native-direct-optimal-spacing}.  The selected learning rate $\bar\eta_{n,T_n}$ also lies
within $o_{\mathbb P}(T_n^{-1})$ of $\eta_{\infty,T_n}$,
so~\eqref{eq:sharp-uniform-loss} and~\eqref{eq:sharp-local-loss-increment} applied
to the independent sketch show that the loss of the final model at
$\bar\eta_{n,T_n}$ differs from $L_{\infty,T_n}(\bar\eta_{n,T_n})$ by
$O_{\mathbb P}(\sigma_{n,T_n})$.  The absolute excess loss of this allocation is therefore at most
$n^{-\frac12-\gamma p(\rho)+o_{\mathbb P}(1)}$.  The cost $(G_n+2)n^rT_n$ of this
allocation is $n^{r+\gamma+d+o(1)}$, as for direct tuning.  Hence this
allocation has exponent at least $E_{\rm dir}(\rho)$, and
Lemma~\ref{lem:native-transfer-tuning-rate}(iii) shows that this exponent is at
most $E_{\rm dir}(\rho)$.

Now let $\rho\ge1/\gamma+s$.  Then $\gamma(\rho-s)\ge1$, so
$T_k^{-\rho}=O(k^{-1}T_k^{-s})$.
In this range, \eqref{eq:compute-optimized-loss-appendix} becomes
$L_{k,T_k}(\eta_{k,T_k})=c_0T_k^{-\rho}+c_1k^{-1}T_k^{-s}
+o_{\mathbb P}(k^{-1}T_k^{-s})$.  Since $\eta_{\infty,T_k}\to2$,
\eqref{eq:compute-population-loss-constant}
and~\eqref{eq:population-top-tail-loss} give
$L_{\infty,T_k}(\eta_{\infty,T_k})=c_0T_k^{-\rho}+o(k^{-1}T_k^{-s})$.  The
terms $c_0T_k^{-\rho}$ cancel in the difference, so
\begin{equation*}
 L_{k,T_k}(\eta_{k,T_k})-L_{\infty,T_k}(\eta_{\infty,T_k})
 =c_1k^{-1}T_k^{-s}\{1+o_{\mathbb P}(1)\}.
\end{equation*}
Since $\eta_{k,T_k}$ minimizes $L_{k,T_k}$ over $[1,2]$, there is $c>0$ such
that
\begin{equation}\label{eq:native-upper-endpoint-uniform-positive}
 \mathbb P\left\{\inf_{1\le\eta\le2}
 [L_{k,T_k}(\eta)-L_{\infty,T_k}(\eta_{\infty,T_k})]
 \ge ck^{-1}T_k^{-s}\right\}\longrightarrow1.
\end{equation}
Training a model of width $k$ costs $k^{r+\gamma+o(1)}$, so the width $k$ of
direct tuning and the larger width $m$ of transfer are at most
$\mathcal F^{1/(r+\gamma)+o(1)}$,
and~\eqref{eq:native-upper-endpoint-uniform-positive} at these widths shows that
no allocation has an exponent larger than $(1+\gamma s)/(r+\gamma)$.  Direct
tuning with $G_k=1$ selects from $\{1,2\}$, so its loss is at most
$L_{k,T_k}(1)$, and~\eqref{eq:compute-loss-at-one-appendix} gives
$L_{k,T_k}(1)-L_{\infty,T_k}(\eta_{\infty,T_k})
=O_{\mathbb P}(T_k^{-\rho}+k^{-1}T_k^{-s})=O_{\mathbb P}(k^{-1}T_k^{-s})$.
Direct tuning with $G_k=1$ costs $2k^rT_k$ and thus attains $(1+\gamma s)/(r+\gamma)$.  Transfer
with $G_n=1$ and $a_n<a_m=1/(r+\gamma)$ also attains this exponent
by~\eqref{eq:native-transfer-gap}.
\end{proof}

The next lemma compares the losses themselves, rather than their absolute
excess losses.

\begin{lemma}\label{lem:native-total-loss-comparison}
Suppose $0<\rho<1/\gamma+s$.  For each budget $\mathcal F$, choose
\[
 m\in\operatorname*{arg\,max}_{j:\,j^rT_j\le\mathcal F/2}T_j,
 \qquad
 n=\left\lfloor
 \mathcal F^{1/(r+2\gamma)}(\log\mathcal F)^{-1}
 \right\rfloor,
 \qquad G_n=\lceil T_n\rceil.
\]
This transfer allocation is feasible and is of the
form \eqref{eq:native-allocation-main}.  There exists
$q\in(0,1)$, independent of the direct allocation, such that
\eqref{eq:native-total-loss-comparison-main} holds for every feasible
direct allocation.
\end{lemma}

\begin{proof}
Since $\eta_{\infty,T}\to2$, \eqref{eq:compute-population-loss-constant}
and~\eqref{eq:population-top-tail-loss} give
$L_{\infty,T}(\eta_{\infty,T})\sim c_0T^{-\rho}$.  By~\eqref{eq:native-noise-below-population}, $\sigma_{k,T_k}=o(T_k^{-\rho})$, and also $k^{-1}T_k^{-s}=o(T_k^{-\rho})$ for $\rho>1$.  Hence, by Theorem~\ref{thm:growing-fast-transfer-main},
\begin{equation}
\label{eq:native-relative-oracle-loss}
 L_{k,T_k}(\eta_{k,T_k})
 =L_{\infty,T_k}(\eta_{\infty,T_k})\{1+o_{\mathbb P}(1)\},
\end{equation}
and~\eqref{eq:compute-loss-at-one-appendix} gives, for each fixed $\delta>0$,
uniformly for $\eta\in[1,2-\delta]$,
\begin{equation}
\label{eq:native-fixed-rate-relative-loss}
 L_{k,T_k}(\eta)
 =L_{\infty,T_k}(\eta_{\infty,T_k})
   \left\{\left(\frac2\eta\right)^\rho
       +o_{\mathbb P}(1)\right\}.
\end{equation}
For $\rho=1$, the logarithmic term in~\eqref{eq:compute-loss-at-one-appendix}
is $o(T_k^{-1})$ because $T_k^{1/\alpha}\log T_k/k\to0$.

The width $m$ maximizes the horizon rather than the width, because $T_j$ is
only assumed to be of order $j^\gamma$ and need not be monotone; with this
choice, $T_k\le T_m$ for every feasible direct allocation below.  Since
$T_j\asymp j^\gamma$, we have $m\asymp\mathcal F^{1/(r+\gamma)}$ and
$T_m\asymp\mathcal F^{\gamma/(r+\gamma)}$, while
$n=\mathcal F^{1/(r+2\gamma)+o(1)}=o(m)$, $G_n\asymp T_n$ and
$(G_n+1)n^rT_n=O(\mathcal F(\log\mathcal F)^{-(r+2\gamma)})$.  The transfer
allocation is therefore feasible for large $\mathcal F$, as
$m^rT_m\le\mathcal F/2$.  By~\eqref{eq:native-transfer-gap} with
$G_n\asymp T_n$, the transferred loss differs from
$L_{\infty,T_m}(\eta_{\infty,T_m})$ by
$O_{\mathbb P}(T_m^{-\rho}(\log T_n)/T_n+\sigma_{m,T_m}+m^{-1}T_m^{-s})
=o_{\mathbb P}(T_m^{-\rho})$, so
\begin{equation}
\label{eq:native-transfer-relative-loss}
 L_{m,T_m}(\bar\eta_{n,T_n})
 =L_{\infty,T_m}(\eta_{\infty,T_m})\{1+o_{\mathbb P}(1)\}.
\end{equation}

Consider any feasible deterministic direct allocation.  Since $G_k\ge1$, we have
$k^rT_k\le\mathcal F/2$ and hence $T_k\le T_m$ by the choice of $m$.  Along a
subsequence on which $k$ is bounded,
\eqref{eq:fixed-width-uniform-residual} bounds $L_{k,T_k}(\bar\eta_{k,T_k})$
below in probability by a positive constant,
whereas the transferred loss $L_{m,T_m}(\bar\eta_{n,T_n})$ tends to zero
by~\eqref{eq:native-transfer-relative-loss}.  We may therefore assume
that $k\to\infty$.  If $T_k\le T_m/2$, then
by~\eqref{eq:native-relative-oracle-loss}
\[
 L_{k,T_k}(\bar\eta_{k,T_k})\ge L_{k,T_k}(\eta_{k,T_k})
 \ge\{2^\rho+o_{\mathbb P}(1)\}
 L_{\infty,T_m}(\eta_{\infty,T_m}).
\]
If $T_k>T_m/2$, then $k^rT_k\ge c\mathcal F$ for a
fixed $c>0$ because $T_k\asymp k^\gamma$, and feasibility then implies
$G_k\le M$ for a fixed integer $M\ge1$.
By Lemma~\ref{lem:coarse-grid-penultimate}, $\bar\eta_{k,T_k}=2-G_k^{-1}$,
and~\eqref{eq:native-fixed-rate-relative-loss}
on $[1,2-M^{-1}]$ and $T_k\le T_m$ give
\[
 L_{k,T_k}(\bar\eta_{k,T_k})
 \ge
 \left\{\left(\frac{2}{2-M^{-1}}\right)^\rho
       +o_{\mathbb P}(1)\right\}
 L_{\infty,T_m}(\eta_{\infty,T_m}).
\]
Combining these bounds with~\eqref{eq:native-transfer-relative-loss} and
choosing any fixed
\[
 q\in\left(
 \max\left\{2^{-\rho},\left(1-\frac1{2M}\right)^\rho\right\},1
 \right)
\]
proves~\eqref{eq:native-total-loss-comparison-main}.
\end{proof}

\begin{proof}[Proof of Proposition~\ref{prop:native-horizon-transfer-main}]
By Lemma~\ref{lem:native-rate-separation-range}, the largest exponent of
transfer exceeds that of direct tuning in the ranges (i)--(iii) of that
lemma, and the two are equal outside them.  As the smaller root
of~\eqref{eq:native-rho-lower-root-main} is less than $1/\gamma-1$ (proof of
Lemma~\ref{lem:native-rate-separation-range}), these ranges together are
exactly the condition of the proposition.  It remains to pass from exponents
to the two requirements of Definition~\ref{def:fast-transfer}.  Write
$R_{\rm tr}$ and $R_{\rm dir}$ for the absolute excess losses of a transfer
allocation and of a direct allocation, the numerator and the denominator
of the ratio in~\eqref{eq:fast-def}.  For the ratio we consider the direct
allocations of Lemma~\ref{lem:native-direct-tuning-rate}, of width
$k=\mathcal F^{a+o(1)}$ with $a>0$ and with $G_k=k^{d+o(1)}$ grid intervals,
$d\ge0$; these are the allocations of Definition~\ref{def:fast-transfer}
whose width is a positive power of $\mathcal F$.

Suppose that the condition holds, and take the transfer
allocation of Lemma~\ref{lem:native-total-loss-comparison}.  It is of the
form~\eqref{eq:native-allocation-main}, so by
Lemma~\ref{lem:native-transfer-tuning-rate} it has the largest exponent
$E_{\rm tr}(\rho)$ of transfer: for every $\delta>0$,
$\mathbb P\{R_{\rm tr}\le\mathcal F^{-E_{\rm tr}(\rho)+\delta}\}\to1$.  For a
direct allocation, Lemma~\ref{lem:native-direct-tuning-rate} gives
$R_{\rm dir}$ as a power of $k^{-1}$ up to a factor $k^{o_{\mathbb P}(1)}$,
and by the proof of Corollary~\ref{cor:native-direct-tuning-exponent} this
power is at least $\mathcal F^{-E_{\rm dir}(\rho)-o(1)}$ for every width that
the budget allows.  Hence
$\mathbb P\{R_{\rm dir}\ge\mathcal F^{-E_{\rm dir}(\rho)-\delta}\}\to1$ for
every $\delta>0$.  Let $0<\epsilon<E_{\rm tr}(\rho)-E_{\rm dir}(\rho)$ and
$\delta=\{E_{\rm tr}(\rho)-E_{\rm dir}(\rho)-\epsilon\}/3$.  On the
intersection of the two events,
$\mathcal F^{\epsilon}R_{\rm tr}/R_{\rm dir}\le\mathcal F^{-\delta}$.  The ratio
in~\eqref{eq:fast-def} is therefore $o_{\mathbb P}(\mathcal F^{-\epsilon})$, with the
same $\epsilon$ for every direct allocation.
By Lemma~\ref{lem:native-total-loss-comparison},
\eqref{eq:native-total-loss-comparison-main} also holds with $q<1$ for every
feasible direct allocation, and
$L_{k,T_k}(\bar\eta_{k,T_k})>0$ almost surely
by~\eqref{eq:fixed-width-positive-residual}, so
$\mathbb P\{L_{m,T_m}(\bar\eta_{n,T_n})<L_{k,T_k}(\bar\eta_{k,T_k})\}\to1$.
Hence transfer is fast with rate separation.

Conversely, suppose that the condition fails.  Then the two largest
exponents are equal, to $E$ say, so transfer and direct tuning give the same
optimal polynomial rate, and we show that no transfer allocation
satisfies~\eqref{eq:fast-def}, for any $\epsilon>0$.  Fix a transfer
allocation, with $a_n,a_m>0$ as above.  It has exponent at most $E$, that
is, there is $c>0$ such that for every $\delta>0$,
$\mathbb P\{R_{\rm tr}\ge\mathcal F^{-E-\delta}\}\ge c$ for all large
$\mathcal F$.  For $\rho<1/\gamma-1$, where $E=E_{\rm dir}(\rho)\ge E_{\rm tr}(\rho)$, this
is Lemma~\ref{lem:native-transfer-tuning-rate}: part~(i)
with the bound on~\eqref{eq:native-transfer-general-rate} if $a_n<a_m$,
and part~(iii) if $a_n\ge a_m$.  For $\rho\ge1/\gamma+s$, where
$E=(1+\gamma s)/(r+\gamma)$, it
is~\eqref{eq:native-upper-endpoint-uniform-positive} at width $m$.  Now take
a direct allocation that attains $E$, given by
Corollary~\ref{cor:native-direct-tuning-exponent} or, for
$\rho\ge1/\gamma+s$, by $G_k=1$ at the largest feasible width
(Lemma~\ref{lem:native-rate-separation-range}).  Then
$\mathbb P\{R_{\rm dir}\le\mathcal F^{-E+\delta}\}\to1$ for every $\delta>0$.
With $\delta=\epsilon/3$, we get
$\mathcal F^{\epsilon}R_{\rm tr}/R_{\rm dir}\ge\mathcal F^{\epsilon/3}$ with
probability at least $c/2$ for all large $\mathcal F$, so the ratio
in~\eqref{eq:fast-def} is not $o_{\mathbb P}(\mathcal F^{-\epsilon})$.
The transfer allocation and $\epsilon$ were arbitrary, so transfer is not fast
with rate separation.
\end{proof}

\subsection{Fast transfer with rate separation under common horizon scaling}\label{app:common-horizon-transfer}

\begin{proof}[Proof of Theorem~\ref{thm:fast-transfer-common}]
All widths are trained for
the same $T=\lfloor m^\gamma\rfloor$ steps, so both excess losses are measured
relative to the same value $L_{\infty,T}(\eta_{\infty,T})$.

\medskip
\noindent\textbf{Step 1: Compute the exponents.} Multiplying the first lower bound in~\eqref{eq:common-rho-region-main} by
$r/(r+1)$ and the second by $1/(r+1)$ and adding shows that $\rho>1+2s$, and in
particular $\rho>1$.  Let $m$ be the largest integer with $m^r\lfloor m^\gamma\rfloor\le\mathcal F/2$,
and $T=\lfloor m^\gamma\rfloor$, so that $m^{r+\gamma}\asymp\mathcal F$.  For
direct tuning at width $k=m^{u+o(1)}$ with $G_k=m^{v+o(1)}$, the budget
$(G_k+1)k^rT\le\mathcal F$ gives $ru+v\le r$.  The two positive terms
in~\eqref{eq:coarse-grid-expansion} have orders
$T^{-\rho}G_k^{-1}=m^{-\gamma\rho-v+o(1)}$ and
$k^{-1}T^{-s}=m^{-u-\gamma s+o(1)}$.  The values $u_*$ and $v_*$ below
balance these two terms.  They solve $ru+v=r$ and $\gamma\rho+v=u+\gamma s$:
\begin{equation}\label{eq:common-allocation-quantities-appendix}
 u_*=\frac{r+\gamma(\rho-s)}{r+1},
 \qquad
 v_*=\frac{r\{1-\gamma(\rho-s)\}}{r+1},
 \qquad
 E_*=u_*+\gamma s=\gamma\rho+v_*.
\end{equation}
For $u=u_*$ and $v=v_*$, both orders are $m^{-E_*+o(1)}$.  Step~2 shows
that no direct allocation has an excess loss of smaller order.
The upper bound in~\eqref{eq:common-rho-region-main} is equivalent to
$\gamma(\rho-s)<1$, that is, to $0<v_*$ and $u_*<1$.  Substituting $v_*$ and
dividing by $r\gamma$ shows that the two lower bounds
in~\eqref{eq:common-rho-region-main} are equivalent to
\begin{equation}\label{eq:common-transfer-region-appendix}
 v_*<\gamma(1-s),
 \qquad
 v_*<r(1-2\gamma),
\end{equation}
respectively.  The second inequality
in~\eqref{eq:common-transfer-region-appendix} with $ru_*+v_*=r$ gives $u_*>2\gamma$, and
$u_*=\gamma(\rho-s)+v_*$ with the first gives
$u_*<\gamma(\rho+1-2s)$.  Therefore
\begin{equation}\label{eq:common-exponent-consequences}
 u_*>2\gamma,\qquad
 v_*<\gamma(1-s)<\gamma,\qquad
 u_*<\gamma(\rho+1-2s),\qquad
 E_*>\gamma.
\end{equation}

\medskip
\noindent\textbf{Step 2: A lower bound on the excess loss of every direct allocation.} We show that there is $c>0$ such that every feasible deterministic direct
allocation $(k,G_k)$ satisfies
\begin{equation}\label{eq:common-direct-lower-bound}
 \mathbb P\{L_{k,T}(\bar\eta_{k,T})-L_{\infty,T}(\eta_{\infty,T})
 \ge cm^{-E_*}\}\longrightarrow1.
\end{equation}
The budget gives $2k^rT\le\mathcal F\le Cm^rT$, so $k\le Cm$.  Every
subsequence has a further subsequence on which $k$ is bounded or
$k=m^{u+o(1)}$ for some $u\in[0,1]$, so it suffices to consider these cases.
Recall that $L_{\infty,T}(\eta_{\infty,T})\le CT^{-\rho}$ by
\eqref{eq:population-loss-order}, and that
$L_{k,T}(\eta)\ge\inf_{\theta\in\mathbb R^k}\frac12\|\Sigma^{1/2}W_k^\top\theta-b\|^2$
for every $\eta$, because every gradient-descent iterate is a parameter
$\theta\in\mathbb R^k$.

If $k$ is bounded, \eqref{eq:fixed-width-uniform-residual} with
$\varepsilon=CT^{-\rho}+cm^{-E_*}\to0$ gives~\eqref{eq:common-direct-lower-bound}.

If $k=m^{u+o(1)}\to\infty$ with $u\le\gamma/\alpha$,
Lemma~\ref{lem:rank-loss-lower-bound} gives $L_{k,T}(\eta)\ge ck^{-\alpha}=m^{-\alpha u+o(1)}$ for every learning rate.  Since $\alpha u\le\gamma$,
$\rho>1$ and $E_*>\gamma$, both $T^{-\rho}$ and $m^{-E_*}$ are smaller than
$k^{-\alpha}$ by a polynomial factor, which
gives~\eqref{eq:common-direct-lower-bound}.

Let $\gamma/\alpha<u<u_*$.  Then $T^{1/\alpha}/k\to0$, so
Lemma~\ref{lem:uniform-lperp-expansion} applies.  In this case, the
finite-width bias $B_T(\eta)/k$ gives the lower bound.
By Lemma~\ref{lem:Wu}, $L^\perp_{\infty,T}$ decreases on $[1,2]$
with derivative $-TF^\perp_{\infty,T}\ge-CT^{-\rho}$.  Since
$2-\eta_{\infty,T}\le CT^{-1}\log T$ by~\eqref{eq:eta-asymp} and
$\frac12(\eta_{\infty,T}-1)^{2T}\le CT^{-\rho-1}$
by~\eqref{eq:population-top-tail-loss},
\begin{equation}\label{eq:common-population-lower-floor}
 L^{\perp}_{\infty,T}(\eta)
 \ge L^{\perp}_{\infty,T}(2)
 \ge L_{\infty,T}(\eta_{\infty,T})-CT^{-\rho-1}\log T,
 \qquad\eta\in[1,2].
\end{equation}
In~\eqref{eq:uniform-lower-loss}, $B_T(\eta)/k\ge ck^{-1}T^{-s}$ uniformly on
$[1,2]$, and the fluctuation is $O_{\mathbb P}(\sigma_{k,T})$
by~\eqref{eq:lower-linear-random-supremum}.  The fluctuation and the term
$CT^{-\rho-1}\log T$ in~\eqref{eq:common-population-lower-floor} are smaller
than $k^{-1}T^{-s}$ by a polynomial factor:
\begin{equation}\label{eq:common-middle-noise-ratio}
 \frac{\sigma_{k,T}}{k^{-1}T^{-s}}
 =m^{\{u-\gamma(\rho+1-2s)\}/2+o(1)},
 \qquad
 \frac{T^{-\rho-1}\log T}{k^{-1}T^{-s}}
 =m^{u-\gamma(\rho+1-s)+o(1)},
\end{equation}
where $u<u_*<\gamma(\rho+1-2s)$ and
$u-\gamma(\rho+1-s)<u_*-\gamma(\rho+1-s)=v_*-\gamma<0$.  Since the
contribution of the largest eigenvalue to $L_{k,T}(\eta)$ is nonnegative,
uniformly in $\eta\in[1,2]$,
\begin{equation*}
 L_{k,T}(\eta)-L_{\infty,T}(\eta_{\infty,T})
 \ge L^\perp_{k,T}(\eta)-L_{\infty,T}(\eta_{\infty,T})
 \ge ck^{-1}T^{-s}=m^{-u-\gamma s+o(1)},
\end{equation*}
which is larger than $m^{-E_*}$ by a polynomial factor.

Let $u\ge u_*$.  In this case, the two positive terms
in~\eqref{eq:coarse-grid-expansion} give the lower bound.  The budget gives
$G_k^{-1}\ge c\,(k/m)^r$, so $G_k\le m^{v_*+o(1)}$ by $ru_*+v_*=r$.  By $v_*<\gamma$ and $u_*>2\gamma$,
\begin{equation*}
 \frac{T}{G_k\log T}\longrightarrow\infty,
 \qquad \frac{T^2}{k}\longrightarrow0,
\end{equation*}
so Lemma~\ref{lem:coarse-grid-penultimate} gives $\bar\eta_{k,T}=2-G_k^{-1}$,
and the two positive terms
in~\eqref{eq:coarse-grid-expansion} are at least
$c\{(k/m)^rT^{-\rho}+k^{-1}T^{-s}\}$.  Minimizing over $k$ gives
\begin{equation*}
 \inf_{k>0}\left\{k^{-1}T^{-s}+(k/m)^rT^{-\rho}\right\}
 \asymp m^{-r/(r+1)}T^{-(\rho+rs)/(r+1)}
 \asymp m^{-E_*},
\end{equation*}
because $E_*=(r+\gamma\rho+r\gamma s)/(r+1)$.  The fluctuation is $O_{\mathbb P}(\sigma_{k,T})$. As $\sigma_{k,T}\asymp k^{-1/2}T^{-(\rho+1)/2}$ decreases in $k$ and $k\ge m^{u_*+o(1)}$,
\begin{equation*}
 \sigma_{k,T}\le m^{-\{u_*+\gamma(\rho+1)\}/2+o(1)}
 =m^{-E_*-\{\gamma(\rho+1-2s)-u_*\}/2+o(1)},
\end{equation*}
which is $o(m^{-E_*})$ by~\eqref{eq:common-exponent-consequences}.
In~\eqref{eq:coarse-grid-expansion}, the remainder
$o_{\mathbb P}(k^{-1}T^{-s})$ is negligible compared with $ck^{-1}T^{-s}$, and with
$N>E_*/\gamma$ the remainder $o_{\mathbb P}(T^{-N})$ is
$o_{\mathbb P}(m^{-E_*})$.  Hence with probability tending to one,
\begin{equation}\label{eq:common-boundary-slow-factor}
 L_{k,T}(\bar\eta_{k,T})-L_{\infty,T}(\eta_{\infty,T})
 \ge c\left\{k^{-1}T^{-s}+(k/m)^rT^{-\rho}\right\}
 -o_{\mathbb P}(m^{-E_*})
 \ge cm^{-E_*}.
\end{equation}

\medskip
\noindent\textbf{Step 3: Construct the transfer allocation.} By Step~2, every feasible direct allocation with $k=m^{u+o(1)}$ and
$u\ge u_*$ has $G_k\le m^{v_*+o(1)}$.  Transfer can afford a grid finer than
$m^{-v_*}$ at a smaller width and still train the model of width $m$.
By~\eqref{eq:common-transfer-region-appendix}, we may choose constants $d$ and
$a$ with
\begin{equation}\label{eq:common-transfer-choice-appendix}
 v_*<d<\min\{\gamma,r(1-2\gamma)\},
 \qquad
 2\gamma<a<1-d/r,
\end{equation}
and take $n=\lfloor m^a\rfloor$ and $G_n=\lceil m^d\rceil$.  Then $n=o(m)$,
$G_n\to\infty$, $T^2/n=m^{2\gamma-a+o(1)}\to0$, and
$G_n^{-1}=m^{-d+o(1)}\gg(\log T)/T$ because $d<\gamma$.
Lemma~\ref{lem:coarse-grid-penultimate} therefore gives
$\bar\eta_{n,T}=2-G_n^{-1}$.  The expansion
\eqref{eq:coarse-grid-expansion} of that lemma also holds at width $m$, with
the same $G=G_n$, because $T^2/m\to0$.  In this expansion, the first term is of order
$T^{-\rho}G_n^{-1}$, the term $B_T(2-G_n^{-1})/m$ is at most
$Cm^{-1}T^{-s}$, and the fluctuation is
$O_{\mathbb P}(m^{-1/2}T^{-(\rho+1)/2})$
by~\eqref{eq:lower-linear-random-supremum}.  Taking $N$ so large that
$T^{-N}=O(m^{-1}T^{-s})$ gives
\begin{equation}\label{eq:common-transfer-three-terms}
 L_{m,T}(\bar\eta_{n,T})-L_{\infty,T}(\eta_{\infty,T})
 =O_{\mathbb P}\!\left(
   m^{-1}T^{-s}+m^{-1/2}T^{-(\rho+1)/2}+T^{-\rho}m^{-d}
 \right).
\end{equation}
The three exponents of $m$ are $1+\gamma s$, $\frac12\{1+\gamma(\rho+1)\}$
and $\gamma\rho+d$, and they exceed $E_*$ by
\begin{equation*}
 1-u_*,\qquad
 \frac12(1-u_*)+\frac12\{\gamma(\rho+1-2s)-u_*\},\qquad
 d-v_*,
\end{equation*}
which are positive.  The grid search costs
$(G_n+1)n^rT=m^{ar+d+\gamma+o(1)}$, which is $o(m^rT)$ by $a<1-d/r$.
Since $m^rT\le\mathcal F/2$, the total cost is at most $\mathcal F$ for all
large $\mathcal F$, and $(G_n+1)n^rT/\mathcal F\to0$.

\medskip
\noindent\textbf{Step 4: Compare with direct tuning and order the optimal losses by width.} Choose $\epsilon>0$ such that $(r+\gamma)\epsilon$ is smaller than the three
positive differences in Step~3.
Since $m^{r+\gamma}\asymp\mathcal F$,
\eqref{eq:common-direct-lower-bound} and~\eqref{eq:common-transfer-three-terms}
give, for every feasible direct allocation,
\begin{equation*}
 \frac{
 \left|L_{m,T}(\bar\eta_{n,T})
       -L_{\infty,T}(\eta_{\infty,T})\right|
 }{
 \left|L_{k,T}(\bar\eta_{k,T})
       -L_{\infty,T}(\eta_{\infty,T})\right|
 }
 =o_{\mathbb P}(\mathcal F^{-\epsilon}),
\end{equation*}
which is the rate-separation condition in Definition~\ref{def:fast-transfer}.
Moreover, the excess loss of direct tuning is at least $cm^{-E_*}$, while that of transfer is
$o_{\mathbb P}(m^{-E_*})$, so
$\mathbb P\{L_{m,T}(\bar\eta_{n,T})<L_{k,T}(\bar\eta_{k,T})\}\to1$.

It remains to prove~\eqref{eq:width-ordering-main}.  Since $T^2/n\to0$ and
$n=o(m)$, Theorem~\ref{thm:growing-fast-transfer-main} applies at widths $n$
and $m$.  By~\eqref{eq:loss-kernel-variance},
$\sigma_{m,T}=\sigma_{n,T}\sqrt{n/m}=o(\sigma_{n,T})$, and
$m^{-1}B_T(\eta_{\infty,T})=(n/m)\,n^{-1}B_T(\eta_{\infty,T})$.
Subtracting the two instances of~\eqref{eq:growing-shifted-main} gives
\begin{equation*}
 L_{n,T}(\eta_{n,T})-L_{m,T}(\eta_{m,T})
 =n^{-1}B_T(\eta_{\infty,T})\{1+o_{\mathbb P}(1)\}
 +O_{\mathbb P}(\sigma_{n,T}).
\end{equation*}
By~\eqref{eq:common-transfer-choice-appendix},
$a<1-d/r<1-v_*/r=u_*<\gamma(\rho+1-2s)$, so
$T^{\rho+1-2s}/n\to\infty$, and~\eqref{eq:common-bias-noise-ratio} gives
$n^{-1}B_T(\eta_{\infty,T})/\sigma_{n,T}\to\infty$.  Hence the right-hand side is
positive with probability tending to one, which
proves~\eqref{eq:width-ordering-main}.
\end{proof}

\clearpage

\subsection{Compute-optimal scaling and learning-rate transfer}\label{app:compute-optimal-proofs}

\begin{figure}[!htb]
\centering
\includegraphics[width=\linewidth]{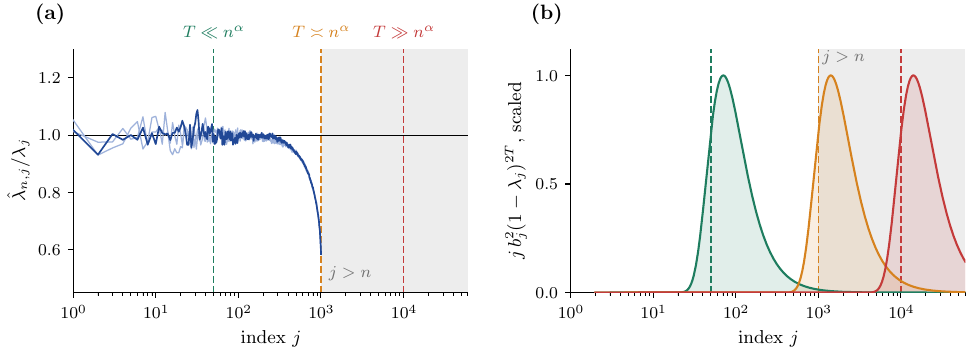}
\caption{Which eigenvalues determine the loss of GD at horizon $T$ ($\alpha=2$, $\beta=3$, $n=1000$). \textbf{(a)} The ratios $\widehat\lambda_{n,j}/\lambda_j$ of the $j$th largest eigenvalues of $A_n$ and $\Sigma$ for three sketches. \textbf{(b)} The contribution of the $j$th eigenvector of $\Sigma$ to the infinite-width loss at $\eta=1$, per unit of $\log j$, for $T=n^\alpha/400$, $n^\alpha$ and $100\,n^\alpha$. The dashed lines mark $\lambda_j=1/T$, and the shading marks the indices $j>n$ beyond the rank of $A_n$. The loss comes from the eigenvalues of order $1/T$. The corresponding eigenvalues of $A_n$ are close to those of $\Sigma$ only for $T\ll n^\alpha$.}
\label{fig:horizon-scales}
\end{figure}

The loss expansions of the previous appendices assume horizons much shorter
than $n^\alpha$.  After $T$ steps with a learning rate in $[1,2]$, gradient
descent fits about $T^{1/\alpha}$ directions, while a model of width $n$ can fit
only about $n$ directions (Lemma~\ref{lem:rank-loss-lower-bound} and
Figure~\ref{fig:horizon-scales}).  So compute-optimal horizons can be of order
$n^\alpha$, and in this appendix we minimize the loss over all widths and
horizons allowed by the budget.

\subsubsection{Compute-optimal scaling}
\label{app:compute-optimal-scaling}

We prove Proposition~\ref{prop:compute-optimal-allocation} and
Corollaries~\ref{cor:compute-optimal-scaling-low}--\ref{cor:compute-optimal-scaling-high}.
When $T$ is of order $n^\alpha$, we find the limit of the rescaled optimal loss
through the resolvent of the $n\times n$ matrix $n^\alpha W_n\Sigma W_n^\top$, and
we then minimize the loss under the budget constraint.  Throughout,
$c_0$, $c_1$ and $\ell$ are as defined before
Lemma~\ref{lem:compute-optimized-loss}, and $c_2$ is the constant of
Lemma~\ref{lem:uniform-lperp-expansion}.

\paragraph{The resolvent of the sketched covariance.}
We first identify the limit of the normalized trace of the resolvent of
$n^\alpha W_n\Sigma W_n^\top=\sum_{j\ge1}(n/j)^\alpha(W_ne_j)(W_ne_j)^\top$.
Let
\begin{equation}\label{eq:compute-resolvent-limit-definition}
 K_\alpha=\int_0^\infty\frac{dx}{1+x^\alpha}
 =\frac{\pi}{\alpha\sin(\pi/\alpha)},
 \qquad
 tu_\alpha(t)+K_\alpha u_\alpha(t)^{1/\alpha}=1.
\end{equation}
The left-hand side of the second equation is a continuous function of
$u_\alpha(t)\in(0,\infty)$ that increases strictly from $0$ to $\infty$, so this
equation has a unique positive solution for every $t>0$.  The next
lemma shows that $u_\alpha(t)$ is the limit of the normalized trace of the
resolvent.

\begin{lemma}
\label{lem:compute-dual-resolvent}
For $t>0$ and integers $p\ge0$, let
\begin{equation*}
 D_{n,p}(t)=\left\{\sum_{j>p}\left(\frac nj\right)^\alpha
 (W_ne_j)(W_ne_j)^\top+tI_n\right\}^{-1},
 \qquad
 u_n(t)=\frac1n\operatorname{tr}D_{n,0}(t),
\end{equation*}
and let $q_j=(W_ne_j)^\top D_n^{(j)}(t)(W_ne_j)$, where $D_n^{(j)}(t)$ is the
inverse obtained from $D_{n,0}(t)$ by removing the $j$th summand.  Then
$u_n(t)\to u_\alpha(t)$ in probability, and so does
$n^{-1}\operatorname{tr}D_{n,p}(t)$ for every fixed $p$.  Moreover, for
every fixed $R<\infty$,
\begin{equation}\label{eq:compute-low-rho-uniform-leave-one-out}
 \max_{j\le Rn}|q_j-u_\alpha(t)|\longrightarrow0
 \quad\text{in probability}.
\end{equation}
\end{lemma}

\begin{proof}
We follow the standard leave-one-out argument for the Stieltjes transform of
sample covariance matrices~\citep{silverstein1995empirical}.  We have
$u_n(t)\le1/t$.  By
Lemma~\ref{lem:compute-small-dual-eigenvalues}, at least $cn$ eigenvalues of $n^\alpha W_n\Sigma W_n^\top$ lie in
$[0,C]$, so $u_n(t)\ge c/(C+t)$.  Removing one summand changes the trace of
the inverse by at most $1/t$, so removing $p$ summands changes $u_n(t)$ by at
most $p/(nt)$.  This reduces the claim for $n^{-1}\operatorname{tr}D_{n,p}(t)$
to the convergence of $u_n(t)$.

By the Sherman--Morrison formula~\citep{sherman1950adjustment},
$(W_ne_j)^\top D_{n,0}(t)(W_ne_j)=q_j/\{1+(n/j)^\alpha q_j\}$.  Taking the trace of
\begin{equation*}
 I_n=D_{n,0}(t)\Bigl\{\sum_{j\ge1}\left(\frac nj\right)^\alpha(W_ne_j)(W_ne_j)^\top
 +tI_n\Bigr\}
\end{equation*}
and dividing by $n$ gives
\begin{equation}\label{eq:compute-dual-resolvent-equation}
 1=tu_n(t)+\frac1n\sum_{j\ge1}
 \frac{(n/j)^\alpha q_j}{1+(n/j)^\alpha q_j}.
\end{equation}
Conditional on the columns $W_ne_i$, $i\ne j$, the vector $\sqrt nW_ne_j$ is
standard Gaussian and independent of $D_n^{(j)}(t)$, and
$\|D_n^{(j)}(t)\|_{\op}\le1/t$, $\|D_n^{(j)}(t)\|_F\le\sqrt n/t$.  The
Hanson--Wright inequality~\citep{vershynin2026high} gives, for
$0<\delta\le1$,
\begin{equation}\label{eq:compute-leave-one-out-concentration}
 \mathbb P\left\{\left|q_j-\frac1n\operatorname{tr}D_n^{(j)}(t)\right|
 >\delta\,\middle|\,(W_ne_i)_{i\ne j}\right\}
 \le2e^{-c_tn\delta^2}.
\end{equation}
A union bound and $|n^{-1}\operatorname{tr}D_n^{(j)}(t)-u_n(t)|\le1/(nt)$ give
$\max_{j\le Rn}|q_j-u_n(t)|=o_{\mathbb P}(1)$ for every fixed $R$.  Since
$q\mapsto aq/(1+aq)$ has derivative at most $1/q$ for every $a\ge0$, and
$u_n(t)$ is bounded below, the first $\lfloor Rn\rfloor$ terms
in~\eqref{eq:compute-dual-resolvent-equation} may be evaluated at
$q_j=u_n(t)$ with a total error $o_{\mathbb P}(1)$.  The remaining terms have
expectation at most $(nt)^{-1}\sum_{j>Rn}(n/j)^\alpha\le C_tR^{1-\alpha}$,
both before and after this replacement.  Markov's inequality and
$R\to\infty$ give
\begin{equation*}
 1=tu_n(t)+\frac1n\sum_{j\ge1}
 \frac{(n/j)^\alpha u_n(t)}{1+(n/j)^\alpha u_n(t)}+o_{\mathbb P}(1).
\end{equation*}

Uniformly for $u$ in compact subsets of $(0,\infty)$, the sum converges to
$\int_0^\infty u/(x^\alpha+u)\,dx=K_\alpha u^{1/\alpha}$.  Since
$c/(C+t)\le u_n(t)\le1/t$, this uniform
convergence and the last equation give
$tu_n(t)+K_\alpha u_n(t)^{1/\alpha}\to1$ in probability.  The function
$u\mapsto tu+K_\alpha u^{1/\alpha}$ is continuous and strictly increasing
from $(0,\infty)$ onto $(0,\infty)$ and equals $1$ at $u_\alpha(t)$
by~\eqref{eq:compute-resolvent-limit-definition}, so its inverse is continuous and
$u_n(t)\to u_\alpha(t)$ in probability.  Together with the
uniform bound on $|q_j-u_n(t)|$, this
proves~\eqref{eq:compute-low-rho-uniform-leave-one-out}.
\end{proof}

\paragraph{The spectral measure.}
For $T$ of order $n^\alpha$, we write the loss as an integral with respect
to a measure on the spectrum of $n^\alpha A_n$, and we find the limit of this
measure through its transforms.  For $t>0$, let
$Q_n(t)=t(n^\alpha A_n+tI)^{-1}$, so that $0\preceq Q_n(t)\preceq I$.  Let
$N_n=n^{\alpha\rho}$ if $0<\rho<1$, $N_n=n^\alpha/\log n$ if $\rho=1$, and
$N_n=n^\alpha$ if $\rho>1$.  By Lemma~\ref{lem:rank-loss-lower-bound}, the
loss of a width-$n$ model is at least of order $N_n^{-1}$.  Let
$\widehat\nu_n$ be the measure on $[0,\infty)$ with
\[
 \int_0^\infty f(x)\,\widehat\nu_n(dx)=N_n\langle b,f(n^\alpha A_n)b\rangle
\]
for every continuous $f$ on $[0,\infty)$.  The weight of $\widehat\nu_n$ at each
eigenvalue of $n^\alpha A_n$ is $N_n$ times the squared norm of the projection
of $b$ onto the corresponding eigenspace.  Define
\begin{align*}
 m_n(t)&=\int_0^\infty\frac{t}{x+t}\,\widehat\nu_n(dx)
 =N_n\langle b,Q_n(t)b\rangle,\\
 m_n(t)-tm_n'(t)&=\int_0^\infty\left(\frac{t}{x+t}\right)^2\widehat\nu_n(dx)
 =N_n\|Q_n(t)b\|^2.
\end{align*}
By~\eqref{eq:gd-loss},
$N_nL_{n,T}(\eta)=\frac12\int_0^\infty(1-\eta x/n^\alpha)^{2T}\widehat\nu_n(dx)$.
For $T=\lfloor\tau n^\alpha\rfloor$ and $\eta$ close to $2$, the integrand is
close to $e^{-4\tau x}$ for $x$ of order one.  The next lemma shows that if
$m_n(t)-tm_n'(t)$ converges for every $t>0$, then the rescaled optimal loss
converges to $\frac12\int e^{-4\tau x}\nu(dx)$, where $\nu$ is the measure
whose transform is the limit.

\begin{lemma}\label{lem:compute-transform-limit}
Suppose that for every $t>0$,
$\int_0^\infty\{t/(x+t)\}^2\widehat\nu_n(dx)\to g(t)$ in probability, where
$g(t)/t^2\to0$ as $t\to\infty$.  Then for every
$0<\tau_{\min}<\tau_{\max}<\infty$,
\begin{equation}\label{eq:compute-transform-loss-limit}
 \sup_{\tau_{\min}\le\tau\le\tau_{\max}}
 \left|N_nL_{n,\lfloor\tau n^\alpha\rfloor}
 (\eta_{n,\lfloor\tau n^\alpha\rfloor})-H(\tau)\right|
 \longrightarrow0
 \quad\text{in probability},
\end{equation}
where $\nu$ is the unique positive measure on $[0,\infty)$ with
$\int(1+x)^{-2}\nu(dx)<\infty$ and $\int_0^\infty\{t/(x+t)\}^2\nu(dx)=g(t)$
for all $t>0$, and $H(\tau)=\frac12\int_0^\infty e^{-4\tau x}\nu(dx)$.
Moreover, $H$ is
continuous on $(0,\infty)$, and $H(\tau)\to\frac12\nu(\{0\})$ as
$\tau\to\infty$.
\end{lemma}

\begin{proof}
Since $\widehat\nu_n([0,\infty))=N_n\|b\|^2$ tends to infinity, we consider the
measures $(1+x)^{-2}\widehat\nu_n(dx)$ instead.  By the case $t=1$,
$\int_0^\infty(1+x)^{-2}\widehat\nu_n(dx)\to g(1)$ in probability.

\medskip
\noindent\textbf{Step 1: The limit measure.} We show that $(1+x)^{-2}\widehat\nu_n(dx)$ converges weakly in probability to
a measure determined by $g$.  It suffices to show that every subsequence has a
further subsequence along which this convergence holds almost surely.
Take any subsequence.  By a diagonal
argument, it has a further subsequence along which almost surely
$\int\{t/(x+t)\}^2\widehat\nu_n(dx)\to g(t)$ for every positive rational $t$.

For $x>M\ge1$, $(1+x)^{-2}$ is at most a constant times
$M^{-2}\{M/(x+M)\}^2$.
Hence the upper limit of $\int_{(M,\infty)}(1+x)^{-2}\widehat\nu_n(dx)$ is at
most $Cg(M)/M^2$ for every rational $M\ge1$.  These measures are tight, since $g(M)/M^2\to0$ and
$\int_0^\infty(1+x)^{-2}\widehat\nu_n(dx)\to g(1)$.

Let $\mu$ be a weak limit point.  As $(1+x)^2\{t/(x+t)\}^2$ is bounded and
continuous in $x\in[0,\infty)$, $\mu$ satisfies
$\int(1+x)^2\{t/(x+t)\}^2\mu(dx)=g(t)$ for every positive rational $t$.  This
integral is continuous in $t>0$ by dominated convergence.  With
$(x+t)^{-2}=\int_0^\infty ve^{-(x+t)v}\,dv$, Tonelli's theorem gives
\begin{equation*}
 \int_0^\infty(1+x)^2\left(\frac{t}{x+t}\right)^2\mu(dx)
 =t^2\int_0^\infty ve^{-tv}\left\{\int_0^\infty(1+x)^2e^{-vx}\mu(dx)\right\}dv,
\end{equation*}
where the inner integral is continuous in $v>0$.  By the uniqueness of Laplace
transforms, the values of $g$ at rational $t$ determine the inner integral for
every $v>0$, and hence $\mu$.  So all weak limit points are the same measure
$\mu$, and $(1+x)^{-2}\widehat\nu_n(dx)$ converges weakly to $\mu$ almost surely
along the further subsequence.

For every $t>0$, the integrand $(1+x)^2\{t/(x+t)\}^2$ is bounded and
continuous, so $\nu(dx)=(1+x)^2\mu(dx)$ satisfies
$\int\{t/(x+t)\}^2\nu(dx)=g(t)$.  If $\nu'$ is another positive measure with
$\int(1+x)^{-2}\nu'(dx)<\infty$ and the same transform, the same
argument applied to $(1+x)^{-2}\nu'(dx)$ shows that $\nu'=\nu$.

\medskip
\noindent\textbf{Step 2: The limit of the rescaled optimal loss.} Fix $0<\tau_{\min}<\tau_{\max}$, and let $T=\lfloor\tau n^\alpha\rfloor$ with
$\tau_{\min}\le\tau\le\tau_{\max}$.  Since $\eta_{n,T}$ minimizes $L_{n,T}$
over $[1,2]$, it suffices to bound $N_nL_{n,T}(\eta)$ from below for every
$\eta\in[1,2]$ and from above at $\eta=2-n^{-1/4}$ by two quantities that
converge to $H(\tau)$ in probability, uniformly in $\tau$.  We show that the learning rate $2-n^{-1/4}$ is far enough
below $2$ that the contribution of the eigenvalues of $n^\alpha A_n$ above
$n^\alpha/4$ tends to zero, and close enough to $2$ that the integrand has the same limit as at $2$.

For every $\eta\in[1,2]$ and $0\le x\le n^\alpha/4$, we have
$0\le1-2x/n^\alpha\le1-\eta x/n^\alpha$, so
\begin{equation}\label{eq:compute-long-horizon-kernel-lower-bound}
 N_nL_{n,T}(\eta)\ge\int_{[0,n^\alpha/4]}\frac12
 \left(1-\frac{2x}{n^\alpha}\right)^{2T}\widehat\nu_n(dx).
\end{equation}
For the upper bound, Lemma~\ref{lem:sample-covariance-basic} gives
$\|A_n\|_{\op}\le1+\frac18n^{-1/4}$, and then
$|1-(2-n^{-1/4})\lambda|\le1-\frac12n^{-1/4}$ for every
$\lambda\in[1/4,\|A_n\|_{\op}]$.  As $N_n\le n^\alpha$, it follows that
\begin{equation}\label{eq:compute-long-horizon-upper-tail}
 N_nL_{n,T}(2-n^{-1/4})\le\int_{[0,n^\alpha/4]}\frac12
 \left\{1-\frac{(2-n^{-1/4})x}{n^\alpha}\right\}^{2T}\widehat\nu_n(dx)
 +\frac12n^\alpha\|b\|^2e^{-Tn^{-1/4}},
\end{equation}
and the last term tends to zero uniformly for $\tau\in[\tau_{\min},\tau_{\max}]$.

It remains to show that the integrals
in~\eqref{eq:compute-long-horizon-kernel-lower-bound}
and~\eqref{eq:compute-long-horizon-upper-tail} converge to $H(\tau)$ in
probability, uniformly for $\tau\in[\tau_{\min},\tau_{\max}]$.  Fix $\tau$ first.  Both integrands
converge to $\frac12e^{-4\tau x}$ uniformly for $x$ in compact sets, and both
are at most $e^{-\tau_{\min}x}$ for large $n$.  Fix $M$ with $\nu(\{M\})=0$,
and write each integral with respect to $(1+x)^{-2}\widehat\nu_n(dx)$ with the
integrand multiplied by $(1+x)^2$.  By the uniform convergence of the
integrands and Step~1, the part over $[0,M]$ converges in probability to the
corresponding part of $H(\tau)$.  The part over $(M,\infty)$ is at most
\begin{equation*}
 \sup_{x\ge M}(1+x)^2e^{-\tau_{\min}x}\int_0^\infty(1+x)^{-2}\widehat\nu_n(dx),
\end{equation*}
where the integral is bounded in probability.  With $\nu$ in place of
$\widehat\nu_n$, the same bound holds for the part of $H(\tau)$ over
$(M,\infty)$.  Letting $n\to\infty$ and then
$M\to\infty$ gives the convergence for each fixed $\tau$.

Now we prove the uniformity in $\tau$.  Both integrals are nonincreasing
in $T$ and hence in $\tau$, since $1-2x/n^\alpha$ and $1-(2-n^{-1/4})x/n^\alpha$
lie in $[0,1]$ for $0\le x\le n^\alpha/4$.  Also, $H$ is nonincreasing on
$(0,\infty)$ and continuous by dominated convergence.  Take a finite set of points in
$[\tau_{\min},\tau_{\max}]$ containing both endpoints.  The supremum over
$[\tau_{\min},\tau_{\max}]$ of the distance between each integral and $H$ is at
most the maximum of this distance over the set plus the largest variation of
$H$ between neighboring points.  This maximum tends to zero in probability, and
this variation is arbitrarily small if the points are close enough together.  This
proves~\eqref{eq:compute-transform-loss-limit}.  The limit of $H$ as
$\tau\to\infty$ follows by dominated convergence.
\end{proof}

\paragraph{The entries of $Q_n(t)$.}
We compute the limits of $m_n$ from the entries of $Q_n(t)$ in the
eigenbasis of $\Sigma$.  Since $Q_n(t)=I-n^\alpha\Sigma^{1/2}W_n^\top D_{n,0}(t)W_n\Sigma^{1/2}$ and the Sherman--Morrison formula gives $(W_ne_j)^\top D_{n,0}(t)W_ne_j=q_j/\{1+(n/j)^\alpha q_j\}$,
\begin{equation}\label{eq:compute-low-rho-diagonal-resolvent}
 \langle e_j,Q_n(t)e_j\rangle
 =\frac1{1+(n/j)^\alpha q_j}.
\end{equation}
Let $\Lambda_p=\operatorname{diag}(\lambda_1,\ldots,\lambda_p)$, and let $X_p$
be the matrix defined before Lemma~\ref{lem:compute-coordinate-approximation},
at width $n$.  The Woodbury
identity~\citep{hager1989updating} gives
\begin{equation}\label{eq:compute-head-block}
 \{\langle e_i,Q_n(t)e_j\rangle\}_{i,j\le p}
 =\left\{I_p+n^\alpha\Lambda_p^{1/2}X_pD_{n,p}(t)X_p^\top\Lambda_p^{1/2}\right\}^{-1}.
\end{equation}
Conditional on the rank-one matrices $(W_ne_j)(W_ne_j)^\top$, $j\ge1$, the
columns $W_ne_j$ have independent uniformly random signs, which multiply the
entry $\langle e_i,Q_n(t)e_j\rangle$ by the product of the signs of columns
$i$ and $j$.  So conditionally on these matrices, a quadratic form of
$Q_n(t)$ in finitely many coordinates is $\varepsilon^\top B\varepsilon$ for a
fixed positive semidefinite matrix $B$ and a vector $\varepsilon$ of
independent random signs, and
\begin{equation}\label{eq:compute-row-sign-variance}
 \mathbb E_\varepsilon(\varepsilon^\top B\varepsilon)=\tr B,
 \qquad
 \operatorname{Var}_\varepsilon(\varepsilon^\top B\varepsilon)
 \le2\|B\|_{\op}\tr B.
\end{equation}

\paragraph{The case $0<\rho\le1$.}
For $0<\rho\le1$, the proof of the next lemma shows that $m_n(t)\to m_\rho(t)$
in probability, where
\begin{equation}\label{eq:compute-low-rho-resolvent-function}
 m_\rho(t)=
 \begin{cases}
  \displaystyle\frac{\pi}{\alpha\sin(\pi\rho)}
  u_\alpha(t)^{-\rho},&0<\rho<1,\\[6pt]
  u_\alpha(t)^{-1},&\rho=1,
 \end{cases}
 \qquad t>0.
\end{equation}

\begin{lemma}
\label{lem:compute-low-rho-spectral-limit}
If $0<\rho\le1$, there is a unique positive measure $\nu_\rho$ on
$[0,\infty)$ such that
$\int(1+x)^{-2}\nu_\rho(dx)<\infty$ and
\begin{equation}\label{eq:compute-low-rho-measure-transform}
 \int_0^\infty\left(\frac{t}{x+t}\right)^2\nu_\rho(dx)
 =m_\rho(t)-tm_\rho'(t),
 \qquad t>0.
\end{equation}
Define
\begin{equation}\label{eq:compute-low-rho-horizon-function}
 H_\rho(\tau)=\frac12\int_0^\infty e^{-4\tau x}\nu_\rho(dx),
 \qquad \tau>0.
\end{equation}
Then $H_\rho$ is positive and continuous.  Uniformly for $\tau$ in any
compact subinterval of $(0,\infty)$,
\begin{equation}\label{eq:compute-low-rho-long-horizon-loss}
 \begin{cases}
  n^{\alpha\rho}L_{n,\lfloor\tau n^\alpha\rfloor}
  (\eta_{n,\lfloor\tau n^\alpha\rfloor})
  \longrightarrow H_\rho(\tau),&0<\rho<1,\\[3pt]
  \displaystyle\frac{n^\alpha}{\log n}
  L_{n,\lfloor\tau n^\alpha\rfloor}
  (\eta_{n,\lfloor\tau n^\alpha\rfloor})
  \longrightarrow H_1(\tau),&\rho=1,
 \end{cases}
\end{equation}
in probability.  Moreover,
\begin{alignat}{3}
 H_\rho(\tau)&\sim c_0\tau^{-\rho}\quad(\tau\downarrow0),
 &\qquad H_\rho(\tau)&\longrightarrow\tfrac12\nu_\rho(\{0\})>0\quad(\tau\to\infty),
 &\qquad&0<\rho<1,
 \label{eq:compute-low-rho-horizon-limits}\\
 H_1(\tau)&\sim\alpha c_2\tau^{-s}\quad(\tau\downarrow0),
 &\qquad H_1(\tau)&\longrightarrow\tfrac12\nu_1(\{0\})>0\quad(\tau\to\infty),
 &\qquad&\rho=1.
 \label{eq:compute-rho-one-horizon-limits}
\end{alignat}
\end{lemma}

\begin{proof}
By Lemma~\ref{lem:compute-transform-limit}, it suffices to show that for
every $t>0$ the transform
$m_n(t)-tm_n'(t)=\int\{t/(x+t)\}^2\widehat\nu_n(dx)$ converges in probability
to $m_\rho(t)-tm_\rho'(t)$, and that this limit is $o(t^2)$ as $t\to\infty$.
These two facts give the measure $\nu_\rho$, the continuity of $H_\rho$
and~\eqref{eq:compute-low-rho-long-horizon-loss}.

\medskip
\noindent\textbf{Step 1: The limit of $m_n(t)$ for $0<\rho<1$.} Here the limit comes from the coordinates $j$ of order $n$.  Fix $0<\delta<M$, and split the double sum
$N_n\langle b,Q_n(t)b\rangle
=n^{\alpha\rho}\sum_{i,j}b_ib_j\langle e_i,Q_n(t)e_j\rangle$ according to
whether $i$ and $j$ lie below $\delta n$, between $\delta n$ and $Mn$, or
above $Mn$.  On the middle block, conditional on the rank-one matrices, the
mean of the quadratic form is its diagonal part, and
\eqref{eq:compute-low-rho-diagonal-resolvent},
\eqref{eq:compute-low-rho-uniform-leave-one-out} and $\alpha\rho=\beta-1$ give
\begin{equation*}
 n^{\alpha\rho}\sum_{\delta n\le j\le Mn}
 \frac{j^{-\beta}}{1+(n/j)^\alpha q_j}
 \longrightarrow
 \int_\delta^M\frac{x^{-\beta}}{1+u_\alpha(t)x^{-\alpha}}\,dx
 \qquad\text{in probability}.
\end{equation*}
On this block, since $Q_n(t)\preceq I$, the matrix $\{b_ib_j\langle
e_i,Q_n(t)e_j\rangle\}$ has operator norm at most $C_{\delta,M}n^{-\beta}$ and
trace at most $C_{\delta,M}n^{1-\beta}$, so
\eqref{eq:compute-row-sign-variance} bounds the conditional variance after
multiplication by $n^{2\alpha\rho}$ by $C_{\delta,M}/n$.  For $j<\delta n$,
the $q_j$ are bounded below with probability tending to one, so the
conditional mean of the first block is at most
\begin{equation*}
 Cn^{\alpha\rho-\alpha}\sum_{j<\delta n}j^{\alpha-\beta}
 \le C\delta^{\alpha(1-\rho)}.
\end{equation*}
Since $Q_n(t)\preceq I$, the last block contributes at most
$n^{\alpha\rho}\sum_{j>Mn}j^{-\beta}\le CM^{-\alpha\rho}$, and the
Cauchy--Schwarz inequality for the form $\langle\cdot,Q_n(t)\cdot\rangle$
bounds the cross terms.  Letting $\delta\downarrow0$ and $M\to\infty$ and
using
\begin{equation*}
 \int_0^\infty\frac{x^{-\beta}}{1+ux^{-\alpha}}\,dx
 =u^{-\rho}\int_0^\infty\frac{y^{\alpha-\beta}}{1+y^\alpha}\,dy
 =\frac{\pi u^{-\rho}}{\alpha\sin(\pi\rho)}
\end{equation*}
gives $m_n(t)\to m_\rho(t)$.

\medskip
\noindent\textbf{Step 2: The limit of $m_n(t)$ for $\rho=1$.} Fix a small $\kappa>0$ and let $p=\lfloor\kappa n\rfloor$.  For $\rho=1$, the
limit comes from the coordinates $j\le p$, and for $i,j\le p$ the bound
$Q_n(t)\preceq I$ used in Step~1 does not control the conditional variance.
We first show that $\{\langle e_i,Q_n(t)e_j\rangle\}_{i,j\le p}$ is at most of
order $n^{-\alpha}\Lambda_p^{-1}$.  Since
$\sum_{j>p}(n/j)^\alpha(W_ne_j)(W_ne_j)^\top\preceq n^\alpha W_n\Sigma W_n^\top$,
Lemma~\ref{lem:compute-small-dual-eigenvalues} shows that the spectral projection $\Pi$ of $D_{n,p}(t)$ onto its
eigenvalues at least $1/(C+t)$ has rank at least $cn$.  The matrix $X_p$ is
independent of $D_{n,p}(t)$ and has independent $\cN(0,n^{-1})$ entries, so
given $\Pi$, the matrix $X_p\Pi X_p^\top$ has the law of $GG^\top$ for a
$p\times\operatorname{rank}\Pi$ matrix $G$ with independent $\cN(0,n^{-1})$
entries.  If $\kappa$ is small enough, Vershynin~\citep[Theorem~4.6.1]{vershynin2026high}
gives $X_p\Pi X_p^\top\succeq cI_p$, and hence
$X_pD_{n,p}(t)X_p^\top\succeq c\,(C+t)^{-1}I_p$, with probability tending to
one.
By~\eqref{eq:compute-head-block},
\begin{equation}\label{eq:compute-rho-one-head-resolvent-bound}
 \{\langle e_i,Q_n(t)e_j\rangle\}_{i,j\le p}
 \preceq Cn^{-\alpha}\Lambda_p^{-1}.
\end{equation}
This bound and $b_j^2/\lambda_j=j^{-1}$ show that the matrix
$\{b_ib_j\langle e_i,Q_n(t)e_j\rangle\}_{i,j\le p}$ has operator norm at most
$Cn^{-\alpha}$ and trace at most $Cn^{-\alpha}\log n$, so
by~\eqref{eq:compute-row-sign-variance} its quadratic form, multiplied by
$n^\alpha/\log n$, has conditional variance $O(1/\log n)$.  By
\eqref{eq:compute-low-rho-diagonal-resolvent}, the normalized conditional mean
of this quadratic form is
\begin{equation*}
 \frac1{\log n}\sum_{j\le p}
 \frac{j^{-1}}{q_j+(j/n)^\alpha}
 \longrightarrow\frac1{u_\alpha(t)},
\end{equation*}
because~\eqref{eq:compute-low-rho-uniform-leave-one-out} allows us to replace $q_j$ by
$u_\alpha(t)$ and removing $(j/n)^\alpha$ changes the sum by
$O_\kappa(1/\log n)$.  The coordinates $j>p$ contribute at most
$(n^\alpha/\log n)\sum_{j>p}j^{-\alpha-1}=O_\kappa(1/\log n)$, and the
Cauchy--Schwarz inequality bounds the cross terms.  Hence
$m_n(t)\to1/u_\alpha(t)=m_1(t)$.

\medskip
\noindent\textbf{Step 3: The measure $\nu_\rho$ and the limit of the rescaled optimal loss.} The functions $m_n$ and $m_\rho$ are concave in $t$.  For $0<h<t$,
\begin{equation}\label{eq:compute-resolvent-difference-quotients}
 \frac{m_n(t+h)-m_n(t)}h\le m_n'(t)
 \le\frac{m_n(t)-m_n(t-h)}h,
\end{equation}
so the differentiability of $m_\rho$ gives $m_n'(t)\to m_\rho'(t)$ in probability,
and
\begin{equation}\label{eq:compute-low-rho-squared-resolvent-limit}
 \int_0^\infty\left(\frac{t}{x+t}\right)^2\widehat\nu_n(dx)
 \longrightarrow m_\rho(t)-tm_\rho'(t)
 \quad\text{in probability}.
\end{equation}
By~\eqref{eq:compute-resolvent-limit-definition}, $tu_\alpha(t)\to1$ as
$t\to\infty$, so $m_\rho(t)=O(t^\rho)$ for $\rho<1$ and
$m_1(t)=1/u_\alpha(t)=O(t)$.  Each $m_n$ is nondecreasing, hence so is
$m_\rho$, and \eqref{eq:compute-low-rho-squared-resolvent-limit} gives
$0\le m_\rho(t)-tm_\rho'(t)\le m_\rho(t)=o(t^2)$.  Lemma~\ref{lem:compute-transform-limit} therefore gives
$\nu_\rho$, the continuity of $H_\rho$,
and~\eqref{eq:compute-low-rho-long-horizon-loss}.

\medskip
\noindent\textbf{Step 4: The limits of $H_\rho$.} As $t\downarrow0$, $u_\alpha(t)\to K_\alpha^{-\alpha}$, and~\eqref{eq:compute-low-rho-resolvent-function}
shows that $m_\rho$ has a positive limit.  By Step~3, $m_\rho$ is
nondecreasing and concave, so
$0\le tm_\rho'(t)\le m_\rho(t)-\lim_{v\downarrow0}m_\rho(v)$, which tends to
zero as $t\downarrow0$.  For $t\le1$, the integrand
in~\eqref{eq:compute-low-rho-measure-transform} is at most $(1+x)^{-2}$, so
dominated convergence gives
$\nu_\rho(\{0\})=\lim_{t\downarrow0}m_\rho(t)>0$.  With
Lemma~\ref{lem:compute-transform-limit}, this gives the limits as
$\tau\to\infty$ and the positivity of $H_\rho$.

For the limits as $\tau\downarrow0$, take any deterministic sequence
$\tau_i\downarrow0$.  For each $i$, choose $n_i$ so large that the
rescaled optimal loss in~\eqref{eq:compute-low-rho-long-horizon-loss} at
$(n_i,\tau_i)$ differs from $H_\rho(\tau_i)$ by more than $1/i$ with
probability less than $1/i$, and that $T_i=\lfloor\tau_in_i^\alpha\rfloor$
tends to infinity.  Then $T_i^{1/\alpha}/n_i\to0$, so
\eqref{eq:compute-low-rho-optimized-loss} applies.  If $0<\rho<1$, it gives
$\tau_i^\rho H_\rho(\tau_i)\to c_0$.  If $\rho=1$, we also choose $n_i$ so that
$\log n_i\gg\tau_i^{s-1}+|\log\tau_i|$.  Multiplying both sides
of~\eqref{eq:compute-low-rho-optimized-loss} for $\rho=1$ by
$\tau_i^sn_i^\alpha/\log n_i$ gives $\tau_i^sH_1(\tau_i)\to\alpha c_2$, because
the infinite-width term vanishes in the limit and $\log T_i/\log n_i\to\alpha$.
Since the sequence $\tau_i$ was arbitrary, this
proves~\eqref{eq:compute-low-rho-horizon-limits}
and~\eqref{eq:compute-rho-one-horizon-limits}.
\end{proof}

\paragraph{The case $\rho>1$.}
For $\rho>1$, the limit in the next lemma involves the function $H_1$ of
Lemma~\ref{lem:compute-low-rho-spectral-limit}.  Like the measure $\nu_1$, the
function $H_1$ depends only on $\alpha$,
through~\eqref{eq:compute-low-rho-measure-transform} with $\rho=1$.

\begin{lemma}\label{lem:compute-high-rho-spectral-limit}
Suppose $\rho>1$.  For every $0<\tau_{\min}<\tau_{\max}<\infty$,
\begin{equation}\label{eq:compute-long-horizon-loss-main}
 \sup_{\tau_{\min}\le\tau\le\tau_{\max}}
 \left|n^\alpha L_{n,\lfloor\tau n^\alpha\rfloor}
 (\eta_{n,\lfloor\tau n^\alpha\rfloor})-\|w^\star\|^2H_1(\tau)\right|
 \longrightarrow0
 \quad\text{in probability}.
\end{equation}
\end{lemma}

\begin{proof}
Since $tu_\alpha(t)\to1$, we have
$0\le m_1(t)-tm_1'(t)\le m_1(t)=1/u_\alpha(t)=O(t)$ as $t\to\infty$, and
Lemma~\ref{lem:compute-transform-limit} and the uniqueness of the measure
in~\eqref{eq:compute-low-rho-measure-transform} reduce the claim to showing
that for each fixed $t>0$,
\begin{equation}\label{eq:compute-squared-resolvent-limit}
 n^\alpha\|Q_n(t)b\|^2
 \longrightarrow
 \|w^\star\|^2\{m_1(t)-tm_1'(t)\}
 \quad\text{in probability}.
\end{equation}
We first prove~\eqref{eq:compute-squared-resolvent-limit} for
$b^{(J)}=\sum_{j\le J}b_je_j$ in place of $b$, where $J$ is fixed, with
$\sum_{j\le J}b_j^2/\lambda_j$ in place of $\|w^\star\|^2$.  Given the columns
$W_ne_i$, $i>J$, the columns $W_ne_j$, $j\le J$, are independent of
$D_{n,J}(t)$.  So $X_JD_{n,J}(t)X_J^\top\to u_\alpha(t)I_J$ in probability,
by Lemma~\ref{lem:compute-dual-resolvent}
and~\eqref{eq:compute-leave-one-out-concentration} for the diagonal entries,
and by the bound $1/(nt^2)$ on the conditional variance of the off-diagonal
entries.
By~\eqref{eq:compute-head-block},
\begin{equation}\label{eq:compute-first-resolvent-limit}
 n^\alpha\langle b^{(J)},Q_n(t)b^{(J)}\rangle
 =b_{1:J}^\top
 \left\{n^{-\alpha}I_J+\Lambda_J^{1/2}X_JD_{n,J}(t)X_J^\top\Lambda_J^{1/2}\right\}^{-1}b_{1:J}
 \longrightarrow
 \frac1{u_\alpha(t)}\sum_{j\le J}\frac{b_j^2}{\lambda_j}.
\end{equation}
The concavity argument of~\eqref{eq:compute-resolvent-difference-quotients},
applied to $t\mapsto n^\alpha\langle b^{(J)},Q_n(t)b^{(J)}\rangle$, then
gives~\eqref{eq:compute-squared-resolvent-limit} for $b^{(J)}$.

It remains to remove the truncation.  Let $v=b-b^{(J)}$, so that
$S_v=\sum_{j>J}b_j^2/\lambda_j$, and take $p=\lfloor\kappa n\rfloor$ with $\kappa$ from
Lemma~\ref{lem:compute-coordinate-approximation}, and $\theta_v$ as defined
before that lemma.  Since $w^\star$ has finite norm for $\rho>1$, $S_v$ is
finite and tends to zero as $J\to\infty$.  Then
$\|\theta_v\|^2\le2S_v$, and the conditional mean of
$\|v-\Sigma^{1/2}W_n^\top\theta_v\|^2$ is at most $Cn^{-\alpha}S_v$
by~\eqref{eq:compute-deterministic-vector-approximation}.  Write
$v=(v-\Sigma^{1/2}W_n^\top\theta_v)+\Sigma^{1/2}W_n^\top\theta_v$.  Since
$Q_n(t)\Sigma^{1/2}W_n^\top
=t\Sigma^{1/2}W_n^\top(n^\alpha W_n\Sigma W_n^\top+tI_n)^{-1}$ and
$\sup_{x\ge0}t^2n^{-2\alpha}x/(x+tn^{-\alpha})^2\le tn^{-\alpha}/4$, we have
$\|Q_n(t)\Sigma^{1/2}W_n^\top\theta_v\|^2
\le tn^{-\alpha}\|\theta_v\|^2/4\le tn^{-\alpha}S_v/2$.  This bound and
$\|Q_n(t)\|_{\op}\le1$ give
\begin{equation*}
 n^\alpha\|Q_n(t)v\|^2
 \le2n^\alpha\|v-\Sigma^{1/2}W_n^\top\theta_v\|^2+tS_v.
\end{equation*}
Fix $\varepsilon>0$, and let $J$ be so large that $tS_v\le\varepsilon/2$.
The conditional Markov inequality gives
\begin{equation*}
 \limsup_{n\to\infty}\mathbb P\left\{
 n^\alpha\|Q_n(t)v\|^2
 >\varepsilon\right\}
 \le\frac{C}{\varepsilon}S_v,
\end{equation*}
which tends to zero as $J\to\infty$.  By the triangle inequality,
$|n^{\alpha/2}\|Q_n(t)b\|-n^{\alpha/2}\|Q_n(t)b^{(J)}\||\le
n^{\alpha/2}\|Q_n(t)(b-b^{(J)})\|$.  Letting $n\to\infty$ and then
$J\to\infty$ and using $\sum_{j\le J}b_j^2/\lambda_j\to\|w^\star\|^2$
proves~\eqref{eq:compute-squared-resolvent-limit}.
\end{proof}

The constants of $\mathcal L_{1/s}$ in
Corollaries~\ref{cor:compute-optimal-scaling-critical}
and~\ref{cor:compute-optimal-scaling-high} come from the next lemma, which
shows that the infimum of $\tau^sH_1(\tau)$ is its
limit~\eqref{eq:compute-rho-one-horizon-limits} as $\tau\downarrow0$.

\begin{lemma}\label{lem:compute-critical-leading-constant}
For every $\tau>0$,
\begin{equation}\label{eq:compute-critical-leading-constant}
 H_1(\tau)\ge\alpha c_2\tau^{-s}.
\end{equation}
Consequently,
\begin{equation}\label{eq:compute-rho-one-critical-infimum}
 \inf_{\tau>0}\tau^sH_1(\tau)=\alpha c_2.
\end{equation}
\end{lemma}

\begin{proof}
We compare Laplace transforms.  For a positive measure $\mu$ on
$[0,\infty)$, we call the function ${t\mapsto\int_0^\infty(x+t)^{-1}\mu(dx)}$
the Stieltjes transform of $\mu$.  Since
$2H_1(v/4)=\int_0^\infty e^{-vx}\nu_1(dx)$, Tonelli's theorem shows that the
Laplace transform of ${v\mapsto2H_1(v/4)}$ is the Stieltjes transform of
$\nu_1$,
\begin{equation*}
 \int_0^\infty e^{-tv}\,2H_1(v/4)\,dv
 =\int_0^\infty\frac{\nu_1(dx)}{x+t}=:S(t).
\end{equation*}
We show that $S(t)=K_\alpha t^{s-1}\{1+S(t)\}^s$, that is,
\begin{equation*}
 S(t)=K_\alpha t^{s-1}+K_\alpha t^{s-1}\left[\{1+S(t)\}^s-1\right].
\end{equation*}
The first term on the right is the Laplace transform of
$K_\alpha v^{-s}/\Gamma(1-s)$.  We then show that $\{1+S\}^s-1$ is again a
Stieltjes transform, so that the second term is the Laplace transform of a
nonnegative function.  Inverting the Laplace transforms gives
$2H_1(v/4)\ge K_\alpha v^{-s}/\Gamma(1-s)$, and~\eqref{eq:compute-critical-leading-constant}
follows.

\medskip
\noindent\textbf{Step 1: The equation for $S$.} By~\eqref{eq:compute-resolvent-limit-definition}, $u_\alpha(t)\le t^{-1}$ and
$tu_\alpha(t)\to1$ as $t\to\infty$.  Dividing
\eqref{eq:compute-low-rho-measure-transform} with $\rho=1$ by $t^2$,
integrating from $t$ to $R$, and applying Tonelli's theorem gives
\begin{align*}
 &\int_0^\infty\left(\frac1{x+t}-\frac1{x+R}\right)\nu_1(dx)\\
 &\qquad=\int_t^R\left\{
 \frac1{v^2u_\alpha(v)}+
 \frac{u_\alpha'(v)}{vu_\alpha(v)^2}\right\}\,dv
 =\frac1{tu_\alpha(t)}-\frac1{Ru_\alpha(R)}.
\end{align*}
Letting $R\to\infty$ yields
\begin{equation}\label{eq:compute-critical-stieltjes-transform}
 S(t)=\frac1{tu_\alpha(t)}-1<\infty.
\end{equation}
Dividing the equation in~\eqref{eq:compute-resolvent-limit-definition} by
$tu_\alpha(t)$ and using $s=1-1/\alpha$ gives
\begin{equation}\label{eq:compute-critical-transform-identity}
 S(t)=K_\alpha t^{s-1}\{1+S(t)\}^s.
\end{equation}

\medskip
\noindent\textbf{Step 2: $\{1+S\}^s-1$ is a Stieltjes transform.} A Stieltjes function is the sum of a nonnegative constant and the Stieltjes
transform of a positive measure $\mu$ with ${\int(1+x)^{-1}\mu(dx)<\infty}$.
A Stieltjes function raised to the power $s$ is again a Stieltjes
function~\citep{berg1979stieltjes}, since $0<s<1$.
By~\eqref{eq:compute-critical-stieltjes-transform}, $S$ is finite, and
$S(t)\to0$ as $t\to\infty$ because $tu_\alpha(t)\to1$.  Thus $1+S$ is a
Stieltjes function, and so is $\{1+S\}^s$.  Dominated convergence shows that the
constant in the representation of $\{1+S\}^s$ is its limit as $t\to\infty$,
which is $1$.  This gives a positive measure $\mu$ with
${\int(1+x)^{-1}\mu(dx)<\infty}$ and
\begin{equation}\label{eq:compute-critical-fractional-transform}
 \{1+S(t)\}^s-1=\int_0^\infty\frac{\mu(dx)}{x+t}.
\end{equation}

\medskip
\noindent\textbf{Step 3: Invert the Laplace transforms.} By Tonelli's theorem,
\begin{equation*}
 \int_0^\infty e^{-tv}
 \left\{\int_0^\infty e^{-vx}\mu(dx)\right\}dv
 =\{1+S(t)\}^s-1,
\end{equation*}
and $\int_0^\infty e^{-tv}v^{-s}\,dv=\Gamma(1-s)t^{s-1}$.  The convolution
formula, \eqref{eq:compute-critical-transform-identity} and the uniqueness of
Laplace transforms give
\begin{equation}\label{eq:compute-critical-laplace-convolution}
 2H_1(v/4)=\frac{K_\alpha}{\Gamma(1-s)}
 \left\{v^{-s}+\int_0^v(v-y)^{-s}
 \left(\int_0^\infty e^{-yx}\mu(dx)\right)dy\right\}
\end{equation}
for almost every $v>0$.  As $\mu$ is positive and
$K_\alpha/\Gamma(1-s)=\pi/\{\alpha\sin(\pi s)\Gamma(1-s)\}=\Gamma(s)/\alpha$,
it follows that $2H_1(v/4)\ge\Gamma(s)v^{-s}/\alpha$ for almost every $v>0$,
and hence for every $v>0$, because $H_1$ is continuous.  Taking $v=4\tau$
gives
\begin{equation*}
 H_1(\tau)\ge\frac{\Gamma(s)}{2\alpha4^s}\tau^{-s}
 =\alpha c_2\tau^{-s},
\end{equation*}
which is~\eqref{eq:compute-critical-leading-constant}.
By~\eqref{eq:compute-rho-one-horizon-limits}, $\tau^sH_1(\tau)\to\alpha
c_2$ as $\tau\downarrow0$, which
gives~\eqref{eq:compute-rho-one-critical-infimum}.
\end{proof}

\begin{proof}[Proof of Proposition~\ref{prop:compute-optimal-allocation} and
Corollaries~\ref{cor:compute-optimal-scaling-low}--\ref{cor:compute-optimal-scaling-high}]
The function $\mathcal L_r$ and the constants $C_r$ of the corollaries are
\begin{equation}\label{eq:compute-optimal-values}
 \mathcal L_r(\mathcal F)=
 \begin{cases}
  C_r\mathcal F^{-E_r}(\log\mathcal F)^{rE_r},&\rho=1,\ r<1/s,\\
  C_r\mathcal F^{-E_r}\log\mathcal F,&\rho=1,\ r\ge1/s,\\
  C_r\mathcal F^{-E_r},&\rho\ne1,
 \end{cases}
\end{equation}
where
\begin{equation}\label{eq:compute-optimal-constants}
 C_r=
 \begin{cases}
  \inf_{\tau>0}\tau^{E_r}H_\rho(\tau),&0<\rho<1,\\
  (r+\alpha)^{-1}\inf_{\tau>0}\tau^{E_r}H_1(\tau),&\rho=1,\ r\ge1/s,\\
  \|w^\star\|^2\inf_{\tau>0}\tau^{E_r}H_1(\tau),&\rho>1,\ r\ge1/s,\\
  c_0\bigl\{c_0/(c_2(1/r-s)E_r)\bigr\}^{-rE_r}\{1+(1/r-s)^{-1}\},
  &\rho=1,\ r<1/s,\\
  c_0h_*^{-r\rho/(r+\gamma^\star)}\{1+r\rho/(1-rs)\},&\rho>1,\ r<1/s,
 \end{cases}
\end{equation}
with
\begin{equation}\label{eq:compute-optimal-constant-appendix}
 h_*=\left\{\frac{\rho c_0}{(1/r-s)c_1}\right\}^{1/(\rho-s)}
 \qquad(\rho>1,\ r<1/s).
\end{equation}
In~\eqref{eq:compute-optimal-constants}, the first three cases come from the
limits of Lemmas~\ref{lem:compute-low-rho-spectral-limit}
and~\ref{lem:compute-high-rho-spectral-limit}, and at $r=1/s$
Lemma~\ref{lem:compute-critical-leading-constant} evaluates the infima in the
second and third cases.  The last two cases come from minimizing the loss of Lemma~\ref{lem:compute-optimized-loss}.

Write $\tau=T/n^\alpha$.

\medskip
\noindent\textbf{Step 1: Reduction to three horizon regimes.} Fix $\varepsilon>0$, and let $n$ and $T$ be deterministic with
$n^rT\le\mathcal F$.  For bounded $n$,
\eqref{eq:fixed-width-uniform-residual} bounds the loss below in
probability, uniformly over the learning rate and the horizon.  For every
fixed $T_0$, \eqref{eq:fixed-linearization} and
Lemma~\ref{lem:sample-covariance-basic} give
\begin{equation}\label{eq:compute-fixed-horizon-uniform-loss}
 \sup_{\eta\in[1,2]}
 |L_{n,T_0}(\eta)-L_{\infty,T_0}(\eta)|=O_{\mathbb P}(n^{-1/2}),
\end{equation}
while the term $j=2$ gives
$\inf_{1\le\eta\le2}L_{\infty,T_0}(\eta)>0$, because
$\eta2^{-\alpha}\le2^{1-\alpha}<1$ for $\eta\le2$.  Since $\mathcal L_r(\mathcal F)\to0$,
it follows that
$\mathbb P\{L_{n,T}(\eta_{n,T})<(1-\varepsilon)\mathcal L_r(\mathcal F)\}\to0$
along subsequences on which $n$ or $T$ is bounded.  It therefore suffices to
consider subsequences on which $n,T\to\infty$ and $\tau$ converges in
$[0,\infty]$.  Along such a subsequence, with $N_n$ as defined before
Lemma~\ref{lem:compute-transform-limit}:
\begin{enumerate}[label={\rm(\alph*)}]
 \item If $\tau\to0$, then $T^{1/\alpha}/n=\tau^{1/\alpha}\to0$, and
 $L_{n,T}(\eta_{n,T})$ is given by~\eqref{eq:compute-low-rho-optimized-loss}
 or~\eqref{eq:compute-optimized-loss-appendix}.
 \item If $\tau$ converges in $(0,\infty)$, then $N_nL_{n,T}(\eta_{n,T})$
 is $1+o_{\mathbb P}(1)$ times $H_\rho(\tau)$, $H_1(\tau)$ or $\|w^\star\|^2H_1(\tau)$
 for $0<\rho<1$, $\rho=1$ or $\rho>1$, respectively, by
 Lemmas~\ref{lem:compute-low-rho-spectral-limit}
 and~\ref{lem:compute-high-rho-spectral-limit} and the continuity and
 positivity of $H_\rho$ and $H_1$.
 \item In every case, $N_nL_{n,T}(\eta_{n,T})\ge c$ by Lemma~\ref{lem:rank-loss-lower-bound}.
\end{enumerate}
Since $\alpha(1-s)=1$, the budget enters through
\begin{equation}\label{eq:compute-short-horizon-budget-identity}
 n^{-\alpha}=(n^rT)^{-\alpha/(r+\alpha)}\tau^{\alpha/(r+\alpha)},
 \qquad
 n^{-1}T^{-s}=n^{-\alpha}\tau^{-s}.
\end{equation}
The two identities give
$n^{-1}T^{-s}=(n^rT)^{-\alpha/(r+\alpha)}\tau^{(1-rs)/(r+\alpha)}$, so with
$n^rT$ fixed, shorter horizons lower the factor $n^{-1}T^{-s}$ of the
finite-width bias exactly when $r<1/s$.
For the upper bounds, $n$ and $T$ may be real numbers tending to infinity,
because replacing them by their integer parts preserves the budget and changes every
power of $n$ and $T$ below by a factor $1+o(1)$.

\medskip
\noindent\textbf{Step 2: The cases $0<\rho<1$, and $\rho\ge1$ with $r\ge1/s$.} Here $E_r=\alpha\min\{\rho,1\}/(r+\alpha)$, and
\eqref{eq:compute-short-horizon-budget-identity} gives
\begin{equation}\label{eq:compute-normalization-budget}
 n^{-\alpha\min\{\rho,1\}}=(n^rT)^{-E_r}\tau^{E_r}.
\end{equation}
If $\rho\ge1$ and $r=1/s$, then $E_r=s$,
and~\eqref{eq:compute-rho-one-critical-infimum} gives
\begin{equation}\label{eq:compute-rho-one-critical-constant}
 C_{1/s}=\frac{\alpha c_2}{1/s+\alpha}
 =s c_2
 =\frac{s\Gamma(s)}{2\alpha^2 4^s}\quad(\rho=1),
 \qquad
 C_{1/s}=\|w^\star\|^2\alpha c_2=c_1\quad(\rho>1),
\end{equation}
which are the constants of $\mathcal L_{1/s}$ in
Corollary~\ref{cor:compute-optimal-scaling-critical}
and~\eqref{eq:compute-critical-loss-main}.  If $\rho<1$, then $\tau^{E_r}H_\rho(\tau)$ tends to infinity at both ends
by~\eqref{eq:compute-low-rho-horizon-limits}, because $0<E_r<\rho$.  If
$\rho\ge1$ and $r>1/s$, the same holds for $\tau^{E_r}H_1(\tau)$
by~\eqref{eq:compute-rho-one-horizon-limits}, because $0<E_r<s$.  Thus in these two cases, $C_r>0$ and the infimum is attained at some
$\tau_*>0$.

For $\rho=1$, the factor $\log n$ in $N_n$ and the factor $\log T$ in~(a) must be compared with the factor $\log\mathcal F$ in $\mathcal L_r(\mathcal F)$, so we first reduce to allocations with $n=\mathcal F^{1/(r+\alpha)+o(1)}$ and $T=\mathcal F^{E_r+o(1)}$.  Pass to a subsequence on which $\log n/\log\mathcal F$ and
$\log T/\log\mathcal F$ converge.  If the limit of $\log n/\log\mathcal F$ is below $1/(r+\alpha)$,
(c) makes the loss larger than $\mathcal F^{-E_r}\log\mathcal F$ by a
polynomial factor.  If the limit of $\log n/\log\mathcal F$ is at least $1/(r+\alpha)$ and that of
$\log T/\log\mathcal F$ is below $E_r=\alpha/(r+\alpha)$, then $\tau\to0$, and the term
$c_0T^{-1}$ in~(a) does the same.  Otherwise, the budget $n^rT\le\mathcal F$
implies
\begin{equation}\label{eq:compute-rho-one-necessary-exponents}
 \frac{\log n}{\log\mathcal F}\to\frac1{r+\alpha},
 \qquad
 \frac{\log T}{\log\mathcal F}\to E_r.
\end{equation}

For the lower bound, let $n^rT\le\mathcal F$, with~\eqref{eq:compute-rho-one-necessary-exponents}
when $\rho=1$, and consider the three regimes of Step~1.  If $\tau$ converges
in $(0,\infty)$, then (b) and~\eqref{eq:compute-normalization-budget} give
\begin{equation*}
 \frac{L_{n,T}(\eta_{n,T})}{\mathcal L_r(\mathcal F)}
 =\frac1{C_r}\left(\frac{\mathcal F}{n^rT}\right)^{E_r}\tau^{E_r}\times
 \begin{cases}
  H_\rho(\tau)\{1+o_{\mathbb P}(1)\},&0<\rho<1,\\
  H_1(\tau)(\log n/\log\mathcal F)\{1+o_{\mathbb P}(1)\},&\rho=1,\\
  \|w^\star\|^2H_1(\tau)\{1+o_{\mathbb P}(1)\},&\rho>1,
 \end{cases}
\end{equation*}
which is at least $1+o_{\mathbb P}(1)$ by the definition of $C_r$, because
$\mathcal F\ge n^rT$ and $\log n/\log\mathcal F\to1/(r+\alpha)$ for $\rho=1$.  If $\tau\to\infty$, (c)
and~\eqref{eq:compute-normalization-budget} make this ratio diverge.  If
$\tau\to0$ and $0<\rho<1$, (a) gives
$L_{n,T}(\eta_{n,T})=c_0T^{-\rho}\{1+o_{\mathbb P}(1)\}
=c_0(n^rT)^{-E_r}\tau^{E_r-\rho}\{1+o_{\mathbb P}(1)\}$, and the ratio
diverges because $E_r<\rho$.  If $\tau\to0$ and $\rho\ge1$, the
finite-width bias in~(a) and~\eqref{eq:compute-short-horizon-budget-identity}
give
\begin{equation}\label{eq:compute-rho-one-zero-bound}
 \frac{L_{n,T}(\eta_{n,T})}{\mathcal F^{-E_r}}
 \ge\left(\frac{\mathcal F}{n^rT}\right)^{E_r}\tau^{E_r-s}\times
 \begin{cases}
  c_2\log T\{1+o_{\mathbb P}(1)\},&\rho=1,\\
  c_1\{1+o_{\mathbb P}(1)\},&\rho>1.
 \end{cases}
\end{equation}
For $r>1/s$, $E_r<s$, and the ratio diverges.  For $r=1/s$, $E_r=s$, and
as $\log T/\log\mathcal F\to s$ when $\rho=1$, the right-hand side is at least
$\{C_{1/s}+o_{\mathbb P}(1)\}\log\mathcal F$ for $\rho=1$ and
$C_{1/s}+o_{\mathbb P}(1)$ for $\rho>1$,
by~\eqref{eq:compute-rho-one-critical-constant}.

Let $\rho<1$, or $\rho\ge1$ and $r>1/s$.  The allocation
\begin{equation}\label{eq:compute-low-rho-attaining-allocation}
 n_{\mathcal F}=\left\lfloor
  (\mathcal F/\tau_*)^{1/(r+\alpha)}\right\rfloor,
 \qquad
 T_{\mathcal F}=\left\lfloor\tau_*n_{\mathcal F}^\alpha\right\rfloor
\end{equation}
satisfies $n_{\mathcal F}^rT_{\mathcal F}\le\mathcal F$ and
$n_{\mathcal F}^rT_{\mathcal F}/\mathcal F\to1$, and (b) shows that its loss
is $\mathcal L_r(\mathcal F)\{1+o_{\mathbb P}(1)\}$.  The three regimes
above also show that the loss is of order $\mathcal L_r(\mathcal F)$ only if
$T/n^\alpha$ stays between two positive constants and
$n^rT\asymp\mathcal F$.  Conversely, under these conditions, (b) shows that
the loss is of order $\mathcal L_r(\mathcal F)$ along every subsequence on
which $\tau$ converges.  This
proves~\eqref{eq:compute-low-rho-allocation-main}, the claim of
Corollary~\ref{cor:compute-optimal-scaling-critical} for $r>1/s$,
and~\eqref{eq:compute-long-horizon-rates-main}.

\medskip
\noindent\textbf{Step 3: The cases $\rho\ge1$ with $r<1/s$.} We minimize the sum of the two terms of the loss in
Lemma~\ref{lem:compute-optimized-loss} under the budget, and show that the
allocations with $\tau$ bounded below have a loss of larger order.  First let
$\rho>1$.  For fixed $T$,
$\ell(n,T)$ decreases in $n$, and at $n=(\mathcal F/T)^{1/r}$,
\begin{equation}\label{eq:compute-leading-loss-one-variable}
 \ell\{(\mathcal F/T)^{1/r},T\}
 =c_0T^{-\rho}+c_1\mathcal F^{-1/r}T^{1/r-s}.
\end{equation}
As $r<1/s$, the first term decreases and the second increases in $T$, and
the minimum is attained at the unique solution of
\begin{equation}\label{eq:compute-stationary-equation}
 T^{\rho-s+1/r}
 =\frac{\rho c_0}{(1/r-s)c_1}\mathcal F^{1/r}.
\end{equation}
With $n^rT=\mathcal F$, this equation becomes $T^{\rho-s}=h_*^{\rho-s}n$, that
is, $T=h_*n^{\gamma^\star}$, as $\gamma^\star=1/(\rho-s)$.  So the minimizer
is
\begin{equation}\label{eq:compute-optimal-exact-rates-appendix}
 n_{\rm opt}=h_*^{-1/(r+\gamma^\star)}
 \mathcal F^{1/(r+\gamma^\star)},
 \qquad
 T_{\rm opt}=h_*^{r/(r+\gamma^\star)}
 \mathcal F^{\gamma^\star/(r+\gamma^\star)}.
\end{equation}
At the minimum, the second term in~\eqref{eq:compute-leading-loss-one-variable}
is $r\rho/(1-rs)$ times the first,
$\rho\gamma^\star/(r+\gamma^\star)=\rho/\{1+r(\rho-s)\}=E_r$, and
$c_0T_{\rm opt}^{-\rho}=c_0h_*^{-r\rho/(r+\gamma^\star)}\mathcal F^{-E_r}$,
so
\begin{equation}\label{eq:compute-optimal-loss-order-appendix}
 \min_{n,T>0,\ n^rT\le\mathcal F}\ell(n,T)
 =\ell(n_{\rm opt},T_{\rm opt})
 =C_r\mathcal F^{-E_r}=\mathcal L_r(\mathcal F).
\end{equation}
Let $n^rT\le\mathcal F$.  If $\tau\to0$, (a) and
$\ell(n,T)\ge\mathcal L_r(\mathcal F)$ give
$\mathbb P\{L_{n,T}(\eta_{n,T})<(1-\varepsilon)\mathcal L_r(\mathcal F)\}\to0$.
Otherwise $\tau$ is bounded below, the budget gives
$n\le C\mathcal F^{1/(r+\alpha)}$, and (c) gives
$L_{n,T}(\eta_{n,T})\ge c\mathcal F^{-\alpha/(r+\alpha)}$, which exceeds $\mathcal L_r(\mathcal F)$ by a polynomial
factor because
\begin{equation}\label{eq:compute-rank-loss-exponent-gap}
 E_r-\frac{\alpha}{r+\alpha}
 =\frac{\alpha(\rho-1)(1-rs)}
 {\{1+r(\rho-s)\}(r+\alpha)}>0.
\end{equation}
For the upper bound, $n_{\rm opt},T_{\rm opt}\to\infty$ and
$T_{\rm opt}^{1/\alpha}/n_{\rm opt}=h_*^{\rho-s}T_{\rm opt}^{1-\rho}\to0$, so
at the integer parts $n,T$ of~\eqref{eq:compute-optimal-exact-rates-appendix},
(a) gives $L_{n,T}(\eta_{n,T})/\mathcal L_r(\mathcal F)\to1$ in probability.  This
is~\eqref{eq:compute-optimal-rates-main}.

For $\rho=1$, the same argument applies to
$c_0T^{-1}+c_2n^{-1}T^{-s}\log T$, the leading term
of~\eqref{eq:compute-low-rho-optimized-loss} for $\rho=1$, in place of $\ell$.
For fixed $T$, this expression decreases in $n$, and at
$n=(\mathcal F/T)^{1/r}$ it equals
\begin{equation}\label{eq:compute-rho-one-short-objective}
 c_0T^{-1}+c_2\mathcal F^{-1/r}T^{1/r-s}\log T,
\end{equation}
whose minimizer solves
\begin{equation}\label{eq:compute-rho-one-stationary-equation}
 T^{1/r-s+1}\{(1/r-s)\log T+1\}
 =\frac{c_0}{c_2}\mathcal F^{1/r}.
\end{equation}
Taking logarithms gives $\log T/\log\mathcal F\to E_r$, and substituting this
back gives
\begin{equation}\label{eq:compute-rho-one-short-exact-scales}
 T\sim
 \left\{\frac{c_0}{c_2(1/r-s)E_r}\right\}^{rE_r}
 \mathcal F^{E_r}(\log\mathcal F)^{-rE_r},
 \qquad
 n=(\mathcal F/T)^{1/r}.
\end{equation}
At the minimizer, the ratio of the second term
in~\eqref{eq:compute-rho-one-short-objective} to the first tends to
$(1/r-s)^{-1}$, so the minimum of~\eqref{eq:compute-rho-one-short-objective}
is $\mathcal L_r(\mathcal F)\{1+o(1)\}$, with $C_r$
from~\eqref{eq:compute-optimal-constants}.  The
allocation~\eqref{eq:compute-rho-one-short-exact-scales} is of the
form~\eqref{eq:compute-rho-one-short-allocation-main} and has
$T/n^\alpha\asymp(\log\mathcal F)^{-\alpha}$, so~(a) shows that it attains
this value.  For
the lower bound, if $\tau\to0$, (a) and the minimum
of~\eqref{eq:compute-rho-one-short-objective} give it.  Otherwise $\tau$ is
bounded below, and the budget gives $n\le C\mathcal F^{1/(r+\alpha)}$.  As
$x^{-\alpha}\log x$ decreases for large $x$, (c) gives a lower bound of order
$\mathcal F^{-E_r}\log\mathcal F$, which exceeds $\mathcal L_r(\mathcal F)$
by a factor $(\log\mathcal F)^{1-rE_r}\to\infty$ because $rE_r<1$.

\medskip
\noindent\textbf{Step 4: Attain the constant at $r=1/s$.} Let $r=1/s$, so that $E_r=s$ and $n^{-1}T^{-s}=(n^rT)^{-s}$.
By~\eqref{eq:compute-rho-one-horizon-limits}, the infimum in the definition
of $C_{1/s}$ is approached as $\tau\downarrow0$.  We therefore attain this infimum with
horizons much shorter than $n^\alpha$, where (a) applies and the
finite-width bias in the loss is $c_2(n^rT)^{-s}\log T$ or
$c_1(n^rT)^{-s}$, and choose them so that the other term is negligible.

For $\rho=1$, set
\begin{equation}\label{eq:compute-rho-one-critical-attainment}
 T_{\mathcal F}=\left\lfloor
 \mathcal F^s(\log\mathcal F)^{-1/2}\right\rfloor,
 \qquad
 n_{\mathcal F}=\left\lfloor
 \left(\frac{\mathcal F}{T_{\mathcal F}}\right)^s\right\rfloor.
\end{equation}
Then $n_{\mathcal F}^{1/s}T_{\mathcal F}\le\mathcal F$,
$T_{\mathcal F}/n_{\mathcal F}^\alpha\asymp(\log\mathcal F)^{-\alpha/2}$, and
$n_{\mathcal F}^{-1}T_{\mathcal F}^{-s}\sim\mathcal F^{-s}$.  In~\eqref{eq:compute-low-rho-optimized-loss} for
$\rho=1$,
$c_0T_{\mathcal F}^{-1}=o(\mathcal F^{-s}\log\mathcal F)$ and
$c_2n_{\mathcal F}^{-1}T_{\mathcal F}^{-s}\log T_{\mathcal F}
=sc_2\mathcal F^{-s}\log\mathcal F\{1+o(1)\}$, so the allocation~\eqref{eq:compute-rho-one-critical-attainment}
attains $\mathcal L_{1/s}(\mathcal F)$.

For $\rho>1$, fix $\gamma_0\in(\gamma^\star,\alpha)$ and let
\begin{equation}\label{eq:compute-critical-rounded-allocation-appendix}
 n_{\mathcal F}=\left\lfloor
 \mathcal F^{1/(r+\gamma_0)}\right\rfloor,
 \qquad
 T_{\mathcal F}=\left\lfloor n_{\mathcal F}^{\gamma_0}\right\rfloor.
\end{equation}
Then $n_{\mathcal F}^rT_{\mathcal F}/\mathcal F\to1$,
$T_{\mathcal F}^{1/\alpha}/n_{\mathcal F}\to0$, and
$T_{\mathcal F}^{-\rho}/(n_{\mathcal F}^{-1}T_{\mathcal F}^{-s})
=n_{\mathcal F}T_{\mathcal F}^{-(\rho-s)}\to0$ because
$\gamma_0>\gamma^\star$.  So~(a) gives
\begin{equation*}
 L_{n_{\mathcal F},T_{\mathcal F}}
 (\eta_{n_{\mathcal F},T_{\mathcal F}})
 =c_1\mathcal F^{-s}\{1+o_{\mathbb P}(1)\}
 =\mathcal L_r(\mathcal F)\{1+o_{\mathbb P}(1)\},
\end{equation*}
which is~\eqref{eq:compute-critical-rates-main}.  At the endpoint
$\gamma_0=\gamma^\star$, the same allocation has $T^{1/\alpha}/n\to0$ and
$nT^{-(\rho-s)}\to1$, so (a) gives the loss
$(c_0+c_1)\mathcal F^{-s}\{1+o_{\mathbb P}(1)\}$.  At $\gamma_0=\alpha$, it
has $T/n^\alpha\to1$, and (b) gives
$\|w^\star\|^2H_1(1)\mathcal F^{-s}\{1+o_{\mathbb P}(1)\}$.  Both attain the
exponent $s$.

\medskip
\noindent\textbf{Step 5: The horizons for $\rho=1$.} The reduction to~\eqref{eq:compute-rho-one-necessary-exponents} in Step~2
applies for every $r>0$, because a logarithmic factor cannot compensate for a
polynomial one.  So every allocation of optimal order with $\rho=1$ has
$T=n^{\alpha+o(1)}$, which completes the proof.
\end{proof}

\subsubsection{Transfer under compute-optimal scaling}
\label{app:compute-optimal-transfer}

We prove Theorem~\ref{thm:compute-optimal-transfer} and
Proposition~\ref{prop:compute-long-transfer-failure}.  When $\beta\ge3\alpha$ and
$r\le1/s$, there are compute-optimal horizons that are much shorter than the
square root of the width times the logarithm of the width.  A coarse grid
search at a smaller width then selects a learning rate close to $2$, where the
final model attains the compute-optimal loss
(Theorem~\ref{thm:compute-optimal-transfer}).  Otherwise, every compute-optimal horizon is
much longer than the square root of the width, and with probability bounded
away from zero the grid search selects $2$ while the final model diverges there
(Proposition~\ref{prop:compute-long-transfer-failure}).

Suppose $\beta\ge3\alpha$ and $0<r\le1/s$.  Then $\rho-s=\beta/\alpha-1\ge2$,
so $\rho>1$ and $\gamma^\star=1/(\rho-s)\le1/2$.  For $\rho>1$, the formula
$E_r=\rho/\{1+r(\rho-s)\}$ of~\eqref{eq:compute-frontier-exponent} for
$r<1/s$ also holds at $r=1/s$, where it and the formula for $r\ge1/s$ both
equal $s$.  The final model has
width $m$, the largest width that the budget allows, and the
grid search uses width $n$ and $G_n$ intervals, where
\begin{equation}\label{eq:compute-transfer-source-choice-main}
 n=\left\lfloor\frac{m}{\log m}\right\rfloor,
 \qquad G_n=\left\lceil(\log m)^{r/2}\right\rceil.
\end{equation}
For $j\ge1$, the horizon schedule is
\begin{equation}\label{eq:compute-optimal-horizon-main}
 T_j=
 \begin{cases}
  \max\{1,\lfloor h_*j^{\gamma^\star}\rfloor\},&0<r<1/s,\\
  \max\{1,\lfloor j^{1/2}(\log j)^{1/4}\rfloor\},&r=1/s,
 \end{cases}
\end{equation}
with $h_*$ from~\eqref{eq:compute-optimal-constant-appendix}.  For $r<1/s$,
this is the relation $T_{\rm opt}=h_*n_{\rm opt}^{\gamma^\star}$
of~\eqref{eq:compute-optimal-exact-rates-appendix}.  For $r=1/s$, $T_j$
exceeds $\sqrt j$ by the factor $(\log j)^{1/4}$, so that as
$\rho-s\ge2$, the term $c_0T_j^{-\rho}$ of $\ell(j,T_j)$ is of smaller order
than the term $c_1j^{-1}T_j^{-s}$.

\begin{proof}[Proof of Theorem~\ref{thm:compute-optimal-transfer}]
We consider both choices of horizon together.  The grid search at width $n$ uses
the horizon $T_n$ under joint width-horizon scaling and $T_m$ under common horizon scaling.

\medskip
\noindent\textbf{Step 1: $m^rT_m\sim\mathcal F$.} With $n$ and $G_n$ given by~\eqref{eq:compute-transfer-source-choice-main},
the total cost is $(G_n+1)n^rT_n+m^rT_m$ under joint width-horizon scaling and
$(G_n+1)n^rT_m+m^rT_m$ under common horizon scaling.  For each $\mathcal F$, let $m$
be the largest integer whose total cost is at most $\mathcal F$.  The
total cost tends to infinity with $m$, so this $m$ exists for all large
$\mathcal F$, and $m\to\infty$ as $\mathcal F\to\infty$.  Under common horizon scaling,
\begin{equation*}
 \frac{(G_n+1)n^rT_m}{m^rT_m}
 =O\bigl((\log m)^{r/2}(\log m)^{-r}\bigr)
 =O\bigl((\log m)^{-r/2}\bigr)\longrightarrow0,
\end{equation*}
and under joint width-horizon scaling the same ratio is smaller, because $T_n\le T_m$.
In both cases, the total cost is thus $m^rT_m\{1+o(1)\}$.  Since
$T_{m+1}/T_m\to1$, the total cost at $m+1$ is also $m^rT_m\{1+o(1)\}$, and it
exceeds $\mathcal F$ by the choice of $m$.  Hence
\begin{equation}\label{eq:compute-width-m-uses-budget}
 m^rT_m\sim\mathcal F.
\end{equation}

\medskip
\noindent\textbf{Step 2: The selected learning rate.} In both cases of~\eqref{eq:compute-optimal-horizon-main}, for large $m$,
\begin{equation*}
 c\,\left(\frac m{\log m}\right)^{\gamma^\star}
 \le T_n\le T_m\le Cm^{1/2}(\log m)^{1/4},
\end{equation*}
because $\gamma^\star\le1/2$.  Together with $n=\lfloor m/\log m\rfloor$ and
$G_n\le C(\log m)^{r/2}$, this gives
\begin{equation}\label{eq:compute-transfer-conditions}
 \frac{T_m}{\sqrt n\log T_m}\longrightarrow0,
 \qquad
 \frac{T_n}{G_n\log T_n}\longrightarrow\infty,
 \qquad
 \frac{G_n}{\sqrt m}\longrightarrow0,
 \qquad
 \frac{T_m^{1/\alpha}}m\longrightarrow0.
\end{equation}
For the first limit, $\sqrt n\ge c\,(m/\log m)^{1/2}$, and
$T_m\ge T_n\ge c\,(m/\log m)^{\gamma^\star}$ gives
$\log T_m\ge c\log m$ for large $m$.  With
$T_m\le Cm^{1/2}(\log m)^{1/4}$, the ratio $T_m/(\sqrt n\log T_m)$ is at most
$C(\log m)^{1/4+1/2-1}=C(\log m)^{-1/4}$.  In the other three limits, a
positive power of $m$ dominates the powers of $\log m$.
As $x/\log x$ increases for large $x$ and $T_n\le T_m$, the first two limits
also hold with $T_n$ and $T_m$ interchanged.
Lemma~\ref{lem:coarse-grid-penultimate} therefore applies at width $n$ with $G_n$
intervals, at either horizon, and gives
\begin{equation}\label{eq:compute-width-n-selected-rate}
 \mathbb P\{\bar\eta_{n,T_n}=2-G_n^{-1}\}\longrightarrow1,
 \qquad
 \mathbb P\{\bar\eta_{n,T_m}=2-G_n^{-1}\}\longrightarrow1.
\end{equation}

\medskip
\noindent\textbf{Step 3: The loss at width $m$.} By~\eqref{eq:compute-width-n-selected-rate}, it suffices to show that
\begin{equation}\label{eq:compute-transfer-final-loss}
 L_{m,T_m}(2-G_n^{-1})=\mathcal L_r(\mathcal F)\{1+o_{\mathbb P}(1)\}.
\end{equation}
Step~2 gives $T_m^{1/\alpha}/m\to0$, $m^{-1/2}=o(G_n^{-1})$ and
$T_mG_n^{-1}/\log T_m\to\infty$, so that
$T_mG_n^{-1}-\rho\log T_m\to\infty$.  Hence
Lemma~\ref{lem:compute-optimized-loss} at width $m$ with $\delta=G_n^{-1}$
applies at $2-G_n^{-1}$, and as $2/(2-G_n^{-1})\to1$, this lemma gives
\begin{equation*}
 L_{m,T_m}(2-G_n^{-1})=\ell(m,T_m)\{1+o_{\mathbb P}(1)\}.
\end{equation*}
If $0<r<1/s$, then $T_m\sim h_*m^{\gamma^\star}$, and
with~\eqref{eq:compute-width-m-uses-budget}, the relations
in~\eqref{eq:compute-optimal-exact-rates-appendix} give $m\sim n_{\rm opt}$ and
$T_m\sim T_{\rm opt}$.  Thus
$\ell(m,T_m)\sim\ell(n_{\rm opt},T_{\rm opt})=\mathcal L_r(\mathcal F)$
by~\eqref{eq:compute-optimal-loss-order-appendix}.  If $r=1/s$, then as
$\rho-s\ge2$,
\begin{equation*}
 \frac{T_m^{-\rho}}{m^{-1}T_m^{-s}}
 =mT_m^{-(\rho-s)}\le mT_m^{-2}\longrightarrow0,
 \qquad
 m^{-1}T_m^{-s}=(m^rT_m)^{-s}\sim\mathcal F^{-s},
\end{equation*}
so $\ell(m,T_m)\sim c_1\mathcal F^{-s}=\mathcal L_r(\mathcal F)$
by~\eqref{eq:compute-critical-loss-main}.

\medskip
\noindent\textbf{Step 4: Compare with direct tuning.} Let $k$, $T$ and $G_k$ be deterministic positive integers with $(G_k+1)k^rT\le\mathcal F$. Direct tuning divides the budget among $G_k+1\ge2$ runs at width $k$, so $k^rT\le\mathcal F/2$. As $L_{k,T}(\bar\eta_{k,T})\ge L_{k,T}(\eta_{k,T})$, Proposition~\ref{prop:compute-optimal-allocation} with budget $\mathcal F/2$ gives, for every fixed $\varepsilon>0$,
\begin{equation*}
 \mathbb P\{L_{k,T}(\bar\eta_{k,T})
 \ge(1-\varepsilon)\mathcal L_r(\mathcal F/2)\}\longrightarrow1.
\end{equation*}
In both ranges of $r$, $\mathcal L_r(\mathcal F)$ is a constant multiple of
$\mathcal F^{-E_r}$, and by the formula
$E_r=\rho/\{1+r(\rho-s)\}$ of~\eqref{eq:compute-frontier-exponent}, $E_r\ge s$, because
$E_r-s=(\rho-s)(1-rs)/\{1+r(\rho-s)\}\ge0$.  Hence
$\mathcal L_r(\mathcal F/2)=2^{E_r}\mathcal L_r(\mathcal F)
\ge2^s\mathcal L_r(\mathcal F)$.  Steps~2 and~3 show that both transferred losses
are $\mathcal L_r(\mathcal F)\{1+o_{\mathbb P}(1)\}$, so their ratios to
$L_{k,T}(\bar\eta_{k,T})$ are at most $2^{-s}+o_{\mathbb P}(1)$, and
$2^{-s}<(1+2^{-s})/2$.  This
proves~\eqref{eq:compute-native-transfer-comparison-main}
and~\eqref{eq:compute-common-transfer-comparison-main}.
\end{proof}

\begin{proof}[Proof of Proposition~\ref{prop:compute-long-transfer-failure}]
\medskip
\noindent\textbf{Step 1: Compute-optimal horizons are long.} We show that
\begin{equation}\label{eq:compute-failure-necessary-horizon}
 \frac{T_j}{\sqrt j\log j}\longrightarrow\infty.
\end{equation}
The allocation $(j,T_j)$ uses the budget $j^rT_j$ and attains the compute-optimal loss
order for this budget.  If $0<\rho<1$, or if $\rho>1$ and $r>1/s$,
Corollaries~\ref{cor:compute-optimal-scaling-low}
and~\ref{cor:compute-optimal-scaling-high} give $T_j\asymp j^\alpha$, and if
$\rho=1$, Corollary~\ref{cor:compute-optimal-scaling-critical} gives
$T_j=j^{\alpha+o(1)}$.  In these cases,
\eqref{eq:compute-failure-necessary-horizon} follows from $\alpha>1$.

In the remaining case, $\rho>1$, $r\le1/s$ and $\beta<3\alpha$, so $\gamma^\star=1/(\rho-s)=\alpha/(\beta-\alpha)>1/2$, and it suffices to show that $T_j/j^{\gamma^\star}$ is bounded below by a positive constant. Suppose instead that $T_j/j^{\gamma^\star}\to0$ along a subsequence. As $\beta-\alpha>1$, we have $\gamma^\star<\alpha$, so $T_j^{1/\alpha}/j\to0$ along this subsequence, and~\eqref{eq:compute-optimized-loss-appendix} gives $L_{j,T_j}(\eta_{j,T_j})\ge c_0T_j^{-\rho}\{1+o_{\mathbb P}(1)\}$. We compare this bound with $\mathcal L_r(j^rT_j)$, which is a constant multiple of $(j^rT_j)^{-E_r}$. By $\gamma^\star(\rho-s)=1$ and the formula for $E_r$ in~\eqref{eq:compute-frontier-exponent} for $\rho>1$ and $0<r<1/s$, which also holds at $r=1/s$, we have $E_r(r+\gamma^\star)=\rho\gamma^\star$, so
\begin{equation*}
 \frac{T_j^{-\rho}}{(j^rT_j)^{-E_r}}
 =\left(\frac{T_j}{j^{\gamma^\star}}\right)^{E_r-\rho}.
\end{equation*}
This ratio tends to infinity along the subsequence because $E_r<\rho$, and the loss is then not $O_{\mathbb P}\{\mathcal L_r(j^rT_j)\}$. Hence $T_j/j^{\gamma^\star}$ is bounded below by a positive constant.

\medskip
\noindent\textbf{Step 2: Choose a direct allocation.} Take $G_k=1$, so that $\mathcal G_k=\{1,2\}$ by~\eqref{eq:common-grid-main}.
Under common horizon scaling, let $k=\lfloor2^{-1/r}m\rfloor$, so that
$2k^rT_m\le m^rT_m$.  Under joint width-horizon scaling, let $k\le m$ be the largest
positive integer with $2k^rT_k\le m^rT_m$.  Every fixed positive integer
satisfies this inequality for large $m$, so $k\to\infty$.  In both cases, the
width and the horizon of direct tuning tend to infinity, and
$1\in\mathcal G_k$, so~\eqref{eq:compute-stable-loss-vanishes} gives, under joint width-horizon scaling and under common horizon scaling, respectively,
\begin{equation}\label{eq:compute-failure-direct-baseline}
 L_{k,T_k}(\bar\eta_{k,T_k})\le L_{k,T_k}(1)\longrightarrow0,
 \qquad
 L_{k,T_m}(\bar\eta_{k,T_m})\le L_{k,T_m}(1)\longrightarrow0.
\end{equation}

\medskip
\noindent\textbf{Step 3: Compare with direct tuning.} Every grid in~\eqref{eq:common-grid-main} contains $2$.  Suppose first that
$n\to\infty$.  Then $T_n/(\sqrt n\log n)\to\infty$
by~\eqref{eq:compute-failure-necessary-horizon}, and
$T_m/(\sqrt n\log n)\ge T_m/(\sqrt m\log m)\to\infty$ as $n\le m$, so the first
claim of Lemma~\ref{lem:compute-long-horizon-endpoint} applies at either
horizon.  If instead $n$ is constant, the last claim of that lemma applies.  As every
subsequence has a further subsequence on which $n\to\infty$ or $n$ is
constant, the grid search at width $n$ selects $2$ with probability bounded
away from zero, at either horizon.

At width $m$, \eqref{eq:top-eigen-expansion} gives
$\sqrt m(\widehat\lambda_{m,1}-1)\Rightarrow\cN(0,2)$ and
$\langle b,P_mb\rangle\to1$ in probability, so the event that
$\widehat\lambda_{m,1}\ge1+1/\sqrt m$ and $\langle b,P_mb\rangle\ge1/2$ has
probability tending to $\Phi(-1/\sqrt2)$.  On this event, keeping only the
contribution of the largest eigenvalue gives
$L_{m,T_m}(2)\ge\frac14(1+2/\sqrt m)^{2T_m}$, which tends to infinity because
$T_m/\sqrt m\to\infty$ by~\eqref{eq:compute-failure-necessary-horizon}.
Since the sketches at widths $n$ and $m$ are independent, with probability
bounded away from zero the grid search selects $2$ and the transferred
loss $L_{m,T_m}(2)$ is at least $\frac14(1+2/\sqrt m)^{2T_m}$.  The loss of direct tuning
tends to zero in probability by~\eqref{eq:compute-failure-direct-baseline},
so for every fixed $q>0$ the transferred loss exceeds $q$ times the loss of direct tuning
with probability bounded away from zero.  This
proves~\eqref{eq:compute-long-native-failure-main}
and~\eqref{eq:compute-long-common-failure-main}.
\end{proof}

%% file: 02_appendixG_online_sgd_proofs_v2.tex
\section{Proofs for online stochastic gradient descent}\label{app:sgd-proofs}

\subsection{Main ideas in the online SGD proofs}\label{app:sgd-proof-sketch}

As the noise from minibatch sampling and the label noise are uncorrelated across steps, the expected loss satisfies the Volterra equation~\eqref{eq:sgd-volterra} (Appendix~\ref{app:sgd-exact}). Training with the cumulative learning rate $\eta_{0:T}$ fits about $\eta_{0:T}^{1/\alpha}$ directions, so when the width is much larger than this number, the finite width effect may be ignored. The contribution of the initial residual and the weight of the noise injected at each step are then close to their values with $\Sigma$ in place of $A_n$ (Appendix~\ref{app:sgd-spectral}), though for $\rho>1$, a finite-width bias also enters.

The results on transfer depend on whether the loss of a single run concentrates around its expectation, and this question is basically the central technical difficulty.  As~\eqref{eq:sgd-volterra} describes only the expected loss, we unroll the GD steps and obtain a Volterra equation with random weights for the residual of a single run (Appendix~\ref{app:sgd-chaos}). The solution splits by the number of factors $\hat G_t-I$ into orthogonal terms, and the terms with more factors are smaller when the batch is large or the learning rates are small.
\begin{itemize}
\item Without label noise and with a growing batch, the term with one factor is a sum of many small independent terms, one for each step and each sample. So the contribution of this term concentrates, and the rescaled loss curves collapse onto a deterministic curve (Appendices~\ref{app:sgd-main-proof} and~\ref{app:sgd-geometry}).
\item With label noise and a vanishing constant learning rate, the loss of a single run is the GD loss plus half the squared norm of the accumulated label noise (Appendix~\ref{app:sgd-small}). Along an eigenvector of $A_n$, this label noise has second moment proportional to the eigenvalue. The eigenvalues have a finite sum, so most of the label noise lies along a fixed number of eigenvectors. At the learning rates of Theorem~\ref{thm:sgd-constant-curve}, the loss therefore fluctuates on the scale of its expectation (Figure~\ref{fig:sgd-constant-scheme}), and transfer is not fast (Appendix~\ref{app:sgd-constant-proofs}).
\item Under the decaying schedule of Theorem~\ref{thm:sgd-easy}, the label noise spreads over the eigenvectors with eigenvalues of order $1/\eta_{0:T}$. There are about $\eta_{0:T}^{1/\alpha}$ of them, so the loss concentrates (Figure~\ref{fig:sgd-easy-scheme} and Appendix~\ref{app:sgd-easy-proof}). Under joint width-horizon scaling, the rescaled loss converges uniformly in $x$, so a grid search at a smaller width finds the minimizer of the limit at a negligible cost. Hence transfer is fast (Lemma~\ref{prop:sgd-transfer} in Appendix~\ref{app:sgd-compute-proofs}).
\item Under common horizon scaling with $\alpha=2$ and $\beta=3$, the expected losses at the larger width of transfer and at the width of direct tuning differ by less than the fluctuation of a single run, so transfer is not fast (Appendix~\ref{app:sgd-compute-proofs}).
\end{itemize}
In the hard phase $\beta<\alpha$ (Theorem~\ref{thm:sgd-hard} and Proposition~\ref{prop:sgd-hard-lower}), the learning rate stays at a fixed $\eta_{\max}$ until a final decay, so the noise from minibatch sampling is not negligible, and we work with the expected loss only.  The key idea in studying this expected loss is to note that the learning rate changes slowly during most of the decay, so the expected loss stays near its stationary value at the current learning rate (Lemma~\ref{lem:sgd-hard-comparison} in Appendix~\ref{app:sgd-hard-mean}), and these stationary values give the label-noise contribution.

\subsection{Notation and the Volterra equation of the expected loss}\label{app:sgd-exact}

We prove the Volterra equation~\eqref{eq:sgd-volterra} (Proposition~\ref{prop:sgd-volterra}) and Proposition~\ref{prop:sgd-exact}.

\paragraph{Notation.} Throughout this appendix, $\E_W:=\E[\,\cdot\mid W_n]$ is the expectation over the samples and the label noise given the sketch, so that $\bar L^{\rm SGD}_{n,T}=\E_WL^{\rm SGD}_{n,T}$. We write $\widehat\lambda_{n,1}\ge\widehat\lambda_{n,2}\ge\cdots$ for the eigenvalues of $A_n$, completed by $\widehat\lambda_{n,j}:=0$ for $j>\operatorname{rank}(A_n)$. GD means population GD (Section~\ref{subsec:slr-population}). Its loss after $t$ steps at a constant learning rate $\eta$ is $L_{n,t}(\eta)$.

\paragraph{Reduction to finite dimension.} When $d=\infty$, a standard Gaussian vector $g$ does not lie in $\ell^2$, so $\hat G_t$ in~\eqref{eq:sgd-residual} is not an operator. We therefore fix the sketch and work in the space $\cH_n$ of dimension at most $n+1$ spanned by $b$ and $\operatorname{ran}A_n$. By~\eqref{eq:sgd-residual}, every residual lies in $\cH_n$, and each $g_{t,i}$ enters only through $A_ng_{t,i}$ and $\langle g_{t,i},r_t\rangle$. Both depend on $g_{t,i}$ only through its orthogonal projection onto $\cH_n$, because $A_n$ is symmetric with range in $\cH_n$ and $r_t\in\cH_n$. From now on, $g_{t,i}$ denotes this projection, so that the $g_{t,i}$ are independent standard Gaussian vectors of $\cH_n$ and~\eqref{eq:sgd-residual} is a recursion in $\cH_n$.

\paragraph{Gaussian moments.} For a standard Gaussian vector $g$ of $\cH_n$ and a square matrix $M$, Isserlis' formula~\citep{isserlis1918formula} gives
\[
\E[(g\otimes g)M(g\otimes g)]=M+M^\top+\tr(M)I .
\]
The matrix $\Delta_t:=\hat G_t-I=B^{-1}\sum_i(g_{t,i}\otimes g_{t,i}-I)$ has independent centered summands, so the cross terms vanish. Hence for every complex matrix $M$,
\begin{equation}\label{eq:sgd-isserlis}
\E[\Delta_tM\Delta_t]=\frac1B\bigl\{M^\top+\tr(M)\,I\bigr\}.
\end{equation}
Given the inputs, the $\xi_t$ are independent centered Gaussian vectors with covariance $\sigma^2B^{-1}\hat G_t$, so $\E[\xi_t\otimes\xi_t]=\sigma^2B^{-1}I$.

\begin{proof}[Proof of Proposition~\ref{prop:sgd-volterra}]
Fix $t$, and write
\[
r_{t+1}=(I-\eta_tA_n)r_t-\eta_tA_n\Delta_tr_t+\eta_tA_n\xi_t .
\]
Given the sketch, the earlier batches determine $r_t$, and the batch of step $t$ is independent of them. The matrix $\Delta_t$ and the vector $\xi_t$ are centered and uncorrelated, because the label noise is centered and independent of the inputs. Hence, by~\eqref{eq:sgd-isserlis} with $M=r_t\otimes r_t$ and by $\E[\xi_t\otimes\xi_t]=\sigma^2B^{-1}I$,
\begin{equation}\label{eq:sgd-conditional-moment}
\E[r_{t+1}\otimes r_{t+1}\mid W_n,r_t]=(I-\eta_tA_n)(r_t\otimes r_t)(I-\eta_tA_n)+\frac{\eta_t^2}{B}A_n\bigl\{r_t\otimes r_t+(\|r_t\|^2+\sigma^2)I\bigr\}A_n .
\end{equation}
Let $v\in\cH_n$ be a unit eigenvector of $A_n$, with eigenvalue $\lambda$. Applying both sides of~\eqref{eq:sgd-conditional-moment} to $v$, taking the inner product with $v$ and then expectations, we get
\[
\E_W\langle v,r_{t+1}\rangle^2=q_t(\lambda)\,\E_W\langle v,r_t\rangle^2+\frac{\eta_t^2\lambda^2}B\bigl\{2\bar L^{\rm SGD}_{n,t}(\eta)+\sigma^2\bigr\}.
\]
Unrolling this recursion from $\E_W\langle v,r_0\rangle^2=\langle v,b\rangle^2$ up to step $r$ and summing over an orthonormal eigenbasis of $A_n$ in $\cH_n$ gives~\eqref{eq:sgd-volterra}, as the residuals lie in $\cH_n$.
\end{proof}

\begin{proof}[Proof of Proposition~\ref{prop:sgd-exact}]
Taking expectations in~\eqref{eq:sgd-conditional-moment} with $\eta_t\equiv\eta$ gives~\eqref{eq:sgd-second-moment}. At a constant learning rate, $Q_{t+1:r}=q(A_n)^{r-t-1}$, so $\kappa(r,t)=\kappa_{r-t}$, and~\eqref{eq:sgd-volterra} with $\ell=T-t$ becomes~\eqref{eq:sgd-renewal}. All terms of~\eqref{eq:sgd-renewal} are nonnegative, and the term $\ell=1$ is at least $\kappa_1\sigma^2=\eta^2\sigma^2\tr(A_n^2)/B$. This is the lower bound.

Suppose that $q(\lambda)<1$ for every nonzero eigenvalue $\lambda$ of $A_n$. The eigenvalue zero does not contribute to $\kappa_\ell$, and summing the geometric series over the nonzero eigenvalues gives
\[
\bar m=\frac{\eta^2}B\sum_{\widehat\lambda_{n,j}>0}\frac{\widehat\lambda_{n,j}^2}{1-q(\widehat\lambda_{n,j})} .
\]
As $1-q(\lambda)=2\eta\lambda(1-c_\eta\lambda)$ with $c_\eta:=\frac12(1+B^{-1})\eta$, this is the stated expression.

Suppose moreover that $\bar m<1$. As $q(0)=1$ and $0\le q(\lambda)<1$ for the nonzero eigenvalues, $\langle b,q(A_n)^Tb\rangle\le\|b\|^2$, and $\langle b,q(A_n)^Tb\rangle\to\|\Pi_nb\|^2$ as $T\to\infty$. By~\eqref{eq:sgd-renewal},
\[
2\bar L^{\rm SGD}_{n,T}(\eta)=\langle b,q(A_n)^Tb\rangle+\sigma^2\sum_{\ell=1}^T\kappa_\ell+\sum_{\ell=1}^T\kappa_\ell\,2\bar L^{\rm SGD}_{n,T-\ell}(\eta),
\]
and the first two terms on the right tend to $\|\Pi_nb\|^2+\sigma^2\bar m$ as $T\to\infty$. As the $\kappa_\ell$ are nonnegative and add up to $\bar m$, induction on $T$ gives $2\bar L^{\rm SGD}_{n,T}(\eta)\le(\|b\|^2+\sigma^2\bar m)/(1-\bar m)$. To find the limit of the expected loss as $T\to\infty$, fix $t_0$ and split the last sum at $\ell=T-t_0$. The terms with $\ell\le T-t_0$ involve only the expected losses after $t_0$ or more steps, and their weights add up to at most $\bar m$ and tend to $\bar m$ as $T\to\infty$. The weights of the other terms add up to at most $\sum_{\ell>T-t_0}\kappa_\ell$, which tends to zero. Hence
\begin{align*}
\limsup_{T\to\infty}2\bar L^{\rm SGD}_{n,T}(\eta)&\le\|\Pi_nb\|^2+\sigma^2\bar m+\bar m\sup_{t\ge t_0}2\bar L^{\rm SGD}_{n,t}(\eta),\\
\liminf_{T\to\infty}2\bar L^{\rm SGD}_{n,T}(\eta)&\ge\|\Pi_nb\|^2+\sigma^2\bar m+\bar m\inf_{t\ge t_0}2\bar L^{\rm SGD}_{n,t}(\eta).
\end{align*}
As the expected loss is bounded and $\bar m<1$, letting $t_0\to\infty$ shows that the limit superior is at most $(\|\Pi_nb\|^2+\sigma^2\bar m)/(1-\bar m)$ and the limit inferior is at least this value, which is the stated limit.

Finally, we show that $\bar m\to\bar m_\infty(\eta)$ in probability when $c_\eta<1$. By Lemma~\ref{lem:sample-covariance-basic}, $\|A_n-\Sigma\|_{\op}$ and $\|A_n-\Sigma\|_F$ tend to zero in probability. As $\|\Sigma\|_{\op}=1$, the event $c_\eta\|A_n\|_{\op}\le\frac12(1+c_\eta)$ has probability tending to one. On this event, $c_\eta\lambda<1$ and hence $q(\lambda)<1$ for the nonzero eigenvalues $\lambda$ of $A_n$, so $\bar m$ is given by the expression above. Also $\|(I-c_\eta A_n)^{-1}\|_{\op}\le2/(1-c_\eta)$ on this event, while $\|(I-c_\eta\Sigma)^{-1}\|_{\op}=1/(1-c_\eta)$. When $d=\infty$, $(I-c_\eta A_n)^{-1}$ does not have a finite Frobenius norm, so we expand it as $I+c_\eta A_n(I-c_\eta A_n)^{-1}$, and $(I-c_\eta\Sigma)^{-1}$ as $I+c_\eta\Sigma(I-c_\eta\Sigma)^{-1}$. Together with the resolvent identity, this gives
\[
\begin{aligned}
A_n(I-c_\eta A_n)^{-1}-\Sigma(I-c_\eta\Sigma)^{-1}
&=(I-c_\eta A_n)^{-1}(A_n-\Sigma)(I-c_\eta\Sigma)^{-1}\\
&=(A_n-\Sigma)
+c_\eta A_n(I-c_\eta A_n)^{-1}(A_n-\Sigma)(I-c_\eta\Sigma)^{-1}\\
&\quad+c_\eta(A_n-\Sigma)\Sigma(I-c_\eta\Sigma)^{-1}.
\end{aligned}
\]
Taking traces and using $|\tr(MN)|\le\|M\|_F\|N\|_F$ gives, whenever $c_\eta\|A_n\|_{\op}\le\frac12(1+c_\eta)$,
\begin{equation}\label{eq:sgd-mass-compare}
|\bar m-\bar m_\infty(\eta)|
\le\frac\eta{2B}\Bigl\{|\tr(A_n-\Sigma)|
+\frac{2c_\eta}{(1-c_\eta)^2}
\bigl(\|A_n\|_F+\|\Sigma\|_F\bigr)\|A_n-\Sigma\|_F\Bigr\}.
\end{equation}
As $\E A_n=\Sigma$ and by~\eqref{eq:sample-covariance-linear-covariance} with $Q=Q'=I$, $\tr(A_n-\Sigma)$ has mean zero and variance $2\tr(\Sigma^2)/n$, so it tends to zero in probability. As also $\|A_n\|_F\le\|\Sigma\|_F+\|A_n-\Sigma\|_F=O_{\mathbb P}(1)$, the right-hand side of~\eqref{eq:sgd-mass-compare} tends to zero in probability, and $\bar m\to\bar m_\infty(\eta)$ in probability.
\end{proof}

\subsection{Technical lemmas}\label{app:sgd-spectral}

The Volterra equation of Paquette et al.~\cite{paquette2024phases} is~\eqref{eq:sgd-volterra} for a constant learning rate and $\sigma=0$. They heuristically replace the resolvent of $A_n$ by a deterministic equivalent defined through a fixed-point equation, with numerical evidence in their Appendix~C.1. In contrast, our analysis is rigorous and uses no deterministic equivalent since we require the width to be much larger than $\eta_{0:T}^{1/\alpha}$, and then compare $A_n$ with $\Sigma$ directly; a deterministic equivalent is needed only when the width is not much larger than $\eta_{0:T}^{1/\alpha}$. For GD at horizons of order $n^\alpha$, Appendix~\ref{app:compute-optimal-scaling} derives the limit of the fixed-point equation of Paquette et al.~\cite{paquette2024phases} (Lemma~\ref{lem:compute-dual-resolvent}).

The rest of this subsection collects results used in several later subsections and may be skipped on a first reading.

\paragraph{Conventions.} The estimates below hold with probability tending to one over the sketch. We fix $\lambda_+>1$, so that the eigenvalues of $A_n$ are at most $\lambda_+$ with probability tending to one (Lemma~\ref{lem:sgd-sketch}). For the noiseless results, let $\mathcal E=[e_-,e_+]\subset(0,2)$ be the interval of Theorem~\ref{thm:sgd-three-errors}. We choose $\lambda_+$ with $e_+\lambda_+<2$, so that every learning rate in $\mathcal E$ is stable for eigenvalues up to $\lambda_+$. With label noise, we take $\lambda_+=\frac32$. The constants $c,C>0$ depend only on $\alpha$, $\beta$ and $\lambda_+$. In the noiseless results, the constants may also depend on $\mathcal E$. Their values may change from line to line. We write $D(z):=I-zA_n$ for the factor by which a GD step at a complex learning rate $z$ multiplies the residual. For complex vectors, $\|\cdot\|$ is the Hermitian norm. We write $\|M\|_F$ for the Frobenius norm of a matrix $M$.

For a scale $H>0$, let
\[
d_H:=\tr\bigl\{\Sigma(\Sigma+H^{-1}I)^{-1}\bigr\}\asymp H^{1/\alpha},\qquad
E_{n,H}:=(\Sigma+H^{-1}I)^{-1/2}(A_n-\Sigma)(\Sigma+H^{-1}I)^{-1/2}
\]
be the effective dimension and the difference $A_n-\Sigma$ measured relative to $\Sigma+H^{-1}I$, as in~\eqref{eq:regularized-covariance} and~\eqref{eq:regularized-scales} with $H$ in place of $T$. We use the asymptotics~\eqref{eq:sgd-memory}, which follow from the proof of Lemma~\ref{lem:Wu} with $e^{-\eta tj^{-\alpha}}$ in place of $(1-\eta j^{-\alpha})^t$. Let $k_s(u):=(1+u)^{-(1+s)}$ for $u\ge0$. By~\eqref{eq:sgd-memory}, $\tr(\Sigma^2e^{-u\Sigma})\asymp k_s(u)$, so $k_s$ describes how the contribution of a stochastic gradient step decays after a further cumulative learning rate $u$.

\paragraph{Scalar contraction.} For $0\le\lambda\le\lambda_+$,
\[
|1-z\lambda|^2\le1-\lambda(2\Re z-|z|^2\lambda_+).
\]
On $\mathcal E$, $2\eta-\eta^2\lambda_+\ge e_-(2-e_+\lambda_+)>0$. For the noiseless results, we therefore fix a bounded open set $U_2\subset\mathbb C$ containing $\mathcal E$ on which $2\Re z-|z|^2\lambda_+$ is bounded below by a positive constant. Then
\begin{equation}\label{eq:sgd-scalar-contraction}
|1-z\lambda|^2\le e^{-c\lambda}\qquad(z\in U_2,\ 0\le\lambda\le\lambda_+).
\end{equation}

\paragraph{Uniform bounds and derivatives.} Several estimates below are proved at complex learning rates.  Let $U\subset\mathbb C$ be an open set of finite area $|U|$, and let $U'\subset U$ be a set at positive distance from $\mathbb C\setminus U$. For a random analytic function $Y$ on $U$, the mean-value property of $Y$ on the open disks centered in $U'$ with radius $\operatorname{dist}(U',\mathbb C\setminus U)$ gives
\begin{equation}\label{eq:sgd-subharmonic}
\E\sup_{U'}|Y|\le\frac{|U|}{\pi\operatorname{dist}(U',\mathbb C\setminus U)^2}\sup_{z\in U}\E|Y(z)| .
\end{equation}
For the derivatives, let $U\subset\mathbb C$ be an open set containing a compact interval $J$ of positive length. For $f$ analytic on $U$, Cauchy's estimates on the closed disks centered in $J$ and contained in $U$ give
\begin{equation}\label{eq:sgd-cauchy-derivative}
\sup_J|f^{(j)}|\le j!\operatorname{dist}(J,\mathbb C\setminus U)^{-j}\sup_U|f|,\qquad j\ge0 .
\end{equation}
Let $j\ge1$ and $0<h\le|J|/(2j)$. For $x\in J$, either the points $x+kh$ or the points $x-kh$, $k=1,\dots,j$, lie in $J$, and Taylor's theorem expresses $f(x\pm kh)-f(x)$ in terms of $f'(x),\dots,f^{(j)}(x)$ up to an error at most $(jh)^{j+1}\sup_J|f^{(j+1)}|$. As the $j\times j$ matrix with rows $(k,k^2,\dots,k^j)$, $k=1,\dots,j$, is invertible, solving for $f^{(j)}(x)$ gives
\[
\sup_J|f^{(j)}|\le C\bigl(h^{-j}\sup_J|f|+h\sup_J|f^{(j+1)}|\bigr),
\]
where $C$ depends only on $j$. Now let $f_n$ be random analytic functions on $U$ with $\sup_U|f_n|=O_{\mathbb P}(1)$ and $\sup_J|f_n|\to0$ in probability. By~\eqref{eq:sgd-cauchy-derivative}, $\sup_J|f_n^{(j+1)}|=O_{\mathbb P}(1)$, and the last inequality with $h=(\sup_J|f_n|)^{1/(j+1)}$, once this is positive and at most $|J|/(2j)$, gives
\begin{equation}\label{eq:sgd-analytic}
\sup_U|f_n|=O_{\mathbb P}(1)\ \text{ and }\ \sup_J|f_n|\to0\ \text{ in probability}\quad\Longrightarrow\quad\sup_J|f_n^{(j)}|\to0\ \text{ in probability.}
\end{equation}
We also fix a bounded open set $U_1$ containing $\mathcal E$ whose closure lies in $U_2$, so that~\eqref{eq:sgd-subharmonic} applies with $U'=U_1$ and $U=U_2$.

\paragraph{The spectrum of $A_n$.} The next lemma collects the properties of the spectrum of $A_n$ that hold with probability tending to one.

\begin{lemma}[High-probability spectral bounds]\label{lem:sgd-sketch}
Let $H=H_n\to\infty$ with $H/n^\alpha\to0$, and let $\vartheta_n:=(d_H/n)^{1/4}$, which tends to zero. There is a constant $C$ such that the event $\mathcal A_n$ on which
\begin{enumerate}[label=(\alph*),leftmargin=*,itemsep=0pt,topsep=0pt]
\item $\|A_n-\Sigma\|_{\op}\le n^{-1/4}$, $\|A_n\|_{\op}\le\lambda_+$, $\tr A_n\le2\tr\Sigma$ and $\tr A_n^4\ge\frac1{16}$,
\item $\|E_{n,H}\|_{\op}\le\vartheta_n\le\frac12$,
\item $N(\lambda):=\#\{j:\widehat\lambda_{n,j}>\lambda\}\le C\lambda^{-1/\alpha}$ for every $\lambda\in(0,1]$,
\end{enumerate}
has probability tending to one. Events (a) and (c) do not involve $H$, and their probability tends to one without any condition on $H$. On $\mathcal A_n$, for all $j\ge1$, $\lambda\in(0,1]$, $u\ge0$, $t\ge0$, $p\in[1,4]$ and $z\in U_2$,
\begin{gather}
|\widehat\lambda_{n,j}-\lambda_j|\le\|E_{n,H}\|_{\op}(\lambda_j+H^{-1}),\qquad(A_n+H^{-1}I)^{-1}\preceq\bigl(1-\|E_{n,H}\|_{\op}\bigr)^{-1}(\Sigma+H^{-1}I)^{-1},\label{eq:sgd-sandwich}\\
\sum_{j:\,\widehat\lambda_{n,j}\le\lambda}\widehat\lambda_{n,j}^2\le C\lambda^{1+s},\qquad\tr\bigl(A_n^pe^{-uA_n}\bigr)\le C(1+u)^{-(p-1/\alpha)},\qquad\tr\bigl(A_n^2|D(z)|^{2t}\bigr)\le C\,k_s(t),\label{eq:sgd-trace-envelope}
\end{gather}
where $|M|^2:=M^*M$ for a matrix $M$. The bounds~\eqref{eq:sgd-trace-envelope} also hold, deterministically, with $\Sigma$ in place of $A_n$.
\end{lemma}

\begin{proof}
All the bounds in (a) except the last one follow from Lemma~\ref{lem:sample-covariance-basic} and~\eqref{eq:sample-covariance-linear-covariance}. For the last one, by Weyl's inequality~\cite[Section~1.3]{tao2012topics}, $\widehat\lambda_{n,1}\ge1-\|A_n-\Sigma\|_{\op}\ge\frac12$ for large $n$, and hence $\tr A_n^4\ge\widehat\lambda_{n,1}^4\ge\frac1{16}$.

For (b), $d_H\asymp H^{1/\alpha}$, so $H/n^\alpha\to0$ means $d_H/n\to0$. Lemma~\ref{lem:regularized-sample-covariance} then gives $\|E_{n,H}\|_{\op}=O_{\mathbb P}((d_H/n)^{1/2})$, so $\|E_{n,H}\|_{\op}\le\vartheta_n$ with probability tending to one, and $\vartheta_n\le\frac12$ for large $n$.

For (c), the nonzero eigenvalues of $A_n$ are those of the $n\times n$ matrix
\[
W_n\Sigma W_n^\top=\sum_j\lambda_j(W_ne_j)(W_ne_j)^\top,
\]
with independent $W_ne_j\sim\cN(0,n^{-1}I_n)$. For $J\ge0$, we split this sum into its terms with $j\le J$, of rank at most $J$, and
\[
Z_J:=\sum_{j>J}\lambda_j(W_ne_j)(W_ne_j)^\top\succeq0 .
\]
By Weyl's inequality, the $(J+i)$th eigenvalue of the sum is at most the $i$th eigenvalue of $Z_J$. At most $\tr(Z_J)/\lambda$ eigenvalues of $Z_J$ exceed $\lambda$. Hence
\[
N(\lambda)\le J+\frac{\tr(Z_J)}\lambda .
\]
We now bound $\tr Z_J$. Let $\tau_J:=\sum_{j>J}\lambda_j$. Then
$n(\tr Z_J-\tau_J)=\sum_{j>J}\lambda_j\{n\|W_ne_j\|^2-n\}$
is a weighted sum of independent centered $\chi^2_n$ variables. The largest weight is $\lambda_{J+1}$, so
Bernstein's inequality for such sums~\cite[Chapter~2]{vershynin2026high} and
$\sum_{j>J}\lambda_j^2\le\lambda_{J+1}\tau_J$ give
\[
\mathbb P\{|\tr Z_J-\tau_J|\ge\tau_J\}
\le2\exp\left\{-cn\min\left(
\frac{\tau_J^2}{\sum_{j>J}\lambda_j^2},
\frac{\tau_J}{\lambda_{J+1}}\right)\right\}
\le2\exp\left\{-\frac{cn\tau_J}{\lambda_{J+1}}\right\}.
\]
Since
\[
\frac{\tau_J}{\lambda_{J+1}}
=\sum_{j>J}\Bigl(\frac{J+1}j\Bigr)^\alpha
\ge\frac{J+1}{\alpha-1},
\]
we have
\[
\mathbb P\{\tr Z_J\ge2\tau_J\}\le2e^{-cn(J+1)}.
\]
A union bound over $J$ gives
\[
\mathbb P\{\tr Z_J<2\tau_J\text{ for all }J\ge0\}
\ge1-2\sum_{J\ge0}e^{-cn(J+1)}=1-o(1).
\]
On this event, for $\lambda\in(0,1]$ and $J=\lceil \lambda^{-1/\alpha}\rceil$,
\[
\tau_J\le\frac{J^{1-\alpha}}{\alpha-1}\le\frac{\lambda^{1-1/\alpha}}{\alpha-1},\qquad N(\lambda)\le J+\frac{2\tau_J}\lambda\le C\lambda^{-1/\alpha}.
\]

The operator $(\Sigma+H^{-1}I)^{-1/2}(A_n+H^{-1}I)(\Sigma+H^{-1}I)^{-1/2}-I$ equals $E_{n,H}$. Hence
\[
\bigl(1-\|E_{n,H}\|_{\op}\bigr)(\Sigma+H^{-1}I)\preceq A_n+H^{-1}I\preceq\bigl(1+\|E_{n,H}\|_{\op}\bigr)(\Sigma+H^{-1}I).
\]
The min--max principle applied to these two inequalities gives the first bound of~\eqref{eq:sgd-sandwich}. Since both operators are positive definite, inverting the left inequality gives the second bound.

For the first bound of~\eqref{eq:sgd-trace-envelope}, let $i\ge0$. By (c), at most $N(2^{-i-1}\lambda)\le C2^{(i+1)/\alpha}\lambda^{-1/\alpha}$ eigenvalues lie in $(2^{-i-1}\lambda,2^{-i}\lambda]$. Summing over $i$ gives
\[
\sum_{j:\,\widehat\lambda_{n,j}\le\lambda}\widehat\lambda_{n,j}^2\le C\lambda^{2-1/\alpha}\sum_{i\ge0}2^{-i(2-1/\alpha)},
\]
and $2-1/\alpha=1+s$.

For the second bound, the at most $C$ eigenvalues in $(1,\lambda_+]$ contribute at most $Ce^{-u}$. The same counting gives
\[
\sum_{j:\,\widehat\lambda_{n,j}\le1}\widehat\lambda_{n,j}^pe^{-u\widehat\lambda_{n,j}}\le C\sum_{i\ge0}2^{-i(p-1/\alpha)}e^{-u2^{-i-1}} .
\]
As $p-1/\alpha>0$, the right-hand side is bounded for $u\le1$. Let $u>1$. The terms with $2^{-i}<1/u$ form a geometric series whose largest term is at most $u^{-(p-1/\alpha)}$. The other terms are $u^{-(p-1/\alpha)}v^{p-1/\alpha}e^{-v/2}$ with $v=u2^{-i}\ge1$, and consecutive values of $v$ differ by a factor of two. Both parts are $O(u^{-(p-1/\alpha)})$.

The third bound is the second with $p=2$, as $|D(z)|^{2t}\preceq e^{-ctA_n}$ by~\eqref{eq:sgd-scalar-contraction}. Finally, $\#\{j:\lambda_j>\lambda\}\le\lambda^{-1/\alpha}$ and $\lambda_j\le1$, so the same arguments give~\eqref{eq:sgd-trace-envelope} for $\Sigma$.
\end{proof}

The next lemma bounds the difference between the traces for $A_n$ and for $\Sigma$ that appear in the Volterra equation.

\begin{lemma}\label{lem:sgd-trace-compare}
In the setting of Lemma~\ref{lem:sgd-sketch}, for large $n$, on $\mathcal A_n$, for all $u\ge0$, $\eta\in\mathcal E$ and integers $t\ge1$,
\begin{align*}
\bigl|\tr(A_n^2e^{-2uA_n})-\tr(\Sigma^2e^{-2u\Sigma})\bigr|&\le C\vartheta_n\bigl\{k_s(u)+H^{-(1+s)}\bigr\},\\
\bigl|\tr\{A_n^2(I-\eta A_n)^{2t}\}-\tr\{\Sigma^2(I-\eta\Sigma)^{2t}\}\bigr|&\le C\vartheta_n\bigl\{k_s(t)+H^{-(1+s)}\bigr\}.
\end{align*}
\end{lemma}

\begin{proof}
Each difference is $\sum_j\{f(\widehat\lambda_{n,j})-f(\lambda_j)\}$, with $f(\lambda)=\lambda^2e^{-2u\lambda}$ or $f(\lambda)=\lambda^2(1-\eta\lambda)^{2t}$. As $f(0)=0$, this sum includes the indices $j>\operatorname{rank}A_n$. When $\lambda_j$ is not too small, we bound the $j$th term by the distance between $\widehat\lambda_{n,j}$ and $\lambda_j$, which~\eqref{eq:sgd-sandwich} controls. Otherwise, both eigenvalues are small, and we bound $f$ at each of them.

On $[0,\lambda_+]$, both functions satisfy $|f(\lambda)|\le\lambda^2$ and $|f'(\lambda)|\le C\lambda e^{-cu\lambda}$, with $t$ in place of $u$ for the second $f$. For the first, $f'(\lambda)=2\lambda(1-u\lambda)e^{-2u\lambda}$ and $(1+u\lambda)e^{-u\lambda}\le1$. For the second, $f'(\lambda)=2\lambda(1-\eta\lambda)^{2t-1}\{1-(t+1)\eta\lambda\}$, \eqref{eq:sgd-scalar-contraction} gives $|1-\eta\lambda|^{2t-1}\le e^{-ct\lambda}$, and $\{1+(t+1)\eta\lambda\}e^{-ct\lambda/2}\le C$. We continue with the first $f$. For the second, $t$ replaces $u$ throughout.

By~\eqref{eq:sgd-sandwich} and event~(b) of Lemma~\ref{lem:sgd-sketch}, $|\widehat\lambda_{n,j}-\lambda_j|\le\vartheta_n(\lambda_j+H^{-1})$, with $\vartheta_n\le\frac12$. If $\lambda_j\ge4\vartheta_n/H$, this is at most $\frac34\lambda_j$, so the mean value theorem gives
\[
|f(\widehat\lambda_{n,j})-f(\lambda_j)|\le C\vartheta_n(\lambda_j^2+H^{-1}\lambda_j)e^{-cu\lambda_j},
\]
and~\eqref{eq:sgd-trace-envelope} for $\Sigma$ with $p=2$ and $p=1$ bounds the sum of these terms by $C\vartheta_n\{k_s(u)+H^{-1}(1+u)^{-s}\}$. If $\lambda_j<4\vartheta_n/H$, then $\widehat\lambda_{n,j}\le C\vartheta_n/H$, and the first bound of~\eqref{eq:sgd-trace-envelope} for $A_n$ and for $\Sigma$ bounds the sum of $|f(\widehat\lambda_{n,j})|+|f(\lambda_j)|\le\widehat\lambda_{n,j}^2+\lambda_j^2$ over these indices by $C(\vartheta_n/H)^{1+s}\le C\vartheta_nH^{-(1+s)}$. Finally, $H^{-1}(1+u)^{-s}$ is at most $k_s(u)$ if $1+u\le H$, and at most $H^{-(1+s)}$ otherwise.
\end{proof}

\paragraph{Gradient descent at learning rates in $[1,\frac74]$.} Let
\[
\ell_\rho(H):=\begin{cases}H^{1-\rho},&\rho<1,\\\log H,&\rho=1,\\1,&\rho>1,\end{cases}
\]
be the order in~\eqref{eq:regularized-vector-scale} at the scale $H$ in place of $T$, so that $\langle b,(\Sigma+H^{-1}I)^{-1}b\rangle\le C\ell_\rho(H)$. As in Appendix~\ref{app:sgd-details}, $\varepsilon_{n,H,\infty}:=H^{-\rho}+n^{-1}H^{-s}$.

Let $m\to\infty$ with $d_m/n\to0$. We compare $\langle b,(I-\eta A_n)^{2m}b\rangle$ with $\langle b,(I-\eta\Sigma)^{2m}b\rangle$. We split off the largest eigenvalue of $A_n$ and of $\Sigma$ as in Appendix~\ref{app:sharp-growing}. By Lemma~\ref{lem:top-eigen-below-edge}, applied on $[1,\frac74]$, their contributions to these two quantities are $O(e^{-cm})$ uniformly over $\eta\in[1,\frac74]$, with probability tending to one. The rest of these two quantities are $2L^\perp_{n,m}(\eta)$ and $2L^\perp_{\infty,m}(\eta)$. By Lemma~\ref{lem:uniform-resolvent-expansion}, their difference is $2Z^\perp_{n,m}(\eta)$ plus terms of order at least two in $E_{n,m}$. By~\eqref{eq:lower-linear-random-supremum}, \eqref{eq:loss-kernel-variance} and~\eqref{eq:sharp-loss-kernel-scale}, whose right-hand side is $(m^{-1-\rho}\ell_\rho(m))^{1/2}$ in all three cases, $\sup_{1\le\eta\le2}|Z^\perp_{n,m}(\eta)|=O_{\mathbb P}((m^{-1-\rho}\ell_\rho(m)/n)^{1/2})$. By~\eqref{eq:second-order-crude-bound} and~\eqref{eq:regularized-remainder-scale}, the terms of order at least two are $O_{\mathbb P}(\ell_\rho(m)m^{-s}/n)$, uniformly over $\eta\in[1,2]$. Therefore, for every $\rho>0$,
\begin{equation}\label{eq:sgd-gd-comparison}
\sup_{1\le\eta\le\frac74}\bigl|\langle b,(I-\eta A_n)^{2m}b\rangle-\langle b,(I-\eta\Sigma)^{2m}b\rangle\bigr|=O_{\mathbb P}\Bigl(\Bigl(\frac{m^{-1-\rho}\ell_\rho(m)}n\Bigr)^{1/2}+\frac{\ell_\rho(m)m^{-s}}n+e^{-cm}\Bigr).
\end{equation}
If $\rho>1$, as $2^{\rho+1}c_0=c(\rho)$ and $2^{s+1}c_1=c(s)\|w^\star\|^2$, \eqref{eq:compute-loss-at-one-appendix} at width $n$ and horizon $m$ with $\delta=\frac14$ gives
\begin{equation}\label{eq:sgd-gd-expansion}
\sup_{1\le\eta\le\frac74}\Bigl|\langle b,(I-\eta A_n)^{2m}b\rangle-c(\rho)(\eta m)^{-\rho}-\frac{c(s)\|w^\star\|^2}n(\eta m)^{-s}\Bigr|=o_{\mathbb P}(\varepsilon_{n,m,\infty}).
\end{equation}

\paragraph{Gradient descent and gradient flow.} We show that a product of factors $1-\eta_t\lambda$ is close to an exponential when every learning rate is much smaller than $1/\lambda$, so that GD is close to gradient flow. Let $\lambda\ge0$, and let $\eta_t\ge0$ with $\eta_t\lambda\le\frac12$ for all $t$. Since $-\eta_t\lambda-\eta_t^2\lambda^2\le\log(1-\eta_t\lambda)\le-\eta_t\lambda$, $\lambda^2\sum_t\eta_t^2\le\frac12\lambda\sum_t\eta_t$ and $1-e^{-2\lambda^2\sum_t\eta_t^2}\le2\lambda^2\sum_t\eta_t^2$,
\begin{equation}\label{eq:sgd-product-exp}
\begin{gathered}
e^{-3\lambda\sum_t\eta_t}
\le e^{-2\lambda\sum_t\eta_t-2\lambda^2\sum_t\eta_t^2}
\le\prod_t(1-\eta_t\lambda)^2
\le e^{-2\lambda\sum_t\eta_t},\\
e^{-2\lambda\sum_t\eta_t}-\prod_t(1-\eta_t\lambda)^2
\le2\lambda^2\Bigl(\sum_t\eta_t^2\Bigr)e^{-2\lambda\sum_t\eta_t}.
\end{gathered}
\end{equation}
Fix $0<\eta_-\le\eta_+<2$, let $\eta\in[\eta_-,\eta_+]$, let $m\ge1$ be an integer, and let $\lambda$ be an eigenvalue of $A_n$. If $\eta\lambda\le\frac12$, then~\eqref{eq:sgd-product-exp} with $m$ learning rates equal to $\eta$ gives
\[
0\le e^{-2\eta m\lambda}-(1-\eta\lambda)^{2m}\le2m\eta^2\lambda^2e^{-2\eta m\lambda}\le\frac Cme^{-\eta_-m\lambda}.
\]
Otherwise, $\frac12<\eta\lambda\le\eta_+(1+n^{-1/4})$ on event~(a) of Lemma~\ref{lem:sgd-sketch}, so $|1-\eta\lambda|\le1-c$ and $e^{-2\eta m\lambda}\le e^{-m}$ for large $n$. Summing these bounds over the spectrum, we obtain, on event~(a), uniformly over $\eta\in[\eta_-,\eta_+]$ and integers $m\ge1$,
\begin{equation}\label{eq:sgd-flow-gd}
\bigl|\langle b,(I-\eta A_n)^{2m}b\rangle-\langle b,e^{-2\eta mA_n}b\rangle\bigr|\le\frac Cm\langle b,e^{-\eta_-mA_n}b\rangle+Ce^{-cm}.
\end{equation}
The same bound holds with $\Sigma$ in place of $A_n$. We also need a bound in the other direction, of gradient flow by GD at the learning rate one, where~\eqref{eq:sgd-gd-comparison} applies. For every $u\ge0$ and $\lambda\ge0$, $e^{-u\lambda}\le e^{-3\lambda\lfloor u/3\rfloor}\le(1-\lambda)^{2\lfloor u/3\rfloor}$ if $\lambda\le\frac12$, by~\eqref{eq:sgd-product-exp} with $\lfloor u/3\rfloor$ learning rates equal to one, while $e^{-u\lambda}\le e^{-u/2}$ if $\lambda>\frac12$. Hence for $u\ge0$ and $A\in\{A_n,\Sigma\}$,
\begin{equation}\label{eq:sgd-flow-bound}
\langle b,e^{-uA}b\rangle\le\langle b,(I-A)^{2\lfloor u/3\rfloor}b\rangle+e^{-u/2}\|b\|^2 .
\end{equation}

The estimates~\eqref{eq:sgd-gd-comparison} and~\eqref{eq:sgd-gd-expansion} are for GD at learning rates in $[1,\frac74]$. We now carry them over to gradient flow at times of order $H$ and, for $\rho>1$, to GD at any learning rate below $2$.

\begin{lemma}\label{lem:sgd-flow}
Let $H=H_n\to\infty$ with $d_H/n\to0$, and let $0<y_-\le y_+$. Uniformly over $y\in[y_-,y_+]$:
\begin{enumerate}[label=(\alph*),leftmargin=*,itemsep=0pt,topsep=0pt]
\item $\bigl|\langle b,e^{-2yHA_n}b\rangle-\langle b,e^{-2yH\Sigma}b\rangle\bigr|=O_{\mathbb P}\bigl(H^{-1-\rho}+(H^{-1-\rho}\ell_\rho(H)/n)^{1/2}+n^{-1}\ell_\rho(H)H^{-s}\bigr)$.
\item If $\rho>1$, then $\langle b,e^{-2yHA_n}b\rangle=c(\rho)(yH)^{-\rho}+\dfrac{c(s)\|w^\star\|^2}n(yH)^{-s}+o_{\mathbb P}(\varepsilon_{n,H,\infty})$.
\item If $\rho>1$, $y_+<2$ and $H$ is an integer, then (b) also holds with $(I-yA_n)^{2H}$ in place of $e^{-2yHA_n}$.
\end{enumerate}
\end{lemma}

\begin{proof}
We replace the flow at time $2yH$ by GD with learning rate in $[1,\frac74]$, where~\eqref{eq:sgd-gd-comparison} and~\eqref{eq:sgd-gd-expansion} apply. Cover $[y_-,y_+]$ by finitely many intervals $[y_0,\frac32y_0]$ and fix one. Let $m:=\lfloor y_0H\rfloor$, and let $\eta:=yH/m$ for $y$ in this interval, so that $yH=\eta m$ and $\eta\in[1,\frac74]$ for large $n$. Also $d_m/n\to0$, because $m\le y_+H$. Since $e^{-2yHA_n}=e^{-2\eta mA_n}$, \eqref{eq:sgd-flow-gd} with $\eta_-=1$ and $\eta_+=\frac74$ gives
\[
\bigl|\langle b,e^{-2yHA_n}b\rangle-\langle b,(I-\eta A_n)^{2m}b\rangle\bigr|\le\frac Cm\langle b,e^{-mA_n}b\rangle+Ce^{-cm},
\]
and the same holds for $\Sigma$. On the right-hand side, $\langle b,e^{-mA_n}b\rangle\le\langle b,(I-A_n)^{2\lfloor m/3\rfloor}b\rangle+e^{-m/2}\|b\|^2$ by~\eqref{eq:sgd-flow-bound}, and~\eqref{eq:sgd-gd-comparison} at $\eta=1$ and horizon $\lfloor m/3\rfloor$ compares the first term with $\langle b,(I-\Sigma)^{2\lfloor m/3\rfloor}b\rangle=\sum_{j\ge2}j^{-\beta}(1-j^{-\alpha})^{2\lfloor m/3\rfloor}$, which is $O(m^{-\rho})$ by Lemma~\ref{lem:Wu} with $u=\beta$. Since $m\asymp H$ and $(H^{-1-\rho}\ell_\rho(H)/n)^{1/2}\le H^{-\rho}+n^{-1}\ell_\rho(H)H^{-s}$, we obtain
\[
\langle b,e^{-mA_n}b\rangle+\langle b,e^{-m\Sigma}b\rangle=O_{\mathbb P}\bigl(H^{-\rho}+n^{-1}\ell_\rho(H)H^{-s}\bigr).
\]
Both flows may therefore be replaced by GD at the learning rate $\eta$ and horizon $m$, with an error of $O_{\mathbb P}(H^{-1})$ times this bound. Now (a) follows from~\eqref{eq:sgd-gd-comparison} at horizon $m$, and (b) from~\eqref{eq:sgd-gd-expansion} at horizon $m$, as $\eta m=yH$ and $\varepsilon_{n,m,\infty}\asymp\varepsilon_{n,H,\infty}$. For $\rho>1$, $\ell_\rho(H)=1$, so this error is $O_{\mathbb P}(H^{-1}\varepsilon_{n,H,\infty})$.

For (c), \eqref{eq:sgd-flow-gd} with $\eta_\pm=y_\pm$ and $m=H$ shows that $\langle b,(I-yA_n)^{2H}b\rangle$ differs from $\langle b,e^{-2yHA_n}b\rangle$ by at most $(C/H)\langle b,e^{-y_-HA_n}b\rangle+Ce^{-cH}$ uniformly over $y\in[y_-,y_+]$. By (b) on $[y_-/2,y_+]$, this is $O_{\mathbb P}(H^{-1}\varepsilon_{n,H,\infty})$, and (b) gives the expansion of $\langle b,e^{-2yHA_n}b\rangle$.
\end{proof}
When $H$ satisfies~\eqref{eq:sgd-window}, the width affects the gradient-flow loss only at lower order, and the next lemma gives its limit for every $\rho$. For $\rho>1$, the lemma also follows from Lemma~\ref{lem:sgd-flow}(b), whose second term is then of lower order.
\begin{lemma}\label{lem:sgd-window}
Let $H=H_n$ satisfy~\eqref{eq:sgd-window} with $H$ in place of $\eta_{0:T}$, and let $0<y_-\le y_+$. Then
\[
\sup_{y\in[y_-,y_+]}\bigl|H^\rho\langle b,e^{-2yHA_n}b\rangle-c(\rho) y^{-\rho}\bigr|\to0\qquad\text{in probability.}
\]
In particular, $\langle b,e^{-2yHA_n}b\rangle=O_{\mathbb P}(H^{-\rho})$ for every fixed $y>0$.
\end{lemma}

\begin{proof}
For $\Sigma$, $H^\rho\langle b,e^{-2yH\Sigma}b\rangle\to c(\rho)y^{-\rho}$ uniformly over $y\in[y_-,y_+]$ by~\eqref{eq:sgd-memory}, as $yH\ge y_-H\to\infty$.

For the sketch, $d_H\asymp H^{1/\alpha}$, so $d_H/n\to0$ by the assumption on $H$, and Lemma~\ref{lem:sgd-flow}(a) gives, uniformly over $y\in[y_-,y_+]$,
\[
H^\rho\bigl|\langle b,e^{-2yHA_n}b\rangle-\langle b,e^{-2yH\Sigma}b\rangle\bigr|=O_{\mathbb P}\Bigl(H^{-1}+\Bigl(\frac{H^{\rho-1}\ell_\rho(H)}n\Bigr)^{1/2}+\frac{H^{\rho-s}\ell_\rho(H)}n\Bigr).
\]
The second term on the right is at most the square root of the third, since $H^{\rho-1}\le H^{\rho-s}$. For $\rho<1$, $\rho=1$ and $\rho>1$, respectively, the third term is $H^{1/\alpha}/n$, $H^{1/\alpha}\log H/n$ and $H^{\rho-s}/n$, which tend to zero by the assumption on $H$. Together with the limit for $\Sigma$, this proves the lemma.
\end{proof}

For the decaying schedules of Appendix~\ref{app:sgd-schedule-proofs}, the next lemma states the second power law in~\eqref{eq:sgd-memory} with $A_n$ in place of $\Sigma$, and the analogue of Lemma~\ref{lem:sgd-window} for the derivative in the time variable.

\begin{lemma}\label{lem:sgd-filters}
Let $H=H_n\to\infty$ with $H/n^\alpha\to0$, and let $0<u_-\le u_+$.
\begin{enumerate}[label=(\alph*),leftmargin=*,itemsep=0pt,topsep=0pt]
\item We have
\[
\sup_{u\in[u_-,u_+]}\bigl|H^{1+s}\tr(A_n^2e^{-2uHA_n})-c(1+s)u^{-(1+s)}\bigr|\to0\qquad\text{in probability.}
\]
\item If $H$ satisfies the assumption of Lemma~\ref{lem:sgd-window}, then
\[
\sup_{u\in[u_-,u_+]}\Bigl|H^{\rho+1}\langle b,A_ne^{-2uHA_n}b\rangle-\frac12\rho c(\rho) u^{-\rho-1}\Bigr|\to0\qquad\text{in probability.}
\]
\end{enumerate}
\end{lemma}

\begin{proof}
For (a), as $uH\ge u_-H\to\infty$, \eqref{eq:sgd-memory} gives $H^{1+s}\tr(\Sigma^2e^{-2uH\Sigma})\to c(1+s)u^{-(1+s)}$ uniformly over $u\in[u_-,u_+]$. On the event $\mathcal A_n$ of Lemma~\ref{lem:sgd-sketch} at this $H$, Lemma~\ref{lem:sgd-trace-compare} with $uH$ in place of $u$ bounds $H^{1+s}$ times the difference between $\tr(A_n^2e^{-2uHA_n})$ and this trace by $C\vartheta_n(u_-^{-(1+s)}+1)$, which tends to zero.

For (b), we may assume $u_-<u_+$. The normalized difference
\[
H^\rho\langle b,e^{-2uHA_n}b\rangle-c(\rho)u^{-\rho}
\]
is analytic in $u$ on the set where $\operatorname{dist}(u,[u_-,u_+])<u_-/2$. There, $\Re u\ge u_-/2$, so $|c(\rho) u^{-\rho}|\le C$ and
\[
\bigl|H^\rho\langle b,e^{-2uHA_n}b\rangle\bigr|\le H^\rho\langle b,e^{-u_-HA_n}b\rangle .
\]
By Lemma~\ref{lem:sgd-window} at $H$, the right-hand side is $O_{\mathbb P}(1)$, and the normalized difference converges uniformly to zero on $[u_-,u_+]$ in probability. Hence~\eqref{eq:sgd-analytic} with $J=[u_-,u_+]$ gives
\[
\sup_{u\in[u_-,u_+]}\bigl|-2H^{\rho+1}\langle b,A_ne^{-2uHA_n}b\rangle+\rho c(\rho) u^{-\rho-1}\bigr|\to0
\]
in probability, which proves (b).
\end{proof}

\subsection{Volterra equation of the residual}\label{app:sgd-chaos}

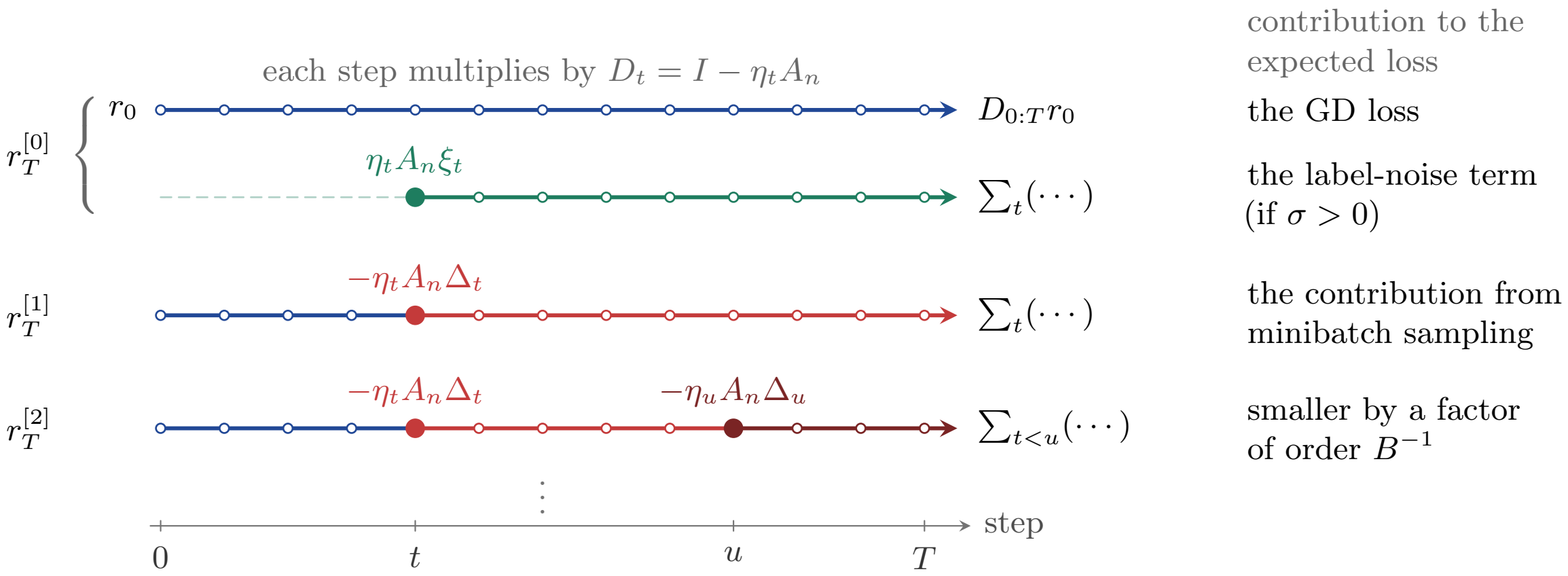
\begin{figure}[t]
\centering
\definecolor{ctrblue}{RGB}{33,72,150}
\definecolor{ctrred}{RGB}{196,58,58}
\definecolor{ctrgreen}{RGB}{30,125,95}
\colorlet{ctrdred}{ctrred!62!black}
\begin{tikzpicture}[x=1cm,y=1cm,>=stealth,line cap=round,font=\footnotesize]
\pgfmathsetmacro{\xs}{1.9}
\pgfmathsetmacro{\dx}{0.62}
\pgfmathsetmacro{\xt}{\xs+4*\dx}
\pgfmathsetmacro{\xu}{\xs+9*\dx}
\pgfmathsetmacro{\xe}{\xs+12*\dx}
\pgfmathsetmacro{\xr}{12.35}
\draw[ctrblue,line width=1.1pt,->] (\xs,3.55) -- (\xe+0.32,3.55);
\draw[ctrgreen!35,line width=0.5pt,densely dashed] (\xs,2.7) -- (\xt,2.7);
\draw[ctrgreen,line width=1.1pt,->] (\xt,2.7) -- (\xe+0.32,2.7);
\draw[ctrblue,line width=1.1pt] (\xs,1.55) -- (\xt,1.55);
\draw[ctrred,line width=1.1pt,->] (\xt,1.55) -- (\xe+0.32,1.55);
\draw[ctrblue,line width=1.1pt] (\xs,0.45) -- (\xt,0.45);
\draw[ctrred,line width=1.1pt] (\xt,0.45) -- (\xu,0.45);
\draw[ctrdred,line width=1.1pt,->] (\xu,0.45) -- (\xe+0.32,0.45);
\foreach \s in {0,...,12} \fill[white,draw=ctrblue,line width=0.5pt] ({\xs+\s*\dx},3.55) circle (1.3pt);
\foreach \s in {5,...,12} \fill[white,draw=ctrgreen,line width=0.5pt] ({\xs+\s*\dx},2.7) circle (1.3pt);
\foreach \s in {0,...,3} \fill[white,draw=ctrblue,line width=0.5pt] ({\xs+\s*\dx},1.55) circle (1.3pt);
\foreach \s in {5,...,12} \fill[white,draw=ctrred,line width=0.5pt] ({\xs+\s*\dx},1.55) circle (1.3pt);
\foreach \s in {0,...,3} \fill[white,draw=ctrblue,line width=0.5pt] ({\xs+\s*\dx},0.45) circle (1.3pt);
\foreach \s in {5,...,8} \fill[white,draw=ctrred,line width=0.5pt] ({\xs+\s*\dx},0.45) circle (1.3pt);
\foreach \s in {10,...,12} \fill[white,draw=ctrdred,line width=0.5pt] ({\xs+\s*\dx},0.45) circle (1.3pt);
\fill[ctrgreen] (\xt,2.7) circle (2.7pt);
\fill[ctrred] (\xt,1.55) circle (2.7pt);
\fill[ctrred] (\xt,0.45) circle (2.7pt);
\fill[ctrdred] (\xu,0.45) circle (2.7pt);
\node[anchor=south,black!60] at ({(\xs+\xe)/2},3.64) {each step multiplies by $D_t=I-\eta_tA_n$};
\node[anchor=south,ctrgreen] at (\xt,2.78) {$\eta_tA_n\xi_t$};
\node[anchor=south,ctrred] at (\xt,1.63) {$-\eta_tA_n\Delta_t$};
\node[anchor=south,ctrred] at (\xt,0.53) {$-\eta_tA_n\Delta_t$};
\node[anchor=south,ctrdred] at (\xu,0.53) {$-\eta_uA_n\Delta_u$};
\node[anchor=east] at (\xs-0.08,3.55) {$r_0$};
\node[anchor=west] at (\xe+0.38,3.55) {$D_{0:T}r_0$};
\node[anchor=west] at (\xe+0.38,2.7) {$\sum_t(\cdots)$};
\node[anchor=west] at (\xe+0.38,1.55) {$\sum_t(\cdots)$};
\node[anchor=west] at (\xe+0.38,0.45) {$\sum_{t<u}(\cdots)$};
\node[black!55] at ({(\xs+\xe)/2},-0.12) {$\vdots$};
\node[black!60] at (1.18,3.125) {$\left\{\rule{0pt}{0.68cm}\right.$};
\node[anchor=east] at (0.98,3.125) {$r_T^{[0]}$};
\node[anchor=east] at (0.98,1.55) {$r_T^{[1]}$};
\node[anchor=east] at (0.98,0.45) {$r_T^{[2]}$};
\draw[black!55,line width=0.4pt,->] (\xs-0.1,-0.5) -- (\xe+0.45,-0.5) node[anchor=west,black!70] {step};
\foreach \x/\l in {\xs/0,\xt/t,\xu/u,\xe/T}{
  \draw[black!55,line width=0.4pt] (\x,-0.45) -- (\x,-0.55);
  \node[anchor=north,black!80] at (\x,-0.57) {$\l$};}
\node[anchor=west,black!60,text width=3.6cm,align=left] at (\xr,4.2) {contribution to the\\expected loss};
\node[anchor=west] at (\xr,3.55) {the GD loss};
\node[anchor=west,text width=3.6cm,align=left] at (\xr,2.7) {the label-noise term\\(if $\sigma>0$)};
\node[anchor=west,text width=3.6cm,align=left] at (\xr,1.55) {the contribution from\\minibatch sampling};
\node[anchor=west,text width=3.6cm,align=left] at (\xr,0.45) {smaller by a factor\\of order $B^{-1}$};
\end{tikzpicture}
\caption{The expansion~\eqref{eq:sgd-chaos-definition} of the residual. Each path runs from step $0$ to step $T$. Along a path, every step multiplies by $D_t=I-\eta_tA_n$, except that a step at a red dot multiplies by $-\eta_tA_n\Delta_t$. At a green dot, the step adds the label noise $\eta_tA_n\xi_t$.  }
\label{fig:sgd-expansion}
\end{figure}

 To study the fluctuation of a single run, we show below that the residual itself satisfies a Volterra equation with random weights. We expand the residual according to the number of factors $\Delta_t=\hat G_t-I$ (Figure~\ref{fig:sgd-expansion}), show that terms with different numbers of factors are orthogonal, and bound the second moments of these terms.  

\paragraph{Complex learning rates.} As the loss of a single run is a polynomial in the learning rate, \eqref{eq:sgd-subharmonic}--\eqref{eq:sgd-analytic} turn moment bounds at complex learning rates in a neighborhood of a real interval into bounds that are uniform over the interval and bounds on derivatives. For complex vectors $a,a'$, we write $\langle a,a'\rangle:=\sum_ja_ja'_j$   without complex conjugation. This agrees with the inner product on real vectors and satisfies $|\langle a,a'\rangle|\le\|a\|\|a'\|$.  

\paragraph{Gaussian moment bounds.} Let $v,a$ be deterministic complex vectors and $M$ a matrix. By~\eqref{eq:sgd-isserlis} applied to $v\bar v^{\top}$ and by $\|M\bar v\|\le\|M\|_F\|v\|$,
\begin{equation}\label{eq:sgd-noise-moments}
\E\|M\Delta_tv\|^2=\frac{\|M\bar v\|^2+\|v\|^2\|M\|_F^2}{B}\le\frac2B\|v\|^2\|M\|_F^2,\qquad\E|\langle a,\Delta_tv\rangle|^2\le\frac2B\|a\|^2\|v\|^2.
\end{equation}
The second bound is the first with $M=a^\top$.

Let $Y$ be a random vector in a finite-dimensional complex inner-product space whose coordinates are polynomials of degree at most $2k$ in independent standard Gaussian variables. Applying hypercontractivity of the Ornstein--Uhlenbeck semigroup~\cite[Chapter~5]{janson1997gaussian} to the real and imaginary parts of the coordinates and using Minkowski's inequality gives
\begin{equation}\label{eq:sgd-hyper}
\E\|Y\|^4\le9^{2k}\bigl(\E\|Y\|^2\bigr)^2.
\end{equation}
See also~\cite{wen2025gaussian} for related uses of Gaussian hypercontractivity in polynomial Gaussian models.
Now let $X_1,\dots,X_N$ be independent centered random vectors whose coordinates are polynomials of degree at most two in Gaussian variables. Let $\Gamma_i$ be the Hermitian covariance of $X_i$, and let $\Gamma:=\sum_i\Gamma_i$. We bound the fluctuation of $Z:=\sum_{i,j}\langle X_i,X_j\rangle$. The terms with $i\ne j$ form a centered sum, and two such terms are uncorrelated unless they share both indices. As $\langle X_i,X_j\rangle=\langle X_j,X_i\rangle$ and $\E|\langle X_i,X_j\rangle|^2=\tr(\Gamma_i\Gamma_j^\top)\ge0$, the sum of the terms with $i\ne j$ has second moment $2\sum_{i\ne j}\tr(\Gamma_i\Gamma_j^\top)\le2\tr(\Gamma\Gamma^\top)\le2\|\Gamma\|_F^2$. The terms with $i=j$ are independent, and~\eqref{eq:sgd-hyper} gives $\E\|X_i\|^4\le C(\tr\Gamma_i)^2$. Therefore
\begin{equation}\label{eq:sgd-quadratic-fluctuation}
\E|Z-\E Z|^2\le C\left\{\|\Gamma\|_F^2+\sum_i(\tr\Gamma_i)^2\right\},
\end{equation}
where $C$ is an absolute constant.

\paragraph{The expansion.} Fix the sketch, a deterministic vector $r_0\in\cH_n$ and complex learning rates $(\eta_t)$. Let
\begin{equation}\label{eq:sgd-propagators}
D_t:=D(\eta_t)=I-\eta_tA_n,\qquad D_{t:r}:=D_{r-1}\cdots D_t\quad(t<r),\qquad D_{t:t}:=I ,
\end{equation}
and
\[
r_{t+1}=(D_t-\eta_tA_n\Delta_t)\,r_t+\eta_tA_n\xi_t .
\]
For real learning rates and $r_0=-b$, this is~\eqref{eq:sgd-residual}. Unrolling this recursion gives
\begin{equation}\label{eq:sgd-residual-volterra}
r_t=D_{0:t}r_0+\sum_{u<t}\eta_uD_{u+1:t}A_n\xi_u-\sum_{u<t}\eta_uD_{u+1:t}A_n\Delta_u\,r_u\qquad(t\ge0).
\end{equation}
The first two terms are the GD residual plus the accumulated label noise. The last sum contains the noise from minibatch sampling injected at the earlier steps. This noise is linear in the residuals   $r_t$  at the earlier steps, with the random matrices $-\eta_uD_{u+1:t}A_n\Delta_u$ as weights. This is  thus a vector-valued Volterra equation \cite[Section~1.1]{brunner2017volterra}. 

We expand the solution of~\eqref{eq:sgd-residual-volterra} by substituting this equation repeatedly into its own sum. Each substitution adds one factor $-\eta_uA_n\Delta_u$ at an earlier step. We split $r_t$ by the number of these factors through the recursions
\begin{equation}\label{eq:sgd-chaos-definition}
r^{[0]}_{t+1}:=D_tr^{[0]}_t+\eta_tA_n\xi_t,\qquad r^{[k]}_{t+1}:=D_tr^{[k]}_t-\eta_tA_n\Delta_tr^{[k-1]}_t\quad(k\ge1),
\end{equation}
with $r^{[0]}_0:=r_0$ and $r^{[k]}_0:=0$ for $k\ge1$. Summing over $k$ recovers the recursion for $r_t$. Hence $r_t=\sum_{k\ge0}r^{[k]}_t$, a finite sum, as $r^{[k]}_t=0$ for $k>t$. The term $r^{[0]}_t$ is the sum of the first two terms of~\eqref{eq:sgd-residual-volterra}, and unrolling the recursion for $r^{[k]}$ gives
\begin{equation}\label{eq:sgd-chaos-recursion}
r^{[k]}_t=-\sum_{u<t}\eta_uD_{u+1:t}A_n\Delta_u\,r^{[k-1]}_u\qquad(k\ge1).
\end{equation}
So $r^{[k]}_t$ is the last term of~\eqref{eq:sgd-residual-volterra} with $r^{[k-1]}_u$ in place of $r_u$. The expansion $r_t=\sum_{k\ge0}r^{[k]}_t$ is essentially the Neumann series of~\eqref{eq:sgd-residual-volterra}~\cite[Section~1.2]{brunner2017volterra}.
 
\begin{lemma}\label{lem:sgd-orthogonal}
In this setting, let $e_k(t):=\E_W\|r^{[k]}_t\|^2$.
\begin{enumerate}[label=(\alph*),leftmargin=*,itemsep=0pt,topsep=0pt]
\item For $k\ne k'$ and $t\ge0$,
\[
\E_W\langle\overline{r^{[k]}_t},r^{[k']}_t\rangle=0,\qquad\E_W\langle r^{[k]}_t,r^{[k']}_t\rangle=0 .
\]
In particular, $\E_W\|r_t\|^2=\sum_{k\ge0}e_k(t)$.
\item For $k\ge1$,
\begin{equation}\label{eq:sgd-chaos-energy}
\begin{aligned}
e_k(t)&=\sum_{u<t}|\eta_u|^2\,\E_W\bigl\|D_{u+1:t}A_n\Delta_ur^{[k-1]}_u\bigr\|^2\\
&\le\frac2B\sum_{u<t}|\eta_u|^2\tr\bigl(A_n^2|D_{u+1:t}|^2\bigr)\,e_{k-1}(u).
\end{aligned}
\end{equation}
\item If $\sigma=0$, the coordinates of $r^{[k]}_t$ are polynomials of degree at most $2k$ in the Gaussian variables $g_{u,i}$, $u<t$.
\end{enumerate}
\end{lemma}

\begin{proof}
For (a), expand the recursion. Every term of $r^{[k]}_t$ contains exactly $k$ factors $-\eta_uA_n\Delta_u$, and its other matrix factors are deterministic. These factors act either on $r_0$ or on the label noise $\eta_{t'}A_n\xi_{t'}$ of some step $t'$, and in the latter case every factor $\Delta_u$ has $u>t'$. Fix $k>k'$, and take one term from $r^{[k]}_t$ and one from $r^{[k']}_t$. The first has more factors $\Delta$ than the second, so there is a step $u$ at which the first has a factor $\Delta_u$ and the second does not. Condition on all batches except the $u$th. The first term is then linear in $\Delta_u$ and contains no $\xi_u$, while the second contains no $\Delta_u$ and is fixed or linear in $\xi_u$, as it may begin with $\eta_uA_n\xi_u$. As $\E\Delta_u=0$ and $\E[\Delta_u\otimes\xi_u]=0$, both expressions in (a) with the two terms in place of $r^{[k]}_t$ and $r^{[k']}_t$ have conditional mean zero. Summing over the expanded terms proves the two identities. Expanding $\|r_t\|^2=\langle\overline{r_t},r_t\rangle$ over $k$ and $k'$ and using the first one gives the last claim.

For (b), the summand of~\eqref{eq:sgd-chaos-recursion} with index $u$ contains $\Delta_u$ once and no later batch, and $r^{[k-1]}_u$ does not depend on batch $u$. Hence the summands with different $u$ are orthogonal, which proves the equality in~\eqref{eq:sgd-chaos-energy}. Given the batches before step $u$, \eqref{eq:sgd-noise-moments} with $M=D_{u+1:t}A_n$ and $v=r^{[k-1]}_u$, and $\|M\|_F^2=\tr(A_n^2|D_{u+1:t}|^2)$, give the inequality after taking expectations.

For (c), let $\sigma=0$. Then $r^{[0]}_t=D_{0:t}r_0$ is deterministic. By~\eqref{eq:sgd-chaos-definition}, $r^{[k]}_{t+1}$ is obtained from $r^{[k]}_t$ by the deterministic matrix $D_t$ and from $r^{[k-1]}_t$ by the factor $-\eta_tA_n\Delta_t$, which has degree two in the samples of step $t$. Induction on $t$ gives the degrees.
\end{proof}

\paragraph{Kernel bounds.} In~\eqref{eq:sgd-chaos-energy}, the weight of step $u$ in $e_k(t)$ is $|\eta_u|^2\tr(A_n^2|D_{u+1:t}|^2)$. We bound it by a constant times the kernel $\mathcal K(t,u)$ below, which depends on a choice of real learning rates. The proof of Lemma~\ref{lem:sgd-moments} in Appendix~\ref{app:sgd-main-proof} uses the unit learning rates $\eta_t\equiv1$, and Appendix~\ref{app:sgd-small} uses the learning rates $\eta_t(1)$. For real learning rates $(\eta_t)_{t<T}$ with $\eta_t\ge0$, let $\nu:=\max_{t<T}\eta_t$ and
\[
\mathcal K(r,t):=\eta_t^2\,k_s(\eta_{t+1:r})\qquad(0\le t<r\le T).
\]
The kernel $\mathcal K$ acts on nonnegative sequences by $(\mathcal Ke)(r):=\sum_{t<r}\mathcal K(r,t)e(t)$, and $\mathcal K^m$ is the kernel of the $m$-fold composition. The next lemma bounds the row sums of $\mathcal K$ and of its powers, which then control the terms with several factors $\Delta_t$.

\begin{lemma}\label{lem:sgd-clock}
Suppose that $\nu\le1$.
\begin{enumerate}[label=(\alph*),leftmargin=*,itemsep=0pt,topsep=0pt]
\item For every nonincreasing $\phi\ge0$ on $[0,\infty)$ and $0\le t_0\le r\le T$,
\[
\int_0^{\eta_{t_0:r}}\phi\le\sum_{t_0\le t<r}\eta_t\,\phi(\eta_{t+1:r})\le\nu\,\phi(0)+\int_0^{\eta_{t_0:r}}\phi .
\]
The same bounds hold for the forward sum $\sum_{t_0\le t<r}\eta_t\,\phi(\eta_{t_0:t})$.
\item $\sum_{t<r}\mathcal K(r,t)\le C\nu$ for every $r\le T$.
\item There is a constant $C_1$, depending only on $\alpha$, such that for all $0\le t<r\le T$,
\[
\sum_{t<t'<r}\mathcal K(r,t')\,\mathcal K(t',t)\le C_1\nu\,\mathcal K(r,t).
\]
Consequently, $\mathcal K^m\le(C_1\nu)^{m-1}\mathcal K$ entrywise for $m\ge1$.
\end{enumerate}
\end{lemma}

\begin{proof}
For (a), we compare the sum with the integral. The intervals $[\eta_{t+1:r},\eta_{t:r}]$, $t_0\le t<r$, have lengths $\eta_t\le\nu$ and partition $[0,\eta_{t_0:r}]$, and for $u$ in the interval of $t$, $\phi(u)\le\phi(\eta_{t+1:r})\le\phi(\max\{u-\nu,0\})$ because $\phi$ is nonincreasing. Integrating over $u$ gives the two bounds. For the forward sum, we use the intervals $[\eta_{t_0:t},\eta_{t_0:t+1}]$ instead.

For (b), we apply (a) with $\phi=k_s$. As $\eta_t\le\nu\le1$, $k_s(0)=1$ and $\int_0^\infty k_s=1/s$,
\[
\sum_{t<r}\mathcal K(r,t)\le\nu\sum_{t<r}\eta_tk_s(\eta_{t+1:r})\le\nu(\nu+1/s)\le(1+1/s)\nu .
\]

For (c), let $y,y'\ge0$. If $y\ge y'$, then $1+y\ge\frac12(1+y+y')$, so $k_s(y)\le2^{1+s}k_s(y+y')$. By symmetry,
\[
k_s(y)k_s(y')\le2^{1+s}k_s(y+y')\{k_s(y)+k_s(y')\}.
\]
For $t<t'<r$, take $y=\eta_{t+1:t'}$ and $y'=\eta_{t'+1:r}$, so that $y+y'=\eta_{t+1:r}-\eta_{t'}$. Here $\eta_{t'}\le1$ and $\eta_{t'}\le\eta_{t+1:r}$, so $1+\eta_{t+1:r}\ge2\eta_{t'}$, and hence $1+y+y'\ge\frac12(1+\eta_{t+1:r})$ and $k_s(y+y')\le2^{1+s}k_s(\eta_{t+1:r})$. Since $\mathcal K(r,t')\mathcal K(t',t)=\eta_t^2\eta_{t'}^2k_s(y)k_s(y')$,
\[
\sum_{t<t'<r}\mathcal K(r,t')\mathcal K(t',t)\le4^{1+s}\eta_t^2k_s(\eta_{t+1:r})\sum_{t<t'<r}\eta_{t'}^2\bigl\{k_s(\eta_{t+1:t'})+k_s(\eta_{t'+1:r})\bigr\}.
\]
By $\eta_{t'}^2\le\nu\eta_{t'}$ and (a) with $\phi=k_s$, applied to the forward and to the backward sum, the last sum is at most $2\nu(\nu+1/s)\le2(1+1/s)\nu$. This proves the first claim. The second follows by induction on $m$, as $\mathcal K^m(r,t)=\sum_{t<t'<r}\mathcal K^{m-1}(r,t')\mathcal K(t',t)$.
\end{proof}

\subsection{Noiseless SGD: proof of Theorem~\ref{thm:sgd-three-errors}}\label{app:sgd-main-proof}

Without label noise, the expected loss is the GD loss plus the contributions of the terms with at least one factor $\Delta_t$ (Lemma~\ref{lem:sgd-orthogonal}). The term with one factor gives the contribution from minibatch sampling. The noise injected at step $t$ is proportional to the GD loss at step $t$. The GD losses are summable, so most of this noise is injected early and then damped by the remaining steps. Lemma~\ref{lem:sgd-moments} below shows that the terms with at least two factors are smaller by a factor $B^{-1}$ and bounds the fluctuation of a single run. In this subsection, Lemma~\ref{lem:sgd-sketch} is used with $H=T$.

\paragraph{Summability of the GD losses.} For integers $t\ge0$, let
\[
\Omega(t):=\sup_{z\in U_2}\|D(z)^tb\|^2
\]
be the largest squared norm of the GD residual after $t$ steps at the learning rates in $U_2$. On $\mathcal A_n$, the eigenvalues of $A_n$ lie in $[0,\lambda_+]$, so $|D(z)|^2\preceq e^{-cA_n}\preceq I$ for $z\in U_2$ by~\eqref{eq:sgd-scalar-contraction}. Hence $\Omega$ is nonincreasing and
\[
\Omega(t)\le\langle b,e^{-ctA_n}b\rangle .
\]
The next lemma shows that for $\rho>1$ the sum of $\Omega(t)$ over the steps is bounded and comes mainly from the first steps, and that $\Omega(\lfloor T/4\rfloor)$ is already of the order of the GD loss scale $\varepsilon_{n,T,\infty}$. 

\begin{lemma}\label{lem:sgd-accumulated}
Let $\rho>1$, and let $T\to\infty$ with $T/n^\alpha\to0$.
\begin{enumerate}[label=(\alph*),leftmargin=*,itemsep=0pt,topsep=0pt]
\item On $\mathcal A_n$, $\sum_{t=0}^T\Omega(t)\le C$.
\item For every $\epsilon>0$,
\[
\lim_{h\to\infty}\limsup_{n\to\infty}\mathbb P\Bigl\{\sum_{t=h}^T\Omega(t)>\epsilon\Bigr\}=0.
\]
\item $\Omega(\lfloor T/4\rfloor)=O_{\mathbb P}(\varepsilon_{n,T,\infty})$.
\end{enumerate}
\end{lemma}

\begin{proof}
For $0\le\lambda\le\lambda_+$ and $h\ge0$,
\[
\sum_{t=h}^Te^{-ct\lambda}\le e^{-ch\lambda}\min\Bigl\{T+1,\frac1{1-e^{-c\lambda}}\Bigr\}\le\frac{Ce^{-ch\lambda}}{\lambda+T^{-1}},
\]
so the bound $\Omega(t)\le\langle b,e^{-ctA_n}b\rangle$ gives
\[
\sum_{t=h}^T\Omega(t)\le C\bigl\langle b,(A_n+T^{-1}I)^{-1}e^{-chA_n}b\bigr\rangle .
\]
For (a), take $h=0$. By~\eqref{eq:sgd-sandwich} with $\|E_{n,T}\|_{\op}\le\frac12$ and as $\rho>1$,
\[
\langle b,(A_n+T^{-1}I)^{-1}b\rangle\le2\langle b,(\Sigma+T^{-1}I)^{-1}b\rangle\le2\sum_jb_j^2/\lambda_j=2\|w^\star\|^2 .
\]

For (b), we show that for each fixed $h$,
\[
\bigl\langle b,(A_n+T^{-1}I)^{-1}e^{-chA_n}b\bigr\rangle\to\sum_j\frac{b_j^2}{\lambda_j}e^{-ch\lambda_j}\qquad\text{in probability}.
\]
The right-hand side tends to zero as $h\to\infty$, because $\sum_jb_j^2/\lambda_j<\infty$, so (b) follows. First, $A_n+T^{-1}I=(\Sigma+T^{-1}I)^{1/2}(I+E_{n,T})(\Sigma+T^{-1}I)^{1/2}$, and $\|E_{n,T}\|_{\op}\le\vartheta_n\to0$ on $\mathcal A_n$. So $\langle b,(A_n+T^{-1}I)^{-1}b\rangle$ lies between $(1\pm\vartheta_n)^{-1}\langle b,(\Sigma+T^{-1}I)^{-1}b\rangle$, and $\langle b,(\Sigma+T^{-1}I)^{-1}b\rangle\to\sum_jb_j^2/\lambda_j$ by dominated convergence. Hence $\langle b,(A_n+T^{-1}I)^{-1}b\rangle\to\sum_jb_j^2/\lambda_j$ in probability. Next, $(A_n+T^{-1}I)^{-1}A_n=I-T^{-1}(A_n+T^{-1}I)^{-1}$, and integrating the derivative of $u\mapsto(A_n+T^{-1}I)^{-1}e^{-uA_n}$ over $[0,ch]$ gives
\[
(A_n+T^{-1}I)^{-1}e^{-chA_n}=(A_n+T^{-1}I)^{-1}-\int_0^{ch}e^{-uA_n}\,du+T^{-1}\int_0^{ch}(A_n+T^{-1}I)^{-1}e^{-uA_n}\,du .
\]
The last term contributes at most $(ch/T)\langle b,(A_n+T^{-1}I)^{-1}b\rangle=o_{\mathbb P}(1)$. On $\mathcal A_n$, $\|A_n-\Sigma\|_{\op}\le n^{-1/4}$, and $\|e^{-uA_n}-e^{-u\Sigma}\|_{\op}\le u\|A_n-\Sigma\|_{\op}$, as $e^{-uA_n}-e^{-u\Sigma}=-\int_0^ue^{-(u-v)A_n}(A_n-\Sigma)e^{-v\Sigma}\,dv$ and both exponentials in the integrand have operator norm at most one. So the middle term contributes
\[
-\int_0^{ch}\langle b,e^{-u\Sigma}b\rangle\,du+o(1)=-\sum_j\frac{b_j^2}{\lambda_j}\bigl(1-e^{-ch\lambda_j}\bigr)+o(1).
\]
Adding the three contributions proves the claim.

For (c), $\Omega(\lfloor T/4\rfloor)\le\langle b,e^{-cTA_n}b\rangle$ for large $T$. By~\eqref{eq:sgd-flow-bound} with $u=cT$,
\[
\langle b,e^{-cTA_n}b\rangle\le\langle b,(I-A_n)^{2\lfloor cT/3\rfloor}b\rangle+e^{-cT/2}\|b\|^2,
\]
and~\eqref{eq:sgd-gd-expansion} at $\eta=1$ and horizon $\lfloor cT/3\rfloor$ bounds the first term by $O_{\mathbb P}(\varepsilon_{n,\lfloor cT/3\rfloor,\infty})=O_{\mathbb P}(\varepsilon_{n,T,\infty})$.
\end{proof}

\paragraph{Moment bounds for noiseless SGD.} For the rest of this subsection, as for Theorem~\ref{thm:sgd-three-errors}, $\rho>1$, $\sigma=0$, $r_0=-b$ and the learning rate is a constant complex number $z$, so that $D_{t:r}=D(z)^{r-t}$. We write $r_T(z)$ for the residual, and $\varepsilon_{n,T,B}=\varepsilon_{n,T,\infty}+B^{-1}T^{-(1+s)}$ is the SGD loss scale of Theorem~\ref{thm:sgd-three-errors}.
For $K>0$, let
\[
\mathcal A_n(K):=\mathcal A_n\cap\{\Omega(\lfloor T/4\rfloor)\le K\varepsilon_{n,T,\infty}\}.
\]
By Lemma~\ref{lem:sgd-sketch} and Lemma~\ref{lem:sgd-accumulated}(c), for every $\epsilon>0$ there is $K$ with $\liminf_n\mathbb P\{\mathcal A_n(K)\}\ge1-\epsilon$. Constants $C_K$ may also depend on $K$. At a complex learning rate, we define the loss by
\[
L^{\rm SGD}_{n,T}(z):=\tfrac12\langle r_T(z),r_T(z)\rangle ,
\]
with $\langle\cdot,\cdot\rangle$ as in Appendix~\ref{app:sgd-chaos}. It is a polynomial in $z$ and agrees with the loss for real $z$.

\begin{lemma}\label{lem:sgd-moments}
Let $T\to\infty$ with $T/n^\alpha\to0$. There is $B_*>0$, depending only on $\alpha$, $\beta$, $\mathcal E$ and $\lambda_+$, such that for every $K>0$, all $B\ge B_*$ and all $z\in U_2$, on $\mathcal A_n(K)$,
\begin{gather}
\begin{aligned}
\sum_{k\ge1}e_k(T)&\le\frac{C_K}B\{T^{-(1+s)}+\varepsilon_{n,T,\infty}\},\qquad
\sum_{k\ge2}e_k(T)\le\frac{C_K}{B^2}\{T^{-(1+s)}+\varepsilon_{n,T,\infty}\},\\
\E_W\|r_T(z)\|^2&\le C_K\varepsilon_{n,T,B},
\end{aligned}\label{eq:sgd-moment-bound}\\
\E_W\bigl|L^{\rm SGD}_{n,T}(z)-\E_WL^{\rm SGD}_{n,T}(z)\bigr|^2\le C_K\,\varepsilon_{n,T,B}^2\bigl(B^{-1}+T^{-1/\alpha}\bigr).\label{eq:sgd-variance-bound}
\end{gather}
\end{lemma}

\begin{proof}
Step~1 bounds the second moments $e_k$ by iterating~\eqref{eq:sgd-chaos-energy} with the kernel of Lemma~\ref{lem:sgd-clock}. For the fluctuation of the loss, we split $r_T$ into its terms with zero, one and at least two factors $\Delta_t$. This gives five centered terms, which Steps~2--4 bound.

\medskip
\noindent\textbf{Step 1: The second moments.} Let $\mathcal K$ be the kernel of Lemma~\ref{lem:sgd-clock} for the unit learning rates $\eta_t\equiv1$, for which $\nu=1$, $\eta_{t+1:r}=r-1-t$ and $\mathcal K(r,t)=k_s(r-1-t)$. By~\eqref{eq:sgd-trace-envelope} and as $|z|$ is bounded on $U_2$, there is $C_2$, depending only on $\alpha$, $\beta$, $\mathcal E$ and $\lambda_+$, such that $2|z|^2\tr(A_n^2|D(z)|^{2j})\le C_2k_s(j)$ for all $j\ge0$. So~\eqref{eq:sgd-chaos-energy} gives $e_k\le(C_2/B)\mathcal Ke_{k-1}$ for $k\ge1$. Induction and Lemma~\ref{lem:sgd-clock}(c) then give
\begin{equation}\label{eq:sgd-convolution}
e_k\le\Bigl(\frac{C_2}B\Bigr)^k\mathcal K^ke_0\le\frac1{C_1}\Bigl(\frac{C_1C_2}B\Bigr)^k\mathcal Ke_0\qquad(k\ge1).
\end{equation}
We choose $B_*$ with $3(C_1C_2/B_*)^{1/2}\le\frac12$, so that $C_1C_2/B\le\frac12$ for $B\ge B_*$. The factor $3$ comes from~\eqref{eq:sgd-hyper} in Step~4.

Without label noise, $e_0(t)=\|D(z)^tb\|^2\le\Omega(t)$. Then~\eqref{eq:sgd-convolution} bounds each $e_k(T)$ with $k\ge1$ by a multiple of $(\mathcal K\Omega)(T)=\sum_{t<T}k_s(T-1-t)\Omega(t)$. We split this sum at $T/2$. The terms with $t<T/2$ have $k_s(T-1-t)\le CT^{-(1+s)}$, and $\sum_{t\le T}\Omega(t)\le C$ by Lemma~\ref{lem:sgd-accumulated}(a). The terms with $t\ge T/2$ have $\Omega(t)\le\Omega(\lfloor T/4\rfloor)\le K\varepsilon_{n,T,\infty}$, and $\sum_{j\ge0}k_s(j)\le C$. Hence
\[
(\mathcal K\Omega)(T)\le C_K\{T^{-(1+s)}+\varepsilon_{n,T,\infty}\}.
\]
Summing~\eqref{eq:sgd-convolution} over $k\ge1$ and over $k\ge2$ gives the first two bounds in~\eqref{eq:sgd-moment-bound}. By Lemma~\ref{lem:sgd-orthogonal}(a), $\E_W\|r_T\|^2=\sum_{k\ge0}e_k(T)$, and $e_0(T)\le\Omega(\lfloor T/4\rfloor)\le K\varepsilon_{n,T,\infty}$. The third bound follows, since $B^{-1}T^{-(1+s)}\le\varepsilon_{n,T,B}$.

\medskip
\noindent\textbf{Step 2: Split the fluctuation of the loss.} Write $r_T=r_T^{[0]}+r_T^{[1]}+r_T^{[\ge2]}$, where
$r_T^{[\ge2]}:=\sum_{k\ge2}r^{[k]}_T$. The vector $r_T^{[0]}=-D(z)^Tb$ is deterministic, and by Lemma~\ref{lem:sgd-orthogonal}(a), the three cross terms have mean zero. Hence
\begin{multline*}
2\{L^{\rm SGD}_{n,T}(z)-\E_WL^{\rm SGD}_{n,T}(z)\}
=2\langle r_T^{[0]},r_T^{[1]}\rangle
+\bigl\{\langle r_T^{[1]},r_T^{[1]}\rangle
-\E_W\langle r_T^{[1]},r_T^{[1]}\rangle\bigr\}\\
+2\langle r_T^{[0]},r_T^{[\ge2]}\rangle
+2\langle r_T^{[1]},r_T^{[\ge2]}\rangle
+\bigl\{\langle r_T^{[\ge2]},r_T^{[\ge2]}\rangle
-\E_W\langle r_T^{[\ge2]},r_T^{[\ge2]}\rangle\bigr\}.
\end{multline*}
We call the first term the linear term, the second the quadratic term, and the last three the terms of higher order. It suffices to bound the second moment of each of the five terms by $C_K\varepsilon_{n,T,B}^2(B^{-1}+T^{-1/\alpha})$. We use repeatedly that as $1+s+1/\alpha=2$,
\[
B^{-1}T^{-2}=B^{-1}T^{-(1+s)}T^{-1/\alpha}\le\varepsilon_{n,T,B}T^{-1/\alpha}.
\]

For the linear term, \eqref{eq:sgd-chaos-recursion} with $k=1$ writes $r_T^{[1]}$ as a sum of independent centered batch terms,
\[
r_T^{[1]}=-z\sum_{t<T}D(z)^{T-1-t}A_n\Delta_t r_t^{[0]}.
\]
By~\eqref{eq:sgd-scalar-contraction},
\[
\|D(z)^{T-1-t}A_n\|_{\op}^2\le\sup_{0\le\lambda\le\lambda_+}\lambda^2e^{-c\lambda(T-1-t)}\le C(T-t)^{-2}.
\]
The corresponding summands of $\langle r_T^{[0]},r_T^{[1]}\rangle$ are uncorrelated, so the second bound in~\eqref{eq:sgd-noise-moments} and $\|r^{[0]}_t\|^2\le\Omega(t)$ give
\[
\E_W|\langle r_T^{[0]},r_T^{[1]}\rangle|^2
=|z|^2\sum_{t<T}\E_W\bigl|\langle A_nD(z)^{T-1-t}
r_T^{[0]},\Delta_tr^{[0]}_t\rangle\bigr|^2
\le\frac CB\|r_T^{[0]}\|^2\sum_{t<T}(T-t)^{-2}\Omega(t).
\]
Splitting the last sum at $T/2$ as in Step~1 and using $\|r_T^{[0]}\|^2\le K\varepsilon_{n,T,\infty}$ gives
\[
\E_W|\langle r_T^{[0]},r_T^{[1]}\rangle|^2
\le\frac{C_K}B\varepsilon_{n,T,\infty}\bigl(T^{-2}+\varepsilon_{n,T,\infty}\bigr)\le C_K\varepsilon_{n,T,B}^2\bigl(T^{-1/\alpha}+B^{-1}\bigr).
\]

\medskip
\noindent\textbf{Step 3: The quadratic term.} Writing each batch term as a sum over its $B$ samples gives
\[
r_T^{[1]}=\sum_{t<T}\sum_{i\le B}X_{t,i},\qquad X_{t,i}:=-\frac zB D(z)^{T-1-t}A_n\bigl(g_{t,i}\otimes g_{t,i}-I\bigr)r^{[0]}_t.
\]
The vectors $X_{t,i}$ are independent and centered, and their coordinates are polynomials of degree two. Let $\Gamma_{t,i}$ be their Hermitian covariances, and let $\Gamma:=\sum_{t,i}\Gamma_{t,i}$. Step~1 gives $\tr\Gamma=e_1(T)\le(C_K/B)\{T^{-(1+s)}+\varepsilon_{n,T,\infty}\}\le C_K\varepsilon_{n,T,B}$. By~\eqref{eq:sgd-quadratic-fluctuation},
\[
\E_W\bigl|\langle r_T^{[1]},r_T^{[1]}\rangle
-\E_W\langle r_T^{[1]},r_T^{[1]}\rangle\bigr|^2
\le C\left\{\|\Gamma\|_F^2+\sum_{t,i}(\tr\Gamma_{t,i})^2\right\},
\qquad\|\Gamma\|_F^2\le\tr(\Gamma)\|\Gamma\|_{\op}.
\]
Since $\Gamma=\sum_t\E_W[(\sum_iX_{t,i})(\sum_iX_{t,i})^*]$, \eqref{eq:sgd-isserlis} gives
\[
\left\|\E_W\left[\Bigl(\sum_iX_{t,i}\Bigr)\Bigl(\sum_iX_{t,i}\Bigr)^*\right]\right\|_{\op}\le\frac{2|z|^2}B\|D(z)^{T-1-t}A_n\|_{\op}^2\Omega(t).
\]
Splitting the sum over $t$ at $T/2$ gives $\|\Gamma\|_{\op}\le(C_K/B)(T^{-2}+\varepsilon_{n,T,\infty})$, and hence
\[
\tr(\Gamma)\|\Gamma\|_{\op}\le C_K\varepsilon_{n,T,B}^2\bigl(B^{-1}+T^{-1/\alpha}\bigr).
\]
For the last sum, as the samples of step $t$ are identically distributed,
$B\tr\Gamma_{t,i}=\E_W\|X_{t,1}+\dots+X_{t,B}\|^2$ for every $i$. Hence
\[
\sum_{t,i}(\tr\Gamma_{t,i})^2=\frac1B\sum_t\left(\E_W\left\|\sum_iX_{t,i}\right\|^2\right)^2\le\frac1B(\tr\Gamma)^2\le C_KB^{-1}\varepsilon_{n,T,B}^2 .
\]

\medskip
\noindent\textbf{Step 4: The terms of higher order.} Centering does not increase second moments, and it therefore suffices to bound the second moments of $\langle r_T^{[0]},r_T^{[\ge2]}\rangle$, $\langle r_T^{[1]},r_T^{[\ge2]}\rangle$ and $\langle r_T^{[\ge2]},r_T^{[\ge2]}\rangle$. Lemma~\ref{lem:sgd-orthogonal}(c) shows that $r^{[k]}_T$ has degree at most $2k$, so~\eqref{eq:sgd-hyper} and~\eqref{eq:sgd-convolution} give
\[
\bigl(\E_W\|r^{[k]}_T\|^4\bigr)^{1/4}\le3^ke_k(T)^{1/2}\le\bigl\{3(C_1C_2/B)^{1/2}\bigr\}^k\{(\mathcal K\Omega)(T)/C_1\}^{1/2}.
\]
By the choice of $B_*$, this is a geometric sequence with ratio at most $\frac12$. Minkowski's inequality and the bound on $(\mathcal K\Omega)(T)$ give
\[
\bigl(\E_W\|r_T^{[\ge2]}\|^4\bigr)^{1/4}\le C_KB^{-1}\{T^{-(1+s)}+\varepsilon_{n,T,\infty}\}^{1/2}.
\]
Also, $\E_W\|r_T^{[1]}\|^4\le C(\tr\Gamma)^2\le C_K\varepsilon_{n,T,B}^2$ by~\eqref{eq:sgd-hyper}, and $\|r_T^{[0]}\|^2\le K\varepsilon_{n,T,\infty}$. By the Cauchy--Schwarz inequality, the second moments of $\langle r_T^{[0]},r_T^{[\ge2]}\rangle$ and $\langle r_T^{[1]},r_T^{[\ge2]}\rangle$ are at most $C_KB^{-2}\varepsilon_{n,T,B}\{T^{-(1+s)}+\varepsilon_{n,T,\infty}\}$, and that of $\langle r_T^{[\ge2]},r_T^{[\ge2]}\rangle$ is at most $C_KB^{-4}\{T^{-(1+s)}+\varepsilon_{n,T,\infty}\}^2$. Since $B^{-1}\{T^{-(1+s)}+\varepsilon_{n,T,\infty}\}\le2\varepsilon_{n,T,B}$ and $B\ge1$, all three are at most
\[
C_KB^{-2}\varepsilon_{n,T,B}\{T^{-(1+s)}+\varepsilon_{n,T,\infty}\}\le C_KB^{-1}\varepsilon_{n,T,B}^2.
\]
\end{proof}

\begin{proof}[Proof of Theorem~\ref{thm:sgd-three-errors}]
In the expected loss, Lemma~\ref{lem:sgd-moments} makes the terms with more than one factor $\Delta_t$ negligible, and we first compute the term with one factor. For a single run, the lemma bounds the loss and its fluctuation at each learning rate separately, while the theorem needs bounds uniform over $\mathcal E$ and bounds on the first two derivatives, which is why the lemma is stated at complex learning rates.

\medskip
\noindent\textbf{Step 1: The expected loss.} Because $\liminf_n\mathbb P\{\mathcal A_n(K)\}$ is arbitrarily close to one for large $K$, it suffices to prove the claims on $\mathcal A_n(K)$ for each fixed $K$. Since $B\to\infty$, we may also assume that $B\ge B_*$. For real $\eta\in\mathcal E$, \eqref{eq:gd-loss} gives
\[
2L_{n,t}(\eta)=\langle b,D(\eta)^{2t}b\rangle\le\Omega(t),\qquad2L_{\infty,t}(\eta)=\langle b,(I-\eta\Sigma)^{2t}b\rangle .
\]
By Lemma~\ref{lem:sgd-orthogonal}(a), $\E_W\|r_T\|^2=\sum_ke_k(T)$, and $e_0(T)=2L_{n,T}(\eta)$. For $k=1$, $r^{[0]}_t=-D(\eta)^tb$ is real and deterministic, so the equalities in~\eqref{eq:sgd-chaos-energy} and~\eqref{eq:sgd-noise-moments} with $M=D(\eta)^{T-1-t}A_n$ and $v=D(\eta)^tb$ give
\[
e_1(T)=\frac{\eta^2}B\Bigl\{N_T(\eta)+T\bigl\|A_nD(\eta)^{T-1}b\bigr\|^2\Bigr\},\qquad N_T(\eta):=\sum_{t<T}2L_{n,t}(\eta)\tr\bigl(A_n^2D(\eta)^{2(T-1-t)}\bigr).
\]
By Lemma~\ref{lem:sgd-moments}, $\sum_{k\ge2}e_k(T)\le C_KB^{-2}\{T^{-(1+s)}+\varepsilon_{n,T,\infty}\}\le C_KB^{-1}\varepsilon_{n,T,B}$, which is $o(\varepsilon_{n,T,B})$ as $B\to\infty$. For the last term of $e_1(T)$, \eqref{eq:sgd-scalar-contraction} gives, for $T\ge4$,
\[
\begin{aligned}
\bigl\|A_nD(\eta)^{T-1}b\bigr\|^2&\le\bigl\|A_nD(\eta)^{T-1-\lfloor T/4\rfloor}\bigr\|_{\op}^2\,\bigl\|D(\eta)^{\lfloor T/4\rfloor}b\bigr\|^2\\
&\le\sup_{0\le\lambda\le\lambda_+}\lambda^2e^{-c\lambda T/2}\,\Omega(\lfloor T/4\rfloor)\le CT^{-2}\,\Omega(\lfloor T/4\rfloor),
\end{aligned}
\]
so this term is at most $CB^{-1}T^{-1}\Omega(\lfloor T/4\rfloor)\le C_KB^{-1}T^{-1}\varepsilon_{n,T,\infty}$, which is $o(\varepsilon_{n,T,B})$. Hence $\E_W\|r_T\|^2=2L_{n,T}(\eta)+\frac{\eta^2}BN_T(\eta)+o(\varepsilon_{n,T,B})$ uniformly on $\mathcal E$. Lemma~\ref{lem:sgd-flow}(c) at $H=T$ shows that $2L_{n,T}(\eta)$ is the sum of the first two terms of $2\Lambda_{n,T,B}(\eta)$, up to $o_{\mathbb P}(\varepsilon_{n,T,\infty})$, uniformly on $\mathcal E$. It therefore suffices to prove that uniformly on $\mathcal E$,
\begin{equation}\label{eq:sgd-noise-sum}
N_T(\eta)=c(1+s)\eta^{-(1+s)}T^{-(1+s)}\sum_{t\ge0}2L_{\infty,t}(\eta)+o_{\mathbb P}(T^{-(1+s)})+O(\varepsilon_{n,T,\infty}),
\end{equation}
where the $O(\varepsilon_{n,T,\infty})$ term is bounded by $C_K\varepsilon_{n,T,\infty}$ on $\mathcal A_n(K)$. As $\mathcal V(\eta)=\eta^2\sum_{t\ge0}2L_{\infty,t}(\eta)$ by~\eqref{eq:noise-energy} and as $B\to\infty$, \eqref{eq:sgd-noise-sum} gives
\[
\frac{\eta^2}BN_T(\eta)=\frac{c(1+s)\mathcal V(\eta)}B(\eta T)^{-(1+s)}+o_{\mathbb P}(\varepsilon_{n,T,B}),
\]
which is the third term of $2\Lambda_{n,T,B}(\eta)$.

We split the sum $N_T$ at a fixed $h$ and at $T/2$. For $t>T/2$, $2L_{n,t}(\eta)\le\Omega(\lfloor T/4\rfloor)\le K\varepsilon_{n,T,\infty}$. As $\sum_j\tr(A_n^2D(\eta)^{2j})\le C$ by~\eqref{eq:sgd-trace-envelope}, these terms contribute at most $C_K\varepsilon_{n,T,\infty}$.

For $h<t\le T/2$, $\tr(A_n^2D(\eta)^{2(T-1-t)})\le Ck_s(T/2-1)\le CT^{-(1+s)}$. These terms therefore contribute at most
\[
CT^{-(1+s)}\sum_{t=h}^T\Omega(t).
\]
By Lemma~\ref{lem:sgd-accumulated}(b), for every $\epsilon>0$ this is at most $\epsilon T^{-(1+s)}$ with probability at least $1-\epsilon$ if $h$ is large enough and then $n$ is large enough.

For $t\le h$, Lemma~\ref{lem:Wu} with $u=2\alpha$ gives the asymptotics of $\tr\bigl(\Sigma^2(I-\eta\Sigma)^{2(T-1-t)}\bigr)=\sum_{j\ge1}j^{-2\alpha}(1-\eta j^{-\alpha})^{2(T-1-t)}$, as $T-1-t\sim T$ and the term $j=1$ is $O(e^{-cT})$. Lemma~\ref{lem:sgd-trace-compare} with $H=T$ bounds the difference between the traces for $A_n$ and for $\Sigma$ by $C\vartheta_nT^{-(1+s)}$, and $\vartheta_n\to0$. Hence uniformly in $\eta$ and $t$,
\[
\tr\bigl(A_n^2D(\eta)^{2(T-1-t)}\bigr)=c(1+s)(\eta T)^{-(1+s)}\{1+o_{\mathbb P}(1)\}.
\]
Since $\|D(\eta)\|_{\op}\le1$ and $\|I-\eta\Sigma\|_{\op}\le1$, telescoping the difference of the two powers gives
\[
|2L_{n,t}(\eta)-2L_{\infty,t}(\eta)|\le\|b\|^2\bigl\|D(\eta)^{2t}-(I-\eta\Sigma)^{2t}\bigr\|_{\op}\le Ct\|b\|^2\|A_n-\Sigma\|_{\op}\to0 .
\]
For fixed $h$, the last two estimates and $2L_{n,t}(\eta)\le\|b\|^2$ give, uniformly in $\eta$,
\[
\sum_{t\le h}2L_{n,t}(\eta)\tr\bigl(A_n^2D(\eta)^{2(T-1-t)}\bigr)=c(1+s)(\eta T)^{-(1+s)}\sum_{t\le h}2L_{\infty,t}(\eta)+o_{\mathbb P}(T^{-(1+s)}).
\]
Finally, the tail of the limiting sum is small. As $\sum_{t\ge0}e^{-ct\lambda_j}\le C/\lambda_j$ and $\sum_jb_j^2/\lambda_j<\infty$,
\[
\sup_{\eta\in\mathcal E}\sum_{t>h}2L_{\infty,t}(\eta)\le\sum_{t>h}\langle b,e^{-ct\Sigma}b\rangle\to0\qquad(h\to\infty).
\]
Fix $\epsilon>0$, choose $h$ large enough, and then choose $n$ large enough. The estimate for $t\le h$, the bound on the tail and the bound on the terms with $h<t\le T/2$ then show that the sum of the terms of $N_T(\eta)$ with $t\le T/2$ differs from $c(1+s)(\eta T)^{-(1+s)}\sum_{t\ge0}2L_{\infty,t}(\eta)$ by at most $C\epsilon T^{-(1+s)}$, uniformly on $\mathcal E$, with probability at least $1-2\epsilon$. The terms with $t>T/2$ contribute at most $C_K\varepsilon_{n,T,\infty}$, which proves~\eqref{eq:sgd-noise-sum}. Together with the expansion of $\E_W\|r_T\|^2$ above, this gives
\[
\sup_{\eta\in\mathcal E}\bigl|\bar L^{\rm SGD}_{n,T}(\eta)-\Lambda_{n,T,B}(\eta)\bigr|=o_{\mathbb P}(\varepsilon_{n,T,B}).
\]

\medskip
\noindent\textbf{Step 2: The loss of a single run and its derivatives.} Here we use the complex learning rates. The difference $L^{\rm SGD}_{n,T}-\E_WL^{\rm SGD}_{n,T}$ is a polynomial in $z$. So~\eqref{eq:sgd-subharmonic} with $U'=\mathcal E$ and $U=U_2$, the Cauchy--Schwarz inequality and~\eqref{eq:sgd-variance-bound} give
\[
\begin{aligned}
&\E_W\sup_{\eta\in\mathcal E}
|L^{\rm SGD}_{n,T}(\eta)-\E_WL^{\rm SGD}_{n,T}(\eta)|\\
&\quad\le C\sup_{z\in U_2}
\bigl(\E_W|L^{\rm SGD}_{n,T}(z)-\E_WL^{\rm SGD}_{n,T}(z)|^2\bigr)^{1/2}\\
&\quad\le C_K\varepsilon_{n,T,B}
\bigl(B^{-1}+T^{-1/\alpha}\bigr)^{1/2}
=o(\varepsilon_{n,T,B}).
\end{aligned}
\]
With Step~1, this proves~\eqref{eq:sgd-expansion} without derivatives.

For the derivatives, we extend $\Lambda_{n,T,B}$ to $U_2$ by the same formula, with the principal branches of the powers of $z$ and $\mathcal V(z):=\sum_j(b_j^2/\lambda_j)z/(2-z\lambda_j)$. On $U_2$, $2\Re z-|z|^2\lambda_+>0$ implies $0<\Re z<2/\lambda_+$, so $|2-z\lambda_j|\ge2-\Re z\ge2-2/\lambda_+>0$, and the series converges uniformly. The normalized difference
$\varepsilon_{n,T,B}^{-1}\{L^{\rm SGD}_{n,T}(z)-\Lambda_{n,T,B}(z)\}$ is therefore analytic on $U_2$, and~\eqref{eq:sgd-expansion} without derivatives gives its uniform convergence to zero on $\mathcal E$. We bound it on $U_1$ and apply~\eqref{eq:sgd-analytic}.

As $|L^{\rm SGD}_{n,T}(z)|\le\frac12\|r_T(z)\|^2$, \eqref{eq:sgd-subharmonic} with $U'=U_1$ and $U=U_2$, and the third bound in~\eqref{eq:sgd-moment-bound} give
\[
\E_W\sup_{z\in U_1}|L^{\rm SGD}_{n,T}(z)|\le C\sup_{z\in U_2}\E_W\|r_T(z)\|^2\le C_K\varepsilon_{n,T,B} .
\]
Also, $\varepsilon_{n,T,B}^{-1}\Lambda_{n,T,B}(z)$ is a linear combination with weights in $[0,1]$ of the functions
\[
\tfrac12c(\rho) z^{-\rho},\qquad \tfrac12c(s)\|w^\star\|^2z^{-s},\qquad \tfrac12c(1+s)\mathcal V(z)z^{-(1+s)},
\]
which are bounded on $U_2$, as $\Re z$ is bounded below by a positive constant there. Hence
\[
\sup_{z\in U_1}\varepsilon_{n,T,B}^{-1}\bigl|L^{\rm SGD}_{n,T}(z)-\Lambda_{n,T,B}(z)\bigr|=O_{\mathbb P}(1),
\]
and~\eqref{eq:sgd-analytic} proves~\eqref{eq:sgd-expansion} with its derivatives.
\end{proof}

\begin{proof}[Proof of the last claim of Theorem~\ref{thm:sgd-three-errors}]
This claim uses only the last update. Given the earlier batches, the loss is a polynomial of degree four in the samples of the last batch, and we show that its fluctuation is at least of the order of its conditional mean when the batch size is bounded.

Let $B\le B_0$, and fix $\eta\in\mathcal E$. Event~(a) of Lemma~\ref{lem:sgd-sketch} has probability tending to one for every horizon. In this proof, $\E$, $\operatorname{Var}$ and $\mathbb P$ are conditional on the sketch and the first $T-1$ batches. With $\sigma=0$, the trace of~\eqref{eq:sgd-conditional-moment} gives
\[
\E\|r_T\|^2=\|D(\eta)r_{T-1}\|^2
+\frac{\eta^2}B\bigl(\|A_nr_{T-1}\|^2+\|r_{T-1}\|^2\tr A_n^2\bigr)
\le C\|r_{T-1}\|^2,
\]
as $\|A_n\|_{\op}\le\lambda_+$ and $\tr A_n\le2\tr\Sigma$ on event (a).

We now bound the variance of $\|r_T\|^2$ from below. Condition also on the samples of the last batch other than $g_{T-1,1}$. Then $\|r_T\|^2$ is a polynomial of degree four in $g_{T-1,1}$, with quartic part
\[
\frac{\eta^2}{B^2}\langle g_{T-1,1},r_{T-1}\rangle^2
\langle g_{T-1,1},A_n^2g_{T-1,1}\rangle .
\]
The projection of $\|r_T\|^2$ onto the fourth Wiener chaos of $g_{T-1,1}$ is that of this part. Its variance is therefore~\cite[Chapter~3]{janson1997gaussian}
\[
4!\,\frac{\eta^4}{B^4}\bigl\|\mathrm{Sym}(r_{T-1}\otimes r_{T-1}\otimes A_n^2)\bigr\|_F^2,
\]
where $\mathrm{Sym}$ symmetrizes the four indices. For symmetric matrices $M_1,M_2$, expanding the six distinct terms of $\mathrm{Sym}(M_1\otimes M_2)$ gives
\[
\begin{aligned}
\|\mathrm{Sym}(M_1\otimes M_2)\|_F^2&=\tfrac16\bigl\{\|M_1\|_F^2\|M_2\|_F^2+\langle M_1,M_2\rangle_F^2+4\tr(M_1^2M_2^2)\bigr\}\\
&\ge\tfrac16\|M_1\|_F^2\|M_2\|_F^2 ,
\end{aligned}
\]
as $\tr(M_1^2M_2^2)=\|M_1M_2\|_F^2$. We apply this with $M_1=r_{T-1}\otimes r_{T-1}$ and $M_2=A_n^2$, for which $\|M_1\|_F^2\|M_2\|_F^2=\|r_{T-1}\|^4\tr A_n^4$. Since Wiener chaoses are orthogonal, the variance of $\|r_T\|^2$ given the other samples is at least
\[
4\eta^4B^{-4}\|r_{T-1}\|^4\tr A_n^4 .
\]

On event (a), $\tr A_n^4\ge\frac1{16}$. As also $\eta\ge e_-$ and $B\le B_0$, the law of total variance and the bound on $\E\|r_T\|^2$ give
\[
\operatorname{Var}(\|r_T\|^2)\ge c\,(\E\|r_T\|^2)^2
\]
for a constant $c>0$ that depends only on $B_0$, $\mathcal E$, $\alpha$ and $\beta$.

Let $Q_n>0$ be determined by the sketch. As $|L^{\rm SGD}_{n,T}/Q_n-1|=|\|r_T\|^2/(2Q_n)-1|$, we bound the right-hand side from below. If $Q_n\ge2\E\|r_T\|^2$, then $\|r_T\|^2<Q_n$ with probability at least $\frac12$ by Markov's inequality, and on this event the right-hand side exceeds $\frac12$. Otherwise, let $V:=\|r_T\|^2-2Q_n$. Then
\[
\E V^2\ge\operatorname{Var}(\|r_T\|^2)\ge c\,(\E\|r_T\|^2)^2\ge cQ_n^2 .
\]
Since $V$ has degree at most four in the Gaussian variables of the last batch, \eqref{eq:sgd-hyper} bounds $\E V^4$ by a constant times $(\E V^2)^2$. The Paley--Zygmund inequality~\cite{paley1932note} then shows that $V^2\ge\frac12\E V^2$ with probability bounded away from zero. On this event, $V^2\ge cQ_n^2$, and hence
\[
\bigl|\|r_T\|^2/(2Q_n)-1\bigr|=\frac{|V|}{2Q_n}\ge c.
\]
In both cases,
\[
\bigl|L^{\rm SGD}_{n,T}/Q_n-1\bigr|>c
\]
with conditional probability bounded away from zero. As event (a) has probability tending to one, this proves the claim.
\end{proof}

\subsection{Limit curves and their minimizers}\label{app:sgd-geometry}

We prove Proposition~\ref{prop:sgd-collapse-general}, Theorem~\ref{cor:sgd-interior}, Corollary~\ref{cor:sgd-phases} and Corollary~\ref{cor:sgd-compute-optimal}. All four follow from Theorem~\ref{thm:sgd-three-errors}, and all except Corollary~\ref{cor:sgd-phases} also use Lemma~\ref{lem:sgd-geometry} below, which describes the shape of the limit curves.

We use the following standard compactness argument in the proofs of Proposition~\ref{prop:sgd-collapse-general}, Theorem~\ref{thm:sgd-easy} and Theorem~\ref{thm:sgd-hard}\textup{(ii)}: If random functions converge uniformly in probability on a compact interval to a continuous limit with a unique minimizer, then their minimizers over the interval or over grids whose spacing tends to zero converge in probability to this minimizer. The values at these minimizers then converge to the minimum of the limit. If the second derivatives also converge uniformly in probability to a continuous limit, they converge at these minimizers as well.

\begin{lemma}\label{lem:sgd-geometry}
Let $\rho>1$. For every $v>0$, the function $\eta\mapsto\mathcal V(\eta)\eta^{-(1+v)}$ has a positive second derivative on $(0,2)$ and tends to infinity as $\eta\to0$ and as $\eta\to2$. Let $\omega_1,\omega_2,\omega_3\ge0$ with $\omega_1+\omega_2+\omega_3=1$. If $\omega_3>0$, then $G_\omega$ of~\eqref{eq:sgd-mixture} has a unique minimizer $\eta_\omega$ on $(0,2)$, and $G_\omega''(\eta_\omega)>0$. If $\omega_3=0$, then $G_\omega$ is strictly decreasing on $(0,2)$.
\end{lemma}

\begin{proof}
Fix $v>0$. Since $\rho>1$, $\sum_{j\ge1}b_j^2/\lambda_j=\|w^\star\|^2<\infty$. By~\eqref{eq:noise-energy} and as $0<\lambda_j\le1$, the series
\[
\mathcal V(\eta)\eta^{-(1+v)}
=\sum_{j\ge1}\frac{b_j^2}{\lambda_j}\,\frac{\eta^{-v}}{2-\eta\lambda_j}
\]
and its first two derivatives converge locally uniformly on $(0,2)$. For every $j$,
\[
\frac{d^2}{d\eta^2}\frac{\eta^{-v}}{2-\eta\lambda_j}
=\frac{\eta^{-v-2}}{(2-\eta\lambda_j)^3}
\left\{(v+1)(v+2)\left(\eta\lambda_j-\frac{2v}{v+1}\right)^2
+\frac{4v}{v+1}\right\}>0,
\]
so the series has a positive second derivative. Moreover, $\mathcal V(\eta)\ge\frac12\eta\|w^\star\|^2$, and $\mathcal V(\eta)\ge\eta/(2-\eta)$ as $\lambda_1=b_1^2=1$. Hence
\[
\mathcal V(\eta)\eta^{-(1+v)}\ge\tfrac12\|w^\star\|^2\eta^{-v}\to\infty\quad(\eta\to0),
\qquad
\mathcal V(\eta)\eta^{-(1+v)}\ge\frac{\eta^{-v}}{2-\eta}\to\infty\quad(\eta\to2).
\]

As $c(v)>0$ for $v>0$, the three functions of $\eta$ in~\eqref{eq:sgd-mixture} have nonnegative coefficients. If $\omega_3>0$, the case $v=s$ shows that $G_\omega$ tends to infinity at both ends of $(0,2)$, and the same case and the convexity of $\eta^{-\rho}$ and $\eta^{-s}$ give $G_\omega''>0$ on $(0,2)$. So $G_\omega$ is strictly convex and has a unique minimizer $\eta_\omega$, and $G_\omega''(\eta_\omega)>0$. If $\omega_3=0$, then $\omega_1+\omega_2=1$, so $2G_\omega'(\eta)=-\rho\omega_1c(\rho)\eta^{-\rho-1}-s\omega_2c(s)\|w^\star\|^2\eta^{-s-1}<0$.
\end{proof}

\begin{proof}[Proof of Proposition~\ref{prop:sgd-collapse-general}]
By the definitions of $\Lambda_{n,T,B}$ and $G_\omega$, $\varepsilon_{n,T,B}^{-1}\Lambda_{n,T,B}$ is $G_\omega$ with $(\omega_1,\omega_2,\omega_3)$ replaced by $T^{-\rho}$, $n^{-1}T^{-s}$ and $B^{-1}T^{-(1+s)}$, each divided by $\varepsilon_{n,T,B}$. These ratios converge to $\omega$, and the three functions of $\eta$ in $G_\omega$ are fixed elements of $C^2(\mathcal E)$, so $\varepsilon_{n,T,B}^{-1}\Lambda_{n,T,B}\to G_\omega$ in $C^2(\mathcal E)$. Theorem~\ref{thm:sgd-three-errors} then gives $\varepsilon_{n,T,B}^{-1}L^{\rm SGD}_{n,T}\to G_\omega$ in $C^2(\mathcal E)$ in probability. The three ratios add up to one, so $\omega_1+\omega_2+\omega_3=1$ and Lemma~\ref{lem:sgd-geometry} describes $G_\omega$. If $\omega_3=0$, then $G_\omega$ is strictly decreasing and $\max\mathcal E$ is its unique minimizer on $\mathcal E$, so the compactness argument above gives the convergence of the minimizers to $\max\mathcal E$. If $\omega_3>0$, then $G_\omega$ has a unique minimizer $\eta_\omega$ in $(0,2)$ and $G_\omega''(\eta_\omega)>0$. If moreover $\eta_\omega\in\operatorname{int}\mathcal E$, then $\eta_\omega$ is the unique minimizer of $G_\omega$ on $\mathcal E$, and the same argument gives $\hat\eta\to\eta_\omega$ in probability and~\eqref{eq:sgd-interior-scales}.
\end{proof}

\begin{proof}[Proof of Theorem~\ref{cor:sgd-interior}]
Since $B\to\infty$, the assumptions $BT^{1+s-\rho}\to a$ and $BT/n\to r$ give $T^{1+s-\rho}\to0$ and $T/n\to0$. Hence $\rho>1+s>1$, and we are in the setting of Theorem~\ref{thm:sgd-three-errors}. Corollary~\ref{cor:sgd-phases} shows that SGD does not reduce to population GD, as $BT^{1+s-\rho}+BT/n\to a+r<\infty$. By the assumptions on $a$ and $r$, $BT^{1+s}\varepsilon_{n,T,B}=BT^{1+s-\rho}+BT/n+1\to1+a+r$, so Proposition~\ref{prop:sgd-collapse-general} applies with $\omega=(a,r,1)/(1+a+r)$ and $\omega_3>0$. That proposition gives~\eqref{eq:sgd-collapse-limit}, since $G_{a,r}=2(1+a+r)G_\omega$ by~\eqref{eq:sgd-mixture}. As multiplication by a positive constant does not change the minimizer, that proposition also shows that $G_{a,r}$ has a unique minimizer $\eta_{a,r}\in(0,2)$ and that every minimizer over $\mathcal E$ converges to $\eta_{a,r}$ in probability if $\eta_{a,r}\in\operatorname{int}\mathcal E$.
\end{proof}

\begin{proof}[Proof of Corollary~\ref{cor:sgd-phases}]
By Lemma~\ref{lem:sgd-flow}(c) at $H=T$, $2L_{n,T}(\eta)$ is the sum of the first two terms of $2\Lambda_{n,T,B}(\eta)$ up to $o_{\mathbb P}(\varepsilon_{n,T,\infty})$, and it lies in $[c\varepsilon_{n,T,\infty},C\varepsilon_{n,T,\infty}]$. Theorem~\ref{thm:sgd-three-errors} then gives
\[
\frac{L^{\rm SGD}_{n,T}(\eta)}{L_{n,T}(\eta)}-1=\frac{c(1+s)\mathcal V(\eta)B^{-1}(\eta T)^{-(1+s)}+o_{\mathbb P}(\varepsilon_{n,T,B})}{2L_{n,T}(\eta)}.
\]
As $c(1+s)\mathcal V(\eta)\eta^{-(1+s)}$ lies between two positive constants on $\mathcal E$ and $\varepsilon_{n,T,B}=\varepsilon_{n,T,\infty}+B^{-1}T^{-(1+s)}$, the ratio of the losses tends to one in probability if and only if $B^{-1}T^{-(1+s)}=o(\varepsilon_{n,T,\infty})$. This means that $BT^{1+s-\rho}+BT/n\to\infty$, because
\[
\frac{B^{-1}T^{-(1+s)}}{\varepsilon_{n,T,\infty}}=\frac1{BT^{1+s-\rho}+BT/n},
\]
and it holds whenever $\rho\le1+s$, as then $BT^{1+s-\rho}\ge B\to\infty$.

Now let $T\asymp n^\gamma$ and $B\asymp n^\delta$. Then $BT^{1+s-\rho}\asymp n^{\delta-\gamma(\rho-1-s)}$ and $BT/n\asymp n^{\delta+\gamma-1}$, so the ratio of the losses fails to converge to one exactly when $\delta\le\gamma(\rho-1-s)$ and $\delta\le1-\gamma$. These inequalities imply $\rho>1+s$ and $\gamma<1$, because $\delta>0$, so they are equivalent to~\eqref{eq:sgd-phase-region}. In this regime, $BT^{1+s-\rho}$ and $BT/n$ are bounded, so $\varepsilon_{n,T,B}\asymp B^{-1}T^{-(1+s)}\asymp n^{-\delta-\gamma(1+s)}$. Theorem~\ref{thm:sgd-three-errors} and $\Lambda_{n,T,B}\asymp\varepsilon_{n,T,B}$ on $\mathcal E$ give $L^{\rm SGD}_{n,T}(\eta)\asymp_{\mathbb P}\varepsilon_{n,T,B}$. If both inequalities on $\delta$ are strict, then $BT^{1+s-\rho}$ and $BT/n$ tend to zero, and the contribution from minibatch sampling dominates the other two terms of~\eqref{eq:sgd-three-terms}.
\end{proof}

\paragraph{Compute-optimal allocations.} We make precise the notion used in Corollary~\ref{cor:sgd-compute-optimal}. In the setting of that corollary, fix a compact interval $\mathcal E\subset(0,2)$, and consider widths and horizons $n,T\to\infty$ that depend on the budget $\mathcal F$, with $nBT\le\mathcal F$. We call $n$ and $T$ compute-optimal if for every other such choice $n'$ and $T'$,
\[
\min_{\eta\in\mathcal E}L^{\rm SGD}_{n,T}(\eta)\le\{1+o_{\mathbb P}(1)\}\min_{\eta\in\mathcal E}L^{\rm SGD}_{n',T'}(\eta).
\]
\begin{proof}[Proof of Corollary~\ref{cor:sgd-compute-optimal}]

\medskip
\noindent\textbf{Step 1: The minimum of the limit curves.} As $\beta>2\alpha$, $\rho=(\beta-1)/\alpha>(2\alpha-1)/\alpha=1+s>1$, so Theorems~\ref{thm:sgd-three-errors} and~\ref{cor:sgd-interior} and Lemma~\ref{lem:sgd-geometry} apply. Let $n,T\to\infty$ with $nBT\le\mathcal F$. By the definitions, $2BT^{1+s}\Lambda_{n,T,B}$ is $G_{a,r}$ with $a=BT^{1+s-\rho}$ and $r=BT/n$. Since $(BT)^2=r\cdot nBT$, it follows that for $0<\eta<2$,
\[
2\Lambda_{n,T,B}(\eta)=B^s(nBT)^{-(1+s)/2}\,r^{-(1+s)/2}G_{a,r}(\eta).
\]
The first factor depends on the allocation only through its cost $nBT$, and it is smallest when the whole budget is used. Without the infinite-width loss, the second factor is
\[
r^{-(1+s)/2}G_{0,r}(\eta)=c(s)\|w^\star\|^2r^{(1-s)/2}\eta^{-s}+c(1+s)\mathcal V(\eta)\eta^{-(1+s)}r^{-(1+s)/2},
\]
which depends neither on $B$ nor on $\mathcal F$. For fixed $\eta$, this is minimized over $r$ where its derivative in $r$ vanishes. As $(1+s)/(1-s)=2\alpha-1$, this happens exactly at
\[
r=\frac{(2\alpha-1)c(1+s)\mathcal V(\eta)}{c(s)\|w^\star\|^2\eta},
\]
at which the finite-width bias in $G_{0,r}(\eta)$ is $2\alpha-1$ times the contribution from minibatch sampling, so that $G_{0,r}(\eta)=2\alpha c(1+s)\mathcal V(\eta)\eta^{-(1+s)}$. The minimum over $r$ is therefore
\[
2\alpha c(1+s)\mathcal V(\eta)\eta^{-(1+s)}\Bigl\{\frac{(2\alpha-1)c(1+s)\mathcal V(\eta)}{c(s)\|w^\star\|^2\eta}\Bigr\}^{-(1+s)/2},
\]
which is a positive constant times $\{\mathcal V(\eta)\eta^{-(2\alpha-1)}\}^{1/(2\alpha)}$, because $(1+s)/2=(2\alpha-1)/(2\alpha)$. By Lemma~\ref{lem:sgd-geometry} with $v=2(\alpha-1)>0$, $\mathcal V(\eta)\eta^{-(2\alpha-1)}$ has a positive second derivative on $(0,2)$ and tends to infinity at both ends. Its unique minimizer is therefore its unique critical point, that is, the unique solution $\eta_\star\in(0,2)$ of $\eta\mathcal V'(\eta)=(2\alpha-1)\mathcal V(\eta)$. Hence $r^{-(1+s)/2}G_{0,r}(\eta)$ has a unique minimizer $(r_\star,\eta_\star)$ over $r>0$ and $0<\eta<2$, where $r_\star$ is the value of $r$ above at $\eta=\eta_\star$. In particular, $\eta_\star$ minimizes $G_{0,r_\star}$, so $\eta_\star=\eta_{0,r_\star}$ in the notation of Theorem~\ref{cor:sgd-interior}.

\medskip
\noindent\textbf{Step 2: A lower bound on the optimal loss of every allocation.} We divide the optimal loss by $\frac12B^s\mathcal F^{-(1+s)/2}$, half the first factor of Step~1 when the whole budget is used. We show that if $T/n^\alpha\to0$, then at $r=BT/n$
\begin{equation}\label{eq:sgd-compute-lower}
2B^{-s}\mathcal F^{(1+s)/2}\min_{\eta\in\mathcal E}L^{\rm SGD}_{n,T}(\eta)\ge\{1-o_{\mathbb P}(1)\}\Bigl(\frac{\mathcal F}{nBT}\Bigr)^{(1+s)/2}\min_{0<\eta<2}r^{-(1+s)/2}G_{0,r}(\eta),
\end{equation}
and that if $T\ge cn^\alpha$ for a constant $c>0$, the left-hand side tends to infinity in probability. Passing to subsequences, these two cases cover all allocations.

Suppose first that $T\ge cn^\alpha$. Every SGD iterate is a parameter $\theta\in\mathbb R^n$, so Lemma~\ref{lem:rank-loss-lower-bound} with $\rho>1$ gives $\min_{\eta\in\mathcal E}L^{\rm SGD}_{n,T}(\eta)\ge cn^{-\alpha}$. As $n^{1+\alpha}\le CnT\le C\mathcal F/B$,
\[
B^{-s}\mathcal F^{(1+s)/2}n^{-\alpha}\ge c\,B^{\alpha/(1+\alpha)-s}\mathcal F^{(1+s)/2-\alpha/(1+\alpha)}\ge c\,\mathcal F^{(\alpha-1)/\{2\alpha(1+\alpha)\}}\to\infty,
\]
where the second inequality uses $B\ge1$ and $\alpha/(1+\alpha)>s$.

Suppose now that $T/n^\alpha\to0$. By Theorem~\ref{thm:sgd-three-errors} with $k=0$, $L^{\rm SGD}_{n,T}=\{1+o_{\mathbb P}(1)\}\Lambda_{n,T,B}$ uniformly on $\mathcal E$, since $B\to\infty$ and $\Lambda_{n,T,B}\ge c\varepsilon_{n,T,B}$ there. The identity at the start of Step~1 and $G_{a,r}\ge G_{0,r}$ then give~\eqref{eq:sgd-compute-lower}.

In both cases, by Step~1 and as $\mathcal F\ge nBT$,
\[
2B^{-s}\mathcal F^{(1+s)/2}\min_{\eta\in\mathcal E}L^{\rm SGD}_{n,T}(\eta)\ge\{1-o_{\mathbb P}(1)\}\,r_\star^{-(1+s)/2}G_{0,r_\star}(\eta_\star).
\]

\medskip
\noindent\textbf{Step 3: The compute-optimal allocations.} Suppose first that $nBT\sim\mathcal F$ and $BT/n\to r_\star$. Then $(BT)^2\sim r_\star\mathcal F$, so $n\asymp\mathcal F^{1/2}$, $T\asymp\mathcal F^{1/2}/B$ and $T/n^\alpha\to0$. Moreover, as $\rho-s=(\beta-\alpha)/\alpha$ and $(1+s-\rho)/2=-(\beta-2\alpha)/(2\alpha)$,
\[
BT^{1+s-\rho}\asymp B^{\rho-s}\mathcal F^{(1+s-\rho)/2}=\Bigl\{\frac B{\mathcal F^{(\beta-2\alpha)/\{2(\beta-\alpha)\}}}\Bigr\}^{(\beta-\alpha)/\alpha}\to0
\]
by~\eqref{eq:sgd-batch-range}. Theorem~\ref{cor:sgd-interior} with $a=0$ and $r=r_\star$ then shows that $2BT^{1+s}L^{\rm SGD}_{n,T}\to G_{0,r_\star}$ uniformly on $\mathcal E$ in probability. As $\eta_\star\in\operatorname{int}\mathcal E$, it follows that
\[
2B^{-s}\mathcal F^{(1+s)/2}\min_{\eta\in\mathcal E}L^{\rm SGD}_{n,T}(\eta)\to r_\star^{-(1+s)/2}\min_{\mathcal E}G_{0,r_\star}=r_\star^{-(1+s)/2}G_{0,r_\star}(\eta_\star)
\]
in probability, and every minimizer of the loss of a single run over $\mathcal E$ converges in probability to $\eta_{0,r_\star}=\eta_\star$. By Step~2, these allocations are compute-optimal. They exist: as $B=o(\mathcal F^{1/2})$ by~\eqref{eq:sgd-batch-range}, $n=\lfloor(\mathcal F/r_\star)^{1/2}\rfloor$ and $T=\lfloor(r_\star\mathcal F)^{1/2}/B\rfloor$ satisfy $T\to\infty$, $nBT\le\mathcal F$, $nBT\sim\mathcal F$ and $BT/n\to r_\star$.

Conversely, let $n$ and $T$ be compute-optimal. By comparison with one of the allocations above,
\[
2B^{-s}\mathcal F^{(1+s)/2}\min_{\eta\in\mathcal E}L^{\rm SGD}_{n,T}(\eta)\le r_\star^{-(1+s)/2}G_{0,r_\star}(\eta_\star)+o_{\mathbb P}(1).
\]
Step~2 shows that the left-hand side tends to infinity in probability along every subsequence with $T\ge cn^\alpha$, so $T/n^\alpha\to0$ and~\eqref{eq:sgd-compute-lower} holds. The deterministic factor on its right is then at most $r_\star^{-(1+s)/2}G_{0,r_\star}(\eta_\star)+o(1)$. This factor is the product of $(\mathcal F/nBT)^{(1+s)/2}\ge1$ and the minimum over $\eta$, which is at least $r_\star^{-(1+s)/2}G_{0,r_\star}(\eta_\star)$ by Step~1. Thus $nBT/\mathcal F\to1$, and this minimum tends to $r_\star^{-(1+s)/2}G_{0,r_\star}(\eta_\star)$. As a function of $r$, the minimum is continuous, because for $r$ in a compact subset of $(0,\infty)$, $r^{-(1+s)/2}G_{0,r}(\eta)\to\infty$ as $\eta\to0$ or $\eta\to2$, uniformly in $r$. It tends to infinity as $r\to\infty$ and as $r\to0$, being at least $cr^{(1-s)/2}$ and, since $\mathcal V(\eta)\ge\frac12\eta\|w^\star\|^2$, at least $cr^{-(1+s)/2}$. By Step~1, it is smallest exactly at $r=r_\star$, so $BT/n\to r_\star$. Hence every compute-optimal allocation has $nBT\sim\mathcal F$ and $BT/n\to r_\star$, and the first part shows that its minimizers converge in probability to $\eta_\star$.

Finally, compute-optimal $n$ and $T$ thus have $BT^{1+s-\rho}+BT/n\to r_\star<\infty$, so Corollary~\ref{cor:sgd-phases} shows that SGD does not reduce to population GD. Now let $nBT\le\mathcal F$. If $\beta\le2\alpha$, then $BT^{1+s-\rho}\ge B$. If $\beta>2\alpha$, $BT/n\le C$ and $BT^{1+s-\rho}\le C$, then $B^{(\rho-s)/(\rho-1-s)}\le CBT\le C\mathcal F^{1/2}$, that is, $B\le C\mathcal F^{(\beta-2\alpha)/\{2(\beta-\alpha)\}}$. Hence if $\beta\le2\alpha$, or if $\beta>2\alpha$ and $B/\mathcal F^{(\beta-2\alpha)/\{2(\beta-\alpha)\}}\to\infty$, then $BT^{1+s-\rho}+BT/n\to\infty$, and Corollary~\ref{cor:sgd-phases} shows that SGD reduces to population GD whenever $T/n^\alpha\to0$. Apart from the critical case, \eqref{eq:sgd-batch-range} therefore contains all the batch sizes $B\to\infty$ for which compute-optimal SGD does not reduce to population GD.
\end{proof}

\subsection{Vanishing learning rates}\label{app:sgd-small}

With label noise, the learning rates of Theorems~\ref{thm:sgd-constant-curve} and~\ref{thm:sgd-easy} tend to zero. The terms with at least one factor $\Delta_t$ are then small. Proposition~\ref{prop:sgd-weak-decomp} below decomposes the loss of a single run into the GD loss, the label-noise term and a remainder, and gives conditions under which the remainder is negligible. At vanishing learning rates, GD is close to gradient flow (Proposition~\ref{prop:sgd-weak-gd}).

\paragraph{Setting.} In this subsection and in Appendices~\ref{app:sgd-constant-proofs} and~\ref{app:sgd-easy-proof}, $\sigma^2>0$ is fixed and $X=[x_-,x_+]\subset(0,\infty)$. The learning rates $\eta_t(1)\ge0$ are deterministic, and $\eta_t(x)=x\eta_t(1)$ for $x\in X$ and $0\le t<T$. We write
\[
H:=\eta_{0:T}(1),\qquad\nu:=\max_{t<T}\eta_t(1),
\]
and assume that $\nu\to0$, $H\to\infty$ and $H/n^\alpha\to0$, while the batch size $B\ge1$ may depend on $n$. So Lemma~\ref{lem:sgd-sketch} applies at this $H$, and we write $\mathcal A_n$ for its event. For large $n$, $\nu\le1$, so Lemma~\ref{lem:sgd-clock} applies to the learning rates $\eta_t(1)$. We write $\mathcal K$ for its kernel and
\[
\mathcal K_T:=\sum_{t<T}\mathcal K(T,t)=\sum_{t<T}\eta_t(1)^2\,k_s(\eta_{t+1:T}(1)).
\]
Constants may depend on $\alpha$, $\beta$, $\sigma^2$, $X$ and $\lambda_+$, but not on $B$.

For derivatives in $x$, let
\[
U:=\{x\in\mathbb C:\operatorname{dist}(x,X)<x_-/2\},\qquad U':=\{x\in\mathbb C:\operatorname{dist}(x,X)<x_-/4\}.
\]
On $U$, $\Re x\ge x_-/2$ and $|x|\le2x_+$. For $x\in U$, $\eta_t(x)=x\eta_t(1)$ defines complex learning rates, and we use $D_t$ and $D_{t:r}$ of~\eqref{eq:sgd-propagators} and the expansion of Appendix~\ref{app:sgd-chaos} with $r_0=-b$. Its term without factors $\Delta_t$ is $r^{[0]}_t=-D_{0:t}b+\zeta_t$, where
\[
\zeta_t:=\sum_{u<t}\eta_u(x)D_{u+1:t}A_n\xi_u
\]
is the accumulated label noise. When $\eta_t(1)\equiv\nu$, $\zeta_T$ is $\zeta_T(\nu x)$ of~\eqref{eq:sgd-label-response}.

The complex learning rates $\eta_t(x)$, $x\in U$, are small, so each step still contracts the residual, by the computation that gave~\eqref{eq:sgd-scalar-contraction}. The next lemma records this, together with bounds on two sums over the steps that appear below.

\begin{lemma}\label{lem:sgd-weak-scalar}
For large $n$, on $\mathcal A_n$, for all $x\in U$, $0\le\lambda\le\lambda_+$ and $t\le r\le T$:
\begin{enumerate}[label=(\alph*),leftmargin=*,itemsep=0pt,topsep=0pt]
\item $|1-\eta_t(x)\lambda|^2\le e^{-(x_-/2)\eta_t(1)\lambda}$. Hence $|D_{t:r}|^2\preceq e^{-(x_-/2)\eta_{t:r}(1)A_n}$ and $\tr(A_n^2|D_{t:r}|^2)\le Ck_s(\eta_{t:r}(1))$.
\item $\sum_{t<T}\eta_t(1)e^{-(x_-/2)\eta_{0:t}(1)\lambda}\le C(\lambda+H^{-1})^{-1}$ and $\sum_{t<T}\eta_t(1)\,\lambda\,e^{-(x_-/2)\eta_{t+1:T}(1)\lambda}\le C$.
\end{enumerate}
\end{lemma}

\begin{proof}
For (a), we use the inequality $|1-z\lambda|^2\le1-\lambda(2\Re z-|z|^2\lambda_+)$ of Appendix~\ref{app:sgd-spectral} with $z=\eta_t(x)$. As $2\Re z\ge\eta_t(1)x_-$ and $|z|^2\le4x_+^2\nu\,\eta_t(1)$, we get $|1-\eta_t(x)\lambda|^2\le1-\eta_t(1)\lambda(x_--4\nu x_+^2\lambda_+)$, which is at most $1-\eta_t(1)\lambda x_-/2\le e^{-(x_-/2)\eta_t(1)\lambda}$ once $\nu\le x_-/(8x_+^2\lambda_+)$. The $D_u$ commute, so $|D_{t:r}|^2=\prod_{t\le u<r}|D_u|^2\preceq e^{-(x_-/2)\eta_{t:r}(1)A_n}$, and~\eqref{eq:sgd-trace-envelope} with $p=2$ and $u=(x_-/2)\eta_{t:r}(1)$ gives the trace bound.

For (b), we apply Lemma~\ref{lem:sgd-clock}(a). With $\phi(u)=e^{-(x_-/2)u\lambda}$ and the forward sum, the first sum is at most $\nu+\min\{H,2/(x_-\lambda)\}$, which is at most $C(\lambda+H^{-1})^{-1}$, as $\nu\le1$ and $\lambda\le\lambda_+$. With $\phi(u)=\lambda e^{-(x_-/2)u\lambda}$, the second sum is at most $\nu\lambda_++2/x_-$.
\end{proof}

Let
\[
\Theta:=\langle b,e^{-(x_-/4)HA_n}b\rangle .
\]
As $b$ is real, Lemma~\ref{lem:sgd-weak-scalar}(a) shows that on $\mathcal A_n$, for large $n$, all $x\in U$ and all $t\le T$,
\begin{equation}\label{eq:sgd-weak-residual}
\|D_{0:t}b\|^2=\langle b,|D_{0:t}|^2b\rangle\le\langle b,e^{-(x_-/2)\eta_{0:t}(1)A_n}b\rangle .
\end{equation}
In particular, $\Theta$ bounds $\|D_{0:t}b\|^2$ at every step $t$ with $\eta_{0:t}(1)\ge H/2$.

\begin{proposition}[Decomposition at vanishing learning rates]\label{prop:sgd-weak-decomp}
In the setting of this subsection, define $R_n(x)$ for $x\in U$ by
$
\langle r_T,r_T\rangle=\langle b,D_{0:T}^2b\rangle+\langle\zeta_T,\zeta_T\rangle+R_n(x).
$
On $\mathcal A_n$, for large $n$ and all $x\in U$:
\begin{enumerate}[label=(\alph*),leftmargin=*,itemsep=0pt,topsep=0pt]
\item $\|D_{0:T}b\|^2\le\Theta$ and
\[
\E_W\|\zeta_T\|^2=\frac{\sigma^2}B\sum_{t<T}|\eta_t(x)|^2\tr\bigl(A_n^2|D_{t+1:T}|^2\bigr)\le\frac{C\mathcal K_T}B,
\]
and the bound on $\|D_{0:T}b\|^2$ and the bound on the sum also hold with $\Sigma$ in place of $A_n$, including in the factors $D_{t:r}$ and in $\Theta$.
\item The sum $r_T-r_T^{[0]}$ of the terms of $r_T$ with at least one factor $\Delta_t$ satisfies
\[
\E_W\|r_T-r_T^{[0]}\|^2\le\frac{C\nu}B\Bigl\{\Theta+\frac{\mathcal K_T}B+H^{-(1+s)}\ell_\rho(H)\Bigr\}.
\]
\item The remainder satisfies
\[
\E_W|R_n(x)|\le C\Bigl(\frac{\nu\Theta}{BH}\Bigr)^{1/2}+C\Bigl\{\Bigl(\Theta+\frac{\mathcal K_T}B\Bigr)\E_W\|r_T-r_T^{[0]}\|^2\Bigr\}^{1/2}+\E_W\|r_T-r_T^{[0]}\|^2 .
\]
\end{enumerate}
Suppose moreover that $\Theta=O_{\mathbb P}(H^{-\rho})$ and
\begin{equation}\label{eq:sgd-small-condition}
\frac{\nu}{BH}\bigl\{1+H^{-s}\ell_\rho(H)\bigr\}=o\Bigl(H^{-\rho}+\frac{\mathcal K_T}B\Bigr).
\end{equation}
Then $\sup_{U'}|R_n|$ and $\sup_{U'}|\E_WR_n|$ are $o_{\mathbb P}(H^{-\rho}+\mathcal K_T/B)$, and so is every derivative of $R_n$ and of $\E_WR_n$, uniformly on $X$.
\end{proposition}

\begin{proof}
The difference $r_T-r_T^{[0]}=\sum_{k\ge1}r_T^{[k]}$ collects the terms with at least one factor $\Delta_t$. Because $D_{0:T}$ is a polynomial in $A_n$, $\langle D_{0:T}b,D_{0:T}b\rangle=\langle b,D_{0:T}^2b\rangle$. Expanding $\langle r_T,r_T\rangle$ with $r_T^{[0]}=-D_{0:T}b+\zeta_T$ then gives
\begin{equation}\label{eq:sgd-weak-remainder}
R_n(x)=-2\langle D_{0:T}b,\zeta_T\rangle+2\langle r_T^{[0]},r_T-r_T^{[0]}\rangle+\langle r_T-r_T^{[0]},r_T-r_T^{[0]}\rangle .
\end{equation}

\medskip
\noindent\textbf{Step 1: The GD residual and the accumulated label noise.} With $\eta_{0:T}(1)=H$, \eqref{eq:sgd-weak-residual} gives $\|D_{0:T}b\|^2\le\Theta$. For a deterministic complex vector $a$, $\E|\langle a,\xi_t\rangle|^2=\sigma^2B^{-1}\|a\|^2$, and the label noises of different steps are independent and centered. The summands of $\zeta_t$ are therefore uncorrelated, and Lemma~\ref{lem:sgd-weak-scalar}(a) gives, for $t\le T$,
\begin{equation}\label{eq:sgd-weak-label}
\E_W\|\zeta_t\|^2=\frac{\sigma^2}B\sum_{u<t}|\eta_u(x)|^2\tr\bigl(A_n^2|D_{u+1:t}|^2\bigr)\le\frac CB\sum_{u<t}\mathcal K(t,u).
\end{equation}
At $t=T$, this is the bound on $\E_W\|\zeta_T\|^2$. As~\eqref{eq:sgd-trace-envelope} holds for $\Sigma$, the same arguments give the bound on $\|D_{0:T}b\|^2$ and the bound on the sum with $\Sigma$ in place of $A_n$.

For the first term of~\eqref{eq:sgd-weak-remainder}, as each $D_{t+1:T}A_n$ is a polynomial in $A_n$,
\[
\langle D_{0:T}b,\zeta_T\rangle=\sum_{t<T}\eta_t(x)\bigl\langle A_nD_{t+1:T}D_{0:T}b,\xi_t\bigr\rangle
\]
has uncorrelated terms. By Lemma~\ref{lem:sgd-weak-scalar}(a) and $\eta_t(1)^2\le\nu\eta_t(1)$,
\[
\begin{aligned}
\E_W|\langle D_{0:T}b,\zeta_T\rangle|^2
&\le\frac{C\nu}B
\Bigl\langle b,A_ne^{-(x_-/2)HA_n}\sum_{t<T}\eta_t(1)
A_ne^{-(x_-/2)\eta_{t+1:T}(1)A_n}b\Bigr\rangle\\
&\le\frac{C\nu}B
\langle b,A_ne^{-(x_-/2)HA_n}b\rangle,
\end{aligned}
\]
where the second inequality is Lemma~\ref{lem:sgd-weak-scalar}(b) in the eigenbasis of $A_n$. As
\[
\lambda e^{-(x_-/2)H\lambda}\le CH^{-1}e^{-(x_-/4)H\lambda},
\]
the right-hand side is at most $C\nu\Theta/(BH)$.

\medskip
\noindent\textbf{Step 2: The terms with factors $\Delta_t$.} Recall that $e_k(t)=\E_W\|r^{[k]}_t\|^2$. By~\eqref{eq:sgd-chaos-energy}, $|\eta_u(x)|^2\le4x_+^2\eta_u(1)^2$ and Lemma~\ref{lem:sgd-weak-scalar}(a), there is $C$ with $e_k\le(C/B)\mathcal Ke_{k-1}$ for $k\ge1$. Lemma~\ref{lem:sgd-clock}(c) then gives $e_k\le(C/B)^k(C_1\nu)^{k-1}\mathcal Ke_0$. For large $n$, $C_1C\nu/B\le\frac12$, and the geometric series and Lemma~\ref{lem:sgd-orthogonal}(a) give
\[
\E_W\|r_T-r_T^{[0]}\|^2=\sum_{k\ge1}e_k(T)\le\frac{2C}B\,(\mathcal Ke_0)(T).
\]
As $\zeta_t$ is centered, $e_0(t)=\|D_{0:t}b\|^2+\E_W\|\zeta_t\|^2$, and we bound the two corresponding terms of $(\mathcal Ke_0)(T)$ separately.

For the GD term, we split the sum at $\eta_{0:t}(1)=H/2$. By~\eqref{eq:sgd-weak-residual}, the steps with $\eta_{0:t}(1)\ge H/2$ have $\|D_{0:t}b\|^2\le\Theta$, and their total weight is at most $C\nu$ by Lemma~\ref{lem:sgd-clock}(b). The other steps have $\eta_{t+1:T}(1)\ge H-H/2-\nu\ge H/4$, so their weights $\mathcal K(T,t)$ are at most $CH^{-(1+s)}\eta_t(1)^2$. It remains to bound $\sum_{t<T}\eta_t(1)^2\|D_{0:t}b\|^2$. On $\mathcal A_n$, \eqref{eq:sgd-sandwich} with $\|E_{n,H}\|_{\op}\le\frac12$ and~\eqref{eq:regularized-vector-scale} give
\[
\langle b,(A_n+H^{-1}I)^{-1}b\rangle\le2\langle b,(\Sigma+H^{-1}I)^{-1}b\rangle\le C\ell_\rho(H).
\]
So by Lemma~\ref{lem:sgd-weak-scalar} in the eigenbasis of $A_n$,
\[
\sum_{t<T}\eta_t(1)^2\|D_{0:t}b\|^2
\le\nu\Bigl\langle b,
\sum_{t<T}\eta_t(1)e^{-(x_-/2)\eta_{0:t}(1)A_n}b\Bigr\rangle
\le C\nu\langle b,(A_n+H^{-1}I)^{-1}b\rangle
\le C\nu\ell_\rho(H),
\]
and the other steps contribute at most $C\nu H^{-(1+s)}\ell_\rho(H)$. Hence the GD term of $(\mathcal Ke_0)(T)$ is at most $C\nu\{\Theta+H^{-(1+s)}\ell_\rho(H)\}$. For the label-noise term, \eqref{eq:sgd-weak-label} and Lemma~\ref{lem:sgd-clock}(c) give
\[
\sum_{t<T}\mathcal K(T,t)\,\E_W\|\zeta_t\|^2\le\frac CB\sum_{u<t<T}\mathcal K(T,t)\mathcal K(t,u)\le\frac{C\nu\mathcal K_T}B .
\]
Together, these bounds give the bound on $\E_W\|r_T-r_T^{[0]}\|^2$.

For~(c), \eqref{eq:sgd-weak-remainder}, $|\langle a,a'\rangle|\le\|a\|\|a'\|$ and the Cauchy--Schwarz inequality for $\E_W$ give
\[
\E_W|R_n(x)|\le2\bigl(\E_W|\langle D_{0:T}b,\zeta_T\rangle|^2\bigr)^{1/2}+2\bigl(\E_W\|r_T^{[0]}\|^2\,\E_W\|r_T-r_T^{[0]}\|^2\bigr)^{1/2}+\E_W\|r_T-r_T^{[0]}\|^2 .
\]
Step~1 bounds the first term, and by Steps~1 and~2, $\E_W\|r_T^{[0]}\|^2=e_0(T)\le\Theta+C\mathcal K_T/B$.

Under the additional assumptions, $\Theta+\mathcal K_T/B=O_{\mathbb P}(H^{-\rho}+\mathcal K_T/B)$. As also $\nu\to0$ and $B\ge1$, the terms with $\Theta$ and $\mathcal K_T/B$ in the bound on $\E_W\|r_T-r_T^{[0]}\|^2$ are $o_{\mathbb P}(H^{-\rho}+\mathcal K_T/B)$. The last term there is $C\nu(BH)^{-1}H^{-s}\ell_\rho(H)$, which is $o(H^{-\rho}+\mathcal K_T/B)$ by~\eqref{eq:sgd-small-condition}. With $\Theta=O_{\mathbb P}(H^{-\rho})$, the same condition gives $\nu\Theta/(BH)=o_{\mathbb P}((H^{-\rho}+\mathcal K_T/B)^2)$. Each of the three terms in the bound on $\E_W|R_n(x)|$ is therefore $o_{\mathbb P}(H^{-\rho}+\mathcal K_T/B)$, and these bounds do not depend on $x\in U$. Hence $\sup_U\E_W|R_n|=o_{\mathbb P}(H^{-\rho}+\mathcal K_T/B)$.

Since $R_n$ is a polynomial in $x$ and $U'$ is at distance $x_-/4$ from $\mathbb C\setminus U$, \eqref{eq:sgd-subharmonic} gives the same bound for $\E_W\sup_{U'}|R_n|$. The conditional Markov inequality and $\mathbb P(\mathcal A_n)\to1$ then give the claim for $R_n$, and $|\E_WR_n|\le\E_W|R_n|$ gives it for $\E_WR_n$. By~\eqref{eq:sgd-cauchy-derivative} with $U'$ in place of $U$ and $J=X$, the bounds also hold for every derivative, uniformly on $X$.
\end{proof}

We compare the GD term $\langle b,D_{0:T}^2b\rangle$ of Proposition~\ref{prop:sgd-weak-decomp} with gradient flow, one eigenvalue at a time. For large $n$, $x\eta_u(1)\lambda\le\frac12$ for all $x\in X$ and $0\le\lambda\le\lambda_+$, so~\eqref{eq:sgd-product-exp} with the learning rates $x\eta_u(1)$ for $t\le u<r$ and the bound $\sum_{t\le u<r}\eta_u(1)^2\le\nu\eta_{t:r}(1)$ give, for $t\le r\le T$,
\begin{equation}\label{eq:sgd-flow-compare}
0\le e^{-2\eta_{t:r}(x)\lambda}-\prod_{t\le u<r}(1-x\eta_u(1)\lambda)^2\le2x^2\lambda^2\nu\,\eta_{t:r}(1)\,e^{-2\eta_{t:r}(x)\lambda}.
\end{equation}

\begin{proposition}\label{prop:sgd-weak-gd}
In the setting of this subsection, on $\mathcal A_n$, for large $n$,
\[
\sup_{x\in X}\bigl|\langle b,D_{0:T}^2b\rangle-\langle b,e^{-2\eta_{0:T}(x)A_n}b\rangle\bigr|\le C\nu\Theta,
\]
and the same holds with $\Sigma$ in place of $A_n$, also in $\Theta$. Let $\psi$ be analytic on $\{\Re y>0\}$, and suppose that $\sup_{y\in[y_-,y_+]}|H^\rho\langle b,e^{-2yHA_n}b\rangle-\psi(y)|\to0$ in probability for all $0<y_-\le y_+$. Then for every $k$, $H^\rho\langle b,D_{0:T}^2b\rangle\to\psi(x)$ in probability in $C^k(X)$.
\end{proposition}

\begin{proof}
Let $x\in X$ be real and $0\le\lambda\le\lambda_+$. By~\eqref{eq:sgd-flow-compare} with $t=0$ and $r=T$, and $ve^{-v}\le1$,
\[
0\le e^{-2\eta_{0:T}(x)\lambda}-\prod_{t<T}(1-x\eta_t(1)\lambda)^2\le2\nu\,x\lambda\,(\eta_{0:T}(x)\lambda)\,e^{-2\eta_{0:T}(x)\lambda}\le C\nu\,e^{-x_-H\lambda}.
\]
The first claim follows by summing over the spectrum, since $e^{-x_-H\lambda}\le e^{-(x_-/4)H\lambda}$. The same holds for $\Sigma$, whose eigenvalues also lie in $[0,\lambda_+]$.

Under the assumption, $\Theta=\langle b,e^{-2(x_-/8)HA_n}b\rangle=O_{\mathbb P}(H^{-\rho})$, by the case $y_-=y_+=x_-/8$. Since $\eta_{0:T}(x)/H=x$, the assumption also shows that $H^\rho\langle b,e^{-2\eta_{0:T}(x)A_n}b\rangle=\psi(x)+o_{\mathbb P}(1)$ uniformly on $X$. The first claim gives the convergence in $C(X)$, because $\nu\to0$.

For the derivatives, $H^\rho\langle b,D_{0:T}^2b\rangle-\psi(x)$ is analytic on $U'$. By Proposition~\ref{prop:sgd-weak-decomp}, $|\langle b,D_{0:T}^2b\rangle|\le\|D_{0:T}b\|^2\le\Theta$ on $U'$. As the closure of $U'$ is a compact subset of $\{\Re y>0\}$, $H^\rho\langle b,D_{0:T}^2b\rangle-\psi(x)$ is bounded on $U'$ by $H^\rho\Theta+\sup_{U'}|\psi|=O_{\mathbb P}(1)$, and~\eqref{eq:sgd-analytic} gives the convergence in $C^k(X)$.
\end{proof}

\subsection{Label noise at constant learning rates}\label{app:sgd-constant-proofs}

\begin{figure}[t]
\centering
\includegraphics[width=\linewidth]{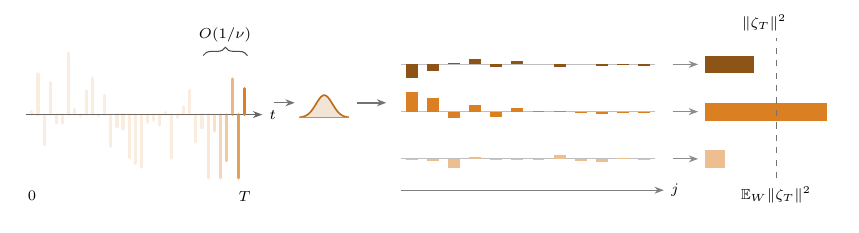}
\caption{Label noise at a constant learning rate and a large enough width ($\alpha=2$). Left: the label noise injected at step $t$ along a leading eigenvector of $A_n$ in one run. Earlier noise is drawn fainter because it is damped by $(I-\nu xA_n)^{T-1-t}$. The noise of the last $O(1/\nu)$ steps sums to a Gaussian. Middle: the components of $\zeta_T$ along the eigenvectors of $A_n$ in three single runs. Right: $\|\zeta_T\|^2$ fluctuates.}
\label{fig:sgd-constant-scheme}
\end{figure}

We prove~\eqref{eq:sgd-constant-mean}, Proposition~\ref{prop:sgd-weak} and Theorems~\ref{thm:sgd-constant-curve} and~\ref{thm:sgd-constant-obstruction}. By Proposition~\ref{prop:sgd-weak-decomp}, the loss of a single run is asymptotically the GD loss plus half the squared norm of the accumulated label noise $\zeta_T$. The component of $\zeta_T$ along an eigenvector of $A_n$ has second moment proportional to the eigenvalue. The eigenvalues have a finite sum, so most of $\|\zeta_T\|^2$ comes from a fixed number of leading eigenvectors (Figure~\ref{fig:sgd-constant-scheme}). Hence $\|\zeta_T\|^2$ does not concentrate, as we show in Proposition~\ref{prop:sgd-weak-energy}, and at the learning rates of Theorem~\ref{thm:sgd-constant-curve} neither does the loss of a single run. Direct tuning at a comparable width then beats transfer with probability bounded away from zero, and transfer is not fast (Theorem~\ref{thm:sgd-constant-obstruction}).

\paragraph{Setting.} We use the setting of Appendix~\ref{app:sgd-small} with $\eta_t(1)\equiv\nu$, so that $\eta_t(x)=\nu x$, $H=\nu T$ and $D_t=D(\nu x)$, and assume~\eqref{eq:sgd-window} for $\eta_{0:T}(1)=\nu T$. In particular, $\nu T/n^\alpha\to0$.

By Lemma~\ref{lem:sgd-clock}(b), $\mathcal K_T=\nu^2\sum_{\ell<T}k_s(\nu\ell)$ is at most $C\nu$, so Proposition~\ref{prop:sgd-weak-decomp}(a) shows that $\E_W\|\zeta_T\|^2$ is at most of order $\sigma^2\nu/B$. Proposition~\ref{prop:sgd-weak-energy} below shows that $\frac{B}{\sigma^2\nu}\|\zeta_T\|^2$ converges to a functional of the following process.

\begin{lemma}\label{lem:sgd-ou}
Let $\mathbb B_1,\mathbb B_2,\dots$ be independent standard Brownian motions, and let
\[
Y_{x,j}:=\lambda_j^{1/2}x^2\int_0^\infty e^{-xu}\,\mathbb B_j(u)\,du,\qquad\Re x>0 .
\]
Almost surely, every $Y_{x,j}$ is analytic in $x$ on $\{\Re x>0\}$, and $\sum_jY_{x,j}^2$ converges uniformly on $U'$, so it is analytic on $U'$. On $(0,\infty)$, $Y_x:=\sum_jY_{x,j}e_j$ is a centered Gaussian process in $\ell^2$ with $\Cov(Y_x,Y_y)=\frac{xy}{x+y}\Sigma$. In particular, $Y_{x,j}\sim\cN(0,\lambda_jx/2)$. For each $x>0$, $\E\|Y_x\|^2=\frac12x\tr\Sigma$, $\operatorname{Var}\|Y_x\|^2=\frac12x^2\tr(\Sigma^2)>0$, and $\|Y_x\|^2\ge Y_{x,1}^2>0$ almost surely.
\end{lemma}

\begin{proof}
Fix $j$. Almost surely, $\mathbb B_j(u)/(1+u)$ is bounded, so the integral defining $Y_{x,j}$ converges absolutely and locally uniformly on $\{\Re x>0\}$, and $Y_{x,j}$ is analytic there. On $U'$, $\Re x\ge3x_-/4$ and $|x|\le2x_+$, so
\[
\sup_{U'}|Y_{x,j}|\le4\lambda_j^{1/2}x_+^2\int_0^\infty e^{-3x_-u/4}|\mathbb B_j(u)|\,du .
\]
By the Cauchy--Schwarz inequality, its second moment is at most $C\lambda_j$. Hence $\E\sum_j\sup_{U'}|Y_{x,j}|^2\le C\tr\Sigma<\infty$, so the series $\sum_jY_{x,j}^2$ converges uniformly on $U'$ almost surely, and its limit is analytic.

For real $x,y>0$, $Y_{x,j}$ is a limit of linear functionals of $\mathbb B_j$, so $(Y_{x,j})_x$ is a centered Gaussian process. With $\min(u,v)=\int_0^\infty\mathbf 1\{\tau<u\}\mathbf 1\{\tau<v\}\,d\tau$,
\[
\E Y_{x,j}Y_{y,j}=\lambda_jx^2y^2\int_0^\infty\!\!\int_0^\infty e^{-xu-yv}\min(u,v)\,du\,dv
=\lambda_jx^2y^2\int_0^\infty\frac{e^{-x\tau}}x\cdot\frac{e^{-y\tau}}y\,d\tau
=\lambda_j\frac{xy}{x+y}.
\]
The $\mathbb B_j$ are independent, so this is the stated covariance of $Y$, and the remaining claims follow from $Y_{x,j}\sim\cN(0,\lambda_jx/2)$.
\end{proof}

\begin{proposition}[The label-noise term at constant learning rates]\label{prop:sgd-weak-energy}
Let $F_n(x):=\frac{B}{\sigma^2\nu}\langle\zeta_T,\zeta_T\rangle$ for $x\in U$. For every $k$:
\begin{enumerate}[label=(\alph*),leftmargin=*,itemsep=0pt,topsep=0pt]
\item $\E_WF_n\to\frac12x\tr\Sigma$ in probability in $C^k(X)$.
\item $F_n\Rightarrow\|Y_\cdot\|^2$ in distribution in $C^k(X)$, with $Y$ of Lemma~\ref{lem:sgd-ou}.
\end{enumerate}
\end{proposition}

\begin{proof}
For (a), the summands of $\zeta_T$ are uncorrelated, so
\[
\E_W\langle\zeta_T,\zeta_T\rangle
=\sigma^2B^{-1}(\nu x)^2\sum_{\ell<T}\tr(A_n^2D(\nu x)^{2\ell}).
\]
As $I-D(\nu x)^2=\nu xA_n(2I-\nu xA_n)$, summing the geometric series gives
\[
\E_WF_n(x)=x\tr\bigl[A_n(2I-\nu xA_n)^{-1}(I-D(\nu x)^{2T})\bigr],\qquad x\in U .
\]
On $\mathcal A_n$ and for $x\in U'$, $|\tr[A_n(2I-\nu xA_n)^{-1}]-\frac12\tr A_n|=|\tr[\nu xA_n^2\{2(2I-\nu xA_n)\}^{-1}]|\le C\nu\tr A_n$. Lemma~\ref{lem:sgd-weak-scalar}(a) and~\eqref{eq:sgd-trace-envelope} with $p=1$ also give
\[
\bigl|\tr[A_n(2I-\nu xA_n)^{-1}D(\nu x)^{2T}]\bigr|\le C\tr(A_ne^{-(x_-/2)\nu TA_n})\le C(1+(x_-/2)\nu T)^{-s}.
\]
Since $\tr A_n\to\tr\Sigma$ in probability (proof of Proposition~\ref{prop:sgd-exact}), $\sup_{U'}|\E_WF_n(x)-\frac12x\tr\Sigma|\to0$ in probability, and~\eqref{eq:sgd-cauchy-derivative} gives (a).

For (b), we prove tightness and then the convergence of the finite-dimensional distributions.

On $\mathcal A_n$ and for large $n$, \eqref{eq:sgd-subharmonic} for the polynomial $F_n$ and Proposition~\ref{prop:sgd-weak-decomp} give
\[
\E_W\sup_{U'}|F_n|\le C\sup_U\E_W|F_n|\le C\sup_U\frac{B}{\sigma^2\nu}\E_W\|\zeta_T\|^2\le\frac{C\mathcal K_T}\nu\le C .
\]
As $\mathbb P(\mathcal A_n)\to1$, it follows that $\sup_{U'}|F_n|=O_{\mathbb P}(1)$. By~\eqref{eq:sgd-cauchy-derivative}, the restrictions to $X$ of the analytic functions on $U'$ that are bounded by a fixed constant are bounded in $C^{k+1}(X)$, so the Arzel\`a--Ascoli theorem shows that they form a relatively compact subset of $C^k(X)$. The laws of $F_n|_X$ are thus tight in $C^k(X)$.

Fix finitely many points $x_i\in X$. We first keep only the first $J$ coordinates of $\zeta_T$, and then let $J\to\infty$. For $J\ge1$, let
\[
F_n^J(x_i):=\frac{B}{\sigma^2\nu}\sum_{j\le J}\langle e_j,\zeta_T(\nu x_i)\rangle^2 .
\]
Fix $J$. Given the sketch and all inputs, the vector
\[
V_n:=(\sigma^2\nu/B)^{-1/2}\bigl(\langle e_j,\zeta_T(\nu x_i)\rangle\bigr)_{j\le J,\,i}
\]
is linear in the label noise, hence centered Gaussian. As $\xi_t$ has conditional covariance $\sigma^2B^{-1}\hat G_t$, the covariance of $V_n$ is
\[
\mathsf K_n[(j,i),(j',i')]=\nu x_ix_{i'}\sum_{t<T}\bigl\langle A_nD(\nu x_i)^{T-1-t}e_j,\hat G_tA_nD(\nu x_{i'})^{T-1-t}e_{j'}\bigr\rangle .
\]
We show that $\mathsf K_n$ converges in probability to the covariance $\mathsf K$ of $(Y_{x_i,j})_{j,i}$, which by Lemma~\ref{lem:sgd-ou} is given by
\[
\mathsf K[(j,i),(j',i')]:=\lambda_j\frac{x_ix_{i'}}{x_i+x_{i'}}\ \text{ if }j=j',\qquad\mathsf K[(j,i),(j',i')]:=0\ \text{ if }j\ne j' .
\]
Write $\hat G_t=I+\Delta_t$. As $I-D(\nu x_i)D(\nu x_{i'})=\nu A_n(x_i+x_{i'}-\nu x_ix_{i'}A_n)$, summing the geometric series over $t$ shows that the part of $\mathsf K_n$ with $I$ equals
\[
x_ix_{i'}\bigl\langle e_j,A_n(x_i+x_{i'}-\nu x_ix_{i'}A_n)^{-1}\{I-(D(\nu x_i)D(\nu x_{i'}))^T\}e_{j'}\bigr\rangle .
\]
On $\mathcal A_n$ and for large $n$, $\|A_n(x_i+x_{i'}-\nu x_ix_{i'}A_n)^{-1}-A_n/(x_i+x_{i'})\|_{\op}\le C\nu$ and $\|A_n-\Sigma\|_{\op}\le n^{-1/4}$, so $x_ix_{i'}\langle e_j,A_n(x_i+x_{i'}-\nu x_ix_{i'}A_n)^{-1}e_{j'}\rangle\to\mathsf K[(j,i),(j',i')]$. Moreover, $0\le(1-\nu x_i\lambda)^T(1-\nu x_{i'}\lambda)^T\le e^{-2x_-\nu T\lambda}$ for $0\le\lambda\le\lambda_+$, so the part with the $T$th power is at most $\sup_{0\le\lambda\le\lambda_+}C\lambda e^{-2x_-\nu T\lambda}\le C/(\nu T)\to0$ in absolute value. The part of $\mathsf K_n$ with $\Delta_t$ is a sum of independent centered terms. By~\eqref{eq:sgd-noise-moments} and $\|A_n\|_{\op}\le\lambda_+$, its conditional second moment given the sketch is at most
\[
\nu^2x_+^4\frac2B\sum_{t<T}\|A_nD(\nu x_i)^{T-1-t}e_j\|^2\|A_nD(\nu x_{i'})^{T-1-t}e_{j'}\|^2\le C\nu^2\Bigl\langle e_j,A_n^2\sum_{\ell\ge0}D(\nu x_i)^{2\ell}e_j\Bigr\rangle\le C\nu,
\]
where the last step uses $\lambda^2\sum_{\ell\ge0}(1-\nu x_i\lambda)^{2\ell}\le \lambda/(\nu x_i)$. Given the sketch and the inputs, $V_n$ has law $\cN(0,\mathsf K_n)$, and $\mathsf K_n\to\mathsf K$ in probability, so bounded convergence shows that the characteristic functions of $V_n$ converge to that of $\cN(0,\mathsf K)$. Hence $V_n\Rightarrow\cN(0,\mathsf K)$. As $\cN(0,\mathsf K)$ is the law of the centered Gaussian vector $(Y_{x_i,j})_{j,i}$, the continuous mapping theorem gives $(F_n^J(x_i))_i\Rightarrow(\sum_{j\le J}Y_{x_i,j}^2)_i$.

Let $P_{>J}$ be the projection onto $\overline{\operatorname{span}}\{e_j:j>J\}$. For each point $x_i$, on $\mathcal A_n$ and for large $n$, the uncorrelated summands of $\zeta_T(\nu x_i)$ and the same bound on $\lambda^2\sum_\ell(1-\nu x_i\lambda)^{2\ell}$ give
\[
\begin{aligned}
\E_W\{F_n(x_i)-F_n^J(x_i)\}&=\frac{B}{\sigma^2\nu}\E_W\|P_{>J}\zeta_T(\nu x_i)\|^2\\
&=\nu x_i^2\sum_{\ell<T}\tr\bigl(P_{>J}A_n^2D(\nu x_i)^{2\ell}P_{>J}\bigr)\le x_i\tr(P_{>J}A_nP_{>J}),
\end{aligned}
\]
and $\E\tr(P_{>J}A_nP_{>J})=\sum_{j>J}\lambda_j$. Hence $\E[\{F_n(x_i)-F_n^J(x_i)\}\mathbf 1_{\mathcal A_n}]\le x_+\sum_{j>J}\lambda_j$, and the same bound holds for $\E\sum_{j>J}Y_{x_i,j}^2$. Both differences are nonnegative, so by Markov's inequality, they tend to zero in probability as $J\to\infty$, uniformly in large $n$. With the convergence of the truncated coordinates and $\mathbb P(\mathcal A_n^c)\to0$, this gives $(F_n(x_i))_i\Rightarrow(\|Y_{x_i}\|^2)_i$. Together with the tightness of the laws of $F_n|_X$, this proves (b).
\end{proof}

\begin{proof}[Proofs of~\eqref{eq:sgd-constant-mean}, Proposition~\ref{prop:sgd-weak} and Theorem~\ref{thm:sgd-constant-curve}]
We first check the assumptions of Propositions~\ref{prop:sgd-weak-decomp} and~\ref{prop:sgd-weak-gd}. As $k_s(\nu\ell)\ge c$ for $\ell\le1/\nu$, and $T\ge1/\nu$ for large $n$, it follows that $\mathcal K_T\ge c\nu$. So $\mathcal K_T\asymp\nu$. Lemma~\ref{lem:sgd-window} at $H=\nu T$ shows that $\Theta=O_{\mathbb P}((\nu T)^{-\rho})$. Since $\ell_\rho(H)\le H$ for large $H$, the left-hand side of~\eqref{eq:sgd-small-condition} is at most $C(\nu/B)(\nu T)^{-s}=o(\mathcal K_T/B)$. Proposition~\ref{prop:sgd-weak-decomp} then gives, for every $k$,
\begin{equation}\label{eq:sgd-constant-remainder}
\|R_n\|_{C^k(X)}+\|\E_WR_n\|_{C^k(X)}=o_{\mathbb P}\bigl((\nu T)^{-\rho}+\nu/B\bigr).
\end{equation}
For the GD term, $D_{0:T}=D(\nu x)^T$, so $\langle b,D_{0:T}^2b\rangle=2L_{n,T}(\nu x)$ by~\eqref{eq:gd-loss}. By Lemma~\ref{lem:sgd-window}, the assumption of Proposition~\ref{prop:sgd-weak-gd} holds with $\psi(y)=c(\rho) y^{-\rho}$, where $y^{-\rho}$ is the principal branch, so $2(\nu T)^\rho L_{n,T}(\nu x)\to c(\rho) x^{-\rho}$ in probability in every $C^k(X)$. By the definitions of $R_n$ in Proposition~\ref{prop:sgd-weak-decomp} and of $F_n$ in Proposition~\ref{prop:sgd-weak-energy},
\begin{equation}\label{eq:sgd-weak-split}
2L^{\rm SGD}_{n,T}(\nu x)=2L_{n,T}(\nu x)+\frac{\sigma^2\nu}BF_n(x)+R_n(x).
\end{equation}
So~\eqref{eq:sgd-weak-step} holds with this $R_n$, and~\eqref{eq:sgd-constant-remainder} gives the stated bound on $R_n$. Proposition~\ref{prop:sgd-weak-energy}(b) and Lemma~\ref{lem:sgd-ou} give the limit of $\frac{B}{\sigma^2\nu}\|\zeta_T(\nu\,\cdot)\|^2$. Taking $\E_W$ in~\eqref{eq:sgd-weak-split} and using the limit of the GD term, Proposition~\ref{prop:sgd-weak-energy}(a) and~\eqref{eq:sgd-constant-remainder} gives~\eqref{eq:sgd-constant-mean} with $\eta=\nu x$, uniformly over $x\in X$.

For the criterion of Proposition~\ref{prop:sgd-weak}, fix $x\in X$. The ratio of the label-noise scale $\nu/B$ to the GD scale $(\nu T)^{-\rho}$ is $\nu^{\rho+1}T^\rho/B$. Suppose first that $\nu^{\rho+1}T^\rho/B\to0$. Then $R_n(x)$ and $\E_WR_n(x)$ are $o_{\mathbb P}((\nu T)^{-\rho})$ by~\eqref{eq:sgd-constant-remainder}, and so are $\sigma^2\nu B^{-1}F_n(x)$ and $\sigma^2\nu B^{-1}\E_WF_n(x)$, since $F_n(x)$ is tight and $\E_WF_n(x)$ converges in probability. As $2L_{n,T}(\nu x)$ is of order $(\nu T)^{-\rho}$, both $2L^{\rm SGD}_{n,T}(\nu x)$ and $2\bar L^{\rm SGD}_{n,T}(\nu x)$ equal $2L_{n,T}(\nu x)\{1+o_{\mathbb P}(1)\}$, and both ratios tend to one.

Suppose now that $\nu^{\rho+1}T^\rho/B\not\to0$, and pass to a subsequence along which $(B/\nu)(\nu T)^{-\rho}\to a\in[0,\infty)$. Multiplying~\eqref{eq:sgd-weak-split} by $B/\nu$ shows that $B/\nu$ times $2L^{\rm SGD}_{n,T}(\nu x)$, $2\bar L^{\rm SGD}_{n,T}(\nu x)$ and $2L_{n,T}(\nu x)$ converge to $ac(\rho)x^{-\rho}+\sigma^2\|Y_x\|^2$, $ac(\rho)x^{-\rho}+\frac12\sigma^2x\tr\Sigma$ and $ac(\rho)x^{-\rho}$, respectively, the first in distribution and the other two in probability. As $\|Y_x\|^2>0$ almost surely and has positive variance (Lemma~\ref{lem:sgd-ou}), neither $L^{\rm SGD}_{n,T}/\bar L^{\rm SGD}_{n,T}$ nor $L^{\rm SGD}_{n,T}/L_{n,T}$ tends to one in probability.

For Theorem~\ref{thm:sgd-constant-curve}, let $\nu=B^{1/(\rho+1)}T^{-\rho/(\rho+1)}$. Then $\nu\to0$, since $B=o(T^\rho)$. With $\nu T=(BT)^{1/(\rho+1)}$, the assumption of the theorem is~\eqref{eq:sgd-window} for $\eta_{0:T}(1)=\nu T$. The learning rate~\eqref{eq:sgd-constant-family} is $\nu x$, $\nu^{\rho+1}T^\rho/B=1$ and $(\nu T)^\rho=(BT)^{\rho/(\rho+1)}=B/\nu$. By~\eqref{eq:sgd-weak-split},
\[
2(BT)^{\rho/(\rho+1)}L^{\rm SGD}_{n,T}(\nu x)=2(\nu T)^\rho L_{n,T}(\nu x)+\sigma^2F_n(x)+(\nu T)^\rho R_n(x).
\]
In probability in $C^k(X)$, $2(\nu T)^\rho L_{n,T}(\nu x)\to c(\rho) x^{-\rho}$ and $(\nu T)^\rho R_n\to0$, while $\sigma^2F_n\Rightarrow\sigma^2\|Y_\cdot\|^2$ in $C^k(X)$. Slutsky's lemma in the separable Banach space $C^k(X)$ gives~\eqref{eq:sgd-constant-limit}. Taking $\E_W$ instead and using Proposition~\ref{prop:sgd-weak-energy}(a) gives~\eqref{eq:sgd-constant-expected-limit} in probability in $C^k(X)$.
\end{proof}

\begin{proof}[Proof of Theorem~\ref{thm:sgd-constant-obstruction}]
The rescaled loss of the model of width $m$ has a limit in distribution whose value at every $x\in X$ is at least a fixed multiple of a $\chi^2_1$ variable, so it exceeds any given level with positive probability, uniformly in $x$. About $\hat x$, the proof uses only that it lies in $X$ and is independent of the sketches and samples used at widths $m$ and $k$; in particular, it applies to every deterministic $\hat x\in X$.

The ratio $T_m/T_k$ tends to $4^\gamma$ under joint width-horizon scaling and equals one under common horizon scaling, so $T_k\le T_m\le(4^\gamma+1)T_k$ for large $\mathcal F$. Hence $B=o(T_k^\rho)$, and as $m\le4k+4$, \eqref{eq:sgd-window} at width $m$ implies~\eqref{eq:sgd-window} at width $k$ for $\eta_{0:T}(1)=(BT_k)^{1/(\rho+1)}$. Theorem~\ref{thm:sgd-constant-curve} therefore applies at both widths. The losses of the model of width $m$ at $x$ and of direct tuning at $x_-$, rescaled as in that theorem, are
\[
\begin{aligned}
Z_{\rm tr}(x)
&:=(BT_m)^{\rho/(\rho+1)}
L^{\rm SGD}_{m,T_m}
\bigl(B^{1/(\rho+1)}T_m^{-\rho/(\rho+1)}x\bigr),\\
Z_{\rm dir}
&:=(BT_k)^{\rho/(\rho+1)}
L^{\rm SGD}_{k,T_k}
\bigl(B^{1/(\rho+1)}T_k^{-\rho/(\rho+1)}x_-\bigr).
\end{aligned}
\]
Then $L_{\rm tr}=(BT_m)^{-\rho/(\rho+1)}Z_{\rm tr}(\hat x)$, while $L_{\rm dir}\le(BT_k)^{-\rho/(\rho+1)}Z_{\rm dir}$, as direct tuning keeps the smaller of its losses at $x_-$ and $x_+$. As $(BT_m)^{\rho/(\rho+1)}\le(4^\gamma+1)(BT_k)^{\rho/(\rho+1)}$, we have, for every $K>0$,
\[
\{L_{\rm tr}>L_{\rm dir}\}\supseteq\{Z_{\rm dir}\le K\}\cap\{Z_{\rm tr}(\hat x)>(4^\gamma+1)K\}.
\]
The two events on the right are independent, because the first depends only on the sketch and samples used at width $k$ and the second only on $\hat x$ and those used at width $m$. By Theorem~\ref{thm:sgd-constant-curve}, $Z_{\rm dir}\Rightarrow Z(x_-)$ and $Z_{\rm tr}\Rightarrow Z$ in $C(X)$, where
\[
Z(x):=\tfrac12c(\rho) x^{-\rho}+\tfrac12\sigma^2\|Y_x\|^2 .
\]
Fix $K$ with $\mathbb P\{Z(x_-)<K\}\ge\frac34$, so that $\mathbb P\{Z_{\rm dir}\le K\}\ge\frac12$ for large $\mathcal F$. As $\hat x$ is independent of $Z_{\rm tr}$, $\mathbb P\{Z_{\rm tr}(\hat x)>(4^\gamma+1)K\}\ge\inf_{x\in X}\mathbb P\{Z_{\rm tr}(x)>(4^\gamma+1)K\}$. This infimum depends only on the law of $Z_{\rm tr}$, so by Skorokhod's representation theorem in the separable space $C(X)$, we may assume that $\sup_X|Z_{\rm tr}-Z|\to0$ almost surely. Then uniformly over $x\in X$,
\[
\mathbb P\{Z_{\rm tr}(x)>(4^\gamma+1)K\}\ge\mathbb P\{Z(x)>(4^\gamma+1)K+1\}-\mathbb P\Bigl\{\sup_X|Z_{\rm tr}-Z|>1\Bigr\}=\mathbb P\{Z(x)>(4^\gamma+1)K+1\}-o(1).
\]
Lemma~\ref{lem:sgd-ou} and $\lambda_1=1$ give $Z(x)\ge\frac12\sigma^2Y_{x,1}^2$ with $Y_{x,1}\sim\cN(0,x/2)$, so $\mathbb P\{Z(x)>(4^\gamma+1)K+1\}\ge\mathbb P\{\frac14\sigma^2x_-\chi^2_1>(4^\gamma+1)K+1\}$ for every $x\in X$. Therefore
\[
\liminf_{\mathcal F\to\infty}\mathbb P\{L_{\rm tr}>L_{\rm dir}\}\ge\tfrac12\,\mathbb P\bigl\{\tfrac14\sigma^2x_-\chi^2_1>(4^\gamma+1)K+1\bigr\}>0 .
\]
\end{proof}

\paragraph{Large batches.} The next proposition, which does not use the setting above, compares SGD at a fixed learning rate with GD on the same sketch when $T^\rho=o(B)$. Vanishing learning rates are covered by Proposition~\ref{prop:sgd-weak}. Under its assumptions, if $T^\rho=o(B)$, then $\nu^{\rho+1}T^\rho/B\to0$, and the criterion of that proposition shows that the loss of a single run and the expected loss at $\nu x$, divided by the GD loss $L_{n,T}(\nu x)$, tend to one in probability.

\begin{proposition}[Large batches]\label{prop:sgd-large-batch}
Let Assumption~\ref{assump:source-capacity} hold, fix $\sigma\ge0$ and $\eta\in(0,2)$, and let $n,T\to\infty$ with $T^\rho=o(B)$ such that~\eqref{eq:sgd-window} holds for $\eta_{0:T}=\eta T$. Then the loss of a single run and the expected loss both match the GD loss $L_{n,T}(\eta)$, that is, in probability,
\[
L^{\rm SGD}_{n,T}(\eta)/L_{n,T}(\eta)\to1,\qquad\bar L^{\rm SGD}_{n,T}(\eta)/L_{n,T}(\eta)\to1 .
\]
\end{proposition}

\begin{proof}
We show that the expected loss exceeds the GD loss by at most a constant times $B^{-1}$, which is of smaller order than the GD loss. Markov's inequality then gives the claim for the loss of a single run. In the expansion of Appendix~\ref{app:sgd-chaos} with $\eta_t\equiv\eta$ and $r_0=-b$, the term without factors $\Delta_t$ is $r^{[0]}_t=-D(\eta)^tb+\zeta_t(\eta)$, where $\zeta_t(\eta)$ is defined by~\eqref{eq:sgd-label-response} with $t$ in place of $T$, so that $r_T+D(\eta)^Tb=\zeta_T(\eta)+\sum_{k\ge1}r^{[k]}_T$. As the terms on the right are centered given the sketch and $\|D(\eta)^Tb\|^2=2L_{n,T}(\eta)$ by~\eqref{eq:gd-loss}, Lemma~\ref{lem:sgd-orthogonal}(a) gives
\begin{equation}\label{eq:sgd-large-batch}
2\bar L^{\rm SGD}_{n,T}(\eta)-2L_{n,T}(\eta)=\E_W\|r_T+D(\eta)^Tb\|^2=\E_W\|\zeta_T(\eta)\|^2+\sum_{k\ge1}e_k(T).
\end{equation}

We bound the two terms on the right of~\eqref{eq:sgd-large-batch}. As in~\eqref{eq:sgd-weak-label}, the summands of $\zeta_t(\eta)$ are uncorrelated, so
\[
\E_W\|\zeta_t(\eta)\|^2=\frac{\sigma^2}B\sum_{u<t}\eta^2\tr\bigl(A_n^2D(\eta)^{2(t-1-u)}\bigr).
\]
Also,~\eqref{eq:sgd-chaos-energy} with $\eta_u\equiv\eta$ gives, for $k\ge1$,
\[
e_k(t)\le\frac2B\sum_{u<t}\eta^2\tr\bigl(A_n^2D(\eta)^{2(t-1-u)}\bigr)\,e_{k-1}(u).
\]
In both right-hand sides, the weight of step $u$ is $\eta^2\tr(A_n^2D(\eta)^{2(t-1-u)})$, so it suffices to bound the sum of these weights over $u<t$. By Lemma~\ref{lem:sgd-sketch}(a), $\tr A_n\le2\tr\Sigma$, and $\eta\|A_n\|_{\op}\le\eta(1+n^{-1/4})\le1+\eta/2$ for large $n$. Every eigenvalue $\lambda$ of $A_n$ then satisfies $0\le\eta\lambda\le1+\eta/2<2$, so $\|D(\eta)\|_{\op}\le1$. If $\lambda>0$, the geometric series gives $\sum_{\ell\ge0}\eta^2\lambda^2(1-\eta\lambda)^{2\ell}=\eta\lambda/(2-\eta\lambda)\le2\eta\lambda/(2-\eta)$. Summing over the eigenvalues of $A_n$ gives, for every $t$,
\[
\sum_{u<t}\eta^2\tr\bigl(A_n^2D(\eta)^{2(t-1-u)}\bigr)\le\frac{2\eta\tr A_n}{2-\eta}\le C.
\]
So $\E_W\|\zeta_t(\eta)\|^2\le C/B$ for every $t$. As $\zeta_t(\eta)$ is centered and $\|D(\eta)\|_{\op}\le1$, it follows that $e_0(t)=\|D(\eta)^tb\|^2+\E_W\|\zeta_t(\eta)\|^2\le C$, and the bound on $e_k(t)$ above gives, for $k\ge1$,
\[
\max_{t\le T}e_k(t)\le\frac CB\max_{t\le T}e_{k-1}(t).
\]
The factor on the right is at most $\frac12$ for large $n$, since $B\to\infty$. With the bound on $\E_W\|\zeta_T(\eta)\|^2$ above, summing over $k\ge1$ shows that on event~(a) and for large $n$ the right-hand side of~\eqref{eq:sgd-large-batch} is at most $C/B$, where $C$ depends only on $\alpha$, $\beta$, $\sigma^2$ and $\eta$.

Lemma~\ref{lem:sgd-window} at $H=\eta T$ and~\eqref{eq:sgd-flow-gd} with $\eta_-=\eta_+=\eta$ and $m=T$ show that $2(\eta T)^\rho L_{n,T}(\eta)\to c(\rho)$ in probability. As $T^\rho=o(B)$, it follows that $C/B=o_{\mathbb P}(L_{n,T}(\eta))$, which gives the claim for the expected loss. Given the sketch, Markov's inequality then gives $\|r_T+D(\eta)^Tb\|^2=o_{\mathbb P}(L_{n,T}(\eta))$. Since $L^{\rm SGD}_{n,T}(\eta)=\frac12\|r_T\|^2$ and $L_{n,T}(\eta)=\frac12\|D(\eta)^Tb\|^2$, the triangle inequality gives the claim for the loss of a single run.
\end{proof}

\subsection{Decaying schedules}\label{app:sgd-schedule-proofs}

We first prove Proposition~\ref{prop:sgd-capped}, the continuous-time heuristic behind the schedules, which is similar to that in~\cite{bordelon2025optimal}. We then give estimates for bounded schedules (Lemma~\ref{lem:sgd-bounded-schedule}) and the rigorous results for discrete SGD in the easy and hard phases (Appendices~\ref{app:sgd-easy-proof} and~\ref{app:sgd-hard-mean}). From here on we freely use the relations between the exponents that follow from $s=1-1/\alpha$ and $\alpha\rho=\beta-1$, namely $1-s=1/\alpha$, $\alpha(1+s)=2\alpha-1$, $\rho+1/\alpha=\beta/\alpha$ and $\rho-s=(\beta-\alpha)/\alpha$, together with $c(1+s)=\frac s2c(s)$, so that $4\alpha^2c(1+s)=2\alpha(\alpha-1)c(s)$.

\begin{proof}[Proof of Proposition~\ref{prop:sgd-capped}]
Without the bound $\eta(t)\le\eta_{\max}$, the Cauchy--Schwarz inequality gives the minimizer. With the bound, we compare every schedule with the schedule of the proposition at each value of the remaining cumulative learning rate.

The map $t\mapsto\eta_{t:T}$ is absolutely continuous and nonincreasing, with derivative $-\eta(t)$ almost everywhere, so the substitution $u=\eta_{t:T}$ gives $\int_0^T\eta(t)\mathcal M(\eta_{t:T})^{1/2}\,dt=\int_0^{\eta_{0:T}}\mathcal M^{1/2}$. By the Cauchy--Schwarz inequality,
\[
\Bigl\{\int_0^{\eta_{0:T}}\mathcal M^{1/2}\Bigr\}^2\le T\int_0^T\eta(t)^2\mathcal M(\eta_{t:T})\,dt=T\,\mathcal N[\eta],
\]
with equality if and only if $\eta(t)\mathcal M(\eta_{t:T})^{1/2}$ is constant almost everywhere. For $\mathcal M(u)=c(1+s)u^{-(1+s)}$ and $\eta(t)=2\alpha(\eta_{0:T}/T)(1-t/T)^{2\alpha-1}$, we have $\eta_{t:T}=\eta_{0:T}(1-t/T)^{2\alpha}$. The product $\eta(t)\mathcal M(\eta_{t:T})^{1/2}$ then does not depend on $t$.

Now impose $0\le\eta(t)\le\eta_{\max}$. The schedule above satisfies this bound exactly when $2\alpha\eta_{0:T}/T\le\eta_{\max}$, so it remains the minimizer in this case.

Suppose that $\eta_{\max}T/(2\alpha)<\eta_{0:T}<\eta_{\max}T$. Then $0<w<T$. Let $\eta$ be any schedule with $0\le\eta(t)\le\eta_{\max}$ and the same $\eta_{0:T}$. Use $u=\eta_{t:T}$ as the variable on $\{t:\eta(t)>0\}$, and write $\eta(u)$ for the learning rate at the time $t$ with $\eta_{t:T}=u$. Then
\[
\mathcal N[\eta]=\int_0^{\eta_{0:T}}\eta(u)\mathcal M(u)\,du,
\qquad
\int_0^{\eta_{0:T}}\frac{du}{\eta(u)}=|\{t:\eta(t)>0\}|\le T,
\]
so
\[
\mathcal N[\eta]\ge\int_0^{\eta_{0:T}}\Bigl\{\eta(u)\mathcal M(u)+\frac{\eta_{\max}^2\mathcal M(\eta_{\max}w/(2\alpha))}{\eta(u)}\Bigr\}\,du-\eta_{\max}^2\mathcal M(\eta_{\max}w/(2\alpha))\,T,
\]
with equality if and only if $\eta(t)>0$ for almost every $t$. As the integrand is strictly convex in $1/\eta(u)$, its unique minimizer over $0<\eta(u)\le\eta_{\max}$ is
\[
\min\Bigl\{\eta_{\max},\eta_{\max}\Bigl(\frac{\mathcal M(\eta_{\max}w/(2\alpha))}{\mathcal M(u)}\Bigr)^{1/2}\Bigr\}.
\]
The schedule of the proposition is positive on $[0,T)$, has cumulative learning rate $\eta_{\max}\{T-w(2\alpha-1)/(2\alpha)\}=\eta_{0:T}$, and equals this minimizer at every $u$, because $\eta_{t:T}=(\eta_{\max}w/(2\alpha))\{(T-t)/w\}^{2\alpha}$ for $T-t\le w$. This schedule therefore attains the smallest value of the right-hand side above and minimizes $\mathcal N$. Every minimizer of $\mathcal N$ must also attain this value, so it is positive almost everywhere and minimizes the integrand at almost every $u$. Then $T-t=\int_0^{\eta_{t:T}}du/\eta(u)$ shows that every minimizer has the same $\eta_{t:T}$ as the schedule of the proposition, which proves uniqueness. If $\eta_{0:T}=\eta_{\max}T$, the bound $\eta\le\eta_{\max}$ forces $\eta=\eta_{\max}$ almost everywhere.
\end{proof}

The lower bounds in the easy and in the hard phase both start from the following estimates for bounded schedules. Part~(a) keeps only the initial residual and the label noise in the Volterra equation, part~(b) compares the products in~(a) with exponentials, and part~(c) combines~(b) with Lemma~\ref{lem:sgd-filters}(a). Since $\eta_{\max}$ is arbitrary, a factor $1-\eta_u\lambda$ need not be close to $e^{-\eta_u\lambda}$. The comparison in~(b) is therefore made only for $\lambda\le M/\eta_{t:r}$. Beyond this range, (b) uses only the nonnegativity of the product, which produces the term with $e^{-M}$.

\begin{lemma}\label{lem:sgd-bounded-schedule}
Let $\eta_{\max}\in(0,\infty)$ be fixed, and let $(\eta_t)_{t<T}$ be deterministic with $0\le\eta_t\le\eta_{\max}$.
\begin{enumerate}[label=(\alph*),leftmargin=*,itemsep=0pt,topsep=0pt]
\item The expected loss satisfies
\begin{equation}\label{eq:sgd-bounded-schedule-lower}
2\bar L^{\rm SGD}_{n,T}(\eta)\ge\Bigl\langle b,\prod_t(I-\eta_tA_n)^2b\Bigr\rangle+\frac{\sigma^2}B\sum_{t<T}\eta_t^2\tr\Bigl\{A_n^2\prod_{u>t}(I-\eta_uA_n)^2\Bigr\}.
\end{equation}
\item Let $M\ge1$, and let $t<r$ with $\eta_{t:r}\ge2\eta_{\max}M$. For every $\lambda\ge0$,
\[
\prod_{t\le u<r}(1-\eta_u\lambda)^2\ge e^{-2\eta_{\max}M^2/\eta_{t:r}}\bigl(e^{-2\eta_{t:r}\lambda}-e^{-M}e^{-\eta_{t:r}\lambda}\bigr).
\]
\item Let $H=H_n\to\infty$ with $H/n^\alpha\to0$, and fix $M\ge1$ and $0<\epsilon<K$. For all steps with $\epsilon H\le\eta_{t+1:T}\le KH$,
\begin{equation}\label{eq:sgd-bounded-schedule-trace}
\tr\Bigl\{A_n^2\prod_{u>t}(I-\eta_uA_n)^2\Bigr\}\ge\{1-Ce^{-M}-o_{\mathbb P}(1)\}\,c(1+s)\eta_{t+1:T}^{-(1+s)},
\end{equation}
where the term $o_{\mathbb P}(1)$ depends neither on the schedule nor on $t$.
\end{enumerate}
\end{lemma}

\begin{proof}
(a) In~\eqref{eq:sgd-volterra} at $r=T$, we drop the nonnegative terms $\kappa(T,t)\,2\bar L^{\rm SGD}_{n,t}(\eta)$ and use $q_u(\lambda)\ge(1-\eta_u\lambda)^2\ge0$ in every factor of $Q_{0:T}$ and of $Q_{t+1:T}$.

(b) If $\lambda\le M/\eta_{t:r}$, then $\eta_u\lambda\le\eta_{\max}M/\eta_{t:r}\le\frac12$, and~\eqref{eq:sgd-product-exp} with $\sum_{t\le u<r}\eta_u^2\le\eta_{\max}\eta_{t:r}$ gives $\prod_{t\le u<r}(1-\eta_u\lambda)^2\ge e^{-2\eta_{\max}M^2/\eta_{t:r}}e^{-2\eta_{t:r}\lambda}$. If $\lambda>M/\eta_{t:r}$, then $e^{-2\eta_{t:r}\lambda}\le e^{-M}e^{-\eta_{t:r}\lambda}$, and the product is nonnegative.

(c) For large $n$, $\epsilon H\ge2\eta_{\max}M$, so (b) applies with $t+1$ and $T$ in place of $t$ and $r$. Applying (b) at the eigenvalues of $A_n$ and using $e^{-2\eta_{\max}M^2/(\epsilon H)}\le e^{-2\eta_{\max}M^2/\eta_{t+1:T}}\le1$, we get
\[
\tr\Bigl\{A_n^2\prod_{u>t}(I-\eta_uA_n)^2\Bigr\}\ge e^{-2\eta_{\max}M^2/(\epsilon H)}\tr(A_n^2e^{-2\eta_{t+1:T}A_n})-e^{-M}\tr(A_n^2e^{-\eta_{t+1:T}A_n}),
\]
and $e^{-2\eta_{\max}M^2/(\epsilon H)}\to1$. Uniformly over these steps, Lemma~\ref{lem:sgd-filters}(a) with $u=\eta_{t+1:T}/H\in[\epsilon,K]$ and $u=\eta_{t+1:T}/(2H)\in[\epsilon/2,K/2]$ gives $\tr(A_n^2e^{-2\eta_{t+1:T}A_n})=\{1+o_{\mathbb P}(1)\}c(1+s)\eta_{t+1:T}^{-(1+s)}$ and $\tr(A_n^2e^{-\eta_{t+1:T}A_n})=\{1+o_{\mathbb P}(1)\}2^{1+s}c(1+s)\eta_{t+1:T}^{-(1+s)}$, respectively. Inserting these into the display proves~(c).
\end{proof}

\subsubsection{The easy phase}\label{app:sgd-easy-proof}

\begin{figure}[t]
\centering
\includegraphics[width=\linewidth]{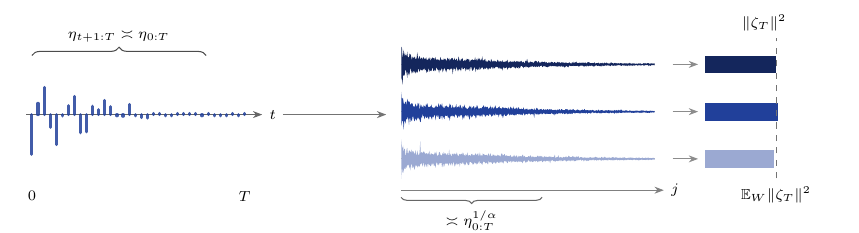}
\caption{Label noise under the decaying schedule at a large enough width ($\alpha=2$ and $\eta_{0:T}=10^7$). Left: the label noise injected at step $t$ in one run. This noise vanishes with the learning rate at the end of training. The noise that remains was injected while $\eta_{t+1:T}\asymp\eta_{0:T}$. Middle: the components of $\zeta_T$ along the eigenvectors of $A_n$ in three single runs. These components are spread over the $\asymp\eta_{0:T}^{1/\alpha}$ eigenvectors with $\widehat\lambda_{n,j}\gtrsim1/\eta_{0:T}$. Right: $\|\zeta_T\|^2$ concentrates.}
\label{fig:sgd-easy-scheme}
\end{figure}

\begin{figure}[t]
\centering
\includegraphics[width=\linewidth]{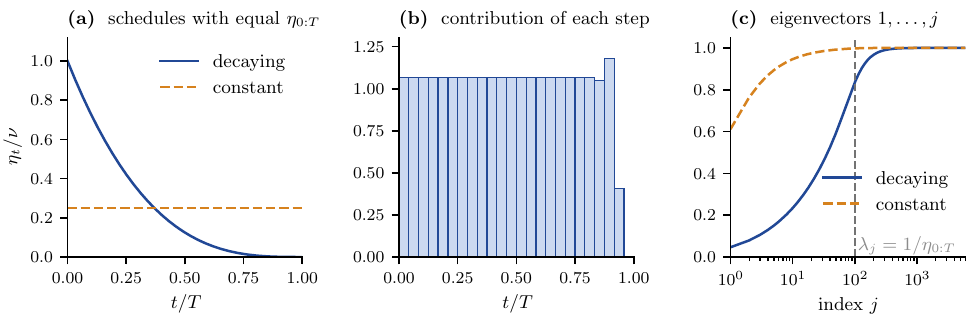}
\caption{The label-noise term in the easy phase ($\alpha=2$, $\beta=3$, $\sigma^2=1$, $B=1$, $T=10^6$ and $x=1$), computed with $\Sigma$ in place of $A_n$. \textbf{(a)} The shape of the decaying schedule. \textbf{(b)} The contribution of the noise of step $t$ to $\E_W\|\zeta_T\|^2$ under the decaying schedule, divided by $\E_W\|\zeta_T\|^2$ and per unit of $t/T$. \textbf{(c)} The contribution of the first $j$ eigenvectors of $\Sigma$ to $\E_W\|\zeta_T\|^2$, divided by $\E_W\|\zeta_T\|^2$.}
\label{fig:sgd-easy-noise}
\end{figure}

We prove Proposition~\ref{prop:sgd-easy-general}, which contains Theorem~\ref{thm:sgd-easy}. Under the decaying schedule, the accumulated label noise $\zeta_T$ is spread over about $\eta_{0:T}^{1/\alpha}$ eigenvectors of $A_n$ (Figure~\ref{fig:sgd-easy-scheme}). Unlike at a constant learning rate, the number of these eigenvectors grows with $T$. So $\|\zeta_T\|^2$ concentrates (Proposition~\ref{prop:sgd-easy-label} below and Figure~\ref{fig:sgd-easy-noise}), and so does the loss of a single run. Proposition~\ref{prop:sgd-easy-general} also shows that no bounded schedule does better.

\paragraph{Setting.} Throughout, $\rho>s$ is fixed, the batch size $B=B_n\ge1$ may depend on $n$, and $n,T\to\infty$ with $B=o(T^{\rho-s})$ and~\eqref{eq:sgd-easy-window}. Then $\eta_{0:T}(1)/n^\alpha\to0$, as $\rho-s>1/\alpha$ if $\rho>1$.

The schedule~\eqref{eq:sgd-easy-family} is $\eta_t(x)=x\eta_t(1)$, with
\[
\eta_t(1)=2\alpha B^{\alpha/\beta}T^{\alpha/\beta-1}\Bigl(1-\frac tT\Bigr)^{2\alpha-1}.
\]
The largest of the learning rates $\eta_t(1)$ is
\[
\nu=\eta_0(1)=2\alpha B^{\alpha/\beta}T^{\alpha/\beta-1}=2\alpha\Bigl(\frac B{T^{\rho-s}}\Bigr)^{\alpha/\beta},
\]
so the condition $B=o(T^{\rho-s})$ means $\nu\to0$.

The sums over the steps below are Riemann sums. To control the discretization, the following lemma compares $H=\eta_{0:T}(1)$ with $(BT)^{\alpha/\beta}$ and the remaining cumulative learning rates with $H(1-t/T)^{2\alpha}$, and it bounds the weights of the steps in the label-noise term.

\begin{lemma}\label{lem:sgd-easy-scalar}
For large $n$ and $0\le t<T$:
\begin{enumerate}[label=(\alph*),leftmargin=*,itemsep=0pt,topsep=0pt]
\item $(BT)^{\alpha/\beta}\le H\le(1+2\alpha/T)(BT)^{\alpha/\beta}$ and $|\eta_{t:T}(1)-H(1-t/T)^{2\alpha}|\le\nu$. In particular, $\nu\le2\alpha H/T$, and $H^{\rho+1/\alpha}/(BT)$ lies in $[1,2]$ and tends to one.
\item $\eta_t(1)\le C\nu\bigl(\eta_{t:T}(1)/H\bigr)^{(1+s)/2}$, $\eta_t(1)^2k_s(\eta_{t+1:T}(1))\le C\nu^2H^{-(1+s)}$, and
\[
\sum_{t<T}\eta_t(1)^2k_s(\eta_{t+1:T}(1))\le CBH^{-\rho}.
\]
\end{enumerate}
\end{lemma}

\begin{proof}
The function $u\mapsto\nu(1-u/T)^{2\alpha-1}$ is nonincreasing on $[0,T]$ and has integral $(BT)^{\alpha/\beta}(1-t/T)^{2\alpha}$ over $[t,T]$, since $\nu T=2\alpha(BT)^{\alpha/\beta}$. Comparing the sum $\eta_{t:T}(1)$ with this integral, we get
\[
(BT)^{\alpha/\beta}\Bigl(1-\frac tT\Bigr)^{2\alpha}\le\eta_{t:T}(1)\le\nu+(BT)^{\alpha/\beta}\Bigl(1-\frac tT\Bigr)^{2\alpha}.
\]
At $t=0$ this is the bound on $H$, and then $H(1-t/T)^{2\alpha}$ lies between the same two quantities as $\eta_{t:T}(1)$, which proves (a). For (b), the display and $H\le2(BT)^{\alpha/\beta}$ give $(1-t/T)^{2\alpha}\le2\eta_{t:T}(1)/H$. Raising this to the power $(1+s)/2$ yields the first bound, the second follows since $\eta_{t:T}(1)\le1+\eta_{t+1:T}(1)$, and summing it over the $T$ steps yields the third, as $T\nu^2H^{-(1+s)}\le4\alpha^2H^{1/\alpha}/T\le CBH^{-\rho}$ by (a).
\end{proof}

We use the setting of Appendix~\ref{app:sgd-small} with the learning rates $\eta_t(1)$ above. Its assumptions hold, because $\nu\to0$, $H\ge(BT)^{\alpha/\beta}\to\infty$ by Lemma~\ref{lem:sgd-easy-scalar}(a), and $H/n^\alpha\to0$.

\paragraph{The gradient-flow loss.} We show that $H^\rho\langle b,e^{-2yHA_n}b\rangle$ converges to $\psi(y):=c(\rho)(y^{-\rho}+\mu y^{-s})$, defined for $\Re y>0$ with $\mu$ as in~\eqref{eq:sgd-easy-window} and the principal branches of the powers. Fix $0<y_-\le y_+$. If $\rho\le1$, then $\mu=0$ and $\rho-s\le1/\alpha$, so~\eqref{eq:sgd-easy-window} implies the assumption of Lemma~\ref{lem:sgd-window} at this $H$, and the limit in that lemma is $\psi$. If $\rho>1$, then $d_H/n\to0$, as $H/n^\alpha\to0$, and Lemma~\ref{lem:sgd-flow}(b) at this $H$, multiplied by $H^\rho$, gives, uniformly over $y\in[y_-,y_+]$,
\[
H^\rho\langle b,e^{-2yHA_n}b\rangle=c(\rho)y^{-\rho}+c(s)\|w^\star\|^2\frac{H^{\rho-s}}ny^{-s}+o_{\mathbb P}\Bigl(1+\frac{H^{\rho-s}}n\Bigr),
\]
where $c(s)\|w^\star\|^2H^{\rho-s}/n\to c(\rho)\mu$ by~\eqref{eq:sgd-easy-window}. In both cases,
\begin{equation}\label{eq:sgd-easy-flow}
\sup_{y\in[y_-,y_+]}\bigl|H^\rho\langle b,e^{-2yHA_n}b\rangle-\psi(y)\bigr|\to0\qquad\text{in probability.}
\end{equation}
Taking $y_-=y_+=x_-/8$, we get $\Theta=O_{\mathbb P}(H^{-\rho})$.

\paragraph{The remainder.} We apply Proposition~\ref{prop:sgd-weak-decomp}. By Lemma~\ref{lem:sgd-easy-scalar}(a), $\nu\le2\alpha H/T$ and $H^{\rho+1/\alpha}\le2BT$, so $\nu/B\le CH^{s-\rho}$. In the easy phase $\rho>s$, this tends to zero even at a fixed batch size, and by Proposition~\ref{prop:sgd-weak-decomp}(b) the terms with at least one factor $\Delta_t$, which carry the noise from minibatch sampling, are then of lower order than the loss. The same bound on $\nu/B$ shows that the left-hand side of~\eqref{eq:sgd-small-condition} is at most
\[
CH^{-\rho}\bigl\{H^{s-1}+H^{-1}\ell_\rho(H)\bigr\}=o(H^{-\rho}),
\]
as $s<1$ and $\ell_\rho(H)=o(H)$. Since $\Theta=O_{\mathbb P}(H^{-\rho})$ and $\mathcal K_T/B\le CH^{-\rho}$ by Lemma~\ref{lem:sgd-easy-scalar}(b), Proposition~\ref{prop:sgd-weak-decomp} gives, for every $k$,
\begin{equation}\label{eq:sgd-easy-remainder}
\|R_n\|_{C^k(X)}+\|\E_WR_n\|_{C^k(X)}=o_{\mathbb P}(H^{-\rho}).
\end{equation}

\paragraph{The GD term.} By~\eqref{eq:sgd-easy-flow}, the assumption of Proposition~\ref{prop:sgd-weak-gd} holds with this $\psi$, and we conclude that, for every $k$,
\begin{equation}\label{eq:sgd-easy-gd}
H^\rho\langle b,D_{0:T}^2b\rangle\to\psi(x)\quad\text{in probability in }C^k(X).
\end{equation}

By Proposition~\ref{prop:sgd-weak-decomp}(a) and Lemma~\ref{lem:sgd-easy-scalar}(b), $\E_W\|\zeta_T\|^2\le CH^{-\rho}$ for $x\in U$, the order of the GD term in~\eqref{eq:sgd-easy-gd}. It remains to show that $H^\rho\|\zeta_T\|^2$ has a deterministic limit.

\begin{proposition}[The label-noise term under the decaying schedule]\label{prop:sgd-easy-label}
As functions of $x\in X$, $H^\rho\|\zeta_T\|^2$ and $H^\rho\E_W\|\zeta_T\|^2$ converge to $2\sigma^2\alpha(\alpha-1)c(s)\,x^{1/\alpha}$ in probability in every $C^k(X)$. Moreover, on $\mathcal A_n$, for large $n$,
\begin{equation}\label{eq:sgd-easy-variance}
\sup_{x\in U}\E_W\bigl|\langle\zeta_T,\zeta_T\rangle-\E_W\langle\zeta_T,\zeta_T\rangle\bigr|^2\le CH^{-2\rho-1/\alpha}\log H.
\end{equation}
\end{proposition}

\begin{proof}
For $x\in U$, $\langle\zeta_T,\zeta_T\rangle$ and its mean are polynomials in $x$, and $\langle\zeta_T,\zeta_T\rangle=\|\zeta_T\|^2$ for real $x$. We use two consequences of the schedule for the weight $H^\rho B^{-1}\eta_t(1)^2$ of the label noise injected at step $t$. As $\eta_t(1)=\nu(1-t/T)^{2\alpha-1}$ and $\nu T=2\alpha(BT)^{\alpha/\beta}$,
\begin{equation}\label{eq:sgd-easy-rate}
H^\rho B^{-1}\eta_t(1)^2=\frac{4\alpha^2}T\Bigl(\frac{(BT)^{\alpha/\beta}}H\Bigr)^{1+s-\rho}H^{1+s}\Bigl(1-\frac tT\Bigr)^{4\alpha-2},
\end{equation}
where $(BT)^{\alpha/\beta}/H\to1$ by Lemma~\ref{lem:sgd-easy-scalar}(a). This identity at $t=0$ and Lemma~\ref{lem:sgd-easy-scalar}(b) give, for all $t<T$,
\begin{equation}\label{eq:sgd-easy-step}
H^\rho B^{-1}\eta_t(1)^2k_s\bigl(\eta_{t+1:T}(1)\bigr)\le\frac CT .
\end{equation}

\medskip
\noindent\textbf{Step 1: The limit of the mean.} For $x\in U$, as the $\xi_t$ are independent and centered with $\E[\xi_t\otimes\xi_t]=\sigma^2B^{-1}I$,
\[
H^\rho\E_W\langle\zeta_T,\zeta_T\rangle=\frac{H^\rho\sigma^2}B\sum_{t<T}\eta_t(x)^2\tr\bigl(A_n^2D_{t+1:T}^2\bigr).
\]
By the bound on $\E_W\|\zeta_T\|^2$ above, $\sup_UH^\rho|\E_W\langle\zeta_T,\zeta_T\rangle|\le C$. The principal branch of $x^{1/\alpha}$ is analytic on $U$, so by~\eqref{eq:sgd-analytic} it suffices to prove that the mean converges to $2\sigma^2\alpha(\alpha-1)c(s)\,x^{1/\alpha}$ uniformly on $X$ in probability.

Let $x\in X$ be real, so that $D_{t+1:T}^2=\prod_{t<u<T}(I-x\eta_u(1)A_n)^2$. We first replace $D_{t+1:T}^2$ by $e^{-2\eta_{t+1:T}(x)A_n}$ in the mean. On $\mathcal A_n$, by~\eqref{eq:sgd-flow-compare} with $t+1$ in place of $t$ and $r=T$, applied at the eigenvalues of $A_n$,
\[
0\preceq e^{-2\eta_{t+1:T}(x)A_n}-D_{t+1:T}^2\preceq2x^2\nu\,\eta_{t+1:T}(1)A_n^2e^{-2\eta_{t+1:T}(x)A_n},
\]
and~\eqref{eq:sgd-trace-envelope} with $p=4$ gives $u\tr(A_n^4e^{-2x_-uA_n})\le Cu(1+u)^{-(3+s)}\le Ck_s(u)$ for $u\ge0$. So by~\eqref{eq:sgd-easy-step},
\begin{equation}\label{eq:sgd-easy-replace}
0\le\frac{H^\rho\sigma^2}B\sum_{t<T}\eta_t(x)^2\tr\bigl\{A_n^2\bigl(e^{-2\eta_{t+1:T}(x)A_n}-D_{t+1:T}^2\bigr)\bigr\}\le C\nu .
\end{equation}
The same bound~\eqref{eq:sgd-easy-replace} holds with $\Sigma$ in place of $A_n$, including in $D_{t+1:T}$, since~\eqref{eq:sgd-trace-envelope} holds for $\Sigma$. By~\eqref{eq:sgd-easy-rate} and~\eqref{eq:sgd-easy-replace},
\[
H^\rho\E_W\langle\zeta_T,\zeta_T\rangle=\Bigl(\frac{(BT)^{\alpha/\beta}}H\Bigr)^{1+s-\rho}\frac1T\sum_{t<T}4\alpha^2\sigma^2x^2\Bigl(1-\frac tT\Bigr)^{4\alpha-2}H^{1+s}\tr\bigl(A_n^2e^{-2\eta_{t+1:T}(x)A_n}\bigr)+O(\nu).
\]
By~\eqref{eq:sgd-trace-envelope} with $p=2$, $\tr(A_n^2e^{-2\eta_{t+1:T}(x)A_n})\le Ck_s(2x_-\eta_{t+1:T}(1))\le Ck_s(\eta_{t+1:T}(1))$, so~\eqref{eq:sgd-easy-rate} and~\eqref{eq:sgd-easy-step} show that each summand is at most $C$.

Fix $\epsilon\in(0,1)$. The at most $\epsilon T+1$ steps with $t>(1-\epsilon)T$ contribute at most $C(\epsilon+T^{-1})$. For $t\le(1-\epsilon)T$, we get from Lemma~\ref{lem:sgd-easy-scalar}(a) at $t+1$ and $\nu\le2\alpha H/T$ that, uniformly in $t$,
\[
\frac{\eta_{t+1:T}(1)}{H}=\Bigl(1-\frac tT\Bigr)^{2\alpha}+O(T^{-1}).
\]
So for large $n$, $x\eta_{t+1:T}(1)/H$ lies in $[x_-\epsilon^{2\alpha}/2,2x_+]$ and equals $x(1-t/T)^{2\alpha}+O(T^{-1})$. Lemma~\ref{lem:sgd-filters}(a) with $u=x\eta_{t+1:T}(1)/H$ therefore gives, uniformly over these $t$ and over $x\in X$,
\[
H^{1+s}\tr\bigl(A_n^2e^{-2\eta_{t+1:T}(x)A_n}\bigr)=c(1+s)x^{-(1+s)}\Bigl(1-\frac tT\Bigr)^{-(4\alpha-2)}+o_{\mathbb P}(1).
\]
The powers of $1-t/T$ cancel, so each of these summands is $2\sigma^2\alpha(\alpha-1)c(s)x^{1/\alpha}+o_{\mathbb P}(1)$, the same for every step, which is the equality case of the Cauchy--Schwarz inequality in Proposition~\ref{prop:sgd-capped}. Since the factor in front of the sum tends to one, the mean differs from $2\sigma^2\alpha(\alpha-1)c(s)x^{1/\alpha}$ by at most $C\epsilon+o_{\mathbb P}(1)$ uniformly on $X$, and letting $\epsilon\to0$ completes Step~1.

\medskip
\noindent\textbf{Step 2: The variance.} Fix $x\in U$. To apply~\eqref{eq:sgd-quadratic-fluctuation}, we write $\zeta_T$ as a sum over the $BT$ samples. As $A_n\xi_t=B^{-1}\sum_i\varepsilon_{t,i}A_ng_{t,i}$, the summands are the vectors $B^{-1}\eta_t(x)D_{t+1:T}A_ng_{t,i}\varepsilon_{t,i}$. These vectors are independent and centered, and their coordinates are polynomials of degree two in Gaussian variables. Their Hermitian covariances are
\[
\Gamma_{t,i}=\frac{\sigma^2|\eta_t(x)|^2}{B^2}A_n^2|D_{t+1:T}|^2,\qquad\text{so that}\qquad\sum_{t,i}\Gamma_{t,i}=\Gamma(A_n),
\]
where for $0\le\lambda\le\lambda_+$,
\[
\Gamma(\lambda):=\frac{\sigma^2}B\sum_{t<T}|\eta_t(x)|^2\lambda^2\prod_{t<u<T}|1-\eta_u(x)\lambda|^2 .
\]
By~\eqref{eq:sgd-quadratic-fluctuation},
\[
\E_W\bigl|\langle\zeta_T,\zeta_T\rangle-\E_W\langle\zeta_T,\zeta_T\rangle\bigr|^2\le C\Bigl\{\|\Gamma(A_n)\|_F^2+\sum_{t,i}(\tr\Gamma_{t,i})^2\Bigr\}.
\]
By Lemma~\ref{lem:sgd-weak-scalar}(a) and~\eqref{eq:sgd-easy-step},
\[
\tr\Gamma_{t,i}\le CB^{-2}\eta_t(1)^2k_s(\eta_{t+1:T}(1))\le\frac{CH^{-\rho}}{BT}.
\]
Summing over the $BT$ samples and using $BT\ge H^{\rho+1/\alpha}/2$ from Lemma~\ref{lem:sgd-easy-scalar}(a) gives $\sum_{t,i}(\tr\Gamma_{t,i})^2\le CH^{-2\rho}(BT)^{-1}\le CH^{-2\rho-1/\alpha}$. As also $(BT)^{-2}\le4H^{-2\rho-2/\alpha}$, it remains to show that
\[
\|\Gamma(A_n)\|_F^2\le C(BT)^{-2}H^{1/\alpha}\log H.
\]

By $|\eta_t(x)|\le2x_+\eta_t(1)$ and Lemma~\ref{lem:sgd-weak-scalar}(a),
\[
\Gamma(\lambda)\le\frac{C\lambda^2}B\sum_{t<T}\eta_t(1)^2e^{-(x_-/2)\eta_{t+1:T}(1)\lambda}.
\]
We bound the last sum in two ways and use the first bound for $\lambda\le1/H$ and the second for $\lambda>1/H$. First, $\sum_t\eta_t(1)^2\le\nu H$ and $\nu\le2\alpha H/T$, so
\[
\Gamma(\lambda)\le\frac C{BT}(H\lambda)^2 .
\]
Second, Lemma~\ref{lem:sgd-easy-scalar}(b) gives $\eta_t(1)\le C\nu H^{-(1+s)/2}\eta_{t:T}(1)^{(1+s)/2}$. The intervals $[\eta_{t+1:T}(1),\eta_{t:T}(1)]$ have lengths $\eta_t(1)\le1$ and partition $[0,\eta_{0:T}(1)]$. For $u$ in such an interval, $\eta_{t:T}(1)\le1+u$ and $e^{-(x_-/2)\eta_{t+1:T}(1)\lambda}\le Ce^{-(x_-/2)u\lambda}$. Hence for $0<\lambda\le\lambda_+$,
\begin{align*}
\sum_{t<T}\eta_t(1)^2e^{-(x_-/2)\eta_{t+1:T}(1)\lambda}
&\le C\nu H^{-(1+s)/2}\int_0^\infty(1+u)^{(1+s)/2}e^{-(x_-/2)u\lambda}\,du\\
&\le C\nu H^{-(1+s)/2}\lambda^{-1-(1+s)/2}.
\end{align*}
As $1-(1+s)/2=1/(2\alpha)$ and $\nu\le2\alpha H/T$, this gives
\[
\Gamma(\lambda)\le\frac C{BT}(H\lambda)^{1/(2\alpha)} .
\]

Now $\|\Gamma(A_n)\|_F^2=\sum_j\Gamma(\widehat\lambda_{n,j})^2$. By the first bound on $\Gamma$ and the first bound of~\eqref{eq:sgd-trace-envelope} at the level $1/H$, the eigenvalues $\widehat\lambda_{n,j}\le1/H$ contribute at most
\[
\frac{CH^4}{(BT)^2}\sum_{\widehat\lambda_{n,j}\le1/H}\widehat\lambda_{n,j}^4\le\frac{CH^2}{(BT)^2}\sum_{\widehat\lambda_{n,j}\le1/H}\widehat\lambda_{n,j}^2\le\frac{CH^{1/\alpha}}{(BT)^2}.
\]
For integers $\ell\ge0$ with $2^\ell\le H$, the second bound shows that an eigenvalue in $(2^\ell/H,2^{\ell+1}/H]$ contributes at most $C(BT)^{-2}2^{(\ell+1)/\alpha}$, and event~(c) of Lemma~\ref{lem:sgd-sketch} allows at most $C(H/2^\ell)^{1/\alpha}$ such eigenvalues, so each of these $O(\log H)$ ranges contributes at most $C(BT)^{-2}H^{1/\alpha}$. So do the at most $C$ eigenvalues in $(1,\lambda_+]$. Summing these contributions bounds $\|\Gamma(A_n)\|_F^2$ as required, and~\eqref{eq:sgd-easy-variance} follows.

Finally, we pass from the mean to $\langle\zeta_T,\zeta_T\rangle$ and its derivatives. The Cauchy--Schwarz inequality, \eqref{eq:sgd-subharmonic} and~\eqref{eq:sgd-easy-variance} give
\[
H^\rho\E_W\sup_{U'}\bigl|\langle\zeta_T,\zeta_T\rangle-\E_W\langle\zeta_T,\zeta_T\rangle\bigr|\le C\bigl(H^{-1/\alpha}\log H\bigr)^{1/2}.
\]
With Step~1 and $\sup_UH^\rho|\E_W\langle\zeta_T,\zeta_T\rangle|\le C$, it follows that $H^\rho\langle\zeta_T,\zeta_T\rangle$ converges to $2\sigma^2\alpha(\alpha-1)c(s)x^{1/\alpha}$ uniformly on $X$ in probability and that $\sup_{U'}H^\rho|\langle\zeta_T,\zeta_T\rangle|=O_{\mathbb P}(1)$. Then~\eqref{eq:sgd-analytic} on $U'$ gives the convergence in $C^k(X)$.
\end{proof}

\begin{proof}[Proof of Proposition~\ref{prop:sgd-easy-general} and Theorem~\ref{thm:sgd-easy}]
Under the hypotheses of Theorem~\ref{thm:sgd-easy}, $B$ is fixed and $\rho>s$, so $B=o(T^{\rho-s})$. Moreover, \eqref{eq:sgd-easy-window} holds with $\mu=0$, and $\Psi=\Psi_0$. Thus it suffices to prove Proposition~\ref{prop:sgd-easy-general}.

\medskip
\noindent\textbf{Step 1: The limit of the loss and its minimizer.} Since $2L^{\rm SGD}_{n,T}(\eta(x))=\|r_T\|^2$, the definition of $R_n$ in Proposition~\ref{prop:sgd-weak-decomp} gives the exact identity
\[
2H^\rho L^{\rm SGD}_{n,T}(\eta(x))=H^\rho\langle b,D_{0:T}^2b\rangle+H^\rho\|\zeta_T\|^2+H^\rho R_n(x),\qquad x\in X,
\]
and the same identity for $\bar L^{\rm SGD}_{n,T}(\eta(x))$, with $\E_W$ applied to the last two terms. Proposition~\ref{prop:sgd-easy-label}, \eqref{eq:sgd-easy-remainder} and~\eqref{eq:sgd-easy-gd} show that both right-hand sides converge in probability in $C^k(X)$ to $\psi(x)+2\sigma^2\alpha(\alpha-1)c(s)x^{1/\alpha}$, which is $2\Psi_{\mu}(x)$. Since $(BT)^{(\beta-1)/\beta}=\{(BT)^{\alpha/\beta}\}^\rho$ and $(BT)^{\alpha/\beta}/H\to1$ by Lemma~\ref{lem:sgd-easy-scalar}(a), the same limits hold with $(BT)^{(\beta-1)/\beta}$ in place of $H^\rho$ on the left.

As a function of $\log x$, $\Psi_{\mu}(x)$ is a combination with positive weights of $e^{-\rho\log x}$, $e^{-s\log x}$ (if $\mu>0$) and $e^{(\log x)/\alpha}$. Hence it is strictly convex in $\log x$ and tends to infinity as $x\to0$ and as $x\to\infty$, so $\Psi_{\mu}$ has a unique minimizer $x_{\mu}$. At this point its first derivative vanishes and its second derivative with respect to $\log x$ is positive, so the chain rule gives $\Psi_{\mu}''(x_{\mu})>0$. If $\mu=0$, then the identity $\rho+1/\alpha=\beta/\alpha$ gives
\[
\Psi_0'(x)=x^{-\rho-1}\bigl\{-\tfrac12\rho c(\rho)+\sigma^2(\alpha-1)c(s)x^{\beta/\alpha}\bigr\},
\]
and $x_0$ is as stated. If $x_{\mu}\in\operatorname{int}X$, the compactness argument in Appendix~\ref{app:sgd-geometry} gives the convergence of the minimizers.

\medskip
\noindent\textbf{Step 2: A lower bound on the expected loss of a bounded schedule.} Let $(\eta_t)$ be deterministic with $0\le\eta_t\le\eta_{\max}$ for a fixed $\eta_{\max}\in(0,\infty)$, and fix $M\ge1$ and $0<\epsilon<K$. Lemma~\ref{lem:sgd-bounded-schedule}(a) bounds $2\bar L^{\rm SGD}_{n,T}(\eta)$ from below by a GD term and a label-noise term. For the GD term, applying part~(b) with $t=0$ and $r=T$ at the eigenvalues of $A_n$ gives, whenever $\eta_{0:T}\ge2\eta_{\max}M$,
\[
\Bigl\langle b,\prod_t(I-\eta_tA_n)^2b\Bigr\rangle\ge e^{-2\eta_{\max}M^2/\eta_{0:T}}\bigl\{\langle b,e^{-2\eta_{0:T}A_n}b\rangle-e^{-M}\langle b,e^{-\eta_{0:T}A_n}b\rangle\bigr\}.
\]
In the label-noise term, we keep only the steps with $\epsilon H\le\eta_{t+1:T}\le KH$, for which part~(c) gives~\eqref{eq:sgd-bounded-schedule-trace}.
To compare different schedules, we next bound the label-noise term from below using only the cumulative learning rate $\eta_{0:T}$ and the number of steps $T$.
Suppose that $\min\{\eta_{0:T}/H,K\}\ge2\epsilon$. As $\eta_{t:T}-\eta_{t+1:T}=\eta_t\le\eta_{\max}$ and $\eta_{\max}\le\epsilon H$ for large $n$, the intervals $[\eta_{t+1:T},\eta_{t:T}]$ of these steps cover the interval between $2\epsilon H$ and $\min\{\eta_{0:T},KH\}$. With $\eta_t\eta_{t+1:T}^{-(1+s)/2}\ge\int_{\eta_{t+1:T}}^{\eta_{t:T}}v^{-(1+s)/2}dv$, the Cauchy--Schwarz inequality over these at most $T$ steps gives
\[
\begin{aligned}
\sum_{\epsilon H\le\eta_{t+1:T}\le KH}\eta_t^2\eta_{t+1:T}^{-(1+s)}
&\ge\frac1T\Bigl\{\sum_{\epsilon H\le\eta_{t+1:T}\le KH}\eta_t\eta_{t+1:T}^{-(1+s)/2}\Bigr\}^2\\
&\ge\frac1T\Bigl\{\int_{2\epsilon H}^{\min\{\eta_{0:T},KH\}}v^{-(1+s)/2}\,dv\Bigr\}^2\\
&=\frac{4\alpha^2H^{1/\alpha}}T\Bigl\{\min\Bigl\{\frac{\eta_{0:T}}{H},K\Bigr\}^{1/(2\alpha)}-(2\epsilon)^{1/(2\alpha)}\Bigr\}^2 .
\end{aligned}
\]
As $H^{\rho+1/\alpha}/(BT)\to1$ by Lemma~\ref{lem:sgd-easy-scalar}(a) and $4\alpha^2c(1+s)=2\alpha(\alpha-1)c(s)$, it follows from~\eqref{eq:sgd-bounded-schedule-trace} that $H^\rho$ times the label-noise term in~\eqref{eq:sgd-bounded-schedule-lower} is at least
\[
\{1-Ce^{-M}-o_{\mathbb P}(1)\}\,2\sigma^2\alpha(\alpha-1)c(s)\Bigl\{\min\Bigl\{\frac{\eta_{0:T}}{H},K\Bigr\}^{1/(2\alpha)}-(2\epsilon)^{1/(2\alpha)}\Bigr\}^2 .
\]
If the first factor is negative, this holds because the label-noise term is nonnegative.

Since $(BT)^{(\beta-1)/\beta}/H^\rho\to1$, it suffices that every subsequence has a further subsequence along which
\[
2H^\rho\bar L^{\rm SGD}_{n,T}(\eta)\ge2\Psi_{\mu}(x_{\mu})-o_{\mathbb P}(1).
\]
So we may assume that $\eta_{0:T}/H\to x\in[0,\infty]$. In each case, we let $n\to\infty$ with $M$, $\epsilon$ and $K$ fixed, and choose $M$, $\epsilon$ and $K$ afterwards.

Let $0<x<\infty$, and take $\epsilon<x/2$ and $K>x$. Eventually $\min\{\eta_{0:T}/H,K\}=\eta_{0:T}/H>2\epsilon$ and $\eta_{0:T}\ge2\eta_{\max}M$. By~\eqref{eq:sgd-easy-flow} with $y=\eta_{0:T}/H\to x$, $H^\rho\langle b,e^{-2\eta_{0:T}A_n}b\rangle$ tends to $\psi(x)$ in probability. Also, \eqref{eq:sgd-easy-flow} with $y=\eta_{0:T}/(2H)$ shows that the limit of $H^\rho\langle b,e^{-\eta_{0:T}A_n}b\rangle$ is $\psi(x/2)$, which is at most $C\psi(x)$. The two bounds of Step~2 give
\[
2H^\rho\bar L^{\rm SGD}_{n,T}(\eta)\ge(1-Ce^{-M})\,\psi(x)+(1-Ce^{-M})\,2\sigma^2\alpha(\alpha-1)c(s)\bigl\{x^{1/(2\alpha)}-(2\epsilon)^{1/(2\alpha)}\bigr\}^2-o_{\mathbb P}(1) .
\]
As $M\to\infty$ and then $\epsilon\to0$, the right-hand side without the term $o_{\mathbb P}(1)$ tends to $\psi(x)+2\sigma^2\alpha(\alpha-1)c(s)x^{1/\alpha}=2\Psi_{\mu}(x)\ge2\Psi_{\mu}(x_{\mu})$.

Let $x=0$. Then $\eta_{0:T}$ need not tend to infinity, so we split the eigenvalues in the GD term at $(2\eta_{\max})^{-1}$ instead of using Lemma~\ref{lem:sgd-bounded-schedule}(b), which needs $\eta_{0:T}\ge2\eta_{\max}M$. Fix $\epsilon>0$. Eventually $\eta_{0:T}\le\epsilon H$. For $\lambda\le(2\eta_{\max})^{-1}$, $\eta_t\lambda\le\frac12$, so~\eqref{eq:sgd-product-exp} gives $\prod_t(1-\eta_t\lambda)^2\ge e^{-3\eta_{0:T}\lambda}\ge e^{-3\epsilon H\lambda}$. For larger $\lambda$, the product is nonnegative and $e^{-3\epsilon H\lambda}\le e^{-3\epsilon H/(2\eta_{\max})}$. Hence
\[
\Bigl\langle b,\prod_t(I-\eta_tA_n)^2b\Bigr\rangle
\ge\langle b,e^{-3\epsilon HA_n}b\rangle-e^{-3\epsilon H/(2\eta_{\max})}\|b\|^2 .
\]
After multiplication by $H^\rho$, the last term tends to zero and~\eqref{eq:sgd-easy-flow} with $y=3\epsilon/2$ shows that the first tends in probability to $\psi(3\epsilon/2)$, which exceeds $2\Psi_{\mu}(x_{\mu})$ for small $\epsilon$. As the label-noise term is nonnegative, \eqref{eq:sgd-bounded-schedule-lower} gives the claim.

Let $x=\infty$, and take $\epsilon=1$ and $K>2$. Eventually $\min\{\eta_{0:T}/H,K\}=K$. As the GD term is nonnegative, Step~2 gives
\[
2H^\rho\bar L^{\rm SGD}_{n,T}(\eta)\ge(1-Ce^{-M})\,2\sigma^2\alpha(\alpha-1)c(s)\bigl(K^{1/(2\alpha)}-2^{1/(2\alpha)}\bigr)^2-o_{\mathbb P}(1),
\]
and the first term on the right exceeds $2\Psi_{\mu}(x_{\mu})$ for large $M$ and $K$.
\end{proof}

\subsubsection{The hard phase: expected loss and near-optimality}\label{app:sgd-hard-mean}

We prove Theorem~\ref{thm:sgd-hard} and Proposition~\ref{prop:sgd-hard-lower}. In the hard phase, the learning rate stays at $\eta_{\max}$ until the final decay. So the noise from minibatch sampling is not negligible, and we work directly with the Volterra equation~\eqref{eq:sgd-volterra} for the expected loss.  

\paragraph{Setting.} Throughout, $\sigma^2>0$ and $B\ge1$ are fixed, $X=[x_-,x_+]\subset(0,\infty)$, $g$ satisfies~\eqref{eq:sgd-profile}, $\eta_{\max}>0$ satisfies $\eta_{\max}\tr\Sigma\le\frac16$, and
\[
0<\rho<s,\qquad n,T\to\infty,\qquad T/n^\alpha\to0 .
\]
The condition $\rho<s$ is $\beta<\alpha$. Let $w_1$ be as in~\eqref{eq:sgd-hard-family} and $\varepsilon_T$ as in Theorem~\ref{thm:sgd-hard}, so that
\[
\varepsilon_T=w_1T^{-\rho-1}=B^{-1}w_1^{-s}.
\]
Since $\rho<s$, $w_1\to\infty$ and $w_1/T\to0$. For $x\in X$, the decay lasts $w:=xw_1$ steps, and the learning rates
\[
\eta_t(x)=\eta_{\max}g((T-t)/w)
\]
are nonincreasing in $t$ and equal $\eta_{\max}$ for $t\le T-w$. We write $\tau:=T-t$ for the number of remaining steps.

We apply Lemma~\ref{lem:sgd-sketch} with $H=T$, and write $\mathcal A_n$ for its event. On $\mathcal A_n$, $\|A_n\|_{\op}\le\frac32$ and $\tr A_n\le2\tr\Sigma$, hence $\eta_{\max}\|A_n\|_{\op}\le\frac14$, because $\eta_{\max}\le1/(6\tr\Sigma)\le\frac16$. The constants $c,C>0$ depend only on $\alpha$, $\beta$, $\sigma^2$, $B$, $X$, $g$ and $\eta_{\max}$.

\paragraph{The Volterra equation.} Let $q_t$, $Q_{t:r}$ and $\kappa(r,t)$ be as in Proposition~\ref{prop:sgd-volterra}. We write $f_t:=\langle b,Q_{0:t}b\rangle$ for the first term of~\eqref{eq:sgd-volterra} and $p_t:=2\bar L^{\rm SGD}_{n,t}(\eta(x))+\sigma^2$ for the factor of $\kappa(r,t)$ in its sum. Adding $\sigma^2$ to both sides of~\eqref{eq:sgd-volterra} gives
\begin{equation}\label{eq:sgd-volterra-p}
p_r=f_r+\sigma^2+\sum_{t<r}\kappa(r,t)\,p_t\qquad(0\le r\le T).
\end{equation}
The noise injected at step $t$ comes from minibatch sampling and label noise and has second moment proportional to $p_t$. Its contribution to $p_r$ is $\kappa(r,t)p_t$. We view $p$ and $f$ as vectors and $\kappa$ as a strictly lower-triangular matrix indexed by $\{0,\dots,T\}$, so that~\eqref{eq:sgd-volterra-p} becomes $p=f+\sigma^2+\kappa p$.

On $\mathcal A_n$, the rows of $\kappa$ sum to at most $\frac12$, which keeps $p_t$ bounded and later makes~\eqref{eq:sgd-volterra-p} a contraction. The following lemma records this together with the other elementary bounds used below.

\begin{lemma}\label{lem:sgd-hard-kernel}
On $\mathcal A_n$, for all $x\in X$, $0\le\lambda\le\|A_n\|_{\op}$ and $t<r\le T$:
\begin{enumerate}[label=(\alph*),leftmargin=*,itemsep=0pt,topsep=0pt]
\item $e^{-2\eta_t(x)\lambda-2\eta_t(x)^2\lambda^2}\le q_t(\lambda)\le\min\{e^{-\eta_t(x)\lambda},\,e^{-2\eta_t(x)\lambda+2\eta_t(x)^2\lambda^2}\}$, and $1\le q_t(\lambda)/(1-\eta_t(x)\lambda)^2\le1+2\eta_t(x)^2\lambda^2$.
\item $\kappa(r,t)\le(C/B)\,\eta_t(x)^2k_s(\eta_{t+1:r}(x))$ and $\sum_{u<r}\kappa(r,u)\le\frac12$.
\item $0\le f_t\le\|b\|^2$ and $p_t\le C$ for all $t\le T$.
\item As $\rho<1$, the gradient-flow losses satisfy
\begin{equation}\label{eq:sgd-hard-flow-bound}
\langle b,e^{-uA_n}b\rangle\le C(1+u)^{-\rho}\qquad(0\le u\le T).
\end{equation}
\end{enumerate}
\end{lemma}

\begin{proof}
(a) Since $\eta_t(x)\lambda\le\frac14$ and $B\ge1$,
\[
q_t(\lambda)\le1-2\eta_t(x)\lambda+2\eta_t(x)^2\lambda^2\le1-\eta_t(x)\lambda\le e^{-\eta_t(x)\lambda}.
\]
Also
\[
\frac{q_t(\lambda)}{(1-\eta_t(x)\lambda)^2}=1+\frac{\eta_t(x)^2\lambda^2}{B(1-\eta_t(x)\lambda)^2}\in\bigl[1,1+2\eta_t(x)^2\lambda^2\bigr].
\]
By~\eqref{eq:sgd-product-exp} with the single learning rate $\eta_t(x)$, $e^{-2\eta_t(x)\lambda-2\eta_t(x)^2\lambda^2}\le(1-\eta_t(x)\lambda)^2\le e^{-2\eta_t(x)\lambda}$. With $1+v\le e^v$, this gives the other two bounds.

(b) By (a) and~\eqref{eq:sgd-trace-envelope},
\[
\tr(A_n^2Q_{t+1:r})\le\tr(A_n^2e^{-\eta_{t+1:r}(x)A_n})\le Ck_s(\eta_{t+1:r}(x)),
\]
which gives the bound on $\kappa(r,t)$. For the row sums, we use (a) and apply Lemma~\ref{lem:sgd-clock}(a) to the learning rates $\eta_t(x)\le\eta_{\max}\le1$ and to the nonincreasing function $y\mapsto\tr(A_n^2e^{-yA_n})$, whose integral over $[0,\infty)$ is $\tr A_n$. This gives
\[
\sum_{u<r}\kappa(r,u)\le\frac{\eta_{\max}}B\sum_{u<r}\eta_u(x)\tr\bigl(A_n^2e^{-\eta_{u+1:r}(x)A_n}\bigr)\le\eta_{\max}\bigl(\eta_{\max}\tr A_n^2+\tr A_n\bigr)\le\tfrac54\eta_{\max}\tr A_n\le\tfrac12,
\]
as $B\ge1$, $\eta_{\max}\|A_n\|_{\op}\le\frac14$ and $\tr A_n\le2\tr\Sigma$.

(c) The bound on $f_t$ follows from $0\preceq Q_{0:t}\preceq I$. By (b) and the bound on $f_t$, \eqref{eq:sgd-volterra-p} gives $p_r\le\|b\|^2+\sigma^2+\frac12\max_{t<r}p_t$, so $p_r\le2(\|b\|^2+\sigma^2)$ by induction on $r$.

(d) As $e^{-y}(1+y)\le1$ for $y\ge0$, we have $e^{-uA_n}\preceq(I+uA_n)^{-1}=u^{-1}(A_n+u^{-1}I)^{-1}$ for $u>0$. For $0<u\le T$, the proof of~\eqref{eq:sgd-sandwich} with $\|E_{n,T}\|_{\op}\le\frac12$ gives
\[
A_n+u^{-1}I\succeq\tfrac12(\Sigma+T^{-1}I)+(u^{-1}-T^{-1})I\succeq\tfrac12(\Sigma+u^{-1}I).
\]
Hence for $1\le u\le T$, \eqref{eq:regularized-vector-scale} with $u$ in place of $T$ gives $\langle b,e^{-uA_n}b\rangle\le2u^{-1}\langle b,(\Sigma+u^{-1}I)^{-1}b\rangle\le Cu^{-\rho}$, as $\rho<1$. For $u\le1$, the left-hand side is at most $\|b\|^2$.
\end{proof}

\paragraph{Stationary value of $p_t$.} To approximate $p_t$ when the learning rate changes slowly, we compare it with its stationary value at the current learning rate. For $0\le\eta\le\eta_{\max}$, let $\kappa_\ell(\eta)$ and $\bar m(\eta)$ be the $\kappa_\ell$ and $\bar m$ of Proposition~\ref{prop:sgd-exact} at the constant learning rate $\eta$. At $\eta=\eta_t(x)$, the $q$ of Proposition~\ref{prop:sgd-exact} is $q_t$. On $\mathcal A_n$ and for $0<\eta\le\eta_{\max}$, the $q$ at $\eta$ satisfies $q(\lambda)\le1-\eta\lambda<1$ for $0<\lambda\le\|A_n\|_{\op}$, as in Lemma~\ref{lem:sgd-hard-kernel}(a), so that
\[
\bar m(\eta)=\sum_{\ell\ge1}\kappa_\ell(\eta)=\frac{\eta}{2B}\tr\Bigl[A_n\Bigl\{I-\tfrac12(1+B^{-1})\eta A_n\Bigr\}^{-1}\Bigr].
\]
For the constant learning rate $\eta$, the scalar equation $p=\sigma^2+\bar m(\eta)p$ has the solution
\[
p_{\mathrm{st}}(\eta):=\frac{\sigma^2}{1-\bar m(\eta)}.
\]
On $\mathcal A_n$, $\frac12(1+B^{-1})\eta\|A_n\|_{\op}\le\frac14$ and $\tr A_n\le2\tr\Sigma$, so
\[
\bar m(\eta)\le\eta\tr A_n/B\le2\eta_{\max}\tr\Sigma\le\tfrac12 ,
\]
and hence $p_{\mathrm{st}}\le C$. By Proposition~\ref{prop:sgd-exact}, $p_{\mathrm{st}}(\eta)$ is the stationary value of $p_T$ at the constant learning rate $\eta$ when $\Pi_nb=0$. Moreover, $\bar m$ is Lipschitz on $[0,\eta_{\max}]$ with constant at most $C\tr A_n$, so $p_{\mathrm{st}}$ is $C$-Lipschitz.

\begin{figure}[t]
\centering
\includegraphics[width=\linewidth]{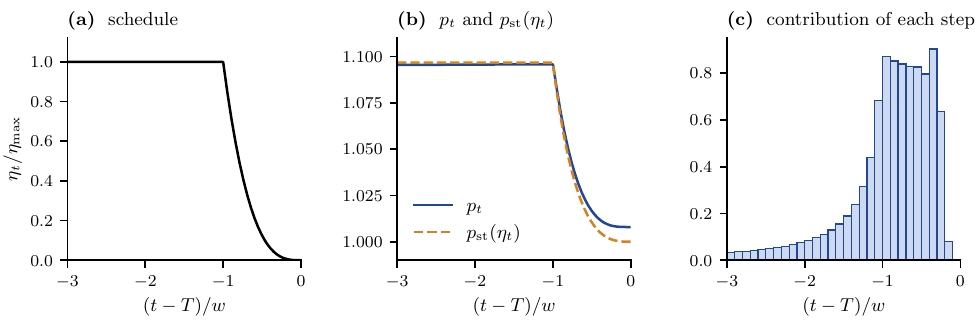}
\caption{The solution of~\eqref{eq:sgd-volterra-p} in the hard phase ($\alpha=2$, $\beta=1.5$, $\sigma^2=1$, $B=1$, $\eta_{\max}=0.1$, $T=2\cdot10^4$, $x=1$ and $g=g_*$), with $\Sigma$ in place of $A_n$ and $b=0$, so that $f_t=0$. \textbf{(a)} The schedule. \textbf{(b)} $p_t$ and its stationary value $p_{\mathrm{st}}(\eta_t)$ at the current learning rate. They agree except near the end of training (Lemma~\ref{lem:sgd-hard-comparison}). \textbf{(c)} The contribution of the noise of step $t$ to the expected loss, divided by the expected loss and per unit of $(t-T)/w$. Most of it comes from the decay and the steps shortly before it.}
\label{fig:sgd-hard-noise}
\end{figure}

Fix $y_0\in(0,1)$. The steps $t\le T-y_0w$ are those before the last $y_0w$ steps of the decay. The next lemma shows that $p_t-p_{\mathrm{st}}(\eta_t(x))$ tends to zero for $T/2\le t\le T-y_0w$, uniformly in $x$ (Figure~\ref{fig:sgd-hard-noise}).

\begin{lemma}\label{lem:sgd-hard-comparison}
Let $y_0\in(0,1)$. On $\mathcal A_n$,
\[
\sup_{x\in X}\ \sup_{T/2\le t\le T-y_0w}\bigl|p_t-p_{\mathrm{st}}(\eta_t(x))\bigr|
\]
is at most a deterministic sequence that tends to zero and depends only on $y_0$, $\alpha$, $\beta$, $\sigma^2$, $B$, $X$, $g$ and $\eta_{\max}$.
\end{lemma}

\begin{proof}
  Let $d_t:=p_t-p_{\mathrm{st}}(\eta_t(x))$. In this proof, $C$ may also depend on $y_0$.

\medskip
\noindent\textbf{Step 1: The equation for $d_t$.} Write $p_{\mathrm{st}}$ and $\bar m$ also for the sequences $t\mapsto p_{\mathrm{st}}(\eta_t(x))$ and $t\mapsto\bar m(\eta_t(x))$, with termwise products. Since $p_{\mathrm{st}}=\sigma^2+\bar mp_{\mathrm{st}}$, \eqref{eq:sgd-volterra-p} gives
\[
d=f+\kappa d+(\kappa p_{\mathrm{st}}-\bar mp_{\mathrm{st}}),\qquad(\kappa p_{\mathrm{st}}-\bar mp_{\mathrm{st}})_t=\sum_{t'<t}\kappa(t,t')p_{\mathrm{st}}(\eta_{t'}(x))-\bar m(\eta_t(x))p_{\mathrm{st}}(\eta_t(x)) .
\]

\medskip
\noindent\textbf{Step 2: $(\kappa p_{\mathrm{st}}-\bar mp_{\mathrm{st}})_t\to0$ uniformly for $T/4\le t\le T-y_0w$.} As $g$ is nondecreasing, $\eta_u(x)\ge\eta_t(x)\ge\eta_{\max}g(y_0)>0$ for $t\le T-y_0w$ and $u\le t$. Hence $\eta_{t':t}(x)\ge\eta_{\max}g(y_0)(t-t')$ for $t'\le t$. Recall that $\bar m(\eta_t(x))=\sum_{\ell\ge1}\kappa_\ell(\eta_t(x))$. By Proposition~\ref{prop:sgd-exact}, $\kappa_\ell(\eta_t(x))$ is $\kappa(t,t-\ell)$ with $\eta_t(x)$ in place of $\eta_u(x)$ for $t-\ell\le u<t$. With $t'=t-\ell$,
\[
(\kappa p_{\mathrm{st}}-\bar mp_{\mathrm{st}})_t=\sum_{\ell=1}^t\bigl\{\kappa(t,t-\ell)p_{\mathrm{st}}(\eta_{t-\ell}(x))-\kappa_\ell(\eta_t(x))p_{\mathrm{st}}(\eta_t(x))\bigr\}-p_{\mathrm{st}}(\eta_t(x))\sum_{\ell>t}\kappa_\ell(\eta_t(x)).
\]
By Lemma~\ref{lem:sgd-hard-kernel}(a,b) and the lower bound on the learning rates,
\[
\kappa_\ell(\eta_t(x)),\ \kappa(t,t-\ell)
\le\frac CB\eta_{\max}^2
k_s\bigl(\eta_{\max}g(y_0)(\ell-1)\bigr),
\]
so both kernels decay in $\ell$.
Fix $\ell_0\ge1$. As $\sum_{\ell>\ell_0}k_s(\eta_{\max}g(y_0)(\ell-1))\le C\ell_0^{-s}$, the terms with $\ell>\ell_0$ of the first sum contribute at most $C\ell_0^{-s}$. The last sum is at most $CT^{-s}$, since $t\ge T/4$.

For the terms with $\ell\le\ell_0$, the learning rate changes little between steps $t-\ell$ and $t$. By~\eqref{eq:sgd-profile}, $|g'(y)|\le K_gg(y)/y\le K_g/y_0$ for almost every $y\ge y_0$, so $g$ is Lipschitz on $[y_0,\infty)$ with constant $K_g/y_0$. For $\ell\le\ell_0$ and $t-\ell\le u\le t$, both $(T-u)/w$ and $(T-t)/w$ are at least $y_0$, so $|\eta_u(x)-\eta_t(x)|\le C\ell_0/w$. Moreover, $|q_u(\lambda)-q_t(\lambda)|\le C|\eta_u(x)-\eta_t(x)|\lambda$, and a difference of two products of numbers in $[0,1]$ is at most the sum of the differences of the factors. Hence
\[
\begin{aligned}
|\kappa(t,t-\ell)-\kappa_\ell(\eta_t(x))|
&\le\frac{|\eta_{t-\ell}(x)^2-\eta_t(x)^2|}B\tr A_n^2\\
&\quad+\frac{\eta_t(x)^2}B\sum_{t-\ell<u<t}
\tr\bigl(A_n^2|q_u(A_n)-q_t(A_n)|\bigr)\\
&\le\frac{C\ell\ell_0}w,
\end{aligned}
\]
and $|p_{\mathrm{st}}(\eta_{t-\ell}(x))-p_{\mathrm{st}}(\eta_t(x))|\le C\ell_0/w$. The terms with $\ell\le\ell_0$ contribute at most $C\ell_0^3/w_1$, since $w\ge x_-w_1$.

We take $\ell_0:=\lfloor w_1^{1/4}\rfloor$, so that $\ell_0\to\infty$ and $\ell_0^3/w_1\to0$. These bounds are deterministic and uniform in $x$ and $t$, so $\sup_x\sup_{T/4\le t\le T-y_0w}|(\kappa p_{\mathrm{st}}-\bar mp_{\mathrm{st}})_t|\to0$.

\medskip
\noindent\textbf{Step 3: $d_t\to0$ uniformly for $T/2\le t\le T-y_0w$.} Let $T/4\le t\le T-y_0w$. The lower bound on the learning rates in Step~2 gives $\eta_{0:t}(x)\ge\eta_{\max}g(y_0)t$, so Lemma~\ref{lem:sgd-hard-kernel}(a) and~\eqref{eq:sgd-hard-flow-bound} give $f_t\le\langle b,e^{-\eta_{0:t}(x)A_n}b\rangle\le C(1+t)^{-\rho}\le CT^{-\rho}$. By the equation for $d$ in Step~1,
\[
d_t=f_t+(\kappa p_{\mathrm{st}}-\bar mp_{\mathrm{st}})_t+\sum_{\ell=1}^t\kappa(t,t-\ell)d_{t-\ell}.
\]
As in Step~2, the weights $\kappa(t,t-\ell)$ with $\ell>\ell_0$ sum to at most $C\ell_0^{-s}$. The other weights sum to at most $\frac12$ by Lemma~\ref{lem:sgd-hard-kernel}(b). Lemma~\ref{lem:sgd-hard-kernel}(c) and $p_{\mathrm{st}}\le C$ also give $|d_{t'}|\le C$ for all $t'$. Hence
\[
|d_t|\le CT^{-\rho}+|(\kappa p_{\mathrm{st}}-\bar mp_{\mathrm{st}})_t|+C\ell_0^{-s}+\tfrac12\max_{1\le\ell\le\ell_0}|d_{t-\ell}|,
\]
and the sum of the first three terms tends to zero uniformly in $x$ and $t$ by Step~2.

By induction on $k$, it follows that $|d_t|\le o(1)+C2^{-k}$ uniformly in $x$, $k\ge0$ and $T/4+k\ell_0\le t\le T-y_0w$. For $T/2\le t\le T-y_0w$, we take $k=\lfloor T/(4\ell_0)\rfloor$, which tends to infinity since $w_1/T\to0$. So $|d_t|\to0$ uniformly in $x$ and $T/2\le t\le T-y_0w$. All these bounds are deterministic and depend only on $y_0$, $\alpha$, $\beta$, $\sigma^2$, $B$, $X$, $g$ and $\eta_{\max}$, which proves the lemma.
\end{proof}

\begin{proposition}[Expected loss in the hard phase]\label{prop:sgd-hard-mean}
Uniformly over $x\in X$, in probability,
\[
\frac{f_T-2L_{n,T}(\eta_{\max})}{\varepsilon_T}\to A_gx,\qquad\frac1{\varepsilon_T}\sum_{t<T}\kappa(T,t)\,p_t\to D_gx^{-s}.
\]
Consequently, uniformly over $x\in X$, in probability,
\[
\frac{\bar L^{\rm SGD}_{n,T}(\eta(x))-L_{n,T}(\eta_{\max})}{\varepsilon_T}\to\tfrac12\bigl(A_gx+D_gx^{-s}\bigr).
\]
\end{proposition}

\begin{proof}
By~\eqref{eq:sgd-volterra}, $2\bar L^{\rm SGD}_{n,T}(\eta(x))=f_T+\sum_{t<T}\kappa(T,t)p_t$, so the last claim follows from the first two. For the sum $\sum_{t<T}\kappa(T,t)p_t$, we fix $0<y_0<1<y_1$ and split the steps into those before the decay ($\tau>y_1w$), those with $y_0w\le\tau\le y_1w$, and the last steps ($\tau<y_0w$).

\medskip
\noindent\textbf{Step 1: Comparison of $f_T$ with GD at the constant learning rate.} The decay reduces the cumulative learning rate by
\[
\eta_{\max}T-\eta_{0:T}(x)=\sum_{t<T}(\eta_{\max}-\eta_t(x))=\eta_{\max}\sum_{\tau=1}^T\{1-g(\tau/w)\}.
\]
Since $1-g$ is nonincreasing and vanishes on $[1,\infty)$,
\[
\Bigl|\eta_{\max}T-\eta_{0:T}(x)-\eta_{\max}w\int_0^1(1-g)\Bigr|\le\eta_{\max},\qquad\eta_{\max}T-\eta_{0:T}(x)\le\eta_{\max}w\le\eta_{\max}T/4 .
\]
We compare $f_T$ and $2L_{n,T}(\eta_{\max})$ with gradient flow. Let $0\le\lambda\le\|A_n\|_{\op}$ and $t\le r\le T$. Lemma~\ref{lem:sgd-hard-kernel}(a), $\sum_{t\le u<r}\eta_u(x)^2\le\eta_{\max}\eta_{t:r}(x)$ and $2\eta_{\max}\lambda\le1$ give
\[
\bigl|Q_{t:r}(\lambda)-e^{-2\eta_{t:r}(x)\lambda}\bigr|\le e^{-2\eta_{t:r}(x)\lambda}\bigl(e^{2\eta_{\max}\eta_{t:r}(x)\lambda^2}-1\bigr)\le2\eta_{\max}\eta_{t:r}(x)\lambda^2e^{-\eta_{t:r}(x)\lambda}.
\]
For $t=0$ and $r=T$, $\eta_{0:T}(x)\ge\frac34\eta_{\max}T$ by the bound above. With this lower bound on $\eta_{0:T}(x)$ and $\lambda^2e^{-u\lambda}\le Cu^{-2}e^{-u\lambda/2}$, \eqref{eq:sgd-hard-flow-bound} gives $\langle b,A_n^2e^{-\eta_{0:T}(x)A_n}b\rangle\le CT^{-2-\rho}$. So $f_T$ differs from $\langle b,e^{-2\eta_{0:T}(x)A_n}b\rangle$ by at most $CT^{-1-\rho}$. The same bound holds for the difference between $2L_{n,T}(\eta_{\max})=\langle b,(I-\eta_{\max}A_n)^{2T}b\rangle$ and $\langle b,e^{-2\eta_{\max}TA_n}b\rangle$, by~\eqref{eq:sgd-product-exp} with $T$ learning rates equal to $\eta_{\max}$, since $\eta_{\max}\lambda\le\frac14$. Both errors are $o(\varepsilon_T)$, as $\varepsilon_T=w_1T^{-\rho-1}$ and $w_1\to\infty$.

The two gradient-flow losses differ by
\[
\langle b,e^{-2\eta_{0:T}(x)A_n}b\rangle-\langle b,e^{-2\eta_{\max}TA_n}b\rangle=2T\int_{\eta_{0:T}(x)/T}^{\eta_{\max}}\langle b,A_ne^{-2uTA_n}b\rangle\,du.
\]
Since $\rho<1$ and $T/n^\alpha\to0$, $H=T$ satisfies the assumption of Lemma~\ref{lem:sgd-window}. Lemma~\ref{lem:sgd-filters}(b) at $H=T$ then gives $T^{\rho+1}\langle b,A_ne^{-2uTA_n}b\rangle=\frac12\rho c(\rho)u^{-\rho-1}+o_{\mathbb P}(1)$ uniformly over $u\in[\frac34\eta_{\max},\eta_{\max}]$. The interval of integration has length $(\eta_{\max}T-\eta_{0:T}(x))/T\le\eta_{\max}w/T$, which tends to zero. Hence the difference of the gradient-flow losses is $(\eta_{\max}T-\eta_{0:T}(x))T^{-\rho-1}\{\rho c(\rho)\eta_{\max}^{-\rho-1}+o_{\mathbb P}(1)\}$. This is $\varepsilon_T\{A_gx+o_{\mathbb P}(1)\}$ uniformly in $x$, since $\eta_{\max}T-\eta_{0:T}(x)=\eta_{\max}xw_1\int_0^1(1-g)+O(1)$ and $w_1T^{-\rho-1}=\varepsilon_T$, and the first claim follows.

\medskip
\noindent\textbf{Step 2: The steps with $\tau>y_1w$ or $\tau<y_0w$.} By Lemma~\ref{lem:sgd-hard-kernel}(b,c), $p_t\le C$ and $\kappa(T,t)\le(C/B)\eta_t(x)^2k_s(\eta_{t+1:T}(x))$, and $B^{-1}w^{-s}=x^{-s}\varepsilon_T$. We need lower bounds on the remaining cumulative learning rate. By~\eqref{eq:sgd-profile}, $\bar g(y)=\int_0^yg$ satisfies
\[
c_gy^{2\alpha}/(2\alpha)\le\bar g(y)\le C_gy^{2\alpha}/(2\alpha)\quad(y\le1),\qquad\bar g(y)=\bar g(1)+y-1\ge\bar g(1)\,y\quad(y\ge1).
\]
For $\tau=T-t\ge1$, $\eta_{t+1:T}(x)=\eta_{\max}\sum_{\tau'=1}^{\tau-1}g(\tau'/w)$. Comparing this sum with integrals and using that $g$ is nondecreasing, we get
\begin{equation}\label{eq:sgd-hard-clock}
\eta_{\max}w\,\bar g\Bigl(\frac{\tau-1}w\Bigr)\le\eta_{t+1:T}(x)\le\eta_{\max}w\,\bar g\Bigl(\frac\tau w\Bigr),\qquad \tau=T-t\ge1 .
\end{equation}

Before the decay, the noise is damped by the remaining steps. For $\tau>y_1w$, $(\tau-1)/w\ge1$, so~\eqref{eq:sgd-hard-clock} and $\bar g(y)\ge\bar g(1)y$ give $\eta_{t+1:T}(x)\ge\bar g(1)\eta_{\max}(\tau-1)$. The steps with $\tau>y_1w$ contribute at most
\[
CB^{-1}\sum_{\tau>y_1w}k_s\bigl(\bar g(1)\eta_{\max}(\tau-1)\bigr)\le CB^{-1}(y_1w)^{-s}\le C\varepsilon_Ty_1^{-s}.
\]

For $\tau<y_0w$, the learning rate is small. For $2\le\tau<y_0w$, $\eta_t(x)\le\eta_{\max}C_g(\tau/w)^{2\alpha-1}$, and~\eqref{eq:sgd-hard-clock} gives
\[
\eta_{t+1:T}(x)\ge\eta_{\max}w\,\frac{c_g}{2\alpha}\Bigl(\frac{\tau-1}w\Bigr)^{2\alpha}\ge c\,w\Bigl(\frac\tau w\Bigr)^{2\alpha}.
\]
The powers of $\tau/w$ cancel, and $\eta_t(x)^2k_s(\eta_{t+1:T}(x))\le Cw^{-(1+s)}$. The same holds for $\tau=1$, as $\eta_{T-1}(x)^2\le Cw^{-(4\alpha-2)}$ and $4\alpha-2>1+s$. The steps with $\tau<y_0w$ therefore contribute at most
\[
CB^{-1}y_0w\cdot w^{-(1+s)}\le C\varepsilon_Ty_0 .
\]

\medskip
\noindent\textbf{Step 3: The steps with $y_0w\le\tau\le y_1w$.} For these steps, $\bar g(\tau/w)\ge\bar g(y_0)>0$ and $\bar g(\tau/w)-\bar g((\tau-1)/w)\le1/w$. So~\eqref{eq:sgd-hard-clock} gives
\[
\eta_{t+1:T}(x)=\eta_{\max}w\bar g(\tau/w)\{1+O(w^{-1})\}.
\]
We first replace $Q_{t+1:T}$ by $e^{-2\eta_{t+1:T}(x)A_n}$. The bound on $Q_{t:r}$ in Step~1 with $t+1$ in place of $t$ and $r=T$ shows that this replacement changes $\tr(A_n^2Q_{t+1:T})$ by at most $2\eta_{\max}\eta_{t+1:T}(x)\tr(A_n^4e^{-\eta_{t+1:T}(x)A_n})$. By the bound on $\tr(A_n^4e^{-uA_n})$ in~\eqref{eq:sgd-trace-envelope}, this is at most $C(1+\eta_{t+1:T}(x))^{-(2+s)}$, which is at most $Cw^{-1}k_s(\eta_{t+1:T}(x))$ for these steps.

Since $w_1/n^\alpha\to0$, Lemma~\ref{lem:sgd-filters}(a) applies at $H=w_1$, with $u=\eta_{t+1:T}(x)/w_1$, which ranges in a compact subset of $(0,\infty)$. By the lemma,
\[
w_1^{1+s}\tr\bigl(A_n^2Q_{t+1:T}\bigr)=c(1+s)\bigl\{x\eta_{\max}\bar g(\tau/w)\bigr\}^{-(1+s)}+o_{\mathbb P}(1)
\]
uniformly in $x$ and in these steps. Because $\|A_n\|_F^2\le\|A_n\|_{\op}\tr A_n\le C$, \eqref{eq:sgd-mass-compare} bounds $|\bar m(\eta)-\bar m_\infty(\eta)|$ by $C\{|\tr(A_n-\Sigma)|+\|A_n-\Sigma\|_F\}$ for all $0\le\eta\le\eta_{\max}$ at once, and this bound tends to zero in probability, as in the proof of Proposition~\ref{prop:sgd-exact}. Thus $\bar m(\eta)\to\bar m_\infty(\eta)$ and $p_{\mathrm{st}}(\eta)\to\sigma^2/\{1-\bar m_\infty(\eta)\}$ uniformly over $0\le\eta\le\eta_{\max}$ in probability. These steps satisfy $T/2\le t\le T-y_0w$, as $y_1w\le T/2$ for large $T$. So Lemma~\ref{lem:sgd-hard-comparison} and the convergence of $p_{\mathrm{st}}$ give, uniformly,
\[
p_t=\sigma^2/\{1-\bar m_\infty(\eta_t(x))\}+o_{\mathbb P}(1)\qquad\text{for }y_0w\le\tau\le y_1w.
\]

Let
\[
\varphi(y):=g(y)^2\bar g(y)^{-(1+s)}/\{1-\bar m_\infty(\eta_{\max}g(y))\}
\]
be the integrand in the definition~\eqref{eq:sgd-hard-constants} of $D_g$. The function $\varphi$ is continuous on $[y_0,y_1]$. Since $\eta_t(x)=\eta_{\max}g(\tau/w)$ and all the quantities involved are bounded for these steps,
\[
\begin{aligned}
\sum_{y_0w\le\tau\le y_1w}\kappa(T,t)p_t&=\frac{\sigma^2c(1+s)\eta_{\max}^{1-s}}{B\,x^{1+s}w_1^{1+s}}\Bigl\{\sum_{y_0w\le \tau\le y_1w}\varphi(\tau/w)+o_{\mathbb P}(w)\Bigr\}\\
&=\frac{\sigma^2sc(s)}2\eta_{\max}^{1/\alpha}x^{-s}\varepsilon_T\Bigl\{\int_{y_0}^{y_1}\varphi+o_{\mathbb P}(1)\Bigr\}
\end{aligned}
\]
uniformly in $x$. In the second equality, we used that the Riemann sums $w^{-1}\sum_\tau\varphi(\tau/w)$ converge to $\int_{y_0}^{y_1}\varphi$ uniformly over $w\ge x_-w_1$, together with $w/w_1=x$, $B^{-1}w_1^{-s}=\varepsilon_T$ and $c(1+s)\eta_{\max}^{1-s}=\frac s2c(s)\eta_{\max}^{1/\alpha}$.

As $D_gx^{-s}=\frac12\sigma^2sc(s)\eta_{\max}^{1/\alpha}x^{-s}\int_0^\infty\varphi$ and the sum in Step~3 involves only the integral of $\varphi$ over $[y_0,y_1]$, it remains to bound the integrals of $\varphi$ over $(0,y_0]$ and $[y_1,\infty)$. On $(0,1]$, $\varphi\le C$, since there
\[
g(y)^2\bar g(y)^{-(1+s)}\le Cy^{4\alpha-2-2\alpha(1+s)}=C.
\]
For $y\ge1$, $\varphi(y)\le C(\bar g(1)y)^{-(1+s)}$. Hence
\[
\int_0^{y_0}\varphi\le Cy_0,\qquad\int_{y_1}^\infty\varphi\le Cy_1^{-s}.
\]
With Steps~2 and~3, this gives, for all $y_0,y_1$,
\[
\limsup_n\mathbb P\Bigl\{\sup_X\Bigl|\varepsilon_T^{-1}\sum_{t<T}\kappa(T,t)p_t-D_gx^{-s}\Bigr|>C(y_0+y_1^{-s})\Bigr\}=0.
\]
Letting $y_0\to0$ and $y_1\to\infty$ proves the second claim.
\end{proof}

\begin{proof}[Proof of Theorem~\ref{thm:sgd-hard}]
(i) The second limit in~\eqref{eq:sgd-hard-limit} is Proposition~\ref{prop:sgd-hard-mean}. For the first, \eqref{eq:sgd-flow-gd} with $\eta_-=\eta_+=\eta_{\max}$ and $m=T$, and Lemma~\ref{lem:sgd-window} at $H=T$ give
\[
2L_{n,T}(\eta_{\max})=c(\rho)(\eta_{\max}T)^{-\rho}\{1+o_{\mathbb P}(1)\}.
\]
The ratio of the expected loss to $L_{n,T}(\eta_{\max})$ tends to one uniformly, since $\varepsilon_T/T^{-\rho}=w_1/T\to0$.

(ii) The limit $\frac12(A_gx+D_gx^{-s})$ is strictly convex on $(0,\infty)$, and its derivative $\frac12(A_g-sD_gx^{-1-s})$ vanishes only at $x_g$. The minimizers of the expected loss over $X$, which exist because $g$ and hence the expected loss are continuous, minimize the second ratio in~\eqref{eq:sgd-hard-limit}, which converges to this limit uniformly on $X$ by (i). So the compactness argument of Appendix~\ref{app:sgd-geometry} applies.
\end{proof}

\begin{proof}[Proof of Proposition~\ref{prop:sgd-hard-lower}]
We bound the contribution of each step $t$ to the GD term and to the label-noise term of~\eqref{eq:sgd-bounded-schedule-lower} from below.  

Let $(\eta_t)$ be deterministic with $0\le\eta_t\le\eta_{\max}$.

\medskip
\noindent\textbf{Step 1: A lower bound on the contribution of each step $t$.} For the GD term, $\log(1-\eta_t\lambda)-\log(1-\eta_{\max}\lambda)\ge(\eta_{\max}-\eta_t)\lambda$ for $0\le\lambda\le\|A_n\|_{\op}$. Hence
\[
\prod_{t<T}(1-\eta_t\lambda)^2\ge(1-\eta_{\max}\lambda)^{2T}\Bigl\{1+2\lambda\sum_{t<T}(\eta_{\max}-\eta_t)\Bigr\},
\]
and summing over the spectrum gives
\[
\Bigl\langle b,\prod_{t<T}(I-\eta_tA_n)^2b\Bigr\rangle\ge2L_{n,T}(\eta_{\max})+2\langle b,A_n(I-\eta_{\max}A_n)^{2T}b\rangle\sum_{t<T}(\eta_{\max}-\eta_t).
\]
As $\eta_{\max}\lambda\le\frac14$, \eqref{eq:sgd-product-exp} with $T$ learning rates equal to $\eta_{\max}$ shows that replacing $(I-\eta_{\max}A_n)^{2T}$ by $e^{-2\eta_{\max}TA_n}$ in $\langle b,A_n(I-\eta_{\max}A_n)^{2T}b\rangle$ changes it by at most $2T\eta_{\max}^2\langle b,A_n^3e^{-2\eta_{\max}TA_n}b\rangle$, which is $O(T^{-2-\rho})$ by~\eqref{eq:sgd-hard-flow-bound}. Lemma~\ref{lem:sgd-filters}(b) at $H=T$ and $u=\eta_{\max}$ applies as in Step~1 of the proof of Proposition~\ref{prop:sgd-hard-mean}. With this replacement, the lemma gives
\[
T^{\rho+1}\langle b,A_n(I-\eta_{\max}A_n)^{2T}b\rangle\to\tfrac12\rho c(\rho)\eta_{\max}^{-\rho-1}
\]
in probability. As $T^{-\rho-1}=\varepsilon_T/w_1$, the last term is at least $\{\rho c(\rho)\eta_{\max}^{-\rho-1}-o_{\mathbb P}(1)\}(\varepsilon_T/w_1)\sum_t(\eta_{\max}-\eta_t)$.

Fix $0<\epsilon<K$. If $\sum_t(\eta_{\max}-\eta_t)\ge Kw_1$, the GD term alone gives
\[
2\bar L^{\rm SGD}_{n,T}(\eta)-2L_{n,T}(\eta_{\max})\ge\{1-o_{\mathbb P}(1)\}\rho c(\rho)\eta_{\max}^{-\rho-1}K\varepsilon_T,
\]
which proves the claim for large $K$. Otherwise $\eta_{0:T}\ge\eta_{\max}T-Kw_1\ge Kw_1$ for large $n$, as $w_1=o(T)$.

For the label-noise term, fix $M\ge1$ and keep only the steps with $\epsilon w_1\le\eta_{t+1:T}\le Kw_1$. Lemma~\ref{lem:sgd-bounded-schedule}(c) with $H=w_1$ gives~\eqref{eq:sgd-bounded-schedule-trace} for these steps, since $w_1\to\infty$ and $w_1/n^\alpha\to0$. We keep only these steps in both terms. As $B^{-1}=\varepsilon_Tw_1^s$, it follows that
\[
\frac{w_1}{\varepsilon_T}\bigl\{2\bar L^{\rm SGD}_{n,T}(\eta)-2L_{n,T}(\eta_{\max})\bigr\}
\]
is at least $1-Ce^{-M}-o_{\mathbb P}(1)$ times
\[
\sum_{\epsilon w_1\le\eta_{t+1:T}\le Kw_1}\Bigl\{\rho c(\rho)\eta_{\max}^{-\rho-1}(\eta_{\max}-\eta_t)+\sigma^2c(1+s)\,\eta_t^2\Bigl(\frac{\eta_{t+1:T}}{w_1}\Bigr)^{-(1+s)}\Bigr\}.
\]

Write $u=\eta_{t+1:T}/w_1$. If $\eta_t>0$, the summand is $\eta_t$ times
\[
\rho c(\rho)\eta_{\max}^{-\rho-1}\Bigl(\frac{\eta_{\max}}{\eta_t}-1\Bigr)+\sigma^2c(1+s)\,\eta_tu^{-(1+s)}.
\]
Let $h(u)$ be the minimum of this expression over $0<\eta_t\le\eta_{\max}$. Then every summand is at least $\eta_th(u)$, and $h$ is positive, continuous and nonincreasing.

\medskip
\noindent\textbf{Step 2: Integrate and compare with the decay $g_*$.} As $\eta_{t:T}-\eta_{t+1:T}=\eta_t$ and $h$ is nonincreasing, $\eta_th(u)$ is at least $w_1$ times the integral of $h$ over $[u,\eta_{t:T}/w_1]$. These intervals for the steps with $\epsilon w_1\le\eta_{t+1:T}\le Kw_1$ cover $[\epsilon+\eta_{\max}/w_1,K]$, since $\eta_t\le\eta_{\max}$ and $\eta_{0:T}\ge Kw_1$. Hence
\[
\frac{2\bar L^{\rm SGD}_{n,T}(\eta)-2L_{n,T}(\eta_{\max})}{\varepsilon_T}\ge\{1-Ce^{-M}-o_{\mathbb P}(1)\}\int_{\epsilon+\eta_{\max}/w_1}^Kh(u)\,du .
\]
If the first factor is negative, this holds because the left-hand side is nonnegative, by~\eqref{eq:sgd-bounded-schedule-lower} and Step~1. As $M$, $\epsilon$ and $K$ are arbitrary and $\eta_{\max}/w_1\to0$, this bound and the case $\sum_t(\eta_{\max}-\eta_t)\ge Kw_1$ of Step~1 show that the left-hand side is at least $\int_0^\infty h(u)\,du-o_{\mathbb P}(1)$. It remains to bound $\int_0^\infty h(u)\,du$ from below.

For fixed $u$, the expression in Step~1 is convex in $\eta_t$, so its minimizer over $0<\eta_t\le\eta_{\max}$ is
\[
\min\Bigl\{\eta_{\max},\Bigl(\frac{\rho c(\rho)\eta_{\max}^{-\rho}}{\sigma^2c(1+s)}\Bigr)^{1/2}u^{(1+s)/2}\Bigr\}.
\]
Let $x>0$. As $\bar g_*(y)=y^{2\alpha}/(2\alpha)$ for $y\le1$, $\bar g_*(y)=y-1+1/(2\alpha)$ for $y\ge1$ and $(1+s)/2=(2\alpha-1)/(2\alpha)$, direct substitution shows that
\[
\eta_{\max}g_*(y)=\min\bigl\{\eta_{\max},\eta_{\max}\bigl(2\alpha u/(\eta_{\max}x)\bigr)^{(1+s)/2}\bigr\}\qquad\text{for }u=\eta_{\max}x\bar g_*(y).
\]
For the $x$ at which the coefficients of $u^{(1+s)/2}$ in these two formulas agree, the minimizer is therefore $\eta_{\max}g_*(y)$ at $u=\eta_{\max}x\bar g_*(y)$ for every $y>0$. With this $x$, the substitution $u=\eta_{\max}x\bar g_*(y)$, $du=\eta_{\max}xg_*(y)\,dy$ gives
\[
\int_0^\infty h(u)\,du=\int_0^\infty\Bigl[\rho c(\rho)\eta_{\max}^{-\rho}x\{1-g_*(y)\}+\sigma^2c(1+s)\eta_{\max}^{1-s}x^{-s}g_*(y)^2\bar g_*(y)^{-(1+s)}\Bigr]dy .
\]
As $c(1+s)=\frac s2c(s)$ and $1-s=1/\alpha$, this is $A_{g_*}x+D_{g_*}x^{-s}$ with $\bar m_\infty$ replaced by zero in~\eqref{eq:sgd-hard-constants}. Since $0\le\bar m_\infty(\eta_{\max}g_*)\le\bar m_\infty(\eta_{\max})$, this replacement multiplies $D_{g_*}$ by at least $1-\bar m_\infty(\eta_{\max})$. So $\int_0^\infty h(u)\,du\ge\{1-\bar m_\infty(\eta_{\max})\}\min_{x>0}(A_{g_*}x+D_{g_*}x^{-s})$.
\end{proof}

\subsection{Transfer at equal compute}\label{app:sgd-compute-proofs}

Lemma~\ref{prop:sgd-transfer} below turns uniform convergence of the rescaled loss of a single run into fast transfer, and with Theorem~\ref{thm:sgd-easy} it gives Corollary~\ref{thm:sgd-proportional}. Under common horizon scaling with $\alpha=2$ and $\beta=3$, the expected losses at the larger width of transfer and at the width of direct tuning differ by less than the fluctuation of a single run (Lemmas~\ref{lem:sgd-common-mean} and~\ref{lem:sgd-common-variance}), and Proposition~\ref{prop:sgd-common} follows.

For each width $k$, fix the horizon $T_k$ and the family of schedules $\eta(x)$ used at this width. All runs use the same batch size $B$, so training a model of width $k$ costs $\mathcal C_k=kBT_k$. As in Appendix~\ref{app:sgd-details}, $L_{\rm tr}$ and $L_{\rm dir}$ are the losses of transfer and of direct tuning (Definition~\ref{def:fast-transfer}). 

\begin{lemma}[Transfer of a concentrated loss curve]\label{prop:sgd-transfer}
Under joint width-horizon scaling, let $\hat x$ be the parameter selected by transfer as described before Corollary~\ref{thm:sgd-proportional}. Suppose that for some $\iota>0$ and a continuous $S:X\to(0,\infty)$,
\begin{equation}\label{eq:sgd-H}
\textstyle\sup_{x\in X}\bigl|\mathcal C_k^\iota L^{\rm SGD}_{k,T_k}(\eta(x))-S(x)\bigr|\to0\quad\text{in probability, as }k\to\infty .
\end{equation}
Then $S(\hat x)\to\min_XS$ and $\mathcal F^\iota L_{\rm tr}\to\min_XS$ in probability, and every direct allocation satisfies $L_{\rm tr}\le\{2^{-\iota}+o_{\mathbb P}(1)\}L_{\rm dir}$. In particular, transfer is fast.
\end{lemma}

\begin{proof}
Under joint width-horizon scaling, $T_k=\lfloor k^\gamma\rfloor$, so $\mathcal C_k\sim Bk^{1+\gamma}$. By the choice of $m$, $\mathcal C_m\le\mathcal F<\mathcal C_{m+1}+(G_n+1)\mathcal C_n$, and the grid search costs $(G_n+1)\mathcal C_n=o(\mathcal F)$. Hence $m\to\infty$ and, as $\mathcal C_{m+1}/\mathcal C_m\to1$, $\mathcal C_m\sim\mathcal F$. By~\eqref{eq:sgd-H} at width $n$, and as the spacing of $\mathcal G_n$ tends to zero, $S(\hat x)\to\min_XS$ in probability; by~\eqref{eq:sgd-H} at width $m$, which is uniform in $x$, $\mathcal F^\iota L_{\rm tr}\to\min_XS$ in probability.

Let $(k,G_k)$ be a deterministic direct allocation, so that $G_k\ge1$ and $(G_k+1)\mathcal C_k\le\mathcal F$, and pass to a subsequence along which $k$ is bounded or $k\to\infty$. If $k\to\infty$, then $\mathcal C_k\le\mathcal F/2$ because $G_k\ge1$, so~\eqref{eq:sgd-H} gives
\[
L_{\rm dir}\ge\min_{x\in X}L^{\rm SGD}_{k,T_k}(\eta(x))\ge\{\min_XS-o_{\mathbb P}(1)\}\mathcal C_k^{-\iota}\ge\{\min_XS-o_{\mathbb P}(1)\}2^\iota\mathcal F^{-\iota}.
\]
If $k$ is bounded, every SGD iterate is a parameter $\theta\in\mathbb R^k$, so the fixed-width lower bounds~\eqref{eq:fixed-width-positive-residual}--\eqref{eq:fixed-width-uniform-residual} keep $L_{\rm dir}$ away from zero in probability, while $L_{\rm tr}\to0$. In both cases $L_{\rm tr}\le\{2^{-\iota}+o_{\mathbb P}(1)\}L_{\rm dir}$, since $\min_XS>0$; in particular $L_{\rm tr}<L_{\rm dir}$ with probability tending to one. As $n$, $G_n$ and $m\sim(\mathcal F/B)^{1/(1+\gamma)}$ are fixed powers of $\mathcal F$ up to constant factors, transfer is fast.
\end{proof}

\begin{proof}[Proof of Corollary~\ref{thm:sgd-proportional}]
Theorem~\ref{thm:sgd-easy} applies at width $k$ and horizon $T_k$, because~\eqref{eq:sgd-window} holds by assumption. Hence $\sup_{x\in X}|(BT_k)^{(\beta-1)/\beta}L^{\rm SGD}_{k,T_k}(\eta(x))-\Psi(x)|\to0$ in probability.

As $\mathcal C_k=kBT_k$, $\iota=\gamma(\beta-1)/\{(1+\gamma)\beta\}$ and $T_k\sim k^\gamma$,
\[
\mathcal C_k^\iota(BT_k)^{-(\beta-1)/\beta}\to B^{-(\beta-1)/\{\beta(1+\gamma)\}},
\]
so~\eqref{eq:sgd-H} holds with $S=B^{-(\beta-1)/\{\beta(1+\gamma)\}}\Psi$, and the claims on $L_{\rm tr}$ follow from Lemma~\ref{prop:sgd-transfer}.

By Step~1 of the proof of Theorem~\ref{thm:sgd-easy}, $\Psi$ decreases on $(0,x_0]$ and increases on $[x_0,\infty)$, so the point of $X$ closest to $x_0$ is the unique minimizer of $\Psi$ on $X$, and $\hat x$ converges to it in probability because $\Psi(\hat x)\to\min_X\Psi$ by Lemma~\ref{prop:sgd-transfer}.
\end{proof}

\paragraph{Common horizon scaling.} For Proposition~\ref{prop:sgd-common}, $\alpha=2$ and $\beta=3$, so $\rho=1$ and $s=\frac12$. Also, $\sigma^2>0$, $B\ge1$ and $0<\gamma<\frac12$ are fixed. All runs use $T=\lfloor m^\gamma\rfloor$ steps. At width $k=\lfloor m/(T+1)\rfloor\asymp m^{1-\gamma}$, direct tuning runs a grid search over $\mathcal G_k$ on $X$ with $T$ intervals. So the spacing of $\mathcal G_k$ is $|X|/T$, where $|X|$ is the length of $X$.

We write $n\in\{m,k\}$ for the two widths. We use the notation of Appendices~\ref{app:sgd-small} and~\ref{app:sgd-easy-proof} with the learning rates $\eta_t(1)=\nu(1-t/T)^3$ of~\eqref{eq:sgd-easy-family} and $H=\eta_{0:T}(1)$. By Lemma~\ref{lem:sgd-easy-scalar}(a), $H^{3/2}\asymp BT$ and $\nu\asymp H/T\asymp BH^{-1/2}$. The constants $c,C>0$ may depend on $\sigma^2$, $B$, $X$, $\gamma$ and $\lambda_+$.

We have $H^{3/2}\asymp m^\gamma=o(n)$ at both widths, because $\gamma<\frac12$ and $k\asymp m^{1-\gamma}$. So~\eqref{eq:sgd-window} with $H$ in place of $\eta_{0:T}$ and the assumptions of Appendices~\ref{app:sgd-small} and~\ref{app:sgd-easy-proof} hold at both widths. In particular, the events $\mathcal A_m$ and $\mathcal A_k$ of Appendix~\ref{app:sgd-small} have probability tending to one.

For a model of width $n$ and $x\in X$, the definition of $R_n$ in Proposition~\ref{prop:sgd-weak-decomp} gives $2L^{\rm SGD}_{n,T}(\eta(x))=\langle b,D_{0:T}^2b\rangle+\langle\zeta_T,\zeta_T\rangle+R_n(x)$. Taking $\E_W$ and subtracting, we obtain
\begin{equation}\label{eq:sgd-common-decomposition}
2L^{\rm SGD}_{n,T}(\eta(x))-2\bar L^{\rm SGD}_{n,T}(\eta(x))=\langle\zeta_T,\zeta_T\rangle-\E_W\langle\zeta_T,\zeta_T\rangle+R_n(x)-\E_WR_n(x).
\end{equation}
To prove Proposition~\ref{prop:sgd-common}, we compare the model of width $m$ at $\hat x$ with direct tuning at the point of $\mathcal G_k$ closest to $\hat x$. Lemma~\ref{lem:sgd-common-mean} below shows that their expected losses differ by $O_{\mathbb P}(H^{-5/4})$ and that the remainders are also $O_{\mathbb P}(H^{-5/4})$. Lemma~\ref{lem:sgd-common-variance} shows that the centered label-noise term of each model has standard deviation of order $H^{-5/4}(\log H)^{1/2}$. These terms of the two models are independent, and their standard deviation exceeds $H^{-5/4}$ by the factor $(\log H)^{1/2}$, so the model of width $m$ has the larger loss with probability bounded away from zero. The margin is only logarithmic.

\begin{lemma}\label{lem:sgd-common-mean}
For $n\in\{m,k\}$, $\sup_{x\in X}\E_W|R_n(x)|=O_{\mathbb P}(H^{-5/4})$. Moreover, uniformly over $x,y\in X$ with $|x-y|$ at most the spacing $|X|/T$ of $\mathcal G_k$,
\[
2\bar L^{\rm SGD}_{m,T}(\eta(x))-2\bar L^{\rm SGD}_{k,T}(\eta(y))=O_{\mathbb P}(H^{-5/4}).
\]
\end{lemma}

\begin{proof}
Let $n\in\{m,k\}$. By Lemma~\ref{lem:sgd-window}, $\Theta=O_{\mathbb P}(H^{-1})$, and $\Theta\le CH^{-1}$ with $\Sigma$ in place of $A_n$. By Lemma~\ref{lem:sgd-easy-scalar}(b), $\mathcal K_T/B\le CH^{-1}$.

By Proposition~\ref{prop:sgd-weak-decomp}(b) and the bounds on $\Theta$ and $\mathcal K_T$ above, $\E_W\|r_T-r_T^{[0]}\|^2=O_{\mathbb P}(H^{-3/2})$, since $\nu/B\asymp H^{-1/2}$, $\Theta+\mathcal K_T/B=O_{\mathbb P}(H^{-1})$ and $H^{-(1+s)}\ell_\rho(H)=H^{-3/2}\log H=o(H^{-1})$. The three terms of the bound on $\E_W|R_n(x)|$ in Proposition~\ref{prop:sgd-weak-decomp}(c) are then $O_{\mathbb P}(H^{-5/4})$, $O_{\mathbb P}(H^{-5/4})$ and $O_{\mathbb P}(H^{-3/2})$, uniformly over $x\in X$, because $\nu\Theta/(BH)=O_{\mathbb P}(H^{-1/2}\cdot H^{-1}\cdot H^{-1})$ and $(\Theta+\mathcal K_T/B)\,\E_W\|r_T-r_T^{[0]}\|^2=O_{\mathbb P}(H^{-1}\cdot H^{-3/2})$. This is the first claim.

As $2\bar L^{\rm SGD}_{n,T}(\eta(x))=\langle b,D_{0:T}^2b\rangle+\E_W\langle\zeta_T,\zeta_T\rangle+\E_WR_n(x)$, it remains to compare the sum
\[
\langle b,D_{0:T}^2b\rangle+\E_W\langle\zeta_T,\zeta_T\rangle=\langle b,D_{0:T}^2b\rangle+\frac{\sigma^2}Bx^2\sum_{t<T}\eta_t(1)^2\tr(A_n^2D_{t+1:T}^2)
\]
at width $m$ and $x$ with the sum at width $k$ and $y$. We first compare the two widths at the same $x$, and then the sum at width $k$ at $x$ and at $y$. For the first comparison, we use the same expression with $\Sigma$ in place of $A_n$, including in the factors $D_{t:r}$.

For $\langle b,D_{0:T}^2b\rangle$, the bound on $\Theta$ above and Proposition~\ref{prop:sgd-weak-gd} show that replacing $D_{0:T}^2$ by $e^{-2\eta_{0:T}(x)A_n}$ changes $\langle b,D_{0:T}^2b\rangle$ by $O_{\mathbb P}(\nu H^{-1})=O_{\mathbb P}(H^{-3/2})$, and similarly for $\Sigma$. Since $\eta_{0:T}(x)/H=x$ and $\ell_\rho(H)=\log H$ for $\rho=1$, Lemma~\ref{lem:sgd-flow}(a) gives
\[
H\sup_{x\in X}\bigl|\langle b,e^{-2\eta_{0:T}(x)A_n}b\rangle-
\langle b,e^{-2\eta_{0:T}(x)\Sigma}b\rangle\bigr|
=O_{\mathbb P}\left(H^{-1}+\sqrt{\frac{\log H}{n}}+
\frac{H^{1/2}\log H}{n}\right).
\]

For the mean of the label-noise term, \eqref{eq:sgd-easy-replace} in the proof of Proposition~\ref{prop:sgd-easy-label} shows that replacing $D_{t+1:T}^2$ by $e^{-2\eta_{t+1:T}(x)A_n}$ changes it by at most $C\nu H^{-1}\le CH^{-3/2}$, and similarly for $\Sigma$. As $\eta_{t+1:T}(x)\le CH$, we compare $\tr(A_n^2e^{-2uA_n})$ with $\tr(\Sigma^2e^{-2u\Sigma})$ for $0\le u\le CH$. For these $u$, $k_s(u)\ge cH^{-(1+s)}$, so by Lemma~\ref{lem:sgd-trace-compare},
\[
|\tr(A_n^2e^{-2uA_n})-\tr(\Sigma^2e^{-2u\Sigma})|\le C\vartheta_n k_s(u).
\]
We take $u=\eta_{t+1:T}(x)$ and sum these differences with the weights $(\sigma^2/B)x^2\eta_t(1)^2$. By Lemma~\ref{lem:sgd-easy-scalar}(b), the weighted sum is at most $C\vartheta_nH^{-1}$.

Uniformly over $x\in X$ and at both widths, the bounds for the two terms show that the sum differs from the expression with $\Sigma$ in place of $A_n$ by
\[
O_{\mathbb P}\left(H^{-3/2}+\frac{\vartheta_n}H+\frac1H\sqrt{\frac{\log H}{n}}+\frac{\log H}{H^{1/2}n}\right).
\]
Here $\vartheta_n=(d_H/n)^{1/4}\le CH^{-1/4}(H^{3/2}/n)^{1/4}$, as $d_H\asymp H^{1/2}$. All four terms are $o(H^{-5/4})$, since $H^{3/2}=o(n)$. So at the same $x$, the sums at widths $m$ and $k$ differ by $o_{\mathbb P}(H^{-5/4})$, uniformly over $x\in X$.

At width $k$, the sum is a polynomial in $x$. Its absolute value on $U'$ is at most $\Theta+C\mathcal K_T/B=O_{\mathbb P}(H^{-1})$ by Proposition~\ref{prop:sgd-weak-decomp}(a). By~\eqref{eq:sgd-cauchy-derivative}, the derivative of the sum is $O_{\mathbb P}(H^{-1})$ on $X$. For $|x-y|\le|X|/T$, the sum at width $k$ therefore changes by $O_{\mathbb P}(H^{-1}T^{-1})=O_{\mathbb P}(H^{-5/2})$ between $x$ and $y$. With the first claim and the comparison above, this proves the second claim.
\end{proof}

\begin{lemma}\label{lem:sgd-common-variance}
Let $n\in\{m,k\}$. On $\mathcal A_n$ and for large $m$, uniformly over $x\in X$,
\begin{gather*}
cH^{-5/2}\log H\le\E_W\bigl|\langle\zeta_T,\zeta_T\rangle-\E_W\langle\zeta_T,\zeta_T\rangle\bigr|^2\le CH^{-5/2}\log H,\\
\E_W\bigl|\langle\zeta_T,\zeta_T\rangle-\E_W\langle\zeta_T,\zeta_T\rangle\bigr|^4\le CH^{-5}(\log H)^2.
\end{gather*}
\end{lemma}

\begin{proof}
The upper bound on the second moment is~\eqref{eq:sgd-easy-variance} with $\rho=1$ and $\alpha=2$. Since $\langle\zeta_T,\zeta_T\rangle$ is a polynomial of degree four in Gaussian variables, \eqref{eq:sgd-hyper} bounds the fourth moment by a constant times the square of the second moment, which gives the last bound.

For the lower bound, which is the point of the lemma, we use that, given the sketch and the inputs, $\zeta_T$ is centered Gaussian with covariance
\[
\frac{\sigma^2}B\sum_{t<T} x^2\eta_t(1)^2D_{t+1:T}A_n\hat G_tA_nD_{t+1:T}.
\]
So $\langle\zeta_T,\zeta_T\rangle$ has conditional variance twice the squared Frobenius norm of this covariance. As $\E\hat G_t=I$, the mean of this covariance over the inputs is $\Gamma(A_n)$, where $\Gamma$ is the function defined in the proof of Proposition~\ref{prop:sgd-easy-label}. For real $x$,
\[
\Gamma(\lambda)=\frac{\sigma^2}B\sum_{t<T}x^2\eta_t(1)^2\lambda^2\prod_{t<u<T}(1-x\eta_u(1)\lambda)^2 .
\]
By the law of total variance and Jensen's inequality,
\[
\E_W\bigl|\langle\zeta_T,\zeta_T\rangle-\E_W\langle\zeta_T,\zeta_T\rangle\bigr|^2\ge2\|\Gamma(A_n)\|_F^2=2\sum_j\Gamma(\widehat\lambda_{n,j})^2.
\]

We now bound $\Gamma(\lambda)$ from below. Let $0\le\lambda\le1$. Since $\nu\to0$, we have $x\eta_u(1)\lambda\le\frac12$ for large $m$, so by~\eqref{eq:sgd-product-exp},
\[
\Gamma(\lambda)\ge c\lambda^2\sum_t\eta_t(1)^2e^{-C\eta_{t+1:T}(1)\lambda}.
\]
Now let $2/H\le\lambda\le1$, and keep only the steps with $1/\lambda\le\eta_{t+1:T}(1)\le2/\lambda$. On these steps, the exponential factor is at least $e^{-2C}$. The intervals $[\eta_{t+1:T}(1),\eta_{t:T}(1)]$ have lengths $\eta_t(1)\le\nu$ and partition $[0,H]$, and $2/\lambda\le H$. So the sum of $\eta_t(1)$ over these steps is at least $1/\lambda-\nu\ge1/(2\lambda)$. For each of these steps, Lemma~\ref{lem:sgd-easy-scalar}(a) gives
\[
\Bigl(1-\frac tT\Bigr)^4\ge\frac{\eta_{t:T}(1)-\nu}{H}\ge\frac1{2\lambda H},
\]
hence $\eta_t(1)=\nu(1-t/T)^3\ge c\nu(\lambda H)^{-3/4}$. Keeping only these steps and using $\nu\asymp H/T$, we get
\[
\Gamma(\lambda)\ge c\lambda^2\cdot\frac1\lambda\cdot\nu(\lambda H)^{-3/4}\ge\frac c{BT}(H\lambda)^{1/4}.
\]

Now let $j\ge2$ with $\lambda_j\ge4/H$, where $\lambda_j=j^{-2}$. For large $m$, $|\widehat\lambda_{n,j}-\lambda_j|\le\vartheta_n(\lambda_j+H^{-1})\le\frac12\lambda_j$ by the first bound of~\eqref{eq:sgd-sandwich}. So $2/H\le\frac12j^{-2}\le\widehat\lambda_{n,j}\le1$, and by the lower bound on $\Gamma$, $\Gamma(\widehat\lambda_{n,j})^2\ge c\,(BT)^{-2}H^{1/2}j^{-1}$. Summing over $2\le j\le(H/4)^{1/2}$ and using $BT\asymp H^{3/2}$, we obtain
\[
\|\Gamma(A_n)\|_F^2\ge c\,(BT)^{-2}H^{1/2}\log H
\ge c\,H^{-5/2}\log H,
\]
which proves the lower bound. By this argument and the second bound on $\Gamma$ in the proof of Proposition~\ref{prop:sgd-easy-label}, $\Gamma(\widehat\lambda_{n,j})^2\asymp(BT)^{-2}H^{1/2}/j$ for $2\le j\le(H/4)^{1/2}$, so the logarithm is the harmonic sum over these indices.
\end{proof}

\begin{proof}[Proof of Proposition~\ref{prop:sgd-common}]
Let $\widetilde x$ be a point of $\mathcal G_k$ closest to $\hat x$, so that $|\hat x-\widetilde x|\le|X|/T$. As $L_{\rm dir}\le L^{\rm SGD}_{k,T}(\eta(\widetilde x))$, it suffices to prove
\[
\liminf_m\mathbb P\bigl\{L^{\rm SGD}_{m,T}(\eta(\hat x))
>L^{\rm SGD}_{k,T}(\eta(\widetilde x))\bigr\}>0 .
\]
Let $V$ be the centered label-noise term $\langle\zeta_T,\zeta_T\rangle-\E_W\langle\zeta_T,\zeta_T\rangle$ of the model of width $m$ at $\hat x$ minus that of direct tuning at $\widetilde x$. By~\eqref{eq:sgd-common-decomposition},
\begin{multline*}
2L^{\rm SGD}_{m,T}(\eta(\hat x))-2L^{\rm SGD}_{k,T}(\eta(\widetilde x))
=2\bar L^{\rm SGD}_{m,T}(\eta(\hat x))-2\bar L^{\rm SGD}_{k,T}(\eta(\widetilde x))\\
+V+(R_m-\E_WR_m)(\hat x)-(R_k-\E_WR_k)(\widetilde x).
\end{multline*}
As $\hat x$ and $\widetilde x$ are independent of the sketches and samples, Lemma~\ref{lem:sgd-common-mean} and the conditional Markov inequality show that all terms on the right except $V$ are $O_{\mathbb P}(H^{-5/4})$. It therefore suffices to show that $V>cH^{-5/4}(\log H)^{1/2}$ with probability bounded away from zero, the factor $(\log H)^{1/2}\to\infty$ absorbing the terms of order $H^{-5/4}$.

Let $\E_W$ be the expectation given the two sketches and $\hat x$. The samples of the two models are independent of each other and of the sketches and $\hat x$, so the two terms of $V$ are independent and centered given these. On $\mathcal A_m\cap\mathcal A_k$, whose probability tends to one, Lemma~\ref{lem:sgd-common-variance} therefore gives $\E_WV^2\ge cH^{-5/2}\log H$ and $\E_WV^4\le CH^{-5}(\log H)^2\le C(\E_WV^2)^2$, so
\[
\E_W|V|\ge\frac{(\E_WV^2)^{3/2}}{(\E_WV^4)^{1/2}}\ge c\,(\E_WV^2)^{1/2}\ge cH^{-5/4}(\log H)^{1/2}.
\]
The positive part of $V$ has conditional mean $\frac12\E_W|V|$ and conditional second moment at most $\E_WV^2$. The Paley--Zygmund inequality~\cite{paley1932note} therefore shows that $V>\frac14\E_W|V|$ with conditional probability at least $(\E_W|V|)^2/(16\,\E_WV^2)\ge c$, which proves the claim.

The direct grid search over the $T+1$ points of $\mathcal G_k$ costs $(T+1)kBT\le mBT=\mathcal C_m$, so the direct allocation $(k,G_k)$ is within the budget of every transfer allocation whose larger width is $m$. As $m$ is a fixed power of $\mathcal F$, so are $k$ and $G_k$ up to constant factors. Hence transfer is not fast.
\end{proof}